\documentclass[12pt]{article}
\usepackage{graphicx} % Required for inserting images
\usepackage{float}
\usepackage{fullpage}
\usepackage{times}
\usepackage{setspace}
\usepackage{hyperref}
\usepackage{algpseudocode}
\usepackage{algorithm}
\usepackage{adjustbox}
\usepackage[numbers]{natbib}
\usepackage{enumitem}
\usepackage{inconsolata}
\usepackage{longtable}
\usepackage{tabularray}
\usepackage{booktabs}
\usepackage{tabularx}
\usepackage[table]{xcolor}
\usepackage{amsmath}
\usepackage{amssymb}
\usepackage{cleveref}
\usepackage{tcolorbox}
\usepackage{makecell}
\usepackage{authblk}
\usepackage{caption}     % provides \ContinuedFloat (and general caption control)
\usepackage{subcaption} 
\usepackage{siunitx}
\usepackage{booktabs,tabularx,array}
\usepackage{csquotes}
\usepackage{mwe}
\usepackage{multirow}
\usepackage{tikz}
\usetikzlibrary{arrows.meta}
\usepackage{siunitx}

\newcommand{\BRTableValue}[4]{%
    \ifcsname val@br.#1.#2.#3.#4\endcsname
        \csname val@br.#1.#2.#3.#4\endcsname
    \else
        \textemdash
    \fi
}

\newcommand{\BRTTableValue}[4]{%
    \ifcsname val@br.#1.#2.#3.#4\endcsname
        \pgfmathprintnumber[fixed,precision=0]{%
            \csname val@br.#1.#2.#3.#4\endcsname}%
    \else
        \textemdash
    \fi
}

\newcommand{\val}[1]{\csname val@#1\endcsname}

\newif\ifintext
\newif\ifscience
\intexttrue
\sciencefalse

\setlist{nosep,leftmargin=*}

\usepackage{tikz}

\usepackage{pgfplots}
\usepgfplotslibrary{groupplots}

\title{MERLIN: A Benchmark for Adversarial Decision-Making under Imperfect Information}
\date{}
\begin{document}
\author[1]{Felix~Rydell}
\author[1]{Mika~Cohen}
\affil[1]{Swedish Defence Research Agency (FOI), Sweden}
\maketitle

\begin{abstract}
\textit{In this initial report, we introduce MERLIN, a reinforcement learning benchmark based on an adversarial, asymmetric, imperfect-information Anti-Submarine Warfare (ASW) wargame created by the British military.  We describe the game and our implementation. Moreover, we train two baseline reinforcement learning agents using a PPO method and an Ataraxos-inspired method. We present and discuss the baseline results. The MERLIN environment and training code are available at \url{https://github.com/FelixRydell/MERLIN}.
%In this initial report, we introduce MERLIN, a reinforcement learning benchmark based on an asymmetric, imperfect-information wargame. We describe the game and its implementation, and present initial baseline results for a CNN–MLP PPO agent and an Ataraxos-inspired agent.
}
\end{abstract}

\section{Introduction}

% Preamble: \usepackage{graphicx,tikz}

% Preamble: \usepackage{graphicx,tikz}

\begingroup

% Left edges of the two invisible label columns.
\newcommand{\MerlinLeftLabelX}{0.43}
\newcommand{\MerlinRightLabelX}{6.72}

% Arguments: x, y, symbol, label.
\newcommand{\MerlinTeaserLegend}[4]{%
    \pic at (#1,#2) {#3};
    \node[key label, xshift=0.23cm] at (#1,#2) {#4};
}

\begin{figure}[t]
    \centering
    \resizebox{0.95\linewidth}{!}{%
    \begin{tikzpicture}[
        x=0.82cm, y=0.82cm,
        blue ink/.style={draw=blue!55!black},
        red ink/.style={draw=red!50!black},
        blue piece/.style={blue ink, fill=blue!48!cyan,
                           line width=0.8pt, line join=round},
        red piece/.style={red ink, fill=red!60!orange,
                          line width=0.8pt, line join=round},
        deck/.style={blue ink, fill=cyan!12!white, line width=0.45pt},
        rotor/.style={blue ink, line width=0.7pt, line cap=round},
        unit name/.style={font=\small\sffamily\bfseries, anchor=west,
                          inner sep=0pt},
        blue name/.style={unit name, text=blue!55!black},
        red name/.style={unit name, text=red!50!black},
        key label/.style={font=\scriptsize\sffamily, anchor=west,
                          inner sep=1pt, text=black!85},
        symbol stroke/.style={line width=0.75pt, line cap=round},
        pics/frigate/.style={code={
            \path[blue piece] (-0.13,0.50) -- (0.13,0.50)
                -- (0.16,0.32) -- (0.14,-0.18) -- (0,-0.50)
                -- (-0.14,-0.18) -- (-0.16,0.32) -- cycle;
            \path[deck, rounded corners=0.5pt]
                (-0.09,-0.13) rectangle (0.09,0.21);
            \draw[white, line width=0.55pt]
                (0,0.35) circle[radius=0.065];
            \fill[blue!55!black] (0,-0.25) circle[radius=0.035];
        }},
        pics/meu/.style={code={
            \path[blue piece] (-0.22,0.735) -- (0.22,0.735)
                -- (0.275,0.59) -- (0.275,-0.38) -- (0.13,-0.66)
                -- (0,-0.735) -- (-0.13,-0.66) -- (-0.275,-0.38)
                -- (-0.275,0.59) -- cycle;
            \path[deck, rounded corners=0.6pt]
                (-0.19,0.25) rectangle (0.19,0.43);
            \draw[white, line width=0.55pt]
                (0,0.57) circle[radius=0.095];
            \draw[white, line width=0.65pt]
                (-0.17,0.04) -- (0.17,0.04)
                (-0.17,-0.18) -- (0.17,-0.18)
                (0,0.14) -- (0,-0.44);
        }},
        pics/merlin/.style={code={
            \path[blue piece] (-0.12,-0.13)
                .. controls (-0.10,-0.26) and (0.10,-0.26) .. (0.12,-0.13)
                -- (0.12,0.14) -- (0.04,0.20) -- (0.04,0.39)
                -- (-0.04,0.39) -- (-0.04,0.20) -- (-0.12,0.14) -- cycle;
            \path[deck, rounded corners=0.6pt]
                (-0.075,-0.15) rectangle (0.075,-0.075);
            \draw[rotor] (-0.36,0.05) -- (0.36,0.05)
                (-0.21,-0.22) -- (0.21,0.32)
                (-0.21,0.32) -- (0.21,-0.22)
                (-0.13,0.33) -- (0.13,0.33);
            \fill[white] (0,0.05) circle[radius=0.028];
        }},
        pics/wildcat/.style={code={
            \path[blue piece] (0,-0.23) -- (0.09,-0.11)
                -- (0.07,0.13) -- (0.025,0.16) -- (0.025,0.31)
                -- (-0.025,0.31) -- (-0.025,0.16) -- (-0.07,0.13)
                -- (-0.09,-0.11) -- cycle;
            \path[deck] (0,-0.17) -- (0.055,-0.10)
                -- (-0.055,-0.10) -- cycle;
            \draw[rotor] (-0.27,0.04) -- (0.27,0.04)
                (0,-0.20) -- (0,0.28)
                (-0.08,0.29) -- (0.08,0.29);
            \fill[white] (0,0.04) circle[radius=0.024];
        }},
        pics/kilo/.style={code={
            \path[red piece, rounded corners=4pt]
                (-0.39,-0.14) rectangle (0.39,0.14);
            \fill[red!16!white, rounded corners=1pt]
                (-0.04,-0.065) rectangle (0.16,0.065);
            \draw[red ink, line width=0.7pt]
                (-0.28,-0.17) -- (-0.28,0.17);
        }},
        pics/akula/.style={code={
            \path[red piece] (-0.57,0) -- (-0.33,0.10)
                .. controls (-0.17,0.15) and (0.02,0.15) .. (0.22,0.15)
                .. controls (0.43,0.15) and (0.57,0.08) .. (0.58,0)
                .. controls (0.57,-0.08) and (0.43,-0.15) .. (0.22,-0.15)
                .. controls (0.02,-0.15) and (-0.17,-0.15) .. (-0.33,-0.10)
                -- cycle;
            \fill[red!16!white, rounded corners=1pt]
                (-0.16,-0.06) -- (0.12,-0.06) -- (0.21,0)
                -- (0.12,0.06) -- (-0.16,0.06) -- cycle;
            \draw[red ink, line width=0.8pt]
                (-0.41,-0.19) -- (-0.41,0.19);
        }},
        pics/sonar/.style args={#1}{code={
            \fill[#1] (-0.13,0) circle[radius=0.025];
            \draw[#1,symbol stroke]
                (-0.06,-0.07) to[bend right=55] (-0.06,0.07)
                (0.01,-0.13) to[bend right=55] (0.01,0.13);
        }},
        pics/passive/.style={code={
            \draw[black!70,symbol stroke,densely dashed]
                (0,0) circle[radius=0.13];
            \fill[black!70] (0,0) circle[radius=0.028];
        }},
        pics/mtls/.style={code={
            \draw[blue ink,symbol stroke,rounded corners=0.8pt]
                (-0.16,0.025) rectangle (0.16,0.10)
                (-0.16,-0.10) rectangle (0.16,-0.025);
        }},
        pics/torpedo/.style args={#1}{code={
            \path[draw=#1,fill=white,line width=0.65pt]
                (-0.19,-0.047) -- (0.08,-0.047)
                .. controls (0.22,-0.047) and (0.22,0.047) .. (0.08,0.047)
                -- (-0.19,0.047) -- cycle;
            \draw[draw=#1,line width=0.65pt]
                (-0.14,-0.09) -- (-0.14,0.09);
        }},
        pics/dip/.style={code={
            \draw[blue ink,symbol stroke] (0,0.17) -- (0,0.02);
            \fill[blue!15!white,draw=blue!55!black,line width=0.65pt]
                (0,-0.045) ellipse[x radius=0.04,y radius=0.065];
            \draw[blue ink,symbol stroke]
                (-0.13,-0.09) .. controls (-0.08,-0.19) and (0.08,-0.19)
                .. (0.13,-0.09);
        }},
        pics/slameye/.style={code={
            \draw[blue ink,symbol stroke] (-0.16,0)
                .. controls (-0.06,0.13) and (0.06,0.13) .. (0.16,0)
                .. controls (0.06,-0.13) and (-0.06,-0.13) .. (-0.16,0)
                -- cycle;
            \fill[blue!55!black] (0,0) circle[radius=0.035];
        }},
        pics/riser/.style={code={
            \draw[blue ink,symbol stroke]
                (0,-0.08) -- (0,0.13)
                (-0.05,0.08) -- (0,0.13) -- (0.05,0.08)
                (-0.15,-0.08) .. controls (-0.08,-0.02) and (0.07,-0.14)
                .. (0.15,-0.08);
        }},
        pics/periscope/.style={code={
            \draw[red ink,symbol stroke]
                (-0.08,-0.03) -- (-0.08,0.13) -- (0.08,0.13)
                (-0.17,-0.11) .. controls (-0.08,-0.05) and (0.02,-0.17)
                .. (0.16,-0.11);
        }},
        pics/comms/.style={code={
            \fill[red!50!black] (0,-0.10) circle[radius=0.027];
            \draw[red ink,symbol stroke]
                (-0.09,-0.035) .. controls (-0.04,0.02) and (0.04,0.02)
                .. (0.09,-0.035)
                (-0.17,0.035) .. controls (-0.07,0.14) and (0.07,0.14)
                .. (0.17,0.035);
        }},
        pics/missile/.style={code={
            \path[red ink,fill=white,line width=0.65pt,line join=round]
                (-0.19,-0.05) -- (-0.09,-0.05) -- (-0.12,-0.13)
                -- (0.02,-0.05) -- (0.10,-0.05) -- (0.22,0)
                -- (0.10,0.05) -- (0.02,0.05) -- (-0.12,0.13)
                -- (-0.09,0.05) -- (-0.19,0.05) -- cycle;
        }}
    ]
        \fill[cyan!14!white] (0,0) rectangle (14,5.45);
        \fill[cyan!4!white] (0,-1.80) rectangle (14,0);

        % Water texture.
        \foreach \wx/\wy in {%
            0.7/5.05,2.0/5.15,5.0/5.15,6.6/5.05,8.0/5.05,11.8/5.15,13.1/4.85,
            1.0/4.25,6.3/4.35,7.8/4.35,11.6/4.25,12.7/4.05,
            0.7/3.3,1.8/3.4,4.2/3.4,5.5/3.5,7.0/3.4,10.8/3.4,
            0.8/2.5,1.9/2.1,5.3/2.2,6.7/2.4,12.3/2.4,13.0/2.0,
            0.9/1.5,5.8/1.5,7.4/1.7,11.4/1.6,12.6/1.4,
            0.9/0.6,2.2/0.5,4.4/0.5,6.0/0.8,7.4/0.5,
            9.7/0.45,11.2/0.5,12.6/0.7} {
            \draw[blue!27!cyan, opacity=0.25, line width=0.55pt,
                  line cap=round]
                (\wx,\wy) -- ++(0.35,0)
                ++(0.09,0) -- ++(0.14,0);
        }

        % Unit names stay fixed while the silhouettes and symbols shift.
        \node[blue name] at (\MerlinLeftLabelX,4.50) {Frigates};
        \node[blue name] at (\MerlinRightLabelX,4.50) {MEU};
        \node[blue name] at (\MerlinLeftLabelX,2.67) {Wildcat};
        \node[blue name] at (\MerlinRightLabelX,2.67) {Merlins};
        \node[red name] at (\MerlinLeftLabelX,1.16) {Kilo};
        \node[red name] at (\MerlinRightLabelX,1.16) {Akula};

        \begin{scope}[xshift=0.46cm]
            % BLUE surface vessels.
            \pic[scale=1.25,rotate=-18] at (2.43,4.47) {frigate};
            \pic[scale=1.25,rotate=21] at (3.59,4.55) {frigate};
            \pic at (4.48,4.50) {sonar={blue!55!black}};
            \pic at (4.99,4.50) {passive};
            \pic at (5.50,4.50) {mtls};

            \pic[scale=1.25,rotate=-60] at (8.98,4.50) {meu};
            \pic at (10.22,4.50) {passive};

            % BLUE helicopters.
            \pic[scale=1.25,rotate=-27] at (2.47,2.67) {wildcat};
            \pic at (3.36,2.67) {torpedo={blue!55!black}};
            \pic at (3.87,2.67) {slameye};
            \pic at (4.38,2.67) {riser};

            \pic[scale=1.25,rotate=25] at (8.54,2.61) {merlin};
            \pic[scale=1.25,rotate=-11] at (9.70,2.73) {merlin};
            \pic at (10.60,2.67) {dip};
            \pic at (11.11,2.67) {torpedo={blue!55!black}};
            \pic at (11.62,2.67) {slameye};
            \pic at (12.13,2.67) {riser};

            % RED submarines.
            \pic[scale=1.25,rotate=14] at (2.64,1.16) {kilo};
            \pic at (3.59,1.40) {sonar={red!50!black}};
            \pic at (4.10,1.40) {passive};
            \pic at (4.61,1.40) {periscope};
            \pic at (3.59,0.91) {comms};
            \pic at (4.10,0.91) {torpedo={red!50!black}};

            \pic[scale=1.25,rotate=-15] at (8.82,1.16) {akula};
            \pic at (9.93,1.40) {sonar={red!50!black}};
            \pic at (10.44,1.40) {passive};
            \pic at (10.95,1.40) {periscope};
            \pic at (9.93,0.91) {comms};
            \pic at (10.44,0.91) {torpedo={red!50!black}};
            \pic at (10.95,0.91) {missile};
        \end{scope}

        % Action-symbol legend.
        \MerlinTeaserLegend{0.53}{-0.44}{sonar={blue!55!black}}{LFAS}
        \MerlinTeaserLegend{0.53}{-0.90}{mtls}{MTLS}
        \MerlinTeaserLegend{0.53}{-1.36}{passive}{Passive sonar}

        \MerlinTeaserLegend{3.89}{-0.44}{dip}{Helicopter dip}
        \MerlinTeaserLegend{3.89}{-0.90}{torpedo={blue!55!black}}{Stingray}
        \MerlinTeaserLegend{3.89}{-1.36}{slameye}{SLAMEYE}

        \MerlinTeaserLegend{7.25}{-0.44}{riser}{Riser detection}
        \MerlinTeaserLegend{7.25}{-0.90}{sonar={red!50!black}}{Active sonar}
        \MerlinTeaserLegend{7.25}{-1.36}{periscope}{Periscope}

        \MerlinTeaserLegend{10.61}{-0.44}{comms}{Comms broadcast}
        \MerlinTeaserLegend{10.61}{-0.90}{torpedo={red!50!black}}{Torpedoes}
        \MerlinTeaserLegend{10.61}{-1.36}{missile}{Cruise missiles}

        \draw[blue!32!black, line width=0.7pt] (0,-1.80) rectangle (14,5.45);
        \draw[blue!32!black, line width=0.45pt] (0,0) -- (14,0);
    \end{tikzpicture}%
    }
    \caption{Top-down view of MERLIN. The top row shows BLUE's two
    frigates and mission-essential unit (MEU). The middle row shows
    the Wildcat and two Merlins. RED's Kilo and Akula submarines are
    shown below. The legend identifies selected actions and sensing
    capabilities.}
    \label{fig:merlin-teaser}
\end{figure}
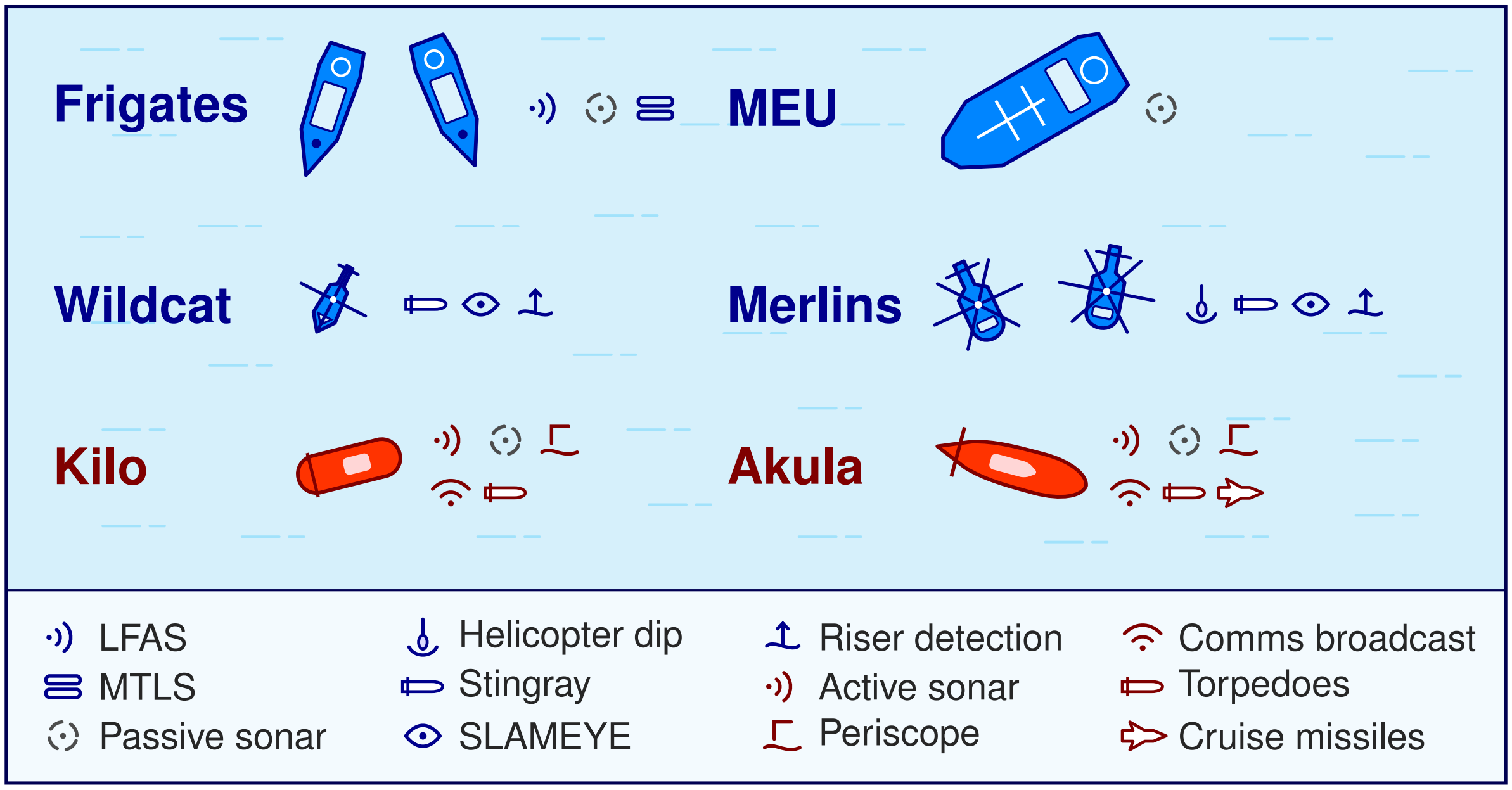

\endgroup

%%%%%%%%%%%%%%%%%%%%%%%%%%%%%%%%%%%%%%%%%%%%%%%%%%%%%%%%%%%%%%%%%%%%%

In adversarial imperfect-information games, players must act on incomplete observations, infer hidden information from the game history, and account for opponents’ ability to conceal information or mislead them~\cite{osborne1994course}. Effective strategies must also limit their exploitability: predictable behavior allows opponents to anticipate future actions. Strategic randomization and, where appropriate, bluffing and sandbagging are therefore important elements of play~\cite{zinkevich2007regret}.

%%%%%%%%%%%%%%%%%%%%%%%%%%%%%%%%%%%%%%%%%%%%%%%%%%%%%%%%%%%%%%%%%%%%%

Learning-based agents have achieved great results in this setting, illustrating the potential of Reinforcement Learning (RL) for strategic decision-making under substantial uncertainty. Pluribus demonstrated superhuman performance in multiplayer poker~\cite{brown2019superhuman} and, more recently, Ataraxos did the same for Stratego, a two-player board game in which the identities of opposing pieces are 
initially concealed, creating a vast space of possible hidden configurations~\cite{sokota2026scalable}. 

%%%%%%%%%%%%%%%%%%%%%%%%%%%%%%%%%%%%%%%%%%%%%%%%%%%%%%%%%%%%%%%%%%%%%

Despite these advances, existing benchmarks provide limited coverage of settings that jointly require reasoning about hidden moving threats, probabilistic sensing, and the coordination of heterogeneous assets under resource constraints~\cite{lanctot2019openspiel,terry2021pettingzoo}. For instance, in such a setting, the act of using available sensors to gather information may reveal information to the opponent, and may consume time and resources that could be used to support mission completion in other ways. The resulting challenge is to determine when gathering information justifies its cost, and when to act despite unresolved uncertainty. Benchmarks combining these interactions are needed to evaluate how well learning-based methods train agents to balance information acquisition, concealment, resource expenditure, and progress toward an objective.

%%%%%%%%%%%%%%%%%%%%%%%%%%%%%%%%%%%%%%%%%%%%%%%%%%%%%%%%%%%%%%%%%%%%%

\begin{figure}[htbp]
    \centering
    \includegraphics[width=0.9\linewidth]{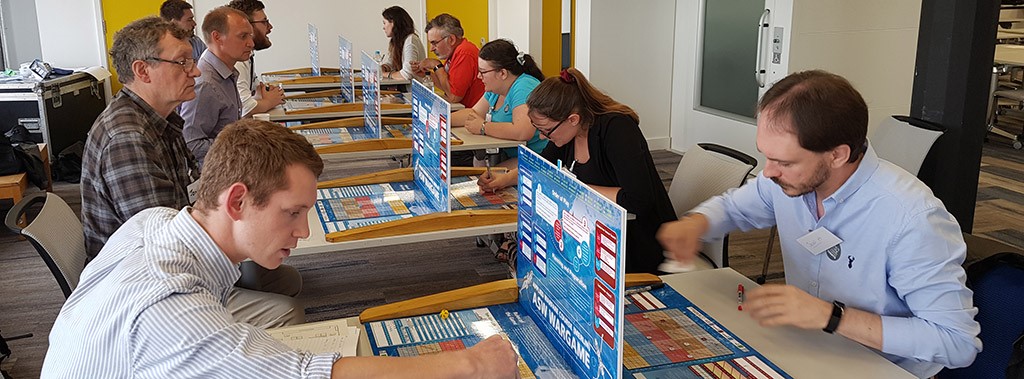}
    \caption{MERLIN played at Connections UK, professional wargaming conference in the UK~\cite{oates2019reviving}. A divider hides the exact positions of the opponent's units.}
    \label{fig:connections}
\end{figure}

Military operations often exhibit these trade-offs, which has motivated the development of many military wargames. In this paper, we introduce an RL benchmark based on MERLIN, an anti-submarine warfare (ASW) wargame used by the British military to teach and practice ASW doctrine~\cite{oates2019reviving,royalnavy2019boardgames} (see~\Cref{fig:connections}). MERLIN is an asymmetric, two-player zero-sum game played on a \(24 \times 24\) grid. BLUE coordinates surface vessels and helicopters and wins if the Mission-Essential Unit (MEU) reaches the opposite side of the board within a time limit, while RED controls submarines seeking to prevent its passage. Both teams have access to sensors and weapons, but their use may expose information to the opponent (see~\Cref{fig:merlin-teaser}). 

%%%%%%%%%%%%%%%%%%%%%%%%%%%%%%%%%%%%%%%%%%%%%%%%%%%%%%%%%%%%%%%%%%%%%

%%%%%%%%%%%%%%%%%%%%%%%%%%%%%%%%%%%%%%%%%%%%%%%%%%%%%%%%%%%%%%%%%%%%%

We summarize our contributions as follows:
\begin{itemize}[leftmargin=1cm]
    \item \textbf{MERLIN benchmark.}
    We formalize and implement MERLIN as an asymmetric,
    two-player zero-sum imperfect-information benchmark.

    \item \textbf{Baseline agents and evaluation.}
    We provide two baseline RL methods, together with a
    reproducible training and evaluation protocol, establishing
    reference results for future research.
    % \item \textbf{Software and visualization.}
    % We release the environment, training and evaluation code,
    % and a gameplay visualization interface to support
    % reproduction, inspection, and further development.
\end{itemize}

%%%%%%%%%%%%%%%%%%%%%%%%%%%%%%%%%%%%%%%%%%%%%%%%%%%%%%%%%%%%%%%%%%%%%

The rest of the paper is organized as follows.
\Cref{s:MERLIN} introduces MERLIN, its rules, and its formal
formulation. \Cref{s:methods} presents the baseline methods.
\Cref{s:exp,s:results} describe the experimental protocol and
results, respectively. \Cref{s:discussion} discusses limitations
and future research directions.

%%%%%%%%%%%%%%%%%%%%%%%%%%%%%%%%%%%%%%%%%%%%%%%%%%%
\subsection*{Related work}

%%%%%%%%%%%%%%%%%%%%%%%%%%%%%%%%%%%%%%%%%%%%%%%%%%%

\paragraph{Imperfect information games.}
Poker is a longstanding benchmark for decision-making under imperfect information, with private cards and publicly observed betting actions~\cite{moravvcik2017deepstack,brown2020combining}. OpenSpiel provides a collection of imperfect-information games, including Battleship and Reconnaissance Blind Chess~\cite{lanctot2019openspiel}. In Battleship, players infer the locations of stationary ships from the outcomes of their shots~\cite{farina2019efficient}. In Reconnaissance Blind Chess, players choose which region of the board to observe privately each turn~\cite{gardner2023machine}. Scotland Yard adds asymmetric objectives and hidden movement: detectives use travel clues and periodic position reveals to track a moving opponent~\cite{nijssen2012monte,schmid2023student}.

Related work in robotics studies visibility-limited
pursuit--evasion~\cite{wang2024viper} and tracking of a reactive
target by heterogeneous search teams with sparse
observations~\cite{wu2023adversarial}. A closer domain comparison
is the anti-submarine warfare game of Limér et
al.~\cite{limer2025anti}. In their experiments, the submerged unit
seeks to reach a destination before it is detected.

In MERLIN,
the surface side seeks to complete the transit, and detecting an
opposing unit informs subsequent decisions without ending the
game. MERLIN thus provides a setting for evaluating the value of
probabilistic sensing in the service of a separate transit
objective.

%%%%%%%%%%%%%%%%%%%%%%%%%%%%%%%%%%%%%%%%%%%%%%%%%%%

\paragraph{Algorithms for imperfect information.}
In heads-up no-limit poker, DeepStack uses counterfactual regret minimization (CFR) to resolve local portions of the game during play, with a neural network estimating continuation values~\cite{zinkevich2007regret,moravvcik2017deepstack}. ReBeL combines self-play learning with search over public belief states~\cite{brown2020combining}. In Battleship, Farina et al. use a regret-minimization algorithm to compute extensive-form correlated equilibria~\cite{farina2019efficient}. For Scotland Yard, Nijssen and Winands use Monte Carlo tree search with sampled game states consistent with the available information, while Student of Games combines game-theoretic search with self-play learning~\cite{nijssen2012monte,schmid2023student}. In Reconnaissance Blind Chess, tournament agents such as Fianchetto maintain a belief over possible board states and use a chess engine to evaluate them~\cite{gardner2023machine}.

%%%%%%%%%%%%%%%%%%%%%%%%%%%%%%%%%%%%%%%%%%%%%%%%%%%
\paragraph{Military wargaming.}
Military organizations use wargames for education, analysis, and planning~\cite{ukmod2017wargaming,perla2011why,caffrey2019wargaming}.
In the naval domain, concealment and uncertainty about an adversary's
intentions are longstanding concerns~\cite{hughes}. ASW has been formalized as an adversarial search as a game between
a searcher and an evader~\cite{washburn2014two,yoash2018dip,washburn2001diesel,soto2000flaming,danskin1968helicopter}. More recently, Limér et al.~\cite{limer2025anti} studied an imperfect-information ASW
game with probabilistic active sensing, where detection ends play. This game considered only one unit per team, and only one type of active sonar. 

Schadd et al.~\cite{schadd2026reinforcement} systematically review
applications of reinforcement learning (RL) to decision support in
defense and security, with an emphasis on decisions under
uncertainty. In a controlled experiment with senior officers,
Bell et al.~\cite{bell2025exploratory} examined how access to advice
from an AlphaZero agent affected the options participants explored in
a digital wargame. 

Within wargaming, RL-agents fill three main functions:

\begin{itemize}[leftmargin=1cm]
    \item \textbf{Education.} They can serve as opponents
    in exercises, exposing participants to varied behaviors.

    \item \textbf{Analysis.} Self-play by trained RL-agents can reveal optimal strategies and statistics, for instance suggesting which team has the highest chance of winning. 

    \item \textbf{Decision support.} During a wargame, a learned
    agent can suggest options for participants to consider and compare.
\end{itemize}

\section{The MERLIN game}\label{s:MERLIN}

MERLIN is an asymmetric, turn-based, two-player zero-sum game with imperfect information. It is used in the British military to train personal in ASW~\cite{oates2019reviving,royalnavy2019boardgames}. Team BLUE wins if the MEU reaches the end of the board. Otherwise team RED wins. This game features several layers of sensor interactions---both players must weight using their sensors to detect the opponent against the risk of giving away information. 

\begin{figure}[ht]
    \centering
    \makebox[\linewidth][c]{%
        \hspace*{-14mm}%
        \resizebox{0.95\linewidth}{!}{% Load \usepackage{tikz} and \usetikzlibrary{backgrounds} in your preamble.
% Coordinates: A1 is the bottom-left square. Columns omit I and O.
\begingroup
\definecolor{merlinYellowLight}{HTML}{FFE69B}
\definecolor{merlinYellowDark}{HTML}{FFCA28}
\definecolor{merlinBlueLight}{HTML}{7EC2E5}
\definecolor{merlinBlueDark}{HTML}{B4DCEF}
\definecolor{merlinRedLight}{HTML}{ED696C}
\definecolor{merlinRedDark}{HTML}{F3ADA7}
\definecolor{merlinBrownLight}{HTML}{D9C9A5}
\definecolor{merlinBrownDark}{HTML}{B69B63}
\definecolor{merlinGreyLight}{HTML}{A7AFB3}
\definecolor{merlinGreyDark}{HTML}{C9CDD0}
\definecolor{merlinBlueLight}{HTML}{65ACD2}
\definecolor{merlinGreyLight}{HTML}{919A9F}

\usetikzlibrary{backgrounds,patterns}

\begin{tikzpicture}[
    x=0.48cm, y=0.48cm, % Change both values to resize the squares.
    axis label/.style={font=\sffamily\fontsize{7}{8}\selectfont, inner sep=0pt},
    region label/.style={font=\sffamily\bfseries\fontsize{10}{11}\selectfont,
                         text=black!65, rotate=45, inner sep=0pt}
]
    % Grid is drawn before the region labels; fills go on the background layer.
    \draw[step=1, black!65, line width=0.2pt] (0,0) grid (24,24);

    % Arguments: name, bottom, top, horizontal shift, light/dark colours,
    % and numbering direction (0 = normal, 1 = reversed).
    \newcommand{\merlinband}[7]{%
        \foreach \i in {0,...,4} {
            \pgfmathtruncatemacro{\leftedge}{max(0,5*\i+#4)}
            % Extend the last region to the right edge of the board.
            \pgfmathtruncatemacro{\rightedge}{\i==4 ? 24 : min(24,5*\i+#4+5)}
            \pgfmathtruncatemacro{\regionnumber}{#7==1 ? 5-\i : \i+1}
            \ifodd\i\relax
                \def\regioncolour{#6}
            \else
                \def\regioncolour{#5}
            \fi
            \begin{pgfonlayer}{background}
                \fill[\regioncolour] (\leftedge,#2) rectangle (\rightedge,#3);
            \end{pgfonlayer}
            \node[region label] at ({(\leftedge+\rightedge)/2},{(#2+#3)/2})
                {#1\ \regionnumber};
        }
    }

    % BLUE and BROWN boundaries are shifted one square left.
    \merlinband{YELLOW}{19}{24}{0}{merlinYellowLight}{merlinYellowDark}{0}
    \merlinband{BLUE}  {14}{19}{0}{merlinBlueLight}{merlinBlueDark}{0}
    \merlinband{RED}   {9}{14}{0}{merlinRedDark}{merlinRedLight}{0}
    \merlinband{BROWN} {4}{9}{0}{merlinBrownDark}{merlinBrownLight}{1}
    \merlinband{GREY}  {0}{4}{0}{merlinGreyDark}{merlinGreyLight}{0}

    % Continental slope: columns T, U, and V.
    \fill[
        pattern=north east lines,
        pattern color=black!70
    ] (17,0) rectangle (20,24);

    \draw[black!80, line width=0.6pt] (0,0) rectangle (24,24);

    % Row numbers outside the left edge: 24 at the top, 1 at the bottom.
    \foreach \row in {1,...,24}
        \node[axis label, anchor=east] at (-0.22,{\row-0.5}) {\row};

    % Exactly 24 columns, labelled as in the original board.
    \foreach \letter [count=\column from 0] in
        {A,B,C,D,E,F,G,H,J,K,L,M,N,P,Q,R,S,T,U,V,W,X,Y,Z}
        \node[axis label, anchor=north] at ({\column+0.5},-0.22) {\letter};
\end{tikzpicture}
\endgroup}%
        \hspace*{14mm}%
    }
    \caption{The MERLIN ASW game board. Columns Tango, Uniform, and
    Victor represent terrain that slopes to the left and affects
    detection probabilities.}
    \label{fig:board}
\end{figure}
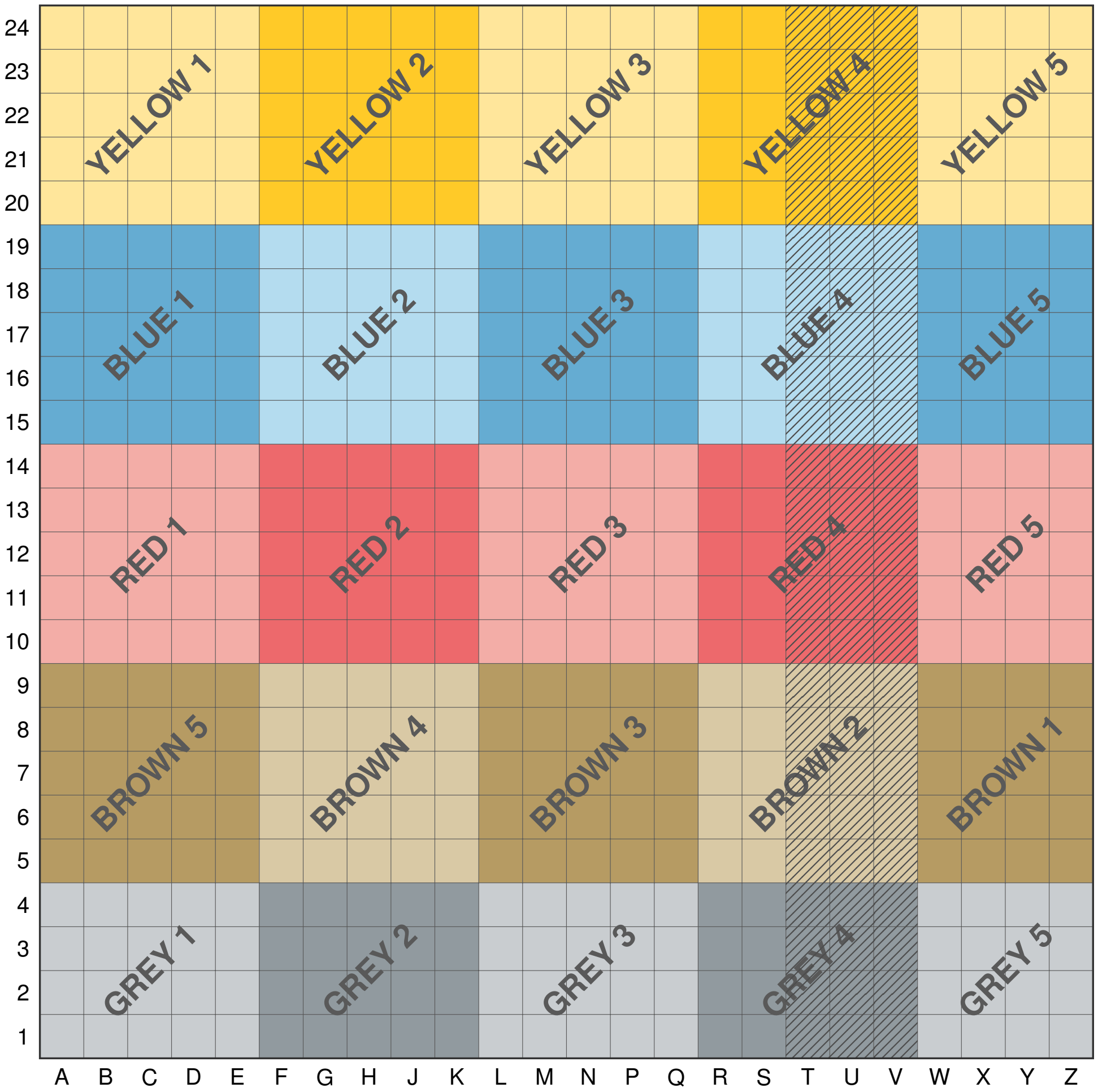

The game is played on a
$24 \times 24$ grid divided into colored zones
(\Cref{fig:board}). We distinguish a \emph{square}, which is a single
grid square, from a \emph{zone}, which is a named region of the board. The game consists of 24 rounds that corresponds to 20 minutes each, in total 8 hours of time. Each round starts with BLUE's turn followed by RED's turn.

\Cref{ss:units} presents the units and capabilities of both teams, leaving some details until later. \Cref{ss:dep} explains the deployment phase. \Cref{ss:actions} details capabilities and actions available each turn. \Cref{ss:obs} formalizes observations. \Cref{ss:comments} comments on the game rules. \Cref{ss:strat} exemplifies a basic high level game strategy in order to give the reader a sense of how play might look like. \Cref{ss:formal} provides a game-theoretic formulation of the game. \Cref{ss:complexity} discusses the complexity of this game in relation to other well-known board games.

%%%%%%%%%%%%%%%%%%%%%%%%%%%%%%%%%%%%%%%%%%%%%%%%%%%%%%%%%%%%%%%%%%%%%%%%%%%%%%%%%%%%%%%%%%%%%%%%%%%%%%%%%%%%%%%%%%%%

\subsection{Units and capabilities}\label{ss:units}

BLUE controls two Type~23 frigates and a Wave-class Royal Fleet Auxiliary (RFA) vessel. The Wave-class RFA is the MEU that needs to reach the end of the board. All ships are equipped with passive sonars. Each frigate has access to Low Frequency Active Sensor (LFAS) and Magazine Torpedo Launch System (MLTS) to be used up to twice per turn. The MTLS does \(0.5\) damage against RED units. BLUE controls two Merlin Mk2s and one Wildcat helicopter. The ships can host helicopters and a helicopter on deck can be rearmed and refueled. Frigates can host both Merlins and Wildcats (at most one at a time), while the MEU can only host Merlins (at msot one at a time). A helicopter on deck can launch into the air and a helicopter in the air can recover onto an eligible host ship. The Merlin are equipped with dip sonars. The Merlins and the Wildcat can attack targets with active sensor contact using Stingray torpedoes. The Stingray does \(0.5\) damage against RED units. Each helicopter can load at most two Stringrays, while each ship carries infinitely many for rearming. BLUE also deploys two Merchant vessels. These exist to provide background traffic and do not carry sensors or weapons. 

All five surface vessels have 1 health.

RED controls a Kilo SSK and an Akula SSN. Both submarines are equipped with passive sonars, active sonars, and a periscope. In order to use periscope, a submarine must be shallow. Whether the submarine can be shallow is decide by the WaterSpace Management (WSM) which consists of four rectangular region subdivided by one horizontal and one vertical line, and distinct choices of depths (shallow or deep) for each submarine per region. The WSM can be changed using communications (Comms) Broadcast if both submarines are shallow. The Kilo can also snort to recharge their batteries. The Kilo has access to ten torpedoes. The Akula has access to 15 torpedoes and 15 cruise missiles. The torpedo does 1 damage and the cruise missiles does \(0.5\) damage. RED also deploys five NonSubs. These are stationary seabed features are placed in order to confuse BLUE. 

The submarines have 1 health and the NonSubs have \(0.5\) health.

BLUE ships and RED submarines occupy half-square positions, for instance, the position of a frigate might be \((18.5, 6.5)\), \((18.5, 6)\), or \((18,6)\). All these three positions are considered to be inside the square at row 18 and column 6. The grid position in the 24 by 24 board of a unit is obtained by rounding down each coordinate. This is done to allow speeds slower than one square per turn. When the position of a unit is needed for the application of a capability, it always the grid position that is considered.

We summarize capabilities in \Cref{tab:units-capabilities}.

% Preamble: \usepackage{tabularray}

\begin{table}[t]
    \centering
    \small
    \begin{tblr}{
        width = \linewidth,
        colspec = {l l c X[l]},
        colsep = 4pt,
        rowsep = 2pt,
        vline{2-4} = {solid},
        hline{1,2,7,10} = {solid},
    }
        \textbf{Side} & \textbf{Unit} & \textbf{Count}
        & \textbf{Capabilities} \\

        \SetCell[r=5]{l,m} \textbf{BLUE}
        & Type~23 frigate & 2
        & \textbf{Passive sonar}, \textbf{LFAS}, and \textbf{MTLS} up to twice per turn.
          \textbf{Hosts} Merlins and Wildcat (at most one at a time), does \textbf{AF/BF} servicing, and \textbf{resupplies} helicopters. \\
        & Wave-class RFA & 1
        & \textbf{Passive sonar}. \textbf{Hosts} Merlins (at most one at a time), does \textbf{AF/BF} servicing, and \textbf{resupplies} helicopters. \\
        & Merlin Mk2 & 2
        & \textbf{Dipping sonar} and up to two \textbf{Stingray torpedoes} per helicopter. Can \textbf{launch} from a ship and \textbf{recover} onto a ship with no helicopter on deck. \\
        & Wildcat & 1
        & Up to two \textbf{Stingray torpedoes}. Can \textbf{launch} from a ship and \textbf{recover} onto a ship with no helicopter on deck. \\
        & Merchant vessel & 2
        & Background traffic without sensors or weapons. \\

        \SetCell[r=3]{l,m} \textbf{RED}
        & Kilo SSK & 1
        & \textbf{Passive sonar}, \textbf{active sonar}, \textbf{periscope},
          \textbf{Comms broadcast}, ten \textbf{torpedoes}, and \textbf{snorting}. \\
        & Akula SSN & 1
        & \textbf{Passive sonar}, \textbf{active sonar}, \textbf{periscope},
          \textbf{Comms broadcast}, 15 \textbf{torpedoes},
          and 15 \textbf{cruise missiles}. \\
        & NonSub & 5
        & Stationary seabed feature that can be mistaken for a submarine. \\
    \end{tblr}
    \caption{Units and capabilities in MERLIN. Counts give the number
    of units deployed. Ammunition quantities are per unit.}
    \label{tab:units-capabilities}
\end{table}

%%%%%%%%%%%%%%%%%%%%%%%%%%%%%%%%%%%%%%%%%%%%%%%%%%%%%%%%%%%%%%%%%%%%%%%%%%%%%%%%%%%%%%%%%%%%%%%%%%%%%%%%%%%%%%%%%%%%%%%%%%%%%%%%%%%%%%%%%%%%%%%%

\subsection{Deployment}\label{ss:dep}

Each game start with a \textit{deployment phase}, where units are placed. All units are placed in whole integer positions \((i,j)\) for integers $1\le i,j\le 24$. In particular, they do not start in half-square positions. 

\paragraph{BLUE deployment.}

BLUE places its vessels
in the yellow zones (rows 20-24) and assigns eligible hosts to each helicopter, where the helicopters starts on deck.

\paragraph{RED deployment.}

RED places its submarines in the grey zones (rows 1-4) and
places seabed features anywhere on the board. RED chooses an initial WSM.

%%
%%%%%%%%%%%%%%%%%%%%%%%%%%%%%%%%%%%%%%%%%%%%%%%%%%%%%%%%%%%%%%%%%%%%%%%%%%%%%%%%%%%%%%%%%

\subsection{Actions}\label{ss:actions}

After deployment, the \textit{action phase} follows. During the action phase, each round start with BLUE's turn and is followed by RED's turn. We describe the action available to both teams. The actions of each team is sequential. BLUE first chooses which unit to act, and then what the action should be. Next, BLUE chooses the next unit to act, and chooses the action for that unit, and so on, until all actions are exhausted or BLUE decides to end the turn. The same holds for RED.

\paragraph{BLUE actions.}

%% Passive sonar

At the start of the turn, unless it is round 1, BLUE recieves a passive sonar report. If the Akula traveled at 2 sqs per turn last round, then BLUE is notified of the column of where the Akula moved from if it is an odd round, or its row if it is an even round.  

A frigate can activate LFAS at most at speed 1/2 sqs per turn after spending one round stabilizing the sonar at most at that
speed. The position of the frigate using LFAS is announced to RED. The search is done in an area of 7 by 7 squares, centered at the frigate, minus the square of the frigate and the four corner squares. Within this area, LFAS detects a stationary contact with probability \(0.4\) and a submarine that moved on the preceding RED turn with
probability \(0.8\). A separate roll is made for each RED unit in that area. A detection is reported as a possible submarine (PosSub) as the LFAS cannot distinguish between NonSubs and submarines.

A frigate can attack an active sonar contact from the LFAS or a helicopter dip (InfoTac) with MTLS up to twice per turn. MTLS requires that the target is within a 3 by 3 area centered at the frigate. BLUE announces the sonar contact that MTLS targets. The hit probability is \(0.3\) and does \(0.5\) damage against submarines and NonSubs. RED makes no post-attack report, i.e. BLUE is not informed whether it hit.

Helicopters start deck alert and can remain deck alert for up to
12 rounds before requiring one round of AF/BF servicing. The launch of a helicopter that has not successfully launched during the game succeeds with probability \(0.6\). On failure, the
aircraft is unavailable for one, three, or six rounds with conditional
probabilities \(0.7\), \(0.2\), and \(0.1\), respectively. A helicopter that has previously successfully launched keep its rotors running and can launch again requiring no roll. A helicopter can carry at most two Stingray torpedoes, and the amount is chosen at launch.

A Merlin has an endurance of ten, eight, or six rounds when
carrying zero, one, or two Stingrays, respectively. A Wildcat has an endurance of six, five, or four rounds, when carrying zero, one, or two Stingrays. Resupplying takes two rounds for a Merlin
and one round for a Wildcat. 

Each helicopter has a budget of seven each BLUE turn. Moving one square costs one point. A Merlin spends three points per sonar dip. For instance, a Merlin can move four squares and dip once during a turn, or dip twice and move at most one square of movement between dips. BLUE
announces the dip square to RED. A fresh dip detects each contact with
probability \(1\) in the dip square itself and \(0.5\) in any of the eight
adjacent squares. A separate roll is made for each RED unit. Detections are reported as PosSubs.

If a Merlin detects a PosSub, it can stay in the dip and use a second dip costing another three points to attempt reclassification. A reclassification dip is announced to RED. For each PosSub, there is a 60 \% probability to reclassify correctly as either NonSub or Sub. If a Merlin ends the BLUE turn in a dip, it can continue with a reclassification dip in the following round. Doing so costs three points and BLUE detects the current squares
of previously detected contacts still within the original
\(3\times3\) search area and which contacts have left the area. A contact that has changed squares is
identified as a submarine directly. For each PosSub still in its original
square, the reclassification roll succeeds with probability \(0.6\). Contacts
outside the area are lost. The Merlin can choose to instead start a fresh dip in
the same square to search for new contacts.

A Merlin can do a Stingray attack an active sonar contact in its dip square (HoverTac) up to twice per turn. Doing so does not cost any points. An airborne Merlin or Wildcat can attack another unit's active contact by LFAS or helicopter dip in the square directly below it (InfoTac). BLUE announces the attack and the sonar contact that is targetted. To be precise, both MLTS and helicopter attacks require an active LFAS or helicopter dip contact. A successful Stingray attack does \(0.5\) damage. RED makes no post-attack report, i.e. BLUE is not informed whether it hit.

Merchant vessels move constantly at speed 1 sq per turn and move in the downward direction. No action is taken for them.

BLUE ends its turn by choosing speeds and directions for each of its ships. The frigates can move at 0, 1/2, 1, or 2 squares (sqs) per turn. (This corresponds to 0, 7.5, 15, 30 knots, respectively.) A frigate that used LFAS this turn can not go faster than 1/2 sqs per turn. The MEU can move at 0, 1/2, 1, or 2 sqs per turn. All units, BLUE and RED, can travel in one out of eigth directions: up, up right, right, down right, down, down left, left, and up left. Each helicopter moves at 105 knots (7 sqs per turn). The merchant vessels move at constant speed 1 sq per turn in the downward direction (speeds and direction are not chosen). At the end of the round, the submarines move according to the speeds and directions.

Frigate, MEU, Merlin, and Wildcat actions are summarized in~\Cref{tab:actions-frigate,tab:actions-rfa,tab:actions-merlin,tab:actions-wildcat}.

\paragraph{RED actions.}

At the start of the turn, RED recieves a passive sonar report. If a BLUE surface vessel moves at or above its detectable speed, then RED is notified of the column of where the vessel moved from if it is an odd round, or its row if it is an even round. The detectable speed for frigates, MEU, and merchant vessels is 2 sqs per turn, 1 sq per turn, and 1 sq per turn, respectively. Since the speed of the merchant vessel is constant, this means that it always travels at detectable speed.

An active sonar search succeeds with probability \(0.8\) and if successful reveals the exact squares of all surface ships in the submarine's zone. The type of surface vessel is not given. The use of the active sonar and the zone of the submarine is announced to BLUE.

A periscope search requires the
submarine to be shallow and that it raises its mast. The use of the periscope and the zone of the submarine is announced to BLUE. With probability \(0.4\), RED learns the exact cells and types of
all BLUE surface vessels in that zone.

Either submarine can fire up to two torpedoes per turn and
can target an active sensor contact within \(3\times3\) area centered on its own
cell or any cell within that area without an active sensor contact. If no prior sensor detection is used, the roll is successful, and there are multiple BLUE surface vessels in the square, the target is randomized. RED announces the active contact target or targeted
cell, and each torpedo has a hit probability of \(0.7\). No post attack report is made by BLUE.

The Akula can fire up to six cruise missiles per turn. The missile targeting area extends
up to six cells from the Akula and fits within a \(13\times13\)
square centered on it. RED announces the zone of the submarine and the active contact target or targeted cell, and each missile has a hit probability of
\(0.3\). If no prior sensor detection is used, the same rule as for torpedoes applies. When the Akula launches a cruise missile, BLUE can roll for
SLAMEYE detection if a Merlin or Wildcat is in the same colored
zone as the Akula. With probability \(0.5\), RED reveals the
Akula's exact square to BLUE.

The NonSubs remain in their deployment cells and
take no actions after deployment.

RED ends its turn by choosing direction and speed for each submarine. The Kilo can move at 0, 1/2, or 1 squares per turn. The Akula can move at 0, 1/2, 1, or 2 squares per turn. The eight directions are the same as for BLUE's surface vessels. If the Kilo moves at 1 sq per turn, it depletes its battery by one third. At the end of the round, the submarines move according to the speeds and directions.

The Kilo can recharge its battery by 10 \% per turn by raising its mast and snorting. 

At the end of the turn, RED can also update its WSM by comms broadcast while the two submarines are shallow. This requires both submarines to raise their masts. The Kilo and Akula immediately adopt the depths
specified by the new plan. 

If a submarine has raised its mast, meaning it has either snorted, used periscope, or done comms broadcast, it is subject to helicopter detection. Each submarine with mast raised announces its zone, and for each helicopter in the zone, it rolls for riser detection: $0.5$ probability of detecting the exact square of known sub. The roll is done independently for each helicopter in the zone and each RED unit. BLUE learns that the contact is a
submarine, while its class remains unknown.

Kilo and Akula actions are summarized in~\Cref{tab:actions-kilo,tab:actions-akula}.

%%

%%%%%%%%%%%%%%%%%%%%%%%%%%%%%%%%%%%%%%%%%%%%%%%%%%%%%%%%%%%%%%%%%%%%%%%%%%%%%%%%%%%%%%%%%%%%%%%%%%%%%%%%%%%%%%%%%%%%%%%%%

\subsection{Observations}\label{ss:obs}
Each player observes the game state of its own units, including
their positions and the status variables that govern their available
actions. Opposing units are hidden and are observed through sensor
reports and announcements. A passive sonar report gives the row or
column of the square from which a unit moved, alternating by round.
An announcement may reveal a colored zone, while a successful search
may reveal an exact square. Reports also vary in what they reveal
about a contact's identity. For example, RED's active sonar reveals
the squares of detected ships, while a successful periscope search
also reveals their types. BLUE's sonar detections may initially
identify a contact as a PosSub.

%%%%%%%%%%%%%%%%%%%%%%%%%%%%%%%%%%%%%%%%%%%%%%%%%%%%%%%%%%%%%%%%%%%%%%%%%%%%%%%%%%%%%%%%%%%%%%%%%%%%%%%%%%%%%%%%%%%%%%%%%%%%%%%%%%%%%%%%%%%%%%%%

\subsection{Comments on the rules}\label{ss:comments}

Actions are made sequentially. This means that the Wildcat can move seven squares before the first Merlin starts moving, or they could alternate. Another approach would to have the helicopters move simultaneously, all three using one budget point at a time. 

In order to make the game playable as a board game, BLUE must announce to RED where there is a helicopter dip and where there is an LFAS search, although in a real world scenario, this information might not be announced to or gathered by RED.  

For helicopter dip and LFAS detection, individual rolls are done for the RED units. Although, for RED active sonar and periscope there is just one roll that covers all BLUE units. This rule is an artifact of the fact that the game was implemented to train helicopter personnel, meaning that BLUE sensor dynamics are of greater importance.

As stated, a helicopter that has recovered does not need to roll for relaunch. This means that a strong agent should learn to successfully launch the helicopters as soon as possible even if they recover immediately.

%%%%%%%%%%%%%%%%%%%%%%%%%%%%%%%%%%%%%%%%%%%%%%%%%%%%%%%%%%%%%%%%%%%%%%%%%%%%%%%%%%%%%%%%%%%%%%%%%%%%%%%%%%%%%%%%%%%%%%%%%%%%%%%%%%%%%%%%%%%%%%%%

\subsection{High-level strategy}\label{ss:strat}

To build intuition for MERLIN, we outline the strategic
considerations for each side at different stages of the game.

\paragraph{Early game.}
BLUE must advance the MEU towards row~1 fast enough to reach it
within 24 rounds. The MEU will therefore typically move at one
square per turn, generating passive sonar reports for RED. Merchant
vessels also generate reports each round, as do frigates traveling
at two squares per turn. BLUE can make the MEU harder to distinguish
by moving it like a merchant vessel and using the frigates to
generate additional reports.

RED must infer which reported rows and columns are most likely
to correspond to the MEU and position its submarines accordingly.

\paragraph{Midgame.}
BLUE can use helicopter dips and LFAS to search for submarines
and NonSubs. Detecting a submarine can enable an attack with
MTLS or Stingray torpedoes. Using active sensors, however, also
reveals information about BLUE's units to RED.

RED can use periscopes and active sonar to locate BLUE's surface
vessels. This information can help RED target frigates and the MEU
with torpedoes or cruise missiles. These actions can also expose RED:
raising a mast creates a risk of riser detection, and launching a
cruise missile can trigger SLAMEYE detection.

\paragraph{Endgame.}
BLUE may spread its helicopters and frigates near the grey zones
to search for submarines and identify a route for the MEU to
reach row~1.

RED may position its submarines in the grey zones to detect and
intercept the MEU before it reaches row~1.

%%%%%%%%%%%%%%%%%%%%%%%%%%%%%%%%%%%%%%%%%%%%%%%%%%%%%%%%%%%%%%%%%%%%%%%%%%%%%%%%%%%%%%%%%%%%%%%%%%%%%%%%%%%%%%%%%%%%%%%%%%%%%%%%%%%%%%%%%%%%%%%%

\subsection{Formal formulation}\label{ss:formal}
\label{sec:formal-formulation}

MERLIN is a finite-horizon, turn-based, partially observable
stochastic game between teams BLUE and RED. The game begins with a deployment
phase, followed by the action phase which consists of at most 24 rounds. Each round start with the BLUE turn followed by the RED turn. We index decision points by \(t\). 

\paragraph{State and transitions.}
The state \(s_t\) records the phase, the player to act, round,
the positions of all units, and the variables needed
to determine legal actions and resolve their outcomes. These
include frigates' last round speeds (for the LFAS mask), active sensor contacts, aircraft status, ammunition, endurance, and turn budget, Kilo battery charge and remaining submarine ammunition. At decision point \(t\), the acting
player chooses a legal action \(a_t\). The transition kernel
\begin{align}
    P(s_{t+1}, o_{t+1}^{\mathrm{BLUE}}, o_{t+1}^{\mathrm{RED}}
      \mid s_t, a_t)
\end{align}
gives the joint distribution of the next state and the observations
delivered to each player. It accounts for random outcomes
such as sensor detections, launch failures, and weapon hits.

\paragraph{Information and policies.}
Each player observes the state of its own units and receives the
reports and announcements specified by the game rules. A report
may reveal a row or column, a colored zone or an exact square.
Some reports also reveal the unit type or contact classification.
Let \(h_t^i\) denote the history of observations received and
actions taken by player \(i\) before decision point \(t\). A policy
\(\pi_i(a_t \mid h_t^i)\) specifies a distribution over that
player's legal actions given its history. 

\paragraph{Objective.}
BLUE wins if the MEU reaches the designated goal row within
the round limit. RED wins otherwise. We assign terminal payoff \(+1\) to BLUE for a BLUE win
and \(-1\) for a RED win. RED receives the opposite payoff, making
the game zero-sum. BLUE seeks to maximize the expected terminal
payoff, and RED seeks to minimize it.

%%%%%%%%%%%%%%%%%%%%%%%%%%%%%%%%%%%%%%%%%%%%%%%%%%%%%%%%%%%%%%%%%%%%%%%%%%%%%%%%%%%%%%%%%%%%%%%%%%%%%%%%%%%%%%%%%%%%%%%%%%%%%%%%%%%%%%%%%%%%%%%%

\subsection{Complexity}\label{ss:complexity}

We derive a lower bound on the size of the MERLIN game tree by
counting both sides' movement histories over the first 23 rounds.
We count only histories in which the MEU can still reach row~1 by
the end of round~24. The same construction gives a separate lower
bound on the number of BLUE information sets under perfect recall.

%%%%%%%%%%%%%%%%%%%%%%%%%%%%%%%%%%%%%%%%%%%%%%

\paragraph{BLUE deployment.}
Each BLUE surface vessel can start in any of the \(5\times24=120\)
squares in rows~20--24, and multiple vessels may share a square.
The two merchant vessels are interchangeable, giving
\(\binom{121}{2}=7{,}260\) unordered pairs of starting squares.
The two frigates are distinguished by the helicopters they host.
One carries the Wildcat and the other a Merlin, with the second
Merlin aboard the MEU. Choosing the starting squares of these
three ships therefore gives \(120^3\) possibilities. In total,
BLUE has
\begin{align}
    120^3\binom{121}{2}=12{,}545{,}280{,}000
\end{align}
distinct deployments.

\paragraph{RED deployment.}

The Kilo and Akula can each start in any of the \(4\times24=96\)
squares in rows~1--4. Their classes distinguish them, giving
\(96^2\) ordered pairs of starting squares. The five NonSubs are
interchangeable and can occupy any of the 576 squares on the board.
They may share squares with one another and with submarines, giving
\(\binom{576+5-1}{5}=\binom{580}{5}\) placements.

RED also chooses its initial WSM. Each divider has
23 interior positions and one outside position. In each nonempty
region, RED chooses which submarine is shallow, with the other
assigned deep. If both dividers are interior, there are four regions.
If exactly one is interior, there are two regions. If both are
outside, there is one region. The number of distinct plans is thus
\begin{align}
    W = 23^2\,2^4 + 2\cdot23\,2^2 + 2
      = 8{,}650.
\end{align}
Combining the submarine positions, NonSub placements, and waterspace
plans gives
\begin{align}
    D_{\mathrm{RED}}
    = 96^2\binom{580}{5}W
    = 42{,}855{,}840{,}773{,}023{,}334{,}400.
\end{align}

%%%%%%%%%%%%%%%%%%%%%%%%%%%%%%%%%%%%%%%%%%%%%%
\paragraph{BLUE movement histories.}
Keep the helicopters aboard and let the MEU and each frigate move
one square per round. Let \(D\) be the set of BLUE starting squares
and \(N(s)\) the squares orthogonally or diagonally adjacent to
square \(s\). The number \(p_t(s)\) of paths ending at \(s\) after
\(t\) moves satisfies
\begin{align}
    p_0(s)=\mathbf{1}_{\{s\in D\}},
    \qquad
    p_t(s)=\mathbf{1}_{\{s\in A_t\}}
           \sum_{u\in N(s)}p_{t-1}(u),
\end{align}
where \(A_t\) is the set of permitted destination squares. For each
frigate, \(A_t\) is the full board. For the MEU, we count only
squares whose row \(r\) satisfies \(2\leq r\leq 25-t\). The lower
limit ensures that the MEU has yet to reach its goal. The upper
limit ensures that it can cover the remaining \(r-1\) squares in
the \(24-t\) rounds available at one square per round. In
particular, the MEU reaches the start of round~24 in row~2.

Summing \(p_{23}(s)\) over the board gives
\(F\approx2.702\times10^{22}\) paths for each frigate and
\(M\approx3.969\times10^{16}\) paths for the MEU. These counts
already include the ships' starting squares. Each merchant vessel
follows its prescribed route after deployment, so the number of
BLUE deployment and movement histories in this construction is
\begin{align}
    H_{\mathrm{BLUE}}=\binom{121}{2}MF^2
    \approx 2.10\times10^{65}.
\end{align}
Under perfect recall, BLUE remembers its deployment and its own
moves. These histories therefore give at least \(H_{\mathrm{BLUE}}\)
distinct BLUE information sets at the start of its turn in round~24.

%%%%%%%%%%%%%%%%%%%%%%%%%%%%%%%%%%%%%%%%%%%%%%

\paragraph{RED movement histories.}
Fix one legal RED deployment and WSM under which each
submarine can traverse the board at its assigned depth. Let the
Akula move one square per round and the Kilo one square every two
rounds. The latter speed avoids battery expenditure. Over the first
23 rounds, we count 23 Akula moves and 11 Kilo moves, fixing any
additional movement choice. Both sides refrain from engagements, so
RED's choice of paths leaves every BLUE history above feasible.

Let \(q_t(s)\) count the paths of \(t\) moves \emph{starting} at
square \(s\). Then \(q_0(s)=1\) and
\begin{align}
    q_{t+1}(s)=\sum_{u\in N(s)}q_t(u).
\end{align}
Taking the minimum over starting squares gives
\begin{align}
    \min_s q_{23}(s)=20{,}782{,}807{,}250{,}217{,}463{,}750,
    \qquad
    \min_s q_{11}(s)=602{,}215{,}614.
\end{align}
Their product gives at least \(1.25\times10^{28}\) RED movement
histories from the fixed deployment. Each can be paired with every
BLUE history in the construction. Thus, at the start of round~24
alone, the MERLIN game tree contains at least
\begin{align}
    H_{\mathrm{BLUE}}\,
    \bigl(\min_s q_{23}(s)\bigr)
    \bigl(\min_s q_{11}(s)\bigr)
    \approx 2.63\times10^{93}
\end{align}
distinct nodes. RED's hidden movements distinguish game-tree nodes
even when they produce identical observations for BLUE.

%%%%%%%%%%%%%%%%%%%%%%%%%%%%%%%%%%%%%%%%%%%%%%

\paragraph{Comparison with other games.}
Johanson reports approximately \(3.19\times10^{14}\) information
sets in heads-up limit Texas hold'em and \(6.38\times10^{161}\) in
the heads-up no-limit ACPC variant with 200-big-blind stacks, summed
across both players in each game~\cite{johanson2013measuring}.
The MERLIN lower bound of \(2.10\times10^{65}\) information sets
for BLUE alone exceeds the total count for the limit variant.
For chess, Shannon estimated approximately \(10^{120}\) move
sequences for a typical game of 40 moves per
player~\cite{shannon1950xxii}. For Stratego, Perolat et al.\ report
a game tree on the order of \(10^{535}\)
nodes~\cite{perolat2022mastering}. The Stratego figure estimates
the size of the full tree. The MERLIN bound of \(2.63\times10^{93}\)
counts only movement histories from a single RED deployment that
reach the start of round~24 with the MEU still able to reach its goal.
\section{Baseline methods}\label{s:methods}

We train and evaluate two baseline methods for MERLIN. The first uses Proximal
Policy Optimization (PPO)~\cite{schulman2017proximal} with a Convolutional Neural
Network (CNN) encoder for the board and a MultiLayer Perceptron (MLP) for numerical
observations. The second uses a transformer architecture inspired by
Ataraxos~\cite{sokota2026scalable}, trained with a regularized variant of PPO. In this initial report, we do not train a belief model or do test time search as in the Ataraxos paper. Both
methods train separate BLUE and RED policies through self-play. Each side has two
actor--critic networks: a deployment network, which determines the initial
positions, and an action network, which plays from those positions.

\begin{figure}[t]
\centering
\definecolor{archline}{rgb}{0.35,0.35,0.35}
\definecolor{archin}{rgb}{0.94,0.94,0.94}
\definecolor{archenc}{rgb}{0.81,0.88,0.95}
\definecolor{archpol}{rgb}{0.98,0.87,0.75}
\definecolor{archval}{rgb}{0.83,0.92,0.81}
\definecolor{archsum}{rgb}{0.88,0.54,0.18}
% Policy and value heads: \archheads{panel}{x}
\newcommand{\archheads}[2]{%
  \node[box, fill=archpol, minimum width=2.3cm, minimum height=1.2cm] (#1p) at (#2,0.55) {};
  \node[anchor=north] at (#1p.north) {Policy heads};
  \foreach \dx/\t [count=\i] in {-0.81/{$a_1$}, -0.27/{$a_2$}, 0.27/{$\cdots$}, 0.81/{$a_K$}}
    \node[inner sep=1pt] (#1a\i) at (#2+\dx,0.25) {\t};
  \foreach \i/\j in {1/2, 2/3, 3/4}
    \draw[flow, -{Stealth[length=2.5pt]}] (#1a\i) -- (#1a\j);
  \node[box, fill=archval, minimum width=2.3cm] (#1v) at (#2,-0.6) {Value head};
  \draw[flow] (#1s.east |- #1p.west) -- (#1p.west);
  \draw[flow] (#1s.east |- #1v.west) -- (#1v.west);
}
\begin{tikzpicture}[
  font=\footnotesize,
  box/.style={draw=archline, rounded corners=1.5pt, inner sep=2pt, minimum height=0.56cm, align=center},
  inbox/.style={box, fill=archin, minimum width=2.1cm},
  enc/.style={box, fill=archenc, minimum width=0.85cm},
  tall/.style={box, fill=archenc, minimum width=0.62cm},
  tok/.style={draw=archline, minimum size=0.15cm, inner sep=0pt},
  flow/.style={draw=archline, -{Stealth[length=3.5pt]}},
  ptitle/.style={anchor=west, inner sep=0pt, font=\footnotesize\bfseries}
]
% (a) CNN deployment network
\begin{scope}[yshift=-4.1cm]
  \node[ptitle] at (0,1.9) {(c) CNN: deployment network};
  \node[tall, minimum height=2.16cm] (cs) at (3.8,0) {\rotatebox{90}{MLP}};
  \foreach \y/\i [count=\n] in {0.55/Placements, -0.6/Next unit} {
    \node[inbox] (ci\n) at (1.05,\y) {\i};
    \draw[flow] (ci\n) -- (ci\n -| cs.west);
  }
  \archheads{c}{5.55}
\end{scope}
% (b) Transformer deployment network
\begin{scope}[xshift=7.2cm, yshift=-4.1cm]
  \node[ptitle] at (0,1.9) {(d) Transformer: deployment network};
  \node[tall, minimum height=2.96cm] (ds) at (3.35,0) {\rotatebox{90}{Transformer encoder}};
  \foreach \y/\i/\c [count=\n] in {1.2/Summary/archsum, 0.4/Unit 1/archenc, -1.2/Unit $U$/archenc} {
    \node[inbox] (di\n) at (1.05,\y) {\i};
    \draw[flow] (di\n) -- (di\n -| ds.west);
    \node[tok, fill=\c] at (2.35,\y) {};
  }
  \node at (1.05,-0.32) {$\vdots$};
  \archheads{d}{5.5}
\end{scope}
% (c) CNN action network
\begin{scope}
  \node[ptitle] at (0,1.9) {(a) CNN: action network};
  \node[tall, minimum height=2.16cm] (as) at (3.8,0) {\rotatebox{90}{Shared layer}};
  \foreach \y/\i/\e [count=\n] in {0.8/Board/CNN, 0/Numerical/MLP, -0.8/History/GRU} {
    \node[inbox] (ai\n) at (1.05,\y) {\i};
    \node[enc] (ae\n) at (2.8,\y) {\e};
    \draw[flow] (ai\n) -- (ae\n);
    \draw[flow] (ae\n) -- (ae\n -| as.west);
  }
  \archheads{a}{5.55}
\end{scope}
% (d) Transformer action network
\begin{scope}[xshift=7.2cm]
  \node[ptitle] at (0,1.9) {(b) Transformer: action network};
  \node[tall, minimum height=2.96cm] (bs) at (3.35,0) {\rotatebox{90}{Transformer encoder}};
  \foreach \y/\i/\k/\c [count=\n] in {1.2/Summary/1/archsum, 0.4/Board patches/3/archenc,
                                      -0.4/Numerical/1/archenc, -1.2/Past decisions/3/archenc} {
    \node[inbox] (bi\n) at (1.05,\y) {\i};
    \draw[flow] (bi\n) -- (bi\n -| bs.west);
    \foreach \j in {1,...,\k} \node[tok, fill=\c] at (2.17+0.18*\j,\y) {};
  }
  \archheads{b}{5.5}
\end{scope}
\end{tikzpicture}
\caption{Network architectures. Each choice $a_k$ is conditioned on the previous
choices. Small squares are transformer tokens, with the learned summary token in
orange. The heads receive the output of the summary token and, in (d), also that of
the unit to be placed next.}
\label{fig:architectures}
\end{figure}
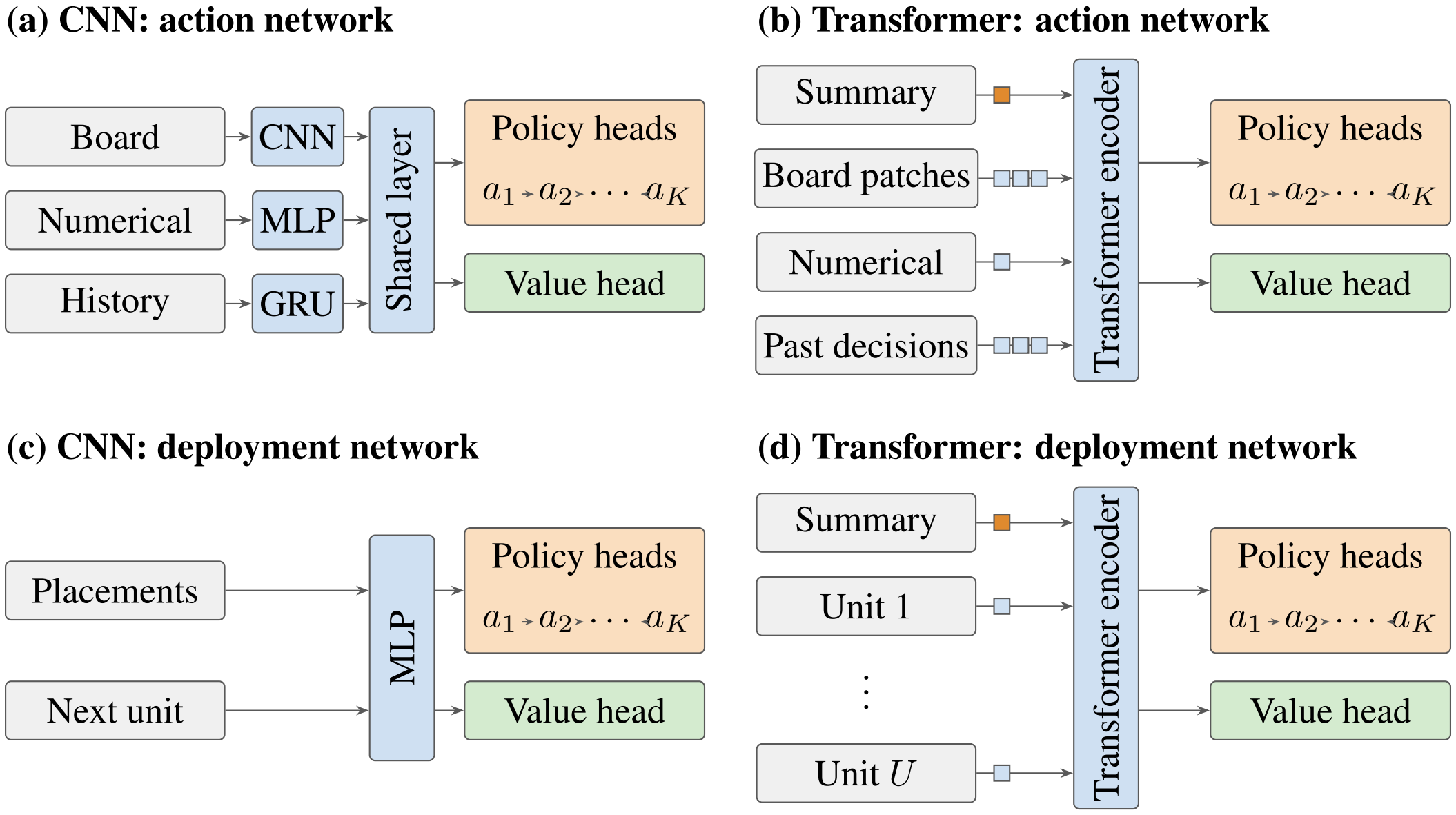

The architectures are illustrated in~\Cref{fig:architectures}.

%%%%%%%%%%%%%%%%%%%%%%%%%%%%%%%%%%%%%%%%%%%%%%%%%%%%%%%%%%%%%%%%%%%%

\paragraph{Policy and value outputs.}
In both methods, an action $a = (a_1, \dots, a_K)$ is a sequence of choices, such as
the unit, the type of action and its target. The policy is autoregressive,
\begin{equation}
  \pi(a \mid o, h) = \prod_{k=1}^{K} \pi(a_k \mid o, h, a_1, \dots, a_{k-1}),
\end{equation}
where $o$ is the current observation and $h$ the history. Each choice has its own MLP
head, and illegal choices are masked. A further MLP head predicts a scalar value. The
deployment networks use the same output structure, without a history, and place one
unit at a time.

%%%%%%%%%%%%%%%%%%%%%%%%%%%%%%%%%%%%%%%%%%%%%%%%%%%%%%%%%%%%%%%%%%%%

\paragraph{CNN architecture.} The deployment network is an
MLP that takes the placements made so far and the unit to be placed next. The action network encodes the board with a CNN and the numerical observations with
an MLP. A Gated Recurrent Unit (GRU) encodes previous observations and actions.
The three outputs are concatenated and passed through a fully connected layer,
whose output is shared by the policy and value heads.

%%%%%%%%%%%%%%%%%%%%%%%%%%%%%%%%%%%%%%%%%%%%%%%%%%%%%%%%%%%%%%%%%%%%

\paragraph{Transformer architecture.}
Both the deployment and action networks are encoder-only transformers with learned absolute positional
embeddings. The input tokens of the action network represent $4 \times 4$ patches of
the board, the numerical observations, and each of the last eight decisions. An
additional learned token aggregates this information, and its output is passed to the
policy and value heads. The deployment network uses one token per unit, which encodes
the unit's identity and, once placed, its position.

\paragraph{Training.}
Both methods use PPO~\cite{schulman2017proximal} with clipped policy and value losses
and Generalised Advantage Estimation (GAE)~\cite{schulman2015high}. Discounting is
applied once per round rather than once per decision. At the end of a game, the winner
receives a reward of $+1$ and the loser $-1$. To discourage needless actions, each
optional unit action also has a small cost, such that using every action available in
a turn costs 0.01. This cost is added to the opponent's reward, which keeps the game
zero-sum. Each update makes several passes over the collected games and stops early
once the approximate KL divergence to the rollout policy exceeds a threshold.

The PPO baseline adds an entropy bonus to the loss. The transformer variant instead
follows Ataraxos and adds two KL penalties to the action network's loss,
\begin{equation}
  \mathcal{L} = \mathcal{L}_{\mathrm{PPO}}
  + \frac{\eta}{n^{\kappa}}\,\mathrm{KL}(\pi \,\|\, \mu)
  + \alpha\,\mathrm{KL}(\pi \,\|\, \pi_{\mathrm{data}}),
\end{equation}
where $n$ is the training epoch, $\mu$ chooses uniformly among the legal options of
each choice, and $\pi_{\mathrm{data}}$ is the policy that played the collected games.
The first penalty, called the magnet, takes the place of the entropy bonus, and its
weight decreases during training. The second limits how far each update moves the
policy. The deployment network uses the same magnet penalty with its own coefficient.
Each update of the action network uses only the 25\% of decisions with the largest
absolute advantage, and only if that advantage is at least 0.01. All coefficients are
given in Table~\ref{tab:hyperparameters}. Unlike Ataraxos, we do not use a belief
network or test-time search.

Network sizes are given in
Tables~\ref{tab:cnn-networks} and~\ref{tab:transformer-networks}.

\section{Experimental protocol}
\label{s:exp}

We evaluate the PPO baseline and the Ataraxos variant using the same protocol. For
each method, we tune hyperparameters with population-based training, train BLUE and
RED in self-play, and evaluate the resulting policies against frozen opponents.

The environment and both methods are implemented in JAX~\cite{jax2018github}, with
networks in Flax, which allows many games to be simulated in parallel on the GPU. We
use a single NVIDIA GeForce RTX~4090 GPU with 24~GB of memory. Each self-play run
takes between 24 and 48 hours. Network sizes are given in
\Cref{tab:cnn-networks,tab:transformer-networks}, and training hyperparameters in
\Cref{tab:hyperparameters}.

Evaluation games that do not finish within 1{,}440 decisions are excluded from win
rates, unless stated otherwise.

Using the selected hyperparameters, we train BLUE and RED from scratch in self-play
for 4{,}000 epochs with 256 parallel games. For each of the two methods, we train one policy pair from scratch
for 4{,}000 self-play epochs, collecting rollouts from 256 parallel
games per epoch.
Epochs \(100\), \(500\), \(1{,}000\), \(2{,}000\) and \(4{,}000\) serve as reference checkpoints.

%%%%%%%%%%%%%%%%%%%%%%%%%%%%%%%%%%%%%%%%%%%%%%%%%%%%%%%%%%%%%%%%%%%%%%%%%%%%%%%%%%%%%%%%%%%%%%%%%%%%%%%%%%%%%%%%%%%%%%%%%%%%%%%%%%

\subsection{Population-based parameter search}
We use population-based training
(PBT)~\cite{jaderberg2017population,jaderberg2019human} to tune four
hyperparameters for each method. Since BLUE and RED play different roles, each side
has its own action-network learning rate and regularization coefficient. For the PPO
baseline, the latter is the entropy coefficient. For the Ataraxos variant, it is the
magnet coefficient, which weights a KL penalty towards a uniform policy. The initial
learning rate is \(3\times10^{-5}\) for both sides. The initial entropy coefficients
are \(0.02\) for BLUE and \(0.02\) for RED, and the initial magnet coefficient is
\(0.05\) for both.

The population has eight members and is trained for ten generations of 50 epochs,
with 32 parallel games per member. One member starts from the initial values. For the
others, each value is multiplied by \(2^u\), with \(u\) drawn uniformly from
\([-1,1]\).

After each generation, each member's BLUE and RED policies play 128 games against
each opposing policy in a pool. The pool contains the other members, the untrained
policies and the best members of up to three previous generations. RED also plays a
scripted BLUE that moves its ships north at full speed. A member's score is the lower
of its mean BLUE and RED win rates, so a strong side cannot hide a weak one. Ties are
broken by the mean of the two.

Each of the two lowest-scoring members is then replaced by a copy of one of the two
highest-scoring members, chosen at random. The copy includes the network weights, and
each hyperparameter is multiplied by \(0.8\) or \(1.25\) at random, staying within a
factor of four of its initial value. We select the hyperparameters of the
highest-scoring member in the final generation.

\subsection{Approximate best-response evaluation}
\label{s:best-response}

At each reference checkpoint, we measure how much either side can improve against its
frozen self-play opponent. We continue training one side for 200 epochs while the
other stays fixed, and repeat this for the other side.

The approximate best-response gain is the change in the responding side's win rate
relative to the original pairing. Both pairings are evaluated over 128 games with the same random seeds. A
small gain means that the response training found little improvement within its
budget, but does not guarantee that the policy cannot be exploited.

\subsection{Cross-play}

For each method and side, we evaluate the five reference policies against opposing
policies from every 100th epoch, starting with the untrained policy. Each pairing is
played for 128 games. We plot the win rate against the opponent's training epoch, with
one curve per reference policy. This shows whether later checkpoints perform better
against a range of opponents.

Further, at epochs \(100, 200, 500, 2{,}000\) and \(4{,}000\), we evaluate all four pairings of
the two methods as BLUE and RED over 1{,}024 games each. We report BLUE's win rate with
a 95\% confidence interval. We also report each method's win rate over the two pairings
in which the methods face each other, so that each method plays both sides.

%%%%%%%%%%%%%%%%%%%%%%%%%%%%%%%%%%%%%%%%%%%%%%%%%%%%%%%%%%%%%%%%%%%%%%%%%%%%%%%%%%%%%%%%%%%%%%%%%%%%%%%%%%%%%%%%%%%%%%%%%%%%%%%%%%%%%%%%%%

\section{Results}\label{s:results}

%%%%%%%%%%%%%%%%%%%%%%%%%%%%%%%%%%%%%%%%%%%%%%%%%%%%%%%%%%%%%%%%%%%%%%%%%%%%%%%%%%%

% Generated file: do not edit; it is overwritten by the next run.
% Population run: /home/felix-rydell/Desktop/Code and Programs/GIT/Ubåtsjakt/projekt-merlin/runs/pbt/y26_w48/04_Friday/007
% Best after generation 10.
% Use: \input{this file} and
%   \newcommand{\val}[1]{\ifcsname val@#1\endcsname\csname val@#1\endcsname
%     \else\textbf{??\detokenize{#1}}\fi}

\expandafter\gdef\csname val@opt_action.adam_eps\endcsname{\ensuremath{1 \times 10^{-5}}}
\expandafter\gdef\csname val@opt_action.max_grad_norm\endcsname{0.5}
\expandafter\gdef\csname val@opt_action.weight_decay\endcsname{\ensuremath{1 \times 10^{-4}}}
\expandafter\gdef\csname val@opt_deploy.adam_eps\endcsname{\ensuremath{1 \times 10^{-5}}}
\expandafter\gdef\csname val@opt_deploy.learning_rate\endcsname{\ensuremath{3 \times 10^{-4}}}
\expandafter\gdef\csname val@opt_deploy.max_grad_norm\endcsname{0.5}
\expandafter\gdef\csname val@params_action.action_encoding_dim\endcsname{128}
\expandafter\gdef\csname val@params_action.board_dim\endcsname{256}
\expandafter\gdef\csname val@params_action.cnn_channels.0\endcsname{32}
\expandafter\gdef\csname val@params_action.cnn_channels.1\endcsname{64}
\expandafter\gdef\csname val@params_action.cnn_channels.2\endcsname{64}
\expandafter\gdef\csname val@params_action.cnn_kernel_size.0\endcsname{3}
\expandafter\gdef\csname val@params_action.cnn_kernel_size.1\endcsname{3}
\expandafter\gdef\csname val@params_action.cnn_layer_strides.0\endcsname{1}
\expandafter\gdef\csname val@params_action.cnn_layer_strides.1\endcsname{2}
\expandafter\gdef\csname val@params_action.cnn_layer_strides.2\endcsname{2}
\expandafter\gdef\csname val@params_action.cnn_padding\endcsname{SAME}
\expandafter\gdef\csname val@params_action.cnn_strides.0\endcsname{1}
\expandafter\gdef\csname val@params_action.cnn_strides.1\endcsname{1}
\expandafter\gdef\csname val@params_action.dtype\endcsname{float32}
\expandafter\gdef\csname val@params_action.embedding_dim\endcsname{32}
\expandafter\gdef\csname val@params_action.fusion_dims.0\endcsname{256}
\expandafter\gdef\csname val@params_action.head_hidden_dim\endcsname{128}
\expandafter\gdef\csname val@params_action.history_dim\endcsname{256}
\expandafter\gdef\csname val@params_action.numeric_dims.0\endcsname{128}
\expandafter\gdef\csname val@params_action.value_hidden_dim\endcsname{128}
\expandafter\gdef\csname val@params_deploy.embedding_dim\endcsname{16}
\expandafter\gdef\csname val@params_deploy.head_hidden_dim\endcsname{128}
\expandafter\gdef\csname val@params_deploy.hidden_dims.0\endcsname{128}
\expandafter\gdef\csname val@params_deploy.hidden_dims.1\endcsname{128}
\expandafter\gdef\csname val@params_deploy.value_hidden_dim\endcsname{128}
\expandafter\gdef\csname val@ppo.pbt.base.entropy_coefficient.BLUE\endcsname{0.02}
\expandafter\gdef\csname val@ppo.pbt.base.entropy_coefficient.RED\endcsname{0.02}
\expandafter\gdef\csname val@ppo.pbt.base.learning_rate.BLUE\endcsname{\ensuremath{3 \times 10^{-5}}}
\expandafter\gdef\csname val@ppo.pbt.base.learning_rate.RED\endcsname{\ensuremath{3 \times 10^{-5}}}
\expandafter\gdef\csname val@ppo.pbt.entropy_coefficient.BLUE\endcsname{0.023786}
\expandafter\gdef\csname val@ppo.pbt.entropy_coefficient.RED\endcsname{0.015309}
\expandafter\gdef\csname val@ppo.pbt.epoch\endcsname{500}
\expandafter\gdef\csname val@ppo.pbt.epochs_per_generation\endcsname{50}
\expandafter\gdef\csname val@ppo.pbt.evaluation_games\endcsname{128}
\expandafter\gdef\csname val@ppo.pbt.g001.entropy_coefficient.BLUE\endcsname{0.012179}
\expandafter\gdef\csname val@ppo.pbt.g001.entropy_coefficient.RED\endcsname{0.0299}
\expandafter\gdef\csname val@ppo.pbt.g001.learning_rate.BLUE\endcsname{\ensuremath{5.2625 \times 10^{-5}}}
\expandafter\gdef\csname val@ppo.pbt.g001.learning_rate.RED\endcsname{\ensuremath{1.7059 \times 10^{-5}}}
\expandafter\gdef\csname val@ppo.pbt.g001.member\endcsname{6}
\expandafter\gdef\csname val@ppo.pbt.g001.score\endcsname{0.0048828}
\expandafter\gdef\csname val@ppo.pbt.g001.win_rate.BLUE\endcsname{0.48828}
\expandafter\gdef\csname val@ppo.pbt.g001.win_rate.RED\endcsname{88.802}
\expandafter\gdef\csname val@ppo.pbt.g002.entropy_coefficient.BLUE\endcsname{0.012179}
\expandafter\gdef\csname val@ppo.pbt.g002.entropy_coefficient.RED\endcsname{0.0299}
\expandafter\gdef\csname val@ppo.pbt.g002.learning_rate.BLUE\endcsname{\ensuremath{5.2625 \times 10^{-5}}}
\expandafter\gdef\csname val@ppo.pbt.g002.learning_rate.RED\endcsname{\ensuremath{1.7059 \times 10^{-5}}}
\expandafter\gdef\csname val@ppo.pbt.g002.member\endcsname{6}
\expandafter\gdef\csname val@ppo.pbt.g002.score\endcsname{0.36484}
\expandafter\gdef\csname val@ppo.pbt.g002.win_rate.BLUE\endcsname{87.5}
\expandafter\gdef\csname val@ppo.pbt.g002.win_rate.RED\endcsname{36.484}
\expandafter\gdef\csname val@ppo.pbt.g003.entropy_coefficient.BLUE\endcsname{0.012179}
\expandafter\gdef\csname val@ppo.pbt.g003.entropy_coefficient.RED\endcsname{0.0299}
\expandafter\gdef\csname val@ppo.pbt.g003.learning_rate.BLUE\endcsname{\ensuremath{5.2625 \times 10^{-5}}}
\expandafter\gdef\csname val@ppo.pbt.g003.learning_rate.RED\endcsname{\ensuremath{1.7059 \times 10^{-5}}}
\expandafter\gdef\csname val@ppo.pbt.g003.member\endcsname{6}
\expandafter\gdef\csname val@ppo.pbt.g003.score\endcsname{0.27841}
\expandafter\gdef\csname val@ppo.pbt.g003.win_rate.BLUE\endcsname{97.656}
\expandafter\gdef\csname val@ppo.pbt.g003.win_rate.RED\endcsname{27.841}
\expandafter\gdef\csname val@ppo.pbt.g004.entropy_coefficient.BLUE\endcsname{0.015223}
\expandafter\gdef\csname val@ppo.pbt.g004.entropy_coefficient.RED\endcsname{0.02392}
\expandafter\gdef\csname val@ppo.pbt.g004.learning_rate.BLUE\endcsname{\ensuremath{4.21 \times 10^{-5}}}
\expandafter\gdef\csname val@ppo.pbt.g004.learning_rate.RED\endcsname{\ensuremath{1.3647 \times 10^{-5}}}
\expandafter\gdef\csname val@ppo.pbt.g004.member\endcsname{5}
\expandafter\gdef\csname val@ppo.pbt.g004.score\endcsname{0.25195}
\expandafter\gdef\csname val@ppo.pbt.g004.win_rate.BLUE\endcsname{97.869}
\expandafter\gdef\csname val@ppo.pbt.g004.win_rate.RED\endcsname{25.195}
\expandafter\gdef\csname val@ppo.pbt.g005.entropy_coefficient.BLUE\endcsname{0.015223}
\expandafter\gdef\csname val@ppo.pbt.g005.entropy_coefficient.RED\endcsname{0.02392}
\expandafter\gdef\csname val@ppo.pbt.g005.learning_rate.BLUE\endcsname{\ensuremath{4.21 \times 10^{-5}}}
\expandafter\gdef\csname val@ppo.pbt.g005.learning_rate.RED\endcsname{\ensuremath{1.3647 \times 10^{-5}}}
\expandafter\gdef\csname val@ppo.pbt.g005.member\endcsname{5}
\expandafter\gdef\csname val@ppo.pbt.g005.score\endcsname{0.15625}
\expandafter\gdef\csname val@ppo.pbt.g005.win_rate.BLUE\endcsname{96.733}
\expandafter\gdef\csname val@ppo.pbt.g005.win_rate.RED\endcsname{15.625}
\expandafter\gdef\csname val@ppo.pbt.g006.entropy_coefficient.BLUE\endcsname{0.015223}
\expandafter\gdef\csname val@ppo.pbt.g006.entropy_coefficient.RED\endcsname{0.02392}
\expandafter\gdef\csname val@ppo.pbt.g006.learning_rate.BLUE\endcsname{\ensuremath{4.21 \times 10^{-5}}}
\expandafter\gdef\csname val@ppo.pbt.g006.learning_rate.RED\endcsname{\ensuremath{1.3647 \times 10^{-5}}}
\expandafter\gdef\csname val@ppo.pbt.g006.member\endcsname{5}
\expandafter\gdef\csname val@ppo.pbt.g006.score\endcsname{0.16341}
\expandafter\gdef\csname val@ppo.pbt.g006.win_rate.BLUE\endcsname{95.028}
\expandafter\gdef\csname val@ppo.pbt.g006.win_rate.RED\endcsname{16.341}
\expandafter\gdef\csname val@ppo.pbt.g007.entropy_coefficient.BLUE\endcsname{0.015223}
\expandafter\gdef\csname val@ppo.pbt.g007.entropy_coefficient.RED\endcsname{0.02392}
\expandafter\gdef\csname val@ppo.pbt.g007.learning_rate.BLUE\endcsname{\ensuremath{4.21 \times 10^{-5}}}
\expandafter\gdef\csname val@ppo.pbt.g007.learning_rate.RED\endcsname{\ensuremath{1.3647 \times 10^{-5}}}
\expandafter\gdef\csname val@ppo.pbt.g007.member\endcsname{5}
\expandafter\gdef\csname val@ppo.pbt.g007.score\endcsname{0.17318}
\expandafter\gdef\csname val@ppo.pbt.g007.win_rate.BLUE\endcsname{93.111}
\expandafter\gdef\csname val@ppo.pbt.g007.win_rate.RED\endcsname{17.318}
\expandafter\gdef\csname val@ppo.pbt.g008.entropy_coefficient.BLUE\endcsname{0.015223}
\expandafter\gdef\csname val@ppo.pbt.g008.entropy_coefficient.RED\endcsname{0.02392}
\expandafter\gdef\csname val@ppo.pbt.g008.learning_rate.BLUE\endcsname{\ensuremath{4.21 \times 10^{-5}}}
\expandafter\gdef\csname val@ppo.pbt.g008.learning_rate.RED\endcsname{\ensuremath{1.3647 \times 10^{-5}}}
\expandafter\gdef\csname val@ppo.pbt.g008.member\endcsname{5}
\expandafter\gdef\csname val@ppo.pbt.g008.score\endcsname{0.2194}
\expandafter\gdef\csname val@ppo.pbt.g008.win_rate.BLUE\endcsname{92.045}
\expandafter\gdef\csname val@ppo.pbt.g008.win_rate.RED\endcsname{21.94}
\expandafter\gdef\csname val@ppo.pbt.g009.entropy_coefficient.BLUE\endcsname{0.019029}
\expandafter\gdef\csname val@ppo.pbt.g009.entropy_coefficient.RED\endcsname{0.019136}
\expandafter\gdef\csname val@ppo.pbt.g009.learning_rate.BLUE\endcsname{\ensuremath{3.368 \times 10^{-5}}}
\expandafter\gdef\csname val@ppo.pbt.g009.learning_rate.RED\endcsname{\ensuremath{1.0917 \times 10^{-5}}}
\expandafter\gdef\csname val@ppo.pbt.g009.member\endcsname{3}
\expandafter\gdef\csname val@ppo.pbt.g009.score\endcsname{0.20443}
\expandafter\gdef\csname val@ppo.pbt.g009.win_rate.BLUE\endcsname{88.565}
\expandafter\gdef\csname val@ppo.pbt.g009.win_rate.RED\endcsname{20.443}
\expandafter\gdef\csname val@ppo.pbt.g010.entropy_coefficient.BLUE\endcsname{0.023786}
\expandafter\gdef\csname val@ppo.pbt.g010.entropy_coefficient.RED\endcsname{0.015309}
\expandafter\gdef\csname val@ppo.pbt.g010.learning_rate.BLUE\endcsname{\ensuremath{4.21 \times 10^{-5}}}
\expandafter\gdef\csname val@ppo.pbt.g010.learning_rate.RED\endcsname{\ensuremath{1.3647 \times 10^{-5}}}
\expandafter\gdef\csname val@ppo.pbt.g010.member\endcsname{0}
\expandafter\gdef\csname val@ppo.pbt.g010.score\endcsname{0.23893}
\expandafter\gdef\csname val@ppo.pbt.g010.win_rate.BLUE\endcsname{87.997}
\expandafter\gdef\csname val@ppo.pbt.g010.win_rate.RED\endcsname{23.893}
\expandafter\gdef\csname val@ppo.pbt.generation\endcsname{10}
\expandafter\gdef\csname val@ppo.pbt.generations\endcsname{10}
\expandafter\gdef\csname val@ppo.pbt.league_size\endcsname{3}
\expandafter\gdef\csname val@ppo.pbt.learning_rate.BLUE\endcsname{\ensuremath{4.21 \times 10^{-5}}}
\expandafter\gdef\csname val@ppo.pbt.learning_rate.RED\endcsname{\ensuremath{1.3647 \times 10^{-5}}}
\expandafter\gdef\csname val@ppo.pbt.member\endcsname{0}
\expandafter\gdef\csname val@ppo.pbt.members\endcsname{8}
\expandafter\gdef\csname val@ppo.pbt.parallel_members\endcsname{4}
\expandafter\gdef\csname val@ppo.pbt.score\endcsname{0.23893}
\expandafter\gdef\csname val@ppo.pbt.search_seed\endcsname{123}
\expandafter\gdef\csname val@ppo.pbt.win_rate.BLUE\endcsname{87.997}
\expandafter\gdef\csname val@ppo.pbt.win_rate.RED\endcsname{23.893}
\expandafter\gdef\csname val@ppo.clip_epsilon\endcsname{0.2}
\expandafter\gdef\csname val@ppo.data_kl_coefficient\endcsname{0}
\expandafter\gdef\csname val@ppo.deployment_epochs\endcsname{4}
\expandafter\gdef\csname val@ppo.deployment_minibatch_games\endcsname{32}
\expandafter\gdef\csname val@ppo.gae_lambda\endcsname{0.95}
\expandafter\gdef\csname val@ppo.gamma\endcsname{0.99}
\expandafter\gdef\csname val@ppo.magnet_coefficient\endcsname{0}
\expandafter\gdef\csname val@ppo.magnet_deploy_coefficient\endcsname{0}
\expandafter\gdef\csname val@ppo.magnet_exponent\endcsname{0.3}
\expandafter\gdef\csname val@ppo.minibatch_sequences\endcsname{64}
\expandafter\gdef\csname val@ppo.normalize_advantages\endcsname{true}
\expandafter\gdef\csname val@ppo.sequence_length\endcsname{16}
\expandafter\gdef\csname val@ppo.target_kl\endcsname{0.03}
\expandafter\gdef\csname val@ppo.value_clip_epsilon\endcsname{0.2}
\expandafter\gdef\csname val@ppo.value_coefficient\endcsname{0.5}
\expandafter\gdef\csname val@run.BLUE_full_info\endcsname{false}
\expandafter\gdef\csname val@run.BLUE_method\endcsname{ppo\_baseline}
\expandafter\gdef\csname val@run.RED_full_info\endcsname{false}
\expandafter\gdef\csname val@run.RED_method\endcsname{ppo\_baseline}
\expandafter\gdef\csname val@run.ataraxos_action_keep_fraction\endcsname{0.25}
\expandafter\gdef\csname val@run.ataraxos_advantage_threshold\endcsname{0.01}
\expandafter\gdef\csname val@run.batch_size\endcsname{32}
\expandafter\gdef\csname val@run.evaluation.batch_size\endcsname{64}
\expandafter\gdef\csname val@run.evaluation.chunk_steps\endcsname{16}
\expandafter\gdef\csname val@run.evaluation.games\endcsname{64}
\expandafter\gdef\csname val@run.evaluation.max_steps\endcsname{1440}
\expandafter\gdef\csname val@run.evaluation.seed\endcsname{123}
\expandafter\gdef\csname val@run.evaluation.top_p\endcsname{0.95}
\expandafter\gdef\csname val@run.optimization_step_length\endcsname{128}
\expandafter\gdef\csname val@run.reuse\endcsname{4}
\expandafter\gdef\csname val@run.rollout_steps\endcsname{256}
\expandafter\gdef\csname val@run.seed\endcsname{0}
\expandafter\gdef\csname val@run.weight_averaging.decay\endcsname{0.9}
\expandafter\gdef\csname val@run.weight_averaging.evaluate\endcsname{true}

% Generated file: do not edit; it is overwritten by the next run.
% Population run: /home/felix-rydell/Desktop/Code and Programs/GIT/Ubåtsjakt/projekt-merlin/runs/pbt/y26_w48/06_Sunday/002
% Best after generation 10.
% Use: \input{this file} and
%   \newcommand{\val}[1]{\ifcsname val@#1\endcsname\csname val@#1\endcsname
%     \else\textbf{??\detokenize{#1}}\fi}

\expandafter\gdef\csname val@opt_action.adam_eps\endcsname{\ensuremath{1 \times 10^{-5}}}
\expandafter\gdef\csname val@opt_action.max_grad_norm\endcsname{0.5}
\expandafter\gdef\csname val@opt_action.weight_decay\endcsname{\ensuremath{1 \times 10^{-4}}}
\expandafter\gdef\csname val@opt_deploy.adam_eps\endcsname{\ensuremath{1 \times 10^{-5}}}
\expandafter\gdef\csname val@opt_deploy.learning_rate\endcsname{\ensuremath{3 \times 10^{-4}}}
\expandafter\gdef\csname val@opt_deploy.max_grad_norm\endcsname{0.5}
\expandafter\gdef\csname val@params_action.action_encoding_dim\endcsname{128}
\expandafter\gdef\csname val@params_action.board_dim\endcsname{256}
\expandafter\gdef\csname val@params_action.cnn_channels.0\endcsname{32}
\expandafter\gdef\csname val@params_action.cnn_channels.1\endcsname{64}
\expandafter\gdef\csname val@params_action.cnn_channels.2\endcsname{64}
\expandafter\gdef\csname val@params_action.cnn_kernel_size.0\endcsname{3}
\expandafter\gdef\csname val@params_action.cnn_kernel_size.1\endcsname{3}
\expandafter\gdef\csname val@params_action.cnn_layer_strides.0\endcsname{1}
\expandafter\gdef\csname val@params_action.cnn_layer_strides.1\endcsname{2}
\expandafter\gdef\csname val@params_action.cnn_layer_strides.2\endcsname{2}
\expandafter\gdef\csname val@params_action.cnn_padding\endcsname{SAME}
\expandafter\gdef\csname val@params_action.cnn_strides.0\endcsname{1}
\expandafter\gdef\csname val@params_action.cnn_strides.1\endcsname{1}
\expandafter\gdef\csname val@params_action.dtype\endcsname{float32}
\expandafter\gdef\csname val@params_action.embedding_dim\endcsname{32}
\expandafter\gdef\csname val@params_action.fusion_dims.0\endcsname{256}
\expandafter\gdef\csname val@params_action.head_hidden_dim\endcsname{128}
\expandafter\gdef\csname val@params_action.history_dim\endcsname{256}
\expandafter\gdef\csname val@params_action.numeric_dims.0\endcsname{128}
\expandafter\gdef\csname val@params_action.transformer.compute_dtype\endcsname{bfloat16}
\expandafter\gdef\csname val@params_action.transformer.history_length\endcsname{8}
\expandafter\gdef\csname val@params_action.transformer.model_dim\endcsname{160}
\expandafter\gdef\csname val@params_action.transformer.num_heads\endcsname{4}
\expandafter\gdef\csname val@params_action.transformer.num_layers\endcsname{4}
\expandafter\gdef\csname val@params_action.transformer.patch_size\endcsname{4}
\expandafter\gdef\csname val@params_action.value_hidden_dim\endcsname{128}
\expandafter\gdef\csname val@params_deploy.embedding_dim\endcsname{16}
\expandafter\gdef\csname val@params_deploy.head_hidden_dim\endcsname{128}
\expandafter\gdef\csname val@params_deploy.hidden_dims.0\endcsname{128}
\expandafter\gdef\csname val@params_deploy.hidden_dims.1\endcsname{128}
\expandafter\gdef\csname val@params_deploy.transformer.compute_dtype\endcsname{float32}
\expandafter\gdef\csname val@params_deploy.transformer.model_dim\endcsname{64}
\expandafter\gdef\csname val@params_deploy.transformer.num_heads\endcsname{4}
\expandafter\gdef\csname val@params_deploy.transformer.num_layers\endcsname{2}
\expandafter\gdef\csname val@params_deploy.value_hidden_dim\endcsname{128}
\expandafter\gdef\csname val@ata.pbt.base.learning_rate.BLUE\endcsname{\ensuremath{3 \times 10^{-5}}}
\expandafter\gdef\csname val@ata.pbt.base.learning_rate.RED\endcsname{\ensuremath{3 \times 10^{-5}}}
\expandafter\gdef\csname val@ata.pbt.base.magnet_coefficient.BLUE\endcsname{0.05}
\expandafter\gdef\csname val@ata.pbt.base.magnet_coefficient.RED\endcsname{0.05}
\expandafter\gdef\csname val@ata.pbt.epoch\endcsname{500}
\expandafter\gdef\csname val@ata.pbt.epochs_per_generation\endcsname{50}
\expandafter\gdef\csname val@ata.pbt.evaluation_games\endcsname{128}
\expandafter\gdef\csname val@ata.pbt.g001.learning_rate.BLUE\endcsname{\ensuremath{3 \times 10^{-5}}}
\expandafter\gdef\csname val@ata.pbt.g001.learning_rate.RED\endcsname{\ensuremath{3 \times 10^{-5}}}
\expandafter\gdef\csname val@ata.pbt.g001.magnet_coefficient.BLUE\endcsname{0.05}
\expandafter\gdef\csname val@ata.pbt.g001.magnet_coefficient.RED\endcsname{0.05}
\expandafter\gdef\csname val@ata.pbt.g001.member\endcsname{0}
\expandafter\gdef\csname val@ata.pbt.g001.score\endcsname{0.31076}
\expandafter\gdef\csname val@ata.pbt.g001.win_rate.BLUE\endcsname{75.977}
\expandafter\gdef\csname val@ata.pbt.g001.win_rate.RED\endcsname{31.076}
\expandafter\gdef\csname val@ata.pbt.g002.learning_rate.BLUE\endcsname{\ensuremath{3 \times 10^{-5}}}
\expandafter\gdef\csname val@ata.pbt.g002.learning_rate.RED\endcsname{\ensuremath{3 \times 10^{-5}}}
\expandafter\gdef\csname val@ata.pbt.g002.magnet_coefficient.BLUE\endcsname{0.05}
\expandafter\gdef\csname val@ata.pbt.g002.magnet_coefficient.RED\endcsname{0.05}
\expandafter\gdef\csname val@ata.pbt.g002.member\endcsname{0}
\expandafter\gdef\csname val@ata.pbt.g002.score\endcsname{0.16016}
\expandafter\gdef\csname val@ata.pbt.g002.win_rate.BLUE\endcsname{94.531}
\expandafter\gdef\csname val@ata.pbt.g002.win_rate.RED\endcsname{16.016}
\expandafter\gdef\csname val@ata.pbt.g003.learning_rate.BLUE\endcsname{\ensuremath{3 \times 10^{-5}}}
\expandafter\gdef\csname val@ata.pbt.g003.learning_rate.RED\endcsname{\ensuremath{3 \times 10^{-5}}}
\expandafter\gdef\csname val@ata.pbt.g003.magnet_coefficient.BLUE\endcsname{0.05}
\expandafter\gdef\csname val@ata.pbt.g003.magnet_coefficient.RED\endcsname{0.05}
\expandafter\gdef\csname val@ata.pbt.g003.member\endcsname{0}
\expandafter\gdef\csname val@ata.pbt.g003.score\endcsname{0.13991}
\expandafter\gdef\csname val@ata.pbt.g003.win_rate.BLUE\endcsname{97.578}
\expandafter\gdef\csname val@ata.pbt.g003.win_rate.RED\endcsname{13.991}
\expandafter\gdef\csname val@ata.pbt.g004.learning_rate.BLUE\endcsname{\ensuremath{3 \times 10^{-5}}}
\expandafter\gdef\csname val@ata.pbt.g004.learning_rate.RED\endcsname{\ensuremath{3 \times 10^{-5}}}
\expandafter\gdef\csname val@ata.pbt.g004.magnet_coefficient.BLUE\endcsname{0.05}
\expandafter\gdef\csname val@ata.pbt.g004.magnet_coefficient.RED\endcsname{0.05}
\expandafter\gdef\csname val@ata.pbt.g004.member\endcsname{0}
\expandafter\gdef\csname val@ata.pbt.g004.score\endcsname{0.15365}
\expandafter\gdef\csname val@ata.pbt.g004.win_rate.BLUE\endcsname{96.449}
\expandafter\gdef\csname val@ata.pbt.g004.win_rate.RED\endcsname{15.365}
\expandafter\gdef\csname val@ata.pbt.g005.learning_rate.BLUE\endcsname{\ensuremath{3 \times 10^{-5}}}
\expandafter\gdef\csname val@ata.pbt.g005.learning_rate.RED\endcsname{\ensuremath{3 \times 10^{-5}}}
\expandafter\gdef\csname val@ata.pbt.g005.magnet_coefficient.BLUE\endcsname{0.05}
\expandafter\gdef\csname val@ata.pbt.g005.magnet_coefficient.RED\endcsname{0.05}
\expandafter\gdef\csname val@ata.pbt.g005.member\endcsname{0}
\expandafter\gdef\csname val@ata.pbt.g005.score\endcsname{0.21354}
\expandafter\gdef\csname val@ata.pbt.g005.win_rate.BLUE\endcsname{93.75}
\expandafter\gdef\csname val@ata.pbt.g005.win_rate.RED\endcsname{21.354}
\expandafter\gdef\csname val@ata.pbt.g006.learning_rate.BLUE\endcsname{\ensuremath{3 \times 10^{-5}}}
\expandafter\gdef\csname val@ata.pbt.g006.learning_rate.RED\endcsname{\ensuremath{3 \times 10^{-5}}}
\expandafter\gdef\csname val@ata.pbt.g006.magnet_coefficient.BLUE\endcsname{0.05}
\expandafter\gdef\csname val@ata.pbt.g006.magnet_coefficient.RED\endcsname{0.05}
\expandafter\gdef\csname val@ata.pbt.g006.member\endcsname{0}
\expandafter\gdef\csname val@ata.pbt.g006.score\endcsname{0.22201}
\expandafter\gdef\csname val@ata.pbt.g006.win_rate.BLUE\endcsname{90.341}
\expandafter\gdef\csname val@ata.pbt.g006.win_rate.RED\endcsname{22.201}
\expandafter\gdef\csname val@ata.pbt.g007.learning_rate.BLUE\endcsname{\ensuremath{3 \times 10^{-5}}}
\expandafter\gdef\csname val@ata.pbt.g007.learning_rate.RED\endcsname{\ensuremath{3 \times 10^{-5}}}
\expandafter\gdef\csname val@ata.pbt.g007.magnet_coefficient.BLUE\endcsname{0.05}
\expandafter\gdef\csname val@ata.pbt.g007.magnet_coefficient.RED\endcsname{0.05}
\expandafter\gdef\csname val@ata.pbt.g007.member\endcsname{0}
\expandafter\gdef\csname val@ata.pbt.g007.score\endcsname{0.22201}
\expandafter\gdef\csname val@ata.pbt.g007.win_rate.BLUE\endcsname{84.872}
\expandafter\gdef\csname val@ata.pbt.g007.win_rate.RED\endcsname{22.201}
\expandafter\gdef\csname val@ata.pbt.g008.learning_rate.BLUE\endcsname{\ensuremath{3 \times 10^{-5}}}
\expandafter\gdef\csname val@ata.pbt.g008.learning_rate.RED\endcsname{\ensuremath{3 \times 10^{-5}}}
\expandafter\gdef\csname val@ata.pbt.g008.magnet_coefficient.BLUE\endcsname{0.05}
\expandafter\gdef\csname val@ata.pbt.g008.magnet_coefficient.RED\endcsname{0.05}
\expandafter\gdef\csname val@ata.pbt.g008.member\endcsname{0}
\expandafter\gdef\csname val@ata.pbt.g008.score\endcsname{0.25391}
\expandafter\gdef\csname val@ata.pbt.g008.win_rate.BLUE\endcsname{83.665}
\expandafter\gdef\csname val@ata.pbt.g008.win_rate.RED\endcsname{25.391}
\expandafter\gdef\csname val@ata.pbt.g009.learning_rate.BLUE\endcsname{\ensuremath{3 \times 10^{-5}}}
\expandafter\gdef\csname val@ata.pbt.g009.learning_rate.RED\endcsname{\ensuremath{3 \times 10^{-5}}}
\expandafter\gdef\csname val@ata.pbt.g009.magnet_coefficient.BLUE\endcsname{0.05}
\expandafter\gdef\csname val@ata.pbt.g009.magnet_coefficient.RED\endcsname{0.05}
\expandafter\gdef\csname val@ata.pbt.g009.member\endcsname{0}
\expandafter\gdef\csname val@ata.pbt.g009.score\endcsname{0.24284}
\expandafter\gdef\csname val@ata.pbt.g009.win_rate.BLUE\endcsname{83.594}
\expandafter\gdef\csname val@ata.pbt.g009.win_rate.RED\endcsname{24.284}
\expandafter\gdef\csname val@ata.pbt.g010.learning_rate.BLUE\endcsname{\ensuremath{3 \times 10^{-5}}}
\expandafter\gdef\csname val@ata.pbt.g010.learning_rate.RED\endcsname{\ensuremath{3 \times 10^{-5}}}
\expandafter\gdef\csname val@ata.pbt.g010.magnet_coefficient.BLUE\endcsname{0.05}
\expandafter\gdef\csname val@ata.pbt.g010.magnet_coefficient.RED\endcsname{0.05}
\expandafter\gdef\csname val@ata.pbt.g010.member\endcsname{0}
\expandafter\gdef\csname val@ata.pbt.g010.score\endcsname{0.2832}
\expandafter\gdef\csname val@ata.pbt.g010.win_rate.BLUE\endcsname{82.884}
\expandafter\gdef\csname val@ata.pbt.g010.win_rate.RED\endcsname{28.32}
\expandafter\gdef\csname val@ata.pbt.generation\endcsname{10}
\expandafter\gdef\csname val@ata.pbt.generations\endcsname{10}
\expandafter\gdef\csname val@ata.pbt.league_size\endcsname{3}
\expandafter\gdef\csname val@ata.pbt.learning_rate.BLUE\endcsname{\ensuremath{3 \times 10^{-5}}}
\expandafter\gdef\csname val@ata.pbt.learning_rate.RED\endcsname{\ensuremath{3 \times 10^{-5}}}
\expandafter\gdef\csname val@ata.pbt.magnet_coefficient.BLUE\endcsname{0.05}
\expandafter\gdef\csname val@ata.pbt.magnet_coefficient.RED\endcsname{0.05}
\expandafter\gdef\csname val@ata.pbt.member\endcsname{0}
\expandafter\gdef\csname val@ata.pbt.members\endcsname{8}
\expandafter\gdef\csname val@ata.pbt.parallel_members\endcsname{4}
\expandafter\gdef\csname val@ata.pbt.score\endcsname{0.2832}
\expandafter\gdef\csname val@ata.pbt.search_seed\endcsname{123}
\expandafter\gdef\csname val@ata.pbt.win_rate.BLUE\endcsname{82.884}
\expandafter\gdef\csname val@ata.pbt.win_rate.RED\endcsname{28.32}
\expandafter\gdef\csname val@ppo.clip_epsilon\endcsname{0.2}
\expandafter\gdef\csname val@ppo.data_kl_coefficient\endcsname{0.1}
\expandafter\gdef\csname val@ppo.deployment_epochs\endcsname{4}
\expandafter\gdef\csname val@ppo.deployment_minibatch_games\endcsname{32}
\expandafter\gdef\csname val@ppo.entropy_coefficient.BLUE\endcsname{0}
\expandafter\gdef\csname val@ppo.entropy_coefficient.RED\endcsname{0}
\expandafter\gdef\csname val@ppo.gae_lambda\endcsname{0.95}
\expandafter\gdef\csname val@ppo.gamma\endcsname{0.99}
\expandafter\gdef\csname val@ppo.magnet_deploy_coefficient.BLUE\endcsname{0.1}
\expandafter\gdef\csname val@ppo.magnet_deploy_coefficient.RED\endcsname{0.1}
\expandafter\gdef\csname val@ppo.magnet_exponent\endcsname{0.3}
\expandafter\gdef\csname val@ppo.minibatch_sequences\endcsname{64}
\expandafter\gdef\csname val@ppo.normalize_advantages\endcsname{true}
\expandafter\gdef\csname val@ppo.sequence_length\endcsname{16}
\expandafter\gdef\csname val@ppo.target_kl\endcsname{0.03}
\expandafter\gdef\csname val@ppo.value_clip_epsilon\endcsname{0.2}
\expandafter\gdef\csname val@ppo.value_coefficient\endcsname{0.5}
\expandafter\gdef\csname val@run.BLUE_full_info\endcsname{false}
\expandafter\gdef\csname val@run.BLUE_method\endcsname{ataraxos}
\expandafter\gdef\csname val@run.RED_full_info\endcsname{false}
\expandafter\gdef\csname val@run.RED_method\endcsname{ataraxos}
\expandafter\gdef\csname val@run.ataraxos_action_keep_fraction\endcsname{0.25}
\expandafter\gdef\csname val@run.ataraxos_advantage_threshold\endcsname{0.01}
\expandafter\gdef\csname val@run.batch_size\endcsname{64}
\expandafter\gdef\csname val@run.evaluation.batch_size\endcsname{64}
\expandafter\gdef\csname val@run.evaluation.chunk_steps\endcsname{16}
\expandafter\gdef\csname val@run.evaluation.games\endcsname{64}
\expandafter\gdef\csname val@run.evaluation.max_steps\endcsname{1440}
\expandafter\gdef\csname val@run.evaluation.seed\endcsname{123}
\expandafter\gdef\csname val@run.evaluation.top_p\endcsname{0.95}
\expandafter\gdef\csname val@run.optimization_step_length\endcsname{128}
\expandafter\gdef\csname val@run.reuse\endcsname{4}
\expandafter\gdef\csname val@run.rollout_steps\endcsname{256}
\expandafter\gdef\csname val@run.seed\endcsname{0}
\expandafter\gdef\csname val@run.weight_averaging.decay\endcsname{0.9}
\expandafter\gdef\csname val@run.weight_averaging.evaluate\endcsname{true}

% Generated file: do not edit; it is overwritten by the next run.
% Learning curve of /home/felix-rydell/Desktop/Code and Programs/GIT/Ubåtsjakt/projekt-merlin/runs/ppo_baseline/y26_w48/05_Saturday/002
% curve.<TEAM>.<frozen epoch>.<opponent epoch>.win_rate: the frozen team's win rate in % over finished
% games (ci_low/ci_high: 95% Wilson interval); curve.<TEAM>.<frozen epoch>.mean_win_rate: over all opponents.
% Use: \input{this file} and
%   \newcommand{\val}[1]{\ifcsname val@ppo.#1\endcsname\csname val@ppo.#1\endcsname
%     \else\textbf{??\detokenize{#1}}\fi}

\expandafter\gdef\csname val@ppo.curve.BLUE.100.0.ci_high\endcsname{96.799}
\expandafter\gdef\csname val@ppo.curve.BLUE.100.0.ci_low\endcsname{88.151}
\expandafter\gdef\csname val@ppo.curve.BLUE.100.0.completed\endcsname{128}
\expandafter\gdef\csname val@ppo.curve.BLUE.100.0.unfinished\endcsname{0}
\expandafter\gdef\csname val@ppo.curve.BLUE.100.0.win_rate\endcsname{93.75}
\expandafter\gdef\csname val@ppo.curve.BLUE.100.0.wins\endcsname{120}
\expandafter\gdef\csname val@ppo.curve.BLUE.100.100.ci_high\endcsname{98.32}
\expandafter\gdef\csname val@ppo.curve.BLUE.100.100.ci_low\endcsname{91.181}
\expandafter\gdef\csname val@ppo.curve.BLUE.100.100.completed\endcsname{128}
\expandafter\gdef\csname val@ppo.curve.BLUE.100.100.unfinished\endcsname{0}
\expandafter\gdef\csname val@ppo.curve.BLUE.100.100.win_rate\endcsname{96.094}
\expandafter\gdef\csname val@ppo.curve.BLUE.100.100.wins\endcsname{123}
\expandafter\gdef\csname val@ppo.curve.BLUE.100.1000.ci_high\endcsname{90.287}
\expandafter\gdef\csname val@ppo.curve.BLUE.100.1000.ci_low\endcsname{77.977}
\expandafter\gdef\csname val@ppo.curve.BLUE.100.1000.completed\endcsname{128}
\expandafter\gdef\csname val@ppo.curve.BLUE.100.1000.unfinished\endcsname{0}
\expandafter\gdef\csname val@ppo.curve.BLUE.100.1000.win_rate\endcsname{85.156}
\expandafter\gdef\csname val@ppo.curve.BLUE.100.1000.wins\endcsname{109}
\expandafter\gdef\csname val@ppo.curve.BLUE.100.1100.ci_high\endcsname{89.652}
\expandafter\gdef\csname val@ppo.curve.BLUE.100.1100.ci_low\endcsname{77.095}
\expandafter\gdef\csname val@ppo.curve.BLUE.100.1100.completed\endcsname{128}
\expandafter\gdef\csname val@ppo.curve.BLUE.100.1100.unfinished\endcsname{0}
\expandafter\gdef\csname val@ppo.curve.BLUE.100.1100.win_rate\endcsname{84.375}
\expandafter\gdef\csname val@ppo.curve.BLUE.100.1100.wins\endcsname{108}
\expandafter\gdef\csname val@ppo.curve.BLUE.100.1200.ci_high\endcsname{87.064}
\expandafter\gdef\csname val@ppo.curve.BLUE.100.1200.ci_low\endcsname{73.615}
\expandafter\gdef\csname val@ppo.curve.BLUE.100.1200.completed\endcsname{128}
\expandafter\gdef\csname val@ppo.curve.BLUE.100.1200.unfinished\endcsname{0}
\expandafter\gdef\csname val@ppo.curve.BLUE.100.1200.win_rate\endcsname{81.25}
\expandafter\gdef\csname val@ppo.curve.BLUE.100.1200.wins\endcsname{104}
\expandafter\gdef\csname val@ppo.curve.BLUE.100.1300.ci_high\endcsname{87.718}
\expandafter\gdef\csname val@ppo.curve.BLUE.100.1300.ci_low\endcsname{74.478}
\expandafter\gdef\csname val@ppo.curve.BLUE.100.1300.completed\endcsname{128}
\expandafter\gdef\csname val@ppo.curve.BLUE.100.1300.unfinished\endcsname{0}
\expandafter\gdef\csname val@ppo.curve.BLUE.100.1300.win_rate\endcsname{82.031}
\expandafter\gdef\csname val@ppo.curve.BLUE.100.1300.wins\endcsname{105}
\expandafter\gdef\csname val@ppo.curve.BLUE.100.1400.ci_high\endcsname{89.012}
\expandafter\gdef\csname val@ppo.curve.BLUE.100.1400.ci_low\endcsname{76.218}
\expandafter\gdef\csname val@ppo.curve.BLUE.100.1400.completed\endcsname{128}
\expandafter\gdef\csname val@ppo.curve.BLUE.100.1400.unfinished\endcsname{0}
\expandafter\gdef\csname val@ppo.curve.BLUE.100.1400.win_rate\endcsname{83.594}
\expandafter\gdef\csname val@ppo.curve.BLUE.100.1400.wins\endcsname{107}
\expandafter\gdef\csname val@ppo.curve.BLUE.100.1500.ci_high\endcsname{89.012}
\expandafter\gdef\csname val@ppo.curve.BLUE.100.1500.ci_low\endcsname{76.218}
\expandafter\gdef\csname val@ppo.curve.BLUE.100.1500.completed\endcsname{128}
\expandafter\gdef\csname val@ppo.curve.BLUE.100.1500.unfinished\endcsname{0}
\expandafter\gdef\csname val@ppo.curve.BLUE.100.1500.win_rate\endcsname{83.594}
\expandafter\gdef\csname val@ppo.curve.BLUE.100.1500.wins\endcsname{107}
\expandafter\gdef\csname val@ppo.curve.BLUE.100.1600.ci_high\endcsname{83.737}
\expandafter\gdef\csname val@ppo.curve.BLUE.100.1600.ci_low\endcsname{69.357}
\expandafter\gdef\csname val@ppo.curve.BLUE.100.1600.completed\endcsname{128}
\expandafter\gdef\csname val@ppo.curve.BLUE.100.1600.unfinished\endcsname{0}
\expandafter\gdef\csname val@ppo.curve.BLUE.100.1600.win_rate\endcsname{77.344}
\expandafter\gdef\csname val@ppo.curve.BLUE.100.1600.wins\endcsname{99}
\expandafter\gdef\csname val@ppo.curve.BLUE.100.1700.ci_high\endcsname{89.012}
\expandafter\gdef\csname val@ppo.curve.BLUE.100.1700.ci_low\endcsname{76.218}
\expandafter\gdef\csname val@ppo.curve.BLUE.100.1700.completed\endcsname{128}
\expandafter\gdef\csname val@ppo.curve.BLUE.100.1700.unfinished\endcsname{0}
\expandafter\gdef\csname val@ppo.curve.BLUE.100.1700.win_rate\endcsname{83.594}
\expandafter\gdef\csname val@ppo.curve.BLUE.100.1700.wins\endcsname{107}
\expandafter\gdef\csname val@ppo.curve.BLUE.100.1800.ci_high\endcsname{90.287}
\expandafter\gdef\csname val@ppo.curve.BLUE.100.1800.ci_low\endcsname{77.977}
\expandafter\gdef\csname val@ppo.curve.BLUE.100.1800.completed\endcsname{128}
\expandafter\gdef\csname val@ppo.curve.BLUE.100.1800.unfinished\endcsname{0}
\expandafter\gdef\csname val@ppo.curve.BLUE.100.1800.win_rate\endcsname{85.156}
\expandafter\gdef\csname val@ppo.curve.BLUE.100.1800.wins\endcsname{109}
\expandafter\gdef\csname val@ppo.curve.BLUE.100.1900.ci_high\endcsname{88.367}
\expandafter\gdef\csname val@ppo.curve.BLUE.100.1900.ci_low\endcsname{75.346}
\expandafter\gdef\csname val@ppo.curve.BLUE.100.1900.completed\endcsname{128}
\expandafter\gdef\csname val@ppo.curve.BLUE.100.1900.unfinished\endcsname{0}
\expandafter\gdef\csname val@ppo.curve.BLUE.100.1900.win_rate\endcsname{82.812}
\expandafter\gdef\csname val@ppo.curve.BLUE.100.1900.wins\endcsname{106}
\expandafter\gdef\csname val@ppo.curve.BLUE.100.200.ci_high\endcsname{90.916}
\expandafter\gdef\csname val@ppo.curve.BLUE.100.200.ci_low\endcsname{78.865}
\expandafter\gdef\csname val@ppo.curve.BLUE.100.200.completed\endcsname{128}
\expandafter\gdef\csname val@ppo.curve.BLUE.100.200.unfinished\endcsname{0}
\expandafter\gdef\csname val@ppo.curve.BLUE.100.200.win_rate\endcsname{85.938}
\expandafter\gdef\csname val@ppo.curve.BLUE.100.200.wins\endcsname{110}
\expandafter\gdef\csname val@ppo.curve.BLUE.100.2000.ci_high\endcsname{92.157}
\expandafter\gdef\csname val@ppo.curve.BLUE.100.2000.ci_low\endcsname{80.657}
\expandafter\gdef\csname val@ppo.curve.BLUE.100.2000.completed\endcsname{128}
\expandafter\gdef\csname val@ppo.curve.BLUE.100.2000.unfinished\endcsname{0}
\expandafter\gdef\csname val@ppo.curve.BLUE.100.2000.win_rate\endcsname{87.5}
\expandafter\gdef\csname val@ppo.curve.BLUE.100.2000.wins\endcsname{112}
\expandafter\gdef\csname val@ppo.curve.BLUE.100.2100.ci_high\endcsname{87.064}
\expandafter\gdef\csname val@ppo.curve.BLUE.100.2100.ci_low\endcsname{73.615}
\expandafter\gdef\csname val@ppo.curve.BLUE.100.2100.completed\endcsname{128}
\expandafter\gdef\csname val@ppo.curve.BLUE.100.2100.unfinished\endcsname{0}
\expandafter\gdef\csname val@ppo.curve.BLUE.100.2100.win_rate\endcsname{81.25}
\expandafter\gdef\csname val@ppo.curve.BLUE.100.2100.wins\endcsname{104}
\expandafter\gdef\csname val@ppo.curve.BLUE.100.2200.ci_high\endcsname{89.012}
\expandafter\gdef\csname val@ppo.curve.BLUE.100.2200.ci_low\endcsname{76.218}
\expandafter\gdef\csname val@ppo.curve.BLUE.100.2200.completed\endcsname{128}
\expandafter\gdef\csname val@ppo.curve.BLUE.100.2200.unfinished\endcsname{0}
\expandafter\gdef\csname val@ppo.curve.BLUE.100.2200.win_rate\endcsname{83.594}
\expandafter\gdef\csname val@ppo.curve.BLUE.100.2200.wins\endcsname{107}
\expandafter\gdef\csname val@ppo.curve.BLUE.100.2300.ci_high\endcsname{90.916}
\expandafter\gdef\csname val@ppo.curve.BLUE.100.2300.ci_low\endcsname{78.865}
\expandafter\gdef\csname val@ppo.curve.BLUE.100.2300.completed\endcsname{128}
\expandafter\gdef\csname val@ppo.curve.BLUE.100.2300.unfinished\endcsname{0}
\expandafter\gdef\csname val@ppo.curve.BLUE.100.2300.win_rate\endcsname{85.938}
\expandafter\gdef\csname val@ppo.curve.BLUE.100.2300.wins\endcsname{110}
\expandafter\gdef\csname val@ppo.curve.BLUE.100.2400.ci_high\endcsname{92.157}
\expandafter\gdef\csname val@ppo.curve.BLUE.100.2400.ci_low\endcsname{80.657}
\expandafter\gdef\csname val@ppo.curve.BLUE.100.2400.completed\endcsname{128}
\expandafter\gdef\csname val@ppo.curve.BLUE.100.2400.unfinished\endcsname{0}
\expandafter\gdef\csname val@ppo.curve.BLUE.100.2400.win_rate\endcsname{87.5}
\expandafter\gdef\csname val@ppo.curve.BLUE.100.2400.wins\endcsname{112}
\expandafter\gdef\csname val@ppo.curve.BLUE.100.2500.ci_high\endcsname{89.652}
\expandafter\gdef\csname val@ppo.curve.BLUE.100.2500.ci_low\endcsname{77.095}
\expandafter\gdef\csname val@ppo.curve.BLUE.100.2500.completed\endcsname{128}
\expandafter\gdef\csname val@ppo.curve.BLUE.100.2500.unfinished\endcsname{0}
\expandafter\gdef\csname val@ppo.curve.BLUE.100.2500.win_rate\endcsname{84.375}
\expandafter\gdef\csname val@ppo.curve.BLUE.100.2500.wins\endcsname{108}
\expandafter\gdef\csname val@ppo.curve.BLUE.100.2600.ci_high\endcsname{90.287}
\expandafter\gdef\csname val@ppo.curve.BLUE.100.2600.ci_low\endcsname{77.977}
\expandafter\gdef\csname val@ppo.curve.BLUE.100.2600.completed\endcsname{128}
\expandafter\gdef\csname val@ppo.curve.BLUE.100.2600.unfinished\endcsname{0}
\expandafter\gdef\csname val@ppo.curve.BLUE.100.2600.win_rate\endcsname{85.156}
\expandafter\gdef\csname val@ppo.curve.BLUE.100.2600.wins\endcsname{109}
\expandafter\gdef\csname val@ppo.curve.BLUE.100.2700.ci_high\endcsname{86.406}
\expandafter\gdef\csname val@ppo.curve.BLUE.100.2700.ci_low\endcsname{72.756}
\expandafter\gdef\csname val@ppo.curve.BLUE.100.2700.completed\endcsname{128}
\expandafter\gdef\csname val@ppo.curve.BLUE.100.2700.unfinished\endcsname{0}
\expandafter\gdef\csname val@ppo.curve.BLUE.100.2700.win_rate\endcsname{80.469}
\expandafter\gdef\csname val@ppo.curve.BLUE.100.2700.wins\endcsname{103}
\expandafter\gdef\csname val@ppo.curve.BLUE.100.2800.ci_high\endcsname{86.406}
\expandafter\gdef\csname val@ppo.curve.BLUE.100.2800.ci_low\endcsname{72.756}
\expandafter\gdef\csname val@ppo.curve.BLUE.100.2800.completed\endcsname{128}
\expandafter\gdef\csname val@ppo.curve.BLUE.100.2800.unfinished\endcsname{0}
\expandafter\gdef\csname val@ppo.curve.BLUE.100.2800.win_rate\endcsname{80.469}
\expandafter\gdef\csname val@ppo.curve.BLUE.100.2800.wins\endcsname{103}
\expandafter\gdef\csname val@ppo.curve.BLUE.100.2900.ci_high\endcsname{92.768}
\expandafter\gdef\csname val@ppo.curve.BLUE.100.2900.ci_low\endcsname{81.563}
\expandafter\gdef\csname val@ppo.curve.BLUE.100.2900.completed\endcsname{128}
\expandafter\gdef\csname val@ppo.curve.BLUE.100.2900.unfinished\endcsname{0}
\expandafter\gdef\csname val@ppo.curve.BLUE.100.2900.win_rate\endcsname{88.281}
\expandafter\gdef\csname val@ppo.curve.BLUE.100.2900.wins\endcsname{113}
\expandafter\gdef\csname val@ppo.curve.BLUE.100.300.ci_high\endcsname{96.257}
\expandafter\gdef\csname val@ppo.curve.BLUE.100.300.ci_low\endcsname{87.177}
\expandafter\gdef\csname val@ppo.curve.BLUE.100.300.completed\endcsname{128}
\expandafter\gdef\csname val@ppo.curve.BLUE.100.300.unfinished\endcsname{0}
\expandafter\gdef\csname val@ppo.curve.BLUE.100.300.win_rate\endcsname{92.969}
\expandafter\gdef\csname val@ppo.curve.BLUE.100.300.wins\endcsname{119}
\expandafter\gdef\csname val@ppo.curve.BLUE.100.3000.ci_high\endcsname{87.718}
\expandafter\gdef\csname val@ppo.curve.BLUE.100.3000.ci_low\endcsname{74.478}
\expandafter\gdef\csname val@ppo.curve.BLUE.100.3000.completed\endcsname{128}
\expandafter\gdef\csname val@ppo.curve.BLUE.100.3000.unfinished\endcsname{0}
\expandafter\gdef\csname val@ppo.curve.BLUE.100.3000.win_rate\endcsname{82.031}
\expandafter\gdef\csname val@ppo.curve.BLUE.100.3000.wins\endcsname{105}
\expandafter\gdef\csname val@ppo.curve.BLUE.100.3100.ci_high\endcsname{96.799}
\expandafter\gdef\csname val@ppo.curve.BLUE.100.3100.ci_low\endcsname{88.151}
\expandafter\gdef\csname val@ppo.curve.BLUE.100.3100.completed\endcsname{128}
\expandafter\gdef\csname val@ppo.curve.BLUE.100.3100.unfinished\endcsname{0}
\expandafter\gdef\csname val@ppo.curve.BLUE.100.3100.win_rate\endcsname{93.75}
\expandafter\gdef\csname val@ppo.curve.BLUE.100.3100.wins\endcsname{120}
\expandafter\gdef\csname val@ppo.curve.BLUE.100.3200.ci_high\endcsname{89.012}
\expandafter\gdef\csname val@ppo.curve.BLUE.100.3200.ci_low\endcsname{76.218}
\expandafter\gdef\csname val@ppo.curve.BLUE.100.3200.completed\endcsname{128}
\expandafter\gdef\csname val@ppo.curve.BLUE.100.3200.unfinished\endcsname{0}
\expandafter\gdef\csname val@ppo.curve.BLUE.100.3200.win_rate\endcsname{83.594}
\expandafter\gdef\csname val@ppo.curve.BLUE.100.3200.wins\endcsname{107}
\expandafter\gdef\csname val@ppo.curve.BLUE.100.3300.ci_high\endcsname{95.701}
\expandafter\gdef\csname val@ppo.curve.BLUE.100.3300.ci_low\endcsname{86.215}
\expandafter\gdef\csname val@ppo.curve.BLUE.100.3300.completed\endcsname{128}
\expandafter\gdef\csname val@ppo.curve.BLUE.100.3300.unfinished\endcsname{0}
\expandafter\gdef\csname val@ppo.curve.BLUE.100.3300.win_rate\endcsname{92.188}
\expandafter\gdef\csname val@ppo.curve.BLUE.100.3300.wins\endcsname{118}
\expandafter\gdef\csname val@ppo.curve.BLUE.100.3400.ci_high\endcsname{87.718}
\expandafter\gdef\csname val@ppo.curve.BLUE.100.3400.ci_low\endcsname{74.478}
\expandafter\gdef\csname val@ppo.curve.BLUE.100.3400.completed\endcsname{128}
\expandafter\gdef\csname val@ppo.curve.BLUE.100.3400.unfinished\endcsname{0}
\expandafter\gdef\csname val@ppo.curve.BLUE.100.3400.win_rate\endcsname{82.031}
\expandafter\gdef\csname val@ppo.curve.BLUE.100.3400.wins\endcsname{105}
\expandafter\gdef\csname val@ppo.curve.BLUE.100.3500.ci_high\endcsname{84.409}
\expandafter\gdef\csname val@ppo.curve.BLUE.100.3500.ci_low\endcsname{70.202}
\expandafter\gdef\csname val@ppo.curve.BLUE.100.3500.completed\endcsname{128}
\expandafter\gdef\csname val@ppo.curve.BLUE.100.3500.unfinished\endcsname{0}
\expandafter\gdef\csname val@ppo.curve.BLUE.100.3500.win_rate\endcsname{78.125}
\expandafter\gdef\csname val@ppo.curve.BLUE.100.3500.wins\endcsname{100}
\expandafter\gdef\csname val@ppo.curve.BLUE.100.3600.ci_high\endcsname{89.012}
\expandafter\gdef\csname val@ppo.curve.BLUE.100.3600.ci_low\endcsname{76.218}
\expandafter\gdef\csname val@ppo.curve.BLUE.100.3600.completed\endcsname{128}
\expandafter\gdef\csname val@ppo.curve.BLUE.100.3600.unfinished\endcsname{0}
\expandafter\gdef\csname val@ppo.curve.BLUE.100.3600.win_rate\endcsname{83.594}
\expandafter\gdef\csname val@ppo.curve.BLUE.100.3600.wins\endcsname{107}
\expandafter\gdef\csname val@ppo.curve.BLUE.100.3700.ci_high\endcsname{92.768}
\expandafter\gdef\csname val@ppo.curve.BLUE.100.3700.ci_low\endcsname{81.563}
\expandafter\gdef\csname val@ppo.curve.BLUE.100.3700.completed\endcsname{128}
\expandafter\gdef\csname val@ppo.curve.BLUE.100.3700.unfinished\endcsname{0}
\expandafter\gdef\csname val@ppo.curve.BLUE.100.3700.win_rate\endcsname{88.281}
\expandafter\gdef\csname val@ppo.curve.BLUE.100.3700.wins\endcsname{113}
\expandafter\gdef\csname val@ppo.curve.BLUE.100.3800.ci_high\endcsname{86.406}
\expandafter\gdef\csname val@ppo.curve.BLUE.100.3800.ci_low\endcsname{72.756}
\expandafter\gdef\csname val@ppo.curve.BLUE.100.3800.completed\endcsname{128}
\expandafter\gdef\csname val@ppo.curve.BLUE.100.3800.unfinished\endcsname{0}
\expandafter\gdef\csname val@ppo.curve.BLUE.100.3800.win_rate\endcsname{80.469}
\expandafter\gdef\csname val@ppo.curve.BLUE.100.3800.wins\endcsname{103}
\expandafter\gdef\csname val@ppo.curve.BLUE.100.3900.ci_high\endcsname{90.916}
\expandafter\gdef\csname val@ppo.curve.BLUE.100.3900.ci_low\endcsname{78.865}
\expandafter\gdef\csname val@ppo.curve.BLUE.100.3900.completed\endcsname{128}
\expandafter\gdef\csname val@ppo.curve.BLUE.100.3900.unfinished\endcsname{0}
\expandafter\gdef\csname val@ppo.curve.BLUE.100.3900.win_rate\endcsname{85.938}
\expandafter\gdef\csname val@ppo.curve.BLUE.100.3900.wins\endcsname{110}
\expandafter\gdef\csname val@ppo.curve.BLUE.100.400.ci_high\endcsname{88.367}
\expandafter\gdef\csname val@ppo.curve.BLUE.100.400.ci_low\endcsname{75.346}
\expandafter\gdef\csname val@ppo.curve.BLUE.100.400.completed\endcsname{128}
\expandafter\gdef\csname val@ppo.curve.BLUE.100.400.unfinished\endcsname{0}
\expandafter\gdef\csname val@ppo.curve.BLUE.100.400.win_rate\endcsname{82.812}
\expandafter\gdef\csname val@ppo.curve.BLUE.100.400.wins\endcsname{106}
\expandafter\gdef\csname val@ppo.curve.BLUE.100.4000.ci_high\endcsname{87.718}
\expandafter\gdef\csname val@ppo.curve.BLUE.100.4000.ci_low\endcsname{74.478}
\expandafter\gdef\csname val@ppo.curve.BLUE.100.4000.completed\endcsname{128}
\expandafter\gdef\csname val@ppo.curve.BLUE.100.4000.unfinished\endcsname{0}
\expandafter\gdef\csname val@ppo.curve.BLUE.100.4000.win_rate\endcsname{82.031}
\expandafter\gdef\csname val@ppo.curve.BLUE.100.4000.wins\endcsname{105}
\expandafter\gdef\csname val@ppo.curve.BLUE.100.500.ci_high\endcsname{92.157}
\expandafter\gdef\csname val@ppo.curve.BLUE.100.500.ci_low\endcsname{80.657}
\expandafter\gdef\csname val@ppo.curve.BLUE.100.500.completed\endcsname{128}
\expandafter\gdef\csname val@ppo.curve.BLUE.100.500.unfinished\endcsname{0}
\expandafter\gdef\csname val@ppo.curve.BLUE.100.500.win_rate\endcsname{87.5}
\expandafter\gdef\csname val@ppo.curve.BLUE.100.500.wins\endcsname{112}
\expandafter\gdef\csname val@ppo.curve.BLUE.100.600.ci_high\endcsname{92.768}
\expandafter\gdef\csname val@ppo.curve.BLUE.100.600.ci_low\endcsname{81.563}
\expandafter\gdef\csname val@ppo.curve.BLUE.100.600.completed\endcsname{128}
\expandafter\gdef\csname val@ppo.curve.BLUE.100.600.unfinished\endcsname{0}
\expandafter\gdef\csname val@ppo.curve.BLUE.100.600.win_rate\endcsname{88.281}
\expandafter\gdef\csname val@ppo.curve.BLUE.100.600.wins\endcsname{113}
\expandafter\gdef\csname val@ppo.curve.BLUE.100.700.ci_high\endcsname{92.768}
\expandafter\gdef\csname val@ppo.curve.BLUE.100.700.ci_low\endcsname{81.563}
\expandafter\gdef\csname val@ppo.curve.BLUE.100.700.completed\endcsname{128}
\expandafter\gdef\csname val@ppo.curve.BLUE.100.700.unfinished\endcsname{0}
\expandafter\gdef\csname val@ppo.curve.BLUE.100.700.win_rate\endcsname{88.281}
\expandafter\gdef\csname val@ppo.curve.BLUE.100.700.wins\endcsname{113}
\expandafter\gdef\csname val@ppo.curve.BLUE.100.800.ci_high\endcsname{84.409}
\expandafter\gdef\csname val@ppo.curve.BLUE.100.800.ci_low\endcsname{70.202}
\expandafter\gdef\csname val@ppo.curve.BLUE.100.800.completed\endcsname{128}
\expandafter\gdef\csname val@ppo.curve.BLUE.100.800.unfinished\endcsname{0}
\expandafter\gdef\csname val@ppo.curve.BLUE.100.800.win_rate\endcsname{78.125}
\expandafter\gdef\csname val@ppo.curve.BLUE.100.800.wins\endcsname{100}
\expandafter\gdef\csname val@ppo.curve.BLUE.100.900.ci_high\endcsname{87.718}
\expandafter\gdef\csname val@ppo.curve.BLUE.100.900.ci_low\endcsname{74.478}
\expandafter\gdef\csname val@ppo.curve.BLUE.100.900.completed\endcsname{128}
\expandafter\gdef\csname val@ppo.curve.BLUE.100.900.unfinished\endcsname{0}
\expandafter\gdef\csname val@ppo.curve.BLUE.100.900.win_rate\endcsname{82.031}
\expandafter\gdef\csname val@ppo.curve.BLUE.100.900.wins\endcsname{105}
\expandafter\gdef\csname val@ppo.curve.BLUE.100.mean_win_rate\endcsname{84.909}
\expandafter\gdef\csname val@ppo.curve.BLUE.1000.0.ci_high\endcsname{99.2}
\expandafter\gdef\csname val@ppo.curve.BLUE.1000.0.ci_low\endcsname{93.336}
\expandafter\gdef\csname val@ppo.curve.BLUE.1000.0.completed\endcsname{128}
\expandafter\gdef\csname val@ppo.curve.BLUE.1000.0.unfinished\endcsname{0}
\expandafter\gdef\csname val@ppo.curve.BLUE.1000.0.win_rate\endcsname{97.656}
\expandafter\gdef\csname val@ppo.curve.BLUE.1000.0.wins\endcsname{125}
\expandafter\gdef\csname val@ppo.curve.BLUE.1000.100.ci_high\endcsname{100}
\expandafter\gdef\csname val@ppo.curve.BLUE.1000.100.ci_low\endcsname{97.086}
\expandafter\gdef\csname val@ppo.curve.BLUE.1000.100.completed\endcsname{128}
\expandafter\gdef\csname val@ppo.curve.BLUE.1000.100.unfinished\endcsname{0}
\expandafter\gdef\csname val@ppo.curve.BLUE.1000.100.win_rate\endcsname{100}
\expandafter\gdef\csname val@ppo.curve.BLUE.1000.100.wins\endcsname{128}
\expandafter\gdef\csname val@ppo.curve.BLUE.1000.1000.ci_high\endcsname{88.367}
\expandafter\gdef\csname val@ppo.curve.BLUE.1000.1000.ci_low\endcsname{75.346}
\expandafter\gdef\csname val@ppo.curve.BLUE.1000.1000.completed\endcsname{128}
\expandafter\gdef\csname val@ppo.curve.BLUE.1000.1000.unfinished\endcsname{0}
\expandafter\gdef\csname val@ppo.curve.BLUE.1000.1000.win_rate\endcsname{82.812}
\expandafter\gdef\csname val@ppo.curve.BLUE.1000.1000.wins\endcsname{106}
\expandafter\gdef\csname val@ppo.curve.BLUE.1000.1100.ci_high\endcsname{88.367}
\expandafter\gdef\csname val@ppo.curve.BLUE.1000.1100.ci_low\endcsname{75.346}
\expandafter\gdef\csname val@ppo.curve.BLUE.1000.1100.completed\endcsname{128}
\expandafter\gdef\csname val@ppo.curve.BLUE.1000.1100.unfinished\endcsname{0}
\expandafter\gdef\csname val@ppo.curve.BLUE.1000.1100.win_rate\endcsname{82.812}
\expandafter\gdef\csname val@ppo.curve.BLUE.1000.1100.wins\endcsname{106}
\expandafter\gdef\csname val@ppo.curve.BLUE.1000.1200.ci_high\endcsname{85.744}
\expandafter\gdef\csname val@ppo.curve.BLUE.1000.1200.ci_low\endcsname{71.901}
\expandafter\gdef\csname val@ppo.curve.BLUE.1000.1200.completed\endcsname{128}
\expandafter\gdef\csname val@ppo.curve.BLUE.1000.1200.unfinished\endcsname{0}
\expandafter\gdef\csname val@ppo.curve.BLUE.1000.1200.win_rate\endcsname{79.688}
\expandafter\gdef\csname val@ppo.curve.BLUE.1000.1200.wins\endcsname{102}
\expandafter\gdef\csname val@ppo.curve.BLUE.1000.1300.ci_high\endcsname{89.652}
\expandafter\gdef\csname val@ppo.curve.BLUE.1000.1300.ci_low\endcsname{77.095}
\expandafter\gdef\csname val@ppo.curve.BLUE.1000.1300.completed\endcsname{128}
\expandafter\gdef\csname val@ppo.curve.BLUE.1000.1300.unfinished\endcsname{0}
\expandafter\gdef\csname val@ppo.curve.BLUE.1000.1300.win_rate\endcsname{84.375}
\expandafter\gdef\csname val@ppo.curve.BLUE.1000.1300.wins\endcsname{108}
\expandafter\gdef\csname val@ppo.curve.BLUE.1000.1400.ci_high\endcsname{89.652}
\expandafter\gdef\csname val@ppo.curve.BLUE.1000.1400.ci_low\endcsname{77.095}
\expandafter\gdef\csname val@ppo.curve.BLUE.1000.1400.completed\endcsname{128}
\expandafter\gdef\csname val@ppo.curve.BLUE.1000.1400.unfinished\endcsname{0}
\expandafter\gdef\csname val@ppo.curve.BLUE.1000.1400.win_rate\endcsname{84.375}
\expandafter\gdef\csname val@ppo.curve.BLUE.1000.1400.wins\endcsname{108}
\expandafter\gdef\csname val@ppo.curve.BLUE.1000.1500.ci_high\endcsname{86.406}
\expandafter\gdef\csname val@ppo.curve.BLUE.1000.1500.ci_low\endcsname{72.756}
\expandafter\gdef\csname val@ppo.curve.BLUE.1000.1500.completed\endcsname{128}
\expandafter\gdef\csname val@ppo.curve.BLUE.1000.1500.unfinished\endcsname{0}
\expandafter\gdef\csname val@ppo.curve.BLUE.1000.1500.win_rate\endcsname{80.469}
\expandafter\gdef\csname val@ppo.curve.BLUE.1000.1500.wins\endcsname{103}
\expandafter\gdef\csname val@ppo.curve.BLUE.1000.1600.ci_high\endcsname{92.768}
\expandafter\gdef\csname val@ppo.curve.BLUE.1000.1600.ci_low\endcsname{81.563}
\expandafter\gdef\csname val@ppo.curve.BLUE.1000.1600.completed\endcsname{128}
\expandafter\gdef\csname val@ppo.curve.BLUE.1000.1600.unfinished\endcsname{0}
\expandafter\gdef\csname val@ppo.curve.BLUE.1000.1600.win_rate\endcsname{88.281}
\expandafter\gdef\csname val@ppo.curve.BLUE.1000.1600.wins\endcsname{113}
\expandafter\gdef\csname val@ppo.curve.BLUE.1000.1700.ci_high\endcsname{85.079}
\expandafter\gdef\csname val@ppo.curve.BLUE.1000.1700.ci_low\endcsname{71.049}
\expandafter\gdef\csname val@ppo.curve.BLUE.1000.1700.completed\endcsname{128}
\expandafter\gdef\csname val@ppo.curve.BLUE.1000.1700.unfinished\endcsname{0}
\expandafter\gdef\csname val@ppo.curve.BLUE.1000.1700.win_rate\endcsname{78.906}
\expandafter\gdef\csname val@ppo.curve.BLUE.1000.1700.wins\endcsname{101}
\expandafter\gdef\csname val@ppo.curve.BLUE.1000.1800.ci_high\endcsname{87.718}
\expandafter\gdef\csname val@ppo.curve.BLUE.1000.1800.ci_low\endcsname{74.478}
\expandafter\gdef\csname val@ppo.curve.BLUE.1000.1800.completed\endcsname{128}
\expandafter\gdef\csname val@ppo.curve.BLUE.1000.1800.unfinished\endcsname{0}
\expandafter\gdef\csname val@ppo.curve.BLUE.1000.1800.win_rate\endcsname{82.031}
\expandafter\gdef\csname val@ppo.curve.BLUE.1000.1800.wins\endcsname{105}
\expandafter\gdef\csname val@ppo.curve.BLUE.1000.1900.ci_high\endcsname{89.652}
\expandafter\gdef\csname val@ppo.curve.BLUE.1000.1900.ci_low\endcsname{77.095}
\expandafter\gdef\csname val@ppo.curve.BLUE.1000.1900.completed\endcsname{128}
\expandafter\gdef\csname val@ppo.curve.BLUE.1000.1900.unfinished\endcsname{0}
\expandafter\gdef\csname val@ppo.curve.BLUE.1000.1900.win_rate\endcsname{84.375}
\expandafter\gdef\csname val@ppo.curve.BLUE.1000.1900.wins\endcsname{108}
\expandafter\gdef\csname val@ppo.curve.BLUE.1000.200.ci_high\endcsname{98.32}
\expandafter\gdef\csname val@ppo.curve.BLUE.1000.200.ci_low\endcsname{91.181}
\expandafter\gdef\csname val@ppo.curve.BLUE.1000.200.completed\endcsname{128}
\expandafter\gdef\csname val@ppo.curve.BLUE.1000.200.unfinished\endcsname{0}
\expandafter\gdef\csname val@ppo.curve.BLUE.1000.200.win_rate\endcsname{96.094}
\expandafter\gdef\csname val@ppo.curve.BLUE.1000.200.wins\endcsname{123}
\expandafter\gdef\csname val@ppo.curve.BLUE.1000.2000.ci_high\endcsname{89.012}
\expandafter\gdef\csname val@ppo.curve.BLUE.1000.2000.ci_low\endcsname{76.218}
\expandafter\gdef\csname val@ppo.curve.BLUE.1000.2000.completed\endcsname{128}
\expandafter\gdef\csname val@ppo.curve.BLUE.1000.2000.unfinished\endcsname{0}
\expandafter\gdef\csname val@ppo.curve.BLUE.1000.2000.win_rate\endcsname{83.594}
\expandafter\gdef\csname val@ppo.curve.BLUE.1000.2000.wins\endcsname{107}
\expandafter\gdef\csname val@ppo.curve.BLUE.1000.2100.ci_high\endcsname{89.652}
\expandafter\gdef\csname val@ppo.curve.BLUE.1000.2100.ci_low\endcsname{77.095}
\expandafter\gdef\csname val@ppo.curve.BLUE.1000.2100.completed\endcsname{128}
\expandafter\gdef\csname val@ppo.curve.BLUE.1000.2100.unfinished\endcsname{0}
\expandafter\gdef\csname val@ppo.curve.BLUE.1000.2100.win_rate\endcsname{84.375}
\expandafter\gdef\csname val@ppo.curve.BLUE.1000.2100.wins\endcsname{108}
\expandafter\gdef\csname val@ppo.curve.BLUE.1000.2200.ci_high\endcsname{84.409}
\expandafter\gdef\csname val@ppo.curve.BLUE.1000.2200.ci_low\endcsname{70.202}
\expandafter\gdef\csname val@ppo.curve.BLUE.1000.2200.completed\endcsname{128}
\expandafter\gdef\csname val@ppo.curve.BLUE.1000.2200.unfinished\endcsname{0}
\expandafter\gdef\csname val@ppo.curve.BLUE.1000.2200.win_rate\endcsname{78.125}
\expandafter\gdef\csname val@ppo.curve.BLUE.1000.2200.wins\endcsname{100}
\expandafter\gdef\csname val@ppo.curve.BLUE.1000.2300.ci_high\endcsname{83.737}
\expandafter\gdef\csname val@ppo.curve.BLUE.1000.2300.ci_low\endcsname{69.357}
\expandafter\gdef\csname val@ppo.curve.BLUE.1000.2300.completed\endcsname{128}
\expandafter\gdef\csname val@ppo.curve.BLUE.1000.2300.unfinished\endcsname{0}
\expandafter\gdef\csname val@ppo.curve.BLUE.1000.2300.win_rate\endcsname{77.344}
\expandafter\gdef\csname val@ppo.curve.BLUE.1000.2300.wins\endcsname{99}
\expandafter\gdef\csname val@ppo.curve.BLUE.1000.2400.ci_high\endcsname{89.012}
\expandafter\gdef\csname val@ppo.curve.BLUE.1000.2400.ci_low\endcsname{76.218}
\expandafter\gdef\csname val@ppo.curve.BLUE.1000.2400.completed\endcsname{128}
\expandafter\gdef\csname val@ppo.curve.BLUE.1000.2400.unfinished\endcsname{0}
\expandafter\gdef\csname val@ppo.curve.BLUE.1000.2400.win_rate\endcsname{83.594}
\expandafter\gdef\csname val@ppo.curve.BLUE.1000.2400.wins\endcsname{107}
\expandafter\gdef\csname val@ppo.curve.BLUE.1000.2500.ci_high\endcsname{85.079}
\expandafter\gdef\csname val@ppo.curve.BLUE.1000.2500.ci_low\endcsname{71.049}
\expandafter\gdef\csname val@ppo.curve.BLUE.1000.2500.completed\endcsname{128}
\expandafter\gdef\csname val@ppo.curve.BLUE.1000.2500.unfinished\endcsname{0}
\expandafter\gdef\csname val@ppo.curve.BLUE.1000.2500.win_rate\endcsname{78.906}
\expandafter\gdef\csname val@ppo.curve.BLUE.1000.2500.wins\endcsname{101}
\expandafter\gdef\csname val@ppo.curve.BLUE.1000.2600.ci_high\endcsname{88.367}
\expandafter\gdef\csname val@ppo.curve.BLUE.1000.2600.ci_low\endcsname{75.346}
\expandafter\gdef\csname val@ppo.curve.BLUE.1000.2600.completed\endcsname{128}
\expandafter\gdef\csname val@ppo.curve.BLUE.1000.2600.unfinished\endcsname{0}
\expandafter\gdef\csname val@ppo.curve.BLUE.1000.2600.win_rate\endcsname{82.812}
\expandafter\gdef\csname val@ppo.curve.BLUE.1000.2600.wins\endcsname{106}
\expandafter\gdef\csname val@ppo.curve.BLUE.1000.2700.ci_high\endcsname{85.744}
\expandafter\gdef\csname val@ppo.curve.BLUE.1000.2700.ci_low\endcsname{71.901}
\expandafter\gdef\csname val@ppo.curve.BLUE.1000.2700.completed\endcsname{128}
\expandafter\gdef\csname val@ppo.curve.BLUE.1000.2700.unfinished\endcsname{0}
\expandafter\gdef\csname val@ppo.curve.BLUE.1000.2700.win_rate\endcsname{79.688}
\expandafter\gdef\csname val@ppo.curve.BLUE.1000.2700.wins\endcsname{102}
\expandafter\gdef\csname val@ppo.curve.BLUE.1000.2800.ci_high\endcsname{84.409}
\expandafter\gdef\csname val@ppo.curve.BLUE.1000.2800.ci_low\endcsname{70.202}
\expandafter\gdef\csname val@ppo.curve.BLUE.1000.2800.completed\endcsname{128}
\expandafter\gdef\csname val@ppo.curve.BLUE.1000.2800.unfinished\endcsname{0}
\expandafter\gdef\csname val@ppo.curve.BLUE.1000.2800.win_rate\endcsname{78.125}
\expandafter\gdef\csname val@ppo.curve.BLUE.1000.2800.wins\endcsname{100}
\expandafter\gdef\csname val@ppo.curve.BLUE.1000.2900.ci_high\endcsname{89.012}
\expandafter\gdef\csname val@ppo.curve.BLUE.1000.2900.ci_low\endcsname{76.218}
\expandafter\gdef\csname val@ppo.curve.BLUE.1000.2900.completed\endcsname{128}
\expandafter\gdef\csname val@ppo.curve.BLUE.1000.2900.unfinished\endcsname{0}
\expandafter\gdef\csname val@ppo.curve.BLUE.1000.2900.win_rate\endcsname{83.594}
\expandafter\gdef\csname val@ppo.curve.BLUE.1000.2900.wins\endcsname{107}
\expandafter\gdef\csname val@ppo.curve.BLUE.1000.300.ci_high\endcsname{95.701}
\expandafter\gdef\csname val@ppo.curve.BLUE.1000.300.ci_low\endcsname{86.215}
\expandafter\gdef\csname val@ppo.curve.BLUE.1000.300.completed\endcsname{128}
\expandafter\gdef\csname val@ppo.curve.BLUE.1000.300.unfinished\endcsname{0}
\expandafter\gdef\csname val@ppo.curve.BLUE.1000.300.win_rate\endcsname{92.188}
\expandafter\gdef\csname val@ppo.curve.BLUE.1000.300.wins\endcsname{118}
\expandafter\gdef\csname val@ppo.curve.BLUE.1000.3000.ci_high\endcsname{92.157}
\expandafter\gdef\csname val@ppo.curve.BLUE.1000.3000.ci_low\endcsname{80.657}
\expandafter\gdef\csname val@ppo.curve.BLUE.1000.3000.completed\endcsname{128}
\expandafter\gdef\csname val@ppo.curve.BLUE.1000.3000.unfinished\endcsname{0}
\expandafter\gdef\csname val@ppo.curve.BLUE.1000.3000.win_rate\endcsname{87.5}
\expandafter\gdef\csname val@ppo.curve.BLUE.1000.3000.wins\endcsname{112}
\expandafter\gdef\csname val@ppo.curve.BLUE.1000.3100.ci_high\endcsname{89.012}
\expandafter\gdef\csname val@ppo.curve.BLUE.1000.3100.ci_low\endcsname{76.218}
\expandafter\gdef\csname val@ppo.curve.BLUE.1000.3100.completed\endcsname{128}
\expandafter\gdef\csname val@ppo.curve.BLUE.1000.3100.unfinished\endcsname{0}
\expandafter\gdef\csname val@ppo.curve.BLUE.1000.3100.win_rate\endcsname{83.594}
\expandafter\gdef\csname val@ppo.curve.BLUE.1000.3100.wins\endcsname{107}
\expandafter\gdef\csname val@ppo.curve.BLUE.1000.3200.ci_high\endcsname{83.061}
\expandafter\gdef\csname val@ppo.curve.BLUE.1000.3200.ci_low\endcsname{68.516}
\expandafter\gdef\csname val@ppo.curve.BLUE.1000.3200.completed\endcsname{128}
\expandafter\gdef\csname val@ppo.curve.BLUE.1000.3200.unfinished\endcsname{0}
\expandafter\gdef\csname val@ppo.curve.BLUE.1000.3200.win_rate\endcsname{76.562}
\expandafter\gdef\csname val@ppo.curve.BLUE.1000.3200.wins\endcsname{98}
\expandafter\gdef\csname val@ppo.curve.BLUE.1000.3300.ci_high\endcsname{88.367}
\expandafter\gdef\csname val@ppo.curve.BLUE.1000.3300.ci_low\endcsname{75.346}
\expandafter\gdef\csname val@ppo.curve.BLUE.1000.3300.completed\endcsname{128}
\expandafter\gdef\csname val@ppo.curve.BLUE.1000.3300.unfinished\endcsname{0}
\expandafter\gdef\csname val@ppo.curve.BLUE.1000.3300.win_rate\endcsname{82.812}
\expandafter\gdef\csname val@ppo.curve.BLUE.1000.3300.wins\endcsname{106}
\expandafter\gdef\csname val@ppo.curve.BLUE.1000.3400.ci_high\endcsname{92.157}
\expandafter\gdef\csname val@ppo.curve.BLUE.1000.3400.ci_low\endcsname{80.657}
\expandafter\gdef\csname val@ppo.curve.BLUE.1000.3400.completed\endcsname{128}
\expandafter\gdef\csname val@ppo.curve.BLUE.1000.3400.unfinished\endcsname{0}
\expandafter\gdef\csname val@ppo.curve.BLUE.1000.3400.win_rate\endcsname{87.5}
\expandafter\gdef\csname val@ppo.curve.BLUE.1000.3400.wins\endcsname{112}
\expandafter\gdef\csname val@ppo.curve.BLUE.1000.3500.ci_high\endcsname{85.079}
\expandafter\gdef\csname val@ppo.curve.BLUE.1000.3500.ci_low\endcsname{71.049}
\expandafter\gdef\csname val@ppo.curve.BLUE.1000.3500.completed\endcsname{128}
\expandafter\gdef\csname val@ppo.curve.BLUE.1000.3500.unfinished\endcsname{0}
\expandafter\gdef\csname val@ppo.curve.BLUE.1000.3500.win_rate\endcsname{78.906}
\expandafter\gdef\csname val@ppo.curve.BLUE.1000.3500.wins\endcsname{101}
\expandafter\gdef\csname val@ppo.curve.BLUE.1000.3600.ci_high\endcsname{85.079}
\expandafter\gdef\csname val@ppo.curve.BLUE.1000.3600.ci_low\endcsname{71.049}
\expandafter\gdef\csname val@ppo.curve.BLUE.1000.3600.completed\endcsname{128}
\expandafter\gdef\csname val@ppo.curve.BLUE.1000.3600.unfinished\endcsname{0}
\expandafter\gdef\csname val@ppo.curve.BLUE.1000.3600.win_rate\endcsname{78.906}
\expandafter\gdef\csname val@ppo.curve.BLUE.1000.3600.wins\endcsname{101}
\expandafter\gdef\csname val@ppo.curve.BLUE.1000.3700.ci_high\endcsname{87.718}
\expandafter\gdef\csname val@ppo.curve.BLUE.1000.3700.ci_low\endcsname{74.478}
\expandafter\gdef\csname val@ppo.curve.BLUE.1000.3700.completed\endcsname{128}
\expandafter\gdef\csname val@ppo.curve.BLUE.1000.3700.unfinished\endcsname{0}
\expandafter\gdef\csname val@ppo.curve.BLUE.1000.3700.win_rate\endcsname{82.031}
\expandafter\gdef\csname val@ppo.curve.BLUE.1000.3700.wins\endcsname{105}
\expandafter\gdef\csname val@ppo.curve.BLUE.1000.3800.ci_high\endcsname{79.633}
\expandafter\gdef\csname val@ppo.curve.BLUE.1000.3800.ci_low\endcsname{64.359}
\expandafter\gdef\csname val@ppo.curve.BLUE.1000.3800.completed\endcsname{128}
\expandafter\gdef\csname val@ppo.curve.BLUE.1000.3800.unfinished\endcsname{0}
\expandafter\gdef\csname val@ppo.curve.BLUE.1000.3800.win_rate\endcsname{72.656}
\expandafter\gdef\csname val@ppo.curve.BLUE.1000.3800.wins\endcsname{93}
\expandafter\gdef\csname val@ppo.curve.BLUE.1000.3900.ci_high\endcsname{84.409}
\expandafter\gdef\csname val@ppo.curve.BLUE.1000.3900.ci_low\endcsname{70.202}
\expandafter\gdef\csname val@ppo.curve.BLUE.1000.3900.completed\endcsname{128}
\expandafter\gdef\csname val@ppo.curve.BLUE.1000.3900.unfinished\endcsname{0}
\expandafter\gdef\csname val@ppo.curve.BLUE.1000.3900.win_rate\endcsname{78.125}
\expandafter\gdef\csname val@ppo.curve.BLUE.1000.3900.wins\endcsname{100}
\expandafter\gdef\csname val@ppo.curve.BLUE.1000.400.ci_high\endcsname{97.326}
\expandafter\gdef\csname val@ppo.curve.BLUE.1000.400.ci_low\endcsname{89.142}
\expandafter\gdef\csname val@ppo.curve.BLUE.1000.400.completed\endcsname{128}
\expandafter\gdef\csname val@ppo.curve.BLUE.1000.400.unfinished\endcsname{0}
\expandafter\gdef\csname val@ppo.curve.BLUE.1000.400.win_rate\endcsname{94.531}
\expandafter\gdef\csname val@ppo.curve.BLUE.1000.400.wins\endcsname{121}
\expandafter\gdef\csname val@ppo.curve.BLUE.1000.4000.ci_high\endcsname{87.064}
\expandafter\gdef\csname val@ppo.curve.BLUE.1000.4000.ci_low\endcsname{73.615}
\expandafter\gdef\csname val@ppo.curve.BLUE.1000.4000.completed\endcsname{128}
\expandafter\gdef\csname val@ppo.curve.BLUE.1000.4000.unfinished\endcsname{0}
\expandafter\gdef\csname val@ppo.curve.BLUE.1000.4000.win_rate\endcsname{81.25}
\expandafter\gdef\csname val@ppo.curve.BLUE.1000.4000.wins\endcsname{104}
\expandafter\gdef\csname val@ppo.curve.BLUE.1000.500.ci_high\endcsname{96.257}
\expandafter\gdef\csname val@ppo.curve.BLUE.1000.500.ci_low\endcsname{87.177}
\expandafter\gdef\csname val@ppo.curve.BLUE.1000.500.completed\endcsname{128}
\expandafter\gdef\csname val@ppo.curve.BLUE.1000.500.unfinished\endcsname{0}
\expandafter\gdef\csname val@ppo.curve.BLUE.1000.500.win_rate\endcsname{92.969}
\expandafter\gdef\csname val@ppo.curve.BLUE.1000.500.wins\endcsname{119}
\expandafter\gdef\csname val@ppo.curve.BLUE.1000.600.ci_high\endcsname{95.701}
\expandafter\gdef\csname val@ppo.curve.BLUE.1000.600.ci_low\endcsname{86.215}
\expandafter\gdef\csname val@ppo.curve.BLUE.1000.600.completed\endcsname{128}
\expandafter\gdef\csname val@ppo.curve.BLUE.1000.600.unfinished\endcsname{0}
\expandafter\gdef\csname val@ppo.curve.BLUE.1000.600.win_rate\endcsname{92.188}
\expandafter\gdef\csname val@ppo.curve.BLUE.1000.600.wins\endcsname{118}
\expandafter\gdef\csname val@ppo.curve.BLUE.1000.700.ci_high\endcsname{93.372}
\expandafter\gdef\csname val@ppo.curve.BLUE.1000.700.ci_low\endcsname{82.477}
\expandafter\gdef\csname val@ppo.curve.BLUE.1000.700.completed\endcsname{128}
\expandafter\gdef\csname val@ppo.curve.BLUE.1000.700.unfinished\endcsname{0}
\expandafter\gdef\csname val@ppo.curve.BLUE.1000.700.win_rate\endcsname{89.062}
\expandafter\gdef\csname val@ppo.curve.BLUE.1000.700.wins\endcsname{114}
\expandafter\gdef\csname val@ppo.curve.BLUE.1000.800.ci_high\endcsname{92.157}
\expandafter\gdef\csname val@ppo.curve.BLUE.1000.800.ci_low\endcsname{80.657}
\expandafter\gdef\csname val@ppo.curve.BLUE.1000.800.completed\endcsname{128}
\expandafter\gdef\csname val@ppo.curve.BLUE.1000.800.unfinished\endcsname{0}
\expandafter\gdef\csname val@ppo.curve.BLUE.1000.800.win_rate\endcsname{87.5}
\expandafter\gdef\csname val@ppo.curve.BLUE.1000.800.wins\endcsname{112}
\expandafter\gdef\csname val@ppo.curve.BLUE.1000.900.ci_high\endcsname{92.157}
\expandafter\gdef\csname val@ppo.curve.BLUE.1000.900.ci_low\endcsname{80.657}
\expandafter\gdef\csname val@ppo.curve.BLUE.1000.900.completed\endcsname{128}
\expandafter\gdef\csname val@ppo.curve.BLUE.1000.900.unfinished\endcsname{0}
\expandafter\gdef\csname val@ppo.curve.BLUE.1000.900.win_rate\endcsname{87.5}
\expandafter\gdef\csname val@ppo.curve.BLUE.1000.900.wins\endcsname{112}
\expandafter\gdef\csname val@ppo.curve.BLUE.1000.mean_win_rate\endcsname{84.337}
\expandafter\gdef\csname val@ppo.curve.BLUE.2000.0.ci_high\endcsname{99.862}
\expandafter\gdef\csname val@ppo.curve.BLUE.2000.0.ci_low\endcsname{95.707}
\expandafter\gdef\csname val@ppo.curve.BLUE.2000.0.completed\endcsname{128}
\expandafter\gdef\csname val@ppo.curve.BLUE.2000.0.unfinished\endcsname{0}
\expandafter\gdef\csname val@ppo.curve.BLUE.2000.0.win_rate\endcsname{99.219}
\expandafter\gdef\csname val@ppo.curve.BLUE.2000.0.wins\endcsname{127}
\expandafter\gdef\csname val@ppo.curve.BLUE.2000.100.ci_high\endcsname{98.778}
\expandafter\gdef\csname val@ppo.curve.BLUE.2000.100.ci_low\endcsname{92.24}
\expandafter\gdef\csname val@ppo.curve.BLUE.2000.100.completed\endcsname{128}
\expandafter\gdef\csname val@ppo.curve.BLUE.2000.100.unfinished\endcsname{0}
\expandafter\gdef\csname val@ppo.curve.BLUE.2000.100.win_rate\endcsname{96.875}
\expandafter\gdef\csname val@ppo.curve.BLUE.2000.100.wins\endcsname{124}
\expandafter\gdef\csname val@ppo.curve.BLUE.2000.1000.ci_high\endcsname{87.718}
\expandafter\gdef\csname val@ppo.curve.BLUE.2000.1000.ci_low\endcsname{74.478}
\expandafter\gdef\csname val@ppo.curve.BLUE.2000.1000.completed\endcsname{128}
\expandafter\gdef\csname val@ppo.curve.BLUE.2000.1000.unfinished\endcsname{0}
\expandafter\gdef\csname val@ppo.curve.BLUE.2000.1000.win_rate\endcsname{82.031}
\expandafter\gdef\csname val@ppo.curve.BLUE.2000.1000.wins\endcsname{105}
\expandafter\gdef\csname val@ppo.curve.BLUE.2000.1100.ci_high\endcsname{93.372}
\expandafter\gdef\csname val@ppo.curve.BLUE.2000.1100.ci_low\endcsname{82.477}
\expandafter\gdef\csname val@ppo.curve.BLUE.2000.1100.completed\endcsname{128}
\expandafter\gdef\csname val@ppo.curve.BLUE.2000.1100.unfinished\endcsname{0}
\expandafter\gdef\csname val@ppo.curve.BLUE.2000.1100.win_rate\endcsname{89.062}
\expandafter\gdef\csname val@ppo.curve.BLUE.2000.1100.wins\endcsname{114}
\expandafter\gdef\csname val@ppo.curve.BLUE.2000.1200.ci_high\endcsname{87.064}
\expandafter\gdef\csname val@ppo.curve.BLUE.2000.1200.ci_low\endcsname{73.615}
\expandafter\gdef\csname val@ppo.curve.BLUE.2000.1200.completed\endcsname{128}
\expandafter\gdef\csname val@ppo.curve.BLUE.2000.1200.unfinished\endcsname{0}
\expandafter\gdef\csname val@ppo.curve.BLUE.2000.1200.win_rate\endcsname{81.25}
\expandafter\gdef\csname val@ppo.curve.BLUE.2000.1200.wins\endcsname{104}
\expandafter\gdef\csname val@ppo.curve.BLUE.2000.1300.ci_high\endcsname{88.367}
\expandafter\gdef\csname val@ppo.curve.BLUE.2000.1300.ci_low\endcsname{75.346}
\expandafter\gdef\csname val@ppo.curve.BLUE.2000.1300.completed\endcsname{128}
\expandafter\gdef\csname val@ppo.curve.BLUE.2000.1300.unfinished\endcsname{0}
\expandafter\gdef\csname val@ppo.curve.BLUE.2000.1300.win_rate\endcsname{82.812}
\expandafter\gdef\csname val@ppo.curve.BLUE.2000.1300.wins\endcsname{106}
\expandafter\gdef\csname val@ppo.curve.BLUE.2000.1400.ci_high\endcsname{86.406}
\expandafter\gdef\csname val@ppo.curve.BLUE.2000.1400.ci_low\endcsname{72.756}
\expandafter\gdef\csname val@ppo.curve.BLUE.2000.1400.completed\endcsname{128}
\expandafter\gdef\csname val@ppo.curve.BLUE.2000.1400.unfinished\endcsname{0}
\expandafter\gdef\csname val@ppo.curve.BLUE.2000.1400.win_rate\endcsname{80.469}
\expandafter\gdef\csname val@ppo.curve.BLUE.2000.1400.wins\endcsname{103}
\expandafter\gdef\csname val@ppo.curve.BLUE.2000.1500.ci_high\endcsname{85.744}
\expandafter\gdef\csname val@ppo.curve.BLUE.2000.1500.ci_low\endcsname{71.901}
\expandafter\gdef\csname val@ppo.curve.BLUE.2000.1500.completed\endcsname{128}
\expandafter\gdef\csname val@ppo.curve.BLUE.2000.1500.unfinished\endcsname{0}
\expandafter\gdef\csname val@ppo.curve.BLUE.2000.1500.win_rate\endcsname{79.688}
\expandafter\gdef\csname val@ppo.curve.BLUE.2000.1500.wins\endcsname{102}
\expandafter\gdef\csname val@ppo.curve.BLUE.2000.1600.ci_high\endcsname{89.652}
\expandafter\gdef\csname val@ppo.curve.BLUE.2000.1600.ci_low\endcsname{77.095}
\expandafter\gdef\csname val@ppo.curve.BLUE.2000.1600.completed\endcsname{128}
\expandafter\gdef\csname val@ppo.curve.BLUE.2000.1600.unfinished\endcsname{0}
\expandafter\gdef\csname val@ppo.curve.BLUE.2000.1600.win_rate\endcsname{84.375}
\expandafter\gdef\csname val@ppo.curve.BLUE.2000.1600.wins\endcsname{108}
\expandafter\gdef\csname val@ppo.curve.BLUE.2000.1700.ci_high\endcsname{85.079}
\expandafter\gdef\csname val@ppo.curve.BLUE.2000.1700.ci_low\endcsname{71.049}
\expandafter\gdef\csname val@ppo.curve.BLUE.2000.1700.completed\endcsname{128}
\expandafter\gdef\csname val@ppo.curve.BLUE.2000.1700.unfinished\endcsname{0}
\expandafter\gdef\csname val@ppo.curve.BLUE.2000.1700.win_rate\endcsname{78.906}
\expandafter\gdef\csname val@ppo.curve.BLUE.2000.1700.wins\endcsname{101}
\expandafter\gdef\csname val@ppo.curve.BLUE.2000.1800.ci_high\endcsname{83.737}
\expandafter\gdef\csname val@ppo.curve.BLUE.2000.1800.ci_low\endcsname{69.357}
\expandafter\gdef\csname val@ppo.curve.BLUE.2000.1800.completed\endcsname{128}
\expandafter\gdef\csname val@ppo.curve.BLUE.2000.1800.unfinished\endcsname{0}
\expandafter\gdef\csname val@ppo.curve.BLUE.2000.1800.win_rate\endcsname{77.344}
\expandafter\gdef\csname val@ppo.curve.BLUE.2000.1800.wins\endcsname{99}
\expandafter\gdef\csname val@ppo.curve.BLUE.2000.1900.ci_high\endcsname{83.737}
\expandafter\gdef\csname val@ppo.curve.BLUE.2000.1900.ci_low\endcsname{69.357}
\expandafter\gdef\csname val@ppo.curve.BLUE.2000.1900.completed\endcsname{128}
\expandafter\gdef\csname val@ppo.curve.BLUE.2000.1900.unfinished\endcsname{0}
\expandafter\gdef\csname val@ppo.curve.BLUE.2000.1900.win_rate\endcsname{77.344}
\expandafter\gdef\csname val@ppo.curve.BLUE.2000.1900.wins\endcsname{99}
\expandafter\gdef\csname val@ppo.curve.BLUE.2000.200.ci_high\endcsname{98.32}
\expandafter\gdef\csname val@ppo.curve.BLUE.2000.200.ci_low\endcsname{91.181}
\expandafter\gdef\csname val@ppo.curve.BLUE.2000.200.completed\endcsname{128}
\expandafter\gdef\csname val@ppo.curve.BLUE.2000.200.unfinished\endcsname{0}
\expandafter\gdef\csname val@ppo.curve.BLUE.2000.200.win_rate\endcsname{96.094}
\expandafter\gdef\csname val@ppo.curve.BLUE.2000.200.wins\endcsname{123}
\expandafter\gdef\csname val@ppo.curve.BLUE.2000.2000.ci_high\endcsname{89.652}
\expandafter\gdef\csname val@ppo.curve.BLUE.2000.2000.ci_low\endcsname{77.095}
\expandafter\gdef\csname val@ppo.curve.BLUE.2000.2000.completed\endcsname{128}
\expandafter\gdef\csname val@ppo.curve.BLUE.2000.2000.unfinished\endcsname{0}
\expandafter\gdef\csname val@ppo.curve.BLUE.2000.2000.win_rate\endcsname{84.375}
\expandafter\gdef\csname val@ppo.curve.BLUE.2000.2000.wins\endcsname{108}
\expandafter\gdef\csname val@ppo.curve.BLUE.2000.2100.ci_high\endcsname{87.064}
\expandafter\gdef\csname val@ppo.curve.BLUE.2000.2100.ci_low\endcsname{73.615}
\expandafter\gdef\csname val@ppo.curve.BLUE.2000.2100.completed\endcsname{128}
\expandafter\gdef\csname val@ppo.curve.BLUE.2000.2100.unfinished\endcsname{0}
\expandafter\gdef\csname val@ppo.curve.BLUE.2000.2100.win_rate\endcsname{81.25}
\expandafter\gdef\csname val@ppo.curve.BLUE.2000.2100.wins\endcsname{104}
\expandafter\gdef\csname val@ppo.curve.BLUE.2000.2200.ci_high\endcsname{82.381}
\expandafter\gdef\csname val@ppo.curve.BLUE.2000.2200.ci_low\endcsname{67.679}
\expandafter\gdef\csname val@ppo.curve.BLUE.2000.2200.completed\endcsname{128}
\expandafter\gdef\csname val@ppo.curve.BLUE.2000.2200.unfinished\endcsname{0}
\expandafter\gdef\csname val@ppo.curve.BLUE.2000.2200.win_rate\endcsname{75.781}
\expandafter\gdef\csname val@ppo.curve.BLUE.2000.2200.wins\endcsname{97}
\expandafter\gdef\csname val@ppo.curve.BLUE.2000.2300.ci_high\endcsname{84.409}
\expandafter\gdef\csname val@ppo.curve.BLUE.2000.2300.ci_low\endcsname{70.202}
\expandafter\gdef\csname val@ppo.curve.BLUE.2000.2300.completed\endcsname{128}
\expandafter\gdef\csname val@ppo.curve.BLUE.2000.2300.unfinished\endcsname{0}
\expandafter\gdef\csname val@ppo.curve.BLUE.2000.2300.win_rate\endcsname{78.125}
\expandafter\gdef\csname val@ppo.curve.BLUE.2000.2300.wins\endcsname{100}
\expandafter\gdef\csname val@ppo.curve.BLUE.2000.2400.ci_high\endcsname{87.718}
\expandafter\gdef\csname val@ppo.curve.BLUE.2000.2400.ci_low\endcsname{74.478}
\expandafter\gdef\csname val@ppo.curve.BLUE.2000.2400.completed\endcsname{128}
\expandafter\gdef\csname val@ppo.curve.BLUE.2000.2400.unfinished\endcsname{0}
\expandafter\gdef\csname val@ppo.curve.BLUE.2000.2400.win_rate\endcsname{82.031}
\expandafter\gdef\csname val@ppo.curve.BLUE.2000.2400.wins\endcsname{105}
\expandafter\gdef\csname val@ppo.curve.BLUE.2000.2500.ci_high\endcsname{86.406}
\expandafter\gdef\csname val@ppo.curve.BLUE.2000.2500.ci_low\endcsname{72.756}
\expandafter\gdef\csname val@ppo.curve.BLUE.2000.2500.completed\endcsname{128}
\expandafter\gdef\csname val@ppo.curve.BLUE.2000.2500.unfinished\endcsname{0}
\expandafter\gdef\csname val@ppo.curve.BLUE.2000.2500.win_rate\endcsname{80.469}
\expandafter\gdef\csname val@ppo.curve.BLUE.2000.2500.wins\endcsname{103}
\expandafter\gdef\csname val@ppo.curve.BLUE.2000.2600.ci_high\endcsname{83.737}
\expandafter\gdef\csname val@ppo.curve.BLUE.2000.2600.ci_low\endcsname{69.357}
\expandafter\gdef\csname val@ppo.curve.BLUE.2000.2600.completed\endcsname{128}
\expandafter\gdef\csname val@ppo.curve.BLUE.2000.2600.unfinished\endcsname{0}
\expandafter\gdef\csname val@ppo.curve.BLUE.2000.2600.win_rate\endcsname{77.344}
\expandafter\gdef\csname val@ppo.curve.BLUE.2000.2600.wins\endcsname{99}
\expandafter\gdef\csname val@ppo.curve.BLUE.2000.2700.ci_high\endcsname{83.737}
\expandafter\gdef\csname val@ppo.curve.BLUE.2000.2700.ci_low\endcsname{69.357}
\expandafter\gdef\csname val@ppo.curve.BLUE.2000.2700.completed\endcsname{128}
\expandafter\gdef\csname val@ppo.curve.BLUE.2000.2700.unfinished\endcsname{0}
\expandafter\gdef\csname val@ppo.curve.BLUE.2000.2700.win_rate\endcsname{77.344}
\expandafter\gdef\csname val@ppo.curve.BLUE.2000.2700.wins\endcsname{99}
\expandafter\gdef\csname val@ppo.curve.BLUE.2000.2800.ci_high\endcsname{90.916}
\expandafter\gdef\csname val@ppo.curve.BLUE.2000.2800.ci_low\endcsname{78.865}
\expandafter\gdef\csname val@ppo.curve.BLUE.2000.2800.completed\endcsname{128}
\expandafter\gdef\csname val@ppo.curve.BLUE.2000.2800.unfinished\endcsname{0}
\expandafter\gdef\csname val@ppo.curve.BLUE.2000.2800.win_rate\endcsname{85.938}
\expandafter\gdef\csname val@ppo.curve.BLUE.2000.2800.wins\endcsname{110}
\expandafter\gdef\csname val@ppo.curve.BLUE.2000.2900.ci_high\endcsname{88.367}
\expandafter\gdef\csname val@ppo.curve.BLUE.2000.2900.ci_low\endcsname{75.346}
\expandafter\gdef\csname val@ppo.curve.BLUE.2000.2900.completed\endcsname{128}
\expandafter\gdef\csname val@ppo.curve.BLUE.2000.2900.unfinished\endcsname{0}
\expandafter\gdef\csname val@ppo.curve.BLUE.2000.2900.win_rate\endcsname{82.812}
\expandafter\gdef\csname val@ppo.curve.BLUE.2000.2900.wins\endcsname{106}
\expandafter\gdef\csname val@ppo.curve.BLUE.2000.300.ci_high\endcsname{93.372}
\expandafter\gdef\csname val@ppo.curve.BLUE.2000.300.ci_low\endcsname{82.477}
\expandafter\gdef\csname val@ppo.curve.BLUE.2000.300.completed\endcsname{128}
\expandafter\gdef\csname val@ppo.curve.BLUE.2000.300.unfinished\endcsname{0}
\expandafter\gdef\csname val@ppo.curve.BLUE.2000.300.win_rate\endcsname{89.062}
\expandafter\gdef\csname val@ppo.curve.BLUE.2000.300.wins\endcsname{114}
\expandafter\gdef\csname val@ppo.curve.BLUE.2000.3000.ci_high\endcsname{85.079}
\expandafter\gdef\csname val@ppo.curve.BLUE.2000.3000.ci_low\endcsname{71.049}
\expandafter\gdef\csname val@ppo.curve.BLUE.2000.3000.completed\endcsname{128}
\expandafter\gdef\csname val@ppo.curve.BLUE.2000.3000.unfinished\endcsname{0}
\expandafter\gdef\csname val@ppo.curve.BLUE.2000.3000.win_rate\endcsname{78.906}
\expandafter\gdef\csname val@ppo.curve.BLUE.2000.3000.wins\endcsname{101}
\expandafter\gdef\csname val@ppo.curve.BLUE.2000.3100.ci_high\endcsname{87.718}
\expandafter\gdef\csname val@ppo.curve.BLUE.2000.3100.ci_low\endcsname{74.478}
\expandafter\gdef\csname val@ppo.curve.BLUE.2000.3100.completed\endcsname{128}
\expandafter\gdef\csname val@ppo.curve.BLUE.2000.3100.unfinished\endcsname{0}
\expandafter\gdef\csname val@ppo.curve.BLUE.2000.3100.win_rate\endcsname{82.031}
\expandafter\gdef\csname val@ppo.curve.BLUE.2000.3100.wins\endcsname{105}
\expandafter\gdef\csname val@ppo.curve.BLUE.2000.3200.ci_high\endcsname{79.633}
\expandafter\gdef\csname val@ppo.curve.BLUE.2000.3200.ci_low\endcsname{64.359}
\expandafter\gdef\csname val@ppo.curve.BLUE.2000.3200.completed\endcsname{128}
\expandafter\gdef\csname val@ppo.curve.BLUE.2000.3200.unfinished\endcsname{0}
\expandafter\gdef\csname val@ppo.curve.BLUE.2000.3200.win_rate\endcsname{72.656}
\expandafter\gdef\csname val@ppo.curve.BLUE.2000.3200.wins\endcsname{93}
\expandafter\gdef\csname val@ppo.curve.BLUE.2000.3300.ci_high\endcsname{90.287}
\expandafter\gdef\csname val@ppo.curve.BLUE.2000.3300.ci_low\endcsname{77.977}
\expandafter\gdef\csname val@ppo.curve.BLUE.2000.3300.completed\endcsname{128}
\expandafter\gdef\csname val@ppo.curve.BLUE.2000.3300.unfinished\endcsname{0}
\expandafter\gdef\csname val@ppo.curve.BLUE.2000.3300.win_rate\endcsname{85.156}
\expandafter\gdef\csname val@ppo.curve.BLUE.2000.3300.wins\endcsname{109}
\expandafter\gdef\csname val@ppo.curve.BLUE.2000.3400.ci_high\endcsname{87.064}
\expandafter\gdef\csname val@ppo.curve.BLUE.2000.3400.ci_low\endcsname{73.615}
\expandafter\gdef\csname val@ppo.curve.BLUE.2000.3400.completed\endcsname{128}
\expandafter\gdef\csname val@ppo.curve.BLUE.2000.3400.unfinished\endcsname{0}
\expandafter\gdef\csname val@ppo.curve.BLUE.2000.3400.win_rate\endcsname{81.25}
\expandafter\gdef\csname val@ppo.curve.BLUE.2000.3400.wins\endcsname{104}
\expandafter\gdef\csname val@ppo.curve.BLUE.2000.3500.ci_high\endcsname{90.916}
\expandafter\gdef\csname val@ppo.curve.BLUE.2000.3500.ci_low\endcsname{78.865}
\expandafter\gdef\csname val@ppo.curve.BLUE.2000.3500.completed\endcsname{128}
\expandafter\gdef\csname val@ppo.curve.BLUE.2000.3500.unfinished\endcsname{0}
\expandafter\gdef\csname val@ppo.curve.BLUE.2000.3500.win_rate\endcsname{85.938}
\expandafter\gdef\csname val@ppo.curve.BLUE.2000.3500.wins\endcsname{110}
\expandafter\gdef\csname val@ppo.curve.BLUE.2000.3600.ci_high\endcsname{77.542}
\expandafter\gdef\csname val@ppo.curve.BLUE.2000.3600.ci_low\endcsname{61.899}
\expandafter\gdef\csname val@ppo.curve.BLUE.2000.3600.completed\endcsname{128}
\expandafter\gdef\csname val@ppo.curve.BLUE.2000.3600.unfinished\endcsname{0}
\expandafter\gdef\csname val@ppo.curve.BLUE.2000.3600.win_rate\endcsname{70.312}
\expandafter\gdef\csname val@ppo.curve.BLUE.2000.3600.wins\endcsname{90}
\expandafter\gdef\csname val@ppo.curve.BLUE.2000.3700.ci_high\endcsname{83.737}
\expandafter\gdef\csname val@ppo.curve.BLUE.2000.3700.ci_low\endcsname{69.357}
\expandafter\gdef\csname val@ppo.curve.BLUE.2000.3700.completed\endcsname{128}
\expandafter\gdef\csname val@ppo.curve.BLUE.2000.3700.unfinished\endcsname{0}
\expandafter\gdef\csname val@ppo.curve.BLUE.2000.3700.win_rate\endcsname{77.344}
\expandafter\gdef\csname val@ppo.curve.BLUE.2000.3700.wins\endcsname{99}
\expandafter\gdef\csname val@ppo.curve.BLUE.2000.3800.ci_high\endcsname{87.718}
\expandafter\gdef\csname val@ppo.curve.BLUE.2000.3800.ci_low\endcsname{74.478}
\expandafter\gdef\csname val@ppo.curve.BLUE.2000.3800.completed\endcsname{128}
\expandafter\gdef\csname val@ppo.curve.BLUE.2000.3800.unfinished\endcsname{0}
\expandafter\gdef\csname val@ppo.curve.BLUE.2000.3800.win_rate\endcsname{82.031}
\expandafter\gdef\csname val@ppo.curve.BLUE.2000.3800.wins\endcsname{105}
\expandafter\gdef\csname val@ppo.curve.BLUE.2000.3900.ci_high\endcsname{84.409}
\expandafter\gdef\csname val@ppo.curve.BLUE.2000.3900.ci_low\endcsname{70.202}
\expandafter\gdef\csname val@ppo.curve.BLUE.2000.3900.completed\endcsname{128}
\expandafter\gdef\csname val@ppo.curve.BLUE.2000.3900.unfinished\endcsname{0}
\expandafter\gdef\csname val@ppo.curve.BLUE.2000.3900.win_rate\endcsname{78.125}
\expandafter\gdef\csname val@ppo.curve.BLUE.2000.3900.wins\endcsname{100}
\expandafter\gdef\csname val@ppo.curve.BLUE.2000.400.ci_high\endcsname{93.968}
\expandafter\gdef\csname val@ppo.curve.BLUE.2000.400.ci_low\endcsname{83.398}
\expandafter\gdef\csname val@ppo.curve.BLUE.2000.400.completed\endcsname{128}
\expandafter\gdef\csname val@ppo.curve.BLUE.2000.400.unfinished\endcsname{0}
\expandafter\gdef\csname val@ppo.curve.BLUE.2000.400.win_rate\endcsname{89.844}
\expandafter\gdef\csname val@ppo.curve.BLUE.2000.400.wins\endcsname{115}
\expandafter\gdef\csname val@ppo.curve.BLUE.2000.4000.ci_high\endcsname{90.916}
\expandafter\gdef\csname val@ppo.curve.BLUE.2000.4000.ci_low\endcsname{78.865}
\expandafter\gdef\csname val@ppo.curve.BLUE.2000.4000.completed\endcsname{128}
\expandafter\gdef\csname val@ppo.curve.BLUE.2000.4000.unfinished\endcsname{0}
\expandafter\gdef\csname val@ppo.curve.BLUE.2000.4000.win_rate\endcsname{85.938}
\expandafter\gdef\csname val@ppo.curve.BLUE.2000.4000.wins\endcsname{110}
\expandafter\gdef\csname val@ppo.curve.BLUE.2000.500.ci_high\endcsname{91.54}
\expandafter\gdef\csname val@ppo.curve.BLUE.2000.500.ci_low\endcsname{79.758}
\expandafter\gdef\csname val@ppo.curve.BLUE.2000.500.completed\endcsname{128}
\expandafter\gdef\csname val@ppo.curve.BLUE.2000.500.unfinished\endcsname{0}
\expandafter\gdef\csname val@ppo.curve.BLUE.2000.500.win_rate\endcsname{86.719}
\expandafter\gdef\csname val@ppo.curve.BLUE.2000.500.wins\endcsname{111}
\expandafter\gdef\csname val@ppo.curve.BLUE.2000.600.ci_high\endcsname{95.701}
\expandafter\gdef\csname val@ppo.curve.BLUE.2000.600.ci_low\endcsname{86.215}
\expandafter\gdef\csname val@ppo.curve.BLUE.2000.600.completed\endcsname{128}
\expandafter\gdef\csname val@ppo.curve.BLUE.2000.600.unfinished\endcsname{0}
\expandafter\gdef\csname val@ppo.curve.BLUE.2000.600.win_rate\endcsname{92.188}
\expandafter\gdef\csname val@ppo.curve.BLUE.2000.600.wins\endcsname{118}
\expandafter\gdef\csname val@ppo.curve.BLUE.2000.700.ci_high\endcsname{93.968}
\expandafter\gdef\csname val@ppo.curve.BLUE.2000.700.ci_low\endcsname{83.398}
\expandafter\gdef\csname val@ppo.curve.BLUE.2000.700.completed\endcsname{128}
\expandafter\gdef\csname val@ppo.curve.BLUE.2000.700.unfinished\endcsname{0}
\expandafter\gdef\csname val@ppo.curve.BLUE.2000.700.win_rate\endcsname{89.844}
\expandafter\gdef\csname val@ppo.curve.BLUE.2000.700.wins\endcsname{115}
\expandafter\gdef\csname val@ppo.curve.BLUE.2000.800.ci_high\endcsname{95.134}
\expandafter\gdef\csname val@ppo.curve.BLUE.2000.800.ci_low\endcsname{85.266}
\expandafter\gdef\csname val@ppo.curve.BLUE.2000.800.completed\endcsname{128}
\expandafter\gdef\csname val@ppo.curve.BLUE.2000.800.unfinished\endcsname{0}
\expandafter\gdef\csname val@ppo.curve.BLUE.2000.800.win_rate\endcsname{91.406}
\expandafter\gdef\csname val@ppo.curve.BLUE.2000.800.wins\endcsname{117}
\expandafter\gdef\csname val@ppo.curve.BLUE.2000.900.ci_high\endcsname{90.916}
\expandafter\gdef\csname val@ppo.curve.BLUE.2000.900.ci_low\endcsname{78.865}
\expandafter\gdef\csname val@ppo.curve.BLUE.2000.900.completed\endcsname{128}
\expandafter\gdef\csname val@ppo.curve.BLUE.2000.900.unfinished\endcsname{0}
\expandafter\gdef\csname val@ppo.curve.BLUE.2000.900.win_rate\endcsname{85.938}
\expandafter\gdef\csname val@ppo.curve.BLUE.2000.900.wins\endcsname{110}
\expandafter\gdef\csname val@ppo.curve.BLUE.2000.mean_win_rate\endcsname{83.308}
\expandafter\gdef\csname val@ppo.curve.BLUE.4000.0.ci_high\endcsname{99.2}
\expandafter\gdef\csname val@ppo.curve.BLUE.4000.0.ci_low\endcsname{93.336}
\expandafter\gdef\csname val@ppo.curve.BLUE.4000.0.completed\endcsname{128}
\expandafter\gdef\csname val@ppo.curve.BLUE.4000.0.unfinished\endcsname{0}
\expandafter\gdef\csname val@ppo.curve.BLUE.4000.0.win_rate\endcsname{97.656}
\expandafter\gdef\csname val@ppo.curve.BLUE.4000.0.wins\endcsname{125}
\expandafter\gdef\csname val@ppo.curve.BLUE.4000.100.ci_high\endcsname{98.778}
\expandafter\gdef\csname val@ppo.curve.BLUE.4000.100.ci_low\endcsname{92.24}
\expandafter\gdef\csname val@ppo.curve.BLUE.4000.100.completed\endcsname{128}
\expandafter\gdef\csname val@ppo.curve.BLUE.4000.100.unfinished\endcsname{0}
\expandafter\gdef\csname val@ppo.curve.BLUE.4000.100.win_rate\endcsname{96.875}
\expandafter\gdef\csname val@ppo.curve.BLUE.4000.100.wins\endcsname{124}
\expandafter\gdef\csname val@ppo.curve.BLUE.4000.1000.ci_high\endcsname{91.54}
\expandafter\gdef\csname val@ppo.curve.BLUE.4000.1000.ci_low\endcsname{79.758}
\expandafter\gdef\csname val@ppo.curve.BLUE.4000.1000.completed\endcsname{128}
\expandafter\gdef\csname val@ppo.curve.BLUE.4000.1000.unfinished\endcsname{0}
\expandafter\gdef\csname val@ppo.curve.BLUE.4000.1000.win_rate\endcsname{86.719}
\expandafter\gdef\csname val@ppo.curve.BLUE.4000.1000.wins\endcsname{111}
\expandafter\gdef\csname val@ppo.curve.BLUE.4000.1100.ci_high\endcsname{90.916}
\expandafter\gdef\csname val@ppo.curve.BLUE.4000.1100.ci_low\endcsname{78.865}
\expandafter\gdef\csname val@ppo.curve.BLUE.4000.1100.completed\endcsname{128}
\expandafter\gdef\csname val@ppo.curve.BLUE.4000.1100.unfinished\endcsname{0}
\expandafter\gdef\csname val@ppo.curve.BLUE.4000.1100.win_rate\endcsname{85.938}
\expandafter\gdef\csname val@ppo.curve.BLUE.4000.1100.wins\endcsname{110}
\expandafter\gdef\csname val@ppo.curve.BLUE.4000.1200.ci_high\endcsname{93.968}
\expandafter\gdef\csname val@ppo.curve.BLUE.4000.1200.ci_low\endcsname{83.398}
\expandafter\gdef\csname val@ppo.curve.BLUE.4000.1200.completed\endcsname{128}
\expandafter\gdef\csname val@ppo.curve.BLUE.4000.1200.unfinished\endcsname{0}
\expandafter\gdef\csname val@ppo.curve.BLUE.4000.1200.win_rate\endcsname{89.844}
\expandafter\gdef\csname val@ppo.curve.BLUE.4000.1200.wins\endcsname{115}
\expandafter\gdef\csname val@ppo.curve.BLUE.4000.1300.ci_high\endcsname{89.012}
\expandafter\gdef\csname val@ppo.curve.BLUE.4000.1300.ci_low\endcsname{76.218}
\expandafter\gdef\csname val@ppo.curve.BLUE.4000.1300.completed\endcsname{128}
\expandafter\gdef\csname val@ppo.curve.BLUE.4000.1300.unfinished\endcsname{0}
\expandafter\gdef\csname val@ppo.curve.BLUE.4000.1300.win_rate\endcsname{83.594}
\expandafter\gdef\csname val@ppo.curve.BLUE.4000.1300.wins\endcsname{107}
\expandafter\gdef\csname val@ppo.curve.BLUE.4000.1400.ci_high\endcsname{91.54}
\expandafter\gdef\csname val@ppo.curve.BLUE.4000.1400.ci_low\endcsname{79.758}
\expandafter\gdef\csname val@ppo.curve.BLUE.4000.1400.completed\endcsname{128}
\expandafter\gdef\csname val@ppo.curve.BLUE.4000.1400.unfinished\endcsname{0}
\expandafter\gdef\csname val@ppo.curve.BLUE.4000.1400.win_rate\endcsname{86.719}
\expandafter\gdef\csname val@ppo.curve.BLUE.4000.1400.wins\endcsname{111}
\expandafter\gdef\csname val@ppo.curve.BLUE.4000.1500.ci_high\endcsname{87.718}
\expandafter\gdef\csname val@ppo.curve.BLUE.4000.1500.ci_low\endcsname{74.478}
\expandafter\gdef\csname val@ppo.curve.BLUE.4000.1500.completed\endcsname{128}
\expandafter\gdef\csname val@ppo.curve.BLUE.4000.1500.unfinished\endcsname{0}
\expandafter\gdef\csname val@ppo.curve.BLUE.4000.1500.win_rate\endcsname{82.031}
\expandafter\gdef\csname val@ppo.curve.BLUE.4000.1500.wins\endcsname{105}
\expandafter\gdef\csname val@ppo.curve.BLUE.4000.1600.ci_high\endcsname{92.157}
\expandafter\gdef\csname val@ppo.curve.BLUE.4000.1600.ci_low\endcsname{80.657}
\expandafter\gdef\csname val@ppo.curve.BLUE.4000.1600.completed\endcsname{128}
\expandafter\gdef\csname val@ppo.curve.BLUE.4000.1600.unfinished\endcsname{0}
\expandafter\gdef\csname val@ppo.curve.BLUE.4000.1600.win_rate\endcsname{87.5}
\expandafter\gdef\csname val@ppo.curve.BLUE.4000.1600.wins\endcsname{112}
\expandafter\gdef\csname val@ppo.curve.BLUE.4000.1700.ci_high\endcsname{89.652}
\expandafter\gdef\csname val@ppo.curve.BLUE.4000.1700.ci_low\endcsname{77.095}
\expandafter\gdef\csname val@ppo.curve.BLUE.4000.1700.completed\endcsname{128}
\expandafter\gdef\csname val@ppo.curve.BLUE.4000.1700.unfinished\endcsname{0}
\expandafter\gdef\csname val@ppo.curve.BLUE.4000.1700.win_rate\endcsname{84.375}
\expandafter\gdef\csname val@ppo.curve.BLUE.4000.1700.wins\endcsname{108}
\expandafter\gdef\csname val@ppo.curve.BLUE.4000.1800.ci_high\endcsname{89.652}
\expandafter\gdef\csname val@ppo.curve.BLUE.4000.1800.ci_low\endcsname{77.095}
\expandafter\gdef\csname val@ppo.curve.BLUE.4000.1800.completed\endcsname{128}
\expandafter\gdef\csname val@ppo.curve.BLUE.4000.1800.unfinished\endcsname{0}
\expandafter\gdef\csname val@ppo.curve.BLUE.4000.1800.win_rate\endcsname{84.375}
\expandafter\gdef\csname val@ppo.curve.BLUE.4000.1800.wins\endcsname{108}
\expandafter\gdef\csname val@ppo.curve.BLUE.4000.1900.ci_high\endcsname{87.064}
\expandafter\gdef\csname val@ppo.curve.BLUE.4000.1900.ci_low\endcsname{73.615}
\expandafter\gdef\csname val@ppo.curve.BLUE.4000.1900.completed\endcsname{128}
\expandafter\gdef\csname val@ppo.curve.BLUE.4000.1900.unfinished\endcsname{0}
\expandafter\gdef\csname val@ppo.curve.BLUE.4000.1900.win_rate\endcsname{81.25}
\expandafter\gdef\csname val@ppo.curve.BLUE.4000.1900.wins\endcsname{104}
\expandafter\gdef\csname val@ppo.curve.BLUE.4000.200.ci_high\endcsname{97.834}
\expandafter\gdef\csname val@ppo.curve.BLUE.4000.200.ci_low\endcsname{90.15}
\expandafter\gdef\csname val@ppo.curve.BLUE.4000.200.completed\endcsname{128}
\expandafter\gdef\csname val@ppo.curve.BLUE.4000.200.unfinished\endcsname{0}
\expandafter\gdef\csname val@ppo.curve.BLUE.4000.200.win_rate\endcsname{95.312}
\expandafter\gdef\csname val@ppo.curve.BLUE.4000.200.wins\endcsname{122}
\expandafter\gdef\csname val@ppo.curve.BLUE.4000.2000.ci_high\endcsname{89.012}
\expandafter\gdef\csname val@ppo.curve.BLUE.4000.2000.ci_low\endcsname{76.218}
\expandafter\gdef\csname val@ppo.curve.BLUE.4000.2000.completed\endcsname{128}
\expandafter\gdef\csname val@ppo.curve.BLUE.4000.2000.unfinished\endcsname{0}
\expandafter\gdef\csname val@ppo.curve.BLUE.4000.2000.win_rate\endcsname{83.594}
\expandafter\gdef\csname val@ppo.curve.BLUE.4000.2000.wins\endcsname{107}
\expandafter\gdef\csname val@ppo.curve.BLUE.4000.2100.ci_high\endcsname{92.157}
\expandafter\gdef\csname val@ppo.curve.BLUE.4000.2100.ci_low\endcsname{80.657}
\expandafter\gdef\csname val@ppo.curve.BLUE.4000.2100.completed\endcsname{128}
\expandafter\gdef\csname val@ppo.curve.BLUE.4000.2100.unfinished\endcsname{0}
\expandafter\gdef\csname val@ppo.curve.BLUE.4000.2100.win_rate\endcsname{87.5}
\expandafter\gdef\csname val@ppo.curve.BLUE.4000.2100.wins\endcsname{112}
\expandafter\gdef\csname val@ppo.curve.BLUE.4000.2200.ci_high\endcsname{88.367}
\expandafter\gdef\csname val@ppo.curve.BLUE.4000.2200.ci_low\endcsname{75.346}
\expandafter\gdef\csname val@ppo.curve.BLUE.4000.2200.completed\endcsname{128}
\expandafter\gdef\csname val@ppo.curve.BLUE.4000.2200.unfinished\endcsname{0}
\expandafter\gdef\csname val@ppo.curve.BLUE.4000.2200.win_rate\endcsname{82.812}
\expandafter\gdef\csname val@ppo.curve.BLUE.4000.2200.wins\endcsname{106}
\expandafter\gdef\csname val@ppo.curve.BLUE.4000.2300.ci_high\endcsname{85.744}
\expandafter\gdef\csname val@ppo.curve.BLUE.4000.2300.ci_low\endcsname{71.901}
\expandafter\gdef\csname val@ppo.curve.BLUE.4000.2300.completed\endcsname{128}
\expandafter\gdef\csname val@ppo.curve.BLUE.4000.2300.unfinished\endcsname{0}
\expandafter\gdef\csname val@ppo.curve.BLUE.4000.2300.win_rate\endcsname{79.688}
\expandafter\gdef\csname val@ppo.curve.BLUE.4000.2300.wins\endcsname{102}
\expandafter\gdef\csname val@ppo.curve.BLUE.4000.2400.ci_high\endcsname{87.718}
\expandafter\gdef\csname val@ppo.curve.BLUE.4000.2400.ci_low\endcsname{74.478}
\expandafter\gdef\csname val@ppo.curve.BLUE.4000.2400.completed\endcsname{128}
\expandafter\gdef\csname val@ppo.curve.BLUE.4000.2400.unfinished\endcsname{0}
\expandafter\gdef\csname val@ppo.curve.BLUE.4000.2400.win_rate\endcsname{82.031}
\expandafter\gdef\csname val@ppo.curve.BLUE.4000.2400.wins\endcsname{105}
\expandafter\gdef\csname val@ppo.curve.BLUE.4000.2500.ci_high\endcsname{84.409}
\expandafter\gdef\csname val@ppo.curve.BLUE.4000.2500.ci_low\endcsname{70.202}
\expandafter\gdef\csname val@ppo.curve.BLUE.4000.2500.completed\endcsname{128}
\expandafter\gdef\csname val@ppo.curve.BLUE.4000.2500.unfinished\endcsname{0}
\expandafter\gdef\csname val@ppo.curve.BLUE.4000.2500.win_rate\endcsname{78.125}
\expandafter\gdef\csname val@ppo.curve.BLUE.4000.2500.wins\endcsname{100}
\expandafter\gdef\csname val@ppo.curve.BLUE.4000.2600.ci_high\endcsname{85.079}
\expandafter\gdef\csname val@ppo.curve.BLUE.4000.2600.ci_low\endcsname{71.049}
\expandafter\gdef\csname val@ppo.curve.BLUE.4000.2600.completed\endcsname{128}
\expandafter\gdef\csname val@ppo.curve.BLUE.4000.2600.unfinished\endcsname{0}
\expandafter\gdef\csname val@ppo.curve.BLUE.4000.2600.win_rate\endcsname{78.906}
\expandafter\gdef\csname val@ppo.curve.BLUE.4000.2600.wins\endcsname{101}
\expandafter\gdef\csname val@ppo.curve.BLUE.4000.2700.ci_high\endcsname{88.367}
\expandafter\gdef\csname val@ppo.curve.BLUE.4000.2700.ci_low\endcsname{75.346}
\expandafter\gdef\csname val@ppo.curve.BLUE.4000.2700.completed\endcsname{128}
\expandafter\gdef\csname val@ppo.curve.BLUE.4000.2700.unfinished\endcsname{0}
\expandafter\gdef\csname val@ppo.curve.BLUE.4000.2700.win_rate\endcsname{82.812}
\expandafter\gdef\csname val@ppo.curve.BLUE.4000.2700.wins\endcsname{106}
\expandafter\gdef\csname val@ppo.curve.BLUE.4000.2800.ci_high\endcsname{83.737}
\expandafter\gdef\csname val@ppo.curve.BLUE.4000.2800.ci_low\endcsname{69.357}
\expandafter\gdef\csname val@ppo.curve.BLUE.4000.2800.completed\endcsname{128}
\expandafter\gdef\csname val@ppo.curve.BLUE.4000.2800.unfinished\endcsname{0}
\expandafter\gdef\csname val@ppo.curve.BLUE.4000.2800.win_rate\endcsname{77.344}
\expandafter\gdef\csname val@ppo.curve.BLUE.4000.2800.wins\endcsname{99}
\expandafter\gdef\csname val@ppo.curve.BLUE.4000.2900.ci_high\endcsname{85.744}
\expandafter\gdef\csname val@ppo.curve.BLUE.4000.2900.ci_low\endcsname{71.901}
\expandafter\gdef\csname val@ppo.curve.BLUE.4000.2900.completed\endcsname{128}
\expandafter\gdef\csname val@ppo.curve.BLUE.4000.2900.unfinished\endcsname{0}
\expandafter\gdef\csname val@ppo.curve.BLUE.4000.2900.win_rate\endcsname{79.688}
\expandafter\gdef\csname val@ppo.curve.BLUE.4000.2900.wins\endcsname{102}
\expandafter\gdef\csname val@ppo.curve.BLUE.4000.300.ci_high\endcsname{97.326}
\expandafter\gdef\csname val@ppo.curve.BLUE.4000.300.ci_low\endcsname{89.142}
\expandafter\gdef\csname val@ppo.curve.BLUE.4000.300.completed\endcsname{128}
\expandafter\gdef\csname val@ppo.curve.BLUE.4000.300.unfinished\endcsname{0}
\expandafter\gdef\csname val@ppo.curve.BLUE.4000.300.win_rate\endcsname{94.531}
\expandafter\gdef\csname val@ppo.curve.BLUE.4000.300.wins\endcsname{121}
\expandafter\gdef\csname val@ppo.curve.BLUE.4000.3000.ci_high\endcsname{82.381}
\expandafter\gdef\csname val@ppo.curve.BLUE.4000.3000.ci_low\endcsname{67.679}
\expandafter\gdef\csname val@ppo.curve.BLUE.4000.3000.completed\endcsname{128}
\expandafter\gdef\csname val@ppo.curve.BLUE.4000.3000.unfinished\endcsname{0}
\expandafter\gdef\csname val@ppo.curve.BLUE.4000.3000.win_rate\endcsname{75.781}
\expandafter\gdef\csname val@ppo.curve.BLUE.4000.3000.wins\endcsname{97}
\expandafter\gdef\csname val@ppo.curve.BLUE.4000.3100.ci_high\endcsname{90.916}
\expandafter\gdef\csname val@ppo.curve.BLUE.4000.3100.ci_low\endcsname{78.865}
\expandafter\gdef\csname val@ppo.curve.BLUE.4000.3100.completed\endcsname{128}
\expandafter\gdef\csname val@ppo.curve.BLUE.4000.3100.unfinished\endcsname{0}
\expandafter\gdef\csname val@ppo.curve.BLUE.4000.3100.win_rate\endcsname{85.938}
\expandafter\gdef\csname val@ppo.curve.BLUE.4000.3100.wins\endcsname{110}
\expandafter\gdef\csname val@ppo.curve.BLUE.4000.3200.ci_high\endcsname{89.652}
\expandafter\gdef\csname val@ppo.curve.BLUE.4000.3200.ci_low\endcsname{77.095}
\expandafter\gdef\csname val@ppo.curve.BLUE.4000.3200.completed\endcsname{128}
\expandafter\gdef\csname val@ppo.curve.BLUE.4000.3200.unfinished\endcsname{0}
\expandafter\gdef\csname val@ppo.curve.BLUE.4000.3200.win_rate\endcsname{84.375}
\expandafter\gdef\csname val@ppo.curve.BLUE.4000.3200.wins\endcsname{108}
\expandafter\gdef\csname val@ppo.curve.BLUE.4000.3300.ci_high\endcsname{86.406}
\expandafter\gdef\csname val@ppo.curve.BLUE.4000.3300.ci_low\endcsname{72.756}
\expandafter\gdef\csname val@ppo.curve.BLUE.4000.3300.completed\endcsname{128}
\expandafter\gdef\csname val@ppo.curve.BLUE.4000.3300.unfinished\endcsname{0}
\expandafter\gdef\csname val@ppo.curve.BLUE.4000.3300.win_rate\endcsname{80.469}
\expandafter\gdef\csname val@ppo.curve.BLUE.4000.3300.wins\endcsname{103}
\expandafter\gdef\csname val@ppo.curve.BLUE.4000.3400.ci_high\endcsname{90.287}
\expandafter\gdef\csname val@ppo.curve.BLUE.4000.3400.ci_low\endcsname{77.977}
\expandafter\gdef\csname val@ppo.curve.BLUE.4000.3400.completed\endcsname{128}
\expandafter\gdef\csname val@ppo.curve.BLUE.4000.3400.unfinished\endcsname{0}
\expandafter\gdef\csname val@ppo.curve.BLUE.4000.3400.win_rate\endcsname{85.156}
\expandafter\gdef\csname val@ppo.curve.BLUE.4000.3400.wins\endcsname{109}
\expandafter\gdef\csname val@ppo.curve.BLUE.4000.3500.ci_high\endcsname{85.744}
\expandafter\gdef\csname val@ppo.curve.BLUE.4000.3500.ci_low\endcsname{71.901}
\expandafter\gdef\csname val@ppo.curve.BLUE.4000.3500.completed\endcsname{128}
\expandafter\gdef\csname val@ppo.curve.BLUE.4000.3500.unfinished\endcsname{0}
\expandafter\gdef\csname val@ppo.curve.BLUE.4000.3500.win_rate\endcsname{79.688}
\expandafter\gdef\csname val@ppo.curve.BLUE.4000.3500.wins\endcsname{102}
\expandafter\gdef\csname val@ppo.curve.BLUE.4000.3600.ci_high\endcsname{92.157}
\expandafter\gdef\csname val@ppo.curve.BLUE.4000.3600.ci_low\endcsname{80.657}
\expandafter\gdef\csname val@ppo.curve.BLUE.4000.3600.completed\endcsname{128}
\expandafter\gdef\csname val@ppo.curve.BLUE.4000.3600.unfinished\endcsname{0}
\expandafter\gdef\csname val@ppo.curve.BLUE.4000.3600.win_rate\endcsname{87.5}
\expandafter\gdef\csname val@ppo.curve.BLUE.4000.3600.wins\endcsname{112}
\expandafter\gdef\csname val@ppo.curve.BLUE.4000.3700.ci_high\endcsname{92.157}
\expandafter\gdef\csname val@ppo.curve.BLUE.4000.3700.ci_low\endcsname{80.657}
\expandafter\gdef\csname val@ppo.curve.BLUE.4000.3700.completed\endcsname{128}
\expandafter\gdef\csname val@ppo.curve.BLUE.4000.3700.unfinished\endcsname{0}
\expandafter\gdef\csname val@ppo.curve.BLUE.4000.3700.win_rate\endcsname{87.5}
\expandafter\gdef\csname val@ppo.curve.BLUE.4000.3700.wins\endcsname{112}
\expandafter\gdef\csname val@ppo.curve.BLUE.4000.3800.ci_high\endcsname{90.287}
\expandafter\gdef\csname val@ppo.curve.BLUE.4000.3800.ci_low\endcsname{77.977}
\expandafter\gdef\csname val@ppo.curve.BLUE.4000.3800.completed\endcsname{128}
\expandafter\gdef\csname val@ppo.curve.BLUE.4000.3800.unfinished\endcsname{0}
\expandafter\gdef\csname val@ppo.curve.BLUE.4000.3800.win_rate\endcsname{85.156}
\expandafter\gdef\csname val@ppo.curve.BLUE.4000.3800.wins\endcsname{109}
\expandafter\gdef\csname val@ppo.curve.BLUE.4000.3900.ci_high\endcsname{90.916}
\expandafter\gdef\csname val@ppo.curve.BLUE.4000.3900.ci_low\endcsname{78.865}
\expandafter\gdef\csname val@ppo.curve.BLUE.4000.3900.completed\endcsname{128}
\expandafter\gdef\csname val@ppo.curve.BLUE.4000.3900.unfinished\endcsname{0}
\expandafter\gdef\csname val@ppo.curve.BLUE.4000.3900.win_rate\endcsname{85.938}
\expandafter\gdef\csname val@ppo.curve.BLUE.4000.3900.wins\endcsname{110}
\expandafter\gdef\csname val@ppo.curve.BLUE.4000.400.ci_high\endcsname{95.701}
\expandafter\gdef\csname val@ppo.curve.BLUE.4000.400.ci_low\endcsname{86.215}
\expandafter\gdef\csname val@ppo.curve.BLUE.4000.400.completed\endcsname{128}
\expandafter\gdef\csname val@ppo.curve.BLUE.4000.400.unfinished\endcsname{0}
\expandafter\gdef\csname val@ppo.curve.BLUE.4000.400.win_rate\endcsname{92.188}
\expandafter\gdef\csname val@ppo.curve.BLUE.4000.400.wins\endcsname{118}
\expandafter\gdef\csname val@ppo.curve.BLUE.4000.4000.ci_high\endcsname{90.287}
\expandafter\gdef\csname val@ppo.curve.BLUE.4000.4000.ci_low\endcsname{77.977}
\expandafter\gdef\csname val@ppo.curve.BLUE.4000.4000.completed\endcsname{128}
\expandafter\gdef\csname val@ppo.curve.BLUE.4000.4000.unfinished\endcsname{0}
\expandafter\gdef\csname val@ppo.curve.BLUE.4000.4000.win_rate\endcsname{85.156}
\expandafter\gdef\csname val@ppo.curve.BLUE.4000.4000.wins\endcsname{109}
\expandafter\gdef\csname val@ppo.curve.BLUE.4000.500.ci_high\endcsname{97.326}
\expandafter\gdef\csname val@ppo.curve.BLUE.4000.500.ci_low\endcsname{89.142}
\expandafter\gdef\csname val@ppo.curve.BLUE.4000.500.completed\endcsname{128}
\expandafter\gdef\csname val@ppo.curve.BLUE.4000.500.unfinished\endcsname{0}
\expandafter\gdef\csname val@ppo.curve.BLUE.4000.500.win_rate\endcsname{94.531}
\expandafter\gdef\csname val@ppo.curve.BLUE.4000.500.wins\endcsname{121}
\expandafter\gdef\csname val@ppo.curve.BLUE.4000.600.ci_high\endcsname{93.372}
\expandafter\gdef\csname val@ppo.curve.BLUE.4000.600.ci_low\endcsname{82.477}
\expandafter\gdef\csname val@ppo.curve.BLUE.4000.600.completed\endcsname{128}
\expandafter\gdef\csname val@ppo.curve.BLUE.4000.600.unfinished\endcsname{0}
\expandafter\gdef\csname val@ppo.curve.BLUE.4000.600.win_rate\endcsname{89.062}
\expandafter\gdef\csname val@ppo.curve.BLUE.4000.600.wins\endcsname{114}
\expandafter\gdef\csname val@ppo.curve.BLUE.4000.700.ci_high\endcsname{89.652}
\expandafter\gdef\csname val@ppo.curve.BLUE.4000.700.ci_low\endcsname{77.095}
\expandafter\gdef\csname val@ppo.curve.BLUE.4000.700.completed\endcsname{128}
\expandafter\gdef\csname val@ppo.curve.BLUE.4000.700.unfinished\endcsname{0}
\expandafter\gdef\csname val@ppo.curve.BLUE.4000.700.win_rate\endcsname{84.375}
\expandafter\gdef\csname val@ppo.curve.BLUE.4000.700.wins\endcsname{108}
\expandafter\gdef\csname val@ppo.curve.BLUE.4000.800.ci_high\endcsname{93.968}
\expandafter\gdef\csname val@ppo.curve.BLUE.4000.800.ci_low\endcsname{83.398}
\expandafter\gdef\csname val@ppo.curve.BLUE.4000.800.completed\endcsname{128}
\expandafter\gdef\csname val@ppo.curve.BLUE.4000.800.unfinished\endcsname{0}
\expandafter\gdef\csname val@ppo.curve.BLUE.4000.800.win_rate\endcsname{89.844}
\expandafter\gdef\csname val@ppo.curve.BLUE.4000.800.wins\endcsname{115}
\expandafter\gdef\csname val@ppo.curve.BLUE.4000.900.ci_high\endcsname{88.367}
\expandafter\gdef\csname val@ppo.curve.BLUE.4000.900.ci_low\endcsname{75.346}
\expandafter\gdef\csname val@ppo.curve.BLUE.4000.900.completed\endcsname{128}
\expandafter\gdef\csname val@ppo.curve.BLUE.4000.900.unfinished\endcsname{0}
\expandafter\gdef\csname val@ppo.curve.BLUE.4000.900.win_rate\endcsname{82.812}
\expandafter\gdef\csname val@ppo.curve.BLUE.4000.900.wins\endcsname{106}
\expandafter\gdef\csname val@ppo.curve.BLUE.4000.mean_win_rate\endcsname{85.48}
\expandafter\gdef\csname val@ppo.curve.BLUE.500.0.ci_high\endcsname{99.2}
\expandafter\gdef\csname val@ppo.curve.BLUE.500.0.ci_low\endcsname{93.336}
\expandafter\gdef\csname val@ppo.curve.BLUE.500.0.completed\endcsname{128}
\expandafter\gdef\csname val@ppo.curve.BLUE.500.0.unfinished\endcsname{0}
\expandafter\gdef\csname val@ppo.curve.BLUE.500.0.win_rate\endcsname{97.656}
\expandafter\gdef\csname val@ppo.curve.BLUE.500.0.wins\endcsname{125}
\expandafter\gdef\csname val@ppo.curve.BLUE.500.100.ci_high\endcsname{100}
\expandafter\gdef\csname val@ppo.curve.BLUE.500.100.ci_low\endcsname{97.086}
\expandafter\gdef\csname val@ppo.curve.BLUE.500.100.completed\endcsname{128}
\expandafter\gdef\csname val@ppo.curve.BLUE.500.100.unfinished\endcsname{0}
\expandafter\gdef\csname val@ppo.curve.BLUE.500.100.win_rate\endcsname{100}
\expandafter\gdef\csname val@ppo.curve.BLUE.500.100.wins\endcsname{128}
\expandafter\gdef\csname val@ppo.curve.BLUE.500.1000.ci_high\endcsname{86.406}
\expandafter\gdef\csname val@ppo.curve.BLUE.500.1000.ci_low\endcsname{72.756}
\expandafter\gdef\csname val@ppo.curve.BLUE.500.1000.completed\endcsname{128}
\expandafter\gdef\csname val@ppo.curve.BLUE.500.1000.unfinished\endcsname{0}
\expandafter\gdef\csname val@ppo.curve.BLUE.500.1000.win_rate\endcsname{80.469}
\expandafter\gdef\csname val@ppo.curve.BLUE.500.1000.wins\endcsname{103}
\expandafter\gdef\csname val@ppo.curve.BLUE.500.1100.ci_high\endcsname{92.157}
\expandafter\gdef\csname val@ppo.curve.BLUE.500.1100.ci_low\endcsname{80.657}
\expandafter\gdef\csname val@ppo.curve.BLUE.500.1100.completed\endcsname{128}
\expandafter\gdef\csname val@ppo.curve.BLUE.500.1100.unfinished\endcsname{0}
\expandafter\gdef\csname val@ppo.curve.BLUE.500.1100.win_rate\endcsname{87.5}
\expandafter\gdef\csname val@ppo.curve.BLUE.500.1100.wins\endcsname{112}
\expandafter\gdef\csname val@ppo.curve.BLUE.500.1200.ci_high\endcsname{86.406}
\expandafter\gdef\csname val@ppo.curve.BLUE.500.1200.ci_low\endcsname{72.756}
\expandafter\gdef\csname val@ppo.curve.BLUE.500.1200.completed\endcsname{128}
\expandafter\gdef\csname val@ppo.curve.BLUE.500.1200.unfinished\endcsname{0}
\expandafter\gdef\csname val@ppo.curve.BLUE.500.1200.win_rate\endcsname{80.469}
\expandafter\gdef\csname val@ppo.curve.BLUE.500.1200.wins\endcsname{103}
\expandafter\gdef\csname val@ppo.curve.BLUE.500.1300.ci_high\endcsname{87.718}
\expandafter\gdef\csname val@ppo.curve.BLUE.500.1300.ci_low\endcsname{74.478}
\expandafter\gdef\csname val@ppo.curve.BLUE.500.1300.completed\endcsname{128}
\expandafter\gdef\csname val@ppo.curve.BLUE.500.1300.unfinished\endcsname{0}
\expandafter\gdef\csname val@ppo.curve.BLUE.500.1300.win_rate\endcsname{82.031}
\expandafter\gdef\csname val@ppo.curve.BLUE.500.1300.wins\endcsname{105}
\expandafter\gdef\csname val@ppo.curve.BLUE.500.1400.ci_high\endcsname{90.916}
\expandafter\gdef\csname val@ppo.curve.BLUE.500.1400.ci_low\endcsname{78.865}
\expandafter\gdef\csname val@ppo.curve.BLUE.500.1400.completed\endcsname{128}
\expandafter\gdef\csname val@ppo.curve.BLUE.500.1400.unfinished\endcsname{0}
\expandafter\gdef\csname val@ppo.curve.BLUE.500.1400.win_rate\endcsname{85.938}
\expandafter\gdef\csname val@ppo.curve.BLUE.500.1400.wins\endcsname{110}
\expandafter\gdef\csname val@ppo.curve.BLUE.500.1500.ci_high\endcsname{92.157}
\expandafter\gdef\csname val@ppo.curve.BLUE.500.1500.ci_low\endcsname{80.657}
\expandafter\gdef\csname val@ppo.curve.BLUE.500.1500.completed\endcsname{128}
\expandafter\gdef\csname val@ppo.curve.BLUE.500.1500.unfinished\endcsname{0}
\expandafter\gdef\csname val@ppo.curve.BLUE.500.1500.win_rate\endcsname{87.5}
\expandafter\gdef\csname val@ppo.curve.BLUE.500.1500.wins\endcsname{112}
\expandafter\gdef\csname val@ppo.curve.BLUE.500.1600.ci_high\endcsname{93.968}
\expandafter\gdef\csname val@ppo.curve.BLUE.500.1600.ci_low\endcsname{83.398}
\expandafter\gdef\csname val@ppo.curve.BLUE.500.1600.completed\endcsname{128}
\expandafter\gdef\csname val@ppo.curve.BLUE.500.1600.unfinished\endcsname{0}
\expandafter\gdef\csname val@ppo.curve.BLUE.500.1600.win_rate\endcsname{89.844}
\expandafter\gdef\csname val@ppo.curve.BLUE.500.1600.wins\endcsname{115}
\expandafter\gdef\csname val@ppo.curve.BLUE.500.1700.ci_high\endcsname{89.012}
\expandafter\gdef\csname val@ppo.curve.BLUE.500.1700.ci_low\endcsname{76.218}
\expandafter\gdef\csname val@ppo.curve.BLUE.500.1700.completed\endcsname{128}
\expandafter\gdef\csname val@ppo.curve.BLUE.500.1700.unfinished\endcsname{0}
\expandafter\gdef\csname val@ppo.curve.BLUE.500.1700.win_rate\endcsname{83.594}
\expandafter\gdef\csname val@ppo.curve.BLUE.500.1700.wins\endcsname{107}
\expandafter\gdef\csname val@ppo.curve.BLUE.500.1800.ci_high\endcsname{92.157}
\expandafter\gdef\csname val@ppo.curve.BLUE.500.1800.ci_low\endcsname{80.657}
\expandafter\gdef\csname val@ppo.curve.BLUE.500.1800.completed\endcsname{128}
\expandafter\gdef\csname val@ppo.curve.BLUE.500.1800.unfinished\endcsname{0}
\expandafter\gdef\csname val@ppo.curve.BLUE.500.1800.win_rate\endcsname{87.5}
\expandafter\gdef\csname val@ppo.curve.BLUE.500.1800.wins\endcsname{112}
\expandafter\gdef\csname val@ppo.curve.BLUE.500.1900.ci_high\endcsname{86.406}
\expandafter\gdef\csname val@ppo.curve.BLUE.500.1900.ci_low\endcsname{72.756}
\expandafter\gdef\csname val@ppo.curve.BLUE.500.1900.completed\endcsname{128}
\expandafter\gdef\csname val@ppo.curve.BLUE.500.1900.unfinished\endcsname{0}
\expandafter\gdef\csname val@ppo.curve.BLUE.500.1900.win_rate\endcsname{80.469}
\expandafter\gdef\csname val@ppo.curve.BLUE.500.1900.wins\endcsname{103}
\expandafter\gdef\csname val@ppo.curve.BLUE.500.200.ci_high\endcsname{99.57}
\expandafter\gdef\csname val@ppo.curve.BLUE.500.200.ci_low\endcsname{94.482}
\expandafter\gdef\csname val@ppo.curve.BLUE.500.200.completed\endcsname{128}
\expandafter\gdef\csname val@ppo.curve.BLUE.500.200.unfinished\endcsname{0}
\expandafter\gdef\csname val@ppo.curve.BLUE.500.200.win_rate\endcsname{98.438}
\expandafter\gdef\csname val@ppo.curve.BLUE.500.200.wins\endcsname{126}
\expandafter\gdef\csname val@ppo.curve.BLUE.500.2000.ci_high\endcsname{90.287}
\expandafter\gdef\csname val@ppo.curve.BLUE.500.2000.ci_low\endcsname{77.977}
\expandafter\gdef\csname val@ppo.curve.BLUE.500.2000.completed\endcsname{128}
\expandafter\gdef\csname val@ppo.curve.BLUE.500.2000.unfinished\endcsname{0}
\expandafter\gdef\csname val@ppo.curve.BLUE.500.2000.win_rate\endcsname{85.156}
\expandafter\gdef\csname val@ppo.curve.BLUE.500.2000.wins\endcsname{109}
\expandafter\gdef\csname val@ppo.curve.BLUE.500.2100.ci_high\endcsname{87.064}
\expandafter\gdef\csname val@ppo.curve.BLUE.500.2100.ci_low\endcsname{73.615}
\expandafter\gdef\csname val@ppo.curve.BLUE.500.2100.completed\endcsname{128}
\expandafter\gdef\csname val@ppo.curve.BLUE.500.2100.unfinished\endcsname{0}
\expandafter\gdef\csname val@ppo.curve.BLUE.500.2100.win_rate\endcsname{81.25}
\expandafter\gdef\csname val@ppo.curve.BLUE.500.2100.wins\endcsname{104}
\expandafter\gdef\csname val@ppo.curve.BLUE.500.2200.ci_high\endcsname{92.157}
\expandafter\gdef\csname val@ppo.curve.BLUE.500.2200.ci_low\endcsname{80.657}
\expandafter\gdef\csname val@ppo.curve.BLUE.500.2200.completed\endcsname{128}
\expandafter\gdef\csname val@ppo.curve.BLUE.500.2200.unfinished\endcsname{0}
\expandafter\gdef\csname val@ppo.curve.BLUE.500.2200.win_rate\endcsname{87.5}
\expandafter\gdef\csname val@ppo.curve.BLUE.500.2200.wins\endcsname{112}
\expandafter\gdef\csname val@ppo.curve.BLUE.500.2300.ci_high\endcsname{92.157}
\expandafter\gdef\csname val@ppo.curve.BLUE.500.2300.ci_low\endcsname{80.657}
\expandafter\gdef\csname val@ppo.curve.BLUE.500.2300.completed\endcsname{128}
\expandafter\gdef\csname val@ppo.curve.BLUE.500.2300.unfinished\endcsname{0}
\expandafter\gdef\csname val@ppo.curve.BLUE.500.2300.win_rate\endcsname{87.5}
\expandafter\gdef\csname val@ppo.curve.BLUE.500.2300.wins\endcsname{112}
\expandafter\gdef\csname val@ppo.curve.BLUE.500.2400.ci_high\endcsname{88.367}
\expandafter\gdef\csname val@ppo.curve.BLUE.500.2400.ci_low\endcsname{75.346}
\expandafter\gdef\csname val@ppo.curve.BLUE.500.2400.completed\endcsname{128}
\expandafter\gdef\csname val@ppo.curve.BLUE.500.2400.unfinished\endcsname{0}
\expandafter\gdef\csname val@ppo.curve.BLUE.500.2400.win_rate\endcsname{82.812}
\expandafter\gdef\csname val@ppo.curve.BLUE.500.2400.wins\endcsname{106}
\expandafter\gdef\csname val@ppo.curve.BLUE.500.2500.ci_high\endcsname{86.406}
\expandafter\gdef\csname val@ppo.curve.BLUE.500.2500.ci_low\endcsname{72.756}
\expandafter\gdef\csname val@ppo.curve.BLUE.500.2500.completed\endcsname{128}
\expandafter\gdef\csname val@ppo.curve.BLUE.500.2500.unfinished\endcsname{0}
\expandafter\gdef\csname val@ppo.curve.BLUE.500.2500.win_rate\endcsname{80.469}
\expandafter\gdef\csname val@ppo.curve.BLUE.500.2500.wins\endcsname{103}
\expandafter\gdef\csname val@ppo.curve.BLUE.500.2600.ci_high\endcsname{89.652}
\expandafter\gdef\csname val@ppo.curve.BLUE.500.2600.ci_low\endcsname{77.095}
\expandafter\gdef\csname val@ppo.curve.BLUE.500.2600.completed\endcsname{128}
\expandafter\gdef\csname val@ppo.curve.BLUE.500.2600.unfinished\endcsname{0}
\expandafter\gdef\csname val@ppo.curve.BLUE.500.2600.win_rate\endcsname{84.375}
\expandafter\gdef\csname val@ppo.curve.BLUE.500.2600.wins\endcsname{108}
\expandafter\gdef\csname val@ppo.curve.BLUE.500.2700.ci_high\endcsname{89.012}
\expandafter\gdef\csname val@ppo.curve.BLUE.500.2700.ci_low\endcsname{76.218}
\expandafter\gdef\csname val@ppo.curve.BLUE.500.2700.completed\endcsname{128}
\expandafter\gdef\csname val@ppo.curve.BLUE.500.2700.unfinished\endcsname{0}
\expandafter\gdef\csname val@ppo.curve.BLUE.500.2700.win_rate\endcsname{83.594}
\expandafter\gdef\csname val@ppo.curve.BLUE.500.2700.wins\endcsname{107}
\expandafter\gdef\csname val@ppo.curve.BLUE.500.2800.ci_high\endcsname{87.064}
\expandafter\gdef\csname val@ppo.curve.BLUE.500.2800.ci_low\endcsname{73.615}
\expandafter\gdef\csname val@ppo.curve.BLUE.500.2800.completed\endcsname{128}
\expandafter\gdef\csname val@ppo.curve.BLUE.500.2800.unfinished\endcsname{0}
\expandafter\gdef\csname val@ppo.curve.BLUE.500.2800.win_rate\endcsname{81.25}
\expandafter\gdef\csname val@ppo.curve.BLUE.500.2800.wins\endcsname{104}
\expandafter\gdef\csname val@ppo.curve.BLUE.500.2900.ci_high\endcsname{92.157}
\expandafter\gdef\csname val@ppo.curve.BLUE.500.2900.ci_low\endcsname{80.657}
\expandafter\gdef\csname val@ppo.curve.BLUE.500.2900.completed\endcsname{128}
\expandafter\gdef\csname val@ppo.curve.BLUE.500.2900.unfinished\endcsname{0}
\expandafter\gdef\csname val@ppo.curve.BLUE.500.2900.win_rate\endcsname{87.5}
\expandafter\gdef\csname val@ppo.curve.BLUE.500.2900.wins\endcsname{112}
\expandafter\gdef\csname val@ppo.curve.BLUE.500.300.ci_high\endcsname{97.326}
\expandafter\gdef\csname val@ppo.curve.BLUE.500.300.ci_low\endcsname{89.142}
\expandafter\gdef\csname val@ppo.curve.BLUE.500.300.completed\endcsname{128}
\expandafter\gdef\csname val@ppo.curve.BLUE.500.300.unfinished\endcsname{0}
\expandafter\gdef\csname val@ppo.curve.BLUE.500.300.win_rate\endcsname{94.531}
\expandafter\gdef\csname val@ppo.curve.BLUE.500.300.wins\endcsname{121}
\expandafter\gdef\csname val@ppo.curve.BLUE.500.3000.ci_high\endcsname{87.064}
\expandafter\gdef\csname val@ppo.curve.BLUE.500.3000.ci_low\endcsname{73.615}
\expandafter\gdef\csname val@ppo.curve.BLUE.500.3000.completed\endcsname{128}
\expandafter\gdef\csname val@ppo.curve.BLUE.500.3000.unfinished\endcsname{0}
\expandafter\gdef\csname val@ppo.curve.BLUE.500.3000.win_rate\endcsname{81.25}
\expandafter\gdef\csname val@ppo.curve.BLUE.500.3000.wins\endcsname{104}
\expandafter\gdef\csname val@ppo.curve.BLUE.500.3100.ci_high\endcsname{92.157}
\expandafter\gdef\csname val@ppo.curve.BLUE.500.3100.ci_low\endcsname{80.657}
\expandafter\gdef\csname val@ppo.curve.BLUE.500.3100.completed\endcsname{128}
\expandafter\gdef\csname val@ppo.curve.BLUE.500.3100.unfinished\endcsname{0}
\expandafter\gdef\csname val@ppo.curve.BLUE.500.3100.win_rate\endcsname{87.5}
\expandafter\gdef\csname val@ppo.curve.BLUE.500.3100.wins\endcsname{112}
\expandafter\gdef\csname val@ppo.curve.BLUE.500.3200.ci_high\endcsname{89.652}
\expandafter\gdef\csname val@ppo.curve.BLUE.500.3200.ci_low\endcsname{77.095}
\expandafter\gdef\csname val@ppo.curve.BLUE.500.3200.completed\endcsname{128}
\expandafter\gdef\csname val@ppo.curve.BLUE.500.3200.unfinished\endcsname{0}
\expandafter\gdef\csname val@ppo.curve.BLUE.500.3200.win_rate\endcsname{84.375}
\expandafter\gdef\csname val@ppo.curve.BLUE.500.3200.wins\endcsname{108}
\expandafter\gdef\csname val@ppo.curve.BLUE.500.3300.ci_high\endcsname{93.968}
\expandafter\gdef\csname val@ppo.curve.BLUE.500.3300.ci_low\endcsname{83.398}
\expandafter\gdef\csname val@ppo.curve.BLUE.500.3300.completed\endcsname{128}
\expandafter\gdef\csname val@ppo.curve.BLUE.500.3300.unfinished\endcsname{0}
\expandafter\gdef\csname val@ppo.curve.BLUE.500.3300.win_rate\endcsname{89.844}
\expandafter\gdef\csname val@ppo.curve.BLUE.500.3300.wins\endcsname{115}
\expandafter\gdef\csname val@ppo.curve.BLUE.500.3400.ci_high\endcsname{86.406}
\expandafter\gdef\csname val@ppo.curve.BLUE.500.3400.ci_low\endcsname{72.756}
\expandafter\gdef\csname val@ppo.curve.BLUE.500.3400.completed\endcsname{128}
\expandafter\gdef\csname val@ppo.curve.BLUE.500.3400.unfinished\endcsname{0}
\expandafter\gdef\csname val@ppo.curve.BLUE.500.3400.win_rate\endcsname{80.469}
\expandafter\gdef\csname val@ppo.curve.BLUE.500.3400.wins\endcsname{103}
\expandafter\gdef\csname val@ppo.curve.BLUE.500.3500.ci_high\endcsname{78.939}
\expandafter\gdef\csname val@ppo.curve.BLUE.500.3500.ci_low\endcsname{63.537}
\expandafter\gdef\csname val@ppo.curve.BLUE.500.3500.completed\endcsname{128}
\expandafter\gdef\csname val@ppo.curve.BLUE.500.3500.unfinished\endcsname{0}
\expandafter\gdef\csname val@ppo.curve.BLUE.500.3500.win_rate\endcsname{71.875}
\expandafter\gdef\csname val@ppo.curve.BLUE.500.3500.wins\endcsname{92}
\expandafter\gdef\csname val@ppo.curve.BLUE.500.3600.ci_high\endcsname{87.064}
\expandafter\gdef\csname val@ppo.curve.BLUE.500.3600.ci_low\endcsname{73.615}
\expandafter\gdef\csname val@ppo.curve.BLUE.500.3600.completed\endcsname{128}
\expandafter\gdef\csname val@ppo.curve.BLUE.500.3600.unfinished\endcsname{0}
\expandafter\gdef\csname val@ppo.curve.BLUE.500.3600.win_rate\endcsname{81.25}
\expandafter\gdef\csname val@ppo.curve.BLUE.500.3600.wins\endcsname{104}
\expandafter\gdef\csname val@ppo.curve.BLUE.500.3700.ci_high\endcsname{90.287}
\expandafter\gdef\csname val@ppo.curve.BLUE.500.3700.ci_low\endcsname{77.977}
\expandafter\gdef\csname val@ppo.curve.BLUE.500.3700.completed\endcsname{128}
\expandafter\gdef\csname val@ppo.curve.BLUE.500.3700.unfinished\endcsname{0}
\expandafter\gdef\csname val@ppo.curve.BLUE.500.3700.win_rate\endcsname{85.156}
\expandafter\gdef\csname val@ppo.curve.BLUE.500.3700.wins\endcsname{109}
\expandafter\gdef\csname val@ppo.curve.BLUE.500.3800.ci_high\endcsname{83.737}
\expandafter\gdef\csname val@ppo.curve.BLUE.500.3800.ci_low\endcsname{69.357}
\expandafter\gdef\csname val@ppo.curve.BLUE.500.3800.completed\endcsname{128}
\expandafter\gdef\csname val@ppo.curve.BLUE.500.3800.unfinished\endcsname{0}
\expandafter\gdef\csname val@ppo.curve.BLUE.500.3800.win_rate\endcsname{77.344}
\expandafter\gdef\csname val@ppo.curve.BLUE.500.3800.wins\endcsname{99}
\expandafter\gdef\csname val@ppo.curve.BLUE.500.3900.ci_high\endcsname{83.061}
\expandafter\gdef\csname val@ppo.curve.BLUE.500.3900.ci_low\endcsname{68.516}
\expandafter\gdef\csname val@ppo.curve.BLUE.500.3900.completed\endcsname{128}
\expandafter\gdef\csname val@ppo.curve.BLUE.500.3900.unfinished\endcsname{0}
\expandafter\gdef\csname val@ppo.curve.BLUE.500.3900.win_rate\endcsname{76.562}
\expandafter\gdef\csname val@ppo.curve.BLUE.500.3900.wins\endcsname{98}
\expandafter\gdef\csname val@ppo.curve.BLUE.500.400.ci_high\endcsname{92.157}
\expandafter\gdef\csname val@ppo.curve.BLUE.500.400.ci_low\endcsname{80.657}
\expandafter\gdef\csname val@ppo.curve.BLUE.500.400.completed\endcsname{128}
\expandafter\gdef\csname val@ppo.curve.BLUE.500.400.unfinished\endcsname{0}
\expandafter\gdef\csname val@ppo.curve.BLUE.500.400.win_rate\endcsname{87.5}
\expandafter\gdef\csname val@ppo.curve.BLUE.500.400.wins\endcsname{112}
\expandafter\gdef\csname val@ppo.curve.BLUE.500.4000.ci_high\endcsname{89.012}
\expandafter\gdef\csname val@ppo.curve.BLUE.500.4000.ci_low\endcsname{76.218}
\expandafter\gdef\csname val@ppo.curve.BLUE.500.4000.completed\endcsname{128}
\expandafter\gdef\csname val@ppo.curve.BLUE.500.4000.unfinished\endcsname{0}
\expandafter\gdef\csname val@ppo.curve.BLUE.500.4000.win_rate\endcsname{83.594}
\expandafter\gdef\csname val@ppo.curve.BLUE.500.4000.wins\endcsname{107}
\expandafter\gdef\csname val@ppo.curve.BLUE.500.500.ci_high\endcsname{94.556}
\expandafter\gdef\csname val@ppo.curve.BLUE.500.500.ci_low\endcsname{84.327}
\expandafter\gdef\csname val@ppo.curve.BLUE.500.500.completed\endcsname{128}
\expandafter\gdef\csname val@ppo.curve.BLUE.500.500.unfinished\endcsname{0}
\expandafter\gdef\csname val@ppo.curve.BLUE.500.500.win_rate\endcsname{90.625}
\expandafter\gdef\csname val@ppo.curve.BLUE.500.500.wins\endcsname{116}
\expandafter\gdef\csname val@ppo.curve.BLUE.500.600.ci_high\endcsname{93.968}
\expandafter\gdef\csname val@ppo.curve.BLUE.500.600.ci_low\endcsname{83.398}
\expandafter\gdef\csname val@ppo.curve.BLUE.500.600.completed\endcsname{128}
\expandafter\gdef\csname val@ppo.curve.BLUE.500.600.unfinished\endcsname{0}
\expandafter\gdef\csname val@ppo.curve.BLUE.500.600.win_rate\endcsname{89.844}
\expandafter\gdef\csname val@ppo.curve.BLUE.500.600.wins\endcsname{115}
\expandafter\gdef\csname val@ppo.curve.BLUE.500.700.ci_high\endcsname{93.372}
\expandafter\gdef\csname val@ppo.curve.BLUE.500.700.ci_low\endcsname{82.477}
\expandafter\gdef\csname val@ppo.curve.BLUE.500.700.completed\endcsname{128}
\expandafter\gdef\csname val@ppo.curve.BLUE.500.700.unfinished\endcsname{0}
\expandafter\gdef\csname val@ppo.curve.BLUE.500.700.win_rate\endcsname{89.062}
\expandafter\gdef\csname val@ppo.curve.BLUE.500.700.wins\endcsname{114}
\expandafter\gdef\csname val@ppo.curve.BLUE.500.800.ci_high\endcsname{90.916}
\expandafter\gdef\csname val@ppo.curve.BLUE.500.800.ci_low\endcsname{78.865}
\expandafter\gdef\csname val@ppo.curve.BLUE.500.800.completed\endcsname{128}
\expandafter\gdef\csname val@ppo.curve.BLUE.500.800.unfinished\endcsname{0}
\expandafter\gdef\csname val@ppo.curve.BLUE.500.800.win_rate\endcsname{85.938}
\expandafter\gdef\csname val@ppo.curve.BLUE.500.800.wins\endcsname{110}
\expandafter\gdef\csname val@ppo.curve.BLUE.500.900.ci_high\endcsname{88.367}
\expandafter\gdef\csname val@ppo.curve.BLUE.500.900.ci_low\endcsname{75.346}
\expandafter\gdef\csname val@ppo.curve.BLUE.500.900.completed\endcsname{128}
\expandafter\gdef\csname val@ppo.curve.BLUE.500.900.unfinished\endcsname{0}
\expandafter\gdef\csname val@ppo.curve.BLUE.500.900.win_rate\endcsname{82.812}
\expandafter\gdef\csname val@ppo.curve.BLUE.500.900.wins\endcsname{106}
\expandafter\gdef\csname val@ppo.curve.BLUE.500.mean_win_rate\endcsname{85.423}
\expandafter\gdef\csname val@ppo.curve.RED.100.0.ci_high\endcsname{100}
\expandafter\gdef\csname val@ppo.curve.RED.100.0.ci_low\endcsname{97.086}
\expandafter\gdef\csname val@ppo.curve.RED.100.0.completed\endcsname{128}
\expandafter\gdef\csname val@ppo.curve.RED.100.0.unfinished\endcsname{0}
\expandafter\gdef\csname val@ppo.curve.RED.100.0.win_rate\endcsname{100}
\expandafter\gdef\csname val@ppo.curve.RED.100.0.wins\endcsname{128}
\expandafter\gdef\csname val@ppo.curve.RED.100.100.ci_high\endcsname{8.8187}
\expandafter\gdef\csname val@ppo.curve.RED.100.100.ci_low\endcsname{1.6799}
\expandafter\gdef\csname val@ppo.curve.RED.100.100.completed\endcsname{128}
\expandafter\gdef\csname val@ppo.curve.RED.100.100.unfinished\endcsname{0}
\expandafter\gdef\csname val@ppo.curve.RED.100.100.win_rate\endcsname{3.9062}
\expandafter\gdef\csname val@ppo.curve.RED.100.100.wins\endcsname{5}
\expandafter\gdef\csname val@ppo.curve.RED.100.1000.ci_high\endcsname{2.9137}
\expandafter\gdef\csname val@ppo.curve.RED.100.1000.ci_low\endcsname{0}
\expandafter\gdef\csname val@ppo.curve.RED.100.1000.completed\endcsname{128}
\expandafter\gdef\csname val@ppo.curve.RED.100.1000.unfinished\endcsname{0}
\expandafter\gdef\csname val@ppo.curve.RED.100.1000.win_rate\endcsname{0}
\expandafter\gdef\csname val@ppo.curve.RED.100.1000.wins\endcsname{0}
\expandafter\gdef\csname val@ppo.curve.RED.100.1100.ci_high\endcsname{9.8498}
\expandafter\gdef\csname val@ppo.curve.RED.100.1100.ci_low\endcsname{2.1658}
\expandafter\gdef\csname val@ppo.curve.RED.100.1100.completed\endcsname{128}
\expandafter\gdef\csname val@ppo.curve.RED.100.1100.unfinished\endcsname{0}
\expandafter\gdef\csname val@ppo.curve.RED.100.1100.win_rate\endcsname{4.6875}
\expandafter\gdef\csname val@ppo.curve.RED.100.1100.wins\endcsname{6}
\expandafter\gdef\csname val@ppo.curve.RED.100.1200.ci_high\endcsname{12.823}
\expandafter\gdef\csname val@ppo.curve.RED.100.1200.ci_low\endcsname{3.743}
\expandafter\gdef\csname val@ppo.curve.RED.100.1200.completed\endcsname{128}
\expandafter\gdef\csname val@ppo.curve.RED.100.1200.unfinished\endcsname{0}
\expandafter\gdef\csname val@ppo.curve.RED.100.1200.win_rate\endcsname{7.0312}
\expandafter\gdef\csname val@ppo.curve.RED.100.1200.wins\endcsname{9}
\expandafter\gdef\csname val@ppo.curve.RED.100.1300.ci_high\endcsname{7.7598}
\expandafter\gdef\csname val@ppo.curve.RED.100.1300.ci_low\endcsname{1.2218}
\expandafter\gdef\csname val@ppo.curve.RED.100.1300.completed\endcsname{128}
\expandafter\gdef\csname val@ppo.curve.RED.100.1300.unfinished\endcsname{0}
\expandafter\gdef\csname val@ppo.curve.RED.100.1300.win_rate\endcsname{3.125}
\expandafter\gdef\csname val@ppo.curve.RED.100.1300.wins\endcsname{4}
\expandafter\gdef\csname val@ppo.curve.RED.100.1400.ci_high\endcsname{4.2926}
\expandafter\gdef\csname val@ppo.curve.RED.100.1400.ci_low\endcsname{0.13804}
\expandafter\gdef\csname val@ppo.curve.RED.100.1400.completed\endcsname{128}
\expandafter\gdef\csname val@ppo.curve.RED.100.1400.unfinished\endcsname{0}
\expandafter\gdef\csname val@ppo.curve.RED.100.1400.win_rate\endcsname{0.78125}
\expandafter\gdef\csname val@ppo.curve.RED.100.1400.wins\endcsname{1}
\expandafter\gdef\csname val@ppo.curve.RED.100.1500.ci_high\endcsname{5.5181}
\expandafter\gdef\csname val@ppo.curve.RED.100.1500.ci_low\endcsname{0.42954}
\expandafter\gdef\csname val@ppo.curve.RED.100.1500.completed\endcsname{128}
\expandafter\gdef\csname val@ppo.curve.RED.100.1500.unfinished\endcsname{0}
\expandafter\gdef\csname val@ppo.curve.RED.100.1500.win_rate\endcsname{1.5625}
\expandafter\gdef\csname val@ppo.curve.RED.100.1500.wins\endcsname{2}
\expandafter\gdef\csname val@ppo.curve.RED.100.1600.ci_high\endcsname{7.7598}
\expandafter\gdef\csname val@ppo.curve.RED.100.1600.ci_low\endcsname{1.2218}
\expandafter\gdef\csname val@ppo.curve.RED.100.1600.completed\endcsname{128}
\expandafter\gdef\csname val@ppo.curve.RED.100.1600.unfinished\endcsname{0}
\expandafter\gdef\csname val@ppo.curve.RED.100.1600.win_rate\endcsname{3.125}
\expandafter\gdef\csname val@ppo.curve.RED.100.1600.wins\endcsname{4}
\expandafter\gdef\csname val@ppo.curve.RED.100.1700.ci_high\endcsname{8.8187}
\expandafter\gdef\csname val@ppo.curve.RED.100.1700.ci_low\endcsname{1.6799}
\expandafter\gdef\csname val@ppo.curve.RED.100.1700.completed\endcsname{128}
\expandafter\gdef\csname val@ppo.curve.RED.100.1700.unfinished\endcsname{0}
\expandafter\gdef\csname val@ppo.curve.RED.100.1700.win_rate\endcsname{3.9062}
\expandafter\gdef\csname val@ppo.curve.RED.100.1700.wins\endcsname{5}
\expandafter\gdef\csname val@ppo.curve.RED.100.1800.ci_high\endcsname{6.6644}
\expandafter\gdef\csname val@ppo.curve.RED.100.1800.ci_low\endcsname{0.80024}
\expandafter\gdef\csname val@ppo.curve.RED.100.1800.completed\endcsname{128}
\expandafter\gdef\csname val@ppo.curve.RED.100.1800.unfinished\endcsname{0}
\expandafter\gdef\csname val@ppo.curve.RED.100.1800.win_rate\endcsname{2.3438}
\expandafter\gdef\csname val@ppo.curve.RED.100.1800.wins\endcsname{3}
\expandafter\gdef\csname val@ppo.curve.RED.100.1900.ci_high\endcsname{7.7598}
\expandafter\gdef\csname val@ppo.curve.RED.100.1900.ci_low\endcsname{1.2218}
\expandafter\gdef\csname val@ppo.curve.RED.100.1900.completed\endcsname{128}
\expandafter\gdef\csname val@ppo.curve.RED.100.1900.unfinished\endcsname{0}
\expandafter\gdef\csname val@ppo.curve.RED.100.1900.win_rate\endcsname{3.125}
\expandafter\gdef\csname val@ppo.curve.RED.100.1900.wins\endcsname{4}
\expandafter\gdef\csname val@ppo.curve.RED.100.200.ci_high\endcsname{9.8498}
\expandafter\gdef\csname val@ppo.curve.RED.100.200.ci_low\endcsname{2.1658}
\expandafter\gdef\csname val@ppo.curve.RED.100.200.completed\endcsname{128}
\expandafter\gdef\csname val@ppo.curve.RED.100.200.unfinished\endcsname{0}
\expandafter\gdef\csname val@ppo.curve.RED.100.200.win_rate\endcsname{4.6875}
\expandafter\gdef\csname val@ppo.curve.RED.100.200.wins\endcsname{6}
\expandafter\gdef\csname val@ppo.curve.RED.100.2000.ci_high\endcsname{7.7598}
\expandafter\gdef\csname val@ppo.curve.RED.100.2000.ci_low\endcsname{1.2218}
\expandafter\gdef\csname val@ppo.curve.RED.100.2000.completed\endcsname{128}
\expandafter\gdef\csname val@ppo.curve.RED.100.2000.unfinished\endcsname{0}
\expandafter\gdef\csname val@ppo.curve.RED.100.2000.win_rate\endcsname{3.125}
\expandafter\gdef\csname val@ppo.curve.RED.100.2000.wins\endcsname{4}
\expandafter\gdef\csname val@ppo.curve.RED.100.2100.ci_high\endcsname{9.8498}
\expandafter\gdef\csname val@ppo.curve.RED.100.2100.ci_low\endcsname{2.1658}
\expandafter\gdef\csname val@ppo.curve.RED.100.2100.completed\endcsname{128}
\expandafter\gdef\csname val@ppo.curve.RED.100.2100.unfinished\endcsname{0}
\expandafter\gdef\csname val@ppo.curve.RED.100.2100.win_rate\endcsname{4.6875}
\expandafter\gdef\csname val@ppo.curve.RED.100.2100.wins\endcsname{6}
\expandafter\gdef\csname val@ppo.curve.RED.100.2200.ci_high\endcsname{10.858}
\expandafter\gdef\csname val@ppo.curve.RED.100.2200.ci_low\endcsname{2.674}
\expandafter\gdef\csname val@ppo.curve.RED.100.2200.completed\endcsname{128}
\expandafter\gdef\csname val@ppo.curve.RED.100.2200.unfinished\endcsname{0}
\expandafter\gdef\csname val@ppo.curve.RED.100.2200.win_rate\endcsname{5.4688}
\expandafter\gdef\csname val@ppo.curve.RED.100.2200.wins\endcsname{7}
\expandafter\gdef\csname val@ppo.curve.RED.100.2300.ci_high\endcsname{5.5181}
\expandafter\gdef\csname val@ppo.curve.RED.100.2300.ci_low\endcsname{0.42954}
\expandafter\gdef\csname val@ppo.curve.RED.100.2300.completed\endcsname{128}
\expandafter\gdef\csname val@ppo.curve.RED.100.2300.unfinished\endcsname{0}
\expandafter\gdef\csname val@ppo.curve.RED.100.2300.win_rate\endcsname{1.5625}
\expandafter\gdef\csname val@ppo.curve.RED.100.2300.wins\endcsname{2}
\expandafter\gdef\csname val@ppo.curve.RED.100.2400.ci_high\endcsname{4.2926}
\expandafter\gdef\csname val@ppo.curve.RED.100.2400.ci_low\endcsname{0.13804}
\expandafter\gdef\csname val@ppo.curve.RED.100.2400.completed\endcsname{128}
\expandafter\gdef\csname val@ppo.curve.RED.100.2400.unfinished\endcsname{0}
\expandafter\gdef\csname val@ppo.curve.RED.100.2400.win_rate\endcsname{0.78125}
\expandafter\gdef\csname val@ppo.curve.RED.100.2400.wins\endcsname{1}
\expandafter\gdef\csname val@ppo.curve.RED.100.2500.ci_high\endcsname{5.5181}
\expandafter\gdef\csname val@ppo.curve.RED.100.2500.ci_low\endcsname{0.42954}
\expandafter\gdef\csname val@ppo.curve.RED.100.2500.completed\endcsname{128}
\expandafter\gdef\csname val@ppo.curve.RED.100.2500.unfinished\endcsname{0}
\expandafter\gdef\csname val@ppo.curve.RED.100.2500.win_rate\endcsname{1.5625}
\expandafter\gdef\csname val@ppo.curve.RED.100.2500.wins\endcsname{2}
\expandafter\gdef\csname val@ppo.curve.RED.100.2600.ci_high\endcsname{6.6644}
\expandafter\gdef\csname val@ppo.curve.RED.100.2600.ci_low\endcsname{0.80024}
\expandafter\gdef\csname val@ppo.curve.RED.100.2600.completed\endcsname{128}
\expandafter\gdef\csname val@ppo.curve.RED.100.2600.unfinished\endcsname{0}
\expandafter\gdef\csname val@ppo.curve.RED.100.2600.win_rate\endcsname{2.3438}
\expandafter\gdef\csname val@ppo.curve.RED.100.2600.wins\endcsname{3}
\expandafter\gdef\csname val@ppo.curve.RED.100.2700.ci_high\endcsname{5.5181}
\expandafter\gdef\csname val@ppo.curve.RED.100.2700.ci_low\endcsname{0.42954}
\expandafter\gdef\csname val@ppo.curve.RED.100.2700.completed\endcsname{128}
\expandafter\gdef\csname val@ppo.curve.RED.100.2700.unfinished\endcsname{0}
\expandafter\gdef\csname val@ppo.curve.RED.100.2700.win_rate\endcsname{1.5625}
\expandafter\gdef\csname val@ppo.curve.RED.100.2700.wins\endcsname{2}
\expandafter\gdef\csname val@ppo.curve.RED.100.2800.ci_high\endcsname{11.849}
\expandafter\gdef\csname val@ppo.curve.RED.100.2800.ci_low\endcsname{3.2007}
\expandafter\gdef\csname val@ppo.curve.RED.100.2800.completed\endcsname{128}
\expandafter\gdef\csname val@ppo.curve.RED.100.2800.unfinished\endcsname{0}
\expandafter\gdef\csname val@ppo.curve.RED.100.2800.win_rate\endcsname{6.25}
\expandafter\gdef\csname val@ppo.curve.RED.100.2800.wins\endcsname{8}
\expandafter\gdef\csname val@ppo.curve.RED.100.2900.ci_high\endcsname{9.8498}
\expandafter\gdef\csname val@ppo.curve.RED.100.2900.ci_low\endcsname{2.1658}
\expandafter\gdef\csname val@ppo.curve.RED.100.2900.completed\endcsname{128}
\expandafter\gdef\csname val@ppo.curve.RED.100.2900.unfinished\endcsname{0}
\expandafter\gdef\csname val@ppo.curve.RED.100.2900.win_rate\endcsname{4.6875}
\expandafter\gdef\csname val@ppo.curve.RED.100.2900.wins\endcsname{6}
\expandafter\gdef\csname val@ppo.curve.RED.100.300.ci_high\endcsname{8.8187}
\expandafter\gdef\csname val@ppo.curve.RED.100.300.ci_low\endcsname{1.6799}
\expandafter\gdef\csname val@ppo.curve.RED.100.300.completed\endcsname{128}
\expandafter\gdef\csname val@ppo.curve.RED.100.300.unfinished\endcsname{0}
\expandafter\gdef\csname val@ppo.curve.RED.100.300.win_rate\endcsname{3.9062}
\expandafter\gdef\csname val@ppo.curve.RED.100.300.wins\endcsname{5}
\expandafter\gdef\csname val@ppo.curve.RED.100.3000.ci_high\endcsname{7.7598}
\expandafter\gdef\csname val@ppo.curve.RED.100.3000.ci_low\endcsname{1.2218}
\expandafter\gdef\csname val@ppo.curve.RED.100.3000.completed\endcsname{128}
\expandafter\gdef\csname val@ppo.curve.RED.100.3000.unfinished\endcsname{0}
\expandafter\gdef\csname val@ppo.curve.RED.100.3000.win_rate\endcsname{3.125}
\expandafter\gdef\csname val@ppo.curve.RED.100.3000.wins\endcsname{4}
\expandafter\gdef\csname val@ppo.curve.RED.100.3100.ci_high\endcsname{6.6644}
\expandafter\gdef\csname val@ppo.curve.RED.100.3100.ci_low\endcsname{0.80024}
\expandafter\gdef\csname val@ppo.curve.RED.100.3100.completed\endcsname{128}
\expandafter\gdef\csname val@ppo.curve.RED.100.3100.unfinished\endcsname{0}
\expandafter\gdef\csname val@ppo.curve.RED.100.3100.win_rate\endcsname{2.3438}
\expandafter\gdef\csname val@ppo.curve.RED.100.3100.wins\endcsname{3}
\expandafter\gdef\csname val@ppo.curve.RED.100.3200.ci_high\endcsname{6.6644}
\expandafter\gdef\csname val@ppo.curve.RED.100.3200.ci_low\endcsname{0.80024}
\expandafter\gdef\csname val@ppo.curve.RED.100.3200.completed\endcsname{128}
\expandafter\gdef\csname val@ppo.curve.RED.100.3200.unfinished\endcsname{0}
\expandafter\gdef\csname val@ppo.curve.RED.100.3200.win_rate\endcsname{2.3438}
\expandafter\gdef\csname val@ppo.curve.RED.100.3200.wins\endcsname{3}
\expandafter\gdef\csname val@ppo.curve.RED.100.3300.ci_high\endcsname{10.858}
\expandafter\gdef\csname val@ppo.curve.RED.100.3300.ci_low\endcsname{2.674}
\expandafter\gdef\csname val@ppo.curve.RED.100.3300.completed\endcsname{128}
\expandafter\gdef\csname val@ppo.curve.RED.100.3300.unfinished\endcsname{0}
\expandafter\gdef\csname val@ppo.curve.RED.100.3300.win_rate\endcsname{5.4688}
\expandafter\gdef\csname val@ppo.curve.RED.100.3300.wins\endcsname{7}
\expandafter\gdef\csname val@ppo.curve.RED.100.3400.ci_high\endcsname{5.5181}
\expandafter\gdef\csname val@ppo.curve.RED.100.3400.ci_low\endcsname{0.42954}
\expandafter\gdef\csname val@ppo.curve.RED.100.3400.completed\endcsname{128}
\expandafter\gdef\csname val@ppo.curve.RED.100.3400.unfinished\endcsname{0}
\expandafter\gdef\csname val@ppo.curve.RED.100.3400.win_rate\endcsname{1.5625}
\expandafter\gdef\csname val@ppo.curve.RED.100.3400.wins\endcsname{2}
\expandafter\gdef\csname val@ppo.curve.RED.100.3500.ci_high\endcsname{5.5181}
\expandafter\gdef\csname val@ppo.curve.RED.100.3500.ci_low\endcsname{0.42954}
\expandafter\gdef\csname val@ppo.curve.RED.100.3500.completed\endcsname{128}
\expandafter\gdef\csname val@ppo.curve.RED.100.3500.unfinished\endcsname{0}
\expandafter\gdef\csname val@ppo.curve.RED.100.3500.win_rate\endcsname{1.5625}
\expandafter\gdef\csname val@ppo.curve.RED.100.3500.wins\endcsname{2}
\expandafter\gdef\csname val@ppo.curve.RED.100.3600.ci_high\endcsname{6.6644}
\expandafter\gdef\csname val@ppo.curve.RED.100.3600.ci_low\endcsname{0.80024}
\expandafter\gdef\csname val@ppo.curve.RED.100.3600.completed\endcsname{128}
\expandafter\gdef\csname val@ppo.curve.RED.100.3600.unfinished\endcsname{0}
\expandafter\gdef\csname val@ppo.curve.RED.100.3600.win_rate\endcsname{2.3438}
\expandafter\gdef\csname val@ppo.curve.RED.100.3600.wins\endcsname{3}
\expandafter\gdef\csname val@ppo.curve.RED.100.3700.ci_high\endcsname{9.8498}
\expandafter\gdef\csname val@ppo.curve.RED.100.3700.ci_low\endcsname{2.1658}
\expandafter\gdef\csname val@ppo.curve.RED.100.3700.completed\endcsname{128}
\expandafter\gdef\csname val@ppo.curve.RED.100.3700.unfinished\endcsname{0}
\expandafter\gdef\csname val@ppo.curve.RED.100.3700.win_rate\endcsname{4.6875}
\expandafter\gdef\csname val@ppo.curve.RED.100.3700.wins\endcsname{6}
\expandafter\gdef\csname val@ppo.curve.RED.100.3800.ci_high\endcsname{4.2926}
\expandafter\gdef\csname val@ppo.curve.RED.100.3800.ci_low\endcsname{0.13804}
\expandafter\gdef\csname val@ppo.curve.RED.100.3800.completed\endcsname{128}
\expandafter\gdef\csname val@ppo.curve.RED.100.3800.unfinished\endcsname{0}
\expandafter\gdef\csname val@ppo.curve.RED.100.3800.win_rate\endcsname{0.78125}
\expandafter\gdef\csname val@ppo.curve.RED.100.3800.wins\endcsname{1}
\expandafter\gdef\csname val@ppo.curve.RED.100.3900.ci_high\endcsname{7.7598}
\expandafter\gdef\csname val@ppo.curve.RED.100.3900.ci_low\endcsname{1.2218}
\expandafter\gdef\csname val@ppo.curve.RED.100.3900.completed\endcsname{128}
\expandafter\gdef\csname val@ppo.curve.RED.100.3900.unfinished\endcsname{0}
\expandafter\gdef\csname val@ppo.curve.RED.100.3900.win_rate\endcsname{3.125}
\expandafter\gdef\csname val@ppo.curve.RED.100.3900.wins\endcsname{4}
\expandafter\gdef\csname val@ppo.curve.RED.100.400.ci_high\endcsname{5.5181}
\expandafter\gdef\csname val@ppo.curve.RED.100.400.ci_low\endcsname{0.42954}
\expandafter\gdef\csname val@ppo.curve.RED.100.400.completed\endcsname{128}
\expandafter\gdef\csname val@ppo.curve.RED.100.400.unfinished\endcsname{0}
\expandafter\gdef\csname val@ppo.curve.RED.100.400.win_rate\endcsname{1.5625}
\expandafter\gdef\csname val@ppo.curve.RED.100.400.wins\endcsname{2}
\expandafter\gdef\csname val@ppo.curve.RED.100.4000.ci_high\endcsname{7.7598}
\expandafter\gdef\csname val@ppo.curve.RED.100.4000.ci_low\endcsname{1.2218}
\expandafter\gdef\csname val@ppo.curve.RED.100.4000.completed\endcsname{128}
\expandafter\gdef\csname val@ppo.curve.RED.100.4000.unfinished\endcsname{0}
\expandafter\gdef\csname val@ppo.curve.RED.100.4000.win_rate\endcsname{3.125}
\expandafter\gdef\csname val@ppo.curve.RED.100.4000.wins\endcsname{4}
\expandafter\gdef\csname val@ppo.curve.RED.100.500.ci_high\endcsname{2.9137}
\expandafter\gdef\csname val@ppo.curve.RED.100.500.ci_low\endcsname{0}
\expandafter\gdef\csname val@ppo.curve.RED.100.500.completed\endcsname{128}
\expandafter\gdef\csname val@ppo.curve.RED.100.500.unfinished\endcsname{0}
\expandafter\gdef\csname val@ppo.curve.RED.100.500.win_rate\endcsname{0}
\expandafter\gdef\csname val@ppo.curve.RED.100.500.wins\endcsname{0}
\expandafter\gdef\csname val@ppo.curve.RED.100.600.ci_high\endcsname{8.8187}
\expandafter\gdef\csname val@ppo.curve.RED.100.600.ci_low\endcsname{1.6799}
\expandafter\gdef\csname val@ppo.curve.RED.100.600.completed\endcsname{128}
\expandafter\gdef\csname val@ppo.curve.RED.100.600.unfinished\endcsname{0}
\expandafter\gdef\csname val@ppo.curve.RED.100.600.win_rate\endcsname{3.9062}
\expandafter\gdef\csname val@ppo.curve.RED.100.600.wins\endcsname{5}
\expandafter\gdef\csname val@ppo.curve.RED.100.700.ci_high\endcsname{5.5181}
\expandafter\gdef\csname val@ppo.curve.RED.100.700.ci_low\endcsname{0.42954}
\expandafter\gdef\csname val@ppo.curve.RED.100.700.completed\endcsname{128}
\expandafter\gdef\csname val@ppo.curve.RED.100.700.unfinished\endcsname{0}
\expandafter\gdef\csname val@ppo.curve.RED.100.700.win_rate\endcsname{1.5625}
\expandafter\gdef\csname val@ppo.curve.RED.100.700.wins\endcsname{2}
\expandafter\gdef\csname val@ppo.curve.RED.100.800.ci_high\endcsname{7.7598}
\expandafter\gdef\csname val@ppo.curve.RED.100.800.ci_low\endcsname{1.2218}
\expandafter\gdef\csname val@ppo.curve.RED.100.800.completed\endcsname{128}
\expandafter\gdef\csname val@ppo.curve.RED.100.800.unfinished\endcsname{0}
\expandafter\gdef\csname val@ppo.curve.RED.100.800.win_rate\endcsname{3.125}
\expandafter\gdef\csname val@ppo.curve.RED.100.800.wins\endcsname{4}
\expandafter\gdef\csname val@ppo.curve.RED.100.900.ci_high\endcsname{8.8187}
\expandafter\gdef\csname val@ppo.curve.RED.100.900.ci_low\endcsname{1.6799}
\expandafter\gdef\csname val@ppo.curve.RED.100.900.completed\endcsname{128}
\expandafter\gdef\csname val@ppo.curve.RED.100.900.unfinished\endcsname{0}
\expandafter\gdef\csname val@ppo.curve.RED.100.900.win_rate\endcsname{3.9062}
\expandafter\gdef\csname val@ppo.curve.RED.100.900.wins\endcsname{5}
\expandafter\gdef\csname val@ppo.curve.RED.100.mean_win_rate\endcsname{5.3354}
\expandafter\gdef\csname val@ppo.curve.RED.1000.0.ci_high\endcsname{100}
\expandafter\gdef\csname val@ppo.curve.RED.1000.0.ci_low\endcsname{97.086}
\expandafter\gdef\csname val@ppo.curve.RED.1000.0.completed\endcsname{128}
\expandafter\gdef\csname val@ppo.curve.RED.1000.0.unfinished\endcsname{0}
\expandafter\gdef\csname val@ppo.curve.RED.1000.0.win_rate\endcsname{100}
\expandafter\gdef\csname val@ppo.curve.RED.1000.0.wins\endcsname{128}
\expandafter\gdef\csname val@ppo.curve.RED.1000.100.ci_high\endcsname{22.023}
\expandafter\gdef\csname val@ppo.curve.RED.1000.100.ci_low\endcsname{9.7135}
\expandafter\gdef\csname val@ppo.curve.RED.1000.100.completed\endcsname{128}
\expandafter\gdef\csname val@ppo.curve.RED.1000.100.unfinished\endcsname{0}
\expandafter\gdef\csname val@ppo.curve.RED.1000.100.win_rate\endcsname{14.844}
\expandafter\gdef\csname val@ppo.curve.RED.1000.100.wins\endcsname{19}
\expandafter\gdef\csname val@ppo.curve.RED.1000.1000.ci_high\endcsname{24.654}
\expandafter\gdef\csname val@ppo.curve.RED.1000.1000.ci_low\endcsname{11.633}
\expandafter\gdef\csname val@ppo.curve.RED.1000.1000.completed\endcsname{128}
\expandafter\gdef\csname val@ppo.curve.RED.1000.1000.unfinished\endcsname{0}
\expandafter\gdef\csname val@ppo.curve.RED.1000.1000.win_rate\endcsname{17.188}
\expandafter\gdef\csname val@ppo.curve.RED.1000.1000.wins\endcsname{22}
\expandafter\gdef\csname val@ppo.curve.RED.1000.1100.ci_high\endcsname{18.437}
\expandafter\gdef\csname val@ppo.curve.RED.1000.1100.ci_low\endcsname{7.2317}
\expandafter\gdef\csname val@ppo.curve.RED.1000.1100.completed\endcsname{128}
\expandafter\gdef\csname val@ppo.curve.RED.1000.1100.unfinished\endcsname{0}
\expandafter\gdef\csname val@ppo.curve.RED.1000.1100.win_rate\endcsname{11.719}
\expandafter\gdef\csname val@ppo.curve.RED.1000.1100.wins\endcsname{15}
\expandafter\gdef\csname val@ppo.curve.RED.1000.1200.ci_high\endcsname{26.385}
\expandafter\gdef\csname val@ppo.curve.RED.1000.1200.ci_low\endcsname{12.936}
\expandafter\gdef\csname val@ppo.curve.RED.1000.1200.completed\endcsname{128}
\expandafter\gdef\csname val@ppo.curve.RED.1000.1200.unfinished\endcsname{0}
\expandafter\gdef\csname val@ppo.curve.RED.1000.1200.win_rate\endcsname{18.75}
\expandafter\gdef\csname val@ppo.curve.RED.1000.1200.wins\endcsname{24}
\expandafter\gdef\csname val@ppo.curve.RED.1000.1300.ci_high\endcsname{20.242}
\expandafter\gdef\csname val@ppo.curve.RED.1000.1300.ci_low\endcsname{8.4602}
\expandafter\gdef\csname val@ppo.curve.RED.1000.1300.completed\endcsname{128}
\expandafter\gdef\csname val@ppo.curve.RED.1000.1300.unfinished\endcsname{0}
\expandafter\gdef\csname val@ppo.curve.RED.1000.1300.win_rate\endcsname{13.281}
\expandafter\gdef\csname val@ppo.curve.RED.1000.1300.wins\endcsname{17}
\expandafter\gdef\csname val@ppo.curve.RED.1000.1400.ci_high\endcsname{19.343}
\expandafter\gdef\csname val@ppo.curve.RED.1000.1400.ci_low\endcsname{7.8426}
\expandafter\gdef\csname val@ppo.curve.RED.1000.1400.completed\endcsname{128}
\expandafter\gdef\csname val@ppo.curve.RED.1000.1400.unfinished\endcsname{0}
\expandafter\gdef\csname val@ppo.curve.RED.1000.1400.win_rate\endcsname{12.5}
\expandafter\gdef\csname val@ppo.curve.RED.1000.1400.wins\endcsname{16}
\expandafter\gdef\csname val@ppo.curve.RED.1000.1500.ci_high\endcsname{17.523}
\expandafter\gdef\csname val@ppo.curve.RED.1000.1500.ci_low\endcsname{6.6279}
\expandafter\gdef\csname val@ppo.curve.RED.1000.1500.completed\endcsname{128}
\expandafter\gdef\csname val@ppo.curve.RED.1000.1500.unfinished\endcsname{0}
\expandafter\gdef\csname val@ppo.curve.RED.1000.1500.win_rate\endcsname{10.938}
\expandafter\gdef\csname val@ppo.curve.RED.1000.1500.wins\endcsname{14}
\expandafter\gdef\csname val@ppo.curve.RED.1000.1600.ci_high\endcsname{21.135}
\expandafter\gdef\csname val@ppo.curve.RED.1000.1600.ci_low\endcsname{9.084}
\expandafter\gdef\csname val@ppo.curve.RED.1000.1600.completed\endcsname{128}
\expandafter\gdef\csname val@ppo.curve.RED.1000.1600.unfinished\endcsname{0}
\expandafter\gdef\csname val@ppo.curve.RED.1000.1600.win_rate\endcsname{14.062}
\expandafter\gdef\csname val@ppo.curve.RED.1000.1600.wins\endcsname{18}
\expandafter\gdef\csname val@ppo.curve.RED.1000.1700.ci_high\endcsname{20.242}
\expandafter\gdef\csname val@ppo.curve.RED.1000.1700.ci_low\endcsname{8.4602}
\expandafter\gdef\csname val@ppo.curve.RED.1000.1700.completed\endcsname{128}
\expandafter\gdef\csname val@ppo.curve.RED.1000.1700.unfinished\endcsname{0}
\expandafter\gdef\csname val@ppo.curve.RED.1000.1700.win_rate\endcsname{13.281}
\expandafter\gdef\csname val@ppo.curve.RED.1000.1700.wins\endcsname{17}
\expandafter\gdef\csname val@ppo.curve.RED.1000.1800.ci_high\endcsname{27.244}
\expandafter\gdef\csname val@ppo.curve.RED.1000.1800.ci_low\endcsname{13.594}
\expandafter\gdef\csname val@ppo.curve.RED.1000.1800.completed\endcsname{128}
\expandafter\gdef\csname val@ppo.curve.RED.1000.1800.unfinished\endcsname{0}
\expandafter\gdef\csname val@ppo.curve.RED.1000.1800.win_rate\endcsname{19.531}
\expandafter\gdef\csname val@ppo.curve.RED.1000.1800.wins\endcsname{25}
\expandafter\gdef\csname val@ppo.curve.RED.1000.1900.ci_high\endcsname{23.782}
\expandafter\gdef\csname val@ppo.curve.RED.1000.1900.ci_low\endcsname{10.988}
\expandafter\gdef\csname val@ppo.curve.RED.1000.1900.completed\endcsname{128}
\expandafter\gdef\csname val@ppo.curve.RED.1000.1900.unfinished\endcsname{0}
\expandafter\gdef\csname val@ppo.curve.RED.1000.1900.win_rate\endcsname{16.406}
\expandafter\gdef\csname val@ppo.curve.RED.1000.1900.wins\endcsname{21}
\expandafter\gdef\csname val@ppo.curve.RED.1000.200.ci_high\endcsname{23.782}
\expandafter\gdef\csname val@ppo.curve.RED.1000.200.ci_low\endcsname{10.988}
\expandafter\gdef\csname val@ppo.curve.RED.1000.200.completed\endcsname{128}
\expandafter\gdef\csname val@ppo.curve.RED.1000.200.unfinished\endcsname{0}
\expandafter\gdef\csname val@ppo.curve.RED.1000.200.win_rate\endcsname{16.406}
\expandafter\gdef\csname val@ppo.curve.RED.1000.200.wins\endcsname{21}
\expandafter\gdef\csname val@ppo.curve.RED.1000.2000.ci_high\endcsname{25.522}
\expandafter\gdef\csname val@ppo.curve.RED.1000.2000.ci_low\endcsname{12.282}
\expandafter\gdef\csname val@ppo.curve.RED.1000.2000.completed\endcsname{128}
\expandafter\gdef\csname val@ppo.curve.RED.1000.2000.unfinished\endcsname{0}
\expandafter\gdef\csname val@ppo.curve.RED.1000.2000.win_rate\endcsname{17.969}
\expandafter\gdef\csname val@ppo.curve.RED.1000.2000.wins\endcsname{23}
\expandafter\gdef\csname val@ppo.curve.RED.1000.2100.ci_high\endcsname{22.023}
\expandafter\gdef\csname val@ppo.curve.RED.1000.2100.ci_low\endcsname{9.7135}
\expandafter\gdef\csname val@ppo.curve.RED.1000.2100.completed\endcsname{128}
\expandafter\gdef\csname val@ppo.curve.RED.1000.2100.unfinished\endcsname{0}
\expandafter\gdef\csname val@ppo.curve.RED.1000.2100.win_rate\endcsname{14.844}
\expandafter\gdef\csname val@ppo.curve.RED.1000.2100.wins\endcsname{19}
\expandafter\gdef\csname val@ppo.curve.RED.1000.2200.ci_high\endcsname{20.242}
\expandafter\gdef\csname val@ppo.curve.RED.1000.2200.ci_low\endcsname{8.4602}
\expandafter\gdef\csname val@ppo.curve.RED.1000.2200.completed\endcsname{128}
\expandafter\gdef\csname val@ppo.curve.RED.1000.2200.unfinished\endcsname{0}
\expandafter\gdef\csname val@ppo.curve.RED.1000.2200.win_rate\endcsname{13.281}
\expandafter\gdef\csname val@ppo.curve.RED.1000.2200.wins\endcsname{17}
\expandafter\gdef\csname val@ppo.curve.RED.1000.2300.ci_high\endcsname{25.522}
\expandafter\gdef\csname val@ppo.curve.RED.1000.2300.ci_low\endcsname{12.282}
\expandafter\gdef\csname val@ppo.curve.RED.1000.2300.completed\endcsname{128}
\expandafter\gdef\csname val@ppo.curve.RED.1000.2300.unfinished\endcsname{0}
\expandafter\gdef\csname val@ppo.curve.RED.1000.2300.win_rate\endcsname{17.969}
\expandafter\gdef\csname val@ppo.curve.RED.1000.2300.wins\endcsname{23}
\expandafter\gdef\csname val@ppo.curve.RED.1000.2400.ci_high\endcsname{22.023}
\expandafter\gdef\csname val@ppo.curve.RED.1000.2400.ci_low\endcsname{9.7135}
\expandafter\gdef\csname val@ppo.curve.RED.1000.2400.completed\endcsname{128}
\expandafter\gdef\csname val@ppo.curve.RED.1000.2400.unfinished\endcsname{0}
\expandafter\gdef\csname val@ppo.curve.RED.1000.2400.win_rate\endcsname{14.844}
\expandafter\gdef\csname val@ppo.curve.RED.1000.2400.wins\endcsname{19}
\expandafter\gdef\csname val@ppo.curve.RED.1000.2500.ci_high\endcsname{22.905}
\expandafter\gdef\csname val@ppo.curve.RED.1000.2500.ci_low\endcsname{10.348}
\expandafter\gdef\csname val@ppo.curve.RED.1000.2500.completed\endcsname{128}
\expandafter\gdef\csname val@ppo.curve.RED.1000.2500.unfinished\endcsname{0}
\expandafter\gdef\csname val@ppo.curve.RED.1000.2500.win_rate\endcsname{15.625}
\expandafter\gdef\csname val@ppo.curve.RED.1000.2500.wins\endcsname{20}
\expandafter\gdef\csname val@ppo.curve.RED.1000.2600.ci_high\endcsname{23.782}
\expandafter\gdef\csname val@ppo.curve.RED.1000.2600.ci_low\endcsname{10.988}
\expandafter\gdef\csname val@ppo.curve.RED.1000.2600.completed\endcsname{128}
\expandafter\gdef\csname val@ppo.curve.RED.1000.2600.unfinished\endcsname{0}
\expandafter\gdef\csname val@ppo.curve.RED.1000.2600.win_rate\endcsname{16.406}
\expandafter\gdef\csname val@ppo.curve.RED.1000.2600.wins\endcsname{21}
\expandafter\gdef\csname val@ppo.curve.RED.1000.2700.ci_high\endcsname{22.905}
\expandafter\gdef\csname val@ppo.curve.RED.1000.2700.ci_low\endcsname{10.348}
\expandafter\gdef\csname val@ppo.curve.RED.1000.2700.completed\endcsname{128}
\expandafter\gdef\csname val@ppo.curve.RED.1000.2700.unfinished\endcsname{0}
\expandafter\gdef\csname val@ppo.curve.RED.1000.2700.win_rate\endcsname{15.625}
\expandafter\gdef\csname val@ppo.curve.RED.1000.2700.wins\endcsname{20}
\expandafter\gdef\csname val@ppo.curve.RED.1000.2800.ci_high\endcsname{23.782}
\expandafter\gdef\csname val@ppo.curve.RED.1000.2800.ci_low\endcsname{10.988}
\expandafter\gdef\csname val@ppo.curve.RED.1000.2800.completed\endcsname{128}
\expandafter\gdef\csname val@ppo.curve.RED.1000.2800.unfinished\endcsname{0}
\expandafter\gdef\csname val@ppo.curve.RED.1000.2800.win_rate\endcsname{16.406}
\expandafter\gdef\csname val@ppo.curve.RED.1000.2800.wins\endcsname{21}
\expandafter\gdef\csname val@ppo.curve.RED.1000.2900.ci_high\endcsname{15.673}
\expandafter\gdef\csname val@ppo.curve.RED.1000.2900.ci_low\endcsname{5.4444}
\expandafter\gdef\csname val@ppo.curve.RED.1000.2900.completed\endcsname{128}
\expandafter\gdef\csname val@ppo.curve.RED.1000.2900.unfinished\endcsname{0}
\expandafter\gdef\csname val@ppo.curve.RED.1000.2900.win_rate\endcsname{9.375}
\expandafter\gdef\csname val@ppo.curve.RED.1000.2900.wins\endcsname{12}
\expandafter\gdef\csname val@ppo.curve.RED.1000.300.ci_high\endcsname{25.522}
\expandafter\gdef\csname val@ppo.curve.RED.1000.300.ci_low\endcsname{12.282}
\expandafter\gdef\csname val@ppo.curve.RED.1000.300.completed\endcsname{128}
\expandafter\gdef\csname val@ppo.curve.RED.1000.300.unfinished\endcsname{0}
\expandafter\gdef\csname val@ppo.curve.RED.1000.300.win_rate\endcsname{17.969}
\expandafter\gdef\csname val@ppo.curve.RED.1000.300.wins\endcsname{23}
\expandafter\gdef\csname val@ppo.curve.RED.1000.3000.ci_high\endcsname{29.798}
\expandafter\gdef\csname val@ppo.curve.RED.1000.3000.ci_low\endcsname{15.591}
\expandafter\gdef\csname val@ppo.curve.RED.1000.3000.completed\endcsname{128}
\expandafter\gdef\csname val@ppo.curve.RED.1000.3000.unfinished\endcsname{0}
\expandafter\gdef\csname val@ppo.curve.RED.1000.3000.win_rate\endcsname{21.875}
\expandafter\gdef\csname val@ppo.curve.RED.1000.3000.wins\endcsname{28}
\expandafter\gdef\csname val@ppo.curve.RED.1000.3100.ci_high\endcsname{22.023}
\expandafter\gdef\csname val@ppo.curve.RED.1000.3100.ci_low\endcsname{9.7135}
\expandafter\gdef\csname val@ppo.curve.RED.1000.3100.completed\endcsname{128}
\expandafter\gdef\csname val@ppo.curve.RED.1000.3100.unfinished\endcsname{0}
\expandafter\gdef\csname val@ppo.curve.RED.1000.3100.win_rate\endcsname{14.844}
\expandafter\gdef\csname val@ppo.curve.RED.1000.3100.wins\endcsname{19}
\expandafter\gdef\csname val@ppo.curve.RED.1000.3200.ci_high\endcsname{32.321}
\expandafter\gdef\csname val@ppo.curve.RED.1000.3200.ci_low\endcsname{17.619}
\expandafter\gdef\csname val@ppo.curve.RED.1000.3200.completed\endcsname{128}
\expandafter\gdef\csname val@ppo.curve.RED.1000.3200.unfinished\endcsname{0}
\expandafter\gdef\csname val@ppo.curve.RED.1000.3200.win_rate\endcsname{24.219}
\expandafter\gdef\csname val@ppo.curve.RED.1000.3200.wins\endcsname{31}
\expandafter\gdef\csname val@ppo.curve.RED.1000.3300.ci_high\endcsname{18.437}
\expandafter\gdef\csname val@ppo.curve.RED.1000.3300.ci_low\endcsname{7.2317}
\expandafter\gdef\csname val@ppo.curve.RED.1000.3300.completed\endcsname{128}
\expandafter\gdef\csname val@ppo.curve.RED.1000.3300.unfinished\endcsname{0}
\expandafter\gdef\csname val@ppo.curve.RED.1000.3300.win_rate\endcsname{11.719}
\expandafter\gdef\csname val@ppo.curve.RED.1000.3300.wins\endcsname{15}
\expandafter\gdef\csname val@ppo.curve.RED.1000.3400.ci_high\endcsname{22.905}
\expandafter\gdef\csname val@ppo.curve.RED.1000.3400.ci_low\endcsname{10.348}
\expandafter\gdef\csname val@ppo.curve.RED.1000.3400.completed\endcsname{128}
\expandafter\gdef\csname val@ppo.curve.RED.1000.3400.unfinished\endcsname{0}
\expandafter\gdef\csname val@ppo.curve.RED.1000.3400.win_rate\endcsname{15.625}
\expandafter\gdef\csname val@ppo.curve.RED.1000.3400.wins\endcsname{20}
\expandafter\gdef\csname val@ppo.curve.RED.1000.3500.ci_high\endcsname{22.905}
\expandafter\gdef\csname val@ppo.curve.RED.1000.3500.ci_low\endcsname{10.348}
\expandafter\gdef\csname val@ppo.curve.RED.1000.3500.completed\endcsname{128}
\expandafter\gdef\csname val@ppo.curve.RED.1000.3500.unfinished\endcsname{0}
\expandafter\gdef\csname val@ppo.curve.RED.1000.3500.win_rate\endcsname{15.625}
\expandafter\gdef\csname val@ppo.curve.RED.1000.3500.wins\endcsname{20}
\expandafter\gdef\csname val@ppo.curve.RED.1000.3600.ci_high\endcsname{21.135}
\expandafter\gdef\csname val@ppo.curve.RED.1000.3600.ci_low\endcsname{9.084}
\expandafter\gdef\csname val@ppo.curve.RED.1000.3600.completed\endcsname{128}
\expandafter\gdef\csname val@ppo.curve.RED.1000.3600.unfinished\endcsname{0}
\expandafter\gdef\csname val@ppo.curve.RED.1000.3600.win_rate\endcsname{14.062}
\expandafter\gdef\csname val@ppo.curve.RED.1000.3600.wins\endcsname{18}
\expandafter\gdef\csname val@ppo.curve.RED.1000.3700.ci_high\endcsname{17.523}
\expandafter\gdef\csname val@ppo.curve.RED.1000.3700.ci_low\endcsname{6.6279}
\expandafter\gdef\csname val@ppo.curve.RED.1000.3700.completed\endcsname{128}
\expandafter\gdef\csname val@ppo.curve.RED.1000.3700.unfinished\endcsname{0}
\expandafter\gdef\csname val@ppo.curve.RED.1000.3700.win_rate\endcsname{10.938}
\expandafter\gdef\csname val@ppo.curve.RED.1000.3700.wins\endcsname{14}
\expandafter\gdef\csname val@ppo.curve.RED.1000.3800.ci_high\endcsname{22.905}
\expandafter\gdef\csname val@ppo.curve.RED.1000.3800.ci_low\endcsname{10.348}
\expandafter\gdef\csname val@ppo.curve.RED.1000.3800.completed\endcsname{128}
\expandafter\gdef\csname val@ppo.curve.RED.1000.3800.unfinished\endcsname{0}
\expandafter\gdef\csname val@ppo.curve.RED.1000.3800.win_rate\endcsname{15.625}
\expandafter\gdef\csname val@ppo.curve.RED.1000.3800.wins\endcsname{20}
\expandafter\gdef\csname val@ppo.curve.RED.1000.3900.ci_high\endcsname{12.823}
\expandafter\gdef\csname val@ppo.curve.RED.1000.3900.ci_low\endcsname{3.743}
\expandafter\gdef\csname val@ppo.curve.RED.1000.3900.completed\endcsname{128}
\expandafter\gdef\csname val@ppo.curve.RED.1000.3900.unfinished\endcsname{0}
\expandafter\gdef\csname val@ppo.curve.RED.1000.3900.win_rate\endcsname{7.0312}
\expandafter\gdef\csname val@ppo.curve.RED.1000.3900.wins\endcsname{9}
\expandafter\gdef\csname val@ppo.curve.RED.1000.400.ci_high\endcsname{27.244}
\expandafter\gdef\csname val@ppo.curve.RED.1000.400.ci_low\endcsname{13.594}
\expandafter\gdef\csname val@ppo.curve.RED.1000.400.completed\endcsname{128}
\expandafter\gdef\csname val@ppo.curve.RED.1000.400.unfinished\endcsname{0}
\expandafter\gdef\csname val@ppo.curve.RED.1000.400.win_rate\endcsname{19.531}
\expandafter\gdef\csname val@ppo.curve.RED.1000.400.wins\endcsname{25}
\expandafter\gdef\csname val@ppo.curve.RED.1000.4000.ci_high\endcsname{20.242}
\expandafter\gdef\csname val@ppo.curve.RED.1000.4000.ci_low\endcsname{8.4602}
\expandafter\gdef\csname val@ppo.curve.RED.1000.4000.completed\endcsname{128}
\expandafter\gdef\csname val@ppo.curve.RED.1000.4000.unfinished\endcsname{0}
\expandafter\gdef\csname val@ppo.curve.RED.1000.4000.win_rate\endcsname{13.281}
\expandafter\gdef\csname val@ppo.curve.RED.1000.4000.wins\endcsname{17}
\expandafter\gdef\csname val@ppo.curve.RED.1000.500.ci_high\endcsname{27.244}
\expandafter\gdef\csname val@ppo.curve.RED.1000.500.ci_low\endcsname{13.594}
\expandafter\gdef\csname val@ppo.curve.RED.1000.500.completed\endcsname{128}
\expandafter\gdef\csname val@ppo.curve.RED.1000.500.unfinished\endcsname{0}
\expandafter\gdef\csname val@ppo.curve.RED.1000.500.win_rate\endcsname{19.531}
\expandafter\gdef\csname val@ppo.curve.RED.1000.500.wins\endcsname{25}
\expandafter\gdef\csname val@ppo.curve.RED.1000.600.ci_high\endcsname{20.242}
\expandafter\gdef\csname val@ppo.curve.RED.1000.600.ci_low\endcsname{8.4602}
\expandafter\gdef\csname val@ppo.curve.RED.1000.600.completed\endcsname{128}
\expandafter\gdef\csname val@ppo.curve.RED.1000.600.unfinished\endcsname{0}
\expandafter\gdef\csname val@ppo.curve.RED.1000.600.win_rate\endcsname{13.281}
\expandafter\gdef\csname val@ppo.curve.RED.1000.600.wins\endcsname{17}
\expandafter\gdef\csname val@ppo.curve.RED.1000.700.ci_high\endcsname{21.135}
\expandafter\gdef\csname val@ppo.curve.RED.1000.700.ci_low\endcsname{9.084}
\expandafter\gdef\csname val@ppo.curve.RED.1000.700.completed\endcsname{128}
\expandafter\gdef\csname val@ppo.curve.RED.1000.700.unfinished\endcsname{0}
\expandafter\gdef\csname val@ppo.curve.RED.1000.700.win_rate\endcsname{14.062}
\expandafter\gdef\csname val@ppo.curve.RED.1000.700.wins\endcsname{18}
\expandafter\gdef\csname val@ppo.curve.RED.1000.800.ci_high\endcsname{22.023}
\expandafter\gdef\csname val@ppo.curve.RED.1000.800.ci_low\endcsname{9.7135}
\expandafter\gdef\csname val@ppo.curve.RED.1000.800.completed\endcsname{128}
\expandafter\gdef\csname val@ppo.curve.RED.1000.800.unfinished\endcsname{0}
\expandafter\gdef\csname val@ppo.curve.RED.1000.800.win_rate\endcsname{14.844}
\expandafter\gdef\csname val@ppo.curve.RED.1000.800.wins\endcsname{19}
\expandafter\gdef\csname val@ppo.curve.RED.1000.900.ci_high\endcsname{22.023}
\expandafter\gdef\csname val@ppo.curve.RED.1000.900.ci_low\endcsname{9.7135}
\expandafter\gdef\csname val@ppo.curve.RED.1000.900.completed\endcsname{128}
\expandafter\gdef\csname val@ppo.curve.RED.1000.900.unfinished\endcsname{0}
\expandafter\gdef\csname val@ppo.curve.RED.1000.900.win_rate\endcsname{14.844}
\expandafter\gdef\csname val@ppo.curve.RED.1000.900.wins\endcsname{19}
\expandafter\gdef\csname val@ppo.curve.RED.1000.mean_win_rate\endcsname{17.321}
\expandafter\gdef\csname val@ppo.curve.RED.2000.0.ci_high\endcsname{100}
\expandafter\gdef\csname val@ppo.curve.RED.2000.0.ci_low\endcsname{97.086}
\expandafter\gdef\csname val@ppo.curve.RED.2000.0.completed\endcsname{128}
\expandafter\gdef\csname val@ppo.curve.RED.2000.0.unfinished\endcsname{0}
\expandafter\gdef\csname val@ppo.curve.RED.2000.0.win_rate\endcsname{100}
\expandafter\gdef\csname val@ppo.curve.RED.2000.0.wins\endcsname{128}
\expandafter\gdef\csname val@ppo.curve.RED.2000.100.ci_high\endcsname{19.343}
\expandafter\gdef\csname val@ppo.curve.RED.2000.100.ci_low\endcsname{7.8426}
\expandafter\gdef\csname val@ppo.curve.RED.2000.100.completed\endcsname{128}
\expandafter\gdef\csname val@ppo.curve.RED.2000.100.unfinished\endcsname{0}
\expandafter\gdef\csname val@ppo.curve.RED.2000.100.win_rate\endcsname{12.5}
\expandafter\gdef\csname val@ppo.curve.RED.2000.100.wins\endcsname{16}
\expandafter\gdef\csname val@ppo.curve.RED.2000.1000.ci_high\endcsname{23.782}
\expandafter\gdef\csname val@ppo.curve.RED.2000.1000.ci_low\endcsname{10.988}
\expandafter\gdef\csname val@ppo.curve.RED.2000.1000.completed\endcsname{128}
\expandafter\gdef\csname val@ppo.curve.RED.2000.1000.unfinished\endcsname{0}
\expandafter\gdef\csname val@ppo.curve.RED.2000.1000.win_rate\endcsname{16.406}
\expandafter\gdef\csname val@ppo.curve.RED.2000.1000.wins\endcsname{21}
\expandafter\gdef\csname val@ppo.curve.RED.2000.1100.ci_high\endcsname{28.951}
\expandafter\gdef\csname val@ppo.curve.RED.2000.1100.ci_low\endcsname{14.921}
\expandafter\gdef\csname val@ppo.curve.RED.2000.1100.completed\endcsname{128}
\expandafter\gdef\csname val@ppo.curve.RED.2000.1100.unfinished\endcsname{0}
\expandafter\gdef\csname val@ppo.curve.RED.2000.1100.win_rate\endcsname{21.094}
\expandafter\gdef\csname val@ppo.curve.RED.2000.1100.wins\endcsname{27}
\expandafter\gdef\csname val@ppo.curve.RED.2000.1200.ci_high\endcsname{28.099}
\expandafter\gdef\csname val@ppo.curve.RED.2000.1200.ci_low\endcsname{14.256}
\expandafter\gdef\csname val@ppo.curve.RED.2000.1200.completed\endcsname{128}
\expandafter\gdef\csname val@ppo.curve.RED.2000.1200.unfinished\endcsname{0}
\expandafter\gdef\csname val@ppo.curve.RED.2000.1200.win_rate\endcsname{20.312}
\expandafter\gdef\csname val@ppo.curve.RED.2000.1200.wins\endcsname{26}
\expandafter\gdef\csname val@ppo.curve.RED.2000.1300.ci_high\endcsname{22.905}
\expandafter\gdef\csname val@ppo.curve.RED.2000.1300.ci_low\endcsname{10.348}
\expandafter\gdef\csname val@ppo.curve.RED.2000.1300.completed\endcsname{128}
\expandafter\gdef\csname val@ppo.curve.RED.2000.1300.unfinished\endcsname{0}
\expandafter\gdef\csname val@ppo.curve.RED.2000.1300.win_rate\endcsname{15.625}
\expandafter\gdef\csname val@ppo.curve.RED.2000.1300.wins\endcsname{20}
\expandafter\gdef\csname val@ppo.curve.RED.2000.1400.ci_high\endcsname{22.023}
\expandafter\gdef\csname val@ppo.curve.RED.2000.1400.ci_low\endcsname{9.7135}
\expandafter\gdef\csname val@ppo.curve.RED.2000.1400.completed\endcsname{128}
\expandafter\gdef\csname val@ppo.curve.RED.2000.1400.unfinished\endcsname{0}
\expandafter\gdef\csname val@ppo.curve.RED.2000.1400.win_rate\endcsname{14.844}
\expandafter\gdef\csname val@ppo.curve.RED.2000.1400.wins\endcsname{19}
\expandafter\gdef\csname val@ppo.curve.RED.2000.1500.ci_high\endcsname{33.987}
\expandafter\gdef\csname val@ppo.curve.RED.2000.1500.ci_low\endcsname{18.987}
\expandafter\gdef\csname val@ppo.curve.RED.2000.1500.completed\endcsname{128}
\expandafter\gdef\csname val@ppo.curve.RED.2000.1500.unfinished\endcsname{0}
\expandafter\gdef\csname val@ppo.curve.RED.2000.1500.win_rate\endcsname{25.781}
\expandafter\gdef\csname val@ppo.curve.RED.2000.1500.wins\endcsname{33}
\expandafter\gdef\csname val@ppo.curve.RED.2000.1600.ci_high\endcsname{28.099}
\expandafter\gdef\csname val@ppo.curve.RED.2000.1600.ci_low\endcsname{14.256}
\expandafter\gdef\csname val@ppo.curve.RED.2000.1600.completed\endcsname{128}
\expandafter\gdef\csname val@ppo.curve.RED.2000.1600.unfinished\endcsname{0}
\expandafter\gdef\csname val@ppo.curve.RED.2000.1600.win_rate\endcsname{20.312}
\expandafter\gdef\csname val@ppo.curve.RED.2000.1600.wins\endcsname{26}
\expandafter\gdef\csname val@ppo.curve.RED.2000.1700.ci_high\endcsname{27.244}
\expandafter\gdef\csname val@ppo.curve.RED.2000.1700.ci_low\endcsname{13.594}
\expandafter\gdef\csname val@ppo.curve.RED.2000.1700.completed\endcsname{128}
\expandafter\gdef\csname val@ppo.curve.RED.2000.1700.unfinished\endcsname{0}
\expandafter\gdef\csname val@ppo.curve.RED.2000.1700.win_rate\endcsname{19.531}
\expandafter\gdef\csname val@ppo.curve.RED.2000.1700.wins\endcsname{25}
\expandafter\gdef\csname val@ppo.curve.RED.2000.1800.ci_high\endcsname{27.244}
\expandafter\gdef\csname val@ppo.curve.RED.2000.1800.ci_low\endcsname{13.594}
\expandafter\gdef\csname val@ppo.curve.RED.2000.1800.completed\endcsname{128}
\expandafter\gdef\csname val@ppo.curve.RED.2000.1800.unfinished\endcsname{0}
\expandafter\gdef\csname val@ppo.curve.RED.2000.1800.win_rate\endcsname{19.531}
\expandafter\gdef\csname val@ppo.curve.RED.2000.1800.wins\endcsname{25}
\expandafter\gdef\csname val@ppo.curve.RED.2000.1900.ci_high\endcsname{26.385}
\expandafter\gdef\csname val@ppo.curve.RED.2000.1900.ci_low\endcsname{12.936}
\expandafter\gdef\csname val@ppo.curve.RED.2000.1900.completed\endcsname{128}
\expandafter\gdef\csname val@ppo.curve.RED.2000.1900.unfinished\endcsname{0}
\expandafter\gdef\csname val@ppo.curve.RED.2000.1900.win_rate\endcsname{18.75}
\expandafter\gdef\csname val@ppo.curve.RED.2000.1900.wins\endcsname{24}
\expandafter\gdef\csname val@ppo.curve.RED.2000.200.ci_high\endcsname{20.242}
\expandafter\gdef\csname val@ppo.curve.RED.2000.200.ci_low\endcsname{8.4602}
\expandafter\gdef\csname val@ppo.curve.RED.2000.200.completed\endcsname{128}
\expandafter\gdef\csname val@ppo.curve.RED.2000.200.unfinished\endcsname{0}
\expandafter\gdef\csname val@ppo.curve.RED.2000.200.win_rate\endcsname{13.281}
\expandafter\gdef\csname val@ppo.curve.RED.2000.200.wins\endcsname{17}
\expandafter\gdef\csname val@ppo.curve.RED.2000.2000.ci_high\endcsname{22.905}
\expandafter\gdef\csname val@ppo.curve.RED.2000.2000.ci_low\endcsname{10.348}
\expandafter\gdef\csname val@ppo.curve.RED.2000.2000.completed\endcsname{128}
\expandafter\gdef\csname val@ppo.curve.RED.2000.2000.unfinished\endcsname{0}
\expandafter\gdef\csname val@ppo.curve.RED.2000.2000.win_rate\endcsname{15.625}
\expandafter\gdef\csname val@ppo.curve.RED.2000.2000.wins\endcsname{20}
\expandafter\gdef\csname val@ppo.curve.RED.2000.2100.ci_high\endcsname{29.798}
\expandafter\gdef\csname val@ppo.curve.RED.2000.2100.ci_low\endcsname{15.591}
\expandafter\gdef\csname val@ppo.curve.RED.2000.2100.completed\endcsname{128}
\expandafter\gdef\csname val@ppo.curve.RED.2000.2100.unfinished\endcsname{0}
\expandafter\gdef\csname val@ppo.curve.RED.2000.2100.win_rate\endcsname{21.875}
\expandafter\gdef\csname val@ppo.curve.RED.2000.2100.wins\endcsname{28}
\expandafter\gdef\csname val@ppo.curve.RED.2000.2200.ci_high\endcsname{20.242}
\expandafter\gdef\csname val@ppo.curve.RED.2000.2200.ci_low\endcsname{8.4602}
\expandafter\gdef\csname val@ppo.curve.RED.2000.2200.completed\endcsname{128}
\expandafter\gdef\csname val@ppo.curve.RED.2000.2200.unfinished\endcsname{0}
\expandafter\gdef\csname val@ppo.curve.RED.2000.2200.win_rate\endcsname{13.281}
\expandafter\gdef\csname val@ppo.curve.RED.2000.2200.wins\endcsname{17}
\expandafter\gdef\csname val@ppo.curve.RED.2000.2300.ci_high\endcsname{19.343}
\expandafter\gdef\csname val@ppo.curve.RED.2000.2300.ci_low\endcsname{7.8426}
\expandafter\gdef\csname val@ppo.curve.RED.2000.2300.completed\endcsname{128}
\expandafter\gdef\csname val@ppo.curve.RED.2000.2300.unfinished\endcsname{0}
\expandafter\gdef\csname val@ppo.curve.RED.2000.2300.win_rate\endcsname{12.5}
\expandafter\gdef\csname val@ppo.curve.RED.2000.2300.wins\endcsname{16}
\expandafter\gdef\csname val@ppo.curve.RED.2000.2400.ci_high\endcsname{24.654}
\expandafter\gdef\csname val@ppo.curve.RED.2000.2400.ci_low\endcsname{11.633}
\expandafter\gdef\csname val@ppo.curve.RED.2000.2400.completed\endcsname{128}
\expandafter\gdef\csname val@ppo.curve.RED.2000.2400.unfinished\endcsname{0}
\expandafter\gdef\csname val@ppo.curve.RED.2000.2400.win_rate\endcsname{17.188}
\expandafter\gdef\csname val@ppo.curve.RED.2000.2400.wins\endcsname{22}
\expandafter\gdef\csname val@ppo.curve.RED.2000.2500.ci_high\endcsname{24.654}
\expandafter\gdef\csname val@ppo.curve.RED.2000.2500.ci_low\endcsname{11.633}
\expandafter\gdef\csname val@ppo.curve.RED.2000.2500.completed\endcsname{128}
\expandafter\gdef\csname val@ppo.curve.RED.2000.2500.unfinished\endcsname{0}
\expandafter\gdef\csname val@ppo.curve.RED.2000.2500.win_rate\endcsname{17.188}
\expandafter\gdef\csname val@ppo.curve.RED.2000.2500.wins\endcsname{22}
\expandafter\gdef\csname val@ppo.curve.RED.2000.2600.ci_high\endcsname{24.654}
\expandafter\gdef\csname val@ppo.curve.RED.2000.2600.ci_low\endcsname{11.633}
\expandafter\gdef\csname val@ppo.curve.RED.2000.2600.completed\endcsname{128}
\expandafter\gdef\csname val@ppo.curve.RED.2000.2600.unfinished\endcsname{0}
\expandafter\gdef\csname val@ppo.curve.RED.2000.2600.win_rate\endcsname{17.188}
\expandafter\gdef\csname val@ppo.curve.RED.2000.2600.wins\endcsname{22}
\expandafter\gdef\csname val@ppo.curve.RED.2000.2700.ci_high\endcsname{32.321}
\expandafter\gdef\csname val@ppo.curve.RED.2000.2700.ci_low\endcsname{17.619}
\expandafter\gdef\csname val@ppo.curve.RED.2000.2700.completed\endcsname{128}
\expandafter\gdef\csname val@ppo.curve.RED.2000.2700.unfinished\endcsname{0}
\expandafter\gdef\csname val@ppo.curve.RED.2000.2700.win_rate\endcsname{24.219}
\expandafter\gdef\csname val@ppo.curve.RED.2000.2700.wins\endcsname{31}
\expandafter\gdef\csname val@ppo.curve.RED.2000.2800.ci_high\endcsname{29.798}
\expandafter\gdef\csname val@ppo.curve.RED.2000.2800.ci_low\endcsname{15.591}
\expandafter\gdef\csname val@ppo.curve.RED.2000.2800.completed\endcsname{128}
\expandafter\gdef\csname val@ppo.curve.RED.2000.2800.unfinished\endcsname{0}
\expandafter\gdef\csname val@ppo.curve.RED.2000.2800.win_rate\endcsname{21.875}
\expandafter\gdef\csname val@ppo.curve.RED.2000.2800.wins\endcsname{28}
\expandafter\gdef\csname val@ppo.curve.RED.2000.2900.ci_high\endcsname{18.437}
\expandafter\gdef\csname val@ppo.curve.RED.2000.2900.ci_low\endcsname{7.2317}
\expandafter\gdef\csname val@ppo.curve.RED.2000.2900.completed\endcsname{128}
\expandafter\gdef\csname val@ppo.curve.RED.2000.2900.unfinished\endcsname{0}
\expandafter\gdef\csname val@ppo.curve.RED.2000.2900.win_rate\endcsname{11.719}
\expandafter\gdef\csname val@ppo.curve.RED.2000.2900.wins\endcsname{15}
\expandafter\gdef\csname val@ppo.curve.RED.2000.300.ci_high\endcsname{24.654}
\expandafter\gdef\csname val@ppo.curve.RED.2000.300.ci_low\endcsname{11.633}
\expandafter\gdef\csname val@ppo.curve.RED.2000.300.completed\endcsname{128}
\expandafter\gdef\csname val@ppo.curve.RED.2000.300.unfinished\endcsname{0}
\expandafter\gdef\csname val@ppo.curve.RED.2000.300.win_rate\endcsname{17.188}
\expandafter\gdef\csname val@ppo.curve.RED.2000.300.wins\endcsname{22}
\expandafter\gdef\csname val@ppo.curve.RED.2000.3000.ci_high\endcsname{25.522}
\expandafter\gdef\csname val@ppo.curve.RED.2000.3000.ci_low\endcsname{12.282}
\expandafter\gdef\csname val@ppo.curve.RED.2000.3000.completed\endcsname{128}
\expandafter\gdef\csname val@ppo.curve.RED.2000.3000.unfinished\endcsname{0}
\expandafter\gdef\csname val@ppo.curve.RED.2000.3000.win_rate\endcsname{17.969}
\expandafter\gdef\csname val@ppo.curve.RED.2000.3000.wins\endcsname{23}
\expandafter\gdef\csname val@ppo.curve.RED.2000.3100.ci_high\endcsname{20.242}
\expandafter\gdef\csname val@ppo.curve.RED.2000.3100.ci_low\endcsname{8.4602}
\expandafter\gdef\csname val@ppo.curve.RED.2000.3100.completed\endcsname{128}
\expandafter\gdef\csname val@ppo.curve.RED.2000.3100.unfinished\endcsname{0}
\expandafter\gdef\csname val@ppo.curve.RED.2000.3100.win_rate\endcsname{13.281}
\expandafter\gdef\csname val@ppo.curve.RED.2000.3100.wins\endcsname{17}
\expandafter\gdef\csname val@ppo.curve.RED.2000.3200.ci_high\endcsname{28.951}
\expandafter\gdef\csname val@ppo.curve.RED.2000.3200.ci_low\endcsname{14.921}
\expandafter\gdef\csname val@ppo.curve.RED.2000.3200.completed\endcsname{128}
\expandafter\gdef\csname val@ppo.curve.RED.2000.3200.unfinished\endcsname{0}
\expandafter\gdef\csname val@ppo.curve.RED.2000.3200.win_rate\endcsname{21.094}
\expandafter\gdef\csname val@ppo.curve.RED.2000.3200.wins\endcsname{27}
\expandafter\gdef\csname val@ppo.curve.RED.2000.3300.ci_high\endcsname{27.244}
\expandafter\gdef\csname val@ppo.curve.RED.2000.3300.ci_low\endcsname{13.594}
\expandafter\gdef\csname val@ppo.curve.RED.2000.3300.completed\endcsname{128}
\expandafter\gdef\csname val@ppo.curve.RED.2000.3300.unfinished\endcsname{0}
\expandafter\gdef\csname val@ppo.curve.RED.2000.3300.win_rate\endcsname{19.531}
\expandafter\gdef\csname val@ppo.curve.RED.2000.3300.wins\endcsname{25}
\expandafter\gdef\csname val@ppo.curve.RED.2000.3400.ci_high\endcsname{22.905}
\expandafter\gdef\csname val@ppo.curve.RED.2000.3400.ci_low\endcsname{10.348}
\expandafter\gdef\csname val@ppo.curve.RED.2000.3400.completed\endcsname{128}
\expandafter\gdef\csname val@ppo.curve.RED.2000.3400.unfinished\endcsname{0}
\expandafter\gdef\csname val@ppo.curve.RED.2000.3400.win_rate\endcsname{15.625}
\expandafter\gdef\csname val@ppo.curve.RED.2000.3400.wins\endcsname{20}
\expandafter\gdef\csname val@ppo.curve.RED.2000.3500.ci_high\endcsname{28.099}
\expandafter\gdef\csname val@ppo.curve.RED.2000.3500.ci_low\endcsname{14.256}
\expandafter\gdef\csname val@ppo.curve.RED.2000.3500.completed\endcsname{128}
\expandafter\gdef\csname val@ppo.curve.RED.2000.3500.unfinished\endcsname{0}
\expandafter\gdef\csname val@ppo.curve.RED.2000.3500.win_rate\endcsname{20.312}
\expandafter\gdef\csname val@ppo.curve.RED.2000.3500.wins\endcsname{26}
\expandafter\gdef\csname val@ppo.curve.RED.2000.3600.ci_high\endcsname{28.099}
\expandafter\gdef\csname val@ppo.curve.RED.2000.3600.ci_low\endcsname{14.256}
\expandafter\gdef\csname val@ppo.curve.RED.2000.3600.completed\endcsname{128}
\expandafter\gdef\csname val@ppo.curve.RED.2000.3600.unfinished\endcsname{0}
\expandafter\gdef\csname val@ppo.curve.RED.2000.3600.win_rate\endcsname{20.312}
\expandafter\gdef\csname val@ppo.curve.RED.2000.3600.wins\endcsname{26}
\expandafter\gdef\csname val@ppo.curve.RED.2000.3700.ci_high\endcsname{21.135}
\expandafter\gdef\csname val@ppo.curve.RED.2000.3700.ci_low\endcsname{9.084}
\expandafter\gdef\csname val@ppo.curve.RED.2000.3700.completed\endcsname{128}
\expandafter\gdef\csname val@ppo.curve.RED.2000.3700.unfinished\endcsname{0}
\expandafter\gdef\csname val@ppo.curve.RED.2000.3700.win_rate\endcsname{14.062}
\expandafter\gdef\csname val@ppo.curve.RED.2000.3700.wins\endcsname{18}
\expandafter\gdef\csname val@ppo.curve.RED.2000.3800.ci_high\endcsname{17.523}
\expandafter\gdef\csname val@ppo.curve.RED.2000.3800.ci_low\endcsname{6.6279}
\expandafter\gdef\csname val@ppo.curve.RED.2000.3800.completed\endcsname{128}
\expandafter\gdef\csname val@ppo.curve.RED.2000.3800.unfinished\endcsname{0}
\expandafter\gdef\csname val@ppo.curve.RED.2000.3800.win_rate\endcsname{10.938}
\expandafter\gdef\csname val@ppo.curve.RED.2000.3800.wins\endcsname{14}
\expandafter\gdef\csname val@ppo.curve.RED.2000.3900.ci_high\endcsname{21.135}
\expandafter\gdef\csname val@ppo.curve.RED.2000.3900.ci_low\endcsname{9.084}
\expandafter\gdef\csname val@ppo.curve.RED.2000.3900.completed\endcsname{128}
\expandafter\gdef\csname val@ppo.curve.RED.2000.3900.unfinished\endcsname{0}
\expandafter\gdef\csname val@ppo.curve.RED.2000.3900.win_rate\endcsname{14.062}
\expandafter\gdef\csname val@ppo.curve.RED.2000.3900.wins\endcsname{18}
\expandafter\gdef\csname val@ppo.curve.RED.2000.400.ci_high\endcsname{27.244}
\expandafter\gdef\csname val@ppo.curve.RED.2000.400.ci_low\endcsname{13.594}
\expandafter\gdef\csname val@ppo.curve.RED.2000.400.completed\endcsname{128}
\expandafter\gdef\csname val@ppo.curve.RED.2000.400.unfinished\endcsname{0}
\expandafter\gdef\csname val@ppo.curve.RED.2000.400.win_rate\endcsname{19.531}
\expandafter\gdef\csname val@ppo.curve.RED.2000.400.wins\endcsname{25}
\expandafter\gdef\csname val@ppo.curve.RED.2000.4000.ci_high\endcsname{23.782}
\expandafter\gdef\csname val@ppo.curve.RED.2000.4000.ci_low\endcsname{10.988}
\expandafter\gdef\csname val@ppo.curve.RED.2000.4000.completed\endcsname{128}
\expandafter\gdef\csname val@ppo.curve.RED.2000.4000.unfinished\endcsname{0}
\expandafter\gdef\csname val@ppo.curve.RED.2000.4000.win_rate\endcsname{16.406}
\expandafter\gdef\csname val@ppo.curve.RED.2000.4000.wins\endcsname{21}
\expandafter\gdef\csname val@ppo.curve.RED.2000.500.ci_high\endcsname{22.023}
\expandafter\gdef\csname val@ppo.curve.RED.2000.500.ci_low\endcsname{9.7135}
\expandafter\gdef\csname val@ppo.curve.RED.2000.500.completed\endcsname{128}
\expandafter\gdef\csname val@ppo.curve.RED.2000.500.unfinished\endcsname{0}
\expandafter\gdef\csname val@ppo.curve.RED.2000.500.win_rate\endcsname{14.844}
\expandafter\gdef\csname val@ppo.curve.RED.2000.500.wins\endcsname{19}
\expandafter\gdef\csname val@ppo.curve.RED.2000.600.ci_high\endcsname{24.654}
\expandafter\gdef\csname val@ppo.curve.RED.2000.600.ci_low\endcsname{11.633}
\expandafter\gdef\csname val@ppo.curve.RED.2000.600.completed\endcsname{128}
\expandafter\gdef\csname val@ppo.curve.RED.2000.600.unfinished\endcsname{0}
\expandafter\gdef\csname val@ppo.curve.RED.2000.600.win_rate\endcsname{17.188}
\expandafter\gdef\csname val@ppo.curve.RED.2000.600.wins\endcsname{22}
\expandafter\gdef\csname val@ppo.curve.RED.2000.700.ci_high\endcsname{30.643}
\expandafter\gdef\csname val@ppo.curve.RED.2000.700.ci_low\endcsname{16.263}
\expandafter\gdef\csname val@ppo.curve.RED.2000.700.completed\endcsname{128}
\expandafter\gdef\csname val@ppo.curve.RED.2000.700.unfinished\endcsname{0}
\expandafter\gdef\csname val@ppo.curve.RED.2000.700.win_rate\endcsname{22.656}
\expandafter\gdef\csname val@ppo.curve.RED.2000.700.wins\endcsname{29}
\expandafter\gdef\csname val@ppo.curve.RED.2000.800.ci_high\endcsname{23.782}
\expandafter\gdef\csname val@ppo.curve.RED.2000.800.ci_low\endcsname{10.988}
\expandafter\gdef\csname val@ppo.curve.RED.2000.800.completed\endcsname{128}
\expandafter\gdef\csname val@ppo.curve.RED.2000.800.unfinished\endcsname{0}
\expandafter\gdef\csname val@ppo.curve.RED.2000.800.win_rate\endcsname{16.406}
\expandafter\gdef\csname val@ppo.curve.RED.2000.800.wins\endcsname{21}
\expandafter\gdef\csname val@ppo.curve.RED.2000.900.ci_high\endcsname{27.244}
\expandafter\gdef\csname val@ppo.curve.RED.2000.900.ci_low\endcsname{13.594}
\expandafter\gdef\csname val@ppo.curve.RED.2000.900.completed\endcsname{128}
\expandafter\gdef\csname val@ppo.curve.RED.2000.900.unfinished\endcsname{0}
\expandafter\gdef\csname val@ppo.curve.RED.2000.900.win_rate\endcsname{19.531}
\expandafter\gdef\csname val@ppo.curve.RED.2000.900.wins\endcsname{25}
\expandafter\gdef\csname val@ppo.curve.RED.2000.mean_win_rate\endcsname{19.55}
\expandafter\gdef\csname val@ppo.curve.RED.4000.0.ci_high\endcsname{100}
\expandafter\gdef\csname val@ppo.curve.RED.4000.0.ci_low\endcsname{97.086}
\expandafter\gdef\csname val@ppo.curve.RED.4000.0.completed\endcsname{128}
\expandafter\gdef\csname val@ppo.curve.RED.4000.0.unfinished\endcsname{0}
\expandafter\gdef\csname val@ppo.curve.RED.4000.0.win_rate\endcsname{100}
\expandafter\gdef\csname val@ppo.curve.RED.4000.0.wins\endcsname{128}
\expandafter\gdef\csname val@ppo.curve.RED.4000.100.ci_high\endcsname{25.522}
\expandafter\gdef\csname val@ppo.curve.RED.4000.100.ci_low\endcsname{12.282}
\expandafter\gdef\csname val@ppo.curve.RED.4000.100.completed\endcsname{128}
\expandafter\gdef\csname val@ppo.curve.RED.4000.100.unfinished\endcsname{0}
\expandafter\gdef\csname val@ppo.curve.RED.4000.100.win_rate\endcsname{17.969}
\expandafter\gdef\csname val@ppo.curve.RED.4000.100.wins\endcsname{23}
\expandafter\gdef\csname val@ppo.curve.RED.4000.1000.ci_high\endcsname{26.385}
\expandafter\gdef\csname val@ppo.curve.RED.4000.1000.ci_low\endcsname{12.936}
\expandafter\gdef\csname val@ppo.curve.RED.4000.1000.completed\endcsname{128}
\expandafter\gdef\csname val@ppo.curve.RED.4000.1000.unfinished\endcsname{0}
\expandafter\gdef\csname val@ppo.curve.RED.4000.1000.win_rate\endcsname{18.75}
\expandafter\gdef\csname val@ppo.curve.RED.4000.1000.wins\endcsname{24}
\expandafter\gdef\csname val@ppo.curve.RED.4000.1100.ci_high\endcsname{28.099}
\expandafter\gdef\csname val@ppo.curve.RED.4000.1100.ci_low\endcsname{14.256}
\expandafter\gdef\csname val@ppo.curve.RED.4000.1100.completed\endcsname{128}
\expandafter\gdef\csname val@ppo.curve.RED.4000.1100.unfinished\endcsname{0}
\expandafter\gdef\csname val@ppo.curve.RED.4000.1100.win_rate\endcsname{20.312}
\expandafter\gdef\csname val@ppo.curve.RED.4000.1100.wins\endcsname{26}
\expandafter\gdef\csname val@ppo.curve.RED.4000.1200.ci_high\endcsname{28.099}
\expandafter\gdef\csname val@ppo.curve.RED.4000.1200.ci_low\endcsname{14.256}
\expandafter\gdef\csname val@ppo.curve.RED.4000.1200.completed\endcsname{128}
\expandafter\gdef\csname val@ppo.curve.RED.4000.1200.unfinished\endcsname{0}
\expandafter\gdef\csname val@ppo.curve.RED.4000.1200.win_rate\endcsname{20.312}
\expandafter\gdef\csname val@ppo.curve.RED.4000.1200.wins\endcsname{26}
\expandafter\gdef\csname val@ppo.curve.RED.4000.1300.ci_high\endcsname{21.135}
\expandafter\gdef\csname val@ppo.curve.RED.4000.1300.ci_low\endcsname{9.084}
\expandafter\gdef\csname val@ppo.curve.RED.4000.1300.completed\endcsname{128}
\expandafter\gdef\csname val@ppo.curve.RED.4000.1300.unfinished\endcsname{0}
\expandafter\gdef\csname val@ppo.curve.RED.4000.1300.win_rate\endcsname{14.062}
\expandafter\gdef\csname val@ppo.curve.RED.4000.1300.wins\endcsname{18}
\expandafter\gdef\csname val@ppo.curve.RED.4000.1400.ci_high\endcsname{22.023}
\expandafter\gdef\csname val@ppo.curve.RED.4000.1400.ci_low\endcsname{9.7135}
\expandafter\gdef\csname val@ppo.curve.RED.4000.1400.completed\endcsname{128}
\expandafter\gdef\csname val@ppo.curve.RED.4000.1400.unfinished\endcsname{0}
\expandafter\gdef\csname val@ppo.curve.RED.4000.1400.win_rate\endcsname{14.844}
\expandafter\gdef\csname val@ppo.curve.RED.4000.1400.wins\endcsname{19}
\expandafter\gdef\csname val@ppo.curve.RED.4000.1500.ci_high\endcsname{25.522}
\expandafter\gdef\csname val@ppo.curve.RED.4000.1500.ci_low\endcsname{12.282}
\expandafter\gdef\csname val@ppo.curve.RED.4000.1500.completed\endcsname{128}
\expandafter\gdef\csname val@ppo.curve.RED.4000.1500.unfinished\endcsname{0}
\expandafter\gdef\csname val@ppo.curve.RED.4000.1500.win_rate\endcsname{17.969}
\expandafter\gdef\csname val@ppo.curve.RED.4000.1500.wins\endcsname{23}
\expandafter\gdef\csname val@ppo.curve.RED.4000.1600.ci_high\endcsname{25.522}
\expandafter\gdef\csname val@ppo.curve.RED.4000.1600.ci_low\endcsname{12.282}
\expandafter\gdef\csname val@ppo.curve.RED.4000.1600.completed\endcsname{128}
\expandafter\gdef\csname val@ppo.curve.RED.4000.1600.unfinished\endcsname{0}
\expandafter\gdef\csname val@ppo.curve.RED.4000.1600.win_rate\endcsname{17.969}
\expandafter\gdef\csname val@ppo.curve.RED.4000.1600.wins\endcsname{23}
\expandafter\gdef\csname val@ppo.curve.RED.4000.1700.ci_high\endcsname{33.987}
\expandafter\gdef\csname val@ppo.curve.RED.4000.1700.ci_low\endcsname{18.987}
\expandafter\gdef\csname val@ppo.curve.RED.4000.1700.completed\endcsname{128}
\expandafter\gdef\csname val@ppo.curve.RED.4000.1700.unfinished\endcsname{0}
\expandafter\gdef\csname val@ppo.curve.RED.4000.1700.win_rate\endcsname{25.781}
\expandafter\gdef\csname val@ppo.curve.RED.4000.1700.wins\endcsname{33}
\expandafter\gdef\csname val@ppo.curve.RED.4000.1800.ci_high\endcsname{29.798}
\expandafter\gdef\csname val@ppo.curve.RED.4000.1800.ci_low\endcsname{15.591}
\expandafter\gdef\csname val@ppo.curve.RED.4000.1800.completed\endcsname{128}
\expandafter\gdef\csname val@ppo.curve.RED.4000.1800.unfinished\endcsname{0}
\expandafter\gdef\csname val@ppo.curve.RED.4000.1800.win_rate\endcsname{21.875}
\expandafter\gdef\csname val@ppo.curve.RED.4000.1800.wins\endcsname{28}
\expandafter\gdef\csname val@ppo.curve.RED.4000.1900.ci_high\endcsname{28.951}
\expandafter\gdef\csname val@ppo.curve.RED.4000.1900.ci_low\endcsname{14.921}
\expandafter\gdef\csname val@ppo.curve.RED.4000.1900.completed\endcsname{128}
\expandafter\gdef\csname val@ppo.curve.RED.4000.1900.unfinished\endcsname{0}
\expandafter\gdef\csname val@ppo.curve.RED.4000.1900.win_rate\endcsname{21.094}
\expandafter\gdef\csname val@ppo.curve.RED.4000.1900.wins\endcsname{27}
\expandafter\gdef\csname val@ppo.curve.RED.4000.200.ci_high\endcsname{23.782}
\expandafter\gdef\csname val@ppo.curve.RED.4000.200.ci_low\endcsname{10.988}
\expandafter\gdef\csname val@ppo.curve.RED.4000.200.completed\endcsname{128}
\expandafter\gdef\csname val@ppo.curve.RED.4000.200.unfinished\endcsname{0}
\expandafter\gdef\csname val@ppo.curve.RED.4000.200.win_rate\endcsname{16.406}
\expandafter\gdef\csname val@ppo.curve.RED.4000.200.wins\endcsname{21}
\expandafter\gdef\csname val@ppo.curve.RED.4000.2000.ci_high\endcsname{21.135}
\expandafter\gdef\csname val@ppo.curve.RED.4000.2000.ci_low\endcsname{9.084}
\expandafter\gdef\csname val@ppo.curve.RED.4000.2000.completed\endcsname{128}
\expandafter\gdef\csname val@ppo.curve.RED.4000.2000.unfinished\endcsname{0}
\expandafter\gdef\csname val@ppo.curve.RED.4000.2000.win_rate\endcsname{14.062}
\expandafter\gdef\csname val@ppo.curve.RED.4000.2000.wins\endcsname{18}
\expandafter\gdef\csname val@ppo.curve.RED.4000.2100.ci_high\endcsname{35.641}
\expandafter\gdef\csname val@ppo.curve.RED.4000.2100.ci_low\endcsname{20.367}
\expandafter\gdef\csname val@ppo.curve.RED.4000.2100.completed\endcsname{128}
\expandafter\gdef\csname val@ppo.curve.RED.4000.2100.unfinished\endcsname{0}
\expandafter\gdef\csname val@ppo.curve.RED.4000.2100.win_rate\endcsname{27.344}
\expandafter\gdef\csname val@ppo.curve.RED.4000.2100.wins\endcsname{35}
\expandafter\gdef\csname val@ppo.curve.RED.4000.2200.ci_high\endcsname{20.242}
\expandafter\gdef\csname val@ppo.curve.RED.4000.2200.ci_low\endcsname{8.4602}
\expandafter\gdef\csname val@ppo.curve.RED.4000.2200.completed\endcsname{128}
\expandafter\gdef\csname val@ppo.curve.RED.4000.2200.unfinished\endcsname{0}
\expandafter\gdef\csname val@ppo.curve.RED.4000.2200.win_rate\endcsname{13.281}
\expandafter\gdef\csname val@ppo.curve.RED.4000.2200.wins\endcsname{17}
\expandafter\gdef\csname val@ppo.curve.RED.4000.2300.ci_high\endcsname{28.099}
\expandafter\gdef\csname val@ppo.curve.RED.4000.2300.ci_low\endcsname{14.256}
\expandafter\gdef\csname val@ppo.curve.RED.4000.2300.completed\endcsname{128}
\expandafter\gdef\csname val@ppo.curve.RED.4000.2300.unfinished\endcsname{0}
\expandafter\gdef\csname val@ppo.curve.RED.4000.2300.win_rate\endcsname{20.312}
\expandafter\gdef\csname val@ppo.curve.RED.4000.2300.wins\endcsname{26}
\expandafter\gdef\csname val@ppo.curve.RED.4000.2400.ci_high\endcsname{25.522}
\expandafter\gdef\csname val@ppo.curve.RED.4000.2400.ci_low\endcsname{12.282}
\expandafter\gdef\csname val@ppo.curve.RED.4000.2400.completed\endcsname{128}
\expandafter\gdef\csname val@ppo.curve.RED.4000.2400.unfinished\endcsname{0}
\expandafter\gdef\csname val@ppo.curve.RED.4000.2400.win_rate\endcsname{17.969}
\expandafter\gdef\csname val@ppo.curve.RED.4000.2400.wins\endcsname{23}
\expandafter\gdef\csname val@ppo.curve.RED.4000.2500.ci_high\endcsname{22.905}
\expandafter\gdef\csname val@ppo.curve.RED.4000.2500.ci_low\endcsname{10.348}
\expandafter\gdef\csname val@ppo.curve.RED.4000.2500.completed\endcsname{128}
\expandafter\gdef\csname val@ppo.curve.RED.4000.2500.unfinished\endcsname{0}
\expandafter\gdef\csname val@ppo.curve.RED.4000.2500.win_rate\endcsname{15.625}
\expandafter\gdef\csname val@ppo.curve.RED.4000.2500.wins\endcsname{20}
\expandafter\gdef\csname val@ppo.curve.RED.4000.2600.ci_high\endcsname{25.522}
\expandafter\gdef\csname val@ppo.curve.RED.4000.2600.ci_low\endcsname{12.282}
\expandafter\gdef\csname val@ppo.curve.RED.4000.2600.completed\endcsname{128}
\expandafter\gdef\csname val@ppo.curve.RED.4000.2600.unfinished\endcsname{0}
\expandafter\gdef\csname val@ppo.curve.RED.4000.2600.win_rate\endcsname{17.969}
\expandafter\gdef\csname val@ppo.curve.RED.4000.2600.wins\endcsname{23}
\expandafter\gdef\csname val@ppo.curve.RED.4000.2700.ci_high\endcsname{29.798}
\expandafter\gdef\csname val@ppo.curve.RED.4000.2700.ci_low\endcsname{15.591}
\expandafter\gdef\csname val@ppo.curve.RED.4000.2700.completed\endcsname{128}
\expandafter\gdef\csname val@ppo.curve.RED.4000.2700.unfinished\endcsname{0}
\expandafter\gdef\csname val@ppo.curve.RED.4000.2700.win_rate\endcsname{21.875}
\expandafter\gdef\csname val@ppo.curve.RED.4000.2700.wins\endcsname{28}
\expandafter\gdef\csname val@ppo.curve.RED.4000.2800.ci_high\endcsname{26.385}
\expandafter\gdef\csname val@ppo.curve.RED.4000.2800.ci_low\endcsname{12.936}
\expandafter\gdef\csname val@ppo.curve.RED.4000.2800.completed\endcsname{128}
\expandafter\gdef\csname val@ppo.curve.RED.4000.2800.unfinished\endcsname{0}
\expandafter\gdef\csname val@ppo.curve.RED.4000.2800.win_rate\endcsname{18.75}
\expandafter\gdef\csname val@ppo.curve.RED.4000.2800.wins\endcsname{24}
\expandafter\gdef\csname val@ppo.curve.RED.4000.2900.ci_high\endcsname{23.782}
\expandafter\gdef\csname val@ppo.curve.RED.4000.2900.ci_low\endcsname{10.988}
\expandafter\gdef\csname val@ppo.curve.RED.4000.2900.completed\endcsname{128}
\expandafter\gdef\csname val@ppo.curve.RED.4000.2900.unfinished\endcsname{0}
\expandafter\gdef\csname val@ppo.curve.RED.4000.2900.win_rate\endcsname{16.406}
\expandafter\gdef\csname val@ppo.curve.RED.4000.2900.wins\endcsname{21}
\expandafter\gdef\csname val@ppo.curve.RED.4000.300.ci_high\endcsname{20.242}
\expandafter\gdef\csname val@ppo.curve.RED.4000.300.ci_low\endcsname{8.4602}
\expandafter\gdef\csname val@ppo.curve.RED.4000.300.completed\endcsname{128}
\expandafter\gdef\csname val@ppo.curve.RED.4000.300.unfinished\endcsname{0}
\expandafter\gdef\csname val@ppo.curve.RED.4000.300.win_rate\endcsname{13.281}
\expandafter\gdef\csname val@ppo.curve.RED.4000.300.wins\endcsname{17}
\expandafter\gdef\csname val@ppo.curve.RED.4000.3000.ci_high\endcsname{24.654}
\expandafter\gdef\csname val@ppo.curve.RED.4000.3000.ci_low\endcsname{11.633}
\expandafter\gdef\csname val@ppo.curve.RED.4000.3000.completed\endcsname{128}
\expandafter\gdef\csname val@ppo.curve.RED.4000.3000.unfinished\endcsname{0}
\expandafter\gdef\csname val@ppo.curve.RED.4000.3000.win_rate\endcsname{17.188}
\expandafter\gdef\csname val@ppo.curve.RED.4000.3000.wins\endcsname{22}
\expandafter\gdef\csname val@ppo.curve.RED.4000.3100.ci_high\endcsname{31.484}
\expandafter\gdef\csname val@ppo.curve.RED.4000.3100.ci_low\endcsname{16.939}
\expandafter\gdef\csname val@ppo.curve.RED.4000.3100.completed\endcsname{128}
\expandafter\gdef\csname val@ppo.curve.RED.4000.3100.unfinished\endcsname{0}
\expandafter\gdef\csname val@ppo.curve.RED.4000.3100.win_rate\endcsname{23.438}
\expandafter\gdef\csname val@ppo.curve.RED.4000.3100.wins\endcsname{30}
\expandafter\gdef\csname val@ppo.curve.RED.4000.3200.ci_high\endcsname{23.782}
\expandafter\gdef\csname val@ppo.curve.RED.4000.3200.ci_low\endcsname{10.988}
\expandafter\gdef\csname val@ppo.curve.RED.4000.3200.completed\endcsname{128}
\expandafter\gdef\csname val@ppo.curve.RED.4000.3200.unfinished\endcsname{0}
\expandafter\gdef\csname val@ppo.curve.RED.4000.3200.win_rate\endcsname{16.406}
\expandafter\gdef\csname val@ppo.curve.RED.4000.3200.wins\endcsname{21}
\expandafter\gdef\csname val@ppo.curve.RED.4000.3300.ci_high\endcsname{25.522}
\expandafter\gdef\csname val@ppo.curve.RED.4000.3300.ci_low\endcsname{12.282}
\expandafter\gdef\csname val@ppo.curve.RED.4000.3300.completed\endcsname{128}
\expandafter\gdef\csname val@ppo.curve.RED.4000.3300.unfinished\endcsname{0}
\expandafter\gdef\csname val@ppo.curve.RED.4000.3300.win_rate\endcsname{17.969}
\expandafter\gdef\csname val@ppo.curve.RED.4000.3300.wins\endcsname{23}
\expandafter\gdef\csname val@ppo.curve.RED.4000.3400.ci_high\endcsname{30.643}
\expandafter\gdef\csname val@ppo.curve.RED.4000.3400.ci_low\endcsname{16.263}
\expandafter\gdef\csname val@ppo.curve.RED.4000.3400.completed\endcsname{128}
\expandafter\gdef\csname val@ppo.curve.RED.4000.3400.unfinished\endcsname{0}
\expandafter\gdef\csname val@ppo.curve.RED.4000.3400.win_rate\endcsname{22.656}
\expandafter\gdef\csname val@ppo.curve.RED.4000.3400.wins\endcsname{29}
\expandafter\gdef\csname val@ppo.curve.RED.4000.3500.ci_high\endcsname{27.244}
\expandafter\gdef\csname val@ppo.curve.RED.4000.3500.ci_low\endcsname{13.594}
\expandafter\gdef\csname val@ppo.curve.RED.4000.3500.completed\endcsname{128}
\expandafter\gdef\csname val@ppo.curve.RED.4000.3500.unfinished\endcsname{0}
\expandafter\gdef\csname val@ppo.curve.RED.4000.3500.win_rate\endcsname{19.531}
\expandafter\gdef\csname val@ppo.curve.RED.4000.3500.wins\endcsname{25}
\expandafter\gdef\csname val@ppo.curve.RED.4000.3600.ci_high\endcsname{33.987}
\expandafter\gdef\csname val@ppo.curve.RED.4000.3600.ci_low\endcsname{18.987}
\expandafter\gdef\csname val@ppo.curve.RED.4000.3600.completed\endcsname{128}
\expandafter\gdef\csname val@ppo.curve.RED.4000.3600.unfinished\endcsname{0}
\expandafter\gdef\csname val@ppo.curve.RED.4000.3600.win_rate\endcsname{25.781}
\expandafter\gdef\csname val@ppo.curve.RED.4000.3600.wins\endcsname{33}
\expandafter\gdef\csname val@ppo.curve.RED.4000.3700.ci_high\endcsname{22.023}
\expandafter\gdef\csname val@ppo.curve.RED.4000.3700.ci_low\endcsname{9.7135}
\expandafter\gdef\csname val@ppo.curve.RED.4000.3700.completed\endcsname{128}
\expandafter\gdef\csname val@ppo.curve.RED.4000.3700.unfinished\endcsname{0}
\expandafter\gdef\csname val@ppo.curve.RED.4000.3700.win_rate\endcsname{14.844}
\expandafter\gdef\csname val@ppo.curve.RED.4000.3700.wins\endcsname{19}
\expandafter\gdef\csname val@ppo.curve.RED.4000.3800.ci_high\endcsname{22.905}
\expandafter\gdef\csname val@ppo.curve.RED.4000.3800.ci_low\endcsname{10.348}
\expandafter\gdef\csname val@ppo.curve.RED.4000.3800.completed\endcsname{128}
\expandafter\gdef\csname val@ppo.curve.RED.4000.3800.unfinished\endcsname{0}
\expandafter\gdef\csname val@ppo.curve.RED.4000.3800.win_rate\endcsname{15.625}
\expandafter\gdef\csname val@ppo.curve.RED.4000.3800.wins\endcsname{20}
\expandafter\gdef\csname val@ppo.curve.RED.4000.3900.ci_high\endcsname{15.673}
\expandafter\gdef\csname val@ppo.curve.RED.4000.3900.ci_low\endcsname{5.4444}
\expandafter\gdef\csname val@ppo.curve.RED.4000.3900.completed\endcsname{128}
\expandafter\gdef\csname val@ppo.curve.RED.4000.3900.unfinished\endcsname{0}
\expandafter\gdef\csname val@ppo.curve.RED.4000.3900.win_rate\endcsname{9.375}
\expandafter\gdef\csname val@ppo.curve.RED.4000.3900.wins\endcsname{12}
\expandafter\gdef\csname val@ppo.curve.RED.4000.400.ci_high\endcsname{29.798}
\expandafter\gdef\csname val@ppo.curve.RED.4000.400.ci_low\endcsname{15.591}
\expandafter\gdef\csname val@ppo.curve.RED.4000.400.completed\endcsname{128}
\expandafter\gdef\csname val@ppo.curve.RED.4000.400.unfinished\endcsname{0}
\expandafter\gdef\csname val@ppo.curve.RED.4000.400.win_rate\endcsname{21.875}
\expandafter\gdef\csname val@ppo.curve.RED.4000.400.wins\endcsname{28}
\expandafter\gdef\csname val@ppo.curve.RED.4000.4000.ci_high\endcsname{22.023}
\expandafter\gdef\csname val@ppo.curve.RED.4000.4000.ci_low\endcsname{9.7135}
\expandafter\gdef\csname val@ppo.curve.RED.4000.4000.completed\endcsname{128}
\expandafter\gdef\csname val@ppo.curve.RED.4000.4000.unfinished\endcsname{0}
\expandafter\gdef\csname val@ppo.curve.RED.4000.4000.win_rate\endcsname{14.844}
\expandafter\gdef\csname val@ppo.curve.RED.4000.4000.wins\endcsname{19}
\expandafter\gdef\csname val@ppo.curve.RED.4000.500.ci_high\endcsname{23.782}
\expandafter\gdef\csname val@ppo.curve.RED.4000.500.ci_low\endcsname{10.988}
\expandafter\gdef\csname val@ppo.curve.RED.4000.500.completed\endcsname{128}
\expandafter\gdef\csname val@ppo.curve.RED.4000.500.unfinished\endcsname{0}
\expandafter\gdef\csname val@ppo.curve.RED.4000.500.win_rate\endcsname{16.406}
\expandafter\gdef\csname val@ppo.curve.RED.4000.500.wins\endcsname{21}
\expandafter\gdef\csname val@ppo.curve.RED.4000.600.ci_high\endcsname{22.905}
\expandafter\gdef\csname val@ppo.curve.RED.4000.600.ci_low\endcsname{10.348}
\expandafter\gdef\csname val@ppo.curve.RED.4000.600.completed\endcsname{128}
\expandafter\gdef\csname val@ppo.curve.RED.4000.600.unfinished\endcsname{0}
\expandafter\gdef\csname val@ppo.curve.RED.4000.600.win_rate\endcsname{15.625}
\expandafter\gdef\csname val@ppo.curve.RED.4000.600.wins\endcsname{20}
\expandafter\gdef\csname val@ppo.curve.RED.4000.700.ci_high\endcsname{20.242}
\expandafter\gdef\csname val@ppo.curve.RED.4000.700.ci_low\endcsname{8.4602}
\expandafter\gdef\csname val@ppo.curve.RED.4000.700.completed\endcsname{128}
\expandafter\gdef\csname val@ppo.curve.RED.4000.700.unfinished\endcsname{0}
\expandafter\gdef\csname val@ppo.curve.RED.4000.700.win_rate\endcsname{13.281}
\expandafter\gdef\csname val@ppo.curve.RED.4000.700.wins\endcsname{17}
\expandafter\gdef\csname val@ppo.curve.RED.4000.800.ci_high\endcsname{20.242}
\expandafter\gdef\csname val@ppo.curve.RED.4000.800.ci_low\endcsname{8.4602}
\expandafter\gdef\csname val@ppo.curve.RED.4000.800.completed\endcsname{128}
\expandafter\gdef\csname val@ppo.curve.RED.4000.800.unfinished\endcsname{0}
\expandafter\gdef\csname val@ppo.curve.RED.4000.800.win_rate\endcsname{13.281}
\expandafter\gdef\csname val@ppo.curve.RED.4000.800.wins\endcsname{17}
\expandafter\gdef\csname val@ppo.curve.RED.4000.900.ci_high\endcsname{23.782}
\expandafter\gdef\csname val@ppo.curve.RED.4000.900.ci_low\endcsname{10.988}
\expandafter\gdef\csname val@ppo.curve.RED.4000.900.completed\endcsname{128}
\expandafter\gdef\csname val@ppo.curve.RED.4000.900.unfinished\endcsname{0}
\expandafter\gdef\csname val@ppo.curve.RED.4000.900.win_rate\endcsname{16.406}
\expandafter\gdef\csname val@ppo.curve.RED.4000.900.wins\endcsname{21}
\expandafter\gdef\csname val@ppo.curve.RED.4000.mean_win_rate\endcsname{19.97}
\expandafter\gdef\csname val@ppo.curve.RED.500.0.ci_high\endcsname{100}
\expandafter\gdef\csname val@ppo.curve.RED.500.0.ci_low\endcsname{97.086}
\expandafter\gdef\csname val@ppo.curve.RED.500.0.completed\endcsname{128}
\expandafter\gdef\csname val@ppo.curve.RED.500.0.unfinished\endcsname{0}
\expandafter\gdef\csname val@ppo.curve.RED.500.0.win_rate\endcsname{100}
\expandafter\gdef\csname val@ppo.curve.RED.500.0.wins\endcsname{128}
\expandafter\gdef\csname val@ppo.curve.RED.500.100.ci_high\endcsname{19.343}
\expandafter\gdef\csname val@ppo.curve.RED.500.100.ci_low\endcsname{7.8426}
\expandafter\gdef\csname val@ppo.curve.RED.500.100.completed\endcsname{128}
\expandafter\gdef\csname val@ppo.curve.RED.500.100.unfinished\endcsname{0}
\expandafter\gdef\csname val@ppo.curve.RED.500.100.win_rate\endcsname{12.5}
\expandafter\gdef\csname val@ppo.curve.RED.500.100.wins\endcsname{16}
\expandafter\gdef\csname val@ppo.curve.RED.500.1000.ci_high\endcsname{12.823}
\expandafter\gdef\csname val@ppo.curve.RED.500.1000.ci_low\endcsname{3.743}
\expandafter\gdef\csname val@ppo.curve.RED.500.1000.completed\endcsname{128}
\expandafter\gdef\csname val@ppo.curve.RED.500.1000.unfinished\endcsname{0}
\expandafter\gdef\csname val@ppo.curve.RED.500.1000.win_rate\endcsname{7.0312}
\expandafter\gdef\csname val@ppo.curve.RED.500.1000.wins\endcsname{9}
\expandafter\gdef\csname val@ppo.curve.RED.500.1100.ci_high\endcsname{11.849}
\expandafter\gdef\csname val@ppo.curve.RED.500.1100.ci_low\endcsname{3.2007}
\expandafter\gdef\csname val@ppo.curve.RED.500.1100.completed\endcsname{128}
\expandafter\gdef\csname val@ppo.curve.RED.500.1100.unfinished\endcsname{0}
\expandafter\gdef\csname val@ppo.curve.RED.500.1100.win_rate\endcsname{6.25}
\expandafter\gdef\csname val@ppo.curve.RED.500.1100.wins\endcsname{8}
\expandafter\gdef\csname val@ppo.curve.RED.500.1200.ci_high\endcsname{22.905}
\expandafter\gdef\csname val@ppo.curve.RED.500.1200.ci_low\endcsname{10.348}
\expandafter\gdef\csname val@ppo.curve.RED.500.1200.completed\endcsname{128}
\expandafter\gdef\csname val@ppo.curve.RED.500.1200.unfinished\endcsname{0}
\expandafter\gdef\csname val@ppo.curve.RED.500.1200.win_rate\endcsname{15.625}
\expandafter\gdef\csname val@ppo.curve.RED.500.1200.wins\endcsname{20}
\expandafter\gdef\csname val@ppo.curve.RED.500.1300.ci_high\endcsname{14.734}
\expandafter\gdef\csname val@ppo.curve.RED.500.1300.ci_low\endcsname{4.8663}
\expandafter\gdef\csname val@ppo.curve.RED.500.1300.completed\endcsname{128}
\expandafter\gdef\csname val@ppo.curve.RED.500.1300.unfinished\endcsname{0}
\expandafter\gdef\csname val@ppo.curve.RED.500.1300.win_rate\endcsname{8.5938}
\expandafter\gdef\csname val@ppo.curve.RED.500.1300.wins\endcsname{11}
\expandafter\gdef\csname val@ppo.curve.RED.500.1400.ci_high\endcsname{12.823}
\expandafter\gdef\csname val@ppo.curve.RED.500.1400.ci_low\endcsname{3.743}
\expandafter\gdef\csname val@ppo.curve.RED.500.1400.completed\endcsname{128}
\expandafter\gdef\csname val@ppo.curve.RED.500.1400.unfinished\endcsname{0}
\expandafter\gdef\csname val@ppo.curve.RED.500.1400.win_rate\endcsname{7.0312}
\expandafter\gdef\csname val@ppo.curve.RED.500.1400.wins\endcsname{9}
\expandafter\gdef\csname val@ppo.curve.RED.500.1500.ci_high\endcsname{15.673}
\expandafter\gdef\csname val@ppo.curve.RED.500.1500.ci_low\endcsname{5.4444}
\expandafter\gdef\csname val@ppo.curve.RED.500.1500.completed\endcsname{128}
\expandafter\gdef\csname val@ppo.curve.RED.500.1500.unfinished\endcsname{0}
\expandafter\gdef\csname val@ppo.curve.RED.500.1500.win_rate\endcsname{9.375}
\expandafter\gdef\csname val@ppo.curve.RED.500.1500.wins\endcsname{12}
\expandafter\gdef\csname val@ppo.curve.RED.500.1600.ci_high\endcsname{14.734}
\expandafter\gdef\csname val@ppo.curve.RED.500.1600.ci_low\endcsname{4.8663}
\expandafter\gdef\csname val@ppo.curve.RED.500.1600.completed\endcsname{128}
\expandafter\gdef\csname val@ppo.curve.RED.500.1600.unfinished\endcsname{0}
\expandafter\gdef\csname val@ppo.curve.RED.500.1600.win_rate\endcsname{8.5938}
\expandafter\gdef\csname val@ppo.curve.RED.500.1600.wins\endcsname{11}
\expandafter\gdef\csname val@ppo.curve.RED.500.1700.ci_high\endcsname{14.734}
\expandafter\gdef\csname val@ppo.curve.RED.500.1700.ci_low\endcsname{4.8663}
\expandafter\gdef\csname val@ppo.curve.RED.500.1700.completed\endcsname{128}
\expandafter\gdef\csname val@ppo.curve.RED.500.1700.unfinished\endcsname{0}
\expandafter\gdef\csname val@ppo.curve.RED.500.1700.win_rate\endcsname{8.5938}
\expandafter\gdef\csname val@ppo.curve.RED.500.1700.wins\endcsname{11}
\expandafter\gdef\csname val@ppo.curve.RED.500.1800.ci_high\endcsname{15.673}
\expandafter\gdef\csname val@ppo.curve.RED.500.1800.ci_low\endcsname{5.4444}
\expandafter\gdef\csname val@ppo.curve.RED.500.1800.completed\endcsname{128}
\expandafter\gdef\csname val@ppo.curve.RED.500.1800.unfinished\endcsname{0}
\expandafter\gdef\csname val@ppo.curve.RED.500.1800.win_rate\endcsname{9.375}
\expandafter\gdef\csname val@ppo.curve.RED.500.1800.wins\endcsname{12}
\expandafter\gdef\csname val@ppo.curve.RED.500.1900.ci_high\endcsname{13.785}
\expandafter\gdef\csname val@ppo.curve.RED.500.1900.ci_low\endcsname{4.2987}
\expandafter\gdef\csname val@ppo.curve.RED.500.1900.completed\endcsname{128}
\expandafter\gdef\csname val@ppo.curve.RED.500.1900.unfinished\endcsname{0}
\expandafter\gdef\csname val@ppo.curve.RED.500.1900.win_rate\endcsname{7.8125}
\expandafter\gdef\csname val@ppo.curve.RED.500.1900.wins\endcsname{10}
\expandafter\gdef\csname val@ppo.curve.RED.500.200.ci_high\endcsname{22.023}
\expandafter\gdef\csname val@ppo.curve.RED.500.200.ci_low\endcsname{9.7135}
\expandafter\gdef\csname val@ppo.curve.RED.500.200.completed\endcsname{128}
\expandafter\gdef\csname val@ppo.curve.RED.500.200.unfinished\endcsname{0}
\expandafter\gdef\csname val@ppo.curve.RED.500.200.win_rate\endcsname{14.844}
\expandafter\gdef\csname val@ppo.curve.RED.500.200.wins\endcsname{19}
\expandafter\gdef\csname val@ppo.curve.RED.500.2000.ci_high\endcsname{20.242}
\expandafter\gdef\csname val@ppo.curve.RED.500.2000.ci_low\endcsname{8.4602}
\expandafter\gdef\csname val@ppo.curve.RED.500.2000.completed\endcsname{128}
\expandafter\gdef\csname val@ppo.curve.RED.500.2000.unfinished\endcsname{0}
\expandafter\gdef\csname val@ppo.curve.RED.500.2000.win_rate\endcsname{13.281}
\expandafter\gdef\csname val@ppo.curve.RED.500.2000.wins\endcsname{17}
\expandafter\gdef\csname val@ppo.curve.RED.500.2100.ci_high\endcsname{14.734}
\expandafter\gdef\csname val@ppo.curve.RED.500.2100.ci_low\endcsname{4.8663}
\expandafter\gdef\csname val@ppo.curve.RED.500.2100.completed\endcsname{128}
\expandafter\gdef\csname val@ppo.curve.RED.500.2100.unfinished\endcsname{0}
\expandafter\gdef\csname val@ppo.curve.RED.500.2100.win_rate\endcsname{8.5938}
\expandafter\gdef\csname val@ppo.curve.RED.500.2100.wins\endcsname{11}
\expandafter\gdef\csname val@ppo.curve.RED.500.2200.ci_high\endcsname{13.785}
\expandafter\gdef\csname val@ppo.curve.RED.500.2200.ci_low\endcsname{4.2987}
\expandafter\gdef\csname val@ppo.curve.RED.500.2200.completed\endcsname{128}
\expandafter\gdef\csname val@ppo.curve.RED.500.2200.unfinished\endcsname{0}
\expandafter\gdef\csname val@ppo.curve.RED.500.2200.win_rate\endcsname{7.8125}
\expandafter\gdef\csname val@ppo.curve.RED.500.2200.wins\endcsname{10}
\expandafter\gdef\csname val@ppo.curve.RED.500.2300.ci_high\endcsname{13.785}
\expandafter\gdef\csname val@ppo.curve.RED.500.2300.ci_low\endcsname{4.2987}
\expandafter\gdef\csname val@ppo.curve.RED.500.2300.completed\endcsname{128}
\expandafter\gdef\csname val@ppo.curve.RED.500.2300.unfinished\endcsname{0}
\expandafter\gdef\csname val@ppo.curve.RED.500.2300.win_rate\endcsname{7.8125}
\expandafter\gdef\csname val@ppo.curve.RED.500.2300.wins\endcsname{10}
\expandafter\gdef\csname val@ppo.curve.RED.500.2400.ci_high\endcsname{13.785}
\expandafter\gdef\csname val@ppo.curve.RED.500.2400.ci_low\endcsname{4.2987}
\expandafter\gdef\csname val@ppo.curve.RED.500.2400.completed\endcsname{128}
\expandafter\gdef\csname val@ppo.curve.RED.500.2400.unfinished\endcsname{0}
\expandafter\gdef\csname val@ppo.curve.RED.500.2400.win_rate\endcsname{7.8125}
\expandafter\gdef\csname val@ppo.curve.RED.500.2400.wins\endcsname{10}
\expandafter\gdef\csname val@ppo.curve.RED.500.2500.ci_high\endcsname{17.523}
\expandafter\gdef\csname val@ppo.curve.RED.500.2500.ci_low\endcsname{6.6279}
\expandafter\gdef\csname val@ppo.curve.RED.500.2500.completed\endcsname{128}
\expandafter\gdef\csname val@ppo.curve.RED.500.2500.unfinished\endcsname{0}
\expandafter\gdef\csname val@ppo.curve.RED.500.2500.win_rate\endcsname{10.938}
\expandafter\gdef\csname val@ppo.curve.RED.500.2500.wins\endcsname{14}
\expandafter\gdef\csname val@ppo.curve.RED.500.2600.ci_high\endcsname{12.823}
\expandafter\gdef\csname val@ppo.curve.RED.500.2600.ci_low\endcsname{3.743}
\expandafter\gdef\csname val@ppo.curve.RED.500.2600.completed\endcsname{128}
\expandafter\gdef\csname val@ppo.curve.RED.500.2600.unfinished\endcsname{0}
\expandafter\gdef\csname val@ppo.curve.RED.500.2600.win_rate\endcsname{7.0312}
\expandafter\gdef\csname val@ppo.curve.RED.500.2600.wins\endcsname{9}
\expandafter\gdef\csname val@ppo.curve.RED.500.2700.ci_high\endcsname{17.523}
\expandafter\gdef\csname val@ppo.curve.RED.500.2700.ci_low\endcsname{6.6279}
\expandafter\gdef\csname val@ppo.curve.RED.500.2700.completed\endcsname{128}
\expandafter\gdef\csname val@ppo.curve.RED.500.2700.unfinished\endcsname{0}
\expandafter\gdef\csname val@ppo.curve.RED.500.2700.win_rate\endcsname{10.938}
\expandafter\gdef\csname val@ppo.curve.RED.500.2700.wins\endcsname{14}
\expandafter\gdef\csname val@ppo.curve.RED.500.2800.ci_high\endcsname{17.523}
\expandafter\gdef\csname val@ppo.curve.RED.500.2800.ci_low\endcsname{6.6279}
\expandafter\gdef\csname val@ppo.curve.RED.500.2800.completed\endcsname{128}
\expandafter\gdef\csname val@ppo.curve.RED.500.2800.unfinished\endcsname{0}
\expandafter\gdef\csname val@ppo.curve.RED.500.2800.win_rate\endcsname{10.938}
\expandafter\gdef\csname val@ppo.curve.RED.500.2800.wins\endcsname{14}
\expandafter\gdef\csname val@ppo.curve.RED.500.2900.ci_high\endcsname{14.734}
\expandafter\gdef\csname val@ppo.curve.RED.500.2900.ci_low\endcsname{4.8663}
\expandafter\gdef\csname val@ppo.curve.RED.500.2900.completed\endcsname{128}
\expandafter\gdef\csname val@ppo.curve.RED.500.2900.unfinished\endcsname{0}
\expandafter\gdef\csname val@ppo.curve.RED.500.2900.win_rate\endcsname{8.5938}
\expandafter\gdef\csname val@ppo.curve.RED.500.2900.wins\endcsname{11}
\expandafter\gdef\csname val@ppo.curve.RED.500.300.ci_high\endcsname{19.343}
\expandafter\gdef\csname val@ppo.curve.RED.500.300.ci_low\endcsname{7.8426}
\expandafter\gdef\csname val@ppo.curve.RED.500.300.completed\endcsname{128}
\expandafter\gdef\csname val@ppo.curve.RED.500.300.unfinished\endcsname{0}
\expandafter\gdef\csname val@ppo.curve.RED.500.300.win_rate\endcsname{12.5}
\expandafter\gdef\csname val@ppo.curve.RED.500.300.wins\endcsname{16}
\expandafter\gdef\csname val@ppo.curve.RED.500.3000.ci_high\endcsname{17.523}
\expandafter\gdef\csname val@ppo.curve.RED.500.3000.ci_low\endcsname{6.6279}
\expandafter\gdef\csname val@ppo.curve.RED.500.3000.completed\endcsname{128}
\expandafter\gdef\csname val@ppo.curve.RED.500.3000.unfinished\endcsname{0}
\expandafter\gdef\csname val@ppo.curve.RED.500.3000.win_rate\endcsname{10.938}
\expandafter\gdef\csname val@ppo.curve.RED.500.3000.wins\endcsname{14}
\expandafter\gdef\csname val@ppo.curve.RED.500.3100.ci_high\endcsname{13.785}
\expandafter\gdef\csname val@ppo.curve.RED.500.3100.ci_low\endcsname{4.2987}
\expandafter\gdef\csname val@ppo.curve.RED.500.3100.completed\endcsname{128}
\expandafter\gdef\csname val@ppo.curve.RED.500.3100.unfinished\endcsname{0}
\expandafter\gdef\csname val@ppo.curve.RED.500.3100.win_rate\endcsname{7.8125}
\expandafter\gdef\csname val@ppo.curve.RED.500.3100.wins\endcsname{10}
\expandafter\gdef\csname val@ppo.curve.RED.500.3200.ci_high\endcsname{13.785}
\expandafter\gdef\csname val@ppo.curve.RED.500.3200.ci_low\endcsname{4.2987}
\expandafter\gdef\csname val@ppo.curve.RED.500.3200.completed\endcsname{128}
\expandafter\gdef\csname val@ppo.curve.RED.500.3200.unfinished\endcsname{0}
\expandafter\gdef\csname val@ppo.curve.RED.500.3200.win_rate\endcsname{7.8125}
\expandafter\gdef\csname val@ppo.curve.RED.500.3200.wins\endcsname{10}
\expandafter\gdef\csname val@ppo.curve.RED.500.3300.ci_high\endcsname{16.602}
\expandafter\gdef\csname val@ppo.curve.RED.500.3300.ci_low\endcsname{6.0319}
\expandafter\gdef\csname val@ppo.curve.RED.500.3300.completed\endcsname{128}
\expandafter\gdef\csname val@ppo.curve.RED.500.3300.unfinished\endcsname{0}
\expandafter\gdef\csname val@ppo.curve.RED.500.3300.win_rate\endcsname{10.156}
\expandafter\gdef\csname val@ppo.curve.RED.500.3300.wins\endcsname{13}
\expandafter\gdef\csname val@ppo.curve.RED.500.3400.ci_high\endcsname{13.785}
\expandafter\gdef\csname val@ppo.curve.RED.500.3400.ci_low\endcsname{4.2987}
\expandafter\gdef\csname val@ppo.curve.RED.500.3400.completed\endcsname{128}
\expandafter\gdef\csname val@ppo.curve.RED.500.3400.unfinished\endcsname{0}
\expandafter\gdef\csname val@ppo.curve.RED.500.3400.win_rate\endcsname{7.8125}
\expandafter\gdef\csname val@ppo.curve.RED.500.3400.wins\endcsname{10}
\expandafter\gdef\csname val@ppo.curve.RED.500.3500.ci_high\endcsname{11.849}
\expandafter\gdef\csname val@ppo.curve.RED.500.3500.ci_low\endcsname{3.2007}
\expandafter\gdef\csname val@ppo.curve.RED.500.3500.completed\endcsname{128}
\expandafter\gdef\csname val@ppo.curve.RED.500.3500.unfinished\endcsname{0}
\expandafter\gdef\csname val@ppo.curve.RED.500.3500.win_rate\endcsname{6.25}
\expandafter\gdef\csname val@ppo.curve.RED.500.3500.wins\endcsname{8}
\expandafter\gdef\csname val@ppo.curve.RED.500.3600.ci_high\endcsname{15.673}
\expandafter\gdef\csname val@ppo.curve.RED.500.3600.ci_low\endcsname{5.4444}
\expandafter\gdef\csname val@ppo.curve.RED.500.3600.completed\endcsname{128}
\expandafter\gdef\csname val@ppo.curve.RED.500.3600.unfinished\endcsname{0}
\expandafter\gdef\csname val@ppo.curve.RED.500.3600.win_rate\endcsname{9.375}
\expandafter\gdef\csname val@ppo.curve.RED.500.3600.wins\endcsname{12}
\expandafter\gdef\csname val@ppo.curve.RED.500.3700.ci_high\endcsname{15.673}
\expandafter\gdef\csname val@ppo.curve.RED.500.3700.ci_low\endcsname{5.4444}
\expandafter\gdef\csname val@ppo.curve.RED.500.3700.completed\endcsname{128}
\expandafter\gdef\csname val@ppo.curve.RED.500.3700.unfinished\endcsname{0}
\expandafter\gdef\csname val@ppo.curve.RED.500.3700.win_rate\endcsname{9.375}
\expandafter\gdef\csname val@ppo.curve.RED.500.3700.wins\endcsname{12}
\expandafter\gdef\csname val@ppo.curve.RED.500.3800.ci_high\endcsname{11.849}
\expandafter\gdef\csname val@ppo.curve.RED.500.3800.ci_low\endcsname{3.2007}
\expandafter\gdef\csname val@ppo.curve.RED.500.3800.completed\endcsname{128}
\expandafter\gdef\csname val@ppo.curve.RED.500.3800.unfinished\endcsname{0}
\expandafter\gdef\csname val@ppo.curve.RED.500.3800.win_rate\endcsname{6.25}
\expandafter\gdef\csname val@ppo.curve.RED.500.3800.wins\endcsname{8}
\expandafter\gdef\csname val@ppo.curve.RED.500.3900.ci_high\endcsname{16.602}
\expandafter\gdef\csname val@ppo.curve.RED.500.3900.ci_low\endcsname{6.0319}
\expandafter\gdef\csname val@ppo.curve.RED.500.3900.completed\endcsname{128}
\expandafter\gdef\csname val@ppo.curve.RED.500.3900.unfinished\endcsname{0}
\expandafter\gdef\csname val@ppo.curve.RED.500.3900.win_rate\endcsname{10.156}
\expandafter\gdef\csname val@ppo.curve.RED.500.3900.wins\endcsname{13}
\expandafter\gdef\csname val@ppo.curve.RED.500.400.ci_high\endcsname{18.437}
\expandafter\gdef\csname val@ppo.curve.RED.500.400.ci_low\endcsname{7.2317}
\expandafter\gdef\csname val@ppo.curve.RED.500.400.completed\endcsname{128}
\expandafter\gdef\csname val@ppo.curve.RED.500.400.unfinished\endcsname{0}
\expandafter\gdef\csname val@ppo.curve.RED.500.400.win_rate\endcsname{11.719}
\expandafter\gdef\csname val@ppo.curve.RED.500.400.wins\endcsname{15}
\expandafter\gdef\csname val@ppo.curve.RED.500.4000.ci_high\endcsname{10.858}
\expandafter\gdef\csname val@ppo.curve.RED.500.4000.ci_low\endcsname{2.674}
\expandafter\gdef\csname val@ppo.curve.RED.500.4000.completed\endcsname{128}
\expandafter\gdef\csname val@ppo.curve.RED.500.4000.unfinished\endcsname{0}
\expandafter\gdef\csname val@ppo.curve.RED.500.4000.win_rate\endcsname{5.4688}
\expandafter\gdef\csname val@ppo.curve.RED.500.4000.wins\endcsname{7}
\expandafter\gdef\csname val@ppo.curve.RED.500.500.ci_high\endcsname{15.673}
\expandafter\gdef\csname val@ppo.curve.RED.500.500.ci_low\endcsname{5.4444}
\expandafter\gdef\csname val@ppo.curve.RED.500.500.completed\endcsname{128}
\expandafter\gdef\csname val@ppo.curve.RED.500.500.unfinished\endcsname{0}
\expandafter\gdef\csname val@ppo.curve.RED.500.500.win_rate\endcsname{9.375}
\expandafter\gdef\csname val@ppo.curve.RED.500.500.wins\endcsname{12}
\expandafter\gdef\csname val@ppo.curve.RED.500.600.ci_high\endcsname{16.602}
\expandafter\gdef\csname val@ppo.curve.RED.500.600.ci_low\endcsname{6.0319}
\expandafter\gdef\csname val@ppo.curve.RED.500.600.completed\endcsname{128}
\expandafter\gdef\csname val@ppo.curve.RED.500.600.unfinished\endcsname{0}
\expandafter\gdef\csname val@ppo.curve.RED.500.600.win_rate\endcsname{10.156}
\expandafter\gdef\csname val@ppo.curve.RED.500.600.wins\endcsname{13}
\expandafter\gdef\csname val@ppo.curve.RED.500.700.ci_high\endcsname{16.602}
\expandafter\gdef\csname val@ppo.curve.RED.500.700.ci_low\endcsname{6.0319}
\expandafter\gdef\csname val@ppo.curve.RED.500.700.completed\endcsname{128}
\expandafter\gdef\csname val@ppo.curve.RED.500.700.unfinished\endcsname{0}
\expandafter\gdef\csname val@ppo.curve.RED.500.700.win_rate\endcsname{10.156}
\expandafter\gdef\csname val@ppo.curve.RED.500.700.wins\endcsname{13}
\expandafter\gdef\csname val@ppo.curve.RED.500.800.ci_high\endcsname{14.734}
\expandafter\gdef\csname val@ppo.curve.RED.500.800.ci_low\endcsname{4.8663}
\expandafter\gdef\csname val@ppo.curve.RED.500.800.completed\endcsname{128}
\expandafter\gdef\csname val@ppo.curve.RED.500.800.unfinished\endcsname{0}
\expandafter\gdef\csname val@ppo.curve.RED.500.800.win_rate\endcsname{8.5938}
\expandafter\gdef\csname val@ppo.curve.RED.500.800.wins\endcsname{11}
\expandafter\gdef\csname val@ppo.curve.RED.500.900.ci_high\endcsname{12.823}
\expandafter\gdef\csname val@ppo.curve.RED.500.900.ci_low\endcsname{3.743}
\expandafter\gdef\csname val@ppo.curve.RED.500.900.completed\endcsname{128}
\expandafter\gdef\csname val@ppo.curve.RED.500.900.unfinished\endcsname{0}
\expandafter\gdef\csname val@ppo.curve.RED.500.900.win_rate\endcsname{7.0312}
\expandafter\gdef\csname val@ppo.curve.RED.500.900.wins\endcsname{9}
\expandafter\gdef\csname val@ppo.curve.RED.500.mean_win_rate\endcsname{11.471}
\expandafter\gdef\csname val@ppo.curve.batch_size\endcsname{64}
\expandafter\gdef\csname val@ppo.curve.chunk_steps\endcsname{16}
\expandafter\gdef\csname val@ppo.curve.frozen_epochs.0\endcsname{100}
\expandafter\gdef\csname val@ppo.curve.frozen_epochs.1\endcsname{500}
\expandafter\gdef\csname val@ppo.curve.frozen_epochs.2\endcsname{1000}
\expandafter\gdef\csname val@ppo.curve.frozen_epochs.3\endcsname{2000}
\expandafter\gdef\csname val@ppo.curve.frozen_epochs.4\endcsname{4000}
\expandafter\gdef\csname val@ppo.curve.games\endcsname{128}
\expandafter\gdef\csname val@ppo.curve.max_steps\endcsname{1440}
\expandafter\gdef\csname val@ppo.curve.opponent_interval\endcsname{100}
\expandafter\gdef\csname val@ppo.curve.opt_action.adam_eps\endcsname{\ensuremath{1 \times 10^{-5}}}
\expandafter\gdef\csname val@ppo.curve.opt_action.learning_rate.BLUE\endcsname{\ensuremath{4.21 \times 10^{-5}}}
\expandafter\gdef\csname val@ppo.curve.opt_action.learning_rate.RED\endcsname{\ensuremath{1.3647 \times 10^{-5}}}
\expandafter\gdef\csname val@ppo.curve.opt_action.max_grad_norm\endcsname{0.5}
\expandafter\gdef\csname val@ppo.curve.opt_action.weight_decay\endcsname{\ensuremath{1 \times 10^{-4}}}
\expandafter\gdef\csname val@ppo.curve.opt_deploy.adam_eps\endcsname{\ensuremath{1 \times 10^{-5}}}
\expandafter\gdef\csname val@ppo.curve.opt_deploy.learning_rate\endcsname{\ensuremath{3 \times 10^{-4}}}
\expandafter\gdef\csname val@ppo.curve.opt_deploy.max_grad_norm\endcsname{0.5}
\expandafter\gdef\csname val@ppo.curve.params_action.action_encoding_dim\endcsname{128}
\expandafter\gdef\csname val@ppo.curve.params_action.board_dim\endcsname{256}
\expandafter\gdef\csname val@ppo.curve.params_action.cnn_channels.0\endcsname{32}
\expandafter\gdef\csname val@ppo.curve.params_action.cnn_channels.1\endcsname{64}
\expandafter\gdef\csname val@ppo.curve.params_action.cnn_channels.2\endcsname{64}
\expandafter\gdef\csname val@ppo.curve.params_action.cnn_kernel_size.0\endcsname{3}
\expandafter\gdef\csname val@ppo.curve.params_action.cnn_kernel_size.1\endcsname{3}
\expandafter\gdef\csname val@ppo.curve.params_action.cnn_layer_strides.0\endcsname{1}
\expandafter\gdef\csname val@ppo.curve.params_action.cnn_layer_strides.1\endcsname{2}
\expandafter\gdef\csname val@ppo.curve.params_action.cnn_layer_strides.2\endcsname{2}
\expandafter\gdef\csname val@ppo.curve.params_action.cnn_padding\endcsname{SAME}
\expandafter\gdef\csname val@ppo.curve.params_action.cnn_strides.0\endcsname{1}
\expandafter\gdef\csname val@ppo.curve.params_action.cnn_strides.1\endcsname{1}
\expandafter\gdef\csname val@ppo.curve.params_action.dtype\endcsname{float32}
\expandafter\gdef\csname val@ppo.curve.params_action.embedding_dim\endcsname{32}
\expandafter\gdef\csname val@ppo.curve.params_action.fusion_dims.0\endcsname{256}
\expandafter\gdef\csname val@ppo.curve.params_action.head_hidden_dim\endcsname{128}
\expandafter\gdef\csname val@ppo.curve.params_action.history_dim\endcsname{256}
\expandafter\gdef\csname val@ppo.curve.params_action.numeric_dims.0\endcsname{128}
\expandafter\gdef\csname val@ppo.curve.params_action.value_hidden_dim\endcsname{128}
\expandafter\gdef\csname val@ppo.curve.params_deploy.embedding_dim\endcsname{16}
\expandafter\gdef\csname val@ppo.curve.params_deploy.head_hidden_dim\endcsname{128}
\expandafter\gdef\csname val@ppo.curve.params_deploy.hidden_dims.0\endcsname{128}
\expandafter\gdef\csname val@ppo.curve.params_deploy.hidden_dims.1\endcsname{128}
\expandafter\gdef\csname val@ppo.curve.params_deploy.value_hidden_dim\endcsname{128}
\expandafter\gdef\csname val@ppo.curve.ppo.clip_epsilon\endcsname{0.2}
\expandafter\gdef\csname val@ppo.curve.ppo.data_kl_coefficient\endcsname{0}
\expandafter\gdef\csname val@ppo.curve.ppo.deployment_epochs\endcsname{4}
\expandafter\gdef\csname val@ppo.curve.ppo.deployment_minibatch_games\endcsname{32}
\expandafter\gdef\csname val@ppo.curve.ppo.entropy_coefficient.BLUE\endcsname{0.023786}
\expandafter\gdef\csname val@ppo.curve.ppo.entropy_coefficient.RED\endcsname{0.015309}
\expandafter\gdef\csname val@ppo.curve.ppo.gae_lambda\endcsname{0.95}
\expandafter\gdef\csname val@ppo.curve.ppo.gamma\endcsname{0.99}
\expandafter\gdef\csname val@ppo.curve.ppo.magnet_coefficient\endcsname{0}
\expandafter\gdef\csname val@ppo.curve.ppo.magnet_deploy_coefficient\endcsname{0}
\expandafter\gdef\csname val@ppo.curve.ppo.magnet_exponent\endcsname{0.3}
\expandafter\gdef\csname val@ppo.curve.ppo.minibatch_sequences\endcsname{64}
\expandafter\gdef\csname val@ppo.curve.ppo.normalize_advantages\endcsname{true}
\expandafter\gdef\csname val@ppo.curve.ppo.sequence_length\endcsname{16}
\expandafter\gdef\csname val@ppo.curve.ppo.target_kl\endcsname{0.03}
\expandafter\gdef\csname val@ppo.curve.ppo.value_clip_epsilon\endcsname{0.2}
\expandafter\gdef\csname val@ppo.curve.ppo.value_coefficient\endcsname{0.5}
\expandafter\gdef\csname val@ppo.curve.run.BLUE_full_info\endcsname{false}
\expandafter\gdef\csname val@ppo.curve.run.BLUE_method\endcsname{ppo\_baseline}
\expandafter\gdef\csname val@ppo.curve.run.RED_full_info\endcsname{false}
\expandafter\gdef\csname val@ppo.curve.run.RED_method\endcsname{ppo\_baseline}
\expandafter\gdef\csname val@ppo.curve.run.ataraxos_action_keep_fraction\endcsname{0.25}
\expandafter\gdef\csname val@ppo.curve.run.ataraxos_advantage_threshold\endcsname{0.01}
\expandafter\gdef\csname val@ppo.curve.run.batch_size\endcsname{256}
\expandafter\gdef\csname val@ppo.curve.run.epochs\endcsname{4000}
\expandafter\gdef\csname val@ppo.curve.run.evaluation.batch_size\endcsname{64}
\expandafter\gdef\csname val@ppo.curve.run.evaluation.chunk_steps\endcsname{16}
\expandafter\gdef\csname val@ppo.curve.run.evaluation.games\endcsname{64}
\expandafter\gdef\csname val@ppo.curve.run.evaluation.max_steps\endcsname{1440}
\expandafter\gdef\csname val@ppo.curve.run.evaluation.seed\endcsname{123}
\expandafter\gdef\csname val@ppo.curve.run.evaluation.top_p\endcsname{0.95}
\expandafter\gdef\csname val@ppo.curve.run.optimization_step_length\endcsname{128}
\expandafter\gdef\csname val@ppo.curve.run.reuse\endcsname{4}
\expandafter\gdef\csname val@ppo.curve.run.rollout_steps\endcsname{512}
\expandafter\gdef\csname val@ppo.curve.run.seed\endcsname{0}
\expandafter\gdef\csname val@ppo.curve.run.weight_averaging.decay\endcsname{0.9}
\expandafter\gdef\csname val@ppo.curve.run.weight_averaging.evaluate\endcsname{true}
\expandafter\gdef\csname val@ppo.curve.seed\endcsname{123}
\expandafter\gdef\csname val@ppo.curve.top_p\endcsname{0.95}
\expandafter\gdef\csname val@ppo.curve.weights\endcsname{average}

% Generated file: do not edit; it is overwritten by the next run.
% Learning curve of /home/felix-rydell/Desktop/Code and Programs/GIT/Ubåtsjakt/projekt-merlin/runs/ataraxos/y26_w48/06_Sunday/001
% curve.<TEAM>.<frozen epoch>.<opponent epoch>.win_rate: the frozen team's win rate in % over finished
% games (ci_low/ci_high: 95% Wilson interval); curve.<TEAM>.<frozen epoch>.mean_win_rate: over all opponents.
% Use: \input{this file} and
%   \newcommand{\val}[1]{\ifcsname val@ata.#1\endcsname\csname val@ata.#1\endcsname
%     \else\textbf{??\detokenize{#1}}\fi}

\expandafter\gdef\csname val@ata.curve.BLUE.100.0.ci_high\endcsname{98.778}
\expandafter\gdef\csname val@ata.curve.BLUE.100.0.ci_low\endcsname{92.24}
\expandafter\gdef\csname val@ata.curve.BLUE.100.0.completed\endcsname{128}
\expandafter\gdef\csname val@ata.curve.BLUE.100.0.unfinished\endcsname{0}
\expandafter\gdef\csname val@ata.curve.BLUE.100.0.win_rate\endcsname{96.875}
\expandafter\gdef\csname val@ata.curve.BLUE.100.0.wins\endcsname{124}
\expandafter\gdef\csname val@ata.curve.BLUE.100.100.ci_high\endcsname{95.701}
\expandafter\gdef\csname val@ata.curve.BLUE.100.100.ci_low\endcsname{86.215}
\expandafter\gdef\csname val@ata.curve.BLUE.100.100.completed\endcsname{128}
\expandafter\gdef\csname val@ata.curve.BLUE.100.100.unfinished\endcsname{0}
\expandafter\gdef\csname val@ata.curve.BLUE.100.100.win_rate\endcsname{92.188}
\expandafter\gdef\csname val@ata.curve.BLUE.100.100.wins\endcsname{118}
\expandafter\gdef\csname val@ata.curve.BLUE.100.1000.ci_high\endcsname{65.279}
\expandafter\gdef\csname val@ata.curve.BLUE.100.1000.ci_low\endcsname{48.374}
\expandafter\gdef\csname val@ata.curve.BLUE.100.1000.completed\endcsname{128}
\expandafter\gdef\csname val@ata.curve.BLUE.100.1000.unfinished\endcsname{0}
\expandafter\gdef\csname val@ata.curve.BLUE.100.1000.win_rate\endcsname{57.031}
\expandafter\gdef\csname val@ata.curve.BLUE.100.1000.wins\endcsname{73}
\expandafter\gdef\csname val@ata.curve.BLUE.100.1100.ci_high\endcsname{79.633}
\expandafter\gdef\csname val@ata.curve.BLUE.100.1100.ci_low\endcsname{64.359}
\expandafter\gdef\csname val@ata.curve.BLUE.100.1100.completed\endcsname{128}
\expandafter\gdef\csname val@ata.curve.BLUE.100.1100.unfinished\endcsname{0}
\expandafter\gdef\csname val@ata.curve.BLUE.100.1100.win_rate\endcsname{72.656}
\expandafter\gdef\csname val@ata.curve.BLUE.100.1100.wins\endcsname{93}
\expandafter\gdef\csname val@ata.curve.BLUE.100.1200.ci_high\endcsname{76.839}
\expandafter\gdef\csname val@ata.curve.BLUE.100.1200.ci_low\endcsname{61.085}
\expandafter\gdef\csname val@ata.curve.BLUE.100.1200.completed\endcsname{128}
\expandafter\gdef\csname val@ata.curve.BLUE.100.1200.unfinished\endcsname{0}
\expandafter\gdef\csname val@ata.curve.BLUE.100.1200.win_rate\endcsname{69.531}
\expandafter\gdef\csname val@ata.curve.BLUE.100.1200.wins\endcsname{89}
\expandafter\gdef\csname val@ata.curve.BLUE.100.1300.ci_high\endcsname{75.427}
\expandafter\gdef\csname val@ata.curve.BLUE.100.1300.ci_low\endcsname{59.463}
\expandafter\gdef\csname val@ata.curve.BLUE.100.1300.completed\endcsname{128}
\expandafter\gdef\csname val@ata.curve.BLUE.100.1300.unfinished\endcsname{0}
\expandafter\gdef\csname val@ata.curve.BLUE.100.1300.win_rate\endcsname{67.969}
\expandafter\gdef\csname val@ata.curve.BLUE.100.1300.wins\endcsname{87}
\expandafter\gdef\csname val@ata.curve.BLUE.100.1400.ci_high\endcsname{70.408}
\expandafter\gdef\csname val@ata.curve.BLUE.100.1400.ci_low\endcsname{53.864}
\expandafter\gdef\csname val@ata.curve.BLUE.100.1400.completed\endcsname{128}
\expandafter\gdef\csname val@ata.curve.BLUE.100.1400.unfinished\endcsname{0}
\expandafter\gdef\csname val@ata.curve.BLUE.100.1400.win_rate\endcsname{62.5}
\expandafter\gdef\csname val@ata.curve.BLUE.100.1400.wins\endcsname{80}
\expandafter\gdef\csname val@ata.curve.BLUE.100.1500.ci_high\endcsname{83.061}
\expandafter\gdef\csname val@ata.curve.BLUE.100.1500.ci_low\endcsname{68.516}
\expandafter\gdef\csname val@ata.curve.BLUE.100.1500.completed\endcsname{128}
\expandafter\gdef\csname val@ata.curve.BLUE.100.1500.unfinished\endcsname{0}
\expandafter\gdef\csname val@ata.curve.BLUE.100.1500.win_rate\endcsname{76.562}
\expandafter\gdef\csname val@ata.curve.BLUE.100.1500.wins\endcsname{98}
\expandafter\gdef\csname val@ata.curve.BLUE.100.1600.ci_high\endcsname{95.134}
\expandafter\gdef\csname val@ata.curve.BLUE.100.1600.ci_low\endcsname{85.266}
\expandafter\gdef\csname val@ata.curve.BLUE.100.1600.completed\endcsname{128}
\expandafter\gdef\csname val@ata.curve.BLUE.100.1600.unfinished\endcsname{0}
\expandafter\gdef\csname val@ata.curve.BLUE.100.1600.win_rate\endcsname{91.406}
\expandafter\gdef\csname val@ata.curve.BLUE.100.1600.wins\endcsname{117}
\expandafter\gdef\csname val@ata.curve.BLUE.100.1700.ci_high\endcsname{100}
\expandafter\gdef\csname val@ata.curve.BLUE.100.1700.ci_low\endcsname{97.086}
\expandafter\gdef\csname val@ata.curve.BLUE.100.1700.completed\endcsname{128}
\expandafter\gdef\csname val@ata.curve.BLUE.100.1700.unfinished\endcsname{0}
\expandafter\gdef\csname val@ata.curve.BLUE.100.1700.win_rate\endcsname{100}
\expandafter\gdef\csname val@ata.curve.BLUE.100.1700.wins\endcsname{128}
\expandafter\gdef\csname val@ata.curve.BLUE.100.1800.ci_high\endcsname{85.079}
\expandafter\gdef\csname val@ata.curve.BLUE.100.1800.ci_low\endcsname{71.049}
\expandafter\gdef\csname val@ata.curve.BLUE.100.1800.completed\endcsname{128}
\expandafter\gdef\csname val@ata.curve.BLUE.100.1800.unfinished\endcsname{0}
\expandafter\gdef\csname val@ata.curve.BLUE.100.1800.win_rate\endcsname{78.906}
\expandafter\gdef\csname val@ata.curve.BLUE.100.1800.wins\endcsname{101}
\expandafter\gdef\csname val@ata.curve.BLUE.100.1900.ci_high\endcsname{78.242}
\expandafter\gdef\csname val@ata.curve.BLUE.100.1900.ci_low\endcsname{62.717}
\expandafter\gdef\csname val@ata.curve.BLUE.100.1900.completed\endcsname{128}
\expandafter\gdef\csname val@ata.curve.BLUE.100.1900.unfinished\endcsname{0}
\expandafter\gdef\csname val@ata.curve.BLUE.100.1900.win_rate\endcsname{71.094}
\expandafter\gdef\csname val@ata.curve.BLUE.100.1900.wins\endcsname{91}
\expandafter\gdef\csname val@ata.curve.BLUE.100.200.ci_high\endcsname{82.381}
\expandafter\gdef\csname val@ata.curve.BLUE.100.200.ci_low\endcsname{67.679}
\expandafter\gdef\csname val@ata.curve.BLUE.100.200.completed\endcsname{128}
\expandafter\gdef\csname val@ata.curve.BLUE.100.200.unfinished\endcsname{0}
\expandafter\gdef\csname val@ata.curve.BLUE.100.200.win_rate\endcsname{75.781}
\expandafter\gdef\csname val@ata.curve.BLUE.100.200.wins\endcsname{97}
\expandafter\gdef\csname val@ata.curve.BLUE.100.2000.ci_high\endcsname{71.132}
\expandafter\gdef\csname val@ata.curve.BLUE.100.2000.ci_low\endcsname{54.657}
\expandafter\gdef\csname val@ata.curve.BLUE.100.2000.completed\endcsname{128}
\expandafter\gdef\csname val@ata.curve.BLUE.100.2000.unfinished\endcsname{0}
\expandafter\gdef\csname val@ata.curve.BLUE.100.2000.win_rate\endcsname{63.281}
\expandafter\gdef\csname val@ata.curve.BLUE.100.2000.wins\endcsname{81}
\expandafter\gdef\csname val@ata.curve.BLUE.100.2100.ci_high\endcsname{75.427}
\expandafter\gdef\csname val@ata.curve.BLUE.100.2100.ci_low\endcsname{59.463}
\expandafter\gdef\csname val@ata.curve.BLUE.100.2100.completed\endcsname{128}
\expandafter\gdef\csname val@ata.curve.BLUE.100.2100.unfinished\endcsname{0}
\expandafter\gdef\csname val@ata.curve.BLUE.100.2100.win_rate\endcsname{67.969}
\expandafter\gdef\csname val@ata.curve.BLUE.100.2100.wins\endcsname{87}
\expandafter\gdef\csname val@ata.curve.BLUE.100.2200.ci_high\endcsname{66.755}
\expandafter\gdef\csname val@ata.curve.BLUE.100.2200.ci_low\endcsname{49.932}
\expandafter\gdef\csname val@ata.curve.BLUE.100.2200.completed\endcsname{128}
\expandafter\gdef\csname val@ata.curve.BLUE.100.2200.unfinished\endcsname{0}
\expandafter\gdef\csname val@ata.curve.BLUE.100.2200.win_rate\endcsname{58.594}
\expandafter\gdef\csname val@ata.curve.BLUE.100.2200.wins\endcsname{75}
\expandafter\gdef\csname val@ata.curve.BLUE.100.2300.ci_high\endcsname{76.839}
\expandafter\gdef\csname val@ata.curve.BLUE.100.2300.ci_low\endcsname{61.085}
\expandafter\gdef\csname val@ata.curve.BLUE.100.2300.completed\endcsname{128}
\expandafter\gdef\csname val@ata.curve.BLUE.100.2300.unfinished\endcsname{0}
\expandafter\gdef\csname val@ata.curve.BLUE.100.2300.win_rate\endcsname{69.531}
\expandafter\gdef\csname val@ata.curve.BLUE.100.2300.wins\endcsname{89}
\expandafter\gdef\csname val@ata.curve.BLUE.100.2400.ci_high\endcsname{81.013}
\expandafter\gdef\csname val@ata.curve.BLUE.100.2400.ci_low\endcsname{66.013}
\expandafter\gdef\csname val@ata.curve.BLUE.100.2400.completed\endcsname{128}
\expandafter\gdef\csname val@ata.curve.BLUE.100.2400.unfinished\endcsname{0}
\expandafter\gdef\csname val@ata.curve.BLUE.100.2400.win_rate\endcsname{74.219}
\expandafter\gdef\csname val@ata.curve.BLUE.100.2400.wins\endcsname{95}
\expandafter\gdef\csname val@ata.curve.BLUE.100.2500.ci_high\endcsname{72.573}
\expandafter\gdef\csname val@ata.curve.BLUE.100.2500.ci_low\endcsname{56.25}
\expandafter\gdef\csname val@ata.curve.BLUE.100.2500.completed\endcsname{128}
\expandafter\gdef\csname val@ata.curve.BLUE.100.2500.unfinished\endcsname{0}
\expandafter\gdef\csname val@ata.curve.BLUE.100.2500.win_rate\endcsname{64.844}
\expandafter\gdef\csname val@ata.curve.BLUE.100.2500.wins\endcsname{83}
\expandafter\gdef\csname val@ata.curve.BLUE.100.2600.ci_high\endcsname{76.839}
\expandafter\gdef\csname val@ata.curve.BLUE.100.2600.ci_low\endcsname{61.085}
\expandafter\gdef\csname val@ata.curve.BLUE.100.2600.completed\endcsname{128}
\expandafter\gdef\csname val@ata.curve.BLUE.100.2600.unfinished\endcsname{0}
\expandafter\gdef\csname val@ata.curve.BLUE.100.2600.win_rate\endcsname{69.531}
\expandafter\gdef\csname val@ata.curve.BLUE.100.2600.wins\endcsname{89}
\expandafter\gdef\csname val@ata.curve.BLUE.100.2700.ci_high\endcsname{94.556}
\expandafter\gdef\csname val@ata.curve.BLUE.100.2700.ci_low\endcsname{84.327}
\expandafter\gdef\csname val@ata.curve.BLUE.100.2700.completed\endcsname{128}
\expandafter\gdef\csname val@ata.curve.BLUE.100.2700.unfinished\endcsname{0}
\expandafter\gdef\csname val@ata.curve.BLUE.100.2700.win_rate\endcsname{90.625}
\expandafter\gdef\csname val@ata.curve.BLUE.100.2700.wins\endcsname{116}
\expandafter\gdef\csname val@ata.curve.BLUE.100.2800.ci_high\endcsname{79.633}
\expandafter\gdef\csname val@ata.curve.BLUE.100.2800.ci_low\endcsname{64.359}
\expandafter\gdef\csname val@ata.curve.BLUE.100.2800.completed\endcsname{128}
\expandafter\gdef\csname val@ata.curve.BLUE.100.2800.unfinished\endcsname{0}
\expandafter\gdef\csname val@ata.curve.BLUE.100.2800.win_rate\endcsname{72.656}
\expandafter\gdef\csname val@ata.curve.BLUE.100.2800.wins\endcsname{93}
\expandafter\gdef\csname val@ata.curve.BLUE.100.2900.ci_high\endcsname{71.853}
\expandafter\gdef\csname val@ata.curve.BLUE.100.2900.ci_low\endcsname{55.452}
\expandafter\gdef\csname val@ata.curve.BLUE.100.2900.completed\endcsname{128}
\expandafter\gdef\csname val@ata.curve.BLUE.100.2900.unfinished\endcsname{0}
\expandafter\gdef\csname val@ata.curve.BLUE.100.2900.win_rate\endcsname{64.062}
\expandafter\gdef\csname val@ata.curve.BLUE.100.2900.wins\endcsname{82}
\expandafter\gdef\csname val@ata.curve.BLUE.100.300.ci_high\endcsname{77.542}
\expandafter\gdef\csname val@ata.curve.BLUE.100.300.ci_low\endcsname{61.899}
\expandafter\gdef\csname val@ata.curve.BLUE.100.300.completed\endcsname{128}
\expandafter\gdef\csname val@ata.curve.BLUE.100.300.unfinished\endcsname{0}
\expandafter\gdef\csname val@ata.curve.BLUE.100.300.win_rate\endcsname{70.312}
\expandafter\gdef\csname val@ata.curve.BLUE.100.300.wins\endcsname{90}
\expandafter\gdef\csname val@ata.curve.BLUE.100.3000.ci_high\endcsname{72.573}
\expandafter\gdef\csname val@ata.curve.BLUE.100.3000.ci_low\endcsname{56.25}
\expandafter\gdef\csname val@ata.curve.BLUE.100.3000.completed\endcsname{128}
\expandafter\gdef\csname val@ata.curve.BLUE.100.3000.unfinished\endcsname{0}
\expandafter\gdef\csname val@ata.curve.BLUE.100.3000.win_rate\endcsname{64.844}
\expandafter\gdef\csname val@ata.curve.BLUE.100.3000.wins\endcsname{83}
\expandafter\gdef\csname val@ata.curve.BLUE.100.3100.ci_high\endcsname{78.939}
\expandafter\gdef\csname val@ata.curve.BLUE.100.3100.ci_low\endcsname{63.537}
\expandafter\gdef\csname val@ata.curve.BLUE.100.3100.completed\endcsname{128}
\expandafter\gdef\csname val@ata.curve.BLUE.100.3100.unfinished\endcsname{0}
\expandafter\gdef\csname val@ata.curve.BLUE.100.3100.win_rate\endcsname{71.875}
\expandafter\gdef\csname val@ata.curve.BLUE.100.3100.wins\endcsname{92}
\expandafter\gdef\csname val@ata.curve.BLUE.100.3200.ci_high\endcsname{90.287}
\expandafter\gdef\csname val@ata.curve.BLUE.100.3200.ci_low\endcsname{77.977}
\expandafter\gdef\csname val@ata.curve.BLUE.100.3200.completed\endcsname{128}
\expandafter\gdef\csname val@ata.curve.BLUE.100.3200.unfinished\endcsname{0}
\expandafter\gdef\csname val@ata.curve.BLUE.100.3200.win_rate\endcsname{85.156}
\expandafter\gdef\csname val@ata.curve.BLUE.100.3200.wins\endcsname{109}
\expandafter\gdef\csname val@ata.curve.BLUE.100.3300.ci_high\endcsname{99.57}
\expandafter\gdef\csname val@ata.curve.BLUE.100.3300.ci_low\endcsname{94.482}
\expandafter\gdef\csname val@ata.curve.BLUE.100.3300.completed\endcsname{128}
\expandafter\gdef\csname val@ata.curve.BLUE.100.3300.unfinished\endcsname{0}
\expandafter\gdef\csname val@ata.curve.BLUE.100.3300.win_rate\endcsname{98.438}
\expandafter\gdef\csname val@ata.curve.BLUE.100.3300.wins\endcsname{126}
\expandafter\gdef\csname val@ata.curve.BLUE.100.3400.ci_high\endcsname{99.862}
\expandafter\gdef\csname val@ata.curve.BLUE.100.3400.ci_low\endcsname{95.707}
\expandafter\gdef\csname val@ata.curve.BLUE.100.3400.completed\endcsname{128}
\expandafter\gdef\csname val@ata.curve.BLUE.100.3400.unfinished\endcsname{0}
\expandafter\gdef\csname val@ata.curve.BLUE.100.3400.win_rate\endcsname{99.219}
\expandafter\gdef\csname val@ata.curve.BLUE.100.3400.wins\endcsname{127}
\expandafter\gdef\csname val@ata.curve.BLUE.100.3500.ci_high\endcsname{100}
\expandafter\gdef\csname val@ata.curve.BLUE.100.3500.ci_low\endcsname{97.086}
\expandafter\gdef\csname val@ata.curve.BLUE.100.3500.completed\endcsname{128}
\expandafter\gdef\csname val@ata.curve.BLUE.100.3500.unfinished\endcsname{0}
\expandafter\gdef\csname val@ata.curve.BLUE.100.3500.win_rate\endcsname{100}
\expandafter\gdef\csname val@ata.curve.BLUE.100.3500.wins\endcsname{128}
\expandafter\gdef\csname val@ata.curve.BLUE.100.3600.ci_high\endcsname{100}
\expandafter\gdef\csname val@ata.curve.BLUE.100.3600.ci_low\endcsname{97.086}
\expandafter\gdef\csname val@ata.curve.BLUE.100.3600.completed\endcsname{128}
\expandafter\gdef\csname val@ata.curve.BLUE.100.3600.unfinished\endcsname{0}
\expandafter\gdef\csname val@ata.curve.BLUE.100.3600.win_rate\endcsname{100}
\expandafter\gdef\csname val@ata.curve.BLUE.100.3600.wins\endcsname{128}
\expandafter\gdef\csname val@ata.curve.BLUE.100.3700.ci_high\endcsname{99.862}
\expandafter\gdef\csname val@ata.curve.BLUE.100.3700.ci_low\endcsname{95.707}
\expandafter\gdef\csname val@ata.curve.BLUE.100.3700.completed\endcsname{128}
\expandafter\gdef\csname val@ata.curve.BLUE.100.3700.unfinished\endcsname{0}
\expandafter\gdef\csname val@ata.curve.BLUE.100.3700.win_rate\endcsname{99.219}
\expandafter\gdef\csname val@ata.curve.BLUE.100.3700.wins\endcsname{127}
\expandafter\gdef\csname val@ata.curve.BLUE.100.3800.ci_high\endcsname{100}
\expandafter\gdef\csname val@ata.curve.BLUE.100.3800.ci_low\endcsname{97.086}
\expandafter\gdef\csname val@ata.curve.BLUE.100.3800.completed\endcsname{128}
\expandafter\gdef\csname val@ata.curve.BLUE.100.3800.unfinished\endcsname{0}
\expandafter\gdef\csname val@ata.curve.BLUE.100.3800.win_rate\endcsname{100}
\expandafter\gdef\csname val@ata.curve.BLUE.100.3800.wins\endcsname{128}
\expandafter\gdef\csname val@ata.curve.BLUE.100.3900.ci_high\endcsname{100}
\expandafter\gdef\csname val@ata.curve.BLUE.100.3900.ci_low\endcsname{97.086}
\expandafter\gdef\csname val@ata.curve.BLUE.100.3900.completed\endcsname{128}
\expandafter\gdef\csname val@ata.curve.BLUE.100.3900.unfinished\endcsname{0}
\expandafter\gdef\csname val@ata.curve.BLUE.100.3900.win_rate\endcsname{100}
\expandafter\gdef\csname val@ata.curve.BLUE.100.3900.wins\endcsname{128}
\expandafter\gdef\csname val@ata.curve.BLUE.100.400.ci_high\endcsname{74.717}
\expandafter\gdef\csname val@ata.curve.BLUE.100.400.ci_low\endcsname{58.656}
\expandafter\gdef\csname val@ata.curve.BLUE.100.400.completed\endcsname{128}
\expandafter\gdef\csname val@ata.curve.BLUE.100.400.unfinished\endcsname{0}
\expandafter\gdef\csname val@ata.curve.BLUE.100.400.win_rate\endcsname{67.188}
\expandafter\gdef\csname val@ata.curve.BLUE.100.400.wins\endcsname{86}
\expandafter\gdef\csname val@ata.curve.BLUE.100.4000.ci_high\endcsname{100}
\expandafter\gdef\csname val@ata.curve.BLUE.100.4000.ci_low\endcsname{97.086}
\expandafter\gdef\csname val@ata.curve.BLUE.100.4000.completed\endcsname{128}
\expandafter\gdef\csname val@ata.curve.BLUE.100.4000.unfinished\endcsname{0}
\expandafter\gdef\csname val@ata.curve.BLUE.100.4000.win_rate\endcsname{100}
\expandafter\gdef\csname val@ata.curve.BLUE.100.4000.wins\endcsname{128}
\expandafter\gdef\csname val@ata.curve.BLUE.100.500.ci_high\endcsname{77.542}
\expandafter\gdef\csname val@ata.curve.BLUE.100.500.ci_low\endcsname{61.899}
\expandafter\gdef\csname val@ata.curve.BLUE.100.500.completed\endcsname{128}
\expandafter\gdef\csname val@ata.curve.BLUE.100.500.unfinished\endcsname{0}
\expandafter\gdef\csname val@ata.curve.BLUE.100.500.win_rate\endcsname{70.312}
\expandafter\gdef\csname val@ata.curve.BLUE.100.500.wins\endcsname{90}
\expandafter\gdef\csname val@ata.curve.BLUE.100.600.ci_high\endcsname{80.324}
\expandafter\gdef\csname val@ata.curve.BLUE.100.600.ci_low\endcsname{65.185}
\expandafter\gdef\csname val@ata.curve.BLUE.100.600.completed\endcsname{128}
\expandafter\gdef\csname val@ata.curve.BLUE.100.600.unfinished\endcsname{0}
\expandafter\gdef\csname val@ata.curve.BLUE.100.600.win_rate\endcsname{73.438}
\expandafter\gdef\csname val@ata.curve.BLUE.100.600.wins\endcsname{94}
\expandafter\gdef\csname val@ata.curve.BLUE.100.700.ci_high\endcsname{71.853}
\expandafter\gdef\csname val@ata.curve.BLUE.100.700.ci_low\endcsname{55.452}
\expandafter\gdef\csname val@ata.curve.BLUE.100.700.completed\endcsname{128}
\expandafter\gdef\csname val@ata.curve.BLUE.100.700.unfinished\endcsname{0}
\expandafter\gdef\csname val@ata.curve.BLUE.100.700.win_rate\endcsname{64.062}
\expandafter\gdef\csname val@ata.curve.BLUE.100.700.wins\endcsname{82}
\expandafter\gdef\csname val@ata.curve.BLUE.100.800.ci_high\endcsname{69.681}
\expandafter\gdef\csname val@ata.curve.BLUE.100.800.ci_low\endcsname{53.073}
\expandafter\gdef\csname val@ata.curve.BLUE.100.800.completed\endcsname{128}
\expandafter\gdef\csname val@ata.curve.BLUE.100.800.unfinished\endcsname{0}
\expandafter\gdef\csname val@ata.curve.BLUE.100.800.win_rate\endcsname{61.719}
\expandafter\gdef\csname val@ata.curve.BLUE.100.800.wins\endcsname{79}
\expandafter\gdef\csname val@ata.curve.BLUE.100.900.ci_high\endcsname{79.633}
\expandafter\gdef\csname val@ata.curve.BLUE.100.900.ci_low\endcsname{64.359}
\expandafter\gdef\csname val@ata.curve.BLUE.100.900.completed\endcsname{128}
\expandafter\gdef\csname val@ata.curve.BLUE.100.900.unfinished\endcsname{0}
\expandafter\gdef\csname val@ata.curve.BLUE.100.900.win_rate\endcsname{72.656}
\expandafter\gdef\csname val@ata.curve.BLUE.100.900.wins\endcsname{93}
\expandafter\gdef\csname val@ata.curve.BLUE.100.mean_win_rate\endcsname{78.201}
\expandafter\gdef\csname val@ata.curve.BLUE.1000.0.ci_high\endcsname{100}
\expandafter\gdef\csname val@ata.curve.BLUE.1000.0.ci_low\endcsname{97.086}
\expandafter\gdef\csname val@ata.curve.BLUE.1000.0.completed\endcsname{128}
\expandafter\gdef\csname val@ata.curve.BLUE.1000.0.unfinished\endcsname{0}
\expandafter\gdef\csname val@ata.curve.BLUE.1000.0.win_rate\endcsname{100}
\expandafter\gdef\csname val@ata.curve.BLUE.1000.0.wins\endcsname{128}
\expandafter\gdef\csname val@ata.curve.BLUE.1000.100.ci_high\endcsname{97.326}
\expandafter\gdef\csname val@ata.curve.BLUE.1000.100.ci_low\endcsname{89.142}
\expandafter\gdef\csname val@ata.curve.BLUE.1000.100.completed\endcsname{128}
\expandafter\gdef\csname val@ata.curve.BLUE.1000.100.unfinished\endcsname{0}
\expandafter\gdef\csname val@ata.curve.BLUE.1000.100.win_rate\endcsname{94.531}
\expandafter\gdef\csname val@ata.curve.BLUE.1000.100.wins\endcsname{121}
\expandafter\gdef\csname val@ata.curve.BLUE.1000.1000.ci_high\endcsname{91.54}
\expandafter\gdef\csname val@ata.curve.BLUE.1000.1000.ci_low\endcsname{79.758}
\expandafter\gdef\csname val@ata.curve.BLUE.1000.1000.completed\endcsname{128}
\expandafter\gdef\csname val@ata.curve.BLUE.1000.1000.unfinished\endcsname{0}
\expandafter\gdef\csname val@ata.curve.BLUE.1000.1000.win_rate\endcsname{86.719}
\expandafter\gdef\csname val@ata.curve.BLUE.1000.1000.wins\endcsname{111}
\expandafter\gdef\csname val@ata.curve.BLUE.1000.1100.ci_high\endcsname{84.409}
\expandafter\gdef\csname val@ata.curve.BLUE.1000.1100.ci_low\endcsname{70.202}
\expandafter\gdef\csname val@ata.curve.BLUE.1000.1100.completed\endcsname{128}
\expandafter\gdef\csname val@ata.curve.BLUE.1000.1100.unfinished\endcsname{0}
\expandafter\gdef\csname val@ata.curve.BLUE.1000.1100.win_rate\endcsname{78.125}
\expandafter\gdef\csname val@ata.curve.BLUE.1000.1100.wins\endcsname{100}
\expandafter\gdef\csname val@ata.curve.BLUE.1000.1200.ci_high\endcsname{93.372}
\expandafter\gdef\csname val@ata.curve.BLUE.1000.1200.ci_low\endcsname{82.477}
\expandafter\gdef\csname val@ata.curve.BLUE.1000.1200.completed\endcsname{128}
\expandafter\gdef\csname val@ata.curve.BLUE.1000.1200.unfinished\endcsname{0}
\expandafter\gdef\csname val@ata.curve.BLUE.1000.1200.win_rate\endcsname{89.062}
\expandafter\gdef\csname val@ata.curve.BLUE.1000.1200.wins\endcsname{114}
\expandafter\gdef\csname val@ata.curve.BLUE.1000.1300.ci_high\endcsname{96.257}
\expandafter\gdef\csname val@ata.curve.BLUE.1000.1300.ci_low\endcsname{87.177}
\expandafter\gdef\csname val@ata.curve.BLUE.1000.1300.completed\endcsname{128}
\expandafter\gdef\csname val@ata.curve.BLUE.1000.1300.unfinished\endcsname{0}
\expandafter\gdef\csname val@ata.curve.BLUE.1000.1300.win_rate\endcsname{92.969}
\expandafter\gdef\csname val@ata.curve.BLUE.1000.1300.wins\endcsname{119}
\expandafter\gdef\csname val@ata.curve.BLUE.1000.1400.ci_high\endcsname{92.768}
\expandafter\gdef\csname val@ata.curve.BLUE.1000.1400.ci_low\endcsname{81.563}
\expandafter\gdef\csname val@ata.curve.BLUE.1000.1400.completed\endcsname{128}
\expandafter\gdef\csname val@ata.curve.BLUE.1000.1400.unfinished\endcsname{0}
\expandafter\gdef\csname val@ata.curve.BLUE.1000.1400.win_rate\endcsname{88.281}
\expandafter\gdef\csname val@ata.curve.BLUE.1000.1400.wins\endcsname{113}
\expandafter\gdef\csname val@ata.curve.BLUE.1000.1500.ci_high\endcsname{98.32}
\expandafter\gdef\csname val@ata.curve.BLUE.1000.1500.ci_low\endcsname{91.181}
\expandafter\gdef\csname val@ata.curve.BLUE.1000.1500.completed\endcsname{128}
\expandafter\gdef\csname val@ata.curve.BLUE.1000.1500.unfinished\endcsname{0}
\expandafter\gdef\csname val@ata.curve.BLUE.1000.1500.win_rate\endcsname{96.094}
\expandafter\gdef\csname val@ata.curve.BLUE.1000.1500.wins\endcsname{123}
\expandafter\gdef\csname val@ata.curve.BLUE.1000.1600.ci_high\endcsname{98.32}
\expandafter\gdef\csname val@ata.curve.BLUE.1000.1600.ci_low\endcsname{91.181}
\expandafter\gdef\csname val@ata.curve.BLUE.1000.1600.completed\endcsname{128}
\expandafter\gdef\csname val@ata.curve.BLUE.1000.1600.unfinished\endcsname{0}
\expandafter\gdef\csname val@ata.curve.BLUE.1000.1600.win_rate\endcsname{96.094}
\expandafter\gdef\csname val@ata.curve.BLUE.1000.1600.wins\endcsname{123}
\expandafter\gdef\csname val@ata.curve.BLUE.1000.1700.ci_high\endcsname{100}
\expandafter\gdef\csname val@ata.curve.BLUE.1000.1700.ci_low\endcsname{97.086}
\expandafter\gdef\csname val@ata.curve.BLUE.1000.1700.completed\endcsname{128}
\expandafter\gdef\csname val@ata.curve.BLUE.1000.1700.unfinished\endcsname{0}
\expandafter\gdef\csname val@ata.curve.BLUE.1000.1700.win_rate\endcsname{100}
\expandafter\gdef\csname val@ata.curve.BLUE.1000.1700.wins\endcsname{128}
\expandafter\gdef\csname val@ata.curve.BLUE.1000.1800.ci_high\endcsname{86.406}
\expandafter\gdef\csname val@ata.curve.BLUE.1000.1800.ci_low\endcsname{72.756}
\expandafter\gdef\csname val@ata.curve.BLUE.1000.1800.completed\endcsname{128}
\expandafter\gdef\csname val@ata.curve.BLUE.1000.1800.unfinished\endcsname{0}
\expandafter\gdef\csname val@ata.curve.BLUE.1000.1800.win_rate\endcsname{80.469}
\expandafter\gdef\csname val@ata.curve.BLUE.1000.1800.wins\endcsname{103}
\expandafter\gdef\csname val@ata.curve.BLUE.1000.1900.ci_high\endcsname{81.699}
\expandafter\gdef\csname val@ata.curve.BLUE.1000.1900.ci_low\endcsname{66.844}
\expandafter\gdef\csname val@ata.curve.BLUE.1000.1900.completed\endcsname{128}
\expandafter\gdef\csname val@ata.curve.BLUE.1000.1900.unfinished\endcsname{0}
\expandafter\gdef\csname val@ata.curve.BLUE.1000.1900.win_rate\endcsname{75}
\expandafter\gdef\csname val@ata.curve.BLUE.1000.1900.wins\endcsname{96}
\expandafter\gdef\csname val@ata.curve.BLUE.1000.200.ci_high\endcsname{97.326}
\expandafter\gdef\csname val@ata.curve.BLUE.1000.200.ci_low\endcsname{89.142}
\expandafter\gdef\csname val@ata.curve.BLUE.1000.200.completed\endcsname{128}
\expandafter\gdef\csname val@ata.curve.BLUE.1000.200.unfinished\endcsname{0}
\expandafter\gdef\csname val@ata.curve.BLUE.1000.200.win_rate\endcsname{94.531}
\expandafter\gdef\csname val@ata.curve.BLUE.1000.200.wins\endcsname{121}
\expandafter\gdef\csname val@ata.curve.BLUE.1000.2000.ci_high\endcsname{87.718}
\expandafter\gdef\csname val@ata.curve.BLUE.1000.2000.ci_low\endcsname{74.478}
\expandafter\gdef\csname val@ata.curve.BLUE.1000.2000.completed\endcsname{128}
\expandafter\gdef\csname val@ata.curve.BLUE.1000.2000.unfinished\endcsname{0}
\expandafter\gdef\csname val@ata.curve.BLUE.1000.2000.win_rate\endcsname{82.031}
\expandafter\gdef\csname val@ata.curve.BLUE.1000.2000.wins\endcsname{105}
\expandafter\gdef\csname val@ata.curve.BLUE.1000.2100.ci_high\endcsname{81.699}
\expandafter\gdef\csname val@ata.curve.BLUE.1000.2100.ci_low\endcsname{66.844}
\expandafter\gdef\csname val@ata.curve.BLUE.1000.2100.completed\endcsname{128}
\expandafter\gdef\csname val@ata.curve.BLUE.1000.2100.unfinished\endcsname{0}
\expandafter\gdef\csname val@ata.curve.BLUE.1000.2100.win_rate\endcsname{75}
\expandafter\gdef\csname val@ata.curve.BLUE.1000.2100.wins\endcsname{96}
\expandafter\gdef\csname val@ata.curve.BLUE.1000.2200.ci_high\endcsname{89.012}
\expandafter\gdef\csname val@ata.curve.BLUE.1000.2200.ci_low\endcsname{76.218}
\expandafter\gdef\csname val@ata.curve.BLUE.1000.2200.completed\endcsname{128}
\expandafter\gdef\csname val@ata.curve.BLUE.1000.2200.unfinished\endcsname{0}
\expandafter\gdef\csname val@ata.curve.BLUE.1000.2200.win_rate\endcsname{83.594}
\expandafter\gdef\csname val@ata.curve.BLUE.1000.2200.wins\endcsname{107}
\expandafter\gdef\csname val@ata.curve.BLUE.1000.2300.ci_high\endcsname{89.652}
\expandafter\gdef\csname val@ata.curve.BLUE.1000.2300.ci_low\endcsname{77.095}
\expandafter\gdef\csname val@ata.curve.BLUE.1000.2300.completed\endcsname{128}
\expandafter\gdef\csname val@ata.curve.BLUE.1000.2300.unfinished\endcsname{0}
\expandafter\gdef\csname val@ata.curve.BLUE.1000.2300.win_rate\endcsname{84.375}
\expandafter\gdef\csname val@ata.curve.BLUE.1000.2300.wins\endcsname{108}
\expandafter\gdef\csname val@ata.curve.BLUE.1000.2400.ci_high\endcsname{92.768}
\expandafter\gdef\csname val@ata.curve.BLUE.1000.2400.ci_low\endcsname{81.563}
\expandafter\gdef\csname val@ata.curve.BLUE.1000.2400.completed\endcsname{128}
\expandafter\gdef\csname val@ata.curve.BLUE.1000.2400.unfinished\endcsname{0}
\expandafter\gdef\csname val@ata.curve.BLUE.1000.2400.win_rate\endcsname{88.281}
\expandafter\gdef\csname val@ata.curve.BLUE.1000.2400.wins\endcsname{113}
\expandafter\gdef\csname val@ata.curve.BLUE.1000.2500.ci_high\endcsname{85.744}
\expandafter\gdef\csname val@ata.curve.BLUE.1000.2500.ci_low\endcsname{71.901}
\expandafter\gdef\csname val@ata.curve.BLUE.1000.2500.completed\endcsname{128}
\expandafter\gdef\csname val@ata.curve.BLUE.1000.2500.unfinished\endcsname{0}
\expandafter\gdef\csname val@ata.curve.BLUE.1000.2500.win_rate\endcsname{79.688}
\expandafter\gdef\csname val@ata.curve.BLUE.1000.2500.wins\endcsname{102}
\expandafter\gdef\csname val@ata.curve.BLUE.1000.2600.ci_high\endcsname{81.699}
\expandafter\gdef\csname val@ata.curve.BLUE.1000.2600.ci_low\endcsname{66.844}
\expandafter\gdef\csname val@ata.curve.BLUE.1000.2600.completed\endcsname{128}
\expandafter\gdef\csname val@ata.curve.BLUE.1000.2600.unfinished\endcsname{0}
\expandafter\gdef\csname val@ata.curve.BLUE.1000.2600.win_rate\endcsname{75}
\expandafter\gdef\csname val@ata.curve.BLUE.1000.2600.wins\endcsname{96}
\expandafter\gdef\csname val@ata.curve.BLUE.1000.2700.ci_high\endcsname{97.834}
\expandafter\gdef\csname val@ata.curve.BLUE.1000.2700.ci_low\endcsname{90.15}
\expandafter\gdef\csname val@ata.curve.BLUE.1000.2700.completed\endcsname{128}
\expandafter\gdef\csname val@ata.curve.BLUE.1000.2700.unfinished\endcsname{0}
\expandafter\gdef\csname val@ata.curve.BLUE.1000.2700.win_rate\endcsname{95.312}
\expandafter\gdef\csname val@ata.curve.BLUE.1000.2700.wins\endcsname{122}
\expandafter\gdef\csname val@ata.curve.BLUE.1000.2800.ci_high\endcsname{83.061}
\expandafter\gdef\csname val@ata.curve.BLUE.1000.2800.ci_low\endcsname{68.516}
\expandafter\gdef\csname val@ata.curve.BLUE.1000.2800.completed\endcsname{128}
\expandafter\gdef\csname val@ata.curve.BLUE.1000.2800.unfinished\endcsname{0}
\expandafter\gdef\csname val@ata.curve.BLUE.1000.2800.win_rate\endcsname{76.562}
\expandafter\gdef\csname val@ata.curve.BLUE.1000.2800.wins\endcsname{98}
\expandafter\gdef\csname val@ata.curve.BLUE.1000.2900.ci_high\endcsname{89.652}
\expandafter\gdef\csname val@ata.curve.BLUE.1000.2900.ci_low\endcsname{77.095}
\expandafter\gdef\csname val@ata.curve.BLUE.1000.2900.completed\endcsname{128}
\expandafter\gdef\csname val@ata.curve.BLUE.1000.2900.unfinished\endcsname{0}
\expandafter\gdef\csname val@ata.curve.BLUE.1000.2900.win_rate\endcsname{84.375}
\expandafter\gdef\csname val@ata.curve.BLUE.1000.2900.wins\endcsname{108}
\expandafter\gdef\csname val@ata.curve.BLUE.1000.300.ci_high\endcsname{94.556}
\expandafter\gdef\csname val@ata.curve.BLUE.1000.300.ci_low\endcsname{84.327}
\expandafter\gdef\csname val@ata.curve.BLUE.1000.300.completed\endcsname{128}
\expandafter\gdef\csname val@ata.curve.BLUE.1000.300.unfinished\endcsname{0}
\expandafter\gdef\csname val@ata.curve.BLUE.1000.300.win_rate\endcsname{90.625}
\expandafter\gdef\csname val@ata.curve.BLUE.1000.300.wins\endcsname{116}
\expandafter\gdef\csname val@ata.curve.BLUE.1000.3000.ci_high\endcsname{83.061}
\expandafter\gdef\csname val@ata.curve.BLUE.1000.3000.ci_low\endcsname{68.516}
\expandafter\gdef\csname val@ata.curve.BLUE.1000.3000.completed\endcsname{128}
\expandafter\gdef\csname val@ata.curve.BLUE.1000.3000.unfinished\endcsname{0}
\expandafter\gdef\csname val@ata.curve.BLUE.1000.3000.win_rate\endcsname{76.562}
\expandafter\gdef\csname val@ata.curve.BLUE.1000.3000.wins\endcsname{98}
\expandafter\gdef\csname val@ata.curve.BLUE.1000.3100.ci_high\endcsname{85.744}
\expandafter\gdef\csname val@ata.curve.BLUE.1000.3100.ci_low\endcsname{71.901}
\expandafter\gdef\csname val@ata.curve.BLUE.1000.3100.completed\endcsname{128}
\expandafter\gdef\csname val@ata.curve.BLUE.1000.3100.unfinished\endcsname{0}
\expandafter\gdef\csname val@ata.curve.BLUE.1000.3100.win_rate\endcsname{79.688}
\expandafter\gdef\csname val@ata.curve.BLUE.1000.3100.wins\endcsname{102}
\expandafter\gdef\csname val@ata.curve.BLUE.1000.3200.ci_high\endcsname{96.257}
\expandafter\gdef\csname val@ata.curve.BLUE.1000.3200.ci_low\endcsname{87.177}
\expandafter\gdef\csname val@ata.curve.BLUE.1000.3200.completed\endcsname{128}
\expandafter\gdef\csname val@ata.curve.BLUE.1000.3200.unfinished\endcsname{0}
\expandafter\gdef\csname val@ata.curve.BLUE.1000.3200.win_rate\endcsname{92.969}
\expandafter\gdef\csname val@ata.curve.BLUE.1000.3200.wins\endcsname{119}
\expandafter\gdef\csname val@ata.curve.BLUE.1000.3300.ci_high\endcsname{99.862}
\expandafter\gdef\csname val@ata.curve.BLUE.1000.3300.ci_low\endcsname{95.707}
\expandafter\gdef\csname val@ata.curve.BLUE.1000.3300.completed\endcsname{128}
\expandafter\gdef\csname val@ata.curve.BLUE.1000.3300.unfinished\endcsname{0}
\expandafter\gdef\csname val@ata.curve.BLUE.1000.3300.win_rate\endcsname{99.219}
\expandafter\gdef\csname val@ata.curve.BLUE.1000.3300.wins\endcsname{127}
\expandafter\gdef\csname val@ata.curve.BLUE.1000.3400.ci_high\endcsname{100}
\expandafter\gdef\csname val@ata.curve.BLUE.1000.3400.ci_low\endcsname{97.086}
\expandafter\gdef\csname val@ata.curve.BLUE.1000.3400.completed\endcsname{128}
\expandafter\gdef\csname val@ata.curve.BLUE.1000.3400.unfinished\endcsname{0}
\expandafter\gdef\csname val@ata.curve.BLUE.1000.3400.win_rate\endcsname{100}
\expandafter\gdef\csname val@ata.curve.BLUE.1000.3400.wins\endcsname{128}
\expandafter\gdef\csname val@ata.curve.BLUE.1000.3500.ci_high\endcsname{100}
\expandafter\gdef\csname val@ata.curve.BLUE.1000.3500.ci_low\endcsname{97.086}
\expandafter\gdef\csname val@ata.curve.BLUE.1000.3500.completed\endcsname{128}
\expandafter\gdef\csname val@ata.curve.BLUE.1000.3500.unfinished\endcsname{0}
\expandafter\gdef\csname val@ata.curve.BLUE.1000.3500.win_rate\endcsname{100}
\expandafter\gdef\csname val@ata.curve.BLUE.1000.3500.wins\endcsname{128}
\expandafter\gdef\csname val@ata.curve.BLUE.1000.3600.ci_high\endcsname{100}
\expandafter\gdef\csname val@ata.curve.BLUE.1000.3600.ci_low\endcsname{97.086}
\expandafter\gdef\csname val@ata.curve.BLUE.1000.3600.completed\endcsname{128}
\expandafter\gdef\csname val@ata.curve.BLUE.1000.3600.unfinished\endcsname{0}
\expandafter\gdef\csname val@ata.curve.BLUE.1000.3600.win_rate\endcsname{100}
\expandafter\gdef\csname val@ata.curve.BLUE.1000.3600.wins\endcsname{128}
\expandafter\gdef\csname val@ata.curve.BLUE.1000.3700.ci_high\endcsname{100}
\expandafter\gdef\csname val@ata.curve.BLUE.1000.3700.ci_low\endcsname{97.086}
\expandafter\gdef\csname val@ata.curve.BLUE.1000.3700.completed\endcsname{128}
\expandafter\gdef\csname val@ata.curve.BLUE.1000.3700.unfinished\endcsname{0}
\expandafter\gdef\csname val@ata.curve.BLUE.1000.3700.win_rate\endcsname{100}
\expandafter\gdef\csname val@ata.curve.BLUE.1000.3700.wins\endcsname{128}
\expandafter\gdef\csname val@ata.curve.BLUE.1000.3800.ci_high\endcsname{100}
\expandafter\gdef\csname val@ata.curve.BLUE.1000.3800.ci_low\endcsname{97.086}
\expandafter\gdef\csname val@ata.curve.BLUE.1000.3800.completed\endcsname{128}
\expandafter\gdef\csname val@ata.curve.BLUE.1000.3800.unfinished\endcsname{0}
\expandafter\gdef\csname val@ata.curve.BLUE.1000.3800.win_rate\endcsname{100}
\expandafter\gdef\csname val@ata.curve.BLUE.1000.3800.wins\endcsname{128}
\expandafter\gdef\csname val@ata.curve.BLUE.1000.3900.ci_high\endcsname{100}
\expandafter\gdef\csname val@ata.curve.BLUE.1000.3900.ci_low\endcsname{97.086}
\expandafter\gdef\csname val@ata.curve.BLUE.1000.3900.completed\endcsname{128}
\expandafter\gdef\csname val@ata.curve.BLUE.1000.3900.unfinished\endcsname{0}
\expandafter\gdef\csname val@ata.curve.BLUE.1000.3900.win_rate\endcsname{100}
\expandafter\gdef\csname val@ata.curve.BLUE.1000.3900.wins\endcsname{128}
\expandafter\gdef\csname val@ata.curve.BLUE.1000.400.ci_high\endcsname{90.916}
\expandafter\gdef\csname val@ata.curve.BLUE.1000.400.ci_low\endcsname{78.865}
\expandafter\gdef\csname val@ata.curve.BLUE.1000.400.completed\endcsname{128}
\expandafter\gdef\csname val@ata.curve.BLUE.1000.400.unfinished\endcsname{0}
\expandafter\gdef\csname val@ata.curve.BLUE.1000.400.win_rate\endcsname{85.938}
\expandafter\gdef\csname val@ata.curve.BLUE.1000.400.wins\endcsname{110}
\expandafter\gdef\csname val@ata.curve.BLUE.1000.4000.ci_high\endcsname{100}
\expandafter\gdef\csname val@ata.curve.BLUE.1000.4000.ci_low\endcsname{97.086}
\expandafter\gdef\csname val@ata.curve.BLUE.1000.4000.completed\endcsname{128}
\expandafter\gdef\csname val@ata.curve.BLUE.1000.4000.unfinished\endcsname{0}
\expandafter\gdef\csname val@ata.curve.BLUE.1000.4000.win_rate\endcsname{100}
\expandafter\gdef\csname val@ata.curve.BLUE.1000.4000.wins\endcsname{128}
\expandafter\gdef\csname val@ata.curve.BLUE.1000.500.ci_high\endcsname{92.157}
\expandafter\gdef\csname val@ata.curve.BLUE.1000.500.ci_low\endcsname{80.657}
\expandafter\gdef\csname val@ata.curve.BLUE.1000.500.completed\endcsname{128}
\expandafter\gdef\csname val@ata.curve.BLUE.1000.500.unfinished\endcsname{0}
\expandafter\gdef\csname val@ata.curve.BLUE.1000.500.win_rate\endcsname{87.5}
\expandafter\gdef\csname val@ata.curve.BLUE.1000.500.wins\endcsname{112}
\expandafter\gdef\csname val@ata.curve.BLUE.1000.600.ci_high\endcsname{92.768}
\expandafter\gdef\csname val@ata.curve.BLUE.1000.600.ci_low\endcsname{81.563}
\expandafter\gdef\csname val@ata.curve.BLUE.1000.600.completed\endcsname{128}
\expandafter\gdef\csname val@ata.curve.BLUE.1000.600.unfinished\endcsname{0}
\expandafter\gdef\csname val@ata.curve.BLUE.1000.600.win_rate\endcsname{88.281}
\expandafter\gdef\csname val@ata.curve.BLUE.1000.600.wins\endcsname{113}
\expandafter\gdef\csname val@ata.curve.BLUE.1000.700.ci_high\endcsname{81.699}
\expandafter\gdef\csname val@ata.curve.BLUE.1000.700.ci_low\endcsname{66.844}
\expandafter\gdef\csname val@ata.curve.BLUE.1000.700.completed\endcsname{128}
\expandafter\gdef\csname val@ata.curve.BLUE.1000.700.unfinished\endcsname{0}
\expandafter\gdef\csname val@ata.curve.BLUE.1000.700.win_rate\endcsname{75}
\expandafter\gdef\csname val@ata.curve.BLUE.1000.700.wins\endcsname{96}
\expandafter\gdef\csname val@ata.curve.BLUE.1000.800.ci_high\endcsname{87.064}
\expandafter\gdef\csname val@ata.curve.BLUE.1000.800.ci_low\endcsname{73.615}
\expandafter\gdef\csname val@ata.curve.BLUE.1000.800.completed\endcsname{128}
\expandafter\gdef\csname val@ata.curve.BLUE.1000.800.unfinished\endcsname{0}
\expandafter\gdef\csname val@ata.curve.BLUE.1000.800.win_rate\endcsname{81.25}
\expandafter\gdef\csname val@ata.curve.BLUE.1000.800.wins\endcsname{104}
\expandafter\gdef\csname val@ata.curve.BLUE.1000.900.ci_high\endcsname{98.778}
\expandafter\gdef\csname val@ata.curve.BLUE.1000.900.ci_low\endcsname{92.24}
\expandafter\gdef\csname val@ata.curve.BLUE.1000.900.completed\endcsname{128}
\expandafter\gdef\csname val@ata.curve.BLUE.1000.900.unfinished\endcsname{0}
\expandafter\gdef\csname val@ata.curve.BLUE.1000.900.win_rate\endcsname{96.875}
\expandafter\gdef\csname val@ata.curve.BLUE.1000.900.wins\endcsname{124}
\expandafter\gdef\csname val@ata.curve.BLUE.1000.mean_win_rate\endcsname{89.024}
\expandafter\gdef\csname val@ata.curve.BLUE.2000.0.ci_high\endcsname{100}
\expandafter\gdef\csname val@ata.curve.BLUE.2000.0.ci_low\endcsname{97.086}
\expandafter\gdef\csname val@ata.curve.BLUE.2000.0.completed\endcsname{128}
\expandafter\gdef\csname val@ata.curve.BLUE.2000.0.unfinished\endcsname{0}
\expandafter\gdef\csname val@ata.curve.BLUE.2000.0.win_rate\endcsname{100}
\expandafter\gdef\csname val@ata.curve.BLUE.2000.0.wins\endcsname{128}
\expandafter\gdef\csname val@ata.curve.BLUE.2000.100.ci_high\endcsname{97.834}
\expandafter\gdef\csname val@ata.curve.BLUE.2000.100.ci_low\endcsname{90.15}
\expandafter\gdef\csname val@ata.curve.BLUE.2000.100.completed\endcsname{128}
\expandafter\gdef\csname val@ata.curve.BLUE.2000.100.unfinished\endcsname{0}
\expandafter\gdef\csname val@ata.curve.BLUE.2000.100.win_rate\endcsname{95.312}
\expandafter\gdef\csname val@ata.curve.BLUE.2000.100.wins\endcsname{122}
\expandafter\gdef\csname val@ata.curve.BLUE.2000.1000.ci_high\endcsname{78.242}
\expandafter\gdef\csname val@ata.curve.BLUE.2000.1000.ci_low\endcsname{62.717}
\expandafter\gdef\csname val@ata.curve.BLUE.2000.1000.completed\endcsname{128}
\expandafter\gdef\csname val@ata.curve.BLUE.2000.1000.unfinished\endcsname{0}
\expandafter\gdef\csname val@ata.curve.BLUE.2000.1000.win_rate\endcsname{71.094}
\expandafter\gdef\csname val@ata.curve.BLUE.2000.1000.wins\endcsname{91}
\expandafter\gdef\csname val@ata.curve.BLUE.2000.1100.ci_high\endcsname{84.409}
\expandafter\gdef\csname val@ata.curve.BLUE.2000.1100.ci_low\endcsname{70.202}
\expandafter\gdef\csname val@ata.curve.BLUE.2000.1100.completed\endcsname{128}
\expandafter\gdef\csname val@ata.curve.BLUE.2000.1100.unfinished\endcsname{0}
\expandafter\gdef\csname val@ata.curve.BLUE.2000.1100.win_rate\endcsname{78.125}
\expandafter\gdef\csname val@ata.curve.BLUE.2000.1100.wins\endcsname{100}
\expandafter\gdef\csname val@ata.curve.BLUE.2000.1200.ci_high\endcsname{83.061}
\expandafter\gdef\csname val@ata.curve.BLUE.2000.1200.ci_low\endcsname{68.516}
\expandafter\gdef\csname val@ata.curve.BLUE.2000.1200.completed\endcsname{128}
\expandafter\gdef\csname val@ata.curve.BLUE.2000.1200.unfinished\endcsname{0}
\expandafter\gdef\csname val@ata.curve.BLUE.2000.1200.win_rate\endcsname{76.562}
\expandafter\gdef\csname val@ata.curve.BLUE.2000.1200.wins\endcsname{98}
\expandafter\gdef\csname val@ata.curve.BLUE.2000.1300.ci_high\endcsname{92.768}
\expandafter\gdef\csname val@ata.curve.BLUE.2000.1300.ci_low\endcsname{81.563}
\expandafter\gdef\csname val@ata.curve.BLUE.2000.1300.completed\endcsname{128}
\expandafter\gdef\csname val@ata.curve.BLUE.2000.1300.unfinished\endcsname{0}
\expandafter\gdef\csname val@ata.curve.BLUE.2000.1300.win_rate\endcsname{88.281}
\expandafter\gdef\csname val@ata.curve.BLUE.2000.1300.wins\endcsname{113}
\expandafter\gdef\csname val@ata.curve.BLUE.2000.1400.ci_high\endcsname{87.718}
\expandafter\gdef\csname val@ata.curve.BLUE.2000.1400.ci_low\endcsname{74.478}
\expandafter\gdef\csname val@ata.curve.BLUE.2000.1400.completed\endcsname{128}
\expandafter\gdef\csname val@ata.curve.BLUE.2000.1400.unfinished\endcsname{0}
\expandafter\gdef\csname val@ata.curve.BLUE.2000.1400.win_rate\endcsname{82.031}
\expandafter\gdef\csname val@ata.curve.BLUE.2000.1400.wins\endcsname{105}
\expandafter\gdef\csname val@ata.curve.BLUE.2000.1500.ci_high\endcsname{90.287}
\expandafter\gdef\csname val@ata.curve.BLUE.2000.1500.ci_low\endcsname{77.977}
\expandafter\gdef\csname val@ata.curve.BLUE.2000.1500.completed\endcsname{128}
\expandafter\gdef\csname val@ata.curve.BLUE.2000.1500.unfinished\endcsname{0}
\expandafter\gdef\csname val@ata.curve.BLUE.2000.1500.win_rate\endcsname{85.156}
\expandafter\gdef\csname val@ata.curve.BLUE.2000.1500.wins\endcsname{109}
\expandafter\gdef\csname val@ata.curve.BLUE.2000.1600.ci_high\endcsname{100}
\expandafter\gdef\csname val@ata.curve.BLUE.2000.1600.ci_low\endcsname{97.086}
\expandafter\gdef\csname val@ata.curve.BLUE.2000.1600.completed\endcsname{128}
\expandafter\gdef\csname val@ata.curve.BLUE.2000.1600.unfinished\endcsname{0}
\expandafter\gdef\csname val@ata.curve.BLUE.2000.1600.win_rate\endcsname{100}
\expandafter\gdef\csname val@ata.curve.BLUE.2000.1600.wins\endcsname{128}
\expandafter\gdef\csname val@ata.curve.BLUE.2000.1700.ci_high\endcsname{100}
\expandafter\gdef\csname val@ata.curve.BLUE.2000.1700.ci_low\endcsname{97.086}
\expandafter\gdef\csname val@ata.curve.BLUE.2000.1700.completed\endcsname{128}
\expandafter\gdef\csname val@ata.curve.BLUE.2000.1700.unfinished\endcsname{0}
\expandafter\gdef\csname val@ata.curve.BLUE.2000.1700.win_rate\endcsname{100}
\expandafter\gdef\csname val@ata.curve.BLUE.2000.1700.wins\endcsname{128}
\expandafter\gdef\csname val@ata.curve.BLUE.2000.1800.ci_high\endcsname{91.54}
\expandafter\gdef\csname val@ata.curve.BLUE.2000.1800.ci_low\endcsname{79.758}
\expandafter\gdef\csname val@ata.curve.BLUE.2000.1800.completed\endcsname{128}
\expandafter\gdef\csname val@ata.curve.BLUE.2000.1800.unfinished\endcsname{0}
\expandafter\gdef\csname val@ata.curve.BLUE.2000.1800.win_rate\endcsname{86.719}
\expandafter\gdef\csname val@ata.curve.BLUE.2000.1800.wins\endcsname{111}
\expandafter\gdef\csname val@ata.curve.BLUE.2000.1900.ci_high\endcsname{87.718}
\expandafter\gdef\csname val@ata.curve.BLUE.2000.1900.ci_low\endcsname{74.478}
\expandafter\gdef\csname val@ata.curve.BLUE.2000.1900.completed\endcsname{128}
\expandafter\gdef\csname val@ata.curve.BLUE.2000.1900.unfinished\endcsname{0}
\expandafter\gdef\csname val@ata.curve.BLUE.2000.1900.win_rate\endcsname{82.031}
\expandafter\gdef\csname val@ata.curve.BLUE.2000.1900.wins\endcsname{105}
\expandafter\gdef\csname val@ata.curve.BLUE.2000.200.ci_high\endcsname{95.701}
\expandafter\gdef\csname val@ata.curve.BLUE.2000.200.ci_low\endcsname{86.215}
\expandafter\gdef\csname val@ata.curve.BLUE.2000.200.completed\endcsname{128}
\expandafter\gdef\csname val@ata.curve.BLUE.2000.200.unfinished\endcsname{0}
\expandafter\gdef\csname val@ata.curve.BLUE.2000.200.win_rate\endcsname{92.188}
\expandafter\gdef\csname val@ata.curve.BLUE.2000.200.wins\endcsname{118}
\expandafter\gdef\csname val@ata.curve.BLUE.2000.2000.ci_high\endcsname{87.064}
\expandafter\gdef\csname val@ata.curve.BLUE.2000.2000.ci_low\endcsname{73.615}
\expandafter\gdef\csname val@ata.curve.BLUE.2000.2000.completed\endcsname{128}
\expandafter\gdef\csname val@ata.curve.BLUE.2000.2000.unfinished\endcsname{0}
\expandafter\gdef\csname val@ata.curve.BLUE.2000.2000.win_rate\endcsname{81.25}
\expandafter\gdef\csname val@ata.curve.BLUE.2000.2000.wins\endcsname{104}
\expandafter\gdef\csname val@ata.curve.BLUE.2000.2100.ci_high\endcsname{85.079}
\expandafter\gdef\csname val@ata.curve.BLUE.2000.2100.ci_low\endcsname{71.049}
\expandafter\gdef\csname val@ata.curve.BLUE.2000.2100.completed\endcsname{128}
\expandafter\gdef\csname val@ata.curve.BLUE.2000.2100.unfinished\endcsname{0}
\expandafter\gdef\csname val@ata.curve.BLUE.2000.2100.win_rate\endcsname{78.906}
\expandafter\gdef\csname val@ata.curve.BLUE.2000.2100.wins\endcsname{101}
\expandafter\gdef\csname val@ata.curve.BLUE.2000.2200.ci_high\endcsname{85.079}
\expandafter\gdef\csname val@ata.curve.BLUE.2000.2200.ci_low\endcsname{71.049}
\expandafter\gdef\csname val@ata.curve.BLUE.2000.2200.completed\endcsname{128}
\expandafter\gdef\csname val@ata.curve.BLUE.2000.2200.unfinished\endcsname{0}
\expandafter\gdef\csname val@ata.curve.BLUE.2000.2200.win_rate\endcsname{78.906}
\expandafter\gdef\csname val@ata.curve.BLUE.2000.2200.wins\endcsname{101}
\expandafter\gdef\csname val@ata.curve.BLUE.2000.2300.ci_high\endcsname{81.013}
\expandafter\gdef\csname val@ata.curve.BLUE.2000.2300.ci_low\endcsname{66.013}
\expandafter\gdef\csname val@ata.curve.BLUE.2000.2300.completed\endcsname{128}
\expandafter\gdef\csname val@ata.curve.BLUE.2000.2300.unfinished\endcsname{0}
\expandafter\gdef\csname val@ata.curve.BLUE.2000.2300.win_rate\endcsname{74.219}
\expandafter\gdef\csname val@ata.curve.BLUE.2000.2300.wins\endcsname{95}
\expandafter\gdef\csname val@ata.curve.BLUE.2000.2400.ci_high\endcsname{90.916}
\expandafter\gdef\csname val@ata.curve.BLUE.2000.2400.ci_low\endcsname{78.865}
\expandafter\gdef\csname val@ata.curve.BLUE.2000.2400.completed\endcsname{128}
\expandafter\gdef\csname val@ata.curve.BLUE.2000.2400.unfinished\endcsname{0}
\expandafter\gdef\csname val@ata.curve.BLUE.2000.2400.win_rate\endcsname{85.938}
\expandafter\gdef\csname val@ata.curve.BLUE.2000.2400.wins\endcsname{110}
\expandafter\gdef\csname val@ata.curve.BLUE.2000.2500.ci_high\endcsname{85.744}
\expandafter\gdef\csname val@ata.curve.BLUE.2000.2500.ci_low\endcsname{71.901}
\expandafter\gdef\csname val@ata.curve.BLUE.2000.2500.completed\endcsname{128}
\expandafter\gdef\csname val@ata.curve.BLUE.2000.2500.unfinished\endcsname{0}
\expandafter\gdef\csname val@ata.curve.BLUE.2000.2500.win_rate\endcsname{79.688}
\expandafter\gdef\csname val@ata.curve.BLUE.2000.2500.wins\endcsname{102}
\expandafter\gdef\csname val@ata.curve.BLUE.2000.2600.ci_high\endcsname{83.737}
\expandafter\gdef\csname val@ata.curve.BLUE.2000.2600.ci_low\endcsname{69.357}
\expandafter\gdef\csname val@ata.curve.BLUE.2000.2600.completed\endcsname{128}
\expandafter\gdef\csname val@ata.curve.BLUE.2000.2600.unfinished\endcsname{0}
\expandafter\gdef\csname val@ata.curve.BLUE.2000.2600.win_rate\endcsname{77.344}
\expandafter\gdef\csname val@ata.curve.BLUE.2000.2600.wins\endcsname{99}
\expandafter\gdef\csname val@ata.curve.BLUE.2000.2700.ci_high\endcsname{99.862}
\expandafter\gdef\csname val@ata.curve.BLUE.2000.2700.ci_low\endcsname{95.707}
\expandafter\gdef\csname val@ata.curve.BLUE.2000.2700.completed\endcsname{128}
\expandafter\gdef\csname val@ata.curve.BLUE.2000.2700.unfinished\endcsname{0}
\expandafter\gdef\csname val@ata.curve.BLUE.2000.2700.win_rate\endcsname{99.219}
\expandafter\gdef\csname val@ata.curve.BLUE.2000.2700.wins\endcsname{127}
\expandafter\gdef\csname val@ata.curve.BLUE.2000.2800.ci_high\endcsname{80.324}
\expandafter\gdef\csname val@ata.curve.BLUE.2000.2800.ci_low\endcsname{65.185}
\expandafter\gdef\csname val@ata.curve.BLUE.2000.2800.completed\endcsname{128}
\expandafter\gdef\csname val@ata.curve.BLUE.2000.2800.unfinished\endcsname{0}
\expandafter\gdef\csname val@ata.curve.BLUE.2000.2800.win_rate\endcsname{73.438}
\expandafter\gdef\csname val@ata.curve.BLUE.2000.2800.wins\endcsname{94}
\expandafter\gdef\csname val@ata.curve.BLUE.2000.2900.ci_high\endcsname{81.699}
\expandafter\gdef\csname val@ata.curve.BLUE.2000.2900.ci_low\endcsname{66.844}
\expandafter\gdef\csname val@ata.curve.BLUE.2000.2900.completed\endcsname{128}
\expandafter\gdef\csname val@ata.curve.BLUE.2000.2900.unfinished\endcsname{0}
\expandafter\gdef\csname val@ata.curve.BLUE.2000.2900.win_rate\endcsname{75}
\expandafter\gdef\csname val@ata.curve.BLUE.2000.2900.wins\endcsname{96}
\expandafter\gdef\csname val@ata.curve.BLUE.2000.300.ci_high\endcsname{90.916}
\expandafter\gdef\csname val@ata.curve.BLUE.2000.300.ci_low\endcsname{78.865}
\expandafter\gdef\csname val@ata.curve.BLUE.2000.300.completed\endcsname{128}
\expandafter\gdef\csname val@ata.curve.BLUE.2000.300.unfinished\endcsname{0}
\expandafter\gdef\csname val@ata.curve.BLUE.2000.300.win_rate\endcsname{85.938}
\expandafter\gdef\csname val@ata.curve.BLUE.2000.300.wins\endcsname{110}
\expandafter\gdef\csname val@ata.curve.BLUE.2000.3000.ci_high\endcsname{83.061}
\expandafter\gdef\csname val@ata.curve.BLUE.2000.3000.ci_low\endcsname{68.516}
\expandafter\gdef\csname val@ata.curve.BLUE.2000.3000.completed\endcsname{128}
\expandafter\gdef\csname val@ata.curve.BLUE.2000.3000.unfinished\endcsname{0}
\expandafter\gdef\csname val@ata.curve.BLUE.2000.3000.win_rate\endcsname{76.562}
\expandafter\gdef\csname val@ata.curve.BLUE.2000.3000.wins\endcsname{98}
\expandafter\gdef\csname val@ata.curve.BLUE.2000.3100.ci_high\endcsname{77.542}
\expandafter\gdef\csname val@ata.curve.BLUE.2000.3100.ci_low\endcsname{61.899}
\expandafter\gdef\csname val@ata.curve.BLUE.2000.3100.completed\endcsname{128}
\expandafter\gdef\csname val@ata.curve.BLUE.2000.3100.unfinished\endcsname{0}
\expandafter\gdef\csname val@ata.curve.BLUE.2000.3100.win_rate\endcsname{70.312}
\expandafter\gdef\csname val@ata.curve.BLUE.2000.3100.wins\endcsname{90}
\expandafter\gdef\csname val@ata.curve.BLUE.2000.3200.ci_high\endcsname{96.799}
\expandafter\gdef\csname val@ata.curve.BLUE.2000.3200.ci_low\endcsname{88.151}
\expandafter\gdef\csname val@ata.curve.BLUE.2000.3200.completed\endcsname{128}
\expandafter\gdef\csname val@ata.curve.BLUE.2000.3200.unfinished\endcsname{0}
\expandafter\gdef\csname val@ata.curve.BLUE.2000.3200.win_rate\endcsname{93.75}
\expandafter\gdef\csname val@ata.curve.BLUE.2000.3200.wins\endcsname{120}
\expandafter\gdef\csname val@ata.curve.BLUE.2000.3300.ci_high\endcsname{100}
\expandafter\gdef\csname val@ata.curve.BLUE.2000.3300.ci_low\endcsname{97.086}
\expandafter\gdef\csname val@ata.curve.BLUE.2000.3300.completed\endcsname{128}
\expandafter\gdef\csname val@ata.curve.BLUE.2000.3300.unfinished\endcsname{0}
\expandafter\gdef\csname val@ata.curve.BLUE.2000.3300.win_rate\endcsname{100}
\expandafter\gdef\csname val@ata.curve.BLUE.2000.3300.wins\endcsname{128}
\expandafter\gdef\csname val@ata.curve.BLUE.2000.3400.ci_high\endcsname{100}
\expandafter\gdef\csname val@ata.curve.BLUE.2000.3400.ci_low\endcsname{97.086}
\expandafter\gdef\csname val@ata.curve.BLUE.2000.3400.completed\endcsname{128}
\expandafter\gdef\csname val@ata.curve.BLUE.2000.3400.unfinished\endcsname{0}
\expandafter\gdef\csname val@ata.curve.BLUE.2000.3400.win_rate\endcsname{100}
\expandafter\gdef\csname val@ata.curve.BLUE.2000.3400.wins\endcsname{128}
\expandafter\gdef\csname val@ata.curve.BLUE.2000.3500.ci_high\endcsname{100}
\expandafter\gdef\csname val@ata.curve.BLUE.2000.3500.ci_low\endcsname{97.086}
\expandafter\gdef\csname val@ata.curve.BLUE.2000.3500.completed\endcsname{128}
\expandafter\gdef\csname val@ata.curve.BLUE.2000.3500.unfinished\endcsname{0}
\expandafter\gdef\csname val@ata.curve.BLUE.2000.3500.win_rate\endcsname{100}
\expandafter\gdef\csname val@ata.curve.BLUE.2000.3500.wins\endcsname{128}
\expandafter\gdef\csname val@ata.curve.BLUE.2000.3600.ci_high\endcsname{100}
\expandafter\gdef\csname val@ata.curve.BLUE.2000.3600.ci_low\endcsname{97.086}
\expandafter\gdef\csname val@ata.curve.BLUE.2000.3600.completed\endcsname{128}
\expandafter\gdef\csname val@ata.curve.BLUE.2000.3600.unfinished\endcsname{0}
\expandafter\gdef\csname val@ata.curve.BLUE.2000.3600.win_rate\endcsname{100}
\expandafter\gdef\csname val@ata.curve.BLUE.2000.3600.wins\endcsname{128}
\expandafter\gdef\csname val@ata.curve.BLUE.2000.3700.ci_high\endcsname{100}
\expandafter\gdef\csname val@ata.curve.BLUE.2000.3700.ci_low\endcsname{97.086}
\expandafter\gdef\csname val@ata.curve.BLUE.2000.3700.completed\endcsname{128}
\expandafter\gdef\csname val@ata.curve.BLUE.2000.3700.unfinished\endcsname{0}
\expandafter\gdef\csname val@ata.curve.BLUE.2000.3700.win_rate\endcsname{100}
\expandafter\gdef\csname val@ata.curve.BLUE.2000.3700.wins\endcsname{128}
\expandafter\gdef\csname val@ata.curve.BLUE.2000.3800.ci_high\endcsname{100}
\expandafter\gdef\csname val@ata.curve.BLUE.2000.3800.ci_low\endcsname{97.086}
\expandafter\gdef\csname val@ata.curve.BLUE.2000.3800.completed\endcsname{128}
\expandafter\gdef\csname val@ata.curve.BLUE.2000.3800.unfinished\endcsname{0}
\expandafter\gdef\csname val@ata.curve.BLUE.2000.3800.win_rate\endcsname{100}
\expandafter\gdef\csname val@ata.curve.BLUE.2000.3800.wins\endcsname{128}
\expandafter\gdef\csname val@ata.curve.BLUE.2000.3900.ci_high\endcsname{100}
\expandafter\gdef\csname val@ata.curve.BLUE.2000.3900.ci_low\endcsname{97.086}
\expandafter\gdef\csname val@ata.curve.BLUE.2000.3900.completed\endcsname{128}
\expandafter\gdef\csname val@ata.curve.BLUE.2000.3900.unfinished\endcsname{0}
\expandafter\gdef\csname val@ata.curve.BLUE.2000.3900.win_rate\endcsname{100}
\expandafter\gdef\csname val@ata.curve.BLUE.2000.3900.wins\endcsname{128}
\expandafter\gdef\csname val@ata.curve.BLUE.2000.400.ci_high\endcsname{91.54}
\expandafter\gdef\csname val@ata.curve.BLUE.2000.400.ci_low\endcsname{79.758}
\expandafter\gdef\csname val@ata.curve.BLUE.2000.400.completed\endcsname{128}
\expandafter\gdef\csname val@ata.curve.BLUE.2000.400.unfinished\endcsname{0}
\expandafter\gdef\csname val@ata.curve.BLUE.2000.400.win_rate\endcsname{86.719}
\expandafter\gdef\csname val@ata.curve.BLUE.2000.400.wins\endcsname{111}
\expandafter\gdef\csname val@ata.curve.BLUE.2000.4000.ci_high\endcsname{100}
\expandafter\gdef\csname val@ata.curve.BLUE.2000.4000.ci_low\endcsname{97.086}
\expandafter\gdef\csname val@ata.curve.BLUE.2000.4000.completed\endcsname{128}
\expandafter\gdef\csname val@ata.curve.BLUE.2000.4000.unfinished\endcsname{0}
\expandafter\gdef\csname val@ata.curve.BLUE.2000.4000.win_rate\endcsname{100}
\expandafter\gdef\csname val@ata.curve.BLUE.2000.4000.wins\endcsname{128}
\expandafter\gdef\csname val@ata.curve.BLUE.2000.500.ci_high\endcsname{90.287}
\expandafter\gdef\csname val@ata.curve.BLUE.2000.500.ci_low\endcsname{77.977}
\expandafter\gdef\csname val@ata.curve.BLUE.2000.500.completed\endcsname{128}
\expandafter\gdef\csname val@ata.curve.BLUE.2000.500.unfinished\endcsname{0}
\expandafter\gdef\csname val@ata.curve.BLUE.2000.500.win_rate\endcsname{85.156}
\expandafter\gdef\csname val@ata.curve.BLUE.2000.500.wins\endcsname{109}
\expandafter\gdef\csname val@ata.curve.BLUE.2000.600.ci_high\endcsname{87.718}
\expandafter\gdef\csname val@ata.curve.BLUE.2000.600.ci_low\endcsname{74.478}
\expandafter\gdef\csname val@ata.curve.BLUE.2000.600.completed\endcsname{128}
\expandafter\gdef\csname val@ata.curve.BLUE.2000.600.unfinished\endcsname{0}
\expandafter\gdef\csname val@ata.curve.BLUE.2000.600.win_rate\endcsname{82.031}
\expandafter\gdef\csname val@ata.curve.BLUE.2000.600.wins\endcsname{105}
\expandafter\gdef\csname val@ata.curve.BLUE.2000.700.ci_high\endcsname{89.652}
\expandafter\gdef\csname val@ata.curve.BLUE.2000.700.ci_low\endcsname{77.095}
\expandafter\gdef\csname val@ata.curve.BLUE.2000.700.completed\endcsname{128}
\expandafter\gdef\csname val@ata.curve.BLUE.2000.700.unfinished\endcsname{0}
\expandafter\gdef\csname val@ata.curve.BLUE.2000.700.win_rate\endcsname{84.375}
\expandafter\gdef\csname val@ata.curve.BLUE.2000.700.wins\endcsname{108}
\expandafter\gdef\csname val@ata.curve.BLUE.2000.800.ci_high\endcsname{82.381}
\expandafter\gdef\csname val@ata.curve.BLUE.2000.800.ci_low\endcsname{67.679}
\expandafter\gdef\csname val@ata.curve.BLUE.2000.800.completed\endcsname{128}
\expandafter\gdef\csname val@ata.curve.BLUE.2000.800.unfinished\endcsname{0}
\expandafter\gdef\csname val@ata.curve.BLUE.2000.800.win_rate\endcsname{75.781}
\expandafter\gdef\csname val@ata.curve.BLUE.2000.800.wins\endcsname{97}
\expandafter\gdef\csname val@ata.curve.BLUE.2000.900.ci_high\endcsname{89.012}
\expandafter\gdef\csname val@ata.curve.BLUE.2000.900.ci_low\endcsname{76.218}
\expandafter\gdef\csname val@ata.curve.BLUE.2000.900.completed\endcsname{128}
\expandafter\gdef\csname val@ata.curve.BLUE.2000.900.unfinished\endcsname{0}
\expandafter\gdef\csname val@ata.curve.BLUE.2000.900.win_rate\endcsname{83.594}
\expandafter\gdef\csname val@ata.curve.BLUE.2000.900.wins\endcsname{107}
\expandafter\gdef\csname val@ata.curve.BLUE.2000.mean_win_rate\endcsname{86.966}
\expandafter\gdef\csname val@ata.curve.BLUE.4000.0.ci_high\endcsname{100}
\expandafter\gdef\csname val@ata.curve.BLUE.4000.0.ci_low\endcsname{97.086}
\expandafter\gdef\csname val@ata.curve.BLUE.4000.0.completed\endcsname{128}
\expandafter\gdef\csname val@ata.curve.BLUE.4000.0.unfinished\endcsname{0}
\expandafter\gdef\csname val@ata.curve.BLUE.4000.0.win_rate\endcsname{100}
\expandafter\gdef\csname val@ata.curve.BLUE.4000.0.wins\endcsname{128}
\expandafter\gdef\csname val@ata.curve.BLUE.4000.100.ci_high\endcsname{89.652}
\expandafter\gdef\csname val@ata.curve.BLUE.4000.100.ci_low\endcsname{77.095}
\expandafter\gdef\csname val@ata.curve.BLUE.4000.100.completed\endcsname{128}
\expandafter\gdef\csname val@ata.curve.BLUE.4000.100.unfinished\endcsname{0}
\expandafter\gdef\csname val@ata.curve.BLUE.4000.100.win_rate\endcsname{84.375}
\expandafter\gdef\csname val@ata.curve.BLUE.4000.100.wins\endcsname{108}
\expandafter\gdef\csname val@ata.curve.BLUE.4000.1000.ci_high\endcsname{81.699}
\expandafter\gdef\csname val@ata.curve.BLUE.4000.1000.ci_low\endcsname{66.844}
\expandafter\gdef\csname val@ata.curve.BLUE.4000.1000.completed\endcsname{128}
\expandafter\gdef\csname val@ata.curve.BLUE.4000.1000.unfinished\endcsname{0}
\expandafter\gdef\csname val@ata.curve.BLUE.4000.1000.win_rate\endcsname{75}
\expandafter\gdef\csname val@ata.curve.BLUE.4000.1000.wins\endcsname{96}
\expandafter\gdef\csname val@ata.curve.BLUE.4000.1100.ci_high\endcsname{85.079}
\expandafter\gdef\csname val@ata.curve.BLUE.4000.1100.ci_low\endcsname{71.049}
\expandafter\gdef\csname val@ata.curve.BLUE.4000.1100.completed\endcsname{128}
\expandafter\gdef\csname val@ata.curve.BLUE.4000.1100.unfinished\endcsname{0}
\expandafter\gdef\csname val@ata.curve.BLUE.4000.1100.win_rate\endcsname{78.906}
\expandafter\gdef\csname val@ata.curve.BLUE.4000.1100.wins\endcsname{101}
\expandafter\gdef\csname val@ata.curve.BLUE.4000.1200.ci_high\endcsname{85.744}
\expandafter\gdef\csname val@ata.curve.BLUE.4000.1200.ci_low\endcsname{71.901}
\expandafter\gdef\csname val@ata.curve.BLUE.4000.1200.completed\endcsname{128}
\expandafter\gdef\csname val@ata.curve.BLUE.4000.1200.unfinished\endcsname{0}
\expandafter\gdef\csname val@ata.curve.BLUE.4000.1200.win_rate\endcsname{79.688}
\expandafter\gdef\csname val@ata.curve.BLUE.4000.1200.wins\endcsname{102}
\expandafter\gdef\csname val@ata.curve.BLUE.4000.1300.ci_high\endcsname{84.409}
\expandafter\gdef\csname val@ata.curve.BLUE.4000.1300.ci_low\endcsname{70.202}
\expandafter\gdef\csname val@ata.curve.BLUE.4000.1300.completed\endcsname{128}
\expandafter\gdef\csname val@ata.curve.BLUE.4000.1300.unfinished\endcsname{0}
\expandafter\gdef\csname val@ata.curve.BLUE.4000.1300.win_rate\endcsname{78.125}
\expandafter\gdef\csname val@ata.curve.BLUE.4000.1300.wins\endcsname{100}
\expandafter\gdef\csname val@ata.curve.BLUE.4000.1400.ci_high\endcsname{79.633}
\expandafter\gdef\csname val@ata.curve.BLUE.4000.1400.ci_low\endcsname{64.359}
\expandafter\gdef\csname val@ata.curve.BLUE.4000.1400.completed\endcsname{128}
\expandafter\gdef\csname val@ata.curve.BLUE.4000.1400.unfinished\endcsname{0}
\expandafter\gdef\csname val@ata.curve.BLUE.4000.1400.win_rate\endcsname{72.656}
\expandafter\gdef\csname val@ata.curve.BLUE.4000.1400.wins\endcsname{93}
\expandafter\gdef\csname val@ata.curve.BLUE.4000.1500.ci_high\endcsname{87.718}
\expandafter\gdef\csname val@ata.curve.BLUE.4000.1500.ci_low\endcsname{74.478}
\expandafter\gdef\csname val@ata.curve.BLUE.4000.1500.completed\endcsname{128}
\expandafter\gdef\csname val@ata.curve.BLUE.4000.1500.unfinished\endcsname{0}
\expandafter\gdef\csname val@ata.curve.BLUE.4000.1500.win_rate\endcsname{82.031}
\expandafter\gdef\csname val@ata.curve.BLUE.4000.1500.wins\endcsname{105}
\expandafter\gdef\csname val@ata.curve.BLUE.4000.1600.ci_high\endcsname{100}
\expandafter\gdef\csname val@ata.curve.BLUE.4000.1600.ci_low\endcsname{97.086}
\expandafter\gdef\csname val@ata.curve.BLUE.4000.1600.completed\endcsname{128}
\expandafter\gdef\csname val@ata.curve.BLUE.4000.1600.unfinished\endcsname{0}
\expandafter\gdef\csname val@ata.curve.BLUE.4000.1600.win_rate\endcsname{100}
\expandafter\gdef\csname val@ata.curve.BLUE.4000.1600.wins\endcsname{128}
\expandafter\gdef\csname val@ata.curve.BLUE.4000.1700.ci_high\endcsname{100}
\expandafter\gdef\csname val@ata.curve.BLUE.4000.1700.ci_low\endcsname{97.086}
\expandafter\gdef\csname val@ata.curve.BLUE.4000.1700.completed\endcsname{128}
\expandafter\gdef\csname val@ata.curve.BLUE.4000.1700.unfinished\endcsname{0}
\expandafter\gdef\csname val@ata.curve.BLUE.4000.1700.win_rate\endcsname{100}
\expandafter\gdef\csname val@ata.curve.BLUE.4000.1700.wins\endcsname{128}
\expandafter\gdef\csname val@ata.curve.BLUE.4000.1800.ci_high\endcsname{90.916}
\expandafter\gdef\csname val@ata.curve.BLUE.4000.1800.ci_low\endcsname{78.865}
\expandafter\gdef\csname val@ata.curve.BLUE.4000.1800.completed\endcsname{128}
\expandafter\gdef\csname val@ata.curve.BLUE.4000.1800.unfinished\endcsname{0}
\expandafter\gdef\csname val@ata.curve.BLUE.4000.1800.win_rate\endcsname{85.938}
\expandafter\gdef\csname val@ata.curve.BLUE.4000.1800.wins\endcsname{110}
\expandafter\gdef\csname val@ata.curve.BLUE.4000.1900.ci_high\endcsname{97.834}
\expandafter\gdef\csname val@ata.curve.BLUE.4000.1900.ci_low\endcsname{90.15}
\expandafter\gdef\csname val@ata.curve.BLUE.4000.1900.completed\endcsname{128}
\expandafter\gdef\csname val@ata.curve.BLUE.4000.1900.unfinished\endcsname{0}
\expandafter\gdef\csname val@ata.curve.BLUE.4000.1900.win_rate\endcsname{95.312}
\expandafter\gdef\csname val@ata.curve.BLUE.4000.1900.wins\endcsname{122}
\expandafter\gdef\csname val@ata.curve.BLUE.4000.200.ci_high\endcsname{90.916}
\expandafter\gdef\csname val@ata.curve.BLUE.4000.200.ci_low\endcsname{78.865}
\expandafter\gdef\csname val@ata.curve.BLUE.4000.200.completed\endcsname{128}
\expandafter\gdef\csname val@ata.curve.BLUE.4000.200.unfinished\endcsname{0}
\expandafter\gdef\csname val@ata.curve.BLUE.4000.200.win_rate\endcsname{85.938}
\expandafter\gdef\csname val@ata.curve.BLUE.4000.200.wins\endcsname{110}
\expandafter\gdef\csname val@ata.curve.BLUE.4000.2000.ci_high\endcsname{84.409}
\expandafter\gdef\csname val@ata.curve.BLUE.4000.2000.ci_low\endcsname{70.202}
\expandafter\gdef\csname val@ata.curve.BLUE.4000.2000.completed\endcsname{128}
\expandafter\gdef\csname val@ata.curve.BLUE.4000.2000.unfinished\endcsname{0}
\expandafter\gdef\csname val@ata.curve.BLUE.4000.2000.win_rate\endcsname{78.125}
\expandafter\gdef\csname val@ata.curve.BLUE.4000.2000.wins\endcsname{100}
\expandafter\gdef\csname val@ata.curve.BLUE.4000.2100.ci_high\endcsname{90.916}
\expandafter\gdef\csname val@ata.curve.BLUE.4000.2100.ci_low\endcsname{78.865}
\expandafter\gdef\csname val@ata.curve.BLUE.4000.2100.completed\endcsname{128}
\expandafter\gdef\csname val@ata.curve.BLUE.4000.2100.unfinished\endcsname{0}
\expandafter\gdef\csname val@ata.curve.BLUE.4000.2100.win_rate\endcsname{85.938}
\expandafter\gdef\csname val@ata.curve.BLUE.4000.2100.wins\endcsname{110}
\expandafter\gdef\csname val@ata.curve.BLUE.4000.2200.ci_high\endcsname{85.079}
\expandafter\gdef\csname val@ata.curve.BLUE.4000.2200.ci_low\endcsname{71.049}
\expandafter\gdef\csname val@ata.curve.BLUE.4000.2200.completed\endcsname{128}
\expandafter\gdef\csname val@ata.curve.BLUE.4000.2200.unfinished\endcsname{0}
\expandafter\gdef\csname val@ata.curve.BLUE.4000.2200.win_rate\endcsname{78.906}
\expandafter\gdef\csname val@ata.curve.BLUE.4000.2200.wins\endcsname{101}
\expandafter\gdef\csname val@ata.curve.BLUE.4000.2300.ci_high\endcsname{92.768}
\expandafter\gdef\csname val@ata.curve.BLUE.4000.2300.ci_low\endcsname{81.563}
\expandafter\gdef\csname val@ata.curve.BLUE.4000.2300.completed\endcsname{128}
\expandafter\gdef\csname val@ata.curve.BLUE.4000.2300.unfinished\endcsname{0}
\expandafter\gdef\csname val@ata.curve.BLUE.4000.2300.win_rate\endcsname{88.281}
\expandafter\gdef\csname val@ata.curve.BLUE.4000.2300.wins\endcsname{113}
\expandafter\gdef\csname val@ata.curve.BLUE.4000.2400.ci_high\endcsname{89.652}
\expandafter\gdef\csname val@ata.curve.BLUE.4000.2400.ci_low\endcsname{77.095}
\expandafter\gdef\csname val@ata.curve.BLUE.4000.2400.completed\endcsname{128}
\expandafter\gdef\csname val@ata.curve.BLUE.4000.2400.unfinished\endcsname{0}
\expandafter\gdef\csname val@ata.curve.BLUE.4000.2400.win_rate\endcsname{84.375}
\expandafter\gdef\csname val@ata.curve.BLUE.4000.2400.wins\endcsname{108}
\expandafter\gdef\csname val@ata.curve.BLUE.4000.2500.ci_high\endcsname{65.279}
\expandafter\gdef\csname val@ata.curve.BLUE.4000.2500.ci_low\endcsname{48.374}
\expandafter\gdef\csname val@ata.curve.BLUE.4000.2500.completed\endcsname{128}
\expandafter\gdef\csname val@ata.curve.BLUE.4000.2500.unfinished\endcsname{0}
\expandafter\gdef\csname val@ata.curve.BLUE.4000.2500.win_rate\endcsname{57.031}
\expandafter\gdef\csname val@ata.curve.BLUE.4000.2500.wins\endcsname{73}
\expandafter\gdef\csname val@ata.curve.BLUE.4000.2600.ci_high\endcsname{81.699}
\expandafter\gdef\csname val@ata.curve.BLUE.4000.2600.ci_low\endcsname{66.844}
\expandafter\gdef\csname val@ata.curve.BLUE.4000.2600.completed\endcsname{128}
\expandafter\gdef\csname val@ata.curve.BLUE.4000.2600.unfinished\endcsname{0}
\expandafter\gdef\csname val@ata.curve.BLUE.4000.2600.win_rate\endcsname{75}
\expandafter\gdef\csname val@ata.curve.BLUE.4000.2600.wins\endcsname{96}
\expandafter\gdef\csname val@ata.curve.BLUE.4000.2700.ci_high\endcsname{92.157}
\expandafter\gdef\csname val@ata.curve.BLUE.4000.2700.ci_low\endcsname{80.657}
\expandafter\gdef\csname val@ata.curve.BLUE.4000.2700.completed\endcsname{128}
\expandafter\gdef\csname val@ata.curve.BLUE.4000.2700.unfinished\endcsname{0}
\expandafter\gdef\csname val@ata.curve.BLUE.4000.2700.win_rate\endcsname{87.5}
\expandafter\gdef\csname val@ata.curve.BLUE.4000.2700.wins\endcsname{112}
\expandafter\gdef\csname val@ata.curve.BLUE.4000.2800.ci_high\endcsname{91.54}
\expandafter\gdef\csname val@ata.curve.BLUE.4000.2800.ci_low\endcsname{79.758}
\expandafter\gdef\csname val@ata.curve.BLUE.4000.2800.completed\endcsname{128}
\expandafter\gdef\csname val@ata.curve.BLUE.4000.2800.unfinished\endcsname{0}
\expandafter\gdef\csname val@ata.curve.BLUE.4000.2800.win_rate\endcsname{86.719}
\expandafter\gdef\csname val@ata.curve.BLUE.4000.2800.wins\endcsname{111}
\expandafter\gdef\csname val@ata.curve.BLUE.4000.2900.ci_high\endcsname{99.2}
\expandafter\gdef\csname val@ata.curve.BLUE.4000.2900.ci_low\endcsname{93.336}
\expandafter\gdef\csname val@ata.curve.BLUE.4000.2900.completed\endcsname{128}
\expandafter\gdef\csname val@ata.curve.BLUE.4000.2900.unfinished\endcsname{0}
\expandafter\gdef\csname val@ata.curve.BLUE.4000.2900.win_rate\endcsname{97.656}
\expandafter\gdef\csname val@ata.curve.BLUE.4000.2900.wins\endcsname{125}
\expandafter\gdef\csname val@ata.curve.BLUE.4000.300.ci_high\endcsname{87.718}
\expandafter\gdef\csname val@ata.curve.BLUE.4000.300.ci_low\endcsname{74.478}
\expandafter\gdef\csname val@ata.curve.BLUE.4000.300.completed\endcsname{128}
\expandafter\gdef\csname val@ata.curve.BLUE.4000.300.unfinished\endcsname{0}
\expandafter\gdef\csname val@ata.curve.BLUE.4000.300.win_rate\endcsname{82.031}
\expandafter\gdef\csname val@ata.curve.BLUE.4000.300.wins\endcsname{105}
\expandafter\gdef\csname val@ata.curve.BLUE.4000.3000.ci_high\endcsname{93.372}
\expandafter\gdef\csname val@ata.curve.BLUE.4000.3000.ci_low\endcsname{82.477}
\expandafter\gdef\csname val@ata.curve.BLUE.4000.3000.completed\endcsname{128}
\expandafter\gdef\csname val@ata.curve.BLUE.4000.3000.unfinished\endcsname{0}
\expandafter\gdef\csname val@ata.curve.BLUE.4000.3000.win_rate\endcsname{89.062}
\expandafter\gdef\csname val@ata.curve.BLUE.4000.3000.wins\endcsname{114}
\expandafter\gdef\csname val@ata.curve.BLUE.4000.3100.ci_high\endcsname{95.134}
\expandafter\gdef\csname val@ata.curve.BLUE.4000.3100.ci_low\endcsname{85.266}
\expandafter\gdef\csname val@ata.curve.BLUE.4000.3100.completed\endcsname{128}
\expandafter\gdef\csname val@ata.curve.BLUE.4000.3100.unfinished\endcsname{0}
\expandafter\gdef\csname val@ata.curve.BLUE.4000.3100.win_rate\endcsname{91.406}
\expandafter\gdef\csname val@ata.curve.BLUE.4000.3100.wins\endcsname{117}
\expandafter\gdef\csname val@ata.curve.BLUE.4000.3200.ci_high\endcsname{96.799}
\expandafter\gdef\csname val@ata.curve.BLUE.4000.3200.ci_low\endcsname{88.151}
\expandafter\gdef\csname val@ata.curve.BLUE.4000.3200.completed\endcsname{128}
\expandafter\gdef\csname val@ata.curve.BLUE.4000.3200.unfinished\endcsname{0}
\expandafter\gdef\csname val@ata.curve.BLUE.4000.3200.win_rate\endcsname{93.75}
\expandafter\gdef\csname val@ata.curve.BLUE.4000.3200.wins\endcsname{120}
\expandafter\gdef\csname val@ata.curve.BLUE.4000.3300.ci_high\endcsname{100}
\expandafter\gdef\csname val@ata.curve.BLUE.4000.3300.ci_low\endcsname{97.086}
\expandafter\gdef\csname val@ata.curve.BLUE.4000.3300.completed\endcsname{128}
\expandafter\gdef\csname val@ata.curve.BLUE.4000.3300.unfinished\endcsname{0}
\expandafter\gdef\csname val@ata.curve.BLUE.4000.3300.win_rate\endcsname{100}
\expandafter\gdef\csname val@ata.curve.BLUE.4000.3300.wins\endcsname{128}
\expandafter\gdef\csname val@ata.curve.BLUE.4000.3400.ci_high\endcsname{100}
\expandafter\gdef\csname val@ata.curve.BLUE.4000.3400.ci_low\endcsname{97.086}
\expandafter\gdef\csname val@ata.curve.BLUE.4000.3400.completed\endcsname{128}
\expandafter\gdef\csname val@ata.curve.BLUE.4000.3400.unfinished\endcsname{0}
\expandafter\gdef\csname val@ata.curve.BLUE.4000.3400.win_rate\endcsname{100}
\expandafter\gdef\csname val@ata.curve.BLUE.4000.3400.wins\endcsname{128}
\expandafter\gdef\csname val@ata.curve.BLUE.4000.3500.ci_high\endcsname{100}
\expandafter\gdef\csname val@ata.curve.BLUE.4000.3500.ci_low\endcsname{97.086}
\expandafter\gdef\csname val@ata.curve.BLUE.4000.3500.completed\endcsname{128}
\expandafter\gdef\csname val@ata.curve.BLUE.4000.3500.unfinished\endcsname{0}
\expandafter\gdef\csname val@ata.curve.BLUE.4000.3500.win_rate\endcsname{100}
\expandafter\gdef\csname val@ata.curve.BLUE.4000.3500.wins\endcsname{128}
\expandafter\gdef\csname val@ata.curve.BLUE.4000.3600.ci_high\endcsname{100}
\expandafter\gdef\csname val@ata.curve.BLUE.4000.3600.ci_low\endcsname{97.086}
\expandafter\gdef\csname val@ata.curve.BLUE.4000.3600.completed\endcsname{128}
\expandafter\gdef\csname val@ata.curve.BLUE.4000.3600.unfinished\endcsname{0}
\expandafter\gdef\csname val@ata.curve.BLUE.4000.3600.win_rate\endcsname{100}
\expandafter\gdef\csname val@ata.curve.BLUE.4000.3600.wins\endcsname{128}
\expandafter\gdef\csname val@ata.curve.BLUE.4000.3700.ci_high\endcsname{100}
\expandafter\gdef\csname val@ata.curve.BLUE.4000.3700.ci_low\endcsname{97.086}
\expandafter\gdef\csname val@ata.curve.BLUE.4000.3700.completed\endcsname{128}
\expandafter\gdef\csname val@ata.curve.BLUE.4000.3700.unfinished\endcsname{0}
\expandafter\gdef\csname val@ata.curve.BLUE.4000.3700.win_rate\endcsname{100}
\expandafter\gdef\csname val@ata.curve.BLUE.4000.3700.wins\endcsname{128}
\expandafter\gdef\csname val@ata.curve.BLUE.4000.3800.ci_high\endcsname{100}
\expandafter\gdef\csname val@ata.curve.BLUE.4000.3800.ci_low\endcsname{97.086}
\expandafter\gdef\csname val@ata.curve.BLUE.4000.3800.completed\endcsname{128}
\expandafter\gdef\csname val@ata.curve.BLUE.4000.3800.unfinished\endcsname{0}
\expandafter\gdef\csname val@ata.curve.BLUE.4000.3800.win_rate\endcsname{100}
\expandafter\gdef\csname val@ata.curve.BLUE.4000.3800.wins\endcsname{128}
\expandafter\gdef\csname val@ata.curve.BLUE.4000.3900.ci_high\endcsname{100}
\expandafter\gdef\csname val@ata.curve.BLUE.4000.3900.ci_low\endcsname{97.086}
\expandafter\gdef\csname val@ata.curve.BLUE.4000.3900.completed\endcsname{128}
\expandafter\gdef\csname val@ata.curve.BLUE.4000.3900.unfinished\endcsname{0}
\expandafter\gdef\csname val@ata.curve.BLUE.4000.3900.win_rate\endcsname{100}
\expandafter\gdef\csname val@ata.curve.BLUE.4000.3900.wins\endcsname{128}
\expandafter\gdef\csname val@ata.curve.BLUE.4000.400.ci_high\endcsname{89.012}
\expandafter\gdef\csname val@ata.curve.BLUE.4000.400.ci_low\endcsname{76.218}
\expandafter\gdef\csname val@ata.curve.BLUE.4000.400.completed\endcsname{128}
\expandafter\gdef\csname val@ata.curve.BLUE.4000.400.unfinished\endcsname{0}
\expandafter\gdef\csname val@ata.curve.BLUE.4000.400.win_rate\endcsname{83.594}
\expandafter\gdef\csname val@ata.curve.BLUE.4000.400.wins\endcsname{107}
\expandafter\gdef\csname val@ata.curve.BLUE.4000.4000.ci_high\endcsname{100}
\expandafter\gdef\csname val@ata.curve.BLUE.4000.4000.ci_low\endcsname{97.086}
\expandafter\gdef\csname val@ata.curve.BLUE.4000.4000.completed\endcsname{128}
\expandafter\gdef\csname val@ata.curve.BLUE.4000.4000.unfinished\endcsname{0}
\expandafter\gdef\csname val@ata.curve.BLUE.4000.4000.win_rate\endcsname{100}
\expandafter\gdef\csname val@ata.curve.BLUE.4000.4000.wins\endcsname{128}
\expandafter\gdef\csname val@ata.curve.BLUE.4000.500.ci_high\endcsname{73.29}
\expandafter\gdef\csname val@ata.curve.BLUE.4000.500.ci_low\endcsname{57.05}
\expandafter\gdef\csname val@ata.curve.BLUE.4000.500.completed\endcsname{128}
\expandafter\gdef\csname val@ata.curve.BLUE.4000.500.unfinished\endcsname{0}
\expandafter\gdef\csname val@ata.curve.BLUE.4000.500.win_rate\endcsname{65.625}
\expandafter\gdef\csname val@ata.curve.BLUE.4000.500.wins\endcsname{84}
\expandafter\gdef\csname val@ata.curve.BLUE.4000.600.ci_high\endcsname{80.324}
\expandafter\gdef\csname val@ata.curve.BLUE.4000.600.ci_low\endcsname{65.185}
\expandafter\gdef\csname val@ata.curve.BLUE.4000.600.completed\endcsname{128}
\expandafter\gdef\csname val@ata.curve.BLUE.4000.600.unfinished\endcsname{0}
\expandafter\gdef\csname val@ata.curve.BLUE.4000.600.win_rate\endcsname{73.438}
\expandafter\gdef\csname val@ata.curve.BLUE.4000.600.wins\endcsname{94}
\expandafter\gdef\csname val@ata.curve.BLUE.4000.700.ci_high\endcsname{90.916}
\expandafter\gdef\csname val@ata.curve.BLUE.4000.700.ci_low\endcsname{78.865}
\expandafter\gdef\csname val@ata.curve.BLUE.4000.700.completed\endcsname{128}
\expandafter\gdef\csname val@ata.curve.BLUE.4000.700.unfinished\endcsname{0}
\expandafter\gdef\csname val@ata.curve.BLUE.4000.700.win_rate\endcsname{85.938}
\expandafter\gdef\csname val@ata.curve.BLUE.4000.700.wins\endcsname{110}
\expandafter\gdef\csname val@ata.curve.BLUE.4000.800.ci_high\endcsname{69.681}
\expandafter\gdef\csname val@ata.curve.BLUE.4000.800.ci_low\endcsname{53.073}
\expandafter\gdef\csname val@ata.curve.BLUE.4000.800.completed\endcsname{128}
\expandafter\gdef\csname val@ata.curve.BLUE.4000.800.unfinished\endcsname{0}
\expandafter\gdef\csname val@ata.curve.BLUE.4000.800.win_rate\endcsname{61.719}
\expandafter\gdef\csname val@ata.curve.BLUE.4000.800.wins\endcsname{79}
\expandafter\gdef\csname val@ata.curve.BLUE.4000.900.ci_high\endcsname{92.768}
\expandafter\gdef\csname val@ata.curve.BLUE.4000.900.ci_low\endcsname{81.563}
\expandafter\gdef\csname val@ata.curve.BLUE.4000.900.completed\endcsname{128}
\expandafter\gdef\csname val@ata.curve.BLUE.4000.900.unfinished\endcsname{0}
\expandafter\gdef\csname val@ata.curve.BLUE.4000.900.win_rate\endcsname{88.281}
\expandafter\gdef\csname val@ata.curve.BLUE.4000.900.wins\endcsname{113}
\expandafter\gdef\csname val@ata.curve.BLUE.4000.mean_win_rate\endcsname{86.643}
\expandafter\gdef\csname val@ata.curve.BLUE.500.0.ci_high\endcsname{99.862}
\expandafter\gdef\csname val@ata.curve.BLUE.500.0.ci_low\endcsname{95.707}
\expandafter\gdef\csname val@ata.curve.BLUE.500.0.completed\endcsname{128}
\expandafter\gdef\csname val@ata.curve.BLUE.500.0.unfinished\endcsname{0}
\expandafter\gdef\csname val@ata.curve.BLUE.500.0.win_rate\endcsname{99.219}
\expandafter\gdef\csname val@ata.curve.BLUE.500.0.wins\endcsname{127}
\expandafter\gdef\csname val@ata.curve.BLUE.500.100.ci_high\endcsname{97.326}
\expandafter\gdef\csname val@ata.curve.BLUE.500.100.ci_low\endcsname{89.142}
\expandafter\gdef\csname val@ata.curve.BLUE.500.100.completed\endcsname{128}
\expandafter\gdef\csname val@ata.curve.BLUE.500.100.unfinished\endcsname{0}
\expandafter\gdef\csname val@ata.curve.BLUE.500.100.win_rate\endcsname{94.531}
\expandafter\gdef\csname val@ata.curve.BLUE.500.100.wins\endcsname{121}
\expandafter\gdef\csname val@ata.curve.BLUE.500.1000.ci_high\endcsname{81.013}
\expandafter\gdef\csname val@ata.curve.BLUE.500.1000.ci_low\endcsname{66.013}
\expandafter\gdef\csname val@ata.curve.BLUE.500.1000.completed\endcsname{128}
\expandafter\gdef\csname val@ata.curve.BLUE.500.1000.unfinished\endcsname{0}
\expandafter\gdef\csname val@ata.curve.BLUE.500.1000.win_rate\endcsname{74.219}
\expandafter\gdef\csname val@ata.curve.BLUE.500.1000.wins\endcsname{95}
\expandafter\gdef\csname val@ata.curve.BLUE.500.1100.ci_high\endcsname{87.718}
\expandafter\gdef\csname val@ata.curve.BLUE.500.1100.ci_low\endcsname{74.478}
\expandafter\gdef\csname val@ata.curve.BLUE.500.1100.completed\endcsname{128}
\expandafter\gdef\csname val@ata.curve.BLUE.500.1100.unfinished\endcsname{0}
\expandafter\gdef\csname val@ata.curve.BLUE.500.1100.win_rate\endcsname{82.031}
\expandafter\gdef\csname val@ata.curve.BLUE.500.1100.wins\endcsname{105}
\expandafter\gdef\csname val@ata.curve.BLUE.500.1200.ci_high\endcsname{85.079}
\expandafter\gdef\csname val@ata.curve.BLUE.500.1200.ci_low\endcsname{71.049}
\expandafter\gdef\csname val@ata.curve.BLUE.500.1200.completed\endcsname{128}
\expandafter\gdef\csname val@ata.curve.BLUE.500.1200.unfinished\endcsname{0}
\expandafter\gdef\csname val@ata.curve.BLUE.500.1200.win_rate\endcsname{78.906}
\expandafter\gdef\csname val@ata.curve.BLUE.500.1200.wins\endcsname{101}
\expandafter\gdef\csname val@ata.curve.BLUE.500.1300.ci_high\endcsname{96.799}
\expandafter\gdef\csname val@ata.curve.BLUE.500.1300.ci_low\endcsname{88.151}
\expandafter\gdef\csname val@ata.curve.BLUE.500.1300.completed\endcsname{128}
\expandafter\gdef\csname val@ata.curve.BLUE.500.1300.unfinished\endcsname{0}
\expandafter\gdef\csname val@ata.curve.BLUE.500.1300.win_rate\endcsname{93.75}
\expandafter\gdef\csname val@ata.curve.BLUE.500.1300.wins\endcsname{120}
\expandafter\gdef\csname val@ata.curve.BLUE.500.1400.ci_high\endcsname{93.372}
\expandafter\gdef\csname val@ata.curve.BLUE.500.1400.ci_low\endcsname{82.477}
\expandafter\gdef\csname val@ata.curve.BLUE.500.1400.completed\endcsname{128}
\expandafter\gdef\csname val@ata.curve.BLUE.500.1400.unfinished\endcsname{0}
\expandafter\gdef\csname val@ata.curve.BLUE.500.1400.win_rate\endcsname{89.062}
\expandafter\gdef\csname val@ata.curve.BLUE.500.1400.wins\endcsname{114}
\expandafter\gdef\csname val@ata.curve.BLUE.500.1500.ci_high\endcsname{97.326}
\expandafter\gdef\csname val@ata.curve.BLUE.500.1500.ci_low\endcsname{89.142}
\expandafter\gdef\csname val@ata.curve.BLUE.500.1500.completed\endcsname{128}
\expandafter\gdef\csname val@ata.curve.BLUE.500.1500.unfinished\endcsname{0}
\expandafter\gdef\csname val@ata.curve.BLUE.500.1500.win_rate\endcsname{94.531}
\expandafter\gdef\csname val@ata.curve.BLUE.500.1500.wins\endcsname{121}
\expandafter\gdef\csname val@ata.curve.BLUE.500.1600.ci_high\endcsname{99.57}
\expandafter\gdef\csname val@ata.curve.BLUE.500.1600.ci_low\endcsname{94.482}
\expandafter\gdef\csname val@ata.curve.BLUE.500.1600.completed\endcsname{128}
\expandafter\gdef\csname val@ata.curve.BLUE.500.1600.unfinished\endcsname{0}
\expandafter\gdef\csname val@ata.curve.BLUE.500.1600.win_rate\endcsname{98.438}
\expandafter\gdef\csname val@ata.curve.BLUE.500.1600.wins\endcsname{126}
\expandafter\gdef\csname val@ata.curve.BLUE.500.1700.ci_high\endcsname{100}
\expandafter\gdef\csname val@ata.curve.BLUE.500.1700.ci_low\endcsname{97.086}
\expandafter\gdef\csname val@ata.curve.BLUE.500.1700.completed\endcsname{128}
\expandafter\gdef\csname val@ata.curve.BLUE.500.1700.unfinished\endcsname{0}
\expandafter\gdef\csname val@ata.curve.BLUE.500.1700.win_rate\endcsname{100}
\expandafter\gdef\csname val@ata.curve.BLUE.500.1700.wins\endcsname{128}
\expandafter\gdef\csname val@ata.curve.BLUE.500.1800.ci_high\endcsname{90.916}
\expandafter\gdef\csname val@ata.curve.BLUE.500.1800.ci_low\endcsname{78.865}
\expandafter\gdef\csname val@ata.curve.BLUE.500.1800.completed\endcsname{128}
\expandafter\gdef\csname val@ata.curve.BLUE.500.1800.unfinished\endcsname{0}
\expandafter\gdef\csname val@ata.curve.BLUE.500.1800.win_rate\endcsname{85.938}
\expandafter\gdef\csname val@ata.curve.BLUE.500.1800.wins\endcsname{110}
\expandafter\gdef\csname val@ata.curve.BLUE.500.1900.ci_high\endcsname{85.079}
\expandafter\gdef\csname val@ata.curve.BLUE.500.1900.ci_low\endcsname{71.049}
\expandafter\gdef\csname val@ata.curve.BLUE.500.1900.completed\endcsname{128}
\expandafter\gdef\csname val@ata.curve.BLUE.500.1900.unfinished\endcsname{0}
\expandafter\gdef\csname val@ata.curve.BLUE.500.1900.win_rate\endcsname{78.906}
\expandafter\gdef\csname val@ata.curve.BLUE.500.1900.wins\endcsname{101}
\expandafter\gdef\csname val@ata.curve.BLUE.500.200.ci_high\endcsname{99.2}
\expandafter\gdef\csname val@ata.curve.BLUE.500.200.ci_low\endcsname{93.336}
\expandafter\gdef\csname val@ata.curve.BLUE.500.200.completed\endcsname{128}
\expandafter\gdef\csname val@ata.curve.BLUE.500.200.unfinished\endcsname{0}
\expandafter\gdef\csname val@ata.curve.BLUE.500.200.win_rate\endcsname{97.656}
\expandafter\gdef\csname val@ata.curve.BLUE.500.200.wins\endcsname{125}
\expandafter\gdef\csname val@ata.curve.BLUE.500.2000.ci_high\endcsname{90.916}
\expandafter\gdef\csname val@ata.curve.BLUE.500.2000.ci_low\endcsname{78.865}
\expandafter\gdef\csname val@ata.curve.BLUE.500.2000.completed\endcsname{128}
\expandafter\gdef\csname val@ata.curve.BLUE.500.2000.unfinished\endcsname{0}
\expandafter\gdef\csname val@ata.curve.BLUE.500.2000.win_rate\endcsname{85.938}
\expandafter\gdef\csname val@ata.curve.BLUE.500.2000.wins\endcsname{110}
\expandafter\gdef\csname val@ata.curve.BLUE.500.2100.ci_high\endcsname{83.737}
\expandafter\gdef\csname val@ata.curve.BLUE.500.2100.ci_low\endcsname{69.357}
\expandafter\gdef\csname val@ata.curve.BLUE.500.2100.completed\endcsname{128}
\expandafter\gdef\csname val@ata.curve.BLUE.500.2100.unfinished\endcsname{0}
\expandafter\gdef\csname val@ata.curve.BLUE.500.2100.win_rate\endcsname{77.344}
\expandafter\gdef\csname val@ata.curve.BLUE.500.2100.wins\endcsname{99}
\expandafter\gdef\csname val@ata.curve.BLUE.500.2200.ci_high\endcsname{89.012}
\expandafter\gdef\csname val@ata.curve.BLUE.500.2200.ci_low\endcsname{76.218}
\expandafter\gdef\csname val@ata.curve.BLUE.500.2200.completed\endcsname{128}
\expandafter\gdef\csname val@ata.curve.BLUE.500.2200.unfinished\endcsname{0}
\expandafter\gdef\csname val@ata.curve.BLUE.500.2200.win_rate\endcsname{83.594}
\expandafter\gdef\csname val@ata.curve.BLUE.500.2200.wins\endcsname{107}
\expandafter\gdef\csname val@ata.curve.BLUE.500.2300.ci_high\endcsname{92.157}
\expandafter\gdef\csname val@ata.curve.BLUE.500.2300.ci_low\endcsname{80.657}
\expandafter\gdef\csname val@ata.curve.BLUE.500.2300.completed\endcsname{128}
\expandafter\gdef\csname val@ata.curve.BLUE.500.2300.unfinished\endcsname{0}
\expandafter\gdef\csname val@ata.curve.BLUE.500.2300.win_rate\endcsname{87.5}
\expandafter\gdef\csname val@ata.curve.BLUE.500.2300.wins\endcsname{112}
\expandafter\gdef\csname val@ata.curve.BLUE.500.2400.ci_high\endcsname{97.326}
\expandafter\gdef\csname val@ata.curve.BLUE.500.2400.ci_low\endcsname{89.142}
\expandafter\gdef\csname val@ata.curve.BLUE.500.2400.completed\endcsname{128}
\expandafter\gdef\csname val@ata.curve.BLUE.500.2400.unfinished\endcsname{0}
\expandafter\gdef\csname val@ata.curve.BLUE.500.2400.win_rate\endcsname{94.531}
\expandafter\gdef\csname val@ata.curve.BLUE.500.2400.wins\endcsname{121}
\expandafter\gdef\csname val@ata.curve.BLUE.500.2500.ci_high\endcsname{87.718}
\expandafter\gdef\csname val@ata.curve.BLUE.500.2500.ci_low\endcsname{74.478}
\expandafter\gdef\csname val@ata.curve.BLUE.500.2500.completed\endcsname{128}
\expandafter\gdef\csname val@ata.curve.BLUE.500.2500.unfinished\endcsname{0}
\expandafter\gdef\csname val@ata.curve.BLUE.500.2500.win_rate\endcsname{82.031}
\expandafter\gdef\csname val@ata.curve.BLUE.500.2500.wins\endcsname{105}
\expandafter\gdef\csname val@ata.curve.BLUE.500.2600.ci_high\endcsname{87.064}
\expandafter\gdef\csname val@ata.curve.BLUE.500.2600.ci_low\endcsname{73.615}
\expandafter\gdef\csname val@ata.curve.BLUE.500.2600.completed\endcsname{128}
\expandafter\gdef\csname val@ata.curve.BLUE.500.2600.unfinished\endcsname{0}
\expandafter\gdef\csname val@ata.curve.BLUE.500.2600.win_rate\endcsname{81.25}
\expandafter\gdef\csname val@ata.curve.BLUE.500.2600.wins\endcsname{104}
\expandafter\gdef\csname val@ata.curve.BLUE.500.2700.ci_high\endcsname{98.32}
\expandafter\gdef\csname val@ata.curve.BLUE.500.2700.ci_low\endcsname{91.181}
\expandafter\gdef\csname val@ata.curve.BLUE.500.2700.completed\endcsname{128}
\expandafter\gdef\csname val@ata.curve.BLUE.500.2700.unfinished\endcsname{0}
\expandafter\gdef\csname val@ata.curve.BLUE.500.2700.win_rate\endcsname{96.094}
\expandafter\gdef\csname val@ata.curve.BLUE.500.2700.wins\endcsname{123}
\expandafter\gdef\csname val@ata.curve.BLUE.500.2800.ci_high\endcsname{87.718}
\expandafter\gdef\csname val@ata.curve.BLUE.500.2800.ci_low\endcsname{74.478}
\expandafter\gdef\csname val@ata.curve.BLUE.500.2800.completed\endcsname{128}
\expandafter\gdef\csname val@ata.curve.BLUE.500.2800.unfinished\endcsname{0}
\expandafter\gdef\csname val@ata.curve.BLUE.500.2800.win_rate\endcsname{82.031}
\expandafter\gdef\csname val@ata.curve.BLUE.500.2800.wins\endcsname{105}
\expandafter\gdef\csname val@ata.curve.BLUE.500.2900.ci_high\endcsname{89.012}
\expandafter\gdef\csname val@ata.curve.BLUE.500.2900.ci_low\endcsname{76.218}
\expandafter\gdef\csname val@ata.curve.BLUE.500.2900.completed\endcsname{128}
\expandafter\gdef\csname val@ata.curve.BLUE.500.2900.unfinished\endcsname{0}
\expandafter\gdef\csname val@ata.curve.BLUE.500.2900.win_rate\endcsname{83.594}
\expandafter\gdef\csname val@ata.curve.BLUE.500.2900.wins\endcsname{107}
\expandafter\gdef\csname val@ata.curve.BLUE.500.300.ci_high\endcsname{91.54}
\expandafter\gdef\csname val@ata.curve.BLUE.500.300.ci_low\endcsname{79.758}
\expandafter\gdef\csname val@ata.curve.BLUE.500.300.completed\endcsname{128}
\expandafter\gdef\csname val@ata.curve.BLUE.500.300.unfinished\endcsname{0}
\expandafter\gdef\csname val@ata.curve.BLUE.500.300.win_rate\endcsname{86.719}
\expandafter\gdef\csname val@ata.curve.BLUE.500.300.wins\endcsname{111}
\expandafter\gdef\csname val@ata.curve.BLUE.500.3000.ci_high\endcsname{85.079}
\expandafter\gdef\csname val@ata.curve.BLUE.500.3000.ci_low\endcsname{71.049}
\expandafter\gdef\csname val@ata.curve.BLUE.500.3000.completed\endcsname{128}
\expandafter\gdef\csname val@ata.curve.BLUE.500.3000.unfinished\endcsname{0}
\expandafter\gdef\csname val@ata.curve.BLUE.500.3000.win_rate\endcsname{78.906}
\expandafter\gdef\csname val@ata.curve.BLUE.500.3000.wins\endcsname{101}
\expandafter\gdef\csname val@ata.curve.BLUE.500.3100.ci_high\endcsname{87.064}
\expandafter\gdef\csname val@ata.curve.BLUE.500.3100.ci_low\endcsname{73.615}
\expandafter\gdef\csname val@ata.curve.BLUE.500.3100.completed\endcsname{128}
\expandafter\gdef\csname val@ata.curve.BLUE.500.3100.unfinished\endcsname{0}
\expandafter\gdef\csname val@ata.curve.BLUE.500.3100.win_rate\endcsname{81.25}
\expandafter\gdef\csname val@ata.curve.BLUE.500.3100.wins\endcsname{104}
\expandafter\gdef\csname val@ata.curve.BLUE.500.3200.ci_high\endcsname{99.57}
\expandafter\gdef\csname val@ata.curve.BLUE.500.3200.ci_low\endcsname{94.482}
\expandafter\gdef\csname val@ata.curve.BLUE.500.3200.completed\endcsname{128}
\expandafter\gdef\csname val@ata.curve.BLUE.500.3200.unfinished\endcsname{0}
\expandafter\gdef\csname val@ata.curve.BLUE.500.3200.win_rate\endcsname{98.438}
\expandafter\gdef\csname val@ata.curve.BLUE.500.3200.wins\endcsname{126}
\expandafter\gdef\csname val@ata.curve.BLUE.500.3300.ci_high\endcsname{100}
\expandafter\gdef\csname val@ata.curve.BLUE.500.3300.ci_low\endcsname{97.086}
\expandafter\gdef\csname val@ata.curve.BLUE.500.3300.completed\endcsname{128}
\expandafter\gdef\csname val@ata.curve.BLUE.500.3300.unfinished\endcsname{0}
\expandafter\gdef\csname val@ata.curve.BLUE.500.3300.win_rate\endcsname{100}
\expandafter\gdef\csname val@ata.curve.BLUE.500.3300.wins\endcsname{128}
\expandafter\gdef\csname val@ata.curve.BLUE.500.3400.ci_high\endcsname{100}
\expandafter\gdef\csname val@ata.curve.BLUE.500.3400.ci_low\endcsname{97.086}
\expandafter\gdef\csname val@ata.curve.BLUE.500.3400.completed\endcsname{128}
\expandafter\gdef\csname val@ata.curve.BLUE.500.3400.unfinished\endcsname{0}
\expandafter\gdef\csname val@ata.curve.BLUE.500.3400.win_rate\endcsname{100}
\expandafter\gdef\csname val@ata.curve.BLUE.500.3400.wins\endcsname{128}
\expandafter\gdef\csname val@ata.curve.BLUE.500.3500.ci_high\endcsname{100}
\expandafter\gdef\csname val@ata.curve.BLUE.500.3500.ci_low\endcsname{97.086}
\expandafter\gdef\csname val@ata.curve.BLUE.500.3500.completed\endcsname{128}
\expandafter\gdef\csname val@ata.curve.BLUE.500.3500.unfinished\endcsname{0}
\expandafter\gdef\csname val@ata.curve.BLUE.500.3500.win_rate\endcsname{100}
\expandafter\gdef\csname val@ata.curve.BLUE.500.3500.wins\endcsname{128}
\expandafter\gdef\csname val@ata.curve.BLUE.500.3600.ci_high\endcsname{100}
\expandafter\gdef\csname val@ata.curve.BLUE.500.3600.ci_low\endcsname{97.086}
\expandafter\gdef\csname val@ata.curve.BLUE.500.3600.completed\endcsname{128}
\expandafter\gdef\csname val@ata.curve.BLUE.500.3600.unfinished\endcsname{0}
\expandafter\gdef\csname val@ata.curve.BLUE.500.3600.win_rate\endcsname{100}
\expandafter\gdef\csname val@ata.curve.BLUE.500.3600.wins\endcsname{128}
\expandafter\gdef\csname val@ata.curve.BLUE.500.3700.ci_high\endcsname{100}
\expandafter\gdef\csname val@ata.curve.BLUE.500.3700.ci_low\endcsname{97.086}
\expandafter\gdef\csname val@ata.curve.BLUE.500.3700.completed\endcsname{128}
\expandafter\gdef\csname val@ata.curve.BLUE.500.3700.unfinished\endcsname{0}
\expandafter\gdef\csname val@ata.curve.BLUE.500.3700.win_rate\endcsname{100}
\expandafter\gdef\csname val@ata.curve.BLUE.500.3700.wins\endcsname{128}
\expandafter\gdef\csname val@ata.curve.BLUE.500.3800.ci_high\endcsname{100}
\expandafter\gdef\csname val@ata.curve.BLUE.500.3800.ci_low\endcsname{97.086}
\expandafter\gdef\csname val@ata.curve.BLUE.500.3800.completed\endcsname{128}
\expandafter\gdef\csname val@ata.curve.BLUE.500.3800.unfinished\endcsname{0}
\expandafter\gdef\csname val@ata.curve.BLUE.500.3800.win_rate\endcsname{100}
\expandafter\gdef\csname val@ata.curve.BLUE.500.3800.wins\endcsname{128}
\expandafter\gdef\csname val@ata.curve.BLUE.500.3900.ci_high\endcsname{100}
\expandafter\gdef\csname val@ata.curve.BLUE.500.3900.ci_low\endcsname{97.086}
\expandafter\gdef\csname val@ata.curve.BLUE.500.3900.completed\endcsname{128}
\expandafter\gdef\csname val@ata.curve.BLUE.500.3900.unfinished\endcsname{0}
\expandafter\gdef\csname val@ata.curve.BLUE.500.3900.win_rate\endcsname{100}
\expandafter\gdef\csname val@ata.curve.BLUE.500.3900.wins\endcsname{128}
\expandafter\gdef\csname val@ata.curve.BLUE.500.400.ci_high\endcsname{94.556}
\expandafter\gdef\csname val@ata.curve.BLUE.500.400.ci_low\endcsname{84.327}
\expandafter\gdef\csname val@ata.curve.BLUE.500.400.completed\endcsname{128}
\expandafter\gdef\csname val@ata.curve.BLUE.500.400.unfinished\endcsname{0}
\expandafter\gdef\csname val@ata.curve.BLUE.500.400.win_rate\endcsname{90.625}
\expandafter\gdef\csname val@ata.curve.BLUE.500.400.wins\endcsname{116}
\expandafter\gdef\csname val@ata.curve.BLUE.500.4000.ci_high\endcsname{100}
\expandafter\gdef\csname val@ata.curve.BLUE.500.4000.ci_low\endcsname{97.086}
\expandafter\gdef\csname val@ata.curve.BLUE.500.4000.completed\endcsname{128}
\expandafter\gdef\csname val@ata.curve.BLUE.500.4000.unfinished\endcsname{0}
\expandafter\gdef\csname val@ata.curve.BLUE.500.4000.win_rate\endcsname{100}
\expandafter\gdef\csname val@ata.curve.BLUE.500.4000.wins\endcsname{128}
\expandafter\gdef\csname val@ata.curve.BLUE.500.500.ci_high\endcsname{86.406}
\expandafter\gdef\csname val@ata.curve.BLUE.500.500.ci_low\endcsname{72.756}
\expandafter\gdef\csname val@ata.curve.BLUE.500.500.completed\endcsname{128}
\expandafter\gdef\csname val@ata.curve.BLUE.500.500.unfinished\endcsname{0}
\expandafter\gdef\csname val@ata.curve.BLUE.500.500.win_rate\endcsname{80.469}
\expandafter\gdef\csname val@ata.curve.BLUE.500.500.wins\endcsname{103}
\expandafter\gdef\csname val@ata.curve.BLUE.500.600.ci_high\endcsname{81.699}
\expandafter\gdef\csname val@ata.curve.BLUE.500.600.ci_low\endcsname{66.844}
\expandafter\gdef\csname val@ata.curve.BLUE.500.600.completed\endcsname{128}
\expandafter\gdef\csname val@ata.curve.BLUE.500.600.unfinished\endcsname{0}
\expandafter\gdef\csname val@ata.curve.BLUE.500.600.win_rate\endcsname{75}
\expandafter\gdef\csname val@ata.curve.BLUE.500.600.wins\endcsname{96}
\expandafter\gdef\csname val@ata.curve.BLUE.500.700.ci_high\endcsname{90.916}
\expandafter\gdef\csname val@ata.curve.BLUE.500.700.ci_low\endcsname{78.865}
\expandafter\gdef\csname val@ata.curve.BLUE.500.700.completed\endcsname{128}
\expandafter\gdef\csname val@ata.curve.BLUE.500.700.unfinished\endcsname{0}
\expandafter\gdef\csname val@ata.curve.BLUE.500.700.win_rate\endcsname{85.938}
\expandafter\gdef\csname val@ata.curve.BLUE.500.700.wins\endcsname{110}
\expandafter\gdef\csname val@ata.curve.BLUE.500.800.ci_high\endcsname{82.381}
\expandafter\gdef\csname val@ata.curve.BLUE.500.800.ci_low\endcsname{67.679}
\expandafter\gdef\csname val@ata.curve.BLUE.500.800.completed\endcsname{128}
\expandafter\gdef\csname val@ata.curve.BLUE.500.800.unfinished\endcsname{0}
\expandafter\gdef\csname val@ata.curve.BLUE.500.800.win_rate\endcsname{75.781}
\expandafter\gdef\csname val@ata.curve.BLUE.500.800.wins\endcsname{97}
\expandafter\gdef\csname val@ata.curve.BLUE.500.900.ci_high\endcsname{97.326}
\expandafter\gdef\csname val@ata.curve.BLUE.500.900.ci_low\endcsname{89.142}
\expandafter\gdef\csname val@ata.curve.BLUE.500.900.completed\endcsname{128}
\expandafter\gdef\csname val@ata.curve.BLUE.500.900.unfinished\endcsname{0}
\expandafter\gdef\csname val@ata.curve.BLUE.500.900.win_rate\endcsname{94.531}
\expandafter\gdef\csname val@ata.curve.BLUE.500.900.wins\endcsname{121}
\expandafter\gdef\csname val@ata.curve.BLUE.500.mean_win_rate\endcsname{89.482}
\expandafter\gdef\csname val@ata.curve.RED.100.0.ci_high\endcsname{100}
\expandafter\gdef\csname val@ata.curve.RED.100.0.ci_low\endcsname{97.086}
\expandafter\gdef\csname val@ata.curve.RED.100.0.completed\endcsname{128}
\expandafter\gdef\csname val@ata.curve.RED.100.0.unfinished\endcsname{0}
\expandafter\gdef\csname val@ata.curve.RED.100.0.win_rate\endcsname{100}
\expandafter\gdef\csname val@ata.curve.RED.100.0.wins\endcsname{128}
\expandafter\gdef\csname val@ata.curve.RED.100.100.ci_high\endcsname{13.785}
\expandafter\gdef\csname val@ata.curve.RED.100.100.ci_low\endcsname{4.2987}
\expandafter\gdef\csname val@ata.curve.RED.100.100.completed\endcsname{128}
\expandafter\gdef\csname val@ata.curve.RED.100.100.unfinished\endcsname{0}
\expandafter\gdef\csname val@ata.curve.RED.100.100.win_rate\endcsname{7.8125}
\expandafter\gdef\csname val@ata.curve.RED.100.100.wins\endcsname{10}
\expandafter\gdef\csname val@ata.curve.RED.100.1000.ci_high\endcsname{10.858}
\expandafter\gdef\csname val@ata.curve.RED.100.1000.ci_low\endcsname{2.674}
\expandafter\gdef\csname val@ata.curve.RED.100.1000.completed\endcsname{128}
\expandafter\gdef\csname val@ata.curve.RED.100.1000.unfinished\endcsname{0}
\expandafter\gdef\csname val@ata.curve.RED.100.1000.win_rate\endcsname{5.4688}
\expandafter\gdef\csname val@ata.curve.RED.100.1000.wins\endcsname{7}
\expandafter\gdef\csname val@ata.curve.RED.100.1100.ci_high\endcsname{5.5181}
\expandafter\gdef\csname val@ata.curve.RED.100.1100.ci_low\endcsname{0.42954}
\expandafter\gdef\csname val@ata.curve.RED.100.1100.completed\endcsname{128}
\expandafter\gdef\csname val@ata.curve.RED.100.1100.unfinished\endcsname{0}
\expandafter\gdef\csname val@ata.curve.RED.100.1100.win_rate\endcsname{1.5625}
\expandafter\gdef\csname val@ata.curve.RED.100.1100.wins\endcsname{2}
\expandafter\gdef\csname val@ata.curve.RED.100.1200.ci_high\endcsname{6.6644}
\expandafter\gdef\csname val@ata.curve.RED.100.1200.ci_low\endcsname{0.80024}
\expandafter\gdef\csname val@ata.curve.RED.100.1200.completed\endcsname{128}
\expandafter\gdef\csname val@ata.curve.RED.100.1200.unfinished\endcsname{0}
\expandafter\gdef\csname val@ata.curve.RED.100.1200.win_rate\endcsname{2.3438}
\expandafter\gdef\csname val@ata.curve.RED.100.1200.wins\endcsname{3}
\expandafter\gdef\csname val@ata.curve.RED.100.1300.ci_high\endcsname{12.823}
\expandafter\gdef\csname val@ata.curve.RED.100.1300.ci_low\endcsname{3.743}
\expandafter\gdef\csname val@ata.curve.RED.100.1300.completed\endcsname{128}
\expandafter\gdef\csname val@ata.curve.RED.100.1300.unfinished\endcsname{0}
\expandafter\gdef\csname val@ata.curve.RED.100.1300.win_rate\endcsname{7.0312}
\expandafter\gdef\csname val@ata.curve.RED.100.1300.wins\endcsname{9}
\expandafter\gdef\csname val@ata.curve.RED.100.1400.ci_high\endcsname{12.823}
\expandafter\gdef\csname val@ata.curve.RED.100.1400.ci_low\endcsname{3.743}
\expandafter\gdef\csname val@ata.curve.RED.100.1400.completed\endcsname{128}
\expandafter\gdef\csname val@ata.curve.RED.100.1400.unfinished\endcsname{0}
\expandafter\gdef\csname val@ata.curve.RED.100.1400.win_rate\endcsname{7.0312}
\expandafter\gdef\csname val@ata.curve.RED.100.1400.wins\endcsname{9}
\expandafter\gdef\csname val@ata.curve.RED.100.1500.ci_high\endcsname{9.8498}
\expandafter\gdef\csname val@ata.curve.RED.100.1500.ci_low\endcsname{2.1658}
\expandafter\gdef\csname val@ata.curve.RED.100.1500.completed\endcsname{128}
\expandafter\gdef\csname val@ata.curve.RED.100.1500.unfinished\endcsname{0}
\expandafter\gdef\csname val@ata.curve.RED.100.1500.win_rate\endcsname{4.6875}
\expandafter\gdef\csname val@ata.curve.RED.100.1500.wins\endcsname{6}
\expandafter\gdef\csname val@ata.curve.RED.100.1600.ci_high\endcsname{10.858}
\expandafter\gdef\csname val@ata.curve.RED.100.1600.ci_low\endcsname{2.674}
\expandafter\gdef\csname val@ata.curve.RED.100.1600.completed\endcsname{128}
\expandafter\gdef\csname val@ata.curve.RED.100.1600.unfinished\endcsname{0}
\expandafter\gdef\csname val@ata.curve.RED.100.1600.win_rate\endcsname{5.4688}
\expandafter\gdef\csname val@ata.curve.RED.100.1600.wins\endcsname{7}
\expandafter\gdef\csname val@ata.curve.RED.100.1700.ci_high\endcsname{10.858}
\expandafter\gdef\csname val@ata.curve.RED.100.1700.ci_low\endcsname{2.674}
\expandafter\gdef\csname val@ata.curve.RED.100.1700.completed\endcsname{128}
\expandafter\gdef\csname val@ata.curve.RED.100.1700.unfinished\endcsname{0}
\expandafter\gdef\csname val@ata.curve.RED.100.1700.win_rate\endcsname{5.4688}
\expandafter\gdef\csname val@ata.curve.RED.100.1700.wins\endcsname{7}
\expandafter\gdef\csname val@ata.curve.RED.100.1800.ci_high\endcsname{4.2926}
\expandafter\gdef\csname val@ata.curve.RED.100.1800.ci_low\endcsname{0.13804}
\expandafter\gdef\csname val@ata.curve.RED.100.1800.completed\endcsname{128}
\expandafter\gdef\csname val@ata.curve.RED.100.1800.unfinished\endcsname{0}
\expandafter\gdef\csname val@ata.curve.RED.100.1800.win_rate\endcsname{0.78125}
\expandafter\gdef\csname val@ata.curve.RED.100.1800.wins\endcsname{1}
\expandafter\gdef\csname val@ata.curve.RED.100.1900.ci_high\endcsname{6.6644}
\expandafter\gdef\csname val@ata.curve.RED.100.1900.ci_low\endcsname{0.80024}
\expandafter\gdef\csname val@ata.curve.RED.100.1900.completed\endcsname{128}
\expandafter\gdef\csname val@ata.curve.RED.100.1900.unfinished\endcsname{0}
\expandafter\gdef\csname val@ata.curve.RED.100.1900.win_rate\endcsname{2.3438}
\expandafter\gdef\csname val@ata.curve.RED.100.1900.wins\endcsname{3}
\expandafter\gdef\csname val@ata.curve.RED.100.200.ci_high\endcsname{8.8187}
\expandafter\gdef\csname val@ata.curve.RED.100.200.ci_low\endcsname{1.6799}
\expandafter\gdef\csname val@ata.curve.RED.100.200.completed\endcsname{128}
\expandafter\gdef\csname val@ata.curve.RED.100.200.unfinished\endcsname{0}
\expandafter\gdef\csname val@ata.curve.RED.100.200.win_rate\endcsname{3.9062}
\expandafter\gdef\csname val@ata.curve.RED.100.200.wins\endcsname{5}
\expandafter\gdef\csname val@ata.curve.RED.100.2000.ci_high\endcsname{9.8498}
\expandafter\gdef\csname val@ata.curve.RED.100.2000.ci_low\endcsname{2.1658}
\expandafter\gdef\csname val@ata.curve.RED.100.2000.completed\endcsname{128}
\expandafter\gdef\csname val@ata.curve.RED.100.2000.unfinished\endcsname{0}
\expandafter\gdef\csname val@ata.curve.RED.100.2000.win_rate\endcsname{4.6875}
\expandafter\gdef\csname val@ata.curve.RED.100.2000.wins\endcsname{6}
\expandafter\gdef\csname val@ata.curve.RED.100.2100.ci_high\endcsname{12.823}
\expandafter\gdef\csname val@ata.curve.RED.100.2100.ci_low\endcsname{3.743}
\expandafter\gdef\csname val@ata.curve.RED.100.2100.completed\endcsname{128}
\expandafter\gdef\csname val@ata.curve.RED.100.2100.unfinished\endcsname{0}
\expandafter\gdef\csname val@ata.curve.RED.100.2100.win_rate\endcsname{7.0312}
\expandafter\gdef\csname val@ata.curve.RED.100.2100.wins\endcsname{9}
\expandafter\gdef\csname val@ata.curve.RED.100.2200.ci_high\endcsname{6.6644}
\expandafter\gdef\csname val@ata.curve.RED.100.2200.ci_low\endcsname{0.80024}
\expandafter\gdef\csname val@ata.curve.RED.100.2200.completed\endcsname{128}
\expandafter\gdef\csname val@ata.curve.RED.100.2200.unfinished\endcsname{0}
\expandafter\gdef\csname val@ata.curve.RED.100.2200.win_rate\endcsname{2.3438}
\expandafter\gdef\csname val@ata.curve.RED.100.2200.wins\endcsname{3}
\expandafter\gdef\csname val@ata.curve.RED.100.2300.ci_high\endcsname{7.7598}
\expandafter\gdef\csname val@ata.curve.RED.100.2300.ci_low\endcsname{1.2218}
\expandafter\gdef\csname val@ata.curve.RED.100.2300.completed\endcsname{128}
\expandafter\gdef\csname val@ata.curve.RED.100.2300.unfinished\endcsname{0}
\expandafter\gdef\csname val@ata.curve.RED.100.2300.win_rate\endcsname{3.125}
\expandafter\gdef\csname val@ata.curve.RED.100.2300.wins\endcsname{4}
\expandafter\gdef\csname val@ata.curve.RED.100.2400.ci_high\endcsname{10.858}
\expandafter\gdef\csname val@ata.curve.RED.100.2400.ci_low\endcsname{2.674}
\expandafter\gdef\csname val@ata.curve.RED.100.2400.completed\endcsname{128}
\expandafter\gdef\csname val@ata.curve.RED.100.2400.unfinished\endcsname{0}
\expandafter\gdef\csname val@ata.curve.RED.100.2400.win_rate\endcsname{5.4688}
\expandafter\gdef\csname val@ata.curve.RED.100.2400.wins\endcsname{7}
\expandafter\gdef\csname val@ata.curve.RED.100.2500.ci_high\endcsname{11.849}
\expandafter\gdef\csname val@ata.curve.RED.100.2500.ci_low\endcsname{3.2007}
\expandafter\gdef\csname val@ata.curve.RED.100.2500.completed\endcsname{128}
\expandafter\gdef\csname val@ata.curve.RED.100.2500.unfinished\endcsname{0}
\expandafter\gdef\csname val@ata.curve.RED.100.2500.win_rate\endcsname{6.25}
\expandafter\gdef\csname val@ata.curve.RED.100.2500.wins\endcsname{8}
\expandafter\gdef\csname val@ata.curve.RED.100.2600.ci_high\endcsname{8.8187}
\expandafter\gdef\csname val@ata.curve.RED.100.2600.ci_low\endcsname{1.6799}
\expandafter\gdef\csname val@ata.curve.RED.100.2600.completed\endcsname{128}
\expandafter\gdef\csname val@ata.curve.RED.100.2600.unfinished\endcsname{0}
\expandafter\gdef\csname val@ata.curve.RED.100.2600.win_rate\endcsname{3.9062}
\expandafter\gdef\csname val@ata.curve.RED.100.2600.wins\endcsname{5}
\expandafter\gdef\csname val@ata.curve.RED.100.2700.ci_high\endcsname{5.5181}
\expandafter\gdef\csname val@ata.curve.RED.100.2700.ci_low\endcsname{0.42954}
\expandafter\gdef\csname val@ata.curve.RED.100.2700.completed\endcsname{128}
\expandafter\gdef\csname val@ata.curve.RED.100.2700.unfinished\endcsname{0}
\expandafter\gdef\csname val@ata.curve.RED.100.2700.win_rate\endcsname{1.5625}
\expandafter\gdef\csname val@ata.curve.RED.100.2700.wins\endcsname{2}
\expandafter\gdef\csname val@ata.curve.RED.100.2800.ci_high\endcsname{7.7598}
\expandafter\gdef\csname val@ata.curve.RED.100.2800.ci_low\endcsname{1.2218}
\expandafter\gdef\csname val@ata.curve.RED.100.2800.completed\endcsname{128}
\expandafter\gdef\csname val@ata.curve.RED.100.2800.unfinished\endcsname{0}
\expandafter\gdef\csname val@ata.curve.RED.100.2800.win_rate\endcsname{3.125}
\expandafter\gdef\csname val@ata.curve.RED.100.2800.wins\endcsname{4}
\expandafter\gdef\csname val@ata.curve.RED.100.2900.ci_high\endcsname{6.6644}
\expandafter\gdef\csname val@ata.curve.RED.100.2900.ci_low\endcsname{0.80024}
\expandafter\gdef\csname val@ata.curve.RED.100.2900.completed\endcsname{128}
\expandafter\gdef\csname val@ata.curve.RED.100.2900.unfinished\endcsname{0}
\expandafter\gdef\csname val@ata.curve.RED.100.2900.win_rate\endcsname{2.3438}
\expandafter\gdef\csname val@ata.curve.RED.100.2900.wins\endcsname{3}
\expandafter\gdef\csname val@ata.curve.RED.100.300.ci_high\endcsname{8.8187}
\expandafter\gdef\csname val@ata.curve.RED.100.300.ci_low\endcsname{1.6799}
\expandafter\gdef\csname val@ata.curve.RED.100.300.completed\endcsname{128}
\expandafter\gdef\csname val@ata.curve.RED.100.300.unfinished\endcsname{0}
\expandafter\gdef\csname val@ata.curve.RED.100.300.win_rate\endcsname{3.9062}
\expandafter\gdef\csname val@ata.curve.RED.100.300.wins\endcsname{5}
\expandafter\gdef\csname val@ata.curve.RED.100.3000.ci_high\endcsname{9.8498}
\expandafter\gdef\csname val@ata.curve.RED.100.3000.ci_low\endcsname{2.1658}
\expandafter\gdef\csname val@ata.curve.RED.100.3000.completed\endcsname{128}
\expandafter\gdef\csname val@ata.curve.RED.100.3000.unfinished\endcsname{0}
\expandafter\gdef\csname val@ata.curve.RED.100.3000.win_rate\endcsname{4.6875}
\expandafter\gdef\csname val@ata.curve.RED.100.3000.wins\endcsname{6}
\expandafter\gdef\csname val@ata.curve.RED.100.3100.ci_high\endcsname{9.8498}
\expandafter\gdef\csname val@ata.curve.RED.100.3100.ci_low\endcsname{2.1658}
\expandafter\gdef\csname val@ata.curve.RED.100.3100.completed\endcsname{128}
\expandafter\gdef\csname val@ata.curve.RED.100.3100.unfinished\endcsname{0}
\expandafter\gdef\csname val@ata.curve.RED.100.3100.win_rate\endcsname{4.6875}
\expandafter\gdef\csname val@ata.curve.RED.100.3100.wins\endcsname{6}
\expandafter\gdef\csname val@ata.curve.RED.100.3200.ci_high\endcsname{14.734}
\expandafter\gdef\csname val@ata.curve.RED.100.3200.ci_low\endcsname{4.8663}
\expandafter\gdef\csname val@ata.curve.RED.100.3200.completed\endcsname{128}
\expandafter\gdef\csname val@ata.curve.RED.100.3200.unfinished\endcsname{0}
\expandafter\gdef\csname val@ata.curve.RED.100.3200.win_rate\endcsname{8.5938}
\expandafter\gdef\csname val@ata.curve.RED.100.3200.wins\endcsname{11}
\expandafter\gdef\csname val@ata.curve.RED.100.3300.ci_high\endcsname{9.8498}
\expandafter\gdef\csname val@ata.curve.RED.100.3300.ci_low\endcsname{2.1658}
\expandafter\gdef\csname val@ata.curve.RED.100.3300.completed\endcsname{128}
\expandafter\gdef\csname val@ata.curve.RED.100.3300.unfinished\endcsname{0}
\expandafter\gdef\csname val@ata.curve.RED.100.3300.win_rate\endcsname{4.6875}
\expandafter\gdef\csname val@ata.curve.RED.100.3300.wins\endcsname{6}
\expandafter\gdef\csname val@ata.curve.RED.100.3400.ci_high\endcsname{6.6644}
\expandafter\gdef\csname val@ata.curve.RED.100.3400.ci_low\endcsname{0.80024}
\expandafter\gdef\csname val@ata.curve.RED.100.3400.completed\endcsname{128}
\expandafter\gdef\csname val@ata.curve.RED.100.3400.unfinished\endcsname{0}
\expandafter\gdef\csname val@ata.curve.RED.100.3400.win_rate\endcsname{2.3438}
\expandafter\gdef\csname val@ata.curve.RED.100.3400.wins\endcsname{3}
\expandafter\gdef\csname val@ata.curve.RED.100.3500.ci_high\endcsname{7.7598}
\expandafter\gdef\csname val@ata.curve.RED.100.3500.ci_low\endcsname{1.2218}
\expandafter\gdef\csname val@ata.curve.RED.100.3500.completed\endcsname{128}
\expandafter\gdef\csname val@ata.curve.RED.100.3500.unfinished\endcsname{0}
\expandafter\gdef\csname val@ata.curve.RED.100.3500.win_rate\endcsname{3.125}
\expandafter\gdef\csname val@ata.curve.RED.100.3500.wins\endcsname{4}
\expandafter\gdef\csname val@ata.curve.RED.100.3600.ci_high\endcsname{7.7598}
\expandafter\gdef\csname val@ata.curve.RED.100.3600.ci_low\endcsname{1.2218}
\expandafter\gdef\csname val@ata.curve.RED.100.3600.completed\endcsname{128}
\expandafter\gdef\csname val@ata.curve.RED.100.3600.unfinished\endcsname{0}
\expandafter\gdef\csname val@ata.curve.RED.100.3600.win_rate\endcsname{3.125}
\expandafter\gdef\csname val@ata.curve.RED.100.3600.wins\endcsname{4}
\expandafter\gdef\csname val@ata.curve.RED.100.3700.ci_high\endcsname{11.849}
\expandafter\gdef\csname val@ata.curve.RED.100.3700.ci_low\endcsname{3.2007}
\expandafter\gdef\csname val@ata.curve.RED.100.3700.completed\endcsname{128}
\expandafter\gdef\csname val@ata.curve.RED.100.3700.unfinished\endcsname{0}
\expandafter\gdef\csname val@ata.curve.RED.100.3700.win_rate\endcsname{6.25}
\expandafter\gdef\csname val@ata.curve.RED.100.3700.wins\endcsname{8}
\expandafter\gdef\csname val@ata.curve.RED.100.3800.ci_high\endcsname{12.823}
\expandafter\gdef\csname val@ata.curve.RED.100.3800.ci_low\endcsname{3.743}
\expandafter\gdef\csname val@ata.curve.RED.100.3800.completed\endcsname{128}
\expandafter\gdef\csname val@ata.curve.RED.100.3800.unfinished\endcsname{0}
\expandafter\gdef\csname val@ata.curve.RED.100.3800.win_rate\endcsname{7.0312}
\expandafter\gdef\csname val@ata.curve.RED.100.3800.wins\endcsname{9}
\expandafter\gdef\csname val@ata.curve.RED.100.3900.ci_high\endcsname{8.8187}
\expandafter\gdef\csname val@ata.curve.RED.100.3900.ci_low\endcsname{1.6799}
\expandafter\gdef\csname val@ata.curve.RED.100.3900.completed\endcsname{128}
\expandafter\gdef\csname val@ata.curve.RED.100.3900.unfinished\endcsname{0}
\expandafter\gdef\csname val@ata.curve.RED.100.3900.win_rate\endcsname{3.9062}
\expandafter\gdef\csname val@ata.curve.RED.100.3900.wins\endcsname{5}
\expandafter\gdef\csname val@ata.curve.RED.100.400.ci_high\endcsname{12.823}
\expandafter\gdef\csname val@ata.curve.RED.100.400.ci_low\endcsname{3.743}
\expandafter\gdef\csname val@ata.curve.RED.100.400.completed\endcsname{128}
\expandafter\gdef\csname val@ata.curve.RED.100.400.unfinished\endcsname{0}
\expandafter\gdef\csname val@ata.curve.RED.100.400.win_rate\endcsname{7.0312}
\expandafter\gdef\csname val@ata.curve.RED.100.400.wins\endcsname{9}
\expandafter\gdef\csname val@ata.curve.RED.100.4000.ci_high\endcsname{22.905}
\expandafter\gdef\csname val@ata.curve.RED.100.4000.ci_low\endcsname{10.348}
\expandafter\gdef\csname val@ata.curve.RED.100.4000.completed\endcsname{128}
\expandafter\gdef\csname val@ata.curve.RED.100.4000.unfinished\endcsname{0}
\expandafter\gdef\csname val@ata.curve.RED.100.4000.win_rate\endcsname{15.625}
\expandafter\gdef\csname val@ata.curve.RED.100.4000.wins\endcsname{20}
\expandafter\gdef\csname val@ata.curve.RED.100.500.ci_high\endcsname{10.858}
\expandafter\gdef\csname val@ata.curve.RED.100.500.ci_low\endcsname{2.674}
\expandafter\gdef\csname val@ata.curve.RED.100.500.completed\endcsname{128}
\expandafter\gdef\csname val@ata.curve.RED.100.500.unfinished\endcsname{0}
\expandafter\gdef\csname val@ata.curve.RED.100.500.win_rate\endcsname{5.4688}
\expandafter\gdef\csname val@ata.curve.RED.100.500.wins\endcsname{7}
\expandafter\gdef\csname val@ata.curve.RED.100.600.ci_high\endcsname{12.823}
\expandafter\gdef\csname val@ata.curve.RED.100.600.ci_low\endcsname{3.743}
\expandafter\gdef\csname val@ata.curve.RED.100.600.completed\endcsname{128}
\expandafter\gdef\csname val@ata.curve.RED.100.600.unfinished\endcsname{0}
\expandafter\gdef\csname val@ata.curve.RED.100.600.win_rate\endcsname{7.0312}
\expandafter\gdef\csname val@ata.curve.RED.100.600.wins\endcsname{9}
\expandafter\gdef\csname val@ata.curve.RED.100.700.ci_high\endcsname{8.8187}
\expandafter\gdef\csname val@ata.curve.RED.100.700.ci_low\endcsname{1.6799}
\expandafter\gdef\csname val@ata.curve.RED.100.700.completed\endcsname{128}
\expandafter\gdef\csname val@ata.curve.RED.100.700.unfinished\endcsname{0}
\expandafter\gdef\csname val@ata.curve.RED.100.700.win_rate\endcsname{3.9062}
\expandafter\gdef\csname val@ata.curve.RED.100.700.wins\endcsname{5}
\expandafter\gdef\csname val@ata.curve.RED.100.800.ci_high\endcsname{6.6644}
\expandafter\gdef\csname val@ata.curve.RED.100.800.ci_low\endcsname{0.80024}
\expandafter\gdef\csname val@ata.curve.RED.100.800.completed\endcsname{128}
\expandafter\gdef\csname val@ata.curve.RED.100.800.unfinished\endcsname{0}
\expandafter\gdef\csname val@ata.curve.RED.100.800.win_rate\endcsname{2.3438}
\expandafter\gdef\csname val@ata.curve.RED.100.800.wins\endcsname{3}
\expandafter\gdef\csname val@ata.curve.RED.100.900.ci_high\endcsname{10.858}
\expandafter\gdef\csname val@ata.curve.RED.100.900.ci_low\endcsname{2.674}
\expandafter\gdef\csname val@ata.curve.RED.100.900.completed\endcsname{128}
\expandafter\gdef\csname val@ata.curve.RED.100.900.unfinished\endcsname{0}
\expandafter\gdef\csname val@ata.curve.RED.100.900.win_rate\endcsname{5.4688}
\expandafter\gdef\csname val@ata.curve.RED.100.900.wins\endcsname{7}
\expandafter\gdef\csname val@ata.curve.RED.100.mean_win_rate\endcsname{7.1456}
\expandafter\gdef\csname val@ata.curve.RED.1000.0.ci_high\endcsname{100}
\expandafter\gdef\csname val@ata.curve.RED.1000.0.ci_low\endcsname{97.086}
\expandafter\gdef\csname val@ata.curve.RED.1000.0.completed\endcsname{128}
\expandafter\gdef\csname val@ata.curve.RED.1000.0.unfinished\endcsname{0}
\expandafter\gdef\csname val@ata.curve.RED.1000.0.win_rate\endcsname{100}
\expandafter\gdef\csname val@ata.curve.RED.1000.0.wins\endcsname{128}
\expandafter\gdef\csname val@ata.curve.RED.1000.100.ci_high\endcsname{51.626}
\expandafter\gdef\csname val@ata.curve.RED.1000.100.ci_low\endcsname{34.721}
\expandafter\gdef\csname val@ata.curve.RED.1000.100.completed\endcsname{128}
\expandafter\gdef\csname val@ata.curve.RED.1000.100.unfinished\endcsname{0}
\expandafter\gdef\csname val@ata.curve.RED.1000.100.win_rate\endcsname{42.969}
\expandafter\gdef\csname val@ata.curve.RED.1000.100.wins\endcsname{55}
\expandafter\gdef\csname val@ata.curve.RED.1000.1000.ci_high\endcsname{20.242}
\expandafter\gdef\csname val@ata.curve.RED.1000.1000.ci_low\endcsname{8.4602}
\expandafter\gdef\csname val@ata.curve.RED.1000.1000.completed\endcsname{128}
\expandafter\gdef\csname val@ata.curve.RED.1000.1000.unfinished\endcsname{0}
\expandafter\gdef\csname val@ata.curve.RED.1000.1000.win_rate\endcsname{13.281}
\expandafter\gdef\csname val@ata.curve.RED.1000.1000.wins\endcsname{17}
\expandafter\gdef\csname val@ata.curve.RED.1000.1100.ci_high\endcsname{23.782}
\expandafter\gdef\csname val@ata.curve.RED.1000.1100.ci_low\endcsname{10.988}
\expandafter\gdef\csname val@ata.curve.RED.1000.1100.completed\endcsname{128}
\expandafter\gdef\csname val@ata.curve.RED.1000.1100.unfinished\endcsname{0}
\expandafter\gdef\csname val@ata.curve.RED.1000.1100.win_rate\endcsname{16.406}
\expandafter\gdef\csname val@ata.curve.RED.1000.1100.wins\endcsname{21}
\expandafter\gdef\csname val@ata.curve.RED.1000.1200.ci_high\endcsname{28.951}
\expandafter\gdef\csname val@ata.curve.RED.1000.1200.ci_low\endcsname{14.921}
\expandafter\gdef\csname val@ata.curve.RED.1000.1200.completed\endcsname{128}
\expandafter\gdef\csname val@ata.curve.RED.1000.1200.unfinished\endcsname{0}
\expandafter\gdef\csname val@ata.curve.RED.1000.1200.win_rate\endcsname{21.094}
\expandafter\gdef\csname val@ata.curve.RED.1000.1200.wins\endcsname{27}
\expandafter\gdef\csname val@ata.curve.RED.1000.1300.ci_high\endcsname{33.156}
\expandafter\gdef\csname val@ata.curve.RED.1000.1300.ci_low\endcsname{18.301}
\expandafter\gdef\csname val@ata.curve.RED.1000.1300.completed\endcsname{128}
\expandafter\gdef\csname val@ata.curve.RED.1000.1300.unfinished\endcsname{0}
\expandafter\gdef\csname val@ata.curve.RED.1000.1300.win_rate\endcsname{25}
\expandafter\gdef\csname val@ata.curve.RED.1000.1300.wins\endcsname{32}
\expandafter\gdef\csname val@ata.curve.RED.1000.1400.ci_high\endcsname{31.484}
\expandafter\gdef\csname val@ata.curve.RED.1000.1400.ci_low\endcsname{16.939}
\expandafter\gdef\csname val@ata.curve.RED.1000.1400.completed\endcsname{128}
\expandafter\gdef\csname val@ata.curve.RED.1000.1400.unfinished\endcsname{0}
\expandafter\gdef\csname val@ata.curve.RED.1000.1400.win_rate\endcsname{23.438}
\expandafter\gdef\csname val@ata.curve.RED.1000.1400.wins\endcsname{30}
\expandafter\gdef\csname val@ata.curve.RED.1000.1500.ci_high\endcsname{19.343}
\expandafter\gdef\csname val@ata.curve.RED.1000.1500.ci_low\endcsname{7.8426}
\expandafter\gdef\csname val@ata.curve.RED.1000.1500.completed\endcsname{128}
\expandafter\gdef\csname val@ata.curve.RED.1000.1500.unfinished\endcsname{0}
\expandafter\gdef\csname val@ata.curve.RED.1000.1500.win_rate\endcsname{12.5}
\expandafter\gdef\csname val@ata.curve.RED.1000.1500.wins\endcsname{16}
\expandafter\gdef\csname val@ata.curve.RED.1000.1600.ci_high\endcsname{23.782}
\expandafter\gdef\csname val@ata.curve.RED.1000.1600.ci_low\endcsname{10.988}
\expandafter\gdef\csname val@ata.curve.RED.1000.1600.completed\endcsname{128}
\expandafter\gdef\csname val@ata.curve.RED.1000.1600.unfinished\endcsname{0}
\expandafter\gdef\csname val@ata.curve.RED.1000.1600.win_rate\endcsname{16.406}
\expandafter\gdef\csname val@ata.curve.RED.1000.1600.wins\endcsname{21}
\expandafter\gdef\csname val@ata.curve.RED.1000.1700.ci_high\endcsname{46.136}
\expandafter\gdef\csname val@ata.curve.RED.1000.1700.ci_low\endcsname{29.592}
\expandafter\gdef\csname val@ata.curve.RED.1000.1700.completed\endcsname{128}
\expandafter\gdef\csname val@ata.curve.RED.1000.1700.unfinished\endcsname{0}
\expandafter\gdef\csname val@ata.curve.RED.1000.1700.win_rate\endcsname{37.5}
\expandafter\gdef\csname val@ata.curve.RED.1000.1700.wins\endcsname{48}
\expandafter\gdef\csname val@ata.curve.RED.1000.1800.ci_high\endcsname{32.321}
\expandafter\gdef\csname val@ata.curve.RED.1000.1800.ci_low\endcsname{17.619}
\expandafter\gdef\csname val@ata.curve.RED.1000.1800.completed\endcsname{128}
\expandafter\gdef\csname val@ata.curve.RED.1000.1800.unfinished\endcsname{0}
\expandafter\gdef\csname val@ata.curve.RED.1000.1800.win_rate\endcsname{24.219}
\expandafter\gdef\csname val@ata.curve.RED.1000.1800.wins\endcsname{31}
\expandafter\gdef\csname val@ata.curve.RED.1000.1900.ci_high\endcsname{42.148}
\expandafter\gdef\csname val@ata.curve.RED.1000.1900.ci_low\endcsname{25.995}
\expandafter\gdef\csname val@ata.curve.RED.1000.1900.completed\endcsname{128}
\expandafter\gdef\csname val@ata.curve.RED.1000.1900.unfinished\endcsname{0}
\expandafter\gdef\csname val@ata.curve.RED.1000.1900.win_rate\endcsname{33.594}
\expandafter\gdef\csname val@ata.curve.RED.1000.1900.wins\endcsname{43}
\expandafter\gdef\csname val@ata.curve.RED.1000.200.ci_high\endcsname{43.75}
\expandafter\gdef\csname val@ata.curve.RED.1000.200.ci_low\endcsname{27.427}
\expandafter\gdef\csname val@ata.curve.RED.1000.200.completed\endcsname{128}
\expandafter\gdef\csname val@ata.curve.RED.1000.200.unfinished\endcsname{0}
\expandafter\gdef\csname val@ata.curve.RED.1000.200.win_rate\endcsname{35.156}
\expandafter\gdef\csname val@ata.curve.RED.1000.200.wins\endcsname{45}
\expandafter\gdef\csname val@ata.curve.RED.1000.2000.ci_high\endcsname{37.283}
\expandafter\gdef\csname val@ata.curve.RED.1000.2000.ci_low\endcsname{21.758}
\expandafter\gdef\csname val@ata.curve.RED.1000.2000.completed\endcsname{128}
\expandafter\gdef\csname val@ata.curve.RED.1000.2000.unfinished\endcsname{0}
\expandafter\gdef\csname val@ata.curve.RED.1000.2000.win_rate\endcsname{28.906}
\expandafter\gdef\csname val@ata.curve.RED.1000.2000.wins\endcsname{37}
\expandafter\gdef\csname val@ata.curve.RED.1000.2100.ci_high\endcsname{34.815}
\expandafter\gdef\csname val@ata.curve.RED.1000.2100.ci_low\endcsname{19.676}
\expandafter\gdef\csname val@ata.curve.RED.1000.2100.completed\endcsname{128}
\expandafter\gdef\csname val@ata.curve.RED.1000.2100.unfinished\endcsname{0}
\expandafter\gdef\csname val@ata.curve.RED.1000.2100.win_rate\endcsname{26.562}
\expandafter\gdef\csname val@ata.curve.RED.1000.2100.wins\endcsname{34}
\expandafter\gdef\csname val@ata.curve.RED.1000.2200.ci_high\endcsname{25.522}
\expandafter\gdef\csname val@ata.curve.RED.1000.2200.ci_low\endcsname{12.282}
\expandafter\gdef\csname val@ata.curve.RED.1000.2200.completed\endcsname{128}
\expandafter\gdef\csname val@ata.curve.RED.1000.2200.unfinished\endcsname{0}
\expandafter\gdef\csname val@ata.curve.RED.1000.2200.win_rate\endcsname{17.969}
\expandafter\gdef\csname val@ata.curve.RED.1000.2200.wins\endcsname{23}
\expandafter\gdef\csname val@ata.curve.RED.1000.2300.ci_high\endcsname{18.437}
\expandafter\gdef\csname val@ata.curve.RED.1000.2300.ci_low\endcsname{7.2317}
\expandafter\gdef\csname val@ata.curve.RED.1000.2300.completed\endcsname{128}
\expandafter\gdef\csname val@ata.curve.RED.1000.2300.unfinished\endcsname{0}
\expandafter\gdef\csname val@ata.curve.RED.1000.2300.win_rate\endcsname{11.719}
\expandafter\gdef\csname val@ata.curve.RED.1000.2300.wins\endcsname{15}
\expandafter\gdef\csname val@ata.curve.RED.1000.2400.ci_high\endcsname{10.858}
\expandafter\gdef\csname val@ata.curve.RED.1000.2400.ci_low\endcsname{2.674}
\expandafter\gdef\csname val@ata.curve.RED.1000.2400.completed\endcsname{128}
\expandafter\gdef\csname val@ata.curve.RED.1000.2400.unfinished\endcsname{0}
\expandafter\gdef\csname val@ata.curve.RED.1000.2400.win_rate\endcsname{5.4688}
\expandafter\gdef\csname val@ata.curve.RED.1000.2400.wins\endcsname{7}
\expandafter\gdef\csname val@ata.curve.RED.1000.2500.ci_high\endcsname{36.463}
\expandafter\gdef\csname val@ata.curve.RED.1000.2500.ci_low\endcsname{21.061}
\expandafter\gdef\csname val@ata.curve.RED.1000.2500.completed\endcsname{128}
\expandafter\gdef\csname val@ata.curve.RED.1000.2500.unfinished\endcsname{0}
\expandafter\gdef\csname val@ata.curve.RED.1000.2500.win_rate\endcsname{28.125}
\expandafter\gdef\csname val@ata.curve.RED.1000.2500.wins\endcsname{36}
\expandafter\gdef\csname val@ata.curve.RED.1000.2600.ci_high\endcsname{27.244}
\expandafter\gdef\csname val@ata.curve.RED.1000.2600.ci_low\endcsname{13.594}
\expandafter\gdef\csname val@ata.curve.RED.1000.2600.completed\endcsname{128}
\expandafter\gdef\csname val@ata.curve.RED.1000.2600.unfinished\endcsname{0}
\expandafter\gdef\csname val@ata.curve.RED.1000.2600.win_rate\endcsname{19.531}
\expandafter\gdef\csname val@ata.curve.RED.1000.2600.wins\endcsname{25}
\expandafter\gdef\csname val@ata.curve.RED.1000.2700.ci_high\endcsname{28.099}
\expandafter\gdef\csname val@ata.curve.RED.1000.2700.ci_low\endcsname{14.256}
\expandafter\gdef\csname val@ata.curve.RED.1000.2700.completed\endcsname{128}
\expandafter\gdef\csname val@ata.curve.RED.1000.2700.unfinished\endcsname{0}
\expandafter\gdef\csname val@ata.curve.RED.1000.2700.win_rate\endcsname{20.312}
\expandafter\gdef\csname val@ata.curve.RED.1000.2700.wins\endcsname{26}
\expandafter\gdef\csname val@ata.curve.RED.1000.2800.ci_high\endcsname{31.484}
\expandafter\gdef\csname val@ata.curve.RED.1000.2800.ci_low\endcsname{16.939}
\expandafter\gdef\csname val@ata.curve.RED.1000.2800.completed\endcsname{128}
\expandafter\gdef\csname val@ata.curve.RED.1000.2800.unfinished\endcsname{0}
\expandafter\gdef\csname val@ata.curve.RED.1000.2800.win_rate\endcsname{23.438}
\expandafter\gdef\csname val@ata.curve.RED.1000.2800.wins\endcsname{30}
\expandafter\gdef\csname val@ata.curve.RED.1000.2900.ci_high\endcsname{22.023}
\expandafter\gdef\csname val@ata.curve.RED.1000.2900.ci_low\endcsname{9.7135}
\expandafter\gdef\csname val@ata.curve.RED.1000.2900.completed\endcsname{128}
\expandafter\gdef\csname val@ata.curve.RED.1000.2900.unfinished\endcsname{0}
\expandafter\gdef\csname val@ata.curve.RED.1000.2900.win_rate\endcsname{14.844}
\expandafter\gdef\csname val@ata.curve.RED.1000.2900.wins\endcsname{19}
\expandafter\gdef\csname val@ata.curve.RED.1000.300.ci_high\endcsname{44.548}
\expandafter\gdef\csname val@ata.curve.RED.1000.300.ci_low\endcsname{28.147}
\expandafter\gdef\csname val@ata.curve.RED.1000.300.completed\endcsname{128}
\expandafter\gdef\csname val@ata.curve.RED.1000.300.unfinished\endcsname{0}
\expandafter\gdef\csname val@ata.curve.RED.1000.300.win_rate\endcsname{35.938}
\expandafter\gdef\csname val@ata.curve.RED.1000.300.wins\endcsname{46}
\expandafter\gdef\csname val@ata.curve.RED.1000.3000.ci_high\endcsname{5.5181}
\expandafter\gdef\csname val@ata.curve.RED.1000.3000.ci_low\endcsname{0.42954}
\expandafter\gdef\csname val@ata.curve.RED.1000.3000.completed\endcsname{128}
\expandafter\gdef\csname val@ata.curve.RED.1000.3000.unfinished\endcsname{0}
\expandafter\gdef\csname val@ata.curve.RED.1000.3000.win_rate\endcsname{1.5625}
\expandafter\gdef\csname val@ata.curve.RED.1000.3000.wins\endcsname{2}
\expandafter\gdef\csname val@ata.curve.RED.1000.3100.ci_high\endcsname{4.2926}
\expandafter\gdef\csname val@ata.curve.RED.1000.3100.ci_low\endcsname{0.13804}
\expandafter\gdef\csname val@ata.curve.RED.1000.3100.completed\endcsname{128}
\expandafter\gdef\csname val@ata.curve.RED.1000.3100.unfinished\endcsname{0}
\expandafter\gdef\csname val@ata.curve.RED.1000.3100.win_rate\endcsname{0.78125}
\expandafter\gdef\csname val@ata.curve.RED.1000.3100.wins\endcsname{1}
\expandafter\gdef\csname val@ata.curve.RED.1000.3200.ci_high\endcsname{2.9137}
\expandafter\gdef\csname val@ata.curve.RED.1000.3200.ci_low\endcsname{0}
\expandafter\gdef\csname val@ata.curve.RED.1000.3200.completed\endcsname{128}
\expandafter\gdef\csname val@ata.curve.RED.1000.3200.unfinished\endcsname{0}
\expandafter\gdef\csname val@ata.curve.RED.1000.3200.win_rate\endcsname{0}
\expandafter\gdef\csname val@ata.curve.RED.1000.3200.wins\endcsname{0}
\expandafter\gdef\csname val@ata.curve.RED.1000.3300.ci_high\endcsname{29.798}
\expandafter\gdef\csname val@ata.curve.RED.1000.3300.ci_low\endcsname{15.591}
\expandafter\gdef\csname val@ata.curve.RED.1000.3300.completed\endcsname{128}
\expandafter\gdef\csname val@ata.curve.RED.1000.3300.unfinished\endcsname{0}
\expandafter\gdef\csname val@ata.curve.RED.1000.3300.win_rate\endcsname{21.875}
\expandafter\gdef\csname val@ata.curve.RED.1000.3300.wins\endcsname{28}
\expandafter\gdef\csname val@ata.curve.RED.1000.3400.ci_high\endcsname{32.321}
\expandafter\gdef\csname val@ata.curve.RED.1000.3400.ci_low\endcsname{17.619}
\expandafter\gdef\csname val@ata.curve.RED.1000.3400.completed\endcsname{128}
\expandafter\gdef\csname val@ata.curve.RED.1000.3400.unfinished\endcsname{0}
\expandafter\gdef\csname val@ata.curve.RED.1000.3400.win_rate\endcsname{24.219}
\expandafter\gdef\csname val@ata.curve.RED.1000.3400.wins\endcsname{31}
\expandafter\gdef\csname val@ata.curve.RED.1000.3500.ci_high\endcsname{22.905}
\expandafter\gdef\csname val@ata.curve.RED.1000.3500.ci_low\endcsname{10.348}
\expandafter\gdef\csname val@ata.curve.RED.1000.3500.completed\endcsname{128}
\expandafter\gdef\csname val@ata.curve.RED.1000.3500.unfinished\endcsname{0}
\expandafter\gdef\csname val@ata.curve.RED.1000.3500.win_rate\endcsname{15.625}
\expandafter\gdef\csname val@ata.curve.RED.1000.3500.wins\endcsname{20}
\expandafter\gdef\csname val@ata.curve.RED.1000.3600.ci_high\endcsname{32.321}
\expandafter\gdef\csname val@ata.curve.RED.1000.3600.ci_low\endcsname{17.619}
\expandafter\gdef\csname val@ata.curve.RED.1000.3600.completed\endcsname{128}
\expandafter\gdef\csname val@ata.curve.RED.1000.3600.unfinished\endcsname{0}
\expandafter\gdef\csname val@ata.curve.RED.1000.3600.win_rate\endcsname{24.219}
\expandafter\gdef\csname val@ata.curve.RED.1000.3600.wins\endcsname{31}
\expandafter\gdef\csname val@ata.curve.RED.1000.3700.ci_high\endcsname{20.242}
\expandafter\gdef\csname val@ata.curve.RED.1000.3700.ci_low\endcsname{8.4602}
\expandafter\gdef\csname val@ata.curve.RED.1000.3700.completed\endcsname{128}
\expandafter\gdef\csname val@ata.curve.RED.1000.3700.unfinished\endcsname{0}
\expandafter\gdef\csname val@ata.curve.RED.1000.3700.win_rate\endcsname{13.281}
\expandafter\gdef\csname val@ata.curve.RED.1000.3700.wins\endcsname{17}
\expandafter\gdef\csname val@ata.curve.RED.1000.3800.ci_high\endcsname{26.385}
\expandafter\gdef\csname val@ata.curve.RED.1000.3800.ci_low\endcsname{12.936}
\expandafter\gdef\csname val@ata.curve.RED.1000.3800.completed\endcsname{128}
\expandafter\gdef\csname val@ata.curve.RED.1000.3800.unfinished\endcsname{0}
\expandafter\gdef\csname val@ata.curve.RED.1000.3800.win_rate\endcsname{18.75}
\expandafter\gdef\csname val@ata.curve.RED.1000.3800.wins\endcsname{24}
\expandafter\gdef\csname val@ata.curve.RED.1000.3900.ci_high\endcsname{38.101}
\expandafter\gdef\csname val@ata.curve.RED.1000.3900.ci_low\endcsname{22.458}
\expandafter\gdef\csname val@ata.curve.RED.1000.3900.completed\endcsname{128}
\expandafter\gdef\csname val@ata.curve.RED.1000.3900.unfinished\endcsname{0}
\expandafter\gdef\csname val@ata.curve.RED.1000.3900.win_rate\endcsname{29.688}
\expandafter\gdef\csname val@ata.curve.RED.1000.3900.wins\endcsname{38}
\expandafter\gdef\csname val@ata.curve.RED.1000.400.ci_high\endcsname{36.463}
\expandafter\gdef\csname val@ata.curve.RED.1000.400.ci_low\endcsname{21.061}
\expandafter\gdef\csname val@ata.curve.RED.1000.400.completed\endcsname{128}
\expandafter\gdef\csname val@ata.curve.RED.1000.400.unfinished\endcsname{0}
\expandafter\gdef\csname val@ata.curve.RED.1000.400.win_rate\endcsname{28.125}
\expandafter\gdef\csname val@ata.curve.RED.1000.400.wins\endcsname{36}
\expandafter\gdef\csname val@ata.curve.RED.1000.4000.ci_high\endcsname{33.156}
\expandafter\gdef\csname val@ata.curve.RED.1000.4000.ci_low\endcsname{18.301}
\expandafter\gdef\csname val@ata.curve.RED.1000.4000.completed\endcsname{128}
\expandafter\gdef\csname val@ata.curve.RED.1000.4000.unfinished\endcsname{0}
\expandafter\gdef\csname val@ata.curve.RED.1000.4000.win_rate\endcsname{25}
\expandafter\gdef\csname val@ata.curve.RED.1000.4000.wins\endcsname{32}
\expandafter\gdef\csname val@ata.curve.RED.1000.500.ci_high\endcsname{33.987}
\expandafter\gdef\csname val@ata.curve.RED.1000.500.ci_low\endcsname{18.987}
\expandafter\gdef\csname val@ata.curve.RED.1000.500.completed\endcsname{128}
\expandafter\gdef\csname val@ata.curve.RED.1000.500.unfinished\endcsname{0}
\expandafter\gdef\csname val@ata.curve.RED.1000.500.win_rate\endcsname{25.781}
\expandafter\gdef\csname val@ata.curve.RED.1000.500.wins\endcsname{33}
\expandafter\gdef\csname val@ata.curve.RED.1000.600.ci_high\endcsname{26.385}
\expandafter\gdef\csname val@ata.curve.RED.1000.600.ci_low\endcsname{12.936}
\expandafter\gdef\csname val@ata.curve.RED.1000.600.completed\endcsname{128}
\expandafter\gdef\csname val@ata.curve.RED.1000.600.unfinished\endcsname{0}
\expandafter\gdef\csname val@ata.curve.RED.1000.600.win_rate\endcsname{18.75}
\expandafter\gdef\csname val@ata.curve.RED.1000.600.wins\endcsname{24}
\expandafter\gdef\csname val@ata.curve.RED.1000.700.ci_high\endcsname{32.321}
\expandafter\gdef\csname val@ata.curve.RED.1000.700.ci_low\endcsname{17.619}
\expandafter\gdef\csname val@ata.curve.RED.1000.700.completed\endcsname{128}
\expandafter\gdef\csname val@ata.curve.RED.1000.700.unfinished\endcsname{0}
\expandafter\gdef\csname val@ata.curve.RED.1000.700.win_rate\endcsname{24.219}
\expandafter\gdef\csname val@ata.curve.RED.1000.700.wins\endcsname{31}
\expandafter\gdef\csname val@ata.curve.RED.1000.800.ci_high\endcsname{28.099}
\expandafter\gdef\csname val@ata.curve.RED.1000.800.ci_low\endcsname{14.256}
\expandafter\gdef\csname val@ata.curve.RED.1000.800.completed\endcsname{128}
\expandafter\gdef\csname val@ata.curve.RED.1000.800.unfinished\endcsname{0}
\expandafter\gdef\csname val@ata.curve.RED.1000.800.win_rate\endcsname{20.312}
\expandafter\gdef\csname val@ata.curve.RED.1000.800.wins\endcsname{26}
\expandafter\gdef\csname val@ata.curve.RED.1000.900.ci_high\endcsname{8.8187}
\expandafter\gdef\csname val@ata.curve.RED.1000.900.ci_low\endcsname{1.6799}
\expandafter\gdef\csname val@ata.curve.RED.1000.900.completed\endcsname{128}
\expandafter\gdef\csname val@ata.curve.RED.1000.900.unfinished\endcsname{0}
\expandafter\gdef\csname val@ata.curve.RED.1000.900.win_rate\endcsname{3.9062}
\expandafter\gdef\csname val@ata.curve.RED.1000.900.wins\endcsname{5}
\expandafter\gdef\csname val@ata.curve.RED.1000.mean_win_rate\endcsname{22.694}
\expandafter\gdef\csname val@ata.curve.RED.2000.0.ci_high\endcsname{100}
\expandafter\gdef\csname val@ata.curve.RED.2000.0.ci_low\endcsname{97.086}
\expandafter\gdef\csname val@ata.curve.RED.2000.0.completed\endcsname{128}
\expandafter\gdef\csname val@ata.curve.RED.2000.0.unfinished\endcsname{0}
\expandafter\gdef\csname val@ata.curve.RED.2000.0.win_rate\endcsname{100}
\expandafter\gdef\csname val@ata.curve.RED.2000.0.wins\endcsname{128}
\expandafter\gdef\csname val@ata.curve.RED.2000.100.ci_high\endcsname{45.343}
\expandafter\gdef\csname val@ata.curve.RED.2000.100.ci_low\endcsname{28.868}
\expandafter\gdef\csname val@ata.curve.RED.2000.100.completed\endcsname{128}
\expandafter\gdef\csname val@ata.curve.RED.2000.100.unfinished\endcsname{0}
\expandafter\gdef\csname val@ata.curve.RED.2000.100.win_rate\endcsname{36.719}
\expandafter\gdef\csname val@ata.curve.RED.2000.100.wins\endcsname{47}
\expandafter\gdef\csname val@ata.curve.RED.2000.1000.ci_high\endcsname{25.522}
\expandafter\gdef\csname val@ata.curve.RED.2000.1000.ci_low\endcsname{12.282}
\expandafter\gdef\csname val@ata.curve.RED.2000.1000.completed\endcsname{128}
\expandafter\gdef\csname val@ata.curve.RED.2000.1000.unfinished\endcsname{0}
\expandafter\gdef\csname val@ata.curve.RED.2000.1000.win_rate\endcsname{17.969}
\expandafter\gdef\csname val@ata.curve.RED.2000.1000.wins\endcsname{23}
\expandafter\gdef\csname val@ata.curve.RED.2000.1100.ci_high\endcsname{21.135}
\expandafter\gdef\csname val@ata.curve.RED.2000.1100.ci_low\endcsname{9.084}
\expandafter\gdef\csname val@ata.curve.RED.2000.1100.completed\endcsname{128}
\expandafter\gdef\csname val@ata.curve.RED.2000.1100.unfinished\endcsname{0}
\expandafter\gdef\csname val@ata.curve.RED.2000.1100.win_rate\endcsname{14.062}
\expandafter\gdef\csname val@ata.curve.RED.2000.1100.wins\endcsname{18}
\expandafter\gdef\csname val@ata.curve.RED.2000.1200.ci_high\endcsname{20.242}
\expandafter\gdef\csname val@ata.curve.RED.2000.1200.ci_low\endcsname{8.4602}
\expandafter\gdef\csname val@ata.curve.RED.2000.1200.completed\endcsname{128}
\expandafter\gdef\csname val@ata.curve.RED.2000.1200.unfinished\endcsname{0}
\expandafter\gdef\csname val@ata.curve.RED.2000.1200.win_rate\endcsname{13.281}
\expandafter\gdef\csname val@ata.curve.RED.2000.1200.wins\endcsname{17}
\expandafter\gdef\csname val@ata.curve.RED.2000.1300.ci_high\endcsname{26.385}
\expandafter\gdef\csname val@ata.curve.RED.2000.1300.ci_low\endcsname{12.936}
\expandafter\gdef\csname val@ata.curve.RED.2000.1300.completed\endcsname{128}
\expandafter\gdef\csname val@ata.curve.RED.2000.1300.unfinished\endcsname{0}
\expandafter\gdef\csname val@ata.curve.RED.2000.1300.win_rate\endcsname{18.75}
\expandafter\gdef\csname val@ata.curve.RED.2000.1300.wins\endcsname{24}
\expandafter\gdef\csname val@ata.curve.RED.2000.1400.ci_high\endcsname{28.951}
\expandafter\gdef\csname val@ata.curve.RED.2000.1400.ci_low\endcsname{14.921}
\expandafter\gdef\csname val@ata.curve.RED.2000.1400.completed\endcsname{128}
\expandafter\gdef\csname val@ata.curve.RED.2000.1400.unfinished\endcsname{0}
\expandafter\gdef\csname val@ata.curve.RED.2000.1400.win_rate\endcsname{21.094}
\expandafter\gdef\csname val@ata.curve.RED.2000.1400.wins\endcsname{27}
\expandafter\gdef\csname val@ata.curve.RED.2000.1500.ci_high\endcsname{7.7598}
\expandafter\gdef\csname val@ata.curve.RED.2000.1500.ci_low\endcsname{1.2218}
\expandafter\gdef\csname val@ata.curve.RED.2000.1500.completed\endcsname{128}
\expandafter\gdef\csname val@ata.curve.RED.2000.1500.unfinished\endcsname{0}
\expandafter\gdef\csname val@ata.curve.RED.2000.1500.win_rate\endcsname{3.125}
\expandafter\gdef\csname val@ata.curve.RED.2000.1500.wins\endcsname{4}
\expandafter\gdef\csname val@ata.curve.RED.2000.1600.ci_high\endcsname{29.798}
\expandafter\gdef\csname val@ata.curve.RED.2000.1600.ci_low\endcsname{15.591}
\expandafter\gdef\csname val@ata.curve.RED.2000.1600.completed\endcsname{128}
\expandafter\gdef\csname val@ata.curve.RED.2000.1600.unfinished\endcsname{0}
\expandafter\gdef\csname val@ata.curve.RED.2000.1600.win_rate\endcsname{21.875}
\expandafter\gdef\csname val@ata.curve.RED.2000.1600.wins\endcsname{28}
\expandafter\gdef\csname val@ata.curve.RED.2000.1700.ci_high\endcsname{25.522}
\expandafter\gdef\csname val@ata.curve.RED.2000.1700.ci_low\endcsname{12.282}
\expandafter\gdef\csname val@ata.curve.RED.2000.1700.completed\endcsname{128}
\expandafter\gdef\csname val@ata.curve.RED.2000.1700.unfinished\endcsname{0}
\expandafter\gdef\csname val@ata.curve.RED.2000.1700.win_rate\endcsname{17.969}
\expandafter\gdef\csname val@ata.curve.RED.2000.1700.wins\endcsname{23}
\expandafter\gdef\csname val@ata.curve.RED.2000.1800.ci_high\endcsname{33.156}
\expandafter\gdef\csname val@ata.curve.RED.2000.1800.ci_low\endcsname{18.301}
\expandafter\gdef\csname val@ata.curve.RED.2000.1800.completed\endcsname{128}
\expandafter\gdef\csname val@ata.curve.RED.2000.1800.unfinished\endcsname{0}
\expandafter\gdef\csname val@ata.curve.RED.2000.1800.win_rate\endcsname{25}
\expandafter\gdef\csname val@ata.curve.RED.2000.1800.wins\endcsname{32}
\expandafter\gdef\csname val@ata.curve.RED.2000.1900.ci_high\endcsname{22.023}
\expandafter\gdef\csname val@ata.curve.RED.2000.1900.ci_low\endcsname{9.7135}
\expandafter\gdef\csname val@ata.curve.RED.2000.1900.completed\endcsname{128}
\expandafter\gdef\csname val@ata.curve.RED.2000.1900.unfinished\endcsname{0}
\expandafter\gdef\csname val@ata.curve.RED.2000.1900.win_rate\endcsname{14.844}
\expandafter\gdef\csname val@ata.curve.RED.2000.1900.wins\endcsname{19}
\expandafter\gdef\csname val@ata.curve.RED.2000.200.ci_high\endcsname{38.101}
\expandafter\gdef\csname val@ata.curve.RED.2000.200.ci_low\endcsname{22.458}
\expandafter\gdef\csname val@ata.curve.RED.2000.200.completed\endcsname{128}
\expandafter\gdef\csname val@ata.curve.RED.2000.200.unfinished\endcsname{0}
\expandafter\gdef\csname val@ata.curve.RED.2000.200.win_rate\endcsname{29.688}
\expandafter\gdef\csname val@ata.curve.RED.2000.200.wins\endcsname{38}
\expandafter\gdef\csname val@ata.curve.RED.2000.2000.ci_high\endcsname{26.385}
\expandafter\gdef\csname val@ata.curve.RED.2000.2000.ci_low\endcsname{12.936}
\expandafter\gdef\csname val@ata.curve.RED.2000.2000.completed\endcsname{128}
\expandafter\gdef\csname val@ata.curve.RED.2000.2000.unfinished\endcsname{0}
\expandafter\gdef\csname val@ata.curve.RED.2000.2000.win_rate\endcsname{18.75}
\expandafter\gdef\csname val@ata.curve.RED.2000.2000.wins\endcsname{24}
\expandafter\gdef\csname val@ata.curve.RED.2000.2100.ci_high\endcsname{15.673}
\expandafter\gdef\csname val@ata.curve.RED.2000.2100.ci_low\endcsname{5.4444}
\expandafter\gdef\csname val@ata.curve.RED.2000.2100.completed\endcsname{128}
\expandafter\gdef\csname val@ata.curve.RED.2000.2100.unfinished\endcsname{0}
\expandafter\gdef\csname val@ata.curve.RED.2000.2100.win_rate\endcsname{9.375}
\expandafter\gdef\csname val@ata.curve.RED.2000.2100.wins\endcsname{12}
\expandafter\gdef\csname val@ata.curve.RED.2000.2200.ci_high\endcsname{24.654}
\expandafter\gdef\csname val@ata.curve.RED.2000.2200.ci_low\endcsname{11.633}
\expandafter\gdef\csname val@ata.curve.RED.2000.2200.completed\endcsname{128}
\expandafter\gdef\csname val@ata.curve.RED.2000.2200.unfinished\endcsname{0}
\expandafter\gdef\csname val@ata.curve.RED.2000.2200.win_rate\endcsname{17.188}
\expandafter\gdef\csname val@ata.curve.RED.2000.2200.wins\endcsname{22}
\expandafter\gdef\csname val@ata.curve.RED.2000.2300.ci_high\endcsname{13.785}
\expandafter\gdef\csname val@ata.curve.RED.2000.2300.ci_low\endcsname{4.2987}
\expandafter\gdef\csname val@ata.curve.RED.2000.2300.completed\endcsname{128}
\expandafter\gdef\csname val@ata.curve.RED.2000.2300.unfinished\endcsname{0}
\expandafter\gdef\csname val@ata.curve.RED.2000.2300.win_rate\endcsname{7.8125}
\expandafter\gdef\csname val@ata.curve.RED.2000.2300.wins\endcsname{10}
\expandafter\gdef\csname val@ata.curve.RED.2000.2400.ci_high\endcsname{12.823}
\expandafter\gdef\csname val@ata.curve.RED.2000.2400.ci_low\endcsname{3.743}
\expandafter\gdef\csname val@ata.curve.RED.2000.2400.completed\endcsname{128}
\expandafter\gdef\csname val@ata.curve.RED.2000.2400.unfinished\endcsname{0}
\expandafter\gdef\csname val@ata.curve.RED.2000.2400.win_rate\endcsname{7.0312}
\expandafter\gdef\csname val@ata.curve.RED.2000.2400.wins\endcsname{9}
\expandafter\gdef\csname val@ata.curve.RED.2000.2500.ci_high\endcsname{22.023}
\expandafter\gdef\csname val@ata.curve.RED.2000.2500.ci_low\endcsname{9.7135}
\expandafter\gdef\csname val@ata.curve.RED.2000.2500.completed\endcsname{128}
\expandafter\gdef\csname val@ata.curve.RED.2000.2500.unfinished\endcsname{0}
\expandafter\gdef\csname val@ata.curve.RED.2000.2500.win_rate\endcsname{14.844}
\expandafter\gdef\csname val@ata.curve.RED.2000.2500.wins\endcsname{19}
\expandafter\gdef\csname val@ata.curve.RED.2000.2600.ci_high\endcsname{15.673}
\expandafter\gdef\csname val@ata.curve.RED.2000.2600.ci_low\endcsname{5.4444}
\expandafter\gdef\csname val@ata.curve.RED.2000.2600.completed\endcsname{128}
\expandafter\gdef\csname val@ata.curve.RED.2000.2600.unfinished\endcsname{0}
\expandafter\gdef\csname val@ata.curve.RED.2000.2600.win_rate\endcsname{9.375}
\expandafter\gdef\csname val@ata.curve.RED.2000.2600.wins\endcsname{12}
\expandafter\gdef\csname val@ata.curve.RED.2000.2700.ci_high\endcsname{29.798}
\expandafter\gdef\csname val@ata.curve.RED.2000.2700.ci_low\endcsname{15.591}
\expandafter\gdef\csname val@ata.curve.RED.2000.2700.completed\endcsname{128}
\expandafter\gdef\csname val@ata.curve.RED.2000.2700.unfinished\endcsname{0}
\expandafter\gdef\csname val@ata.curve.RED.2000.2700.win_rate\endcsname{21.875}
\expandafter\gdef\csname val@ata.curve.RED.2000.2700.wins\endcsname{28}
\expandafter\gdef\csname val@ata.curve.RED.2000.2800.ci_high\endcsname{26.385}
\expandafter\gdef\csname val@ata.curve.RED.2000.2800.ci_low\endcsname{12.936}
\expandafter\gdef\csname val@ata.curve.RED.2000.2800.completed\endcsname{128}
\expandafter\gdef\csname val@ata.curve.RED.2000.2800.unfinished\endcsname{0}
\expandafter\gdef\csname val@ata.curve.RED.2000.2800.win_rate\endcsname{18.75}
\expandafter\gdef\csname val@ata.curve.RED.2000.2800.wins\endcsname{24}
\expandafter\gdef\csname val@ata.curve.RED.2000.2900.ci_high\endcsname{10.858}
\expandafter\gdef\csname val@ata.curve.RED.2000.2900.ci_low\endcsname{2.674}
\expandafter\gdef\csname val@ata.curve.RED.2000.2900.completed\endcsname{128}
\expandafter\gdef\csname val@ata.curve.RED.2000.2900.unfinished\endcsname{0}
\expandafter\gdef\csname val@ata.curve.RED.2000.2900.win_rate\endcsname{5.4688}
\expandafter\gdef\csname val@ata.curve.RED.2000.2900.wins\endcsname{7}
\expandafter\gdef\csname val@ata.curve.RED.2000.300.ci_high\endcsname{27.244}
\expandafter\gdef\csname val@ata.curve.RED.2000.300.ci_low\endcsname{13.594}
\expandafter\gdef\csname val@ata.curve.RED.2000.300.completed\endcsname{128}
\expandafter\gdef\csname val@ata.curve.RED.2000.300.unfinished\endcsname{0}
\expandafter\gdef\csname val@ata.curve.RED.2000.300.win_rate\endcsname{19.531}
\expandafter\gdef\csname val@ata.curve.RED.2000.300.wins\endcsname{25}
\expandafter\gdef\csname val@ata.curve.RED.2000.3000.ci_high\endcsname{5.5181}
\expandafter\gdef\csname val@ata.curve.RED.2000.3000.ci_low\endcsname{0.42954}
\expandafter\gdef\csname val@ata.curve.RED.2000.3000.completed\endcsname{128}
\expandafter\gdef\csname val@ata.curve.RED.2000.3000.unfinished\endcsname{0}
\expandafter\gdef\csname val@ata.curve.RED.2000.3000.win_rate\endcsname{1.5625}
\expandafter\gdef\csname val@ata.curve.RED.2000.3000.wins\endcsname{2}
\expandafter\gdef\csname val@ata.curve.RED.2000.3100.ci_high\endcsname{7.7598}
\expandafter\gdef\csname val@ata.curve.RED.2000.3100.ci_low\endcsname{1.2218}
\expandafter\gdef\csname val@ata.curve.RED.2000.3100.completed\endcsname{128}
\expandafter\gdef\csname val@ata.curve.RED.2000.3100.unfinished\endcsname{0}
\expandafter\gdef\csname val@ata.curve.RED.2000.3100.win_rate\endcsname{3.125}
\expandafter\gdef\csname val@ata.curve.RED.2000.3100.wins\endcsname{4}
\expandafter\gdef\csname val@ata.curve.RED.2000.3200.ci_high\endcsname{7.7598}
\expandafter\gdef\csname val@ata.curve.RED.2000.3200.ci_low\endcsname{1.2218}
\expandafter\gdef\csname val@ata.curve.RED.2000.3200.completed\endcsname{128}
\expandafter\gdef\csname val@ata.curve.RED.2000.3200.unfinished\endcsname{0}
\expandafter\gdef\csname val@ata.curve.RED.2000.3200.win_rate\endcsname{3.125}
\expandafter\gdef\csname val@ata.curve.RED.2000.3200.wins\endcsname{4}
\expandafter\gdef\csname val@ata.curve.RED.2000.3300.ci_high\endcsname{24.654}
\expandafter\gdef\csname val@ata.curve.RED.2000.3300.ci_low\endcsname{11.633}
\expandafter\gdef\csname val@ata.curve.RED.2000.3300.completed\endcsname{128}
\expandafter\gdef\csname val@ata.curve.RED.2000.3300.unfinished\endcsname{0}
\expandafter\gdef\csname val@ata.curve.RED.2000.3300.win_rate\endcsname{17.188}
\expandafter\gdef\csname val@ata.curve.RED.2000.3300.wins\endcsname{22}
\expandafter\gdef\csname val@ata.curve.RED.2000.3400.ci_high\endcsname{23.782}
\expandafter\gdef\csname val@ata.curve.RED.2000.3400.ci_low\endcsname{10.988}
\expandafter\gdef\csname val@ata.curve.RED.2000.3400.completed\endcsname{128}
\expandafter\gdef\csname val@ata.curve.RED.2000.3400.unfinished\endcsname{0}
\expandafter\gdef\csname val@ata.curve.RED.2000.3400.win_rate\endcsname{16.406}
\expandafter\gdef\csname val@ata.curve.RED.2000.3400.wins\endcsname{21}
\expandafter\gdef\csname val@ata.curve.RED.2000.3500.ci_high\endcsname{28.099}
\expandafter\gdef\csname val@ata.curve.RED.2000.3500.ci_low\endcsname{14.256}
\expandafter\gdef\csname val@ata.curve.RED.2000.3500.completed\endcsname{128}
\expandafter\gdef\csname val@ata.curve.RED.2000.3500.unfinished\endcsname{0}
\expandafter\gdef\csname val@ata.curve.RED.2000.3500.win_rate\endcsname{20.312}
\expandafter\gdef\csname val@ata.curve.RED.2000.3500.wins\endcsname{26}
\expandafter\gdef\csname val@ata.curve.RED.2000.3600.ci_high\endcsname{31.484}
\expandafter\gdef\csname val@ata.curve.RED.2000.3600.ci_low\endcsname{16.939}
\expandafter\gdef\csname val@ata.curve.RED.2000.3600.completed\endcsname{128}
\expandafter\gdef\csname val@ata.curve.RED.2000.3600.unfinished\endcsname{0}
\expandafter\gdef\csname val@ata.curve.RED.2000.3600.win_rate\endcsname{23.438}
\expandafter\gdef\csname val@ata.curve.RED.2000.3600.wins\endcsname{30}
\expandafter\gdef\csname val@ata.curve.RED.2000.3700.ci_high\endcsname{28.099}
\expandafter\gdef\csname val@ata.curve.RED.2000.3700.ci_low\endcsname{14.256}
\expandafter\gdef\csname val@ata.curve.RED.2000.3700.completed\endcsname{128}
\expandafter\gdef\csname val@ata.curve.RED.2000.3700.unfinished\endcsname{0}
\expandafter\gdef\csname val@ata.curve.RED.2000.3700.win_rate\endcsname{20.312}
\expandafter\gdef\csname val@ata.curve.RED.2000.3700.wins\endcsname{26}
\expandafter\gdef\csname val@ata.curve.RED.2000.3800.ci_high\endcsname{26.385}
\expandafter\gdef\csname val@ata.curve.RED.2000.3800.ci_low\endcsname{12.936}
\expandafter\gdef\csname val@ata.curve.RED.2000.3800.completed\endcsname{128}
\expandafter\gdef\csname val@ata.curve.RED.2000.3800.unfinished\endcsname{0}
\expandafter\gdef\csname val@ata.curve.RED.2000.3800.win_rate\endcsname{18.75}
\expandafter\gdef\csname val@ata.curve.RED.2000.3800.wins\endcsname{24}
\expandafter\gdef\csname val@ata.curve.RED.2000.3900.ci_high\endcsname{24.654}
\expandafter\gdef\csname val@ata.curve.RED.2000.3900.ci_low\endcsname{11.633}
\expandafter\gdef\csname val@ata.curve.RED.2000.3900.completed\endcsname{128}
\expandafter\gdef\csname val@ata.curve.RED.2000.3900.unfinished\endcsname{0}
\expandafter\gdef\csname val@ata.curve.RED.2000.3900.win_rate\endcsname{17.188}
\expandafter\gdef\csname val@ata.curve.RED.2000.3900.wins\endcsname{22}
\expandafter\gdef\csname val@ata.curve.RED.2000.400.ci_high\endcsname{30.643}
\expandafter\gdef\csname val@ata.curve.RED.2000.400.ci_low\endcsname{16.263}
\expandafter\gdef\csname val@ata.curve.RED.2000.400.completed\endcsname{128}
\expandafter\gdef\csname val@ata.curve.RED.2000.400.unfinished\endcsname{0}
\expandafter\gdef\csname val@ata.curve.RED.2000.400.win_rate\endcsname{22.656}
\expandafter\gdef\csname val@ata.curve.RED.2000.400.wins\endcsname{29}
\expandafter\gdef\csname val@ata.curve.RED.2000.4000.ci_high\endcsname{29.798}
\expandafter\gdef\csname val@ata.curve.RED.2000.4000.ci_low\endcsname{15.591}
\expandafter\gdef\csname val@ata.curve.RED.2000.4000.completed\endcsname{128}
\expandafter\gdef\csname val@ata.curve.RED.2000.4000.unfinished\endcsname{0}
\expandafter\gdef\csname val@ata.curve.RED.2000.4000.win_rate\endcsname{21.875}
\expandafter\gdef\csname val@ata.curve.RED.2000.4000.wins\endcsname{28}
\expandafter\gdef\csname val@ata.curve.RED.2000.500.ci_high\endcsname{21.135}
\expandafter\gdef\csname val@ata.curve.RED.2000.500.ci_low\endcsname{9.084}
\expandafter\gdef\csname val@ata.curve.RED.2000.500.completed\endcsname{128}
\expandafter\gdef\csname val@ata.curve.RED.2000.500.unfinished\endcsname{0}
\expandafter\gdef\csname val@ata.curve.RED.2000.500.win_rate\endcsname{14.062}
\expandafter\gdef\csname val@ata.curve.RED.2000.500.wins\endcsname{18}
\expandafter\gdef\csname val@ata.curve.RED.2000.600.ci_high\endcsname{31.484}
\expandafter\gdef\csname val@ata.curve.RED.2000.600.ci_low\endcsname{16.939}
\expandafter\gdef\csname val@ata.curve.RED.2000.600.completed\endcsname{128}
\expandafter\gdef\csname val@ata.curve.RED.2000.600.unfinished\endcsname{0}
\expandafter\gdef\csname val@ata.curve.RED.2000.600.win_rate\endcsname{23.438}
\expandafter\gdef\csname val@ata.curve.RED.2000.600.wins\endcsname{30}
\expandafter\gdef\csname val@ata.curve.RED.2000.700.ci_high\endcsname{22.905}
\expandafter\gdef\csname val@ata.curve.RED.2000.700.ci_low\endcsname{10.348}
\expandafter\gdef\csname val@ata.curve.RED.2000.700.completed\endcsname{128}
\expandafter\gdef\csname val@ata.curve.RED.2000.700.unfinished\endcsname{0}
\expandafter\gdef\csname val@ata.curve.RED.2000.700.win_rate\endcsname{15.625}
\expandafter\gdef\csname val@ata.curve.RED.2000.700.wins\endcsname{20}
\expandafter\gdef\csname val@ata.curve.RED.2000.800.ci_high\endcsname{17.523}
\expandafter\gdef\csname val@ata.curve.RED.2000.800.ci_low\endcsname{6.6279}
\expandafter\gdef\csname val@ata.curve.RED.2000.800.completed\endcsname{128}
\expandafter\gdef\csname val@ata.curve.RED.2000.800.unfinished\endcsname{0}
\expandafter\gdef\csname val@ata.curve.RED.2000.800.win_rate\endcsname{10.938}
\expandafter\gdef\csname val@ata.curve.RED.2000.800.wins\endcsname{14}
\expandafter\gdef\csname val@ata.curve.RED.2000.900.ci_high\endcsname{12.823}
\expandafter\gdef\csname val@ata.curve.RED.2000.900.ci_low\endcsname{3.743}
\expandafter\gdef\csname val@ata.curve.RED.2000.900.completed\endcsname{128}
\expandafter\gdef\csname val@ata.curve.RED.2000.900.unfinished\endcsname{0}
\expandafter\gdef\csname val@ata.curve.RED.2000.900.win_rate\endcsname{7.0312}
\expandafter\gdef\csname val@ata.curve.RED.2000.900.wins\endcsname{9}
\expandafter\gdef\csname val@ata.curve.RED.2000.mean_win_rate\endcsname{18.083}
\expandafter\gdef\csname val@ata.curve.RED.4000.0.ci_high\endcsname{100}
\expandafter\gdef\csname val@ata.curve.RED.4000.0.ci_low\endcsname{97.086}
\expandafter\gdef\csname val@ata.curve.RED.4000.0.completed\endcsname{128}
\expandafter\gdef\csname val@ata.curve.RED.4000.0.unfinished\endcsname{0}
\expandafter\gdef\csname val@ata.curve.RED.4000.0.win_rate\endcsname{100}
\expandafter\gdef\csname val@ata.curve.RED.4000.0.wins\endcsname{128}
\expandafter\gdef\csname val@ata.curve.RED.4000.100.ci_high\endcsname{2.9137}
\expandafter\gdef\csname val@ata.curve.RED.4000.100.ci_low\endcsname{0}
\expandafter\gdef\csname val@ata.curve.RED.4000.100.completed\endcsname{128}
\expandafter\gdef\csname val@ata.curve.RED.4000.100.unfinished\endcsname{0}
\expandafter\gdef\csname val@ata.curve.RED.4000.100.win_rate\endcsname{0}
\expandafter\gdef\csname val@ata.curve.RED.4000.100.wins\endcsname{0}
\expandafter\gdef\csname val@ata.curve.RED.4000.1000.ci_high\endcsname{2.9137}
\expandafter\gdef\csname val@ata.curve.RED.4000.1000.ci_low\endcsname{0}
\expandafter\gdef\csname val@ata.curve.RED.4000.1000.completed\endcsname{128}
\expandafter\gdef\csname val@ata.curve.RED.4000.1000.unfinished\endcsname{0}
\expandafter\gdef\csname val@ata.curve.RED.4000.1000.win_rate\endcsname{0}
\expandafter\gdef\csname val@ata.curve.RED.4000.1000.wins\endcsname{0}
\expandafter\gdef\csname val@ata.curve.RED.4000.1100.ci_high\endcsname{2.9137}
\expandafter\gdef\csname val@ata.curve.RED.4000.1100.ci_low\endcsname{0}
\expandafter\gdef\csname val@ata.curve.RED.4000.1100.completed\endcsname{128}
\expandafter\gdef\csname val@ata.curve.RED.4000.1100.unfinished\endcsname{0}
\expandafter\gdef\csname val@ata.curve.RED.4000.1100.win_rate\endcsname{0}
\expandafter\gdef\csname val@ata.curve.RED.4000.1100.wins\endcsname{0}
\expandafter\gdef\csname val@ata.curve.RED.4000.1200.ci_high\endcsname{2.9137}
\expandafter\gdef\csname val@ata.curve.RED.4000.1200.ci_low\endcsname{0}
\expandafter\gdef\csname val@ata.curve.RED.4000.1200.completed\endcsname{128}
\expandafter\gdef\csname val@ata.curve.RED.4000.1200.unfinished\endcsname{0}
\expandafter\gdef\csname val@ata.curve.RED.4000.1200.win_rate\endcsname{0}
\expandafter\gdef\csname val@ata.curve.RED.4000.1200.wins\endcsname{0}
\expandafter\gdef\csname val@ata.curve.RED.4000.1300.ci_high\endcsname{2.9137}
\expandafter\gdef\csname val@ata.curve.RED.4000.1300.ci_low\endcsname{0}
\expandafter\gdef\csname val@ata.curve.RED.4000.1300.completed\endcsname{128}
\expandafter\gdef\csname val@ata.curve.RED.4000.1300.unfinished\endcsname{0}
\expandafter\gdef\csname val@ata.curve.RED.4000.1300.win_rate\endcsname{0}
\expandafter\gdef\csname val@ata.curve.RED.4000.1300.wins\endcsname{0}
\expandafter\gdef\csname val@ata.curve.RED.4000.1400.ci_high\endcsname{7.7598}
\expandafter\gdef\csname val@ata.curve.RED.4000.1400.ci_low\endcsname{1.2218}
\expandafter\gdef\csname val@ata.curve.RED.4000.1400.completed\endcsname{128}
\expandafter\gdef\csname val@ata.curve.RED.4000.1400.unfinished\endcsname{0}
\expandafter\gdef\csname val@ata.curve.RED.4000.1400.win_rate\endcsname{3.125}
\expandafter\gdef\csname val@ata.curve.RED.4000.1400.wins\endcsname{4}
\expandafter\gdef\csname val@ata.curve.RED.4000.1500.ci_high\endcsname{4.2926}
\expandafter\gdef\csname val@ata.curve.RED.4000.1500.ci_low\endcsname{0.13804}
\expandafter\gdef\csname val@ata.curve.RED.4000.1500.completed\endcsname{128}
\expandafter\gdef\csname val@ata.curve.RED.4000.1500.unfinished\endcsname{0}
\expandafter\gdef\csname val@ata.curve.RED.4000.1500.win_rate\endcsname{0.78125}
\expandafter\gdef\csname val@ata.curve.RED.4000.1500.wins\endcsname{1}
\expandafter\gdef\csname val@ata.curve.RED.4000.1600.ci_high\endcsname{2.9137}
\expandafter\gdef\csname val@ata.curve.RED.4000.1600.ci_low\endcsname{0}
\expandafter\gdef\csname val@ata.curve.RED.4000.1600.completed\endcsname{128}
\expandafter\gdef\csname val@ata.curve.RED.4000.1600.unfinished\endcsname{0}
\expandafter\gdef\csname val@ata.curve.RED.4000.1600.win_rate\endcsname{0}
\expandafter\gdef\csname val@ata.curve.RED.4000.1600.wins\endcsname{0}
\expandafter\gdef\csname val@ata.curve.RED.4000.1700.ci_high\endcsname{2.9137}
\expandafter\gdef\csname val@ata.curve.RED.4000.1700.ci_low\endcsname{0}
\expandafter\gdef\csname val@ata.curve.RED.4000.1700.completed\endcsname{128}
\expandafter\gdef\csname val@ata.curve.RED.4000.1700.unfinished\endcsname{0}
\expandafter\gdef\csname val@ata.curve.RED.4000.1700.win_rate\endcsname{0}
\expandafter\gdef\csname val@ata.curve.RED.4000.1700.wins\endcsname{0}
\expandafter\gdef\csname val@ata.curve.RED.4000.1800.ci_high\endcsname{2.9137}
\expandafter\gdef\csname val@ata.curve.RED.4000.1800.ci_low\endcsname{0}
\expandafter\gdef\csname val@ata.curve.RED.4000.1800.completed\endcsname{128}
\expandafter\gdef\csname val@ata.curve.RED.4000.1800.unfinished\endcsname{0}
\expandafter\gdef\csname val@ata.curve.RED.4000.1800.win_rate\endcsname{0}
\expandafter\gdef\csname val@ata.curve.RED.4000.1800.wins\endcsname{0}
\expandafter\gdef\csname val@ata.curve.RED.4000.1900.ci_high\endcsname{2.9137}
\expandafter\gdef\csname val@ata.curve.RED.4000.1900.ci_low\endcsname{0}
\expandafter\gdef\csname val@ata.curve.RED.4000.1900.completed\endcsname{128}
\expandafter\gdef\csname val@ata.curve.RED.4000.1900.unfinished\endcsname{0}
\expandafter\gdef\csname val@ata.curve.RED.4000.1900.win_rate\endcsname{0}
\expandafter\gdef\csname val@ata.curve.RED.4000.1900.wins\endcsname{0}
\expandafter\gdef\csname val@ata.curve.RED.4000.200.ci_high\endcsname{2.9137}
\expandafter\gdef\csname val@ata.curve.RED.4000.200.ci_low\endcsname{0}
\expandafter\gdef\csname val@ata.curve.RED.4000.200.completed\endcsname{128}
\expandafter\gdef\csname val@ata.curve.RED.4000.200.unfinished\endcsname{0}
\expandafter\gdef\csname val@ata.curve.RED.4000.200.win_rate\endcsname{0}
\expandafter\gdef\csname val@ata.curve.RED.4000.200.wins\endcsname{0}
\expandafter\gdef\csname val@ata.curve.RED.4000.2000.ci_high\endcsname{2.9137}
\expandafter\gdef\csname val@ata.curve.RED.4000.2000.ci_low\endcsname{0}
\expandafter\gdef\csname val@ata.curve.RED.4000.2000.completed\endcsname{128}
\expandafter\gdef\csname val@ata.curve.RED.4000.2000.unfinished\endcsname{0}
\expandafter\gdef\csname val@ata.curve.RED.4000.2000.win_rate\endcsname{0}
\expandafter\gdef\csname val@ata.curve.RED.4000.2000.wins\endcsname{0}
\expandafter\gdef\csname val@ata.curve.RED.4000.2100.ci_high\endcsname{2.9137}
\expandafter\gdef\csname val@ata.curve.RED.4000.2100.ci_low\endcsname{0}
\expandafter\gdef\csname val@ata.curve.RED.4000.2100.completed\endcsname{128}
\expandafter\gdef\csname val@ata.curve.RED.4000.2100.unfinished\endcsname{0}
\expandafter\gdef\csname val@ata.curve.RED.4000.2100.win_rate\endcsname{0}
\expandafter\gdef\csname val@ata.curve.RED.4000.2100.wins\endcsname{0}
\expandafter\gdef\csname val@ata.curve.RED.4000.2200.ci_high\endcsname{2.9137}
\expandafter\gdef\csname val@ata.curve.RED.4000.2200.ci_low\endcsname{0}
\expandafter\gdef\csname val@ata.curve.RED.4000.2200.completed\endcsname{128}
\expandafter\gdef\csname val@ata.curve.RED.4000.2200.unfinished\endcsname{0}
\expandafter\gdef\csname val@ata.curve.RED.4000.2200.win_rate\endcsname{0}
\expandafter\gdef\csname val@ata.curve.RED.4000.2200.wins\endcsname{0}
\expandafter\gdef\csname val@ata.curve.RED.4000.2300.ci_high\endcsname{2.9137}
\expandafter\gdef\csname val@ata.curve.RED.4000.2300.ci_low\endcsname{0}
\expandafter\gdef\csname val@ata.curve.RED.4000.2300.completed\endcsname{128}
\expandafter\gdef\csname val@ata.curve.RED.4000.2300.unfinished\endcsname{0}
\expandafter\gdef\csname val@ata.curve.RED.4000.2300.win_rate\endcsname{0}
\expandafter\gdef\csname val@ata.curve.RED.4000.2300.wins\endcsname{0}
\expandafter\gdef\csname val@ata.curve.RED.4000.2400.ci_high\endcsname{42.148}
\expandafter\gdef\csname val@ata.curve.RED.4000.2400.ci_low\endcsname{25.995}
\expandafter\gdef\csname val@ata.curve.RED.4000.2400.completed\endcsname{128}
\expandafter\gdef\csname val@ata.curve.RED.4000.2400.unfinished\endcsname{0}
\expandafter\gdef\csname val@ata.curve.RED.4000.2400.win_rate\endcsname{33.594}
\expandafter\gdef\csname val@ata.curve.RED.4000.2400.wins\endcsname{43}
\expandafter\gdef\csname val@ata.curve.RED.4000.2500.ci_high\endcsname{2.9137}
\expandafter\gdef\csname val@ata.curve.RED.4000.2500.ci_low\endcsname{0}
\expandafter\gdef\csname val@ata.curve.RED.4000.2500.completed\endcsname{128}
\expandafter\gdef\csname val@ata.curve.RED.4000.2500.unfinished\endcsname{0}
\expandafter\gdef\csname val@ata.curve.RED.4000.2500.win_rate\endcsname{0}
\expandafter\gdef\csname val@ata.curve.RED.4000.2500.wins\endcsname{0}
\expandafter\gdef\csname val@ata.curve.RED.4000.2600.ci_high\endcsname{7.7598}
\expandafter\gdef\csname val@ata.curve.RED.4000.2600.ci_low\endcsname{1.2218}
\expandafter\gdef\csname val@ata.curve.RED.4000.2600.completed\endcsname{128}
\expandafter\gdef\csname val@ata.curve.RED.4000.2600.unfinished\endcsname{0}
\expandafter\gdef\csname val@ata.curve.RED.4000.2600.win_rate\endcsname{3.125}
\expandafter\gdef\csname val@ata.curve.RED.4000.2600.wins\endcsname{4}
\expandafter\gdef\csname val@ata.curve.RED.4000.2700.ci_high\endcsname{2.9137}
\expandafter\gdef\csname val@ata.curve.RED.4000.2700.ci_low\endcsname{0}
\expandafter\gdef\csname val@ata.curve.RED.4000.2700.completed\endcsname{128}
\expandafter\gdef\csname val@ata.curve.RED.4000.2700.unfinished\endcsname{0}
\expandafter\gdef\csname val@ata.curve.RED.4000.2700.win_rate\endcsname{0}
\expandafter\gdef\csname val@ata.curve.RED.4000.2700.wins\endcsname{0}
\expandafter\gdef\csname val@ata.curve.RED.4000.2800.ci_high\endcsname{2.9137}
\expandafter\gdef\csname val@ata.curve.RED.4000.2800.ci_low\endcsname{0}
\expandafter\gdef\csname val@ata.curve.RED.4000.2800.completed\endcsname{128}
\expandafter\gdef\csname val@ata.curve.RED.4000.2800.unfinished\endcsname{0}
\expandafter\gdef\csname val@ata.curve.RED.4000.2800.win_rate\endcsname{0}
\expandafter\gdef\csname val@ata.curve.RED.4000.2800.wins\endcsname{0}
\expandafter\gdef\csname val@ata.curve.RED.4000.2900.ci_high\endcsname{9.8498}
\expandafter\gdef\csname val@ata.curve.RED.4000.2900.ci_low\endcsname{2.1658}
\expandafter\gdef\csname val@ata.curve.RED.4000.2900.completed\endcsname{128}
\expandafter\gdef\csname val@ata.curve.RED.4000.2900.unfinished\endcsname{0}
\expandafter\gdef\csname val@ata.curve.RED.4000.2900.win_rate\endcsname{4.6875}
\expandafter\gdef\csname val@ata.curve.RED.4000.2900.wins\endcsname{6}
\expandafter\gdef\csname val@ata.curve.RED.4000.300.ci_high\endcsname{2.9137}
\expandafter\gdef\csname val@ata.curve.RED.4000.300.ci_low\endcsname{0}
\expandafter\gdef\csname val@ata.curve.RED.4000.300.completed\endcsname{128}
\expandafter\gdef\csname val@ata.curve.RED.4000.300.unfinished\endcsname{0}
\expandafter\gdef\csname val@ata.curve.RED.4000.300.win_rate\endcsname{0}
\expandafter\gdef\csname val@ata.curve.RED.4000.300.wins\endcsname{0}
\expandafter\gdef\csname val@ata.curve.RED.4000.3000.ci_high\endcsname{23.782}
\expandafter\gdef\csname val@ata.curve.RED.4000.3000.ci_low\endcsname{10.988}
\expandafter\gdef\csname val@ata.curve.RED.4000.3000.completed\endcsname{128}
\expandafter\gdef\csname val@ata.curve.RED.4000.3000.unfinished\endcsname{0}
\expandafter\gdef\csname val@ata.curve.RED.4000.3000.win_rate\endcsname{16.406}
\expandafter\gdef\csname val@ata.curve.RED.4000.3000.wins\endcsname{21}
\expandafter\gdef\csname val@ata.curve.RED.4000.3100.ci_high\endcsname{25.522}
\expandafter\gdef\csname val@ata.curve.RED.4000.3100.ci_low\endcsname{12.282}
\expandafter\gdef\csname val@ata.curve.RED.4000.3100.completed\endcsname{128}
\expandafter\gdef\csname val@ata.curve.RED.4000.3100.unfinished\endcsname{0}
\expandafter\gdef\csname val@ata.curve.RED.4000.3100.win_rate\endcsname{17.969}
\expandafter\gdef\csname val@ata.curve.RED.4000.3100.wins\endcsname{23}
\expandafter\gdef\csname val@ata.curve.RED.4000.3200.ci_high\endcsname{69.681}
\expandafter\gdef\csname val@ata.curve.RED.4000.3200.ci_low\endcsname{53.073}
\expandafter\gdef\csname val@ata.curve.RED.4000.3200.completed\endcsname{128}
\expandafter\gdef\csname val@ata.curve.RED.4000.3200.unfinished\endcsname{0}
\expandafter\gdef\csname val@ata.curve.RED.4000.3200.win_rate\endcsname{61.719}
\expandafter\gdef\csname val@ata.curve.RED.4000.3200.wins\endcsname{79}
\expandafter\gdef\csname val@ata.curve.RED.4000.3300.ci_high\endcsname{2.9137}
\expandafter\gdef\csname val@ata.curve.RED.4000.3300.ci_low\endcsname{0}
\expandafter\gdef\csname val@ata.curve.RED.4000.3300.completed\endcsname{128}
\expandafter\gdef\csname val@ata.curve.RED.4000.3300.unfinished\endcsname{0}
\expandafter\gdef\csname val@ata.curve.RED.4000.3300.win_rate\endcsname{0}
\expandafter\gdef\csname val@ata.curve.RED.4000.3300.wins\endcsname{0}
\expandafter\gdef\csname val@ata.curve.RED.4000.3400.ci_high\endcsname{2.9137}
\expandafter\gdef\csname val@ata.curve.RED.4000.3400.ci_low\endcsname{0}
\expandafter\gdef\csname val@ata.curve.RED.4000.3400.completed\endcsname{128}
\expandafter\gdef\csname val@ata.curve.RED.4000.3400.unfinished\endcsname{0}
\expandafter\gdef\csname val@ata.curve.RED.4000.3400.win_rate\endcsname{0}
\expandafter\gdef\csname val@ata.curve.RED.4000.3400.wins\endcsname{0}
\expandafter\gdef\csname val@ata.curve.RED.4000.3500.ci_high\endcsname{2.9137}
\expandafter\gdef\csname val@ata.curve.RED.4000.3500.ci_low\endcsname{0}
\expandafter\gdef\csname val@ata.curve.RED.4000.3500.completed\endcsname{128}
\expandafter\gdef\csname val@ata.curve.RED.4000.3500.unfinished\endcsname{0}
\expandafter\gdef\csname val@ata.curve.RED.4000.3500.win_rate\endcsname{0}
\expandafter\gdef\csname val@ata.curve.RED.4000.3500.wins\endcsname{0}
\expandafter\gdef\csname val@ata.curve.RED.4000.3600.ci_high\endcsname{2.9137}
\expandafter\gdef\csname val@ata.curve.RED.4000.3600.ci_low\endcsname{0}
\expandafter\gdef\csname val@ata.curve.RED.4000.3600.completed\endcsname{128}
\expandafter\gdef\csname val@ata.curve.RED.4000.3600.unfinished\endcsname{0}
\expandafter\gdef\csname val@ata.curve.RED.4000.3600.win_rate\endcsname{0}
\expandafter\gdef\csname val@ata.curve.RED.4000.3600.wins\endcsname{0}
\expandafter\gdef\csname val@ata.curve.RED.4000.3700.ci_high\endcsname{2.9137}
\expandafter\gdef\csname val@ata.curve.RED.4000.3700.ci_low\endcsname{0}
\expandafter\gdef\csname val@ata.curve.RED.4000.3700.completed\endcsname{128}
\expandafter\gdef\csname val@ata.curve.RED.4000.3700.unfinished\endcsname{0}
\expandafter\gdef\csname val@ata.curve.RED.4000.3700.win_rate\endcsname{0}
\expandafter\gdef\csname val@ata.curve.RED.4000.3700.wins\endcsname{0}
\expandafter\gdef\csname val@ata.curve.RED.4000.3800.ci_high\endcsname{2.9137}
\expandafter\gdef\csname val@ata.curve.RED.4000.3800.ci_low\endcsname{0}
\expandafter\gdef\csname val@ata.curve.RED.4000.3800.completed\endcsname{128}
\expandafter\gdef\csname val@ata.curve.RED.4000.3800.unfinished\endcsname{0}
\expandafter\gdef\csname val@ata.curve.RED.4000.3800.win_rate\endcsname{0}
\expandafter\gdef\csname val@ata.curve.RED.4000.3800.wins\endcsname{0}
\expandafter\gdef\csname val@ata.curve.RED.4000.3900.ci_high\endcsname{2.9137}
\expandafter\gdef\csname val@ata.curve.RED.4000.3900.ci_low\endcsname{0}
\expandafter\gdef\csname val@ata.curve.RED.4000.3900.completed\endcsname{128}
\expandafter\gdef\csname val@ata.curve.RED.4000.3900.unfinished\endcsname{0}
\expandafter\gdef\csname val@ata.curve.RED.4000.3900.win_rate\endcsname{0}
\expandafter\gdef\csname val@ata.curve.RED.4000.3900.wins\endcsname{0}
\expandafter\gdef\csname val@ata.curve.RED.4000.400.ci_high\endcsname{5.5181}
\expandafter\gdef\csname val@ata.curve.RED.4000.400.ci_low\endcsname{0.42954}
\expandafter\gdef\csname val@ata.curve.RED.4000.400.completed\endcsname{128}
\expandafter\gdef\csname val@ata.curve.RED.4000.400.unfinished\endcsname{0}
\expandafter\gdef\csname val@ata.curve.RED.4000.400.win_rate\endcsname{1.5625}
\expandafter\gdef\csname val@ata.curve.RED.4000.400.wins\endcsname{2}
\expandafter\gdef\csname val@ata.curve.RED.4000.4000.ci_high\endcsname{2.9137}
\expandafter\gdef\csname val@ata.curve.RED.4000.4000.ci_low\endcsname{0}
\expandafter\gdef\csname val@ata.curve.RED.4000.4000.completed\endcsname{128}
\expandafter\gdef\csname val@ata.curve.RED.4000.4000.unfinished\endcsname{0}
\expandafter\gdef\csname val@ata.curve.RED.4000.4000.win_rate\endcsname{0}
\expandafter\gdef\csname val@ata.curve.RED.4000.4000.wins\endcsname{0}
\expandafter\gdef\csname val@ata.curve.RED.4000.500.ci_high\endcsname{2.9137}
\expandafter\gdef\csname val@ata.curve.RED.4000.500.ci_low\endcsname{0}
\expandafter\gdef\csname val@ata.curve.RED.4000.500.completed\endcsname{128}
\expandafter\gdef\csname val@ata.curve.RED.4000.500.unfinished\endcsname{0}
\expandafter\gdef\csname val@ata.curve.RED.4000.500.win_rate\endcsname{0}
\expandafter\gdef\csname val@ata.curve.RED.4000.500.wins\endcsname{0}
\expandafter\gdef\csname val@ata.curve.RED.4000.600.ci_high\endcsname{8.8187}
\expandafter\gdef\csname val@ata.curve.RED.4000.600.ci_low\endcsname{1.6799}
\expandafter\gdef\csname val@ata.curve.RED.4000.600.completed\endcsname{128}
\expandafter\gdef\csname val@ata.curve.RED.4000.600.unfinished\endcsname{0}
\expandafter\gdef\csname val@ata.curve.RED.4000.600.win_rate\endcsname{3.9062}
\expandafter\gdef\csname val@ata.curve.RED.4000.600.wins\endcsname{5}
\expandafter\gdef\csname val@ata.curve.RED.4000.700.ci_high\endcsname{2.9137}
\expandafter\gdef\csname val@ata.curve.RED.4000.700.ci_low\endcsname{0}
\expandafter\gdef\csname val@ata.curve.RED.4000.700.completed\endcsname{128}
\expandafter\gdef\csname val@ata.curve.RED.4000.700.unfinished\endcsname{0}
\expandafter\gdef\csname val@ata.curve.RED.4000.700.win_rate\endcsname{0}
\expandafter\gdef\csname val@ata.curve.RED.4000.700.wins\endcsname{0}
\expandafter\gdef\csname val@ata.curve.RED.4000.800.ci_high\endcsname{4.2926}
\expandafter\gdef\csname val@ata.curve.RED.4000.800.ci_low\endcsname{0.13804}
\expandafter\gdef\csname val@ata.curve.RED.4000.800.completed\endcsname{128}
\expandafter\gdef\csname val@ata.curve.RED.4000.800.unfinished\endcsname{0}
\expandafter\gdef\csname val@ata.curve.RED.4000.800.win_rate\endcsname{0.78125}
\expandafter\gdef\csname val@ata.curve.RED.4000.800.wins\endcsname{1}
\expandafter\gdef\csname val@ata.curve.RED.4000.900.ci_high\endcsname{22.905}
\expandafter\gdef\csname val@ata.curve.RED.4000.900.ci_low\endcsname{10.348}
\expandafter\gdef\csname val@ata.curve.RED.4000.900.completed\endcsname{128}
\expandafter\gdef\csname val@ata.curve.RED.4000.900.unfinished\endcsname{0}
\expandafter\gdef\csname val@ata.curve.RED.4000.900.win_rate\endcsname{15.625}
\expandafter\gdef\csname val@ata.curve.RED.4000.900.wins\endcsname{20}
\expandafter\gdef\csname val@ata.curve.RED.4000.mean_win_rate\endcsname{6.4215}
\expandafter\gdef\csname val@ata.curve.RED.500.0.ci_high\endcsname{100}
\expandafter\gdef\csname val@ata.curve.RED.500.0.ci_low\endcsname{97.086}
\expandafter\gdef\csname val@ata.curve.RED.500.0.completed\endcsname{128}
\expandafter\gdef\csname val@ata.curve.RED.500.0.unfinished\endcsname{0}
\expandafter\gdef\csname val@ata.curve.RED.500.0.win_rate\endcsname{100}
\expandafter\gdef\csname val@ata.curve.RED.500.0.wins\endcsname{128}
\expandafter\gdef\csname val@ata.curve.RED.500.100.ci_high\endcsname{38.101}
\expandafter\gdef\csname val@ata.curve.RED.500.100.ci_low\endcsname{22.458}
\expandafter\gdef\csname val@ata.curve.RED.500.100.completed\endcsname{128}
\expandafter\gdef\csname val@ata.curve.RED.500.100.unfinished\endcsname{0}
\expandafter\gdef\csname val@ata.curve.RED.500.100.win_rate\endcsname{29.688}
\expandafter\gdef\csname val@ata.curve.RED.500.100.wins\endcsname{38}
\expandafter\gdef\csname val@ata.curve.RED.500.1000.ci_high\endcsname{19.343}
\expandafter\gdef\csname val@ata.curve.RED.500.1000.ci_low\endcsname{7.8426}
\expandafter\gdef\csname val@ata.curve.RED.500.1000.completed\endcsname{128}
\expandafter\gdef\csname val@ata.curve.RED.500.1000.unfinished\endcsname{0}
\expandafter\gdef\csname val@ata.curve.RED.500.1000.win_rate\endcsname{12.5}
\expandafter\gdef\csname val@ata.curve.RED.500.1000.wins\endcsname{16}
\expandafter\gdef\csname val@ata.curve.RED.500.1100.ci_high\endcsname{23.782}
\expandafter\gdef\csname val@ata.curve.RED.500.1100.ci_low\endcsname{10.988}
\expandafter\gdef\csname val@ata.curve.RED.500.1100.completed\endcsname{128}
\expandafter\gdef\csname val@ata.curve.RED.500.1100.unfinished\endcsname{0}
\expandafter\gdef\csname val@ata.curve.RED.500.1100.win_rate\endcsname{16.406}
\expandafter\gdef\csname val@ata.curve.RED.500.1100.wins\endcsname{21}
\expandafter\gdef\csname val@ata.curve.RED.500.1200.ci_high\endcsname{23.782}
\expandafter\gdef\csname val@ata.curve.RED.500.1200.ci_low\endcsname{10.988}
\expandafter\gdef\csname val@ata.curve.RED.500.1200.completed\endcsname{128}
\expandafter\gdef\csname val@ata.curve.RED.500.1200.unfinished\endcsname{0}
\expandafter\gdef\csname val@ata.curve.RED.500.1200.win_rate\endcsname{16.406}
\expandafter\gdef\csname val@ata.curve.RED.500.1200.wins\endcsname{21}
\expandafter\gdef\csname val@ata.curve.RED.500.1300.ci_high\endcsname{22.905}
\expandafter\gdef\csname val@ata.curve.RED.500.1300.ci_low\endcsname{10.348}
\expandafter\gdef\csname val@ata.curve.RED.500.1300.completed\endcsname{128}
\expandafter\gdef\csname val@ata.curve.RED.500.1300.unfinished\endcsname{0}
\expandafter\gdef\csname val@ata.curve.RED.500.1300.win_rate\endcsname{15.625}
\expandafter\gdef\csname val@ata.curve.RED.500.1300.wins\endcsname{20}
\expandafter\gdef\csname val@ata.curve.RED.500.1400.ci_high\endcsname{28.951}
\expandafter\gdef\csname val@ata.curve.RED.500.1400.ci_low\endcsname{14.921}
\expandafter\gdef\csname val@ata.curve.RED.500.1400.completed\endcsname{128}
\expandafter\gdef\csname val@ata.curve.RED.500.1400.unfinished\endcsname{0}
\expandafter\gdef\csname val@ata.curve.RED.500.1400.win_rate\endcsname{21.094}
\expandafter\gdef\csname val@ata.curve.RED.500.1400.wins\endcsname{27}
\expandafter\gdef\csname val@ata.curve.RED.500.1500.ci_high\endcsname{6.6644}
\expandafter\gdef\csname val@ata.curve.RED.500.1500.ci_low\endcsname{0.80024}
\expandafter\gdef\csname val@ata.curve.RED.500.1500.completed\endcsname{128}
\expandafter\gdef\csname val@ata.curve.RED.500.1500.unfinished\endcsname{0}
\expandafter\gdef\csname val@ata.curve.RED.500.1500.win_rate\endcsname{2.3438}
\expandafter\gdef\csname val@ata.curve.RED.500.1500.wins\endcsname{3}
\expandafter\gdef\csname val@ata.curve.RED.500.1600.ci_high\endcsname{22.023}
\expandafter\gdef\csname val@ata.curve.RED.500.1600.ci_low\endcsname{9.7135}
\expandafter\gdef\csname val@ata.curve.RED.500.1600.completed\endcsname{128}
\expandafter\gdef\csname val@ata.curve.RED.500.1600.unfinished\endcsname{0}
\expandafter\gdef\csname val@ata.curve.RED.500.1600.win_rate\endcsname{14.844}
\expandafter\gdef\csname val@ata.curve.RED.500.1600.wins\endcsname{19}
\expandafter\gdef\csname val@ata.curve.RED.500.1700.ci_high\endcsname{27.244}
\expandafter\gdef\csname val@ata.curve.RED.500.1700.ci_low\endcsname{13.594}
\expandafter\gdef\csname val@ata.curve.RED.500.1700.completed\endcsname{128}
\expandafter\gdef\csname val@ata.curve.RED.500.1700.unfinished\endcsname{0}
\expandafter\gdef\csname val@ata.curve.RED.500.1700.win_rate\endcsname{19.531}
\expandafter\gdef\csname val@ata.curve.RED.500.1700.wins\endcsname{25}
\expandafter\gdef\csname val@ata.curve.RED.500.1800.ci_high\endcsname{31.484}
\expandafter\gdef\csname val@ata.curve.RED.500.1800.ci_low\endcsname{16.939}
\expandafter\gdef\csname val@ata.curve.RED.500.1800.completed\endcsname{128}
\expandafter\gdef\csname val@ata.curve.RED.500.1800.unfinished\endcsname{0}
\expandafter\gdef\csname val@ata.curve.RED.500.1800.win_rate\endcsname{23.438}
\expandafter\gdef\csname val@ata.curve.RED.500.1800.wins\endcsname{30}
\expandafter\gdef\csname val@ata.curve.RED.500.1900.ci_high\endcsname{25.522}
\expandafter\gdef\csname val@ata.curve.RED.500.1900.ci_low\endcsname{12.282}
\expandafter\gdef\csname val@ata.curve.RED.500.1900.completed\endcsname{128}
\expandafter\gdef\csname val@ata.curve.RED.500.1900.unfinished\endcsname{0}
\expandafter\gdef\csname val@ata.curve.RED.500.1900.win_rate\endcsname{17.969}
\expandafter\gdef\csname val@ata.curve.RED.500.1900.wins\endcsname{23}
\expandafter\gdef\csname val@ata.curve.RED.500.200.ci_high\endcsname{38.915}
\expandafter\gdef\csname val@ata.curve.RED.500.200.ci_low\endcsname{23.161}
\expandafter\gdef\csname val@ata.curve.RED.500.200.completed\endcsname{128}
\expandafter\gdef\csname val@ata.curve.RED.500.200.unfinished\endcsname{0}
\expandafter\gdef\csname val@ata.curve.RED.500.200.win_rate\endcsname{30.469}
\expandafter\gdef\csname val@ata.curve.RED.500.200.wins\endcsname{39}
\expandafter\gdef\csname val@ata.curve.RED.500.2000.ci_high\endcsname{22.023}
\expandafter\gdef\csname val@ata.curve.RED.500.2000.ci_low\endcsname{9.7135}
\expandafter\gdef\csname val@ata.curve.RED.500.2000.completed\endcsname{128}
\expandafter\gdef\csname val@ata.curve.RED.500.2000.unfinished\endcsname{0}
\expandafter\gdef\csname val@ata.curve.RED.500.2000.win_rate\endcsname{14.844}
\expandafter\gdef\csname val@ata.curve.RED.500.2000.wins\endcsname{19}
\expandafter\gdef\csname val@ata.curve.RED.500.2100.ci_high\endcsname{20.242}
\expandafter\gdef\csname val@ata.curve.RED.500.2100.ci_low\endcsname{8.4602}
\expandafter\gdef\csname val@ata.curve.RED.500.2100.completed\endcsname{128}
\expandafter\gdef\csname val@ata.curve.RED.500.2100.unfinished\endcsname{0}
\expandafter\gdef\csname val@ata.curve.RED.500.2100.win_rate\endcsname{13.281}
\expandafter\gdef\csname val@ata.curve.RED.500.2100.wins\endcsname{17}
\expandafter\gdef\csname val@ata.curve.RED.500.2200.ci_high\endcsname{27.244}
\expandafter\gdef\csname val@ata.curve.RED.500.2200.ci_low\endcsname{13.594}
\expandafter\gdef\csname val@ata.curve.RED.500.2200.completed\endcsname{128}
\expandafter\gdef\csname val@ata.curve.RED.500.2200.unfinished\endcsname{0}
\expandafter\gdef\csname val@ata.curve.RED.500.2200.win_rate\endcsname{19.531}
\expandafter\gdef\csname val@ata.curve.RED.500.2200.wins\endcsname{25}
\expandafter\gdef\csname val@ata.curve.RED.500.2300.ci_high\endcsname{17.523}
\expandafter\gdef\csname val@ata.curve.RED.500.2300.ci_low\endcsname{6.6279}
\expandafter\gdef\csname val@ata.curve.RED.500.2300.completed\endcsname{128}
\expandafter\gdef\csname val@ata.curve.RED.500.2300.unfinished\endcsname{0}
\expandafter\gdef\csname val@ata.curve.RED.500.2300.win_rate\endcsname{10.938}
\expandafter\gdef\csname val@ata.curve.RED.500.2300.wins\endcsname{14}
\expandafter\gdef\csname val@ata.curve.RED.500.2400.ci_high\endcsname{9.8498}
\expandafter\gdef\csname val@ata.curve.RED.500.2400.ci_low\endcsname{2.1658}
\expandafter\gdef\csname val@ata.curve.RED.500.2400.completed\endcsname{128}
\expandafter\gdef\csname val@ata.curve.RED.500.2400.unfinished\endcsname{0}
\expandafter\gdef\csname val@ata.curve.RED.500.2400.win_rate\endcsname{4.6875}
\expandafter\gdef\csname val@ata.curve.RED.500.2400.wins\endcsname{6}
\expandafter\gdef\csname val@ata.curve.RED.500.2500.ci_high\endcsname{21.135}
\expandafter\gdef\csname val@ata.curve.RED.500.2500.ci_low\endcsname{9.084}
\expandafter\gdef\csname val@ata.curve.RED.500.2500.completed\endcsname{128}
\expandafter\gdef\csname val@ata.curve.RED.500.2500.unfinished\endcsname{0}
\expandafter\gdef\csname val@ata.curve.RED.500.2500.win_rate\endcsname{14.062}
\expandafter\gdef\csname val@ata.curve.RED.500.2500.wins\endcsname{18}
\expandafter\gdef\csname val@ata.curve.RED.500.2600.ci_high\endcsname{14.734}
\expandafter\gdef\csname val@ata.curve.RED.500.2600.ci_low\endcsname{4.8663}
\expandafter\gdef\csname val@ata.curve.RED.500.2600.completed\endcsname{128}
\expandafter\gdef\csname val@ata.curve.RED.500.2600.unfinished\endcsname{0}
\expandafter\gdef\csname val@ata.curve.RED.500.2600.win_rate\endcsname{8.5938}
\expandafter\gdef\csname val@ata.curve.RED.500.2600.wins\endcsname{11}
\expandafter\gdef\csname val@ata.curve.RED.500.2700.ci_high\endcsname{27.244}
\expandafter\gdef\csname val@ata.curve.RED.500.2700.ci_low\endcsname{13.594}
\expandafter\gdef\csname val@ata.curve.RED.500.2700.completed\endcsname{128}
\expandafter\gdef\csname val@ata.curve.RED.500.2700.unfinished\endcsname{0}
\expandafter\gdef\csname val@ata.curve.RED.500.2700.win_rate\endcsname{19.531}
\expandafter\gdef\csname val@ata.curve.RED.500.2700.wins\endcsname{25}
\expandafter\gdef\csname val@ata.curve.RED.500.2800.ci_high\endcsname{21.135}
\expandafter\gdef\csname val@ata.curve.RED.500.2800.ci_low\endcsname{9.084}
\expandafter\gdef\csname val@ata.curve.RED.500.2800.completed\endcsname{128}
\expandafter\gdef\csname val@ata.curve.RED.500.2800.unfinished\endcsname{0}
\expandafter\gdef\csname val@ata.curve.RED.500.2800.win_rate\endcsname{14.062}
\expandafter\gdef\csname val@ata.curve.RED.500.2800.wins\endcsname{18}
\expandafter\gdef\csname val@ata.curve.RED.500.2900.ci_high\endcsname{12.823}
\expandafter\gdef\csname val@ata.curve.RED.500.2900.ci_low\endcsname{3.743}
\expandafter\gdef\csname val@ata.curve.RED.500.2900.completed\endcsname{128}
\expandafter\gdef\csname val@ata.curve.RED.500.2900.unfinished\endcsname{0}
\expandafter\gdef\csname val@ata.curve.RED.500.2900.win_rate\endcsname{7.0312}
\expandafter\gdef\csname val@ata.curve.RED.500.2900.wins\endcsname{9}
\expandafter\gdef\csname val@ata.curve.RED.500.300.ci_high\endcsname{22.905}
\expandafter\gdef\csname val@ata.curve.RED.500.300.ci_low\endcsname{10.348}
\expandafter\gdef\csname val@ata.curve.RED.500.300.completed\endcsname{128}
\expandafter\gdef\csname val@ata.curve.RED.500.300.unfinished\endcsname{0}
\expandafter\gdef\csname val@ata.curve.RED.500.300.win_rate\endcsname{15.625}
\expandafter\gdef\csname val@ata.curve.RED.500.300.wins\endcsname{20}
\expandafter\gdef\csname val@ata.curve.RED.500.3000.ci_high\endcsname{2.9137}
\expandafter\gdef\csname val@ata.curve.RED.500.3000.ci_low\endcsname{0}
\expandafter\gdef\csname val@ata.curve.RED.500.3000.completed\endcsname{128}
\expandafter\gdef\csname val@ata.curve.RED.500.3000.unfinished\endcsname{0}
\expandafter\gdef\csname val@ata.curve.RED.500.3000.win_rate\endcsname{0}
\expandafter\gdef\csname val@ata.curve.RED.500.3000.wins\endcsname{0}
\expandafter\gdef\csname val@ata.curve.RED.500.3100.ci_high\endcsname{7.7598}
\expandafter\gdef\csname val@ata.curve.RED.500.3100.ci_low\endcsname{1.2218}
\expandafter\gdef\csname val@ata.curve.RED.500.3100.completed\endcsname{128}
\expandafter\gdef\csname val@ata.curve.RED.500.3100.unfinished\endcsname{0}
\expandafter\gdef\csname val@ata.curve.RED.500.3100.win_rate\endcsname{3.125}
\expandafter\gdef\csname val@ata.curve.RED.500.3100.wins\endcsname{4}
\expandafter\gdef\csname val@ata.curve.RED.500.3200.ci_high\endcsname{5.5181}
\expandafter\gdef\csname val@ata.curve.RED.500.3200.ci_low\endcsname{0.42954}
\expandafter\gdef\csname val@ata.curve.RED.500.3200.completed\endcsname{128}
\expandafter\gdef\csname val@ata.curve.RED.500.3200.unfinished\endcsname{0}
\expandafter\gdef\csname val@ata.curve.RED.500.3200.win_rate\endcsname{1.5625}
\expandafter\gdef\csname val@ata.curve.RED.500.3200.wins\endcsname{2}
\expandafter\gdef\csname val@ata.curve.RED.500.3300.ci_high\endcsname{13.785}
\expandafter\gdef\csname val@ata.curve.RED.500.3300.ci_low\endcsname{4.2987}
\expandafter\gdef\csname val@ata.curve.RED.500.3300.completed\endcsname{128}
\expandafter\gdef\csname val@ata.curve.RED.500.3300.unfinished\endcsname{0}
\expandafter\gdef\csname val@ata.curve.RED.500.3300.win_rate\endcsname{7.8125}
\expandafter\gdef\csname val@ata.curve.RED.500.3300.wins\endcsname{10}
\expandafter\gdef\csname val@ata.curve.RED.500.3400.ci_high\endcsname{29.798}
\expandafter\gdef\csname val@ata.curve.RED.500.3400.ci_low\endcsname{15.591}
\expandafter\gdef\csname val@ata.curve.RED.500.3400.completed\endcsname{128}
\expandafter\gdef\csname val@ata.curve.RED.500.3400.unfinished\endcsname{0}
\expandafter\gdef\csname val@ata.curve.RED.500.3400.win_rate\endcsname{21.875}
\expandafter\gdef\csname val@ata.curve.RED.500.3400.wins\endcsname{28}
\expandafter\gdef\csname val@ata.curve.RED.500.3500.ci_high\endcsname{42.148}
\expandafter\gdef\csname val@ata.curve.RED.500.3500.ci_low\endcsname{25.995}
\expandafter\gdef\csname val@ata.curve.RED.500.3500.completed\endcsname{128}
\expandafter\gdef\csname val@ata.curve.RED.500.3500.unfinished\endcsname{0}
\expandafter\gdef\csname val@ata.curve.RED.500.3500.win_rate\endcsname{33.594}
\expandafter\gdef\csname val@ata.curve.RED.500.3500.wins\endcsname{43}
\expandafter\gdef\csname val@ata.curve.RED.500.3600.ci_high\endcsname{37.283}
\expandafter\gdef\csname val@ata.curve.RED.500.3600.ci_low\endcsname{21.758}
\expandafter\gdef\csname val@ata.curve.RED.500.3600.completed\endcsname{128}
\expandafter\gdef\csname val@ata.curve.RED.500.3600.unfinished\endcsname{0}
\expandafter\gdef\csname val@ata.curve.RED.500.3600.win_rate\endcsname{28.906}
\expandafter\gdef\csname val@ata.curve.RED.500.3600.wins\endcsname{37}
\expandafter\gdef\csname val@ata.curve.RED.500.3700.ci_high\endcsname{38.101}
\expandafter\gdef\csname val@ata.curve.RED.500.3700.ci_low\endcsname{22.458}
\expandafter\gdef\csname val@ata.curve.RED.500.3700.completed\endcsname{128}
\expandafter\gdef\csname val@ata.curve.RED.500.3700.unfinished\endcsname{0}
\expandafter\gdef\csname val@ata.curve.RED.500.3700.win_rate\endcsname{29.688}
\expandafter\gdef\csname val@ata.curve.RED.500.3700.wins\endcsname{38}
\expandafter\gdef\csname val@ata.curve.RED.500.3800.ci_high\endcsname{39.727}
\expandafter\gdef\csname val@ata.curve.RED.500.3800.ci_low\endcsname{23.866}
\expandafter\gdef\csname val@ata.curve.RED.500.3800.completed\endcsname{128}
\expandafter\gdef\csname val@ata.curve.RED.500.3800.unfinished\endcsname{0}
\expandafter\gdef\csname val@ata.curve.RED.500.3800.win_rate\endcsname{31.25}
\expandafter\gdef\csname val@ata.curve.RED.500.3800.wins\endcsname{40}
\expandafter\gdef\csname val@ata.curve.RED.500.3900.ci_high\endcsname{46.927}
\expandafter\gdef\csname val@ata.curve.RED.500.3900.ci_low\endcsname{30.319}
\expandafter\gdef\csname val@ata.curve.RED.500.3900.completed\endcsname{128}
\expandafter\gdef\csname val@ata.curve.RED.500.3900.unfinished\endcsname{0}
\expandafter\gdef\csname val@ata.curve.RED.500.3900.win_rate\endcsname{38.281}
\expandafter\gdef\csname val@ata.curve.RED.500.3900.wins\endcsname{49}
\expandafter\gdef\csname val@ata.curve.RED.500.400.ci_high\endcsname{27.244}
\expandafter\gdef\csname val@ata.curve.RED.500.400.ci_low\endcsname{13.594}
\expandafter\gdef\csname val@ata.curve.RED.500.400.completed\endcsname{128}
\expandafter\gdef\csname val@ata.curve.RED.500.400.unfinished\endcsname{0}
\expandafter\gdef\csname val@ata.curve.RED.500.400.win_rate\endcsname{19.531}
\expandafter\gdef\csname val@ata.curve.RED.500.400.wins\endcsname{25}
\expandafter\gdef\csname val@ata.curve.RED.500.4000.ci_high\endcsname{42.95}
\expandafter\gdef\csname val@ata.curve.RED.500.4000.ci_low\endcsname{26.71}
\expandafter\gdef\csname val@ata.curve.RED.500.4000.completed\endcsname{128}
\expandafter\gdef\csname val@ata.curve.RED.500.4000.unfinished\endcsname{0}
\expandafter\gdef\csname val@ata.curve.RED.500.4000.win_rate\endcsname{34.375}
\expandafter\gdef\csname val@ata.curve.RED.500.4000.wins\endcsname{44}
\expandafter\gdef\csname val@ata.curve.RED.500.500.ci_high\endcsname{27.244}
\expandafter\gdef\csname val@ata.curve.RED.500.500.ci_low\endcsname{13.594}
\expandafter\gdef\csname val@ata.curve.RED.500.500.completed\endcsname{128}
\expandafter\gdef\csname val@ata.curve.RED.500.500.unfinished\endcsname{0}
\expandafter\gdef\csname val@ata.curve.RED.500.500.win_rate\endcsname{19.531}
\expandafter\gdef\csname val@ata.curve.RED.500.500.wins\endcsname{25}
\expandafter\gdef\csname val@ata.curve.RED.500.600.ci_high\endcsname{12.823}
\expandafter\gdef\csname val@ata.curve.RED.500.600.ci_low\endcsname{3.743}
\expandafter\gdef\csname val@ata.curve.RED.500.600.completed\endcsname{128}
\expandafter\gdef\csname val@ata.curve.RED.500.600.unfinished\endcsname{0}
\expandafter\gdef\csname val@ata.curve.RED.500.600.win_rate\endcsname{7.0312}
\expandafter\gdef\csname val@ata.curve.RED.500.600.wins\endcsname{9}
\expandafter\gdef\csname val@ata.curve.RED.500.700.ci_high\endcsname{22.905}
\expandafter\gdef\csname val@ata.curve.RED.500.700.ci_low\endcsname{10.348}
\expandafter\gdef\csname val@ata.curve.RED.500.700.completed\endcsname{128}
\expandafter\gdef\csname val@ata.curve.RED.500.700.unfinished\endcsname{0}
\expandafter\gdef\csname val@ata.curve.RED.500.700.win_rate\endcsname{15.625}
\expandafter\gdef\csname val@ata.curve.RED.500.700.wins\endcsname{20}
\expandafter\gdef\csname val@ata.curve.RED.500.800.ci_high\endcsname{13.785}
\expandafter\gdef\csname val@ata.curve.RED.500.800.ci_low\endcsname{4.2987}
\expandafter\gdef\csname val@ata.curve.RED.500.800.completed\endcsname{128}
\expandafter\gdef\csname val@ata.curve.RED.500.800.unfinished\endcsname{0}
\expandafter\gdef\csname val@ata.curve.RED.500.800.win_rate\endcsname{7.8125}
\expandafter\gdef\csname val@ata.curve.RED.500.800.wins\endcsname{10}
\expandafter\gdef\csname val@ata.curve.RED.500.900.ci_high\endcsname{7.7598}
\expandafter\gdef\csname val@ata.curve.RED.500.900.ci_low\endcsname{1.2218}
\expandafter\gdef\csname val@ata.curve.RED.500.900.completed\endcsname{128}
\expandafter\gdef\csname val@ata.curve.RED.500.900.unfinished\endcsname{0}
\expandafter\gdef\csname val@ata.curve.RED.500.900.win_rate\endcsname{3.125}
\expandafter\gdef\csname val@ata.curve.RED.500.900.wins\endcsname{4}
\expandafter\gdef\csname val@ata.curve.RED.500.mean_win_rate\endcsname{18.674}
\expandafter\gdef\csname val@ata.curve.batch_size\endcsname{64}
\expandafter\gdef\csname val@ata.curve.chunk_steps\endcsname{16}
\expandafter\gdef\csname val@ata.curve.frozen_epochs.0\endcsname{100}
\expandafter\gdef\csname val@ata.curve.frozen_epochs.1\endcsname{500}
\expandafter\gdef\csname val@ata.curve.frozen_epochs.2\endcsname{1000}
\expandafter\gdef\csname val@ata.curve.frozen_epochs.3\endcsname{2000}
\expandafter\gdef\csname val@ata.curve.frozen_epochs.4\endcsname{4000}
\expandafter\gdef\csname val@ata.curve.games\endcsname{128}
\expandafter\gdef\csname val@ata.curve.max_steps\endcsname{1440}
\expandafter\gdef\csname val@ata.curve.opponent_interval\endcsname{100}
\expandafter\gdef\csname val@ata.curve.opt_action.adam_eps\endcsname{\ensuremath{1 \times 10^{-5}}}
\expandafter\gdef\csname val@ata.curve.opt_action.learning_rate.BLUE\endcsname{\ensuremath{3 \times 10^{-5}}}
\expandafter\gdef\csname val@ata.curve.opt_action.learning_rate.RED\endcsname{\ensuremath{3 \times 10^{-5}}}
\expandafter\gdef\csname val@ata.curve.opt_action.max_grad_norm\endcsname{0.5}
\expandafter\gdef\csname val@ata.curve.opt_action.weight_decay\endcsname{\ensuremath{1 \times 10^{-4}}}
\expandafter\gdef\csname val@ata.curve.opt_deploy.adam_eps\endcsname{\ensuremath{1 \times 10^{-5}}}
\expandafter\gdef\csname val@ata.curve.opt_deploy.learning_rate\endcsname{\ensuremath{3 \times 10^{-4}}}
\expandafter\gdef\csname val@ata.curve.opt_deploy.max_grad_norm\endcsname{0.5}
\expandafter\gdef\csname val@ata.curve.params_action.action_encoding_dim\endcsname{128}
\expandafter\gdef\csname val@ata.curve.params_action.board_dim\endcsname{256}
\expandafter\gdef\csname val@ata.curve.params_action.cnn_channels.0\endcsname{32}
\expandafter\gdef\csname val@ata.curve.params_action.cnn_channels.1\endcsname{64}
\expandafter\gdef\csname val@ata.curve.params_action.cnn_channels.2\endcsname{64}
\expandafter\gdef\csname val@ata.curve.params_action.cnn_kernel_size.0\endcsname{3}
\expandafter\gdef\csname val@ata.curve.params_action.cnn_kernel_size.1\endcsname{3}
\expandafter\gdef\csname val@ata.curve.params_action.cnn_layer_strides.0\endcsname{1}
\expandafter\gdef\csname val@ata.curve.params_action.cnn_layer_strides.1\endcsname{2}
\expandafter\gdef\csname val@ata.curve.params_action.cnn_layer_strides.2\endcsname{2}
\expandafter\gdef\csname val@ata.curve.params_action.cnn_padding\endcsname{SAME}
\expandafter\gdef\csname val@ata.curve.params_action.cnn_strides.0\endcsname{1}
\expandafter\gdef\csname val@ata.curve.params_action.cnn_strides.1\endcsname{1}
\expandafter\gdef\csname val@ata.curve.params_action.dtype\endcsname{float32}
\expandafter\gdef\csname val@ata.curve.params_action.embedding_dim\endcsname{32}
\expandafter\gdef\csname val@ata.curve.params_action.fusion_dims.0\endcsname{256}
\expandafter\gdef\csname val@ata.curve.params_action.head_hidden_dim\endcsname{128}
\expandafter\gdef\csname val@ata.curve.params_action.history_dim\endcsname{256}
\expandafter\gdef\csname val@ata.curve.params_action.numeric_dims.0\endcsname{128}
\expandafter\gdef\csname val@ata.curve.params_action.value_hidden_dim\endcsname{128}
\expandafter\gdef\csname val@ata.curve.params_deploy.embedding_dim\endcsname{16}
\expandafter\gdef\csname val@ata.curve.params_deploy.head_hidden_dim\endcsname{128}
\expandafter\gdef\csname val@ata.curve.params_deploy.hidden_dims.0\endcsname{128}
\expandafter\gdef\csname val@ata.curve.params_deploy.hidden_dims.1\endcsname{128}
\expandafter\gdef\csname val@ata.curve.params_deploy.value_hidden_dim\endcsname{128}
\expandafter\gdef\csname val@ata.curve.ppo.clip_epsilon\endcsname{0.2}
\expandafter\gdef\csname val@ata.curve.ppo.data_kl_coefficient\endcsname{0}
\expandafter\gdef\csname val@ata.curve.ppo.deployment_epochs\endcsname{4}
\expandafter\gdef\csname val@ata.curve.ppo.deployment_minibatch_games\endcsname{32}
\expandafter\gdef\csname val@ata.curve.ppo.entropy_coefficient.BLUE\endcsname{0.02}
\expandafter\gdef\csname val@ata.curve.ppo.entropy_coefficient.RED\endcsname{0.02}
\expandafter\gdef\csname val@ata.curve.ppo.gae_lambda\endcsname{0.95}
\expandafter\gdef\csname val@ata.curve.ppo.gamma\endcsname{0.99}
\expandafter\gdef\csname val@ata.curve.ppo.magnet_coefficient\endcsname{0}
\expandafter\gdef\csname val@ata.curve.ppo.magnet_deploy_coefficient\endcsname{0}
\expandafter\gdef\csname val@ata.curve.ppo.magnet_exponent\endcsname{0.3}
\expandafter\gdef\csname val@ata.curve.ppo.minibatch_sequences\endcsname{64}
\expandafter\gdef\csname val@ata.curve.ppo.normalize_advantages\endcsname{true}
\expandafter\gdef\csname val@ata.curve.ppo.sequence_length\endcsname{16}
\expandafter\gdef\csname val@ata.curve.ppo.target_kl\endcsname{0.03}
\expandafter\gdef\csname val@ata.curve.ppo.value_clip_epsilon\endcsname{0.2}
\expandafter\gdef\csname val@ata.curve.ppo.value_coefficient\endcsname{0.5}
\expandafter\gdef\csname val@ata.curve.run.BLUE_full_info\endcsname{false}
\expandafter\gdef\csname val@ata.curve.run.BLUE_method\endcsname{ataraxos}
\expandafter\gdef\csname val@ata.curve.run.RED_full_info\endcsname{false}
\expandafter\gdef\csname val@ata.curve.run.RED_method\endcsname{ataraxos}
\expandafter\gdef\csname val@ata.curve.run.ataraxos_action_keep_fraction\endcsname{0.25}
\expandafter\gdef\csname val@ata.curve.run.ataraxos_advantage_threshold\endcsname{0.01}
\expandafter\gdef\csname val@ata.curve.run.batch_size\endcsname{256}
\expandafter\gdef\csname val@ata.curve.run.epochs\endcsname{4000}
\expandafter\gdef\csname val@ata.curve.run.evaluation.batch_size\endcsname{64}
\expandafter\gdef\csname val@ata.curve.run.evaluation.chunk_steps\endcsname{16}
\expandafter\gdef\csname val@ata.curve.run.evaluation.games\endcsname{64}
\expandafter\gdef\csname val@ata.curve.run.evaluation.max_steps\endcsname{1440}
\expandafter\gdef\csname val@ata.curve.run.evaluation.seed\endcsname{123}
\expandafter\gdef\csname val@ata.curve.run.evaluation.top_p\endcsname{0.95}
\expandafter\gdef\csname val@ata.curve.run.optimization_step_length\endcsname{128}
\expandafter\gdef\csname val@ata.curve.run.reuse\endcsname{4}
\expandafter\gdef\csname val@ata.curve.run.rollout_steps\endcsname{512}
\expandafter\gdef\csname val@ata.curve.run.seed\endcsname{0}
\expandafter\gdef\csname val@ata.curve.run.weight_averaging.decay\endcsname{0.9}
\expandafter\gdef\csname val@ata.curve.run.weight_averaging.evaluate\endcsname{true}
\expandafter\gdef\csname val@ata.curve.seed\endcsname{123}
\expandafter\gdef\csname val@ata.curve.top_p\endcsname{0.95}
\expandafter\gdef\csname val@ata.curve.weights\endcsname{average}

% Generated file: do not edit; it is overwritten by the next run.
% Best responses for /home/felix-rydell/Desktop/Code and Programs/GIT/Ubåtsjakt/projekt-merlin/runs/ppo_baseline/y26_w48/05_Saturday/002
% br.<TEAM>.<epoch>.before|after.wins/ties/losses/score (score = wins + ties / 2) against the frozen
% epoch-<epoch> opponent; *_rate in %; br.<TEAM>.<epoch>.score_rate_change in percentage points.
% Use: \input{this file} and
%   \newcommand{\val}[1]{\ifcsname val@#1\endcsname\csname val@#1\endcsname
%     \else\textbf{??\detokenize{#1}}\fi}

\expandafter\gdef\csname val@br.ppo.BLUE.100.after.games\endcsname{128}
\expandafter\gdef\csname val@br.ppo.BLUE.100.after.loss_rate\endcsname{3.9062}
\expandafter\gdef\csname val@br.ppo.BLUE.100.after.losses\endcsname{5}
\expandafter\gdef\csname val@br.ppo.BLUE.100.after.score\endcsname{123}
\expandafter\gdef\csname val@br.ppo.BLUE.100.after.score_rate\endcsname{96.094}
\expandafter\gdef\csname val@br.ppo.BLUE.100.after.tie_rate\endcsname{0}
\expandafter\gdef\csname val@br.ppo.BLUE.100.after.ties\endcsname{0}
\expandafter\gdef\csname val@br.ppo.BLUE.100.after.win_rate\endcsname{96.094}
\expandafter\gdef\csname val@br.ppo.BLUE.100.after.wins\endcsname{123}
\expandafter\gdef\csname val@br.ppo.BLUE.100.before.games\endcsname{128}
\expandafter\gdef\csname val@br.ppo.BLUE.100.before.loss_rate\endcsname{4.6875}
\expandafter\gdef\csname val@br.ppo.BLUE.100.before.losses\endcsname{6}
\expandafter\gdef\csname val@br.ppo.BLUE.100.before.score\endcsname{122}
\expandafter\gdef\csname val@br.ppo.BLUE.100.before.score_rate\endcsname{95.312}
\expandafter\gdef\csname val@br.ppo.BLUE.100.before.tie_rate\endcsname{0}
\expandafter\gdef\csname val@br.ppo.BLUE.100.before.ties\endcsname{0}
\expandafter\gdef\csname val@br.ppo.BLUE.100.before.win_rate\endcsname{95.312}
\expandafter\gdef\csname val@br.ppo.BLUE.100.before.wins\endcsname{122}
\expandafter\gdef\csname val@br.ppo.BLUE.100.score_rate_change\endcsname{0.78125}
\expandafter\gdef\csname val@br.ppo.BLUE.1000.after.games\endcsname{128}
\expandafter\gdef\csname val@br.ppo.BLUE.1000.after.loss_rate\endcsname{10.156}
\expandafter\gdef\csname val@br.ppo.BLUE.1000.after.losses\endcsname{13}
\expandafter\gdef\csname val@br.ppo.BLUE.1000.after.score\endcsname{115}
\expandafter\gdef\csname val@br.ppo.BLUE.1000.after.score_rate\endcsname{89.844}
\expandafter\gdef\csname val@br.ppo.BLUE.1000.after.tie_rate\endcsname{0}
\expandafter\gdef\csname val@br.ppo.BLUE.1000.after.ties\endcsname{0}
\expandafter\gdef\csname val@br.ppo.BLUE.1000.after.win_rate\endcsname{89.844}
\expandafter\gdef\csname val@br.ppo.BLUE.1000.after.wins\endcsname{115}
\expandafter\gdef\csname val@br.ppo.BLUE.1000.before.games\endcsname{128}
\expandafter\gdef\csname val@br.ppo.BLUE.1000.before.loss_rate\endcsname{16.406}
\expandafter\gdef\csname val@br.ppo.BLUE.1000.before.losses\endcsname{21}
\expandafter\gdef\csname val@br.ppo.BLUE.1000.before.score\endcsname{107}
\expandafter\gdef\csname val@br.ppo.BLUE.1000.before.score_rate\endcsname{83.594}
\expandafter\gdef\csname val@br.ppo.BLUE.1000.before.tie_rate\endcsname{0}
\expandafter\gdef\csname val@br.ppo.BLUE.1000.before.ties\endcsname{0}
\expandafter\gdef\csname val@br.ppo.BLUE.1000.before.win_rate\endcsname{83.594}
\expandafter\gdef\csname val@br.ppo.BLUE.1000.before.wins\endcsname{107}
\expandafter\gdef\csname val@br.ppo.BLUE.1000.score_rate_change\endcsname{6.25}
\expandafter\gdef\csname val@br.ppo.BLUE.2000.after.games\endcsname{128}
\expandafter\gdef\csname val@br.ppo.BLUE.2000.after.loss_rate\endcsname{13.281}
\expandafter\gdef\csname val@br.ppo.BLUE.2000.after.losses\endcsname{17}
\expandafter\gdef\csname val@br.ppo.BLUE.2000.after.score\endcsname{111}
\expandafter\gdef\csname val@br.ppo.BLUE.2000.after.score_rate\endcsname{86.719}
\expandafter\gdef\csname val@br.ppo.BLUE.2000.after.tie_rate\endcsname{0}
\expandafter\gdef\csname val@br.ppo.BLUE.2000.after.ties\endcsname{0}
\expandafter\gdef\csname val@br.ppo.BLUE.2000.after.win_rate\endcsname{86.719}
\expandafter\gdef\csname val@br.ppo.BLUE.2000.after.wins\endcsname{111}
\expandafter\gdef\csname val@br.ppo.BLUE.2000.before.games\endcsname{128}
\expandafter\gdef\csname val@br.ppo.BLUE.2000.before.loss_rate\endcsname{12.5}
\expandafter\gdef\csname val@br.ppo.BLUE.2000.before.losses\endcsname{16}
\expandafter\gdef\csname val@br.ppo.BLUE.2000.before.score\endcsname{112}
\expandafter\gdef\csname val@br.ppo.BLUE.2000.before.score_rate\endcsname{87.5}
\expandafter\gdef\csname val@br.ppo.BLUE.2000.before.tie_rate\endcsname{0}
\expandafter\gdef\csname val@br.ppo.BLUE.2000.before.ties\endcsname{0}
\expandafter\gdef\csname val@br.ppo.BLUE.2000.before.win_rate\endcsname{87.5}
\expandafter\gdef\csname val@br.ppo.BLUE.2000.before.wins\endcsname{112}
\expandafter\gdef\csname val@br.ppo.BLUE.2000.score_rate_change\endcsname{-0.78125}
\expandafter\gdef\csname val@br.ppo.BLUE.4000.after.games\endcsname{128}
\expandafter\gdef\csname val@br.ppo.BLUE.4000.after.loss_rate\endcsname{12.5}
\expandafter\gdef\csname val@br.ppo.BLUE.4000.after.losses\endcsname{16}
\expandafter\gdef\csname val@br.ppo.BLUE.4000.after.score\endcsname{112}
\expandafter\gdef\csname val@br.ppo.BLUE.4000.after.score_rate\endcsname{87.5}
\expandafter\gdef\csname val@br.ppo.BLUE.4000.after.tie_rate\endcsname{0}
\expandafter\gdef\csname val@br.ppo.BLUE.4000.after.ties\endcsname{0}
\expandafter\gdef\csname val@br.ppo.BLUE.4000.after.win_rate\endcsname{87.5}
\expandafter\gdef\csname val@br.ppo.BLUE.4000.after.wins\endcsname{112}
\expandafter\gdef\csname val@br.ppo.BLUE.4000.before.games\endcsname{128}
\expandafter\gdef\csname val@br.ppo.BLUE.4000.before.loss_rate\endcsname{20.312}
\expandafter\gdef\csname val@br.ppo.BLUE.4000.before.losses\endcsname{26}
\expandafter\gdef\csname val@br.ppo.BLUE.4000.before.score\endcsname{102}
\expandafter\gdef\csname val@br.ppo.BLUE.4000.before.score_rate\endcsname{79.688}
\expandafter\gdef\csname val@br.ppo.BLUE.4000.before.tie_rate\endcsname{0}
\expandafter\gdef\csname val@br.ppo.BLUE.4000.before.ties\endcsname{0}
\expandafter\gdef\csname val@br.ppo.BLUE.4000.before.win_rate\endcsname{79.688}
\expandafter\gdef\csname val@br.ppo.BLUE.4000.before.wins\endcsname{102}
\expandafter\gdef\csname val@br.ppo.BLUE.4000.score_rate_change\endcsname{7.8125}
\expandafter\gdef\csname val@br.ppo.BLUE.500.after.games\endcsname{128}
\expandafter\gdef\csname val@br.ppo.BLUE.500.after.loss_rate\endcsname{12.5}
\expandafter\gdef\csname val@br.ppo.BLUE.500.after.losses\endcsname{16}
\expandafter\gdef\csname val@br.ppo.BLUE.500.after.score\endcsname{112}
\expandafter\gdef\csname val@br.ppo.BLUE.500.after.score_rate\endcsname{87.5}
\expandafter\gdef\csname val@br.ppo.BLUE.500.after.tie_rate\endcsname{0}
\expandafter\gdef\csname val@br.ppo.BLUE.500.after.ties\endcsname{0}
\expandafter\gdef\csname val@br.ppo.BLUE.500.after.win_rate\endcsname{87.5}
\expandafter\gdef\csname val@br.ppo.BLUE.500.after.wins\endcsname{112}
\expandafter\gdef\csname val@br.ppo.BLUE.500.before.games\endcsname{128}
\expandafter\gdef\csname val@br.ppo.BLUE.500.before.loss_rate\endcsname{10.156}
\expandafter\gdef\csname val@br.ppo.BLUE.500.before.losses\endcsname{13}
\expandafter\gdef\csname val@br.ppo.BLUE.500.before.score\endcsname{115}
\expandafter\gdef\csname val@br.ppo.BLUE.500.before.score_rate\endcsname{89.844}
\expandafter\gdef\csname val@br.ppo.BLUE.500.before.tie_rate\endcsname{0}
\expandafter\gdef\csname val@br.ppo.BLUE.500.before.ties\endcsname{0}
\expandafter\gdef\csname val@br.ppo.BLUE.500.before.win_rate\endcsname{89.844}
\expandafter\gdef\csname val@br.ppo.BLUE.500.before.wins\endcsname{115}
\expandafter\gdef\csname val@br.ppo.BLUE.500.score_rate_change\endcsname{-2.3438}
\expandafter\gdef\csname val@br.ppo.RED.100.after.games\endcsname{128}
\expandafter\gdef\csname val@br.ppo.RED.100.after.loss_rate\endcsname{79.688}
\expandafter\gdef\csname val@br.ppo.RED.100.after.losses\endcsname{102}
\expandafter\gdef\csname val@br.ppo.RED.100.after.score\endcsname{26}
\expandafter\gdef\csname val@br.ppo.RED.100.after.score_rate\endcsname{20.312}
\expandafter\gdef\csname val@br.ppo.RED.100.after.tie_rate\endcsname{0}
\expandafter\gdef\csname val@br.ppo.RED.100.after.ties\endcsname{0}
\expandafter\gdef\csname val@br.ppo.RED.100.after.win_rate\endcsname{20.312}
\expandafter\gdef\csname val@br.ppo.RED.100.after.wins\endcsname{26}
\expandafter\gdef\csname val@br.ppo.RED.100.before.games\endcsname{128}
\expandafter\gdef\csname val@br.ppo.RED.100.before.loss_rate\endcsname{95.312}
\expandafter\gdef\csname val@br.ppo.RED.100.before.losses\endcsname{122}
\expandafter\gdef\csname val@br.ppo.RED.100.before.score\endcsname{6}
\expandafter\gdef\csname val@br.ppo.RED.100.before.score_rate\endcsname{4.6875}
\expandafter\gdef\csname val@br.ppo.RED.100.before.tie_rate\endcsname{0}
\expandafter\gdef\csname val@br.ppo.RED.100.before.ties\endcsname{0}
\expandafter\gdef\csname val@br.ppo.RED.100.before.win_rate\endcsname{4.6875}
\expandafter\gdef\csname val@br.ppo.RED.100.before.wins\endcsname{6}
\expandafter\gdef\csname val@br.ppo.RED.100.score_rate_change\endcsname{15.625}
\expandafter\gdef\csname val@br.ppo.RED.1000.after.games\endcsname{128}
\expandafter\gdef\csname val@br.ppo.RED.1000.after.loss_rate\endcsname{76.562}
\expandafter\gdef\csname val@br.ppo.RED.1000.after.losses\endcsname{98}
\expandafter\gdef\csname val@br.ppo.RED.1000.after.score\endcsname{30}
\expandafter\gdef\csname val@br.ppo.RED.1000.after.score_rate\endcsname{23.438}
\expandafter\gdef\csname val@br.ppo.RED.1000.after.tie_rate\endcsname{0}
\expandafter\gdef\csname val@br.ppo.RED.1000.after.ties\endcsname{0}
\expandafter\gdef\csname val@br.ppo.RED.1000.after.win_rate\endcsname{23.438}
\expandafter\gdef\csname val@br.ppo.RED.1000.after.wins\endcsname{30}
\expandafter\gdef\csname val@br.ppo.RED.1000.before.games\endcsname{128}
\expandafter\gdef\csname val@br.ppo.RED.1000.before.loss_rate\endcsname{83.594}
\expandafter\gdef\csname val@br.ppo.RED.1000.before.losses\endcsname{107}
\expandafter\gdef\csname val@br.ppo.RED.1000.before.score\endcsname{21}
\expandafter\gdef\csname val@br.ppo.RED.1000.before.score_rate\endcsname{16.406}
\expandafter\gdef\csname val@br.ppo.RED.1000.before.tie_rate\endcsname{0}
\expandafter\gdef\csname val@br.ppo.RED.1000.before.ties\endcsname{0}
\expandafter\gdef\csname val@br.ppo.RED.1000.before.win_rate\endcsname{16.406}
\expandafter\gdef\csname val@br.ppo.RED.1000.before.wins\endcsname{21}
\expandafter\gdef\csname val@br.ppo.RED.1000.score_rate_change\endcsname{7.0312}
\expandafter\gdef\csname val@br.ppo.RED.2000.after.games\endcsname{128}
\expandafter\gdef\csname val@br.ppo.RED.2000.after.loss_rate\endcsname{75}
\expandafter\gdef\csname val@br.ppo.RED.2000.after.losses\endcsname{96}
\expandafter\gdef\csname val@br.ppo.RED.2000.after.score\endcsname{32}
\expandafter\gdef\csname val@br.ppo.RED.2000.after.score_rate\endcsname{25}
\expandafter\gdef\csname val@br.ppo.RED.2000.after.tie_rate\endcsname{0}
\expandafter\gdef\csname val@br.ppo.RED.2000.after.ties\endcsname{0}
\expandafter\gdef\csname val@br.ppo.RED.2000.after.win_rate\endcsname{25}
\expandafter\gdef\csname val@br.ppo.RED.2000.after.wins\endcsname{32}
\expandafter\gdef\csname val@br.ppo.RED.2000.before.games\endcsname{128}
\expandafter\gdef\csname val@br.ppo.RED.2000.before.loss_rate\endcsname{87.5}
\expandafter\gdef\csname val@br.ppo.RED.2000.before.losses\endcsname{112}
\expandafter\gdef\csname val@br.ppo.RED.2000.before.score\endcsname{16}
\expandafter\gdef\csname val@br.ppo.RED.2000.before.score_rate\endcsname{12.5}
\expandafter\gdef\csname val@br.ppo.RED.2000.before.tie_rate\endcsname{0}
\expandafter\gdef\csname val@br.ppo.RED.2000.before.ties\endcsname{0}
\expandafter\gdef\csname val@br.ppo.RED.2000.before.win_rate\endcsname{12.5}
\expandafter\gdef\csname val@br.ppo.RED.2000.before.wins\endcsname{16}
\expandafter\gdef\csname val@br.ppo.RED.2000.score_rate_change\endcsname{12.5}
\expandafter\gdef\csname val@br.ppo.RED.4000.after.games\endcsname{128}
\expandafter\gdef\csname val@br.ppo.RED.4000.after.loss_rate\endcsname{81.25}
\expandafter\gdef\csname val@br.ppo.RED.4000.after.losses\endcsname{104}
\expandafter\gdef\csname val@br.ppo.RED.4000.after.score\endcsname{24}
\expandafter\gdef\csname val@br.ppo.RED.4000.after.score_rate\endcsname{18.75}
\expandafter\gdef\csname val@br.ppo.RED.4000.after.tie_rate\endcsname{0}
\expandafter\gdef\csname val@br.ppo.RED.4000.after.ties\endcsname{0}
\expandafter\gdef\csname val@br.ppo.RED.4000.after.win_rate\endcsname{18.75}
\expandafter\gdef\csname val@br.ppo.RED.4000.after.wins\endcsname{24}
\expandafter\gdef\csname val@br.ppo.RED.4000.before.games\endcsname{128}
\expandafter\gdef\csname val@br.ppo.RED.4000.before.loss_rate\endcsname{79.688}
\expandafter\gdef\csname val@br.ppo.RED.4000.before.losses\endcsname{102}
\expandafter\gdef\csname val@br.ppo.RED.4000.before.score\endcsname{26}
\expandafter\gdef\csname val@br.ppo.RED.4000.before.score_rate\endcsname{20.312}
\expandafter\gdef\csname val@br.ppo.RED.4000.before.tie_rate\endcsname{0}
\expandafter\gdef\csname val@br.ppo.RED.4000.before.ties\endcsname{0}
\expandafter\gdef\csname val@br.ppo.RED.4000.before.win_rate\endcsname{20.312}
\expandafter\gdef\csname val@br.ppo.RED.4000.before.wins\endcsname{26}
\expandafter\gdef\csname val@br.ppo.RED.4000.score_rate_change\endcsname{-1.5625}
\expandafter\gdef\csname val@br.ppo.RED.500.after.games\endcsname{128}
\expandafter\gdef\csname val@br.ppo.RED.500.after.loss_rate\endcsname{77.344}
\expandafter\gdef\csname val@br.ppo.RED.500.after.losses\endcsname{99}
\expandafter\gdef\csname val@br.ppo.RED.500.after.score\endcsname{29}
\expandafter\gdef\csname val@br.ppo.RED.500.after.score_rate\endcsname{22.656}
\expandafter\gdef\csname val@br.ppo.RED.500.after.tie_rate\endcsname{0}
\expandafter\gdef\csname val@br.ppo.RED.500.after.ties\endcsname{0}
\expandafter\gdef\csname val@br.ppo.RED.500.after.win_rate\endcsname{22.656}
\expandafter\gdef\csname val@br.ppo.RED.500.after.wins\endcsname{29}
\expandafter\gdef\csname val@br.ppo.RED.500.before.games\endcsname{128}
\expandafter\gdef\csname val@br.ppo.RED.500.before.loss_rate\endcsname{89.844}
\expandafter\gdef\csname val@br.ppo.RED.500.before.losses\endcsname{115}
\expandafter\gdef\csname val@br.ppo.RED.500.before.score\endcsname{13}
\expandafter\gdef\csname val@br.ppo.RED.500.before.score_rate\endcsname{10.156}
\expandafter\gdef\csname val@br.ppo.RED.500.before.tie_rate\endcsname{0}
\expandafter\gdef\csname val@br.ppo.RED.500.before.ties\endcsname{0}
\expandafter\gdef\csname val@br.ppo.RED.500.before.win_rate\endcsname{10.156}
\expandafter\gdef\csname val@br.ppo.RED.500.before.wins\endcsname{13}
\expandafter\gdef\csname val@br.ppo.RED.500.score_rate_change\endcsname{12.5}
\expandafter\gdef\csname val@br.batch_size\endcsname{64}
\expandafter\gdef\csname val@br.chunk_steps\endcsname{16}
\expandafter\gdef\csname val@br.epochs.0\endcsname{100}
\expandafter\gdef\csname val@br.epochs.1\endcsname{500}
\expandafter\gdef\csname val@br.epochs.2\endcsname{1000}
\expandafter\gdef\csname val@br.epochs.3\endcsname{2000}
\expandafter\gdef\csname val@br.epochs.4\endcsname{4000}
\expandafter\gdef\csname val@br.games\endcsname{128}
\expandafter\gdef\csname val@br.max_steps\endcsname{1440}
\expandafter\gdef\csname val@br.opt_action.adam_eps\endcsname{\ensuremath{1 \times 10^{-5}}}
\expandafter\gdef\csname val@br.opt_action.learning_rate.BLUE\endcsname{\ensuremath{4.21 \times 10^{-5}}}
\expandafter\gdef\csname val@br.opt_action.learning_rate.RED\endcsname{\ensuremath{1.3647 \times 10^{-5}}}
\expandafter\gdef\csname val@br.opt_action.max_grad_norm\endcsname{0.5}
\expandafter\gdef\csname val@br.opt_action.weight_decay\endcsname{\ensuremath{1 \times 10^{-4}}}
\expandafter\gdef\csname val@br.opt_deploy.adam_eps\endcsname{\ensuremath{1 \times 10^{-5}}}
\expandafter\gdef\csname val@br.opt_deploy.learning_rate\endcsname{\ensuremath{3 \times 10^{-4}}}
\expandafter\gdef\csname val@br.opt_deploy.max_grad_norm\endcsname{0.5}
\expandafter\gdef\csname val@br.params_action.action_encoding_dim\endcsname{128}
\expandafter\gdef\csname val@br.params_action.board_dim\endcsname{256}
\expandafter\gdef\csname val@br.params_action.cnn_channels.0\endcsname{32}
\expandafter\gdef\csname val@br.params_action.cnn_channels.1\endcsname{64}
\expandafter\gdef\csname val@br.params_action.cnn_channels.2\endcsname{64}
\expandafter\gdef\csname val@br.params_action.cnn_kernel_size.0\endcsname{3}
\expandafter\gdef\csname val@br.params_action.cnn_kernel_size.1\endcsname{3}
\expandafter\gdef\csname val@br.params_action.cnn_layer_strides.0\endcsname{1}
\expandafter\gdef\csname val@br.params_action.cnn_layer_strides.1\endcsname{2}
\expandafter\gdef\csname val@br.params_action.cnn_layer_strides.2\endcsname{2}
\expandafter\gdef\csname val@br.params_action.cnn_padding\endcsname{SAME}
\expandafter\gdef\csname val@br.params_action.cnn_strides.0\endcsname{1}
\expandafter\gdef\csname val@br.params_action.cnn_strides.1\endcsname{1}
\expandafter\gdef\csname val@br.params_action.dtype\endcsname{float32}
\expandafter\gdef\csname val@br.params_action.embedding_dim\endcsname{32}
\expandafter\gdef\csname val@br.params_action.fusion_dims.0\endcsname{256}
\expandafter\gdef\csname val@br.params_action.head_hidden_dim\endcsname{128}
\expandafter\gdef\csname val@br.params_action.history_dim\endcsname{256}
\expandafter\gdef\csname val@br.params_action.numeric_dims.0\endcsname{128}
\expandafter\gdef\csname val@br.params_action.value_hidden_dim\endcsname{128}
\expandafter\gdef\csname val@br.params_deploy.embedding_dim\endcsname{16}
\expandafter\gdef\csname val@br.params_deploy.head_hidden_dim\endcsname{128}
\expandafter\gdef\csname val@br.params_deploy.hidden_dims.0\endcsname{128}
\expandafter\gdef\csname val@br.params_deploy.hidden_dims.1\endcsname{128}
\expandafter\gdef\csname val@br.params_deploy.value_hidden_dim\endcsname{128}
\expandafter\gdef\csname val@br.ppo.clip_epsilon\endcsname{0.2}
\expandafter\gdef\csname val@br.ppo.data_kl_coefficient\endcsname{0}
\expandafter\gdef\csname val@br.ppo.deployment_epochs\endcsname{4}
\expandafter\gdef\csname val@br.ppo.deployment_minibatch_games\endcsname{32}
\expandafter\gdef\csname val@br.ppo.entropy_coefficient.BLUE\endcsname{0.023786}
\expandafter\gdef\csname val@br.ppo.entropy_coefficient.RED\endcsname{0.015309}
\expandafter\gdef\csname val@br.ppo.gae_lambda\endcsname{0.95}
\expandafter\gdef\csname val@br.ppo.gamma\endcsname{0.99}
\expandafter\gdef\csname val@br.ppo.magnet_coefficient\endcsname{0}
\expandafter\gdef\csname val@br.ppo.magnet_deploy_coefficient\endcsname{0}
\expandafter\gdef\csname val@br.ppo.magnet_exponent\endcsname{0.3}
\expandafter\gdef\csname val@br.ppo.minibatch_sequences\endcsname{64}
\expandafter\gdef\csname val@br.ppo.normalize_advantages\endcsname{true}
\expandafter\gdef\csname val@br.ppo.sequence_length\endcsname{16}
\expandafter\gdef\csname val@br.ppo.target_kl\endcsname{0.03}
\expandafter\gdef\csname val@br.ppo.value_clip_epsilon\endcsname{0.2}
\expandafter\gdef\csname val@br.ppo.value_coefficient\endcsname{0.5}
\expandafter\gdef\csname val@br.response_epochs\endcsname{200}
\expandafter\gdef\csname val@br.run.BLUE_full_info\endcsname{false}
\expandafter\gdef\csname val@br.run.BLUE_method\endcsname{ppo\_baseline}
\expandafter\gdef\csname val@br.run.RED_full_info\endcsname{false}
\expandafter\gdef\csname val@br.run.RED_method\endcsname{ppo\_baseline}
\expandafter\gdef\csname val@br.run.ataraxos_action_keep_fraction\endcsname{0.25}
\expandafter\gdef\csname val@br.run.ataraxos_advantage_threshold\endcsname{0.01}
\expandafter\gdef\csname val@br.run.batch_size\endcsname{256}
\expandafter\gdef\csname val@br.run.epochs\endcsname{4000}
\expandafter\gdef\csname val@br.run.evaluation.batch_size\endcsname{64}
\expandafter\gdef\csname val@br.run.evaluation.chunk_steps\endcsname{16}
\expandafter\gdef\csname val@br.run.evaluation.games\endcsname{64}
\expandafter\gdef\csname val@br.run.evaluation.max_steps\endcsname{1440}
\expandafter\gdef\csname val@br.run.evaluation.seed\endcsname{123}
\expandafter\gdef\csname val@br.run.evaluation.top_p\endcsname{0.95}
\expandafter\gdef\csname val@br.run.optimization_step_length\endcsname{128}
\expandafter\gdef\csname val@br.run.reuse\endcsname{4}
\expandafter\gdef\csname val@br.run.rollout_steps\endcsname{512}
\expandafter\gdef\csname val@br.run.seed\endcsname{0}
\expandafter\gdef\csname val@br.run.weight_averaging.decay\endcsname{0.9}
\expandafter\gdef\csname val@br.run.weight_averaging.evaluate\endcsname{true}
\expandafter\gdef\csname val@br.seed\endcsname{123}
\expandafter\gdef\csname val@br.top_p\endcsname{0.95}

% Generated file: do not edit; it is overwritten by the next run.
% Best responses for /home/felix-rydell/Desktop/Code and Programs/GIT/Ubåtsjakt/projekt-merlin/runs/ataraxos/y26_w48/06_Sunday/001
% br.<TEAM>.<epoch>.before|after.wins/ties/losses/score (score = wins + ties / 2) against the frozen
% epoch-<epoch> opponent; *_rate in %; br.<TEAM>.<epoch>.score_rate_change in percentage points.
% Use: \input{this file} and
%   \newcommand{\val}[1]{\ifcsname val@#1\endcsname\csname val@#1\endcsname
%     \else\textbf{??\detokenize{#1}}\fi}

\expandafter\gdef\csname val@br.ata.BLUE.100.after.games\endcsname{128}
\expandafter\gdef\csname val@br.ata.BLUE.100.after.loss_rate\endcsname{1.5625}
\expandafter\gdef\csname val@br.ata.BLUE.100.after.losses\endcsname{2}
\expandafter\gdef\csname val@br.ata.BLUE.100.after.score\endcsname{126}
\expandafter\gdef\csname val@br.ata.BLUE.100.after.score_rate\endcsname{98.438}
\expandafter\gdef\csname val@br.ata.BLUE.100.after.tie_rate\endcsname{0}
\expandafter\gdef\csname val@br.ata.BLUE.100.after.ties\endcsname{0}
\expandafter\gdef\csname val@br.ata.BLUE.100.after.win_rate\endcsname{98.438}
\expandafter\gdef\csname val@br.ata.BLUE.100.after.wins\endcsname{126}
\expandafter\gdef\csname val@br.ata.BLUE.100.before.games\endcsname{128}
\expandafter\gdef\csname val@br.ata.BLUE.100.before.loss_rate\endcsname{11.719}
\expandafter\gdef\csname val@br.ata.BLUE.100.before.losses\endcsname{15}
\expandafter\gdef\csname val@br.ata.BLUE.100.before.score\endcsname{113}
\expandafter\gdef\csname val@br.ata.BLUE.100.before.score_rate\endcsname{88.281}
\expandafter\gdef\csname val@br.ata.BLUE.100.before.tie_rate\endcsname{0}
\expandafter\gdef\csname val@br.ata.BLUE.100.before.ties\endcsname{0}
\expandafter\gdef\csname val@br.ata.BLUE.100.before.win_rate\endcsname{88.281}
\expandafter\gdef\csname val@br.ata.BLUE.100.before.wins\endcsname{113}
\expandafter\gdef\csname val@br.ata.BLUE.100.score_rate_change\endcsname{10.156}
\expandafter\gdef\csname val@br.ata.BLUE.1000.after.games\endcsname{128}
\expandafter\gdef\csname val@br.ata.BLUE.1000.after.loss_rate\endcsname{0.78125}
\expandafter\gdef\csname val@br.ata.BLUE.1000.after.losses\endcsname{1}
\expandafter\gdef\csname val@br.ata.BLUE.1000.after.score\endcsname{127}
\expandafter\gdef\csname val@br.ata.BLUE.1000.after.score_rate\endcsname{99.219}
\expandafter\gdef\csname val@br.ata.BLUE.1000.after.tie_rate\endcsname{0}
\expandafter\gdef\csname val@br.ata.BLUE.1000.after.ties\endcsname{0}
\expandafter\gdef\csname val@br.ata.BLUE.1000.after.win_rate\endcsname{99.219}
\expandafter\gdef\csname val@br.ata.BLUE.1000.after.wins\endcsname{127}
\expandafter\gdef\csname val@br.ata.BLUE.1000.before.games\endcsname{128}
\expandafter\gdef\csname val@br.ata.BLUE.1000.before.loss_rate\endcsname{18.75}
\expandafter\gdef\csname val@br.ata.BLUE.1000.before.losses\endcsname{24}
\expandafter\gdef\csname val@br.ata.BLUE.1000.before.score\endcsname{104}
\expandafter\gdef\csname val@br.ata.BLUE.1000.before.score_rate\endcsname{81.25}
\expandafter\gdef\csname val@br.ata.BLUE.1000.before.tie_rate\endcsname{0}
\expandafter\gdef\csname val@br.ata.BLUE.1000.before.ties\endcsname{0}
\expandafter\gdef\csname val@br.ata.BLUE.1000.before.win_rate\endcsname{81.25}
\expandafter\gdef\csname val@br.ata.BLUE.1000.before.wins\endcsname{104}
\expandafter\gdef\csname val@br.ata.BLUE.1000.score_rate_change\endcsname{17.969}
\expandafter\gdef\csname val@br.ata.BLUE.2000.after.games\endcsname{128}
\expandafter\gdef\csname val@br.ata.BLUE.2000.after.loss_rate\endcsname{0.78125}
\expandafter\gdef\csname val@br.ata.BLUE.2000.after.losses\endcsname{1}
\expandafter\gdef\csname val@br.ata.BLUE.2000.after.score\endcsname{127}
\expandafter\gdef\csname val@br.ata.BLUE.2000.after.score_rate\endcsname{99.219}
\expandafter\gdef\csname val@br.ata.BLUE.2000.after.tie_rate\endcsname{0}
\expandafter\gdef\csname val@br.ata.BLUE.2000.after.ties\endcsname{0}
\expandafter\gdef\csname val@br.ata.BLUE.2000.after.win_rate\endcsname{99.219}
\expandafter\gdef\csname val@br.ata.BLUE.2000.after.wins\endcsname{127}
\expandafter\gdef\csname val@br.ata.BLUE.2000.before.games\endcsname{128}
\expandafter\gdef\csname val@br.ata.BLUE.2000.before.loss_rate\endcsname{17.969}
\expandafter\gdef\csname val@br.ata.BLUE.2000.before.losses\endcsname{23}
\expandafter\gdef\csname val@br.ata.BLUE.2000.before.score\endcsname{105}
\expandafter\gdef\csname val@br.ata.BLUE.2000.before.score_rate\endcsname{82.031}
\expandafter\gdef\csname val@br.ata.BLUE.2000.before.tie_rate\endcsname{0}
\expandafter\gdef\csname val@br.ata.BLUE.2000.before.ties\endcsname{0}
\expandafter\gdef\csname val@br.ata.BLUE.2000.before.win_rate\endcsname{82.031}
\expandafter\gdef\csname val@br.ata.BLUE.2000.before.wins\endcsname{105}
\expandafter\gdef\csname val@br.ata.BLUE.2000.score_rate_change\endcsname{17.188}
\expandafter\gdef\csname val@br.ata.BLUE.4000.after.games\endcsname{128}
\expandafter\gdef\csname val@br.ata.BLUE.4000.after.loss_rate\endcsname{0}
\expandafter\gdef\csname val@br.ata.BLUE.4000.after.losses\endcsname{0}
\expandafter\gdef\csname val@br.ata.BLUE.4000.after.score\endcsname{128}
\expandafter\gdef\csname val@br.ata.BLUE.4000.after.score_rate\endcsname{100}
\expandafter\gdef\csname val@br.ata.BLUE.4000.after.tie_rate\endcsname{0}
\expandafter\gdef\csname val@br.ata.BLUE.4000.after.ties\endcsname{0}
\expandafter\gdef\csname val@br.ata.BLUE.4000.after.win_rate\endcsname{100}
\expandafter\gdef\csname val@br.ata.BLUE.4000.after.wins\endcsname{128}
\expandafter\gdef\csname val@br.ata.BLUE.4000.before.games\endcsname{128}
\expandafter\gdef\csname val@br.ata.BLUE.4000.before.loss_rate\endcsname{0}
\expandafter\gdef\csname val@br.ata.BLUE.4000.before.losses\endcsname{0}
\expandafter\gdef\csname val@br.ata.BLUE.4000.before.score\endcsname{128}
\expandafter\gdef\csname val@br.ata.BLUE.4000.before.score_rate\endcsname{100}
\expandafter\gdef\csname val@br.ata.BLUE.4000.before.tie_rate\endcsname{0}
\expandafter\gdef\csname val@br.ata.BLUE.4000.before.ties\endcsname{0}
\expandafter\gdef\csname val@br.ata.BLUE.4000.before.win_rate\endcsname{100}
\expandafter\gdef\csname val@br.ata.BLUE.4000.before.wins\endcsname{128}
\expandafter\gdef\csname val@br.ata.BLUE.4000.score_rate_change\endcsname{0}
\expandafter\gdef\csname val@br.ata.BLUE.500.after.games\endcsname{128}
\expandafter\gdef\csname val@br.ata.BLUE.500.after.loss_rate\endcsname{0}
\expandafter\gdef\csname val@br.ata.BLUE.500.after.losses\endcsname{0}
\expandafter\gdef\csname val@br.ata.BLUE.500.after.score\endcsname{128}
\expandafter\gdef\csname val@br.ata.BLUE.500.after.score_rate\endcsname{100}
\expandafter\gdef\csname val@br.ata.BLUE.500.after.tie_rate\endcsname{0}
\expandafter\gdef\csname val@br.ata.BLUE.500.after.ties\endcsname{0}
\expandafter\gdef\csname val@br.ata.BLUE.500.after.win_rate\endcsname{100}
\expandafter\gdef\csname val@br.ata.BLUE.500.after.wins\endcsname{128}
\expandafter\gdef\csname val@br.ata.BLUE.500.before.games\endcsname{128}
\expandafter\gdef\csname val@br.ata.BLUE.500.before.loss_rate\endcsname{17.188}
\expandafter\gdef\csname val@br.ata.BLUE.500.before.losses\endcsname{22}
\expandafter\gdef\csname val@br.ata.BLUE.500.before.score\endcsname{106}
\expandafter\gdef\csname val@br.ata.BLUE.500.before.score_rate\endcsname{82.812}
\expandafter\gdef\csname val@br.ata.BLUE.500.before.tie_rate\endcsname{0}
\expandafter\gdef\csname val@br.ata.BLUE.500.before.ties\endcsname{0}
\expandafter\gdef\csname val@br.ata.BLUE.500.before.win_rate\endcsname{82.812}
\expandafter\gdef\csname val@br.ata.BLUE.500.before.wins\endcsname{106}
\expandafter\gdef\csname val@br.ata.BLUE.500.score_rate_change\endcsname{17.188}
\expandafter\gdef\csname val@br.ata.RED.100.after.games\endcsname{128}
\expandafter\gdef\csname val@br.ata.RED.100.after.loss_rate\endcsname{75}
\expandafter\gdef\csname val@br.ata.RED.100.after.losses\endcsname{96}
\expandafter\gdef\csname val@br.ata.RED.100.after.score\endcsname{32}
\expandafter\gdef\csname val@br.ata.RED.100.after.score_rate\endcsname{25}
\expandafter\gdef\csname val@br.ata.RED.100.after.tie_rate\endcsname{0}
\expandafter\gdef\csname val@br.ata.RED.100.after.ties\endcsname{0}
\expandafter\gdef\csname val@br.ata.RED.100.after.win_rate\endcsname{25}
\expandafter\gdef\csname val@br.ata.RED.100.after.wins\endcsname{32}
\expandafter\gdef\csname val@br.ata.RED.100.before.games\endcsname{128}
\expandafter\gdef\csname val@br.ata.RED.100.before.loss_rate\endcsname{88.281}
\expandafter\gdef\csname val@br.ata.RED.100.before.losses\endcsname{113}
\expandafter\gdef\csname val@br.ata.RED.100.before.score\endcsname{15}
\expandafter\gdef\csname val@br.ata.RED.100.before.score_rate\endcsname{11.719}
\expandafter\gdef\csname val@br.ata.RED.100.before.tie_rate\endcsname{0}
\expandafter\gdef\csname val@br.ata.RED.100.before.ties\endcsname{0}
\expandafter\gdef\csname val@br.ata.RED.100.before.win_rate\endcsname{11.719}
\expandafter\gdef\csname val@br.ata.RED.100.before.wins\endcsname{15}
\expandafter\gdef\csname val@br.ata.RED.100.score_rate_change\endcsname{13.281}
\expandafter\gdef\csname val@br.ata.RED.1000.after.games\endcsname{128}
\expandafter\gdef\csname val@br.ata.RED.1000.after.loss_rate\endcsname{65.625}
\expandafter\gdef\csname val@br.ata.RED.1000.after.losses\endcsname{84}
\expandafter\gdef\csname val@br.ata.RED.1000.after.score\endcsname{44}
\expandafter\gdef\csname val@br.ata.RED.1000.after.score_rate\endcsname{34.375}
\expandafter\gdef\csname val@br.ata.RED.1000.after.tie_rate\endcsname{0}
\expandafter\gdef\csname val@br.ata.RED.1000.after.ties\endcsname{0}
\expandafter\gdef\csname val@br.ata.RED.1000.after.win_rate\endcsname{34.375}
\expandafter\gdef\csname val@br.ata.RED.1000.after.wins\endcsname{44}
\expandafter\gdef\csname val@br.ata.RED.1000.before.games\endcsname{128}
\expandafter\gdef\csname val@br.ata.RED.1000.before.loss_rate\endcsname{81.25}
\expandafter\gdef\csname val@br.ata.RED.1000.before.losses\endcsname{104}
\expandafter\gdef\csname val@br.ata.RED.1000.before.score\endcsname{24}
\expandafter\gdef\csname val@br.ata.RED.1000.before.score_rate\endcsname{18.75}
\expandafter\gdef\csname val@br.ata.RED.1000.before.tie_rate\endcsname{0}
\expandafter\gdef\csname val@br.ata.RED.1000.before.ties\endcsname{0}
\expandafter\gdef\csname val@br.ata.RED.1000.before.win_rate\endcsname{18.75}
\expandafter\gdef\csname val@br.ata.RED.1000.before.wins\endcsname{24}
\expandafter\gdef\csname val@br.ata.RED.1000.score_rate_change\endcsname{15.625}
\expandafter\gdef\csname val@br.ata.RED.2000.after.games\endcsname{128}
\expandafter\gdef\csname val@br.ata.RED.2000.after.loss_rate\endcsname{64.062}
\expandafter\gdef\csname val@br.ata.RED.2000.after.losses\endcsname{82}
\expandafter\gdef\csname val@br.ata.RED.2000.after.score\endcsname{46}
\expandafter\gdef\csname val@br.ata.RED.2000.after.score_rate\endcsname{35.938}
\expandafter\gdef\csname val@br.ata.RED.2000.after.tie_rate\endcsname{0}
\expandafter\gdef\csname val@br.ata.RED.2000.after.ties\endcsname{0}
\expandafter\gdef\csname val@br.ata.RED.2000.after.win_rate\endcsname{35.938}
\expandafter\gdef\csname val@br.ata.RED.2000.after.wins\endcsname{46}
\expandafter\gdef\csname val@br.ata.RED.2000.before.games\endcsname{128}
\expandafter\gdef\csname val@br.ata.RED.2000.before.loss_rate\endcsname{82.031}
\expandafter\gdef\csname val@br.ata.RED.2000.before.losses\endcsname{105}
\expandafter\gdef\csname val@br.ata.RED.2000.before.score\endcsname{23}
\expandafter\gdef\csname val@br.ata.RED.2000.before.score_rate\endcsname{17.969}
\expandafter\gdef\csname val@br.ata.RED.2000.before.tie_rate\endcsname{0}
\expandafter\gdef\csname val@br.ata.RED.2000.before.ties\endcsname{0}
\expandafter\gdef\csname val@br.ata.RED.2000.before.win_rate\endcsname{17.969}
\expandafter\gdef\csname val@br.ata.RED.2000.before.wins\endcsname{23}
\expandafter\gdef\csname val@br.ata.RED.2000.score_rate_change\endcsname{17.969}
\expandafter\gdef\csname val@br.ata.RED.4000.after.games\endcsname{128}
\expandafter\gdef\csname val@br.ata.RED.4000.after.loss_rate\endcsname{46.094}
\expandafter\gdef\csname val@br.ata.RED.4000.after.losses\endcsname{59}
\expandafter\gdef\csname val@br.ata.RED.4000.after.score\endcsname{69}
\expandafter\gdef\csname val@br.ata.RED.4000.after.score_rate\endcsname{53.906}
\expandafter\gdef\csname val@br.ata.RED.4000.after.tie_rate\endcsname{0}
\expandafter\gdef\csname val@br.ata.RED.4000.after.ties\endcsname{0}
\expandafter\gdef\csname val@br.ata.RED.4000.after.win_rate\endcsname{53.906}
\expandafter\gdef\csname val@br.ata.RED.4000.after.wins\endcsname{69}
\expandafter\gdef\csname val@br.ata.RED.4000.before.games\endcsname{128}
\expandafter\gdef\csname val@br.ata.RED.4000.before.loss_rate\endcsname{100}
\expandafter\gdef\csname val@br.ata.RED.4000.before.losses\endcsname{128}
\expandafter\gdef\csname val@br.ata.RED.4000.before.score\endcsname{0}
\expandafter\gdef\csname val@br.ata.RED.4000.before.score_rate\endcsname{0}
\expandafter\gdef\csname val@br.ata.RED.4000.before.tie_rate\endcsname{0}
\expandafter\gdef\csname val@br.ata.RED.4000.before.ties\endcsname{0}
\expandafter\gdef\csname val@br.ata.RED.4000.before.win_rate\endcsname{0}
\expandafter\gdef\csname val@br.ata.RED.4000.before.wins\endcsname{0}
\expandafter\gdef\csname val@br.ata.RED.4000.score_rate_change\endcsname{53.906}
\expandafter\gdef\csname val@br.ata.RED.500.after.games\endcsname{128}
\expandafter\gdef\csname val@br.ata.RED.500.after.loss_rate\endcsname{78.906}
\expandafter\gdef\csname val@br.ata.RED.500.after.losses\endcsname{101}
\expandafter\gdef\csname val@br.ata.RED.500.after.score\endcsname{27}
\expandafter\gdef\csname val@br.ata.RED.500.after.score_rate\endcsname{21.094}
\expandafter\gdef\csname val@br.ata.RED.500.after.tie_rate\endcsname{0}
\expandafter\gdef\csname val@br.ata.RED.500.after.ties\endcsname{0}
\expandafter\gdef\csname val@br.ata.RED.500.after.win_rate\endcsname{21.094}
\expandafter\gdef\csname val@br.ata.RED.500.after.wins\endcsname{27}
\expandafter\gdef\csname val@br.ata.RED.500.before.games\endcsname{128}
\expandafter\gdef\csname val@br.ata.RED.500.before.loss_rate\endcsname{82.812}
\expandafter\gdef\csname val@br.ata.RED.500.before.losses\endcsname{106}
\expandafter\gdef\csname val@br.ata.RED.500.before.score\endcsname{22}
\expandafter\gdef\csname val@br.ata.RED.500.before.score_rate\endcsname{17.188}
\expandafter\gdef\csname val@br.ata.RED.500.before.tie_rate\endcsname{0}
\expandafter\gdef\csname val@br.ata.RED.500.before.ties\endcsname{0}
\expandafter\gdef\csname val@br.ata.RED.500.before.win_rate\endcsname{17.188}
\expandafter\gdef\csname val@br.ata.RED.500.before.wins\endcsname{22}
\expandafter\gdef\csname val@br.ata.RED.500.score_rate_change\endcsname{3.9062}
\expandafter\gdef\csname val@br.batch_size\endcsname{64}
\expandafter\gdef\csname val@br.chunk_steps\endcsname{16}
\expandafter\gdef\csname val@br.epochs.0\endcsname{100}
\expandafter\gdef\csname val@br.epochs.1\endcsname{500}
\expandafter\gdef\csname val@br.epochs.2\endcsname{1000}
\expandafter\gdef\csname val@br.epochs.3\endcsname{2000}
\expandafter\gdef\csname val@br.epochs.4\endcsname{4000}
\expandafter\gdef\csname val@br.games\endcsname{128}
\expandafter\gdef\csname val@br.max_steps\endcsname{1440}
\expandafter\gdef\csname val@br.opt_action.adam_eps\endcsname{\ensuremath{1 \times 10^{-5}}}
\expandafter\gdef\csname val@br.opt_action.learning_rate.BLUE\endcsname{\ensuremath{3 \times 10^{-5}}}
\expandafter\gdef\csname val@br.opt_action.learning_rate.RED\endcsname{\ensuremath{3 \times 10^{-5}}}
\expandafter\gdef\csname val@br.opt_action.max_grad_norm\endcsname{0.5}
\expandafter\gdef\csname val@br.opt_action.weight_decay\endcsname{\ensuremath{1 \times 10^{-4}}}
\expandafter\gdef\csname val@br.opt_deploy.adam_eps\endcsname{\ensuremath{1 \times 10^{-5}}}
\expandafter\gdef\csname val@br.opt_deploy.learning_rate\endcsname{\ensuremath{3 \times 10^{-4}}}
\expandafter\gdef\csname val@br.opt_deploy.max_grad_norm\endcsname{0.5}
\expandafter\gdef\csname val@br.params_action.action_encoding_dim\endcsname{128}
\expandafter\gdef\csname val@br.params_action.board_dim\endcsname{256}
\expandafter\gdef\csname val@br.params_action.cnn_channels.0\endcsname{32}
\expandafter\gdef\csname val@br.params_action.cnn_channels.1\endcsname{64}
\expandafter\gdef\csname val@br.params_action.cnn_channels.2\endcsname{64}
\expandafter\gdef\csname val@br.params_action.cnn_kernel_size.0\endcsname{3}
\expandafter\gdef\csname val@br.params_action.cnn_kernel_size.1\endcsname{3}
\expandafter\gdef\csname val@br.params_action.cnn_layer_strides.0\endcsname{1}
\expandafter\gdef\csname val@br.params_action.cnn_layer_strides.1\endcsname{2}
\expandafter\gdef\csname val@br.params_action.cnn_layer_strides.2\endcsname{2}
\expandafter\gdef\csname val@br.params_action.cnn_padding\endcsname{SAME}
\expandafter\gdef\csname val@br.params_action.cnn_strides.0\endcsname{1}
\expandafter\gdef\csname val@br.params_action.cnn_strides.1\endcsname{1}
\expandafter\gdef\csname val@br.params_action.dtype\endcsname{float32}
\expandafter\gdef\csname val@br.params_action.embedding_dim\endcsname{32}
\expandafter\gdef\csname val@br.params_action.fusion_dims.0\endcsname{256}
\expandafter\gdef\csname val@br.params_action.head_hidden_dim\endcsname{128}
\expandafter\gdef\csname val@br.params_action.history_dim\endcsname{256}
\expandafter\gdef\csname val@br.params_action.numeric_dims.0\endcsname{128}
\expandafter\gdef\csname val@br.params_action.value_hidden_dim\endcsname{128}
\expandafter\gdef\csname val@br.params_deploy.embedding_dim\endcsname{16}
\expandafter\gdef\csname val@br.params_deploy.head_hidden_dim\endcsname{128}
\expandafter\gdef\csname val@br.params_deploy.hidden_dims.0\endcsname{128}
\expandafter\gdef\csname val@br.params_deploy.hidden_dims.1\endcsname{128}
\expandafter\gdef\csname val@br.params_deploy.value_hidden_dim\endcsname{128}
\expandafter\gdef\csname val@br.ppo.clip_epsilon\endcsname{0.2}
\expandafter\gdef\csname val@br.ppo.data_kl_coefficient\endcsname{0}
\expandafter\gdef\csname val@br.ppo.deployment_epochs\endcsname{4}
\expandafter\gdef\csname val@br.ppo.deployment_minibatch_games\endcsname{32}
\expandafter\gdef\csname val@br.ppo.entropy_coefficient.BLUE\endcsname{0.02}
\expandafter\gdef\csname val@br.ppo.entropy_coefficient.RED\endcsname{0.02}
\expandafter\gdef\csname val@br.ppo.gae_lambda\endcsname{0.95}
\expandafter\gdef\csname val@br.ppo.gamma\endcsname{0.99}
\expandafter\gdef\csname val@br.ppo.magnet_coefficient\endcsname{0}
\expandafter\gdef\csname val@br.ppo.magnet_deploy_coefficient\endcsname{0}
\expandafter\gdef\csname val@br.ppo.magnet_exponent\endcsname{0.3}
\expandafter\gdef\csname val@br.ppo.minibatch_sequences\endcsname{64}
\expandafter\gdef\csname val@br.ppo.normalize_advantages\endcsname{true}
\expandafter\gdef\csname val@br.ppo.sequence_length\endcsname{16}
\expandafter\gdef\csname val@br.ppo.target_kl\endcsname{0.03}
\expandafter\gdef\csname val@br.ppo.value_clip_epsilon\endcsname{0.2}
\expandafter\gdef\csname val@br.ppo.value_coefficient\endcsname{0.5}
\expandafter\gdef\csname val@br.response_epochs\endcsname{200}
\expandafter\gdef\csname val@br.run.BLUE_full_info\endcsname{false}
\expandafter\gdef\csname val@br.run.BLUE_method\endcsname{ataraxos}
\expandafter\gdef\csname val@br.run.RED_full_info\endcsname{false}
\expandafter\gdef\csname val@br.run.RED_method\endcsname{ataraxos}
\expandafter\gdef\csname val@br.run.ataraxos_action_keep_fraction\endcsname{0.25}
\expandafter\gdef\csname val@br.run.ataraxos_advantage_threshold\endcsname{0.01}
\expandafter\gdef\csname val@br.run.batch_size\endcsname{256}
\expandafter\gdef\csname val@br.run.epochs\endcsname{4000}
\expandafter\gdef\csname val@br.run.evaluation.batch_size\endcsname{64}
\expandafter\gdef\csname val@br.run.evaluation.chunk_steps\endcsname{16}
\expandafter\gdef\csname val@br.run.evaluation.games\endcsname{64}
\expandafter\gdef\csname val@br.run.evaluation.max_steps\endcsname{1440}
\expandafter\gdef\csname val@br.run.evaluation.seed\endcsname{123}
\expandafter\gdef\csname val@br.run.evaluation.top_p\endcsname{0.95}
\expandafter\gdef\csname val@br.run.optimization_step_length\endcsname{128}
\expandafter\gdef\csname val@br.run.reuse\endcsname{4}
\expandafter\gdef\csname val@br.run.rollout_steps\endcsname{512}
\expandafter\gdef\csname val@br.run.seed\endcsname{0}
\expandafter\gdef\csname val@br.run.weight_averaging.decay\endcsname{0.9}
\expandafter\gdef\csname val@br.run.weight_averaging.evaluate\endcsname{true}
\expandafter\gdef\csname val@br.seed\endcsname{123}
\expandafter\gdef\csname val@br.top_p\endcsname{0.95}

% Game statistics of /home/felix-rydell/Desktop/Code and Programs/GIT/Ubåtsjakt/projekt-merlin/runs/ppo_baseline/y26_w48/05_Saturday/002, epochs [100, 200, 500, 2000, 4000] (current weights), 1024 games per epoch, top p 0.95
% stats.<epoch>.<use>.per_game: mean uses per game (.ci_low/.ci_high: 95% interval); .first_round: mean
% round of the first use; stats.<epoch>.rate.*: % of the denominator in summary.csv; stats.<epoch>.kill.*.
% Every key starts with the method tag 'ppo': \val{ppo.<key>}.
% Use: \input{this file} and
%   \newcommand{\val}[1]{\ifcsname val@#1\endcsname\csname val@#1\endcsname
%     \else\textbf{??\detokenize{#1}}\fi}

\expandafter\gdef\csname val@ppo.stats.100.active_sonar.first_round\endcsname{3.3467}
\expandafter\gdef\csname val@ppo.stats.100.active_sonar.per_game\endcsname{8.5977}
\expandafter\gdef\csname val@ppo.stats.100.active_sonar.per_game.ci_high\endcsname{8.8088}
\expandafter\gdef\csname val@ppo.stats.100.active_sonar.per_game.ci_low\endcsname{8.3865}
\expandafter\gdef\csname val@ppo.stats.100.active_sonar_akula.first_round\endcsname{4.9395}
\expandafter\gdef\csname val@ppo.stats.100.active_sonar_akula.per_game\endcsname{4.6211}
\expandafter\gdef\csname val@ppo.stats.100.active_sonar_akula.per_game.ci_high\endcsname{4.7608}
\expandafter\gdef\csname val@ppo.stats.100.active_sonar_akula.per_game.ci_low\endcsname{4.4814}
\expandafter\gdef\csname val@ppo.stats.100.active_sonar_found.games\endcsname{49.414}
\expandafter\gdef\csname val@ppo.stats.100.active_sonar_found.games.ci_high\endcsname{52.473}
\expandafter\gdef\csname val@ppo.stats.100.active_sonar_found.games.ci_low\endcsname{46.36}
\expandafter\gdef\csname val@ppo.stats.100.active_sonar_kilo.first_round\endcsname{5.3792}
\expandafter\gdef\csname val@ppo.stats.100.active_sonar_kilo.per_game\endcsname{3.9766}
\expandafter\gdef\csname val@ppo.stats.100.active_sonar_kilo.per_game.ci_high\endcsname{4.1012}
\expandafter\gdef\csname val@ppo.stats.100.active_sonar_kilo.per_game.ci_low\endcsname{3.8519}
\expandafter\gdef\csname val@ppo.stats.100.cruise_missile.first_round\endcsname{5.5817}
\expandafter\gdef\csname val@ppo.stats.100.cruise_missile.per_game\endcsname{4.373}
\expandafter\gdef\csname val@ppo.stats.100.cruise_missile.per_game.ci_high\endcsname{4.5305}
\expandafter\gdef\csname val@ppo.stats.100.cruise_missile.per_game.ci_low\endcsname{4.2156}
\expandafter\gdef\csname val@ppo.stats.100.dip.first_round\endcsname{6.504}
\expandafter\gdef\csname val@ppo.stats.100.dip.per_game\endcsname{5.4756}
\expandafter\gdef\csname val@ppo.stats.100.dip.per_game.ci_high\endcsname{5.6577}
\expandafter\gdef\csname val@ppo.stats.100.dip.per_game.ci_low\endcsname{5.2934}
\expandafter\gdef\csname val@ppo.stats.100.dip_sub_contact.first_round\endcsname{17.6}
\expandafter\gdef\csname val@ppo.stats.100.dip_sub_contact.per_game\endcsname{0.023438}
\expandafter\gdef\csname val@ppo.stats.100.dip_sub_contact.per_game.ci_high\endcsname{0.036346}
\expandafter\gdef\csname val@ppo.stats.100.dip_sub_contact.per_game.ci_low\endcsname{0.010529}
\expandafter\gdef\csname val@ppo.stats.100.finished_games\endcsname{1024}
\expandafter\gdef\csname val@ppo.stats.100.game.blue_win\endcsname{95.703}
\expandafter\gdef\csname val@ppo.stats.100.game.blue_win.ci_high\endcsname{96.784}
\expandafter\gdef\csname val@ppo.stats.100.game.blue_win.ci_low\endcsname{94.281}
\expandafter\gdef\csname val@ppo.stats.100.game.blue_win_all_subs_sunk\endcsname{0}
\expandafter\gdef\csname val@ppo.stats.100.game.blue_win_all_subs_sunk.ci_high\endcsname{0.37374}
\expandafter\gdef\csname val@ppo.stats.100.game.blue_win_all_subs_sunk.ci_low\endcsname{0}
\expandafter\gdef\csname val@ppo.stats.100.game.goal_out_of_time\endcsname{0.78125}
\expandafter\gdef\csname val@ppo.stats.100.game.goal_out_of_time.ci_high\endcsname{1.534}
\expandafter\gdef\csname val@ppo.stats.100.game.goal_out_of_time.ci_low\endcsname{0.39639}
\expandafter\gdef\csname val@ppo.stats.100.game.meu_eliminated\endcsname{3.5156}
\expandafter\gdef\csname val@ppo.stats.100.game.meu_eliminated.ci_high\endcsname{4.8286}
\expandafter\gdef\csname val@ppo.stats.100.game.meu_eliminated.ci_low\endcsname{2.5501}
\expandafter\gdef\csname val@ppo.stats.100.game.rounds\endcsname{21.068}
\expandafter\gdef\csname val@ppo.stats.100.game.rounds.ci_high\endcsname{21.152}
\expandafter\gdef\csname val@ppo.stats.100.game.rounds.ci_low\endcsname{20.985}
\expandafter\gdef\csname val@ppo.stats.100.hovertac.first_round\endcsname{12.5}
\expandafter\gdef\csname val@ppo.stats.100.hovertac.per_game\endcsname{0.010742}
\expandafter\gdef\csname val@ppo.stats.100.hovertac.per_game.ci_high\endcsname{0.017615}
\expandafter\gdef\csname val@ppo.stats.100.hovertac.per_game.ci_low\endcsname{0.0038691}
\expandafter\gdef\csname val@ppo.stats.100.infotac_merlin.first_round\endcsname{none}
\expandafter\gdef\csname val@ppo.stats.100.infotac_merlin.per_game\endcsname{0}
\expandafter\gdef\csname val@ppo.stats.100.infotac_merlin.per_game.ci_high\endcsname{0}
\expandafter\gdef\csname val@ppo.stats.100.infotac_merlin.per_game.ci_low\endcsname{0}
\expandafter\gdef\csname val@ppo.stats.100.kill.akula.probability\endcsname{0}
\expandafter\gdef\csname val@ppo.stats.100.kill.akula.probability.ci_high\endcsname{0.37374}
\expandafter\gdef\csname val@ppo.stats.100.kill.akula.probability.ci_low\endcsname{0}
\expandafter\gdef\csname val@ppo.stats.100.kill.frigate.per_game\endcsname{0}
\expandafter\gdef\csname val@ppo.stats.100.kill.frigate.per_game.ci_high\endcsname{0}
\expandafter\gdef\csname val@ppo.stats.100.kill.frigate.per_game.ci_low\endcsname{0}
\expandafter\gdef\csname val@ppo.stats.100.kill.kilo.probability\endcsname{0}
\expandafter\gdef\csname val@ppo.stats.100.kill.kilo.probability.ci_high\endcsname{0.37374}
\expandafter\gdef\csname val@ppo.stats.100.kill.kilo.probability.ci_low\endcsname{0}
\expandafter\gdef\csname val@ppo.stats.100.kill.merchant.per_game\endcsname{0.072266}
\expandafter\gdef\csname val@ppo.stats.100.kill.merchant.per_game.ci_high\endcsname{0.088362}
\expandafter\gdef\csname val@ppo.stats.100.kill.merchant.per_game.ci_low\endcsname{0.056169}
\expandafter\gdef\csname val@ppo.stats.100.kill.nonsub.per_game\endcsname{0.02832}
\expandafter\gdef\csname val@ppo.stats.100.kill.nonsub.per_game.ci_high\endcsname{0.038486}
\expandafter\gdef\csname val@ppo.stats.100.kill.nonsub.per_game.ci_low\endcsname{0.018155}
\expandafter\gdef\csname val@ppo.stats.100.kill.wave.per_game\endcsname{0.035156}
\expandafter\gdef\csname val@ppo.stats.100.kill.wave.per_game.ci_high\endcsname{0.046442}
\expandafter\gdef\csname val@ppo.stats.100.kill.wave.per_game.ci_low\endcsname{0.02387}
\expandafter\gdef\csname val@ppo.stats.100.kills.cruise_missile.frigate\endcsname{0}
\expandafter\gdef\csname val@ppo.stats.100.kills.cruise_missile.frigate.ci_high\endcsname{0}
\expandafter\gdef\csname val@ppo.stats.100.kills.cruise_missile.frigate.ci_low\endcsname{0}
\expandafter\gdef\csname val@ppo.stats.100.kills.cruise_missile.merchant\endcsname{0}
\expandafter\gdef\csname val@ppo.stats.100.kills.cruise_missile.merchant.ci_high\endcsname{0}
\expandafter\gdef\csname val@ppo.stats.100.kills.cruise_missile.merchant.ci_low\endcsname{0}
\expandafter\gdef\csname val@ppo.stats.100.kills.cruise_missile.wave\endcsname{0}
\expandafter\gdef\csname val@ppo.stats.100.kills.cruise_missile.wave.ci_high\endcsname{0}
\expandafter\gdef\csname val@ppo.stats.100.kills.cruise_missile.wave.ci_low\endcsname{0}
\expandafter\gdef\csname val@ppo.stats.100.kills.hovertac.akula\endcsname{0}
\expandafter\gdef\csname val@ppo.stats.100.kills.hovertac.akula.ci_high\endcsname{0}
\expandafter\gdef\csname val@ppo.stats.100.kills.hovertac.akula.ci_low\endcsname{0}
\expandafter\gdef\csname val@ppo.stats.100.kills.hovertac.kilo\endcsname{0}
\expandafter\gdef\csname val@ppo.stats.100.kills.hovertac.kilo.ci_high\endcsname{0}
\expandafter\gdef\csname val@ppo.stats.100.kills.hovertac.kilo.ci_low\endcsname{0}
\expandafter\gdef\csname val@ppo.stats.100.kills.hovertac.nonsub\endcsname{0.0019531}
\expandafter\gdef\csname val@ppo.stats.100.kills.hovertac.nonsub.ci_high\endcsname{0.0046586}
\expandafter\gdef\csname val@ppo.stats.100.kills.hovertac.nonsub.ci_low\endcsname{0}
\expandafter\gdef\csname val@ppo.stats.100.kills.infotac_merlin.akula\endcsname{0}
\expandafter\gdef\csname val@ppo.stats.100.kills.infotac_merlin.akula.ci_high\endcsname{0}
\expandafter\gdef\csname val@ppo.stats.100.kills.infotac_merlin.akula.ci_low\endcsname{0}
\expandafter\gdef\csname val@ppo.stats.100.kills.infotac_merlin.kilo\endcsname{0}
\expandafter\gdef\csname val@ppo.stats.100.kills.infotac_merlin.kilo.ci_high\endcsname{0}
\expandafter\gdef\csname val@ppo.stats.100.kills.infotac_merlin.kilo.ci_low\endcsname{0}
\expandafter\gdef\csname val@ppo.stats.100.kills.infotac_merlin.nonsub\endcsname{0}
\expandafter\gdef\csname val@ppo.stats.100.kills.infotac_merlin.nonsub.ci_high\endcsname{0}
\expandafter\gdef\csname val@ppo.stats.100.kills.infotac_merlin.nonsub.ci_low\endcsname{0}
\expandafter\gdef\csname val@ppo.stats.100.kills.mtls.akula\endcsname{0}
\expandafter\gdef\csname val@ppo.stats.100.kills.mtls.akula.ci_high\endcsname{0}
\expandafter\gdef\csname val@ppo.stats.100.kills.mtls.akula.ci_low\endcsname{0}
\expandafter\gdef\csname val@ppo.stats.100.kills.mtls.kilo\endcsname{0}
\expandafter\gdef\csname val@ppo.stats.100.kills.mtls.kilo.ci_high\endcsname{0}
\expandafter\gdef\csname val@ppo.stats.100.kills.mtls.kilo.ci_low\endcsname{0}
\expandafter\gdef\csname val@ppo.stats.100.kills.mtls.nonsub\endcsname{0.026367}
\expandafter\gdef\csname val@ppo.stats.100.kills.mtls.nonsub.ci_high\endcsname{0.036186}
\expandafter\gdef\csname val@ppo.stats.100.kills.mtls.nonsub.ci_low\endcsname{0.016549}
\expandafter\gdef\csname val@ppo.stats.100.kills.stingray_wildcat.akula\endcsname{0}
\expandafter\gdef\csname val@ppo.stats.100.kills.stingray_wildcat.akula.ci_high\endcsname{0}
\expandafter\gdef\csname val@ppo.stats.100.kills.stingray_wildcat.akula.ci_low\endcsname{0}
\expandafter\gdef\csname val@ppo.stats.100.kills.stingray_wildcat.kilo\endcsname{0}
\expandafter\gdef\csname val@ppo.stats.100.kills.stingray_wildcat.kilo.ci_high\endcsname{0}
\expandafter\gdef\csname val@ppo.stats.100.kills.stingray_wildcat.kilo.ci_low\endcsname{0}
\expandafter\gdef\csname val@ppo.stats.100.kills.stingray_wildcat.nonsub\endcsname{0}
\expandafter\gdef\csname val@ppo.stats.100.kills.stingray_wildcat.nonsub.ci_high\endcsname{0}
\expandafter\gdef\csname val@ppo.stats.100.kills.stingray_wildcat.nonsub.ci_low\endcsname{0}
\expandafter\gdef\csname val@ppo.stats.100.kills.torpedo_akula.frigate\endcsname{0}
\expandafter\gdef\csname val@ppo.stats.100.kills.torpedo_akula.frigate.ci_high\endcsname{0}
\expandafter\gdef\csname val@ppo.stats.100.kills.torpedo_akula.frigate.ci_low\endcsname{0}
\expandafter\gdef\csname val@ppo.stats.100.kills.torpedo_akula.merchant\endcsname{0.024414}
\expandafter\gdef\csname val@ppo.stats.100.kills.torpedo_akula.merchant.ci_high\endcsname{0.033871}
\expandafter\gdef\csname val@ppo.stats.100.kills.torpedo_akula.merchant.ci_low\endcsname{0.014957}
\expandafter\gdef\csname val@ppo.stats.100.kills.torpedo_akula.wave\endcsname{0.0097656}
\expandafter\gdef\csname val@ppo.stats.100.kills.torpedo_akula.wave.ci_high\endcsname{0.015792}
\expandafter\gdef\csname val@ppo.stats.100.kills.torpedo_akula.wave.ci_low\endcsname{0.0037396}
\expandafter\gdef\csname val@ppo.stats.100.kills.torpedo_kilo.frigate\endcsname{0}
\expandafter\gdef\csname val@ppo.stats.100.kills.torpedo_kilo.frigate.ci_high\endcsname{0}
\expandafter\gdef\csname val@ppo.stats.100.kills.torpedo_kilo.frigate.ci_low\endcsname{0}
\expandafter\gdef\csname val@ppo.stats.100.kills.torpedo_kilo.merchant\endcsname{0.047852}
\expandafter\gdef\csname val@ppo.stats.100.kills.torpedo_kilo.merchant.ci_high\endcsname{0.060932}
\expandafter\gdef\csname val@ppo.stats.100.kills.torpedo_kilo.merchant.ci_low\endcsname{0.034771}
\expandafter\gdef\csname val@ppo.stats.100.kills.torpedo_kilo.wave\endcsname{0.025391}
\expandafter\gdef\csname val@ppo.stats.100.kills.torpedo_kilo.wave.ci_high\endcsname{0.03503}
\expandafter\gdef\csname val@ppo.stats.100.kills.torpedo_kilo.wave.ci_low\endcsname{0.015751}
\expandafter\gdef\csname val@ppo.stats.100.lfas.first_round\endcsname{5.3865}
\expandafter\gdef\csname val@ppo.stats.100.lfas.per_game\endcsname{5.3252}
\expandafter\gdef\csname val@ppo.stats.100.lfas.per_game.ci_high\endcsname{5.4602}
\expandafter\gdef\csname val@ppo.stats.100.lfas.per_game.ci_low\endcsname{5.1902}
\expandafter\gdef\csname val@ppo.stats.100.lfas_sub_contact.first_round\endcsname{none}
\expandafter\gdef\csname val@ppo.stats.100.lfas_sub_contact.per_game\endcsname{0}
\expandafter\gdef\csname val@ppo.stats.100.lfas_sub_contact.per_game.ci_high\endcsname{0}
\expandafter\gdef\csname val@ppo.stats.100.lfas_sub_contact.per_game.ci_low\endcsname{0}
\expandafter\gdef\csname val@ppo.stats.100.mast_exposure.first_round\endcsname{1.3398}
\expandafter\gdef\csname val@ppo.stats.100.mast_exposure.per_game\endcsname{33.064}
\expandafter\gdef\csname val@ppo.stats.100.mast_exposure.per_game.ci_high\endcsname{33.379}
\expandafter\gdef\csname val@ppo.stats.100.mast_exposure.per_game.ci_low\endcsname{32.75}
\expandafter\gdef\csname val@ppo.stats.100.merlin_launch.first_round\endcsname{3.6963}
\expandafter\gdef\csname val@ppo.stats.100.merlin_launch.per_game\endcsname{2.2539}
\expandafter\gdef\csname val@ppo.stats.100.merlin_launch.per_game.ci_high\endcsname{2.2923}
\expandafter\gdef\csname val@ppo.stats.100.merlin_launch.per_game.ci_low\endcsname{2.2155}
\expandafter\gdef\csname val@ppo.stats.100.merlin_launch_attempt.first_round\endcsname{2.4775}
\expandafter\gdef\csname val@ppo.stats.100.merlin_launch_attempt.per_game\endcsname{3.7021}
\expandafter\gdef\csname val@ppo.stats.100.merlin_launch_attempt.per_game.ci_high\endcsname{3.8017}
\expandafter\gdef\csname val@ppo.stats.100.merlin_launch_attempt.per_game.ci_low\endcsname{3.6026}
\expandafter\gdef\csname val@ppo.stats.100.merlin_lost.per_game\endcsname{1.6426}
\expandafter\gdef\csname val@ppo.stats.100.merlin_lost.per_game.ci_high\endcsname{1.676}
\expandafter\gdef\csname val@ppo.stats.100.merlin_lost.per_game.ci_low\endcsname{1.6091}
\expandafter\gdef\csname val@ppo.stats.100.mtls.first_round\endcsname{12.08}
\expandafter\gdef\csname val@ppo.stats.100.mtls.per_game\endcsname{0.13965}
\expandafter\gdef\csname val@ppo.stats.100.mtls.per_game.ci_high\endcsname{0.16925}
\expandafter\gdef\csname val@ppo.stats.100.mtls.per_game.ci_low\endcsname{0.11004}
\expandafter\gdef\csname val@ppo.stats.100.periscope.first_round\endcsname{4.4858}
\expandafter\gdef\csname val@ppo.stats.100.periscope.per_game\endcsname{5.3311}
\expandafter\gdef\csname val@ppo.stats.100.periscope.per_game.ci_high\endcsname{5.4806}
\expandafter\gdef\csname val@ppo.stats.100.periscope.per_game.ci_low\endcsname{5.1815}
\expandafter\gdef\csname val@ppo.stats.100.periscope_akula.first_round\endcsname{none}
\expandafter\gdef\csname val@ppo.stats.100.periscope_akula.per_game\endcsname{0}
\expandafter\gdef\csname val@ppo.stats.100.periscope_akula.per_game.ci_high\endcsname{0}
\expandafter\gdef\csname val@ppo.stats.100.periscope_akula.per_game.ci_low\endcsname{0}
\expandafter\gdef\csname val@ppo.stats.100.periscope_found.games\endcsname{33.789}
\expandafter\gdef\csname val@ppo.stats.100.periscope_found.games.ci_high\endcsname{36.742}
\expandafter\gdef\csname val@ppo.stats.100.periscope_found.games.ci_low\endcsname{30.957}
\expandafter\gdef\csname val@ppo.stats.100.periscope_found_meu.games\endcsname{15.527}
\expandafter\gdef\csname val@ppo.stats.100.periscope_found_meu.games.ci_high\endcsname{17.874}
\expandafter\gdef\csname val@ppo.stats.100.periscope_found_meu.games.ci_low\endcsname{13.438}
\expandafter\gdef\csname val@ppo.stats.100.periscope_kilo.first_round\endcsname{4.4858}
\expandafter\gdef\csname val@ppo.stats.100.periscope_kilo.per_game\endcsname{5.3311}
\expandafter\gdef\csname val@ppo.stats.100.periscope_kilo.per_game.ci_high\endcsname{5.4806}
\expandafter\gdef\csname val@ppo.stats.100.periscope_kilo.per_game.ci_low\endcsname{5.1815}
\expandafter\gdef\csname val@ppo.stats.100.rate.active_sonar_found\endcsname{9.6433}
\expandafter\gdef\csname val@ppo.stats.100.rate.active_sonar_found.ci_high\endcsname{10.278}
\expandafter\gdef\csname val@ppo.stats.100.rate.active_sonar_found.ci_low\endcsname{9.0442}
\expandafter\gdef\csname val@ppo.stats.100.rate.dip_sub_contact\endcsname{0.42804}
\expandafter\gdef\csname val@ppo.stats.100.rate.dip_sub_contact.ci_high\endcsname{0.63614}
\expandafter\gdef\csname val@ppo.stats.100.rate.dip_sub_contact.ci_low\endcsname{0.28782}
\expandafter\gdef\csname val@ppo.stats.100.rate.hit.cruise_missile\endcsname{0.15632}
\expandafter\gdef\csname val@ppo.stats.100.rate.hit.cruise_missile.ci_high\endcsname{0.32234}
\expandafter\gdef\csname val@ppo.stats.100.rate.hit.cruise_missile.ci_low\endcsname{0.075743}
\expandafter\gdef\csname val@ppo.stats.100.rate.hit.hovertac\endcsname{18.182}
\expandafter\gdef\csname val@ppo.stats.100.rate.hit.hovertac.ci_high\endcsname{47.698}
\expandafter\gdef\csname val@ppo.stats.100.rate.hit.hovertac.ci_low\endcsname{5.1368}
\expandafter\gdef\csname val@ppo.stats.100.rate.hit.infotac_merlin\endcsname{none}
\expandafter\gdef\csname val@ppo.stats.100.rate.hit.mtls\endcsname{18.881}
\expandafter\gdef\csname val@ppo.stats.100.rate.hit.mtls.ci_high\endcsname{26.077}
\expandafter\gdef\csname val@ppo.stats.100.rate.hit.mtls.ci_low\endcsname{13.313}
\expandafter\gdef\csname val@ppo.stats.100.rate.hit.stingray_wildcat\endcsname{0}
\expandafter\gdef\csname val@ppo.stats.100.rate.hit.stingray_wildcat.ci_high\endcsname{56.15}
\expandafter\gdef\csname val@ppo.stats.100.rate.hit.stingray_wildcat.ci_low\endcsname{\ensuremath{5.5511 \times 10^{-15}}}
\expandafter\gdef\csname val@ppo.stats.100.rate.hit.torpedo_akula\endcsname{0.57302}
\expandafter\gdef\csname val@ppo.stats.100.rate.hit.torpedo_akula.ci_high\endcsname{0.79585}
\expandafter\gdef\csname val@ppo.stats.100.rate.hit.torpedo_akula.ci_low\endcsname{0.41232}
\expandafter\gdef\csname val@ppo.stats.100.rate.hit.torpedo_kilo\endcsname{1.5534}
\expandafter\gdef\csname val@ppo.stats.100.rate.hit.torpedo_kilo.ci_high\endcsname{1.9428}
\expandafter\gdef\csname val@ppo.stats.100.rate.hit.torpedo_kilo.ci_low\endcsname{1.2411}
\expandafter\gdef\csname val@ppo.stats.100.rate.hovertac_share\endcsname{100}
\expandafter\gdef\csname val@ppo.stats.100.rate.hovertac_share.ci_high\endcsname{100}
\expandafter\gdef\csname val@ppo.stats.100.rate.hovertac_share.ci_low\endcsname{74.117}
\expandafter\gdef\csname val@ppo.stats.100.rate.lfas_sub_contact\endcsname{0}
\expandafter\gdef\csname val@ppo.stats.100.rate.lfas_sub_contact.ci_high\endcsname{0.070397}
\expandafter\gdef\csname val@ppo.stats.100.rate.lfas_sub_contact.ci_low\endcsname{0}
\expandafter\gdef\csname val@ppo.stats.100.rate.merlin_launch_success\endcsname{60.881}
\expandafter\gdef\csname val@ppo.stats.100.rate.merlin_launch_success.ci_high\endcsname{62.423}
\expandafter\gdef\csname val@ppo.stats.100.rate.merlin_launch_success.ci_low\endcsname{59.317}
\expandafter\gdef\csname val@ppo.stats.100.rate.periscope_found\endcsname{9.1592}
\expandafter\gdef\csname val@ppo.stats.100.rate.periscope_found.ci_high\endcsname{9.9534}
\expandafter\gdef\csname val@ppo.stats.100.rate.periscope_found.ci_low\endcsname{8.4225}
\expandafter\gdef\csname val@ppo.stats.100.rate.reclass_resolved\endcsname{55.556}
\expandafter\gdef\csname val@ppo.stats.100.rate.reclass_resolved.ci_high\endcsname{72.414}
\expandafter\gdef\csname val@ppo.stats.100.rate.reclass_resolved.ci_low\endcsname{37.313}
\expandafter\gdef\csname val@ppo.stats.100.rate.reclass_sub_share\endcsname{33.333}
\expandafter\gdef\csname val@ppo.stats.100.rate.reclass_sub_share.ci_high\endcsname{58.286}
\expandafter\gdef\csname val@ppo.stats.100.rate.reclass_sub_share.ci_low\endcsname{15.176}
\expandafter\gdef\csname val@ppo.stats.100.rate.riser_detection\endcsname{0.24514}
\expandafter\gdef\csname val@ppo.stats.100.rate.riser_detection.ci_high\endcsname{0.30376}
\expandafter\gdef\csname val@ppo.stats.100.rate.riser_detection.ci_low\endcsname{0.19781}
\expandafter\gdef\csname val@ppo.stats.100.rate.slameye_detection\endcsname{0.51362}
\expandafter\gdef\csname val@ppo.stats.100.rate.slameye_detection.ci_high\endcsname{0.76957}
\expandafter\gdef\csname val@ppo.stats.100.rate.slameye_detection.ci_low\endcsname{0.3425}
\expandafter\gdef\csname val@ppo.stats.100.rate.wildcat_launch_success\endcsname{61.56}
\expandafter\gdef\csname val@ppo.stats.100.rate.wildcat_launch_success.ci_high\endcsname{63.592}
\expandafter\gdef\csname val@ppo.stats.100.rate.wildcat_launch_success.ci_low\endcsname{59.487}
\expandafter\gdef\csname val@ppo.stats.100.reclass_contacts.per_game\endcsname{0.026367}
\expandafter\gdef\csname val@ppo.stats.100.reclass_contacts.per_game.ci_high\endcsname{0.036552}
\expandafter\gdef\csname val@ppo.stats.100.reclass_contacts.per_game.ci_low\endcsname{0.016182}
\expandafter\gdef\csname val@ppo.stats.100.reclass_dip.first_round\endcsname{12.769}
\expandafter\gdef\csname val@ppo.stats.100.reclass_dip.per_game\endcsname{0.026367}
\expandafter\gdef\csname val@ppo.stats.100.reclass_dip.per_game.ci_high\endcsname{0.036552}
\expandafter\gdef\csname val@ppo.stats.100.reclass_dip.per_game.ci_low\endcsname{0.016182}
\expandafter\gdef\csname val@ppo.stats.100.reclass_to_nonsub.per_game\endcsname{0.0097656}
\expandafter\gdef\csname val@ppo.stats.100.reclass_to_nonsub.per_game.ci_high\endcsname{0.015792}
\expandafter\gdef\csname val@ppo.stats.100.reclass_to_nonsub.per_game.ci_low\endcsname{0.0037396}
\expandafter\gdef\csname val@ppo.stats.100.reclass_to_sub.per_game\endcsname{0.0048828}
\expandafter\gdef\csname val@ppo.stats.100.reclass_to_sub.per_game.ci_high\endcsname{0.0091543}
\expandafter\gdef\csname val@ppo.stats.100.reclass_to_sub.per_game.ci_low\endcsname{\ensuremath{6.1129 \times 10^{-4}}}
\expandafter\gdef\csname val@ppo.stats.100.reclass_unresolved.per_game\endcsname{0.011719}
\expandafter\gdef\csname val@ppo.stats.100.reclass_unresolved.per_game.ci_high\endcsname{0.018313}
\expandafter\gdef\csname val@ppo.stats.100.reclass_unresolved.per_game.ci_low\endcsname{0.0051241}
\expandafter\gdef\csname val@ppo.stats.100.riser_detection.first_round\endcsname{14.509}
\expandafter\gdef\csname val@ppo.stats.100.riser_detection.per_game\endcsname{0.081055}
\expandafter\gdef\csname val@ppo.stats.100.riser_detection.per_game.ci_high\endcsname{0.1056}
\expandafter\gdef\csname val@ppo.stats.100.riser_detection.per_game.ci_low\endcsname{0.056511}
\expandafter\gdef\csname val@ppo.stats.100.slameye_detection.first_round\endcsname{10.955}
\expandafter\gdef\csname val@ppo.stats.100.slameye_detection.per_game\endcsname{0.022461}
\expandafter\gdef\csname val@ppo.stats.100.slameye_detection.per_game.ci_high\endcsname{0.031936}
\expandafter\gdef\csname val@ppo.stats.100.slameye_detection.per_game.ci_low\endcsname{0.012986}
\expandafter\gdef\csname val@ppo.stats.100.snort.first_round\endcsname{none}
\expandafter\gdef\csname val@ppo.stats.100.snort.per_game\endcsname{0}
\expandafter\gdef\csname val@ppo.stats.100.snort.per_game.ci_high\endcsname{0}
\expandafter\gdef\csname val@ppo.stats.100.snort.per_game.ci_low\endcsname{0}
\expandafter\gdef\csname val@ppo.stats.100.stingray_merlin.first_round\endcsname{12.5}
\expandafter\gdef\csname val@ppo.stats.100.stingray_merlin.per_game\endcsname{0.010742}
\expandafter\gdef\csname val@ppo.stats.100.stingray_merlin.per_game.ci_high\endcsname{0.017615}
\expandafter\gdef\csname val@ppo.stats.100.stingray_merlin.per_game.ci_low\endcsname{0.0038691}
\expandafter\gdef\csname val@ppo.stats.100.stingray_wildcat.first_round\endcsname{8.6667}
\expandafter\gdef\csname val@ppo.stats.100.stingray_wildcat.per_game\endcsname{0.0029297}
\expandafter\gdef\csname val@ppo.stats.100.stingray_wildcat.per_game.ci_high\endcsname{0.0062416}
\expandafter\gdef\csname val@ppo.stats.100.stingray_wildcat.per_game.ci_low\endcsname{0}
\expandafter\gdef\csname val@ppo.stats.100.torpedo_akula.first_round\endcsname{4.6949}
\expandafter\gdef\csname val@ppo.stats.100.torpedo_akula.per_game\endcsname{5.9648}
\expandafter\gdef\csname val@ppo.stats.100.torpedo_akula.per_game.ci_high\endcsname{6.1488}
\expandafter\gdef\csname val@ppo.stats.100.torpedo_akula.per_game.ci_low\endcsname{5.7809}
\expandafter\gdef\csname val@ppo.stats.100.torpedo_kilo.first_round\endcsname{5.326}
\expandafter\gdef\csname val@ppo.stats.100.torpedo_kilo.per_game\endcsname{4.7148}
\expandafter\gdef\csname val@ppo.stats.100.torpedo_kilo.per_game.ci_high\endcsname{4.8624}
\expandafter\gdef\csname val@ppo.stats.100.torpedo_kilo.per_game.ci_low\endcsname{4.5672}
\expandafter\gdef\csname val@ppo.stats.100.unfinished_games\endcsname{0}
\expandafter\gdef\csname val@ppo.stats.100.wildcat_launch.first_round\endcsname{4.6311}
\expandafter\gdef\csname val@ppo.stats.100.wildcat_launch.per_game\endcsname{1.2949}
\expandafter\gdef\csname val@ppo.stats.100.wildcat_launch.per_game.ci_high\endcsname{1.333}
\expandafter\gdef\csname val@ppo.stats.100.wildcat_launch.per_game.ci_low\endcsname{1.2569}
\expandafter\gdef\csname val@ppo.stats.100.wildcat_launch_attempt.first_round\endcsname{2.5859}
\expandafter\gdef\csname val@ppo.stats.100.wildcat_launch_attempt.per_game\endcsname{2.1035}
\expandafter\gdef\csname val@ppo.stats.100.wildcat_launch_attempt.per_game.ci_high\endcsname{2.1881}
\expandafter\gdef\csname val@ppo.stats.100.wildcat_launch_attempt.per_game.ci_low\endcsname{2.019}
\expandafter\gdef\csname val@ppo.stats.100.wildcat_lost.per_game\endcsname{0.91113}
\expandafter\gdef\csname val@ppo.stats.100.wildcat_lost.per_game.ci_high\endcsname{0.92857}
\expandafter\gdef\csname val@ppo.stats.100.wildcat_lost.per_game.ci_low\endcsname{0.8937}
\expandafter\gdef\csname val@ppo.stats.100.wsm.first_round\endcsname{1.4209}
\expandafter\gdef\csname val@ppo.stats.100.wsm.per_game\endcsname{16.36}
\expandafter\gdef\csname val@ppo.stats.100.wsm.per_game.ci_high\endcsname{16.523}
\expandafter\gdef\csname val@ppo.stats.100.wsm.per_game.ci_low\endcsname{16.198}
\expandafter\gdef\csname val@ppo.stats.200.active_sonar.first_round\endcsname{4.042}
\expandafter\gdef\csname val@ppo.stats.200.active_sonar.per_game\endcsname{9.5684}
\expandafter\gdef\csname val@ppo.stats.200.active_sonar.per_game.ci_high\endcsname{9.8127}
\expandafter\gdef\csname val@ppo.stats.200.active_sonar.per_game.ci_low\endcsname{9.324}
\expandafter\gdef\csname val@ppo.stats.200.active_sonar_akula.first_round\endcsname{5.0332}
\expandafter\gdef\csname val@ppo.stats.200.active_sonar_akula.per_game\endcsname{6.8203}
\expandafter\gdef\csname val@ppo.stats.200.active_sonar_akula.per_game.ci_high\endcsname{6.9991}
\expandafter\gdef\csname val@ppo.stats.200.active_sonar_akula.per_game.ci_low\endcsname{6.6415}
\expandafter\gdef\csname val@ppo.stats.200.active_sonar_found.games\endcsname{59.57}
\expandafter\gdef\csname val@ppo.stats.200.active_sonar_found.games.ci_high\endcsname{62.535}
\expandafter\gdef\csname val@ppo.stats.200.active_sonar_found.games.ci_low\endcsname{56.534}
\expandafter\gdef\csname val@ppo.stats.200.active_sonar_kilo.first_round\endcsname{9.2829}
\expandafter\gdef\csname val@ppo.stats.200.active_sonar_kilo.per_game\endcsname{2.748}
\expandafter\gdef\csname val@ppo.stats.200.active_sonar_kilo.per_game.ci_high\endcsname{2.8563}
\expandafter\gdef\csname val@ppo.stats.200.active_sonar_kilo.per_game.ci_low\endcsname{2.6398}
\expandafter\gdef\csname val@ppo.stats.200.cruise_missile.first_round\endcsname{6.2947}
\expandafter\gdef\csname val@ppo.stats.200.cruise_missile.per_game\endcsname{2.1074}
\expandafter\gdef\csname val@ppo.stats.200.cruise_missile.per_game.ci_high\endcsname{2.2054}
\expandafter\gdef\csname val@ppo.stats.200.cruise_missile.per_game.ci_low\endcsname{2.0095}
\expandafter\gdef\csname val@ppo.stats.200.dip.first_round\endcsname{7.7619}
\expandafter\gdef\csname val@ppo.stats.200.dip.per_game\endcsname{4.2119}
\expandafter\gdef\csname val@ppo.stats.200.dip.per_game.ci_high\endcsname{4.3743}
\expandafter\gdef\csname val@ppo.stats.200.dip.per_game.ci_low\endcsname{4.0495}
\expandafter\gdef\csname val@ppo.stats.200.dip_sub_contact.first_round\endcsname{20}
\expandafter\gdef\csname val@ppo.stats.200.dip_sub_contact.per_game\endcsname{0.0087891}
\expandafter\gdef\csname val@ppo.stats.200.dip_sub_contact.per_game.ci_high\endcsname{0.015117}
\expandafter\gdef\csname val@ppo.stats.200.dip_sub_contact.per_game.ci_low\endcsname{0.0024607}
\expandafter\gdef\csname val@ppo.stats.200.finished_games\endcsname{1024}
\expandafter\gdef\csname val@ppo.stats.200.game.blue_win\endcsname{91.699}
\expandafter\gdef\csname val@ppo.stats.200.game.blue_win.ci_high\endcsname{93.237}
\expandafter\gdef\csname val@ppo.stats.200.game.blue_win.ci_low\endcsname{89.85}
\expandafter\gdef\csname val@ppo.stats.200.game.blue_win_all_subs_sunk\endcsname{0}
\expandafter\gdef\csname val@ppo.stats.200.game.blue_win_all_subs_sunk.ci_high\endcsname{0.37374}
\expandafter\gdef\csname val@ppo.stats.200.game.blue_win_all_subs_sunk.ci_low\endcsname{0}
\expandafter\gdef\csname val@ppo.stats.200.game.goal_out_of_time\endcsname{0.48828}
\expandafter\gdef\csname val@ppo.stats.200.game.goal_out_of_time.ci_high\endcsname{1.1379}
\expandafter\gdef\csname val@ppo.stats.200.game.goal_out_of_time.ci_low\endcsname{0.20874}
\expandafter\gdef\csname val@ppo.stats.200.game.meu_eliminated\endcsname{7.8125}
\expandafter\gdef\csname val@ppo.stats.200.game.meu_eliminated.ci_high\endcsname{9.6184}
\expandafter\gdef\csname val@ppo.stats.200.game.meu_eliminated.ci_low\endcsname{6.322}
\expandafter\gdef\csname val@ppo.stats.200.game.rounds\endcsname{21.19}
\expandafter\gdef\csname val@ppo.stats.200.game.rounds.ci_high\endcsname{21.279}
\expandafter\gdef\csname val@ppo.stats.200.game.rounds.ci_low\endcsname{21.102}
\expandafter\gdef\csname val@ppo.stats.200.hovertac.first_round\endcsname{11.6}
\expandafter\gdef\csname val@ppo.stats.200.hovertac.per_game\endcsname{0.0068359}
\expandafter\gdef\csname val@ppo.stats.200.hovertac.per_game.ci_high\endcsname{0.013173}
\expandafter\gdef\csname val@ppo.stats.200.hovertac.per_game.ci_low\endcsname{\ensuremath{4.9855 \times 10^{-4}}}
\expandafter\gdef\csname val@ppo.stats.200.infotac_merlin.first_round\endcsname{none}
\expandafter\gdef\csname val@ppo.stats.200.infotac_merlin.per_game\endcsname{0}
\expandafter\gdef\csname val@ppo.stats.200.infotac_merlin.per_game.ci_high\endcsname{0}
\expandafter\gdef\csname val@ppo.stats.200.infotac_merlin.per_game.ci_low\endcsname{0}
\expandafter\gdef\csname val@ppo.stats.200.kill.akula.probability\endcsname{0}
\expandafter\gdef\csname val@ppo.stats.200.kill.akula.probability.ci_high\endcsname{0.37374}
\expandafter\gdef\csname val@ppo.stats.200.kill.akula.probability.ci_low\endcsname{0}
\expandafter\gdef\csname val@ppo.stats.200.kill.frigate.per_game\endcsname{0}
\expandafter\gdef\csname val@ppo.stats.200.kill.frigate.per_game.ci_high\endcsname{0}
\expandafter\gdef\csname val@ppo.stats.200.kill.frigate.per_game.ci_low\endcsname{0}
\expandafter\gdef\csname val@ppo.stats.200.kill.kilo.probability\endcsname{0}
\expandafter\gdef\csname val@ppo.stats.200.kill.kilo.probability.ci_high\endcsname{0.37374}
\expandafter\gdef\csname val@ppo.stats.200.kill.kilo.probability.ci_low\endcsname{0}
\expandafter\gdef\csname val@ppo.stats.200.kill.merchant.per_game\endcsname{0.11621}
\expandafter\gdef\csname val@ppo.stats.200.kill.merchant.per_game.ci_high\endcsname{0.13585}
\expandafter\gdef\csname val@ppo.stats.200.kill.merchant.per_game.ci_low\endcsname{0.096572}
\expandafter\gdef\csname val@ppo.stats.200.kill.nonsub.per_game\endcsname{0.038086}
\expandafter\gdef\csname val@ppo.stats.200.kill.nonsub.per_game.ci_high\endcsname{0.050124}
\expandafter\gdef\csname val@ppo.stats.200.kill.nonsub.per_game.ci_low\endcsname{0.026048}
\expandafter\gdef\csname val@ppo.stats.200.kill.wave.per_game\endcsname{0.078125}
\expandafter\gdef\csname val@ppo.stats.200.kill.wave.per_game.ci_high\endcsname{0.09457}
\expandafter\gdef\csname val@ppo.stats.200.kill.wave.per_game.ci_low\endcsname{0.06168}
\expandafter\gdef\csname val@ppo.stats.200.kills.cruise_missile.frigate\endcsname{0}
\expandafter\gdef\csname val@ppo.stats.200.kills.cruise_missile.frigate.ci_high\endcsname{0}
\expandafter\gdef\csname val@ppo.stats.200.kills.cruise_missile.frigate.ci_low\endcsname{0}
\expandafter\gdef\csname val@ppo.stats.200.kills.cruise_missile.merchant\endcsname{0}
\expandafter\gdef\csname val@ppo.stats.200.kills.cruise_missile.merchant.ci_high\endcsname{0}
\expandafter\gdef\csname val@ppo.stats.200.kills.cruise_missile.merchant.ci_low\endcsname{0}
\expandafter\gdef\csname val@ppo.stats.200.kills.cruise_missile.wave\endcsname{0}
\expandafter\gdef\csname val@ppo.stats.200.kills.cruise_missile.wave.ci_high\endcsname{0}
\expandafter\gdef\csname val@ppo.stats.200.kills.cruise_missile.wave.ci_low\endcsname{0}
\expandafter\gdef\csname val@ppo.stats.200.kills.hovertac.akula\endcsname{0}
\expandafter\gdef\csname val@ppo.stats.200.kills.hovertac.akula.ci_high\endcsname{0}
\expandafter\gdef\csname val@ppo.stats.200.kills.hovertac.akula.ci_low\endcsname{0}
\expandafter\gdef\csname val@ppo.stats.200.kills.hovertac.kilo\endcsname{0}
\expandafter\gdef\csname val@ppo.stats.200.kills.hovertac.kilo.ci_high\endcsname{0}
\expandafter\gdef\csname val@ppo.stats.200.kills.hovertac.kilo.ci_low\endcsname{0}
\expandafter\gdef\csname val@ppo.stats.200.kills.hovertac.nonsub\endcsname{\ensuremath{9.7656 \times 10^{-4}}}
\expandafter\gdef\csname val@ppo.stats.200.kills.hovertac.nonsub.ci_high\endcsname{0.0028906}
\expandafter\gdef\csname val@ppo.stats.200.kills.hovertac.nonsub.ci_low\endcsname{0}
\expandafter\gdef\csname val@ppo.stats.200.kills.infotac_merlin.akula\endcsname{0}
\expandafter\gdef\csname val@ppo.stats.200.kills.infotac_merlin.akula.ci_high\endcsname{0}
\expandafter\gdef\csname val@ppo.stats.200.kills.infotac_merlin.akula.ci_low\endcsname{0}
\expandafter\gdef\csname val@ppo.stats.200.kills.infotac_merlin.kilo\endcsname{0}
\expandafter\gdef\csname val@ppo.stats.200.kills.infotac_merlin.kilo.ci_high\endcsname{0}
\expandafter\gdef\csname val@ppo.stats.200.kills.infotac_merlin.kilo.ci_low\endcsname{0}
\expandafter\gdef\csname val@ppo.stats.200.kills.infotac_merlin.nonsub\endcsname{0}
\expandafter\gdef\csname val@ppo.stats.200.kills.infotac_merlin.nonsub.ci_high\endcsname{0}
\expandafter\gdef\csname val@ppo.stats.200.kills.infotac_merlin.nonsub.ci_low\endcsname{0}
\expandafter\gdef\csname val@ppo.stats.200.kills.mtls.akula\endcsname{0}
\expandafter\gdef\csname val@ppo.stats.200.kills.mtls.akula.ci_high\endcsname{0}
\expandafter\gdef\csname val@ppo.stats.200.kills.mtls.akula.ci_low\endcsname{0}
\expandafter\gdef\csname val@ppo.stats.200.kills.mtls.kilo\endcsname{0}
\expandafter\gdef\csname val@ppo.stats.200.kills.mtls.kilo.ci_high\endcsname{0}
\expandafter\gdef\csname val@ppo.stats.200.kills.mtls.kilo.ci_low\endcsname{0}
\expandafter\gdef\csname val@ppo.stats.200.kills.mtls.nonsub\endcsname{0.036133}
\expandafter\gdef\csname val@ppo.stats.200.kills.mtls.nonsub.ci_high\endcsname{0.047885}
\expandafter\gdef\csname val@ppo.stats.200.kills.mtls.nonsub.ci_low\endcsname{0.024381}
\expandafter\gdef\csname val@ppo.stats.200.kills.stingray_wildcat.akula\endcsname{0}
\expandafter\gdef\csname val@ppo.stats.200.kills.stingray_wildcat.akula.ci_high\endcsname{0}
\expandafter\gdef\csname val@ppo.stats.200.kills.stingray_wildcat.akula.ci_low\endcsname{0}
\expandafter\gdef\csname val@ppo.stats.200.kills.stingray_wildcat.kilo\endcsname{0}
\expandafter\gdef\csname val@ppo.stats.200.kills.stingray_wildcat.kilo.ci_high\endcsname{0}
\expandafter\gdef\csname val@ppo.stats.200.kills.stingray_wildcat.kilo.ci_low\endcsname{0}
\expandafter\gdef\csname val@ppo.stats.200.kills.stingray_wildcat.nonsub\endcsname{\ensuremath{9.7656 \times 10^{-4}}}
\expandafter\gdef\csname val@ppo.stats.200.kills.stingray_wildcat.nonsub.ci_high\endcsname{0.0028906}
\expandafter\gdef\csname val@ppo.stats.200.kills.stingray_wildcat.nonsub.ci_low\endcsname{0}
\expandafter\gdef\csname val@ppo.stats.200.kills.torpedo_akula.frigate\endcsname{0}
\expandafter\gdef\csname val@ppo.stats.200.kills.torpedo_akula.frigate.ci_high\endcsname{0}
\expandafter\gdef\csname val@ppo.stats.200.kills.torpedo_akula.frigate.ci_low\endcsname{0}
\expandafter\gdef\csname val@ppo.stats.200.kills.torpedo_akula.merchant\endcsname{0.051758}
\expandafter\gdef\csname val@ppo.stats.200.kills.torpedo_akula.merchant.ci_high\endcsname{0.065333}
\expandafter\gdef\csname val@ppo.stats.200.kills.torpedo_akula.merchant.ci_low\endcsname{0.038182}
\expandafter\gdef\csname val@ppo.stats.200.kills.torpedo_akula.wave\endcsname{0.039062}
\expandafter\gdef\csname val@ppo.stats.200.kills.torpedo_akula.wave.ci_high\endcsname{0.050935}
\expandafter\gdef\csname val@ppo.stats.200.kills.torpedo_akula.wave.ci_low\endcsname{0.02719}
\expandafter\gdef\csname val@ppo.stats.200.kills.torpedo_kilo.frigate\endcsname{0}
\expandafter\gdef\csname val@ppo.stats.200.kills.torpedo_kilo.frigate.ci_high\endcsname{0}
\expandafter\gdef\csname val@ppo.stats.200.kills.torpedo_kilo.frigate.ci_low\endcsname{0}
\expandafter\gdef\csname val@ppo.stats.200.kills.torpedo_kilo.merchant\endcsname{0.064453}
\expandafter\gdef\csname val@ppo.stats.200.kills.torpedo_kilo.merchant.ci_high\endcsname{0.079501}
\expandafter\gdef\csname val@ppo.stats.200.kills.torpedo_kilo.merchant.ci_low\endcsname{0.049406}
\expandafter\gdef\csname val@ppo.stats.200.kills.torpedo_kilo.wave\endcsname{0.039062}
\expandafter\gdef\csname val@ppo.stats.200.kills.torpedo_kilo.wave.ci_high\endcsname{0.050935}
\expandafter\gdef\csname val@ppo.stats.200.kills.torpedo_kilo.wave.ci_low\endcsname{0.02719}
\expandafter\gdef\csname val@ppo.stats.200.lfas.first_round\endcsname{5.9479}
\expandafter\gdef\csname val@ppo.stats.200.lfas.per_game\endcsname{4.7285}
\expandafter\gdef\csname val@ppo.stats.200.lfas.per_game.ci_high\endcsname{4.8524}
\expandafter\gdef\csname val@ppo.stats.200.lfas.per_game.ci_low\endcsname{4.6046}
\expandafter\gdef\csname val@ppo.stats.200.lfas_sub_contact.first_round\endcsname{none}
\expandafter\gdef\csname val@ppo.stats.200.lfas_sub_contact.per_game\endcsname{0}
\expandafter\gdef\csname val@ppo.stats.200.lfas_sub_contact.per_game.ci_high\endcsname{0}
\expandafter\gdef\csname val@ppo.stats.200.lfas_sub_contact.per_game.ci_low\endcsname{0}
\expandafter\gdef\csname val@ppo.stats.200.mast_exposure.first_round\endcsname{1.3018}
\expandafter\gdef\csname val@ppo.stats.200.mast_exposure.per_game\endcsname{25.077}
\expandafter\gdef\csname val@ppo.stats.200.mast_exposure.per_game.ci_high\endcsname{25.468}
\expandafter\gdef\csname val@ppo.stats.200.mast_exposure.per_game.ci_low\endcsname{24.687}
\expandafter\gdef\csname val@ppo.stats.200.merlin_launch.first_round\endcsname{4.217}
\expandafter\gdef\csname val@ppo.stats.200.merlin_launch.per_game\endcsname{2.3125}
\expandafter\gdef\csname val@ppo.stats.200.merlin_launch.per_game.ci_high\endcsname{2.3581}
\expandafter\gdef\csname val@ppo.stats.200.merlin_launch.per_game.ci_low\endcsname{2.2669}
\expandafter\gdef\csname val@ppo.stats.200.merlin_launch_attempt.first_round\endcsname{2.8564}
\expandafter\gdef\csname val@ppo.stats.200.merlin_launch_attempt.per_game\endcsname{3.7383}
\expandafter\gdef\csname val@ppo.stats.200.merlin_launch_attempt.per_game.ci_high\endcsname{3.8341}
\expandafter\gdef\csname val@ppo.stats.200.merlin_launch_attempt.per_game.ci_low\endcsname{3.6424}
\expandafter\gdef\csname val@ppo.stats.200.merlin_lost.per_game\endcsname{1.5264}
\expandafter\gdef\csname val@ppo.stats.200.merlin_lost.per_game.ci_high\endcsname{1.5634}
\expandafter\gdef\csname val@ppo.stats.200.merlin_lost.per_game.ci_low\endcsname{1.4894}
\expandafter\gdef\csname val@ppo.stats.200.mtls.first_round\endcsname{12.5}
\expandafter\gdef\csname val@ppo.stats.200.mtls.per_game\endcsname{0.11719}
\expandafter\gdef\csname val@ppo.stats.200.mtls.per_game.ci_high\endcsname{0.14572}
\expandafter\gdef\csname val@ppo.stats.200.mtls.per_game.ci_low\endcsname{0.088659}
\expandafter\gdef\csname val@ppo.stats.200.periscope.first_round\endcsname{3.5392}
\expandafter\gdef\csname val@ppo.stats.200.periscope.per_game\endcsname{7.248}
\expandafter\gdef\csname val@ppo.stats.200.periscope.per_game.ci_high\endcsname{7.4307}
\expandafter\gdef\csname val@ppo.stats.200.periscope.per_game.ci_low\endcsname{7.0654}
\expandafter\gdef\csname val@ppo.stats.200.periscope_akula.first_round\endcsname{none}
\expandafter\gdef\csname val@ppo.stats.200.periscope_akula.per_game\endcsname{0}
\expandafter\gdef\csname val@ppo.stats.200.periscope_akula.per_game.ci_high\endcsname{0}
\expandafter\gdef\csname val@ppo.stats.200.periscope_akula.per_game.ci_low\endcsname{0}
\expandafter\gdef\csname val@ppo.stats.200.periscope_found.games\endcsname{35.84}
\expandafter\gdef\csname val@ppo.stats.200.periscope_found.games.ci_high\endcsname{38.825}
\expandafter\gdef\csname val@ppo.stats.200.periscope_found.games.ci_low\endcsname{32.961}
\expandafter\gdef\csname val@ppo.stats.200.periscope_found_meu.games\endcsname{14.453}
\expandafter\gdef\csname val@ppo.stats.200.periscope_found_meu.games.ci_high\endcsname{16.74}
\expandafter\gdef\csname val@ppo.stats.200.periscope_found_meu.games.ci_low\endcsname{12.432}
\expandafter\gdef\csname val@ppo.stats.200.periscope_kilo.first_round\endcsname{3.5392}
\expandafter\gdef\csname val@ppo.stats.200.periscope_kilo.per_game\endcsname{7.248}
\expandafter\gdef\csname val@ppo.stats.200.periscope_kilo.per_game.ci_high\endcsname{7.4307}
\expandafter\gdef\csname val@ppo.stats.200.periscope_kilo.per_game.ci_low\endcsname{7.0654}
\expandafter\gdef\csname val@ppo.stats.200.rate.active_sonar_found\endcsname{13.421}
\expandafter\gdef\csname val@ppo.stats.200.rate.active_sonar_found.ci_high\endcsname{14.11}
\expandafter\gdef\csname val@ppo.stats.200.rate.active_sonar_found.ci_low\endcsname{12.76}
\expandafter\gdef\csname val@ppo.stats.200.rate.dip_sub_contact\endcsname{0.20867}
\expandafter\gdef\csname val@ppo.stats.200.rate.dip_sub_contact.ci_high\endcsname{0.39614}
\expandafter\gdef\csname val@ppo.stats.200.rate.dip_sub_contact.ci_low\endcsname{0.10982}
\expandafter\gdef\csname val@ppo.stats.200.rate.hit.cruise_missile\endcsname{0.13902}
\expandafter\gdef\csname val@ppo.stats.200.rate.hit.cruise_missile.ci_high\endcsname{0.40795}
\expandafter\gdef\csname val@ppo.stats.200.rate.hit.cruise_missile.ci_low\endcsname{0.04729}
\expandafter\gdef\csname val@ppo.stats.200.rate.hit.hovertac\endcsname{14.286}
\expandafter\gdef\csname val@ppo.stats.200.rate.hit.hovertac.ci_high\endcsname{51.313}
\expandafter\gdef\csname val@ppo.stats.200.rate.hit.hovertac.ci_low\endcsname{2.568}
\expandafter\gdef\csname val@ppo.stats.200.rate.hit.infotac_merlin\endcsname{none}
\expandafter\gdef\csname val@ppo.stats.200.rate.hit.mtls\endcsname{30.833}
\expandafter\gdef\csname val@ppo.stats.200.rate.hit.mtls.ci_high\endcsname{39.583}
\expandafter\gdef\csname val@ppo.stats.200.rate.hit.mtls.ci_low\endcsname{23.273}
\expandafter\gdef\csname val@ppo.stats.200.rate.hit.stingray_wildcat\endcsname{14.286}
\expandafter\gdef\csname val@ppo.stats.200.rate.hit.stingray_wildcat.ci_high\endcsname{51.313}
\expandafter\gdef\csname val@ppo.stats.200.rate.hit.stingray_wildcat.ci_low\endcsname{2.568}
\expandafter\gdef\csname val@ppo.stats.200.rate.hit.torpedo_akula\endcsname{1.0578}
\expandafter\gdef\csname val@ppo.stats.200.rate.hit.torpedo_akula.ci_high\endcsname{1.294}
\expandafter\gdef\csname val@ppo.stats.200.rate.hit.torpedo_akula.ci_low\endcsname{0.86429}
\expandafter\gdef\csname val@ppo.stats.200.rate.hit.torpedo_kilo\endcsname{3.4823}
\expandafter\gdef\csname val@ppo.stats.200.rate.hit.torpedo_kilo.ci_high\endcsname{4.1944}
\expandafter\gdef\csname val@ppo.stats.200.rate.hit.torpedo_kilo.ci_low\endcsname{2.8874}
\expandafter\gdef\csname val@ppo.stats.200.rate.hovertac_share\endcsname{100}
\expandafter\gdef\csname val@ppo.stats.200.rate.hovertac_share.ci_high\endcsname{100}
\expandafter\gdef\csname val@ppo.stats.200.rate.hovertac_share.ci_low\endcsname{64.567}
\expandafter\gdef\csname val@ppo.stats.200.rate.lfas_sub_contact\endcsname{0}
\expandafter\gdef\csname val@ppo.stats.200.rate.lfas_sub_contact.ci_high\endcsname{0.079273}
\expandafter\gdef\csname val@ppo.stats.200.rate.lfas_sub_contact.ci_low\endcsname{0}
\expandafter\gdef\csname val@ppo.stats.200.rate.merlin_launch_success\endcsname{61.86}
\expandafter\gdef\csname val@ppo.stats.200.rate.merlin_launch_success.ci_high\endcsname{63.386}
\expandafter\gdef\csname val@ppo.stats.200.rate.merlin_launch_success.ci_low\endcsname{60.31}
\expandafter\gdef\csname val@ppo.stats.200.rate.periscope_found\endcsname{8.2053}
\expandafter\gdef\csname val@ppo.stats.200.rate.periscope_found.ci_high\endcsname{8.8515}
\expandafter\gdef\csname val@ppo.stats.200.rate.periscope_found.ci_low\endcsname{7.6024}
\expandafter\gdef\csname val@ppo.stats.200.rate.reclass_resolved\endcsname{90}
\expandafter\gdef\csname val@ppo.stats.200.rate.reclass_resolved.ci_high\endcsname{98.212}
\expandafter\gdef\csname val@ppo.stats.200.rate.reclass_resolved.ci_low\endcsname{59.585}
\expandafter\gdef\csname val@ppo.stats.200.rate.reclass_sub_share\endcsname{0}
\expandafter\gdef\csname val@ppo.stats.200.rate.reclass_sub_share.ci_high\endcsname{29.915}
\expandafter\gdef\csname val@ppo.stats.200.rate.reclass_sub_share.ci_low\endcsname{0}
\expandafter\gdef\csname val@ppo.stats.200.rate.riser_detection\endcsname{0.25702}
\expandafter\gdef\csname val@ppo.stats.200.rate.riser_detection.ci_high\endcsname{0.32683}
\expandafter\gdef\csname val@ppo.stats.200.rate.riser_detection.ci_low\endcsname{0.20209}
\expandafter\gdef\csname val@ppo.stats.200.rate.slameye_detection\endcsname{0.32437}
\expandafter\gdef\csname val@ppo.stats.200.rate.slameye_detection.ci_high\endcsname{0.66807}
\expandafter\gdef\csname val@ppo.stats.200.rate.slameye_detection.ci_low\endcsname{0.15722}
\expandafter\gdef\csname val@ppo.stats.200.rate.wildcat_launch_success\endcsname{62.61}
\expandafter\gdef\csname val@ppo.stats.200.rate.wildcat_launch_success.ci_high\endcsname{64.685}
\expandafter\gdef\csname val@ppo.stats.200.rate.wildcat_launch_success.ci_low\endcsname{60.488}
\expandafter\gdef\csname val@ppo.stats.200.reclass_contacts.per_game\endcsname{0.0097656}
\expandafter\gdef\csname val@ppo.stats.200.reclass_contacts.per_game.ci_high\endcsname{0.015792}
\expandafter\gdef\csname val@ppo.stats.200.reclass_contacts.per_game.ci_low\endcsname{0.0037396}
\expandafter\gdef\csname val@ppo.stats.200.reclass_dip.first_round\endcsname{11.7}
\expandafter\gdef\csname val@ppo.stats.200.reclass_dip.per_game\endcsname{0.0097656}
\expandafter\gdef\csname val@ppo.stats.200.reclass_dip.per_game.ci_high\endcsname{0.015792}
\expandafter\gdef\csname val@ppo.stats.200.reclass_dip.per_game.ci_low\endcsname{0.0037396}
\expandafter\gdef\csname val@ppo.stats.200.reclass_to_nonsub.per_game\endcsname{0.0087891}
\expandafter\gdef\csname val@ppo.stats.200.reclass_to_nonsub.per_game.ci_high\endcsname{0.014509}
\expandafter\gdef\csname val@ppo.stats.200.reclass_to_nonsub.per_game.ci_low\endcsname{0.0030695}
\expandafter\gdef\csname val@ppo.stats.200.reclass_to_sub.per_game\endcsname{0}
\expandafter\gdef\csname val@ppo.stats.200.reclass_to_sub.per_game.ci_high\endcsname{0}
\expandafter\gdef\csname val@ppo.stats.200.reclass_to_sub.per_game.ci_low\endcsname{0}
\expandafter\gdef\csname val@ppo.stats.200.reclass_unresolved.per_game\endcsname{\ensuremath{9.7656 \times 10^{-4}}}
\expandafter\gdef\csname val@ppo.stats.200.reclass_unresolved.per_game.ci_high\endcsname{0.0028906}
\expandafter\gdef\csname val@ppo.stats.200.reclass_unresolved.per_game.ci_low\endcsname{0}
\expandafter\gdef\csname val@ppo.stats.200.riser_detection.first_round\endcsname{15.725}
\expandafter\gdef\csname val@ppo.stats.200.riser_detection.per_game\endcsname{0.064453}
\expandafter\gdef\csname val@ppo.stats.200.riser_detection.per_game.ci_high\endcsname{0.083958}
\expandafter\gdef\csname val@ppo.stats.200.riser_detection.per_game.ci_low\endcsname{0.044948}
\expandafter\gdef\csname val@ppo.stats.200.slameye_detection.first_round\endcsname{10.143}
\expandafter\gdef\csname val@ppo.stats.200.slameye_detection.per_game\endcsname{0.0068359}
\expandafter\gdef\csname val@ppo.stats.200.slameye_detection.per_game.ci_high\endcsname{0.011885}
\expandafter\gdef\csname val@ppo.stats.200.slameye_detection.per_game.ci_low\endcsname{0.0017868}
\expandafter\gdef\csname val@ppo.stats.200.snort.first_round\endcsname{none}
\expandafter\gdef\csname val@ppo.stats.200.snort.per_game\endcsname{0}
\expandafter\gdef\csname val@ppo.stats.200.snort.per_game.ci_high\endcsname{0}
\expandafter\gdef\csname val@ppo.stats.200.snort.per_game.ci_low\endcsname{0}
\expandafter\gdef\csname val@ppo.stats.200.stingray_merlin.first_round\endcsname{11.6}
\expandafter\gdef\csname val@ppo.stats.200.stingray_merlin.per_game\endcsname{0.0068359}
\expandafter\gdef\csname val@ppo.stats.200.stingray_merlin.per_game.ci_high\endcsname{0.013173}
\expandafter\gdef\csname val@ppo.stats.200.stingray_merlin.per_game.ci_low\endcsname{\ensuremath{4.9855 \times 10^{-4}}}
\expandafter\gdef\csname val@ppo.stats.200.stingray_wildcat.first_round\endcsname{6}
\expandafter\gdef\csname val@ppo.stats.200.stingray_wildcat.per_game\endcsname{0.0068359}
\expandafter\gdef\csname val@ppo.stats.200.stingray_wildcat.per_game.ci_high\endcsname{0.013173}
\expandafter\gdef\csname val@ppo.stats.200.stingray_wildcat.per_game.ci_low\endcsname{\ensuremath{4.9855 \times 10^{-4}}}
\expandafter\gdef\csname val@ppo.stats.200.torpedo_akula.first_round\endcsname{3.6276}
\expandafter\gdef\csname val@ppo.stats.200.torpedo_akula.per_game\endcsname{8.5859}
\expandafter\gdef\csname val@ppo.stats.200.torpedo_akula.per_game.ci_high\endcsname{8.7695}
\expandafter\gdef\csname val@ppo.stats.200.torpedo_akula.per_game.ci_low\endcsname{8.4024}
\expandafter\gdef\csname val@ppo.stats.200.torpedo_kilo.first_round\endcsname{9.6862}
\expandafter\gdef\csname val@ppo.stats.200.torpedo_kilo.per_game\endcsname{2.9727}
\expandafter\gdef\csname val@ppo.stats.200.torpedo_kilo.per_game.ci_high\endcsname{3.0889}
\expandafter\gdef\csname val@ppo.stats.200.torpedo_kilo.per_game.ci_low\endcsname{2.8564}
\expandafter\gdef\csname val@ppo.stats.200.unfinished_games\endcsname{0}
\expandafter\gdef\csname val@ppo.stats.200.wildcat_launch.first_round\endcsname{5.2933}
\expandafter\gdef\csname val@ppo.stats.200.wildcat_launch.per_game\endcsname{1.2461}
\expandafter\gdef\csname val@ppo.stats.200.wildcat_launch.per_game.ci_high\endcsname{1.2799}
\expandafter\gdef\csname val@ppo.stats.200.wildcat_launch.per_game.ci_low\endcsname{1.2123}
\expandafter\gdef\csname val@ppo.stats.200.wildcat_launch_attempt.first_round\endcsname{3.0732}
\expandafter\gdef\csname val@ppo.stats.200.wildcat_launch_attempt.per_game\endcsname{1.9902}
\expandafter\gdef\csname val@ppo.stats.200.wildcat_launch_attempt.per_game.ci_high\endcsname{2.0677}
\expandafter\gdef\csname val@ppo.stats.200.wildcat_launch_attempt.per_game.ci_low\endcsname{1.9128}
\expandafter\gdef\csname val@ppo.stats.200.wildcat_lost.per_game\endcsname{0.87891}
\expandafter\gdef\csname val@ppo.stats.200.wildcat_lost.per_game.ci_high\endcsname{0.8989}
\expandafter\gdef\csname val@ppo.stats.200.wildcat_lost.per_game.ci_low\endcsname{0.85891}
\expandafter\gdef\csname val@ppo.stats.200.wsm.first_round\endcsname{1.7822}
\expandafter\gdef\csname val@ppo.stats.200.wsm.per_game\endcsname{11.738}
\expandafter\gdef\csname val@ppo.stats.200.wsm.per_game.ci_high\endcsname{11.949}
\expandafter\gdef\csname val@ppo.stats.200.wsm.per_game.ci_low\endcsname{11.528}
\expandafter\gdef\csname val@ppo.stats.2000.active_sonar.first_round\endcsname{5.4404}
\expandafter\gdef\csname val@ppo.stats.2000.active_sonar.per_game\endcsname{9.0137}
\expandafter\gdef\csname val@ppo.stats.2000.active_sonar.per_game.ci_high\endcsname{9.1881}
\expandafter\gdef\csname val@ppo.stats.2000.active_sonar.per_game.ci_low\endcsname{8.8392}
\expandafter\gdef\csname val@ppo.stats.2000.active_sonar_akula.first_round\endcsname{8.7439}
\expandafter\gdef\csname val@ppo.stats.2000.active_sonar_akula.per_game\endcsname{5.1846}
\expandafter\gdef\csname val@ppo.stats.2000.active_sonar_akula.per_game.ci_high\endcsname{5.2855}
\expandafter\gdef\csname val@ppo.stats.2000.active_sonar_akula.per_game.ci_low\endcsname{5.0836}
\expandafter\gdef\csname val@ppo.stats.2000.active_sonar_found.games\endcsname{79.297}
\expandafter\gdef\csname val@ppo.stats.2000.active_sonar_found.games.ci_high\endcsname{81.667}
\expandafter\gdef\csname val@ppo.stats.2000.active_sonar_found.games.ci_low\endcsname{76.708}
\expandafter\gdef\csname val@ppo.stats.2000.active_sonar_kilo.first_round\endcsname{7.9751}
\expandafter\gdef\csname val@ppo.stats.2000.active_sonar_kilo.per_game\endcsname{3.8291}
\expandafter\gdef\csname val@ppo.stats.2000.active_sonar_kilo.per_game.ci_high\endcsname{3.9315}
\expandafter\gdef\csname val@ppo.stats.2000.active_sonar_kilo.per_game.ci_low\endcsname{3.7267}
\expandafter\gdef\csname val@ppo.stats.2000.cruise_missile.first_round\endcsname{8.3249}
\expandafter\gdef\csname val@ppo.stats.2000.cruise_missile.per_game\endcsname{5.707}
\expandafter\gdef\csname val@ppo.stats.2000.cruise_missile.per_game.ci_high\endcsname{5.9097}
\expandafter\gdef\csname val@ppo.stats.2000.cruise_missile.per_game.ci_low\endcsname{5.5043}
\expandafter\gdef\csname val@ppo.stats.2000.dip.first_round\endcsname{8.7034}
\expandafter\gdef\csname val@ppo.stats.2000.dip.per_game\endcsname{1.6816}
\expandafter\gdef\csname val@ppo.stats.2000.dip.per_game.ci_high\endcsname{1.779}
\expandafter\gdef\csname val@ppo.stats.2000.dip.per_game.ci_low\endcsname{1.5843}
\expandafter\gdef\csname val@ppo.stats.2000.dip_sub_contact.first_round\endcsname{none}
\expandafter\gdef\csname val@ppo.stats.2000.dip_sub_contact.per_game\endcsname{0}
\expandafter\gdef\csname val@ppo.stats.2000.dip_sub_contact.per_game.ci_high\endcsname{0}
\expandafter\gdef\csname val@ppo.stats.2000.dip_sub_contact.per_game.ci_low\endcsname{0}
\expandafter\gdef\csname val@ppo.stats.2000.finished_games\endcsname{1024}
\expandafter\gdef\csname val@ppo.stats.2000.game.blue_win\endcsname{82.227}
\expandafter\gdef\csname val@ppo.stats.2000.game.blue_win.ci_high\endcsname{84.446}
\expandafter\gdef\csname val@ppo.stats.2000.game.blue_win.ci_low\endcsname{79.766}
\expandafter\gdef\csname val@ppo.stats.2000.game.blue_win_all_subs_sunk\endcsname{0}
\expandafter\gdef\csname val@ppo.stats.2000.game.blue_win_all_subs_sunk.ci_high\endcsname{0.37374}
\expandafter\gdef\csname val@ppo.stats.2000.game.blue_win_all_subs_sunk.ci_low\endcsname{0}
\expandafter\gdef\csname val@ppo.stats.2000.game.goal_out_of_time\endcsname{0.87891}
\expandafter\gdef\csname val@ppo.stats.2000.game.goal_out_of_time.ci_high\endcsname{1.6619}
\expandafter\gdef\csname val@ppo.stats.2000.game.goal_out_of_time.ci_low\endcsname{0.46308}
\expandafter\gdef\csname val@ppo.stats.2000.game.meu_eliminated\endcsname{16.895}
\expandafter\gdef\csname val@ppo.stats.2000.game.meu_eliminated.ci_high\endcsname{19.312}
\expandafter\gdef\csname val@ppo.stats.2000.game.meu_eliminated.ci_low\endcsname{14.724}
\expandafter\gdef\csname val@ppo.stats.2000.game.rounds\endcsname{21.946}
\expandafter\gdef\csname val@ppo.stats.2000.game.rounds.ci_high\endcsname{22.036}
\expandafter\gdef\csname val@ppo.stats.2000.game.rounds.ci_low\endcsname{21.857}
\expandafter\gdef\csname val@ppo.stats.2000.hovertac.first_round\endcsname{5.5}
\expandafter\gdef\csname val@ppo.stats.2000.hovertac.per_game\endcsname{0.0019531}
\expandafter\gdef\csname val@ppo.stats.2000.hovertac.per_game.ci_high\endcsname{0.0046586}
\expandafter\gdef\csname val@ppo.stats.2000.hovertac.per_game.ci_low\endcsname{0}
\expandafter\gdef\csname val@ppo.stats.2000.infotac_merlin.first_round\endcsname{none}
\expandafter\gdef\csname val@ppo.stats.2000.infotac_merlin.per_game\endcsname{0}
\expandafter\gdef\csname val@ppo.stats.2000.infotac_merlin.per_game.ci_high\endcsname{0}
\expandafter\gdef\csname val@ppo.stats.2000.infotac_merlin.per_game.ci_low\endcsname{0}
\expandafter\gdef\csname val@ppo.stats.2000.kill.akula.probability\endcsname{0}
\expandafter\gdef\csname val@ppo.stats.2000.kill.akula.probability.ci_high\endcsname{0.37374}
\expandafter\gdef\csname val@ppo.stats.2000.kill.akula.probability.ci_low\endcsname{0}
\expandafter\gdef\csname val@ppo.stats.2000.kill.frigate.per_game\endcsname{0}
\expandafter\gdef\csname val@ppo.stats.2000.kill.frigate.per_game.ci_high\endcsname{0}
\expandafter\gdef\csname val@ppo.stats.2000.kill.frigate.per_game.ci_low\endcsname{0}
\expandafter\gdef\csname val@ppo.stats.2000.kill.kilo.probability\endcsname{0}
\expandafter\gdef\csname val@ppo.stats.2000.kill.kilo.probability.ci_high\endcsname{0.37374}
\expandafter\gdef\csname val@ppo.stats.2000.kill.kilo.probability.ci_low\endcsname{0}
\expandafter\gdef\csname val@ppo.stats.2000.kill.merchant.per_game\endcsname{0.33008}
\expandafter\gdef\csname val@ppo.stats.2000.kill.merchant.per_game.ci_high\endcsname{0.36294}
\expandafter\gdef\csname val@ppo.stats.2000.kill.merchant.per_game.ci_low\endcsname{0.29722}
\expandafter\gdef\csname val@ppo.stats.2000.kill.nonsub.per_game\endcsname{0.0029297}
\expandafter\gdef\csname val@ppo.stats.2000.kill.nonsub.per_game.ci_high\endcsname{0.0062416}
\expandafter\gdef\csname val@ppo.stats.2000.kill.nonsub.per_game.ci_low\endcsname{0}
\expandafter\gdef\csname val@ppo.stats.2000.kill.wave.per_game\endcsname{0.16895}
\expandafter\gdef\csname val@ppo.stats.2000.kill.wave.per_game.ci_high\endcsname{0.19191}
\expandafter\gdef\csname val@ppo.stats.2000.kill.wave.per_game.ci_low\endcsname{0.14598}
\expandafter\gdef\csname val@ppo.stats.2000.kills.cruise_missile.frigate\endcsname{0}
\expandafter\gdef\csname val@ppo.stats.2000.kills.cruise_missile.frigate.ci_high\endcsname{0}
\expandafter\gdef\csname val@ppo.stats.2000.kills.cruise_missile.frigate.ci_low\endcsname{0}
\expandafter\gdef\csname val@ppo.stats.2000.kills.cruise_missile.merchant\endcsname{0}
\expandafter\gdef\csname val@ppo.stats.2000.kills.cruise_missile.merchant.ci_high\endcsname{0}
\expandafter\gdef\csname val@ppo.stats.2000.kills.cruise_missile.merchant.ci_low\endcsname{0}
\expandafter\gdef\csname val@ppo.stats.2000.kills.cruise_missile.wave\endcsname{0}
\expandafter\gdef\csname val@ppo.stats.2000.kills.cruise_missile.wave.ci_high\endcsname{0}
\expandafter\gdef\csname val@ppo.stats.2000.kills.cruise_missile.wave.ci_low\endcsname{0}
\expandafter\gdef\csname val@ppo.stats.2000.kills.hovertac.akula\endcsname{0}
\expandafter\gdef\csname val@ppo.stats.2000.kills.hovertac.akula.ci_high\endcsname{0}
\expandafter\gdef\csname val@ppo.stats.2000.kills.hovertac.akula.ci_low\endcsname{0}
\expandafter\gdef\csname val@ppo.stats.2000.kills.hovertac.kilo\endcsname{0}
\expandafter\gdef\csname val@ppo.stats.2000.kills.hovertac.kilo.ci_high\endcsname{0}
\expandafter\gdef\csname val@ppo.stats.2000.kills.hovertac.kilo.ci_low\endcsname{0}
\expandafter\gdef\csname val@ppo.stats.2000.kills.hovertac.nonsub\endcsname{0}
\expandafter\gdef\csname val@ppo.stats.2000.kills.hovertac.nonsub.ci_high\endcsname{0}
\expandafter\gdef\csname val@ppo.stats.2000.kills.hovertac.nonsub.ci_low\endcsname{0}
\expandafter\gdef\csname val@ppo.stats.2000.kills.infotac_merlin.akula\endcsname{0}
\expandafter\gdef\csname val@ppo.stats.2000.kills.infotac_merlin.akula.ci_high\endcsname{0}
\expandafter\gdef\csname val@ppo.stats.2000.kills.infotac_merlin.akula.ci_low\endcsname{0}
\expandafter\gdef\csname val@ppo.stats.2000.kills.infotac_merlin.kilo\endcsname{0}
\expandafter\gdef\csname val@ppo.stats.2000.kills.infotac_merlin.kilo.ci_high\endcsname{0}
\expandafter\gdef\csname val@ppo.stats.2000.kills.infotac_merlin.kilo.ci_low\endcsname{0}
\expandafter\gdef\csname val@ppo.stats.2000.kills.infotac_merlin.nonsub\endcsname{0}
\expandafter\gdef\csname val@ppo.stats.2000.kills.infotac_merlin.nonsub.ci_high\endcsname{0}
\expandafter\gdef\csname val@ppo.stats.2000.kills.infotac_merlin.nonsub.ci_low\endcsname{0}
\expandafter\gdef\csname val@ppo.stats.2000.kills.mtls.akula\endcsname{0}
\expandafter\gdef\csname val@ppo.stats.2000.kills.mtls.akula.ci_high\endcsname{0}
\expandafter\gdef\csname val@ppo.stats.2000.kills.mtls.akula.ci_low\endcsname{0}
\expandafter\gdef\csname val@ppo.stats.2000.kills.mtls.kilo\endcsname{0}
\expandafter\gdef\csname val@ppo.stats.2000.kills.mtls.kilo.ci_high\endcsname{0}
\expandafter\gdef\csname val@ppo.stats.2000.kills.mtls.kilo.ci_low\endcsname{0}
\expandafter\gdef\csname val@ppo.stats.2000.kills.mtls.nonsub\endcsname{0.0029297}
\expandafter\gdef\csname val@ppo.stats.2000.kills.mtls.nonsub.ci_high\endcsname{0.0062416}
\expandafter\gdef\csname val@ppo.stats.2000.kills.mtls.nonsub.ci_low\endcsname{0}
\expandafter\gdef\csname val@ppo.stats.2000.kills.stingray_wildcat.akula\endcsname{0}
\expandafter\gdef\csname val@ppo.stats.2000.kills.stingray_wildcat.akula.ci_high\endcsname{0}
\expandafter\gdef\csname val@ppo.stats.2000.kills.stingray_wildcat.akula.ci_low\endcsname{0}
\expandafter\gdef\csname val@ppo.stats.2000.kills.stingray_wildcat.kilo\endcsname{0}
\expandafter\gdef\csname val@ppo.stats.2000.kills.stingray_wildcat.kilo.ci_high\endcsname{0}
\expandafter\gdef\csname val@ppo.stats.2000.kills.stingray_wildcat.kilo.ci_low\endcsname{0}
\expandafter\gdef\csname val@ppo.stats.2000.kills.stingray_wildcat.nonsub\endcsname{0}
\expandafter\gdef\csname val@ppo.stats.2000.kills.stingray_wildcat.nonsub.ci_high\endcsname{0}
\expandafter\gdef\csname val@ppo.stats.2000.kills.stingray_wildcat.nonsub.ci_low\endcsname{0}
\expandafter\gdef\csname val@ppo.stats.2000.kills.torpedo_akula.frigate\endcsname{0}
\expandafter\gdef\csname val@ppo.stats.2000.kills.torpedo_akula.frigate.ci_high\endcsname{0}
\expandafter\gdef\csname val@ppo.stats.2000.kills.torpedo_akula.frigate.ci_low\endcsname{0}
\expandafter\gdef\csname val@ppo.stats.2000.kills.torpedo_akula.merchant\endcsname{0.23047}
\expandafter\gdef\csname val@ppo.stats.2000.kills.torpedo_akula.merchant.ci_high\endcsname{0.25898}
\expandafter\gdef\csname val@ppo.stats.2000.kills.torpedo_akula.merchant.ci_low\endcsname{0.20196}
\expandafter\gdef\csname val@ppo.stats.2000.kills.torpedo_akula.wave\endcsname{0.12695}
\expandafter\gdef\csname val@ppo.stats.2000.kills.torpedo_akula.wave.ci_high\endcsname{0.14735}
\expandafter\gdef\csname val@ppo.stats.2000.kills.torpedo_akula.wave.ci_low\endcsname{0.10655}
\expandafter\gdef\csname val@ppo.stats.2000.kills.torpedo_kilo.frigate\endcsname{0}
\expandafter\gdef\csname val@ppo.stats.2000.kills.torpedo_kilo.frigate.ci_high\endcsname{0}
\expandafter\gdef\csname val@ppo.stats.2000.kills.torpedo_kilo.frigate.ci_low\endcsname{0}
\expandafter\gdef\csname val@ppo.stats.2000.kills.torpedo_kilo.merchant\endcsname{0.099609}
\expandafter\gdef\csname val@ppo.stats.2000.kills.torpedo_kilo.merchant.ci_high\endcsname{0.11855}
\expandafter\gdef\csname val@ppo.stats.2000.kills.torpedo_kilo.merchant.ci_low\endcsname{0.080668}
\expandafter\gdef\csname val@ppo.stats.2000.kills.torpedo_kilo.wave\endcsname{0.041992}
\expandafter\gdef\csname val@ppo.stats.2000.kills.torpedo_kilo.wave.ci_high\endcsname{0.054283}
\expandafter\gdef\csname val@ppo.stats.2000.kills.torpedo_kilo.wave.ci_low\endcsname{0.029701}
\expandafter\gdef\csname val@ppo.stats.2000.lfas.first_round\endcsname{7.3689}
\expandafter\gdef\csname val@ppo.stats.2000.lfas.per_game\endcsname{2.2627}
\expandafter\gdef\csname val@ppo.stats.2000.lfas.per_game.ci_high\endcsname{2.3529}
\expandafter\gdef\csname val@ppo.stats.2000.lfas.per_game.ci_low\endcsname{2.1725}
\expandafter\gdef\csname val@ppo.stats.2000.lfas_sub_contact.first_round\endcsname{16.5}
\expandafter\gdef\csname val@ppo.stats.2000.lfas_sub_contact.per_game\endcsname{0.0019531}
\expandafter\gdef\csname val@ppo.stats.2000.lfas_sub_contact.per_game.ci_high\endcsname{0.0046586}
\expandafter\gdef\csname val@ppo.stats.2000.lfas_sub_contact.per_game.ci_low\endcsname{0}
\expandafter\gdef\csname val@ppo.stats.2000.mast_exposure.first_round\endcsname{2.6748}
\expandafter\gdef\csname val@ppo.stats.2000.mast_exposure.per_game\endcsname{13.012}
\expandafter\gdef\csname val@ppo.stats.2000.mast_exposure.per_game.ci_high\endcsname{13.22}
\expandafter\gdef\csname val@ppo.stats.2000.mast_exposure.per_game.ci_low\endcsname{12.803}
\expandafter\gdef\csname val@ppo.stats.2000.merlin_launch.first_round\endcsname{5.1349}
\expandafter\gdef\csname val@ppo.stats.2000.merlin_launch.per_game\endcsname{1.9268}
\expandafter\gdef\csname val@ppo.stats.2000.merlin_launch.per_game.ci_high\endcsname{1.9709}
\expandafter\gdef\csname val@ppo.stats.2000.merlin_launch.per_game.ci_low\endcsname{1.8826}
\expandafter\gdef\csname val@ppo.stats.2000.merlin_launch_attempt.first_round\endcsname{3.423}
\expandafter\gdef\csname val@ppo.stats.2000.merlin_launch_attempt.per_game\endcsname{3.1494}
\expandafter\gdef\csname val@ppo.stats.2000.merlin_launch_attempt.per_game.ci_high\endcsname{3.2285}
\expandafter\gdef\csname val@ppo.stats.2000.merlin_launch_attempt.per_game.ci_low\endcsname{3.0704}
\expandafter\gdef\csname val@ppo.stats.2000.merlin_lost.per_game\endcsname{1.376}
\expandafter\gdef\csname val@ppo.stats.2000.merlin_lost.per_game.ci_high\endcsname{1.4164}
\expandafter\gdef\csname val@ppo.stats.2000.merlin_lost.per_game.ci_low\endcsname{1.3355}
\expandafter\gdef\csname val@ppo.stats.2000.mtls.first_round\endcsname{10.125}
\expandafter\gdef\csname val@ppo.stats.2000.mtls.per_game\endcsname{0.0087891}
\expandafter\gdef\csname val@ppo.stats.2000.mtls.per_game.ci_high\endcsname{0.015117}
\expandafter\gdef\csname val@ppo.stats.2000.mtls.per_game.ci_low\endcsname{0.0024607}
\expandafter\gdef\csname val@ppo.stats.2000.periscope.first_round\endcsname{3.1768}
\expandafter\gdef\csname val@ppo.stats.2000.periscope.per_game\endcsname{8.0859}
\expandafter\gdef\csname val@ppo.stats.2000.periscope.per_game.ci_high\endcsname{8.2177}
\expandafter\gdef\csname val@ppo.stats.2000.periscope.per_game.ci_low\endcsname{7.9542}
\expandafter\gdef\csname val@ppo.stats.2000.periscope_akula.first_round\endcsname{none}
\expandafter\gdef\csname val@ppo.stats.2000.periscope_akula.per_game\endcsname{0}
\expandafter\gdef\csname val@ppo.stats.2000.periscope_akula.per_game.ci_high\endcsname{0}
\expandafter\gdef\csname val@ppo.stats.2000.periscope_akula.per_game.ci_low\endcsname{0}
\expandafter\gdef\csname val@ppo.stats.2000.periscope_found.games\endcsname{39.258}
\expandafter\gdef\csname val@ppo.stats.2000.periscope_found.games.ci_high\endcsname{42.284}
\expandafter\gdef\csname val@ppo.stats.2000.periscope_found.games.ci_low\endcsname{36.312}
\expandafter\gdef\csname val@ppo.stats.2000.periscope_found_meu.games\endcsname{12.988}
\expandafter\gdef\csname val@ppo.stats.2000.periscope_found_meu.games.ci_high\endcsname{15.186}
\expandafter\gdef\csname val@ppo.stats.2000.periscope_found_meu.games.ci_low\endcsname{11.067}
\expandafter\gdef\csname val@ppo.stats.2000.periscope_kilo.first_round\endcsname{3.1768}
\expandafter\gdef\csname val@ppo.stats.2000.periscope_kilo.per_game\endcsname{8.0859}
\expandafter\gdef\csname val@ppo.stats.2000.periscope_kilo.per_game.ci_high\endcsname{8.2177}
\expandafter\gdef\csname val@ppo.stats.2000.periscope_kilo.per_game.ci_low\endcsname{7.9542}
\expandafter\gdef\csname val@ppo.stats.2000.rate.active_sonar_found\endcsname{21.008}
\expandafter\gdef\csname val@ppo.stats.2000.rate.active_sonar_found.ci_high\endcsname{21.851}
\expandafter\gdef\csname val@ppo.stats.2000.rate.active_sonar_found.ci_low\endcsname{20.189}
\expandafter\gdef\csname val@ppo.stats.2000.rate.dip_sub_contact\endcsname{0}
\expandafter\gdef\csname val@ppo.stats.2000.rate.dip_sub_contact.ci_high\endcsname{0.22258}
\expandafter\gdef\csname val@ppo.stats.2000.rate.dip_sub_contact.ci_low\endcsname{0}
\expandafter\gdef\csname val@ppo.stats.2000.rate.hit.cruise_missile\endcsname{0.2909}
\expandafter\gdef\csname val@ppo.stats.2000.rate.hit.cruise_missile.ci_high\endcsname{0.46539}
\expandafter\gdef\csname val@ppo.stats.2000.rate.hit.cruise_missile.ci_low\endcsname{0.18171}
\expandafter\gdef\csname val@ppo.stats.2000.rate.hit.hovertac\endcsname{0}
\expandafter\gdef\csname val@ppo.stats.2000.rate.hit.hovertac.ci_high\endcsname{65.762}
\expandafter\gdef\csname val@ppo.stats.2000.rate.hit.hovertac.ci_low\endcsname{0}
\expandafter\gdef\csname val@ppo.stats.2000.rate.hit.infotac_merlin\endcsname{none}
\expandafter\gdef\csname val@ppo.stats.2000.rate.hit.mtls\endcsname{33.333}
\expandafter\gdef\csname val@ppo.stats.2000.rate.hit.mtls.ci_high\endcsname{64.58}
\expandafter\gdef\csname val@ppo.stats.2000.rate.hit.mtls.ci_low\endcsname{12.058}
\expandafter\gdef\csname val@ppo.stats.2000.rate.hit.stingray_wildcat\endcsname{0}
\expandafter\gdef\csname val@ppo.stats.2000.rate.hit.stingray_wildcat.ci_high\endcsname{79.345}
\expandafter\gdef\csname val@ppo.stats.2000.rate.hit.stingray_wildcat.ci_low\endcsname{0}
\expandafter\gdef\csname val@ppo.stats.2000.rate.hit.torpedo_akula\endcsname{3.3618}
\expandafter\gdef\csname val@ppo.stats.2000.rate.hit.torpedo_akula.ci_high\endcsname{3.7172}
\expandafter\gdef\csname val@ppo.stats.2000.rate.hit.torpedo_akula.ci_low\endcsname{3.0393}
\expandafter\gdef\csname val@ppo.stats.2000.rate.hit.torpedo_kilo\endcsname{1.5463}
\expandafter\gdef\csname val@ppo.stats.2000.rate.hit.torpedo_kilo.ci_high\endcsname{1.8167}
\expandafter\gdef\csname val@ppo.stats.2000.rate.hit.torpedo_kilo.ci_low\endcsname{1.3157}
\expandafter\gdef\csname val@ppo.stats.2000.rate.hovertac_share\endcsname{100}
\expandafter\gdef\csname val@ppo.stats.2000.rate.hovertac_share.ci_high\endcsname{100}
\expandafter\gdef\csname val@ppo.stats.2000.rate.hovertac_share.ci_low\endcsname{34.238}
\expandafter\gdef\csname val@ppo.stats.2000.rate.lfas_sub_contact\endcsname{0.086319}
\expandafter\gdef\csname val@ppo.stats.2000.rate.lfas_sub_contact.ci_high\endcsname{0.3142}
\expandafter\gdef\csname val@ppo.stats.2000.rate.lfas_sub_contact.ci_low\endcsname{0.023675}
\expandafter\gdef\csname val@ppo.stats.2000.rate.merlin_launch_success\endcsname{61.178}
\expandafter\gdef\csname val@ppo.stats.2000.rate.merlin_launch_success.ci_high\endcsname{62.846}
\expandafter\gdef\csname val@ppo.stats.2000.rate.merlin_launch_success.ci_low\endcsname{59.484}
\expandafter\gdef\csname val@ppo.stats.2000.rate.periscope_found\endcsname{8.6473}
\expandafter\gdef\csname val@ppo.stats.2000.rate.periscope_found.ci_high\endcsname{9.2721}
\expandafter\gdef\csname val@ppo.stats.2000.rate.periscope_found.ci_low\endcsname{8.061}
\expandafter\gdef\csname val@ppo.stats.2000.rate.reclass_resolved\endcsname{100}
\expandafter\gdef\csname val@ppo.stats.2000.rate.reclass_resolved.ci_high\endcsname{100}
\expandafter\gdef\csname val@ppo.stats.2000.rate.reclass_resolved.ci_low\endcsname{20.655}
\expandafter\gdef\csname val@ppo.stats.2000.rate.reclass_sub_share\endcsname{0}
\expandafter\gdef\csname val@ppo.stats.2000.rate.reclass_sub_share.ci_high\endcsname{79.345}
\expandafter\gdef\csname val@ppo.stats.2000.rate.reclass_sub_share.ci_low\endcsname{0}
\expandafter\gdef\csname val@ppo.stats.2000.rate.riser_detection\endcsname{0.21765}
\expandafter\gdef\csname val@ppo.stats.2000.rate.riser_detection.ci_high\endcsname{0.31241}
\expandafter\gdef\csname val@ppo.stats.2000.rate.riser_detection.ci_low\endcsname{0.15159}
\expandafter\gdef\csname val@ppo.stats.2000.rate.slameye_detection\endcsname{0.49624}
\expandafter\gdef\csname val@ppo.stats.2000.rate.slameye_detection.ci_high\endcsname{0.71177}
\expandafter\gdef\csname val@ppo.stats.2000.rate.slameye_detection.ci_low\endcsname{0.34574}
\expandafter\gdef\csname val@ppo.stats.2000.rate.wildcat_launch_success\endcsname{61.547}
\expandafter\gdef\csname val@ppo.stats.2000.rate.wildcat_launch_success.ci_high\endcsname{63.754}
\expandafter\gdef\csname val@ppo.stats.2000.rate.wildcat_launch_success.ci_low\endcsname{59.292}
\expandafter\gdef\csname val@ppo.stats.2000.reclass_contacts.per_game\endcsname{\ensuremath{9.7656 \times 10^{-4}}}
\expandafter\gdef\csname val@ppo.stats.2000.reclass_contacts.per_game.ci_high\endcsname{0.0028906}
\expandafter\gdef\csname val@ppo.stats.2000.reclass_contacts.per_game.ci_low\endcsname{0}
\expandafter\gdef\csname val@ppo.stats.2000.reclass_dip.first_round\endcsname{6}
\expandafter\gdef\csname val@ppo.stats.2000.reclass_dip.per_game\endcsname{\ensuremath{9.7656 \times 10^{-4}}}
\expandafter\gdef\csname val@ppo.stats.2000.reclass_dip.per_game.ci_high\endcsname{0.0028906}
\expandafter\gdef\csname val@ppo.stats.2000.reclass_dip.per_game.ci_low\endcsname{0}
\expandafter\gdef\csname val@ppo.stats.2000.reclass_to_nonsub.per_game\endcsname{\ensuremath{9.7656 \times 10^{-4}}}
\expandafter\gdef\csname val@ppo.stats.2000.reclass_to_nonsub.per_game.ci_high\endcsname{0.0028906}
\expandafter\gdef\csname val@ppo.stats.2000.reclass_to_nonsub.per_game.ci_low\endcsname{0}
\expandafter\gdef\csname val@ppo.stats.2000.reclass_to_sub.per_game\endcsname{0}
\expandafter\gdef\csname val@ppo.stats.2000.reclass_to_sub.per_game.ci_high\endcsname{0}
\expandafter\gdef\csname val@ppo.stats.2000.reclass_to_sub.per_game.ci_low\endcsname{0}
\expandafter\gdef\csname val@ppo.stats.2000.reclass_unresolved.per_game\endcsname{0}
\expandafter\gdef\csname val@ppo.stats.2000.reclass_unresolved.per_game.ci_high\endcsname{0}
\expandafter\gdef\csname val@ppo.stats.2000.reclass_unresolved.per_game.ci_low\endcsname{0}
\expandafter\gdef\csname val@ppo.stats.2000.riser_detection.first_round\endcsname{17.727}
\expandafter\gdef\csname val@ppo.stats.2000.riser_detection.per_game\endcsname{0.02832}
\expandafter\gdef\csname val@ppo.stats.2000.riser_detection.per_game.ci_high\endcsname{0.041049}
\expandafter\gdef\csname val@ppo.stats.2000.riser_detection.per_game.ci_low\endcsname{0.015592}
\expandafter\gdef\csname val@ppo.stats.2000.slameye_detection.first_round\endcsname{19.786}
\expandafter\gdef\csname val@ppo.stats.2000.slameye_detection.per_game\endcsname{0.02832}
\expandafter\gdef\csname val@ppo.stats.2000.slameye_detection.per_game.ci_high\endcsname{0.03884}
\expandafter\gdef\csname val@ppo.stats.2000.slameye_detection.per_game.ci_low\endcsname{0.0178}
\expandafter\gdef\csname val@ppo.stats.2000.snort.first_round\endcsname{none}
\expandafter\gdef\csname val@ppo.stats.2000.snort.per_game\endcsname{0}
\expandafter\gdef\csname val@ppo.stats.2000.snort.per_game.ci_high\endcsname{0}
\expandafter\gdef\csname val@ppo.stats.2000.snort.per_game.ci_low\endcsname{0}
\expandafter\gdef\csname val@ppo.stats.2000.stingray_merlin.first_round\endcsname{5.5}
\expandafter\gdef\csname val@ppo.stats.2000.stingray_merlin.per_game\endcsname{0.0019531}
\expandafter\gdef\csname val@ppo.stats.2000.stingray_merlin.per_game.ci_high\endcsname{0.0046586}
\expandafter\gdef\csname val@ppo.stats.2000.stingray_merlin.per_game.ci_low\endcsname{0}
\expandafter\gdef\csname val@ppo.stats.2000.stingray_wildcat.first_round\endcsname{4}
\expandafter\gdef\csname val@ppo.stats.2000.stingray_wildcat.per_game\endcsname{\ensuremath{9.7656 \times 10^{-4}}}
\expandafter\gdef\csname val@ppo.stats.2000.stingray_wildcat.per_game.ci_high\endcsname{0.0028906}
\expandafter\gdef\csname val@ppo.stats.2000.stingray_wildcat.per_game.ci_low\endcsname{0}
\expandafter\gdef\csname val@ppo.stats.2000.torpedo_akula.first_round\endcsname{4.6768}
\expandafter\gdef\csname val@ppo.stats.2000.torpedo_akula.per_game\endcsname{10.632}
\expandafter\gdef\csname val@ppo.stats.2000.torpedo_akula.per_game.ci_high\endcsname{10.794}
\expandafter\gdef\csname val@ppo.stats.2000.torpedo_akula.per_game.ci_low\endcsname{10.469}
\expandafter\gdef\csname val@ppo.stats.2000.torpedo_kilo.first_round\endcsname{2.8096}
\expandafter\gdef\csname val@ppo.stats.2000.torpedo_kilo.per_game\endcsname{9.1572}
\expandafter\gdef\csname val@ppo.stats.2000.torpedo_kilo.per_game.ci_high\endcsname{9.2474}
\expandafter\gdef\csname val@ppo.stats.2000.torpedo_kilo.per_game.ci_low\endcsname{9.067}
\expandafter\gdef\csname val@ppo.stats.2000.unfinished_games\endcsname{0}
\expandafter\gdef\csname val@ppo.stats.2000.wildcat_launch.first_round\endcsname{6.8381}
\expandafter\gdef\csname val@ppo.stats.2000.wildcat_launch.per_game\endcsname{1.0957}
\expandafter\gdef\csname val@ppo.stats.2000.wildcat_launch.per_game.ci_high\endcsname{1.1289}
\expandafter\gdef\csname val@ppo.stats.2000.wildcat_launch.per_game.ci_low\endcsname{1.0625}
\expandafter\gdef\csname val@ppo.stats.2000.wildcat_launch_attempt.first_round\endcsname{4.5182}
\expandafter\gdef\csname val@ppo.stats.2000.wildcat_launch_attempt.per_game\endcsname{1.7803}
\expandafter\gdef\csname val@ppo.stats.2000.wildcat_launch_attempt.per_game.ci_high\endcsname{1.8385}
\expandafter\gdef\csname val@ppo.stats.2000.wildcat_launch_attempt.per_game.ci_low\endcsname{1.7221}
\expandafter\gdef\csname val@ppo.stats.2000.wildcat_lost.per_game\endcsname{0.77539}
\expandafter\gdef\csname val@ppo.stats.2000.wildcat_lost.per_game.ci_high\endcsname{0.80096}
\expandafter\gdef\csname val@ppo.stats.2000.wildcat_lost.per_game.ci_low\endcsname{0.74982}
\expandafter\gdef\csname val@ppo.stats.2000.wsm.first_round\endcsname{6.7653}
\expandafter\gdef\csname val@ppo.stats.2000.wsm.per_game\endcsname{4.2383}
\expandafter\gdef\csname val@ppo.stats.2000.wsm.per_game.ci_high\endcsname{4.349}
\expandafter\gdef\csname val@ppo.stats.2000.wsm.per_game.ci_low\endcsname{4.1276}
\expandafter\gdef\csname val@ppo.stats.4000.active_sonar.first_round\endcsname{2.8604}
\expandafter\gdef\csname val@ppo.stats.4000.active_sonar.per_game\endcsname{13.833}
\expandafter\gdef\csname val@ppo.stats.4000.active_sonar.per_game.ci_high\endcsname{14.041}
\expandafter\gdef\csname val@ppo.stats.4000.active_sonar.per_game.ci_low\endcsname{13.625}
\expandafter\gdef\csname val@ppo.stats.4000.active_sonar_akula.first_round\endcsname{4.9043}
\expandafter\gdef\csname val@ppo.stats.4000.active_sonar_akula.per_game\endcsname{8}
\expandafter\gdef\csname val@ppo.stats.4000.active_sonar_akula.per_game.ci_high\endcsname{8.1322}
\expandafter\gdef\csname val@ppo.stats.4000.active_sonar_akula.per_game.ci_low\endcsname{7.8678}
\expandafter\gdef\csname val@ppo.stats.4000.active_sonar_found.games\endcsname{87.012}
\expandafter\gdef\csname val@ppo.stats.4000.active_sonar_found.games.ci_high\endcsname{88.933}
\expandafter\gdef\csname val@ppo.stats.4000.active_sonar_found.games.ci_low\endcsname{84.814}
\expandafter\gdef\csname val@ppo.stats.4000.active_sonar_kilo.first_round\endcsname{4.2561}
\expandafter\gdef\csname val@ppo.stats.4000.active_sonar_kilo.per_game\endcsname{5.833}
\expandafter\gdef\csname val@ppo.stats.4000.active_sonar_kilo.per_game.ci_high\endcsname{5.9552}
\expandafter\gdef\csname val@ppo.stats.4000.active_sonar_kilo.per_game.ci_low\endcsname{5.7108}
\expandafter\gdef\csname val@ppo.stats.4000.cruise_missile.first_round\endcsname{3.7109}
\expandafter\gdef\csname val@ppo.stats.4000.cruise_missile.per_game\endcsname{11.547}
\expandafter\gdef\csname val@ppo.stats.4000.cruise_missile.per_game.ci_high\endcsname{11.774}
\expandafter\gdef\csname val@ppo.stats.4000.cruise_missile.per_game.ci_low\endcsname{11.319}
\expandafter\gdef\csname val@ppo.stats.4000.dip.first_round\endcsname{8.8063}
\expandafter\gdef\csname val@ppo.stats.4000.dip.per_game\endcsname{1.8037}
\expandafter\gdef\csname val@ppo.stats.4000.dip.per_game.ci_high\endcsname{1.8979}
\expandafter\gdef\csname val@ppo.stats.4000.dip.per_game.ci_low\endcsname{1.7096}
\expandafter\gdef\csname val@ppo.stats.4000.dip_sub_contact.first_round\endcsname{17}
\expandafter\gdef\csname val@ppo.stats.4000.dip_sub_contact.per_game\endcsname{\ensuremath{9.7656 \times 10^{-4}}}
\expandafter\gdef\csname val@ppo.stats.4000.dip_sub_contact.per_game.ci_high\endcsname{0.0028906}
\expandafter\gdef\csname val@ppo.stats.4000.dip_sub_contact.per_game.ci_low\endcsname{0}
\expandafter\gdef\csname val@ppo.stats.4000.finished_games\endcsname{1024}
\expandafter\gdef\csname val@ppo.stats.4000.game.blue_win\endcsname{82.129}
\expandafter\gdef\csname val@ppo.stats.4000.game.blue_win.ci_high\endcsname{84.354}
\expandafter\gdef\csname val@ppo.stats.4000.game.blue_win.ci_low\endcsname{79.664}
\expandafter\gdef\csname val@ppo.stats.4000.game.blue_win_all_subs_sunk\endcsname{0}
\expandafter\gdef\csname val@ppo.stats.4000.game.blue_win_all_subs_sunk.ci_high\endcsname{0.37374}
\expandafter\gdef\csname val@ppo.stats.4000.game.blue_win_all_subs_sunk.ci_low\endcsname{0}
\expandafter\gdef\csname val@ppo.stats.4000.game.goal_out_of_time\endcsname{0.97656}
\expandafter\gdef\csname val@ppo.stats.4000.game.goal_out_of_time.ci_high\endcsname{1.7883}
\expandafter\gdef\csname val@ppo.stats.4000.game.goal_out_of_time.ci_low\endcsname{0.5313}
\expandafter\gdef\csname val@ppo.stats.4000.game.meu_eliminated\endcsname{16.895}
\expandafter\gdef\csname val@ppo.stats.4000.game.meu_eliminated.ci_high\endcsname{19.312}
\expandafter\gdef\csname val@ppo.stats.4000.game.meu_eliminated.ci_low\endcsname{14.724}
\expandafter\gdef\csname val@ppo.stats.4000.game.rounds\endcsname{22.129}
\expandafter\gdef\csname val@ppo.stats.4000.game.rounds.ci_high\endcsname{22.237}
\expandafter\gdef\csname val@ppo.stats.4000.game.rounds.ci_low\endcsname{22.021}
\expandafter\gdef\csname val@ppo.stats.4000.hovertac.first_round\endcsname{none}
\expandafter\gdef\csname val@ppo.stats.4000.hovertac.per_game\endcsname{0}
\expandafter\gdef\csname val@ppo.stats.4000.hovertac.per_game.ci_high\endcsname{0}
\expandafter\gdef\csname val@ppo.stats.4000.hovertac.per_game.ci_low\endcsname{0}
\expandafter\gdef\csname val@ppo.stats.4000.infotac_merlin.first_round\endcsname{none}
\expandafter\gdef\csname val@ppo.stats.4000.infotac_merlin.per_game\endcsname{0}
\expandafter\gdef\csname val@ppo.stats.4000.infotac_merlin.per_game.ci_high\endcsname{0}
\expandafter\gdef\csname val@ppo.stats.4000.infotac_merlin.per_game.ci_low\endcsname{0}
\expandafter\gdef\csname val@ppo.stats.4000.kill.akula.probability\endcsname{0}
\expandafter\gdef\csname val@ppo.stats.4000.kill.akula.probability.ci_high\endcsname{0.37374}
\expandafter\gdef\csname val@ppo.stats.4000.kill.akula.probability.ci_low\endcsname{0}
\expandafter\gdef\csname val@ppo.stats.4000.kill.frigate.per_game\endcsname{\ensuremath{9.7656 \times 10^{-4}}}
\expandafter\gdef\csname val@ppo.stats.4000.kill.frigate.per_game.ci_high\endcsname{0.0028906}
\expandafter\gdef\csname val@ppo.stats.4000.kill.frigate.per_game.ci_low\endcsname{0}
\expandafter\gdef\csname val@ppo.stats.4000.kill.kilo.probability\endcsname{0}
\expandafter\gdef\csname val@ppo.stats.4000.kill.kilo.probability.ci_high\endcsname{0.37374}
\expandafter\gdef\csname val@ppo.stats.4000.kill.kilo.probability.ci_low\endcsname{0}
\expandafter\gdef\csname val@ppo.stats.4000.kill.merchant.per_game\endcsname{0.35547}
\expandafter\gdef\csname val@ppo.stats.4000.kill.merchant.per_game.ci_high\endcsname{0.38878}
\expandafter\gdef\csname val@ppo.stats.4000.kill.merchant.per_game.ci_low\endcsname{0.32216}
\expandafter\gdef\csname val@ppo.stats.4000.kill.nonsub.per_game\endcsname{\ensuremath{9.7656 \times 10^{-4}}}
\expandafter\gdef\csname val@ppo.stats.4000.kill.nonsub.per_game.ci_high\endcsname{0.0028906}
\expandafter\gdef\csname val@ppo.stats.4000.kill.nonsub.per_game.ci_low\endcsname{0}
\expandafter\gdef\csname val@ppo.stats.4000.kill.wave.per_game\endcsname{0.16895}
\expandafter\gdef\csname val@ppo.stats.4000.kill.wave.per_game.ci_high\endcsname{0.19191}
\expandafter\gdef\csname val@ppo.stats.4000.kill.wave.per_game.ci_low\endcsname{0.14598}
\expandafter\gdef\csname val@ppo.stats.4000.kills.cruise_missile.frigate\endcsname{0}
\expandafter\gdef\csname val@ppo.stats.4000.kills.cruise_missile.frigate.ci_high\endcsname{0}
\expandafter\gdef\csname val@ppo.stats.4000.kills.cruise_missile.frigate.ci_low\endcsname{0}
\expandafter\gdef\csname val@ppo.stats.4000.kills.cruise_missile.merchant\endcsname{0}
\expandafter\gdef\csname val@ppo.stats.4000.kills.cruise_missile.merchant.ci_high\endcsname{0}
\expandafter\gdef\csname val@ppo.stats.4000.kills.cruise_missile.merchant.ci_low\endcsname{0}
\expandafter\gdef\csname val@ppo.stats.4000.kills.cruise_missile.wave\endcsname{0}
\expandafter\gdef\csname val@ppo.stats.4000.kills.cruise_missile.wave.ci_high\endcsname{0}
\expandafter\gdef\csname val@ppo.stats.4000.kills.cruise_missile.wave.ci_low\endcsname{0}
\expandafter\gdef\csname val@ppo.stats.4000.kills.hovertac.akula\endcsname{0}
\expandafter\gdef\csname val@ppo.stats.4000.kills.hovertac.akula.ci_high\endcsname{0}
\expandafter\gdef\csname val@ppo.stats.4000.kills.hovertac.akula.ci_low\endcsname{0}
\expandafter\gdef\csname val@ppo.stats.4000.kills.hovertac.kilo\endcsname{0}
\expandafter\gdef\csname val@ppo.stats.4000.kills.hovertac.kilo.ci_high\endcsname{0}
\expandafter\gdef\csname val@ppo.stats.4000.kills.hovertac.kilo.ci_low\endcsname{0}
\expandafter\gdef\csname val@ppo.stats.4000.kills.hovertac.nonsub\endcsname{0}
\expandafter\gdef\csname val@ppo.stats.4000.kills.hovertac.nonsub.ci_high\endcsname{0}
\expandafter\gdef\csname val@ppo.stats.4000.kills.hovertac.nonsub.ci_low\endcsname{0}
\expandafter\gdef\csname val@ppo.stats.4000.kills.infotac_merlin.akula\endcsname{0}
\expandafter\gdef\csname val@ppo.stats.4000.kills.infotac_merlin.akula.ci_high\endcsname{0}
\expandafter\gdef\csname val@ppo.stats.4000.kills.infotac_merlin.akula.ci_low\endcsname{0}
\expandafter\gdef\csname val@ppo.stats.4000.kills.infotac_merlin.kilo\endcsname{0}
\expandafter\gdef\csname val@ppo.stats.4000.kills.infotac_merlin.kilo.ci_high\endcsname{0}
\expandafter\gdef\csname val@ppo.stats.4000.kills.infotac_merlin.kilo.ci_low\endcsname{0}
\expandafter\gdef\csname val@ppo.stats.4000.kills.infotac_merlin.nonsub\endcsname{0}
\expandafter\gdef\csname val@ppo.stats.4000.kills.infotac_merlin.nonsub.ci_high\endcsname{0}
\expandafter\gdef\csname val@ppo.stats.4000.kills.infotac_merlin.nonsub.ci_low\endcsname{0}
\expandafter\gdef\csname val@ppo.stats.4000.kills.mtls.akula\endcsname{0}
\expandafter\gdef\csname val@ppo.stats.4000.kills.mtls.akula.ci_high\endcsname{0}
\expandafter\gdef\csname val@ppo.stats.4000.kills.mtls.akula.ci_low\endcsname{0}
\expandafter\gdef\csname val@ppo.stats.4000.kills.mtls.kilo\endcsname{0}
\expandafter\gdef\csname val@ppo.stats.4000.kills.mtls.kilo.ci_high\endcsname{0}
\expandafter\gdef\csname val@ppo.stats.4000.kills.mtls.kilo.ci_low\endcsname{0}
\expandafter\gdef\csname val@ppo.stats.4000.kills.mtls.nonsub\endcsname{\ensuremath{9.7656 \times 10^{-4}}}
\expandafter\gdef\csname val@ppo.stats.4000.kills.mtls.nonsub.ci_high\endcsname{0.0028906}
\expandafter\gdef\csname val@ppo.stats.4000.kills.mtls.nonsub.ci_low\endcsname{0}
\expandafter\gdef\csname val@ppo.stats.4000.kills.stingray_wildcat.akula\endcsname{0}
\expandafter\gdef\csname val@ppo.stats.4000.kills.stingray_wildcat.akula.ci_high\endcsname{0}
\expandafter\gdef\csname val@ppo.stats.4000.kills.stingray_wildcat.akula.ci_low\endcsname{0}
\expandafter\gdef\csname val@ppo.stats.4000.kills.stingray_wildcat.kilo\endcsname{0}
\expandafter\gdef\csname val@ppo.stats.4000.kills.stingray_wildcat.kilo.ci_high\endcsname{0}
\expandafter\gdef\csname val@ppo.stats.4000.kills.stingray_wildcat.kilo.ci_low\endcsname{0}
\expandafter\gdef\csname val@ppo.stats.4000.kills.stingray_wildcat.nonsub\endcsname{0}
\expandafter\gdef\csname val@ppo.stats.4000.kills.stingray_wildcat.nonsub.ci_high\endcsname{0}
\expandafter\gdef\csname val@ppo.stats.4000.kills.stingray_wildcat.nonsub.ci_low\endcsname{0}
\expandafter\gdef\csname val@ppo.stats.4000.kills.torpedo_akula.frigate\endcsname{\ensuremath{9.7656 \times 10^{-4}}}
\expandafter\gdef\csname val@ppo.stats.4000.kills.torpedo_akula.frigate.ci_high\endcsname{0.0028906}
\expandafter\gdef\csname val@ppo.stats.4000.kills.torpedo_akula.frigate.ci_low\endcsname{0}
\expandafter\gdef\csname val@ppo.stats.4000.kills.torpedo_akula.merchant\endcsname{0.2793}
\expandafter\gdef\csname val@ppo.stats.4000.kills.torpedo_akula.merchant.ci_high\endcsname{0.30946}
\expandafter\gdef\csname val@ppo.stats.4000.kills.torpedo_akula.merchant.ci_low\endcsname{0.24913}
\expandafter\gdef\csname val@ppo.stats.4000.kills.torpedo_akula.wave\endcsname{0.14648}
\expandafter\gdef\csname val@ppo.stats.4000.kills.torpedo_akula.wave.ci_high\endcsname{0.16815}
\expandafter\gdef\csname val@ppo.stats.4000.kills.torpedo_akula.wave.ci_low\endcsname{0.12482}
\expandafter\gdef\csname val@ppo.stats.4000.kills.torpedo_kilo.frigate\endcsname{0}
\expandafter\gdef\csname val@ppo.stats.4000.kills.torpedo_kilo.frigate.ci_high\endcsname{0}
\expandafter\gdef\csname val@ppo.stats.4000.kills.torpedo_kilo.frigate.ci_low\endcsname{0}
\expandafter\gdef\csname val@ppo.stats.4000.kills.torpedo_kilo.merchant\endcsname{0.076172}
\expandafter\gdef\csname val@ppo.stats.4000.kills.torpedo_kilo.merchant.ci_high\endcsname{0.093091}
\expandafter\gdef\csname val@ppo.stats.4000.kills.torpedo_kilo.merchant.ci_low\endcsname{0.059253}
\expandafter\gdef\csname val@ppo.stats.4000.kills.torpedo_kilo.wave\endcsname{0.022461}
\expandafter\gdef\csname val@ppo.stats.4000.kills.torpedo_kilo.wave.ci_high\endcsname{0.031541}
\expandafter\gdef\csname val@ppo.stats.4000.kills.torpedo_kilo.wave.ci_low\endcsname{0.013381}
\expandafter\gdef\csname val@ppo.stats.4000.lfas.first_round\endcsname{6.7806}
\expandafter\gdef\csname val@ppo.stats.4000.lfas.per_game\endcsname{2.4277}
\expandafter\gdef\csname val@ppo.stats.4000.lfas.per_game.ci_high\endcsname{2.5195}
\expandafter\gdef\csname val@ppo.stats.4000.lfas.per_game.ci_low\endcsname{2.3359}
\expandafter\gdef\csname val@ppo.stats.4000.lfas_sub_contact.first_round\endcsname{16.5}
\expandafter\gdef\csname val@ppo.stats.4000.lfas_sub_contact.per_game\endcsname{0.0019531}
\expandafter\gdef\csname val@ppo.stats.4000.lfas_sub_contact.per_game.ci_high\endcsname{0.0046586}
\expandafter\gdef\csname val@ppo.stats.4000.lfas_sub_contact.per_game.ci_low\endcsname{0}
\expandafter\gdef\csname val@ppo.stats.4000.mast_exposure.first_round\endcsname{2}
\expandafter\gdef\csname val@ppo.stats.4000.mast_exposure.per_game\endcsname{18.839}
\expandafter\gdef\csname val@ppo.stats.4000.mast_exposure.per_game.ci_high\endcsname{19.112}
\expandafter\gdef\csname val@ppo.stats.4000.mast_exposure.per_game.ci_low\endcsname{18.566}
\expandafter\gdef\csname val@ppo.stats.4000.merlin_launch.first_round\endcsname{5.0915}
\expandafter\gdef\csname val@ppo.stats.4000.merlin_launch.per_game\endcsname{1.9756}
\expandafter\gdef\csname val@ppo.stats.4000.merlin_launch.per_game.ci_high\endcsname{2.0141}
\expandafter\gdef\csname val@ppo.stats.4000.merlin_launch.per_game.ci_low\endcsname{1.9371}
\expandafter\gdef\csname val@ppo.stats.4000.merlin_launch_attempt.first_round\endcsname{3.3891}
\expandafter\gdef\csname val@ppo.stats.4000.merlin_launch_attempt.per_game\endcsname{3.1992}
\expandafter\gdef\csname val@ppo.stats.4000.merlin_launch_attempt.per_game.ci_high\endcsname{3.2778}
\expandafter\gdef\csname val@ppo.stats.4000.merlin_launch_attempt.per_game.ci_low\endcsname{3.1207}
\expandafter\gdef\csname val@ppo.stats.4000.merlin_lost.per_game\endcsname{1.4961}
\expandafter\gdef\csname val@ppo.stats.4000.merlin_lost.per_game.ci_high\endcsname{1.5355}
\expandafter\gdef\csname val@ppo.stats.4000.merlin_lost.per_game.ci_low\endcsname{1.4567}
\expandafter\gdef\csname val@ppo.stats.4000.mtls.first_round\endcsname{9.5}
\expandafter\gdef\csname val@ppo.stats.4000.mtls.per_game\endcsname{0.0039062}
\expandafter\gdef\csname val@ppo.stats.4000.mtls.per_game.ci_high\endcsname{0.0077287}
\expandafter\gdef\csname val@ppo.stats.4000.mtls.per_game.ci_low\endcsname{\ensuremath{8.3812 \times 10^{-5}}}
\expandafter\gdef\csname val@ppo.stats.4000.periscope.first_round\endcsname{4.7683}
\expandafter\gdef\csname val@ppo.stats.4000.periscope.per_game\endcsname{5.8389}
\expandafter\gdef\csname val@ppo.stats.4000.periscope.per_game.ci_high\endcsname{5.96}
\expandafter\gdef\csname val@ppo.stats.4000.periscope.per_game.ci_low\endcsname{5.7178}
\expandafter\gdef\csname val@ppo.stats.4000.periscope_akula.first_round\endcsname{none}
\expandafter\gdef\csname val@ppo.stats.4000.periscope_akula.per_game\endcsname{0}
\expandafter\gdef\csname val@ppo.stats.4000.periscope_akula.per_game.ci_high\endcsname{0}
\expandafter\gdef\csname val@ppo.stats.4000.periscope_akula.per_game.ci_low\endcsname{0}
\expandafter\gdef\csname val@ppo.stats.4000.periscope_found.games\endcsname{29.785}
\expandafter\gdef\csname val@ppo.stats.4000.periscope_found.games.ci_high\endcsname{32.657}
\expandafter\gdef\csname val@ppo.stats.4000.periscope_found.games.ci_low\endcsname{27.064}
\expandafter\gdef\csname val@ppo.stats.4000.periscope_found_meu.games\endcsname{7.8125}
\expandafter\gdef\csname val@ppo.stats.4000.periscope_found_meu.games.ci_high\endcsname{9.6184}
\expandafter\gdef\csname val@ppo.stats.4000.periscope_found_meu.games.ci_low\endcsname{6.322}
\expandafter\gdef\csname val@ppo.stats.4000.periscope_kilo.first_round\endcsname{4.7683}
\expandafter\gdef\csname val@ppo.stats.4000.periscope_kilo.per_game\endcsname{5.8389}
\expandafter\gdef\csname val@ppo.stats.4000.periscope_kilo.per_game.ci_high\endcsname{5.96}
\expandafter\gdef\csname val@ppo.stats.4000.periscope_kilo.per_game.ci_low\endcsname{5.7178}
\expandafter\gdef\csname val@ppo.stats.4000.rate.active_sonar_found\endcsname{17.12}
\expandafter\gdef\csname val@ppo.stats.4000.rate.active_sonar_found.ci_high\endcsname{17.749}
\expandafter\gdef\csname val@ppo.stats.4000.rate.active_sonar_found.ci_low\endcsname{16.508}
\expandafter\gdef\csname val@ppo.stats.4000.rate.dip_sub_contact\endcsname{0.054142}
\expandafter\gdef\csname val@ppo.stats.4000.rate.dip_sub_contact.ci_high\endcsname{0.30605}
\expandafter\gdef\csname val@ppo.stats.4000.rate.dip_sub_contact.ci_low\endcsname{0.009558}
\expandafter\gdef\csname val@ppo.stats.4000.rate.hit.cruise_missile\endcsname{0.30447}
\expandafter\gdef\csname val@ppo.stats.4000.rate.hit.cruise_missile.ci_high\endcsname{0.4212}
\expandafter\gdef\csname val@ppo.stats.4000.rate.hit.cruise_missile.ci_low\endcsname{0.22001}
\expandafter\gdef\csname val@ppo.stats.4000.rate.hit.hovertac\endcsname{none}
\expandafter\gdef\csname val@ppo.stats.4000.rate.hit.infotac_merlin\endcsname{none}
\expandafter\gdef\csname val@ppo.stats.4000.rate.hit.mtls\endcsname{25}
\expandafter\gdef\csname val@ppo.stats.4000.rate.hit.mtls.ci_high\endcsname{69.936}
\expandafter\gdef\csname val@ppo.stats.4000.rate.hit.mtls.ci_low\endcsname{4.5587}
\expandafter\gdef\csname val@ppo.stats.4000.rate.hit.stingray_wildcat\endcsname{none}
\expandafter\gdef\csname val@ppo.stats.4000.rate.hit.torpedo_akula\endcsname{3.2996}
\expandafter\gdef\csname val@ppo.stats.4000.rate.hit.torpedo_akula.ci_high\endcsname{3.6176}
\expandafter\gdef\csname val@ppo.stats.4000.rate.hit.torpedo_akula.ci_low\endcsname{3.0087}
\expandafter\gdef\csname val@ppo.stats.4000.rate.hit.torpedo_kilo\endcsname{1.1513}
\expandafter\gdef\csname val@ppo.stats.4000.rate.hit.torpedo_kilo.ci_high\endcsname{1.3968}
\expandafter\gdef\csname val@ppo.stats.4000.rate.hit.torpedo_kilo.ci_low\endcsname{0.94844}
\expandafter\gdef\csname val@ppo.stats.4000.rate.hovertac_share\endcsname{none}
\expandafter\gdef\csname val@ppo.stats.4000.rate.lfas_sub_contact\endcsname{0.080451}
\expandafter\gdef\csname val@ppo.stats.4000.rate.lfas_sub_contact.ci_high\endcsname{0.29287}
\expandafter\gdef\csname val@ppo.stats.4000.rate.lfas_sub_contact.ci_low\endcsname{0.022065}
\expandafter\gdef\csname val@ppo.stats.4000.rate.merlin_launch_success\endcsname{61.752}
\expandafter\gdef\csname val@ppo.stats.4000.rate.merlin_launch_success.ci_high\endcsname{63.402}
\expandafter\gdef\csname val@ppo.stats.4000.rate.merlin_launch_success.ci_low\endcsname{60.075}
\expandafter\gdef\csname val@ppo.stats.4000.rate.periscope_found\endcsname{8.5633}
\expandafter\gdef\csname val@ppo.stats.4000.rate.periscope_found.ci_high\endcsname{9.2995}
\expandafter\gdef\csname val@ppo.stats.4000.rate.periscope_found.ci_low\endcsname{7.8804}
\expandafter\gdef\csname val@ppo.stats.4000.rate.reclass_resolved\endcsname{50}
\expandafter\gdef\csname val@ppo.stats.4000.rate.reclass_resolved.ci_high\endcsname{90.547}
\expandafter\gdef\csname val@ppo.stats.4000.rate.reclass_resolved.ci_low\endcsname{9.4531}
\expandafter\gdef\csname val@ppo.stats.4000.rate.reclass_sub_share\endcsname{0}
\expandafter\gdef\csname val@ppo.stats.4000.rate.reclass_sub_share.ci_high\endcsname{79.345}
\expandafter\gdef\csname val@ppo.stats.4000.rate.reclass_sub_share.ci_low\endcsname{0}
\expandafter\gdef\csname val@ppo.stats.4000.rate.riser_detection\endcsname{0.1918}
\expandafter\gdef\csname val@ppo.stats.4000.rate.riser_detection.ci_high\endcsname{0.26424}
\expandafter\gdef\csname val@ppo.stats.4000.rate.riser_detection.ci_low\endcsname{0.13919}
\expandafter\gdef\csname val@ppo.stats.4000.rate.slameye_detection\endcsname{0.48207}
\expandafter\gdef\csname val@ppo.stats.4000.rate.slameye_detection.ci_high\endcsname{0.62401}
\expandafter\gdef\csname val@ppo.stats.4000.rate.slameye_detection.ci_low\endcsname{0.3723}
\expandafter\gdef\csname val@ppo.stats.4000.rate.wildcat_launch_success\endcsname{63.152}
\expandafter\gdef\csname val@ppo.stats.4000.rate.wildcat_launch_success.ci_high\endcsname{65.396}
\expandafter\gdef\csname val@ppo.stats.4000.rate.wildcat_launch_success.ci_low\endcsname{60.849}
\expandafter\gdef\csname val@ppo.stats.4000.reclass_contacts.per_game\endcsname{0.0019531}
\expandafter\gdef\csname val@ppo.stats.4000.reclass_contacts.per_game.ci_high\endcsname{0.0046586}
\expandafter\gdef\csname val@ppo.stats.4000.reclass_contacts.per_game.ci_low\endcsname{0}
\expandafter\gdef\csname val@ppo.stats.4000.reclass_dip.first_round\endcsname{11.5}
\expandafter\gdef\csname val@ppo.stats.4000.reclass_dip.per_game\endcsname{0.0019531}
\expandafter\gdef\csname val@ppo.stats.4000.reclass_dip.per_game.ci_high\endcsname{0.0046586}
\expandafter\gdef\csname val@ppo.stats.4000.reclass_dip.per_game.ci_low\endcsname{0}
\expandafter\gdef\csname val@ppo.stats.4000.reclass_to_nonsub.per_game\endcsname{\ensuremath{9.7656 \times 10^{-4}}}
\expandafter\gdef\csname val@ppo.stats.4000.reclass_to_nonsub.per_game.ci_high\endcsname{0.0028906}
\expandafter\gdef\csname val@ppo.stats.4000.reclass_to_nonsub.per_game.ci_low\endcsname{0}
\expandafter\gdef\csname val@ppo.stats.4000.reclass_to_sub.per_game\endcsname{0}
\expandafter\gdef\csname val@ppo.stats.4000.reclass_to_sub.per_game.ci_high\endcsname{0}
\expandafter\gdef\csname val@ppo.stats.4000.reclass_to_sub.per_game.ci_low\endcsname{0}
\expandafter\gdef\csname val@ppo.stats.4000.reclass_unresolved.per_game\endcsname{\ensuremath{9.7656 \times 10^{-4}}}
\expandafter\gdef\csname val@ppo.stats.4000.reclass_unresolved.per_game.ci_high\endcsname{0.0028906}
\expandafter\gdef\csname val@ppo.stats.4000.reclass_unresolved.per_game.ci_low\endcsname{0}
\expandafter\gdef\csname val@ppo.stats.4000.riser_detection.first_round\endcsname{16.469}
\expandafter\gdef\csname val@ppo.stats.4000.riser_detection.per_game\endcsname{0.036133}
\expandafter\gdef\csname val@ppo.stats.4000.riser_detection.per_game.ci_high\endcsname{0.049353}
\expandafter\gdef\csname val@ppo.stats.4000.riser_detection.per_game.ci_low\endcsname{0.022912}
\expandafter\gdef\csname val@ppo.stats.4000.slameye_detection.first_round\endcsname{15.642}
\expandafter\gdef\csname val@ppo.stats.4000.slameye_detection.per_game\endcsname{0.055664}
\expandafter\gdef\csname val@ppo.stats.4000.slameye_detection.per_game.ci_high\endcsname{0.070721}
\expandafter\gdef\csname val@ppo.stats.4000.slameye_detection.per_game.ci_low\endcsname{0.040607}
\expandafter\gdef\csname val@ppo.stats.4000.snort.first_round\endcsname{none}
\expandafter\gdef\csname val@ppo.stats.4000.snort.per_game\endcsname{0}
\expandafter\gdef\csname val@ppo.stats.4000.snort.per_game.ci_high\endcsname{0}
\expandafter\gdef\csname val@ppo.stats.4000.snort.per_game.ci_low\endcsname{0}
\expandafter\gdef\csname val@ppo.stats.4000.stingray_merlin.first_round\endcsname{none}
\expandafter\gdef\csname val@ppo.stats.4000.stingray_merlin.per_game\endcsname{0}
\expandafter\gdef\csname val@ppo.stats.4000.stingray_merlin.per_game.ci_high\endcsname{0}
\expandafter\gdef\csname val@ppo.stats.4000.stingray_merlin.per_game.ci_low\endcsname{0}
\expandafter\gdef\csname val@ppo.stats.4000.stingray_wildcat.first_round\endcsname{none}
\expandafter\gdef\csname val@ppo.stats.4000.stingray_wildcat.per_game\endcsname{0}
\expandafter\gdef\csname val@ppo.stats.4000.stingray_wildcat.per_game.ci_high\endcsname{0}
\expandafter\gdef\csname val@ppo.stats.4000.stingray_wildcat.per_game.ci_low\endcsname{0}
\expandafter\gdef\csname val@ppo.stats.4000.torpedo_akula.first_round\endcsname{5.2861}
\expandafter\gdef\csname val@ppo.stats.4000.torpedo_akula.per_game\endcsname{12.934}
\expandafter\gdef\csname val@ppo.stats.4000.torpedo_akula.per_game.ci_high\endcsname{13.086}
\expandafter\gdef\csname val@ppo.stats.4000.torpedo_akula.per_game.ci_low\endcsname{12.782}
\expandafter\gdef\csname val@ppo.stats.4000.torpedo_kilo.first_round\endcsname{4.7449}
\expandafter\gdef\csname val@ppo.stats.4000.torpedo_kilo.per_game\endcsname{8.5674}
\expandafter\gdef\csname val@ppo.stats.4000.torpedo_kilo.per_game.ci_high\endcsname{8.6938}
\expandafter\gdef\csname val@ppo.stats.4000.torpedo_kilo.per_game.ci_low\endcsname{8.441}
\expandafter\gdef\csname val@ppo.stats.4000.unfinished_games\endcsname{0}
\expandafter\gdef\csname val@ppo.stats.4000.wildcat_launch.first_round\endcsname{6.4639}
\expandafter\gdef\csname val@ppo.stats.4000.wildcat_launch.per_game\endcsname{1.0645}
\expandafter\gdef\csname val@ppo.stats.4000.wildcat_launch.per_game.ci_high\endcsname{1.0928}
\expandafter\gdef\csname val@ppo.stats.4000.wildcat_launch.per_game.ci_low\endcsname{1.0361}
\expandafter\gdef\csname val@ppo.stats.4000.wildcat_launch_attempt.first_round\endcsname{4.2458}
\expandafter\gdef\csname val@ppo.stats.4000.wildcat_launch_attempt.per_game\endcsname{1.6855}
\expandafter\gdef\csname val@ppo.stats.4000.wildcat_launch_attempt.per_game.ci_high\endcsname{1.7421}
\expandafter\gdef\csname val@ppo.stats.4000.wildcat_launch_attempt.per_game.ci_low\endcsname{1.629}
\expandafter\gdef\csname val@ppo.stats.4000.wildcat_lost.per_game\endcsname{0.84473}
\expandafter\gdef\csname val@ppo.stats.4000.wildcat_lost.per_game.ci_high\endcsname{0.86692}
\expandafter\gdef\csname val@ppo.stats.4000.wildcat_lost.per_game.ci_low\endcsname{0.82253}
\expandafter\gdef\csname val@ppo.stats.4000.wsm.first_round\endcsname{2.2588}
\expandafter\gdef\csname val@ppo.stats.4000.wsm.per_game\endcsname{8.7061}
\expandafter\gdef\csname val@ppo.stats.4000.wsm.per_game.ci_high\endcsname{8.8463}
\expandafter\gdef\csname val@ppo.stats.4000.wsm.per_game.ci_low\endcsname{8.5658}
\expandafter\gdef\csname val@ppo.stats.500.active_sonar.first_round\endcsname{2.4814}
\expandafter\gdef\csname val@ppo.stats.500.active_sonar.per_game\endcsname{10.24}
\expandafter\gdef\csname val@ppo.stats.500.active_sonar.per_game.ci_high\endcsname{10.452}
\expandafter\gdef\csname val@ppo.stats.500.active_sonar.per_game.ci_low\endcsname{10.029}
\expandafter\gdef\csname val@ppo.stats.500.active_sonar_akula.first_round\endcsname{3.3438}
\expandafter\gdef\csname val@ppo.stats.500.active_sonar_akula.per_game\endcsname{7.7109}
\expandafter\gdef\csname val@ppo.stats.500.active_sonar_akula.per_game.ci_high\endcsname{7.8619}
\expandafter\gdef\csname val@ppo.stats.500.active_sonar_akula.per_game.ci_low\endcsname{7.5599}
\expandafter\gdef\csname val@ppo.stats.500.active_sonar_found.games\endcsname{64.16}
\expandafter\gdef\csname val@ppo.stats.500.active_sonar_found.games.ci_high\endcsname{67.039}
\expandafter\gdef\csname val@ppo.stats.500.active_sonar_found.games.ci_low\endcsname{61.175}
\expandafter\gdef\csname val@ppo.stats.500.active_sonar_kilo.first_round\endcsname{7.7068}
\expandafter\gdef\csname val@ppo.stats.500.active_sonar_kilo.per_game\endcsname{2.5293}
\expandafter\gdef\csname val@ppo.stats.500.active_sonar_kilo.per_game.ci_high\endcsname{2.627}
\expandafter\gdef\csname val@ppo.stats.500.active_sonar_kilo.per_game.ci_low\endcsname{2.4316}
\expandafter\gdef\csname val@ppo.stats.500.cruise_missile.first_round\endcsname{3.9604}
\expandafter\gdef\csname val@ppo.stats.500.cruise_missile.per_game\endcsname{3.2559}
\expandafter\gdef\csname val@ppo.stats.500.cruise_missile.per_game.ci_high\endcsname{3.3831}
\expandafter\gdef\csname val@ppo.stats.500.cruise_missile.per_game.ci_low\endcsname{3.1286}
\expandafter\gdef\csname val@ppo.stats.500.dip.first_round\endcsname{8.765}
\expandafter\gdef\csname val@ppo.stats.500.dip.per_game\endcsname{2.8672}
\expandafter\gdef\csname val@ppo.stats.500.dip.per_game.ci_high\endcsname{2.9984}
\expandafter\gdef\csname val@ppo.stats.500.dip.per_game.ci_low\endcsname{2.736}
\expandafter\gdef\csname val@ppo.stats.500.dip_sub_contact.first_round\endcsname{19}
\expandafter\gdef\csname val@ppo.stats.500.dip_sub_contact.per_game\endcsname{0.0048828}
\expandafter\gdef\csname val@ppo.stats.500.dip_sub_contact.per_game.ci_high\endcsname{0.0099405}
\expandafter\gdef\csname val@ppo.stats.500.dip_sub_contact.per_game.ci_low\endcsname{0}
\expandafter\gdef\csname val@ppo.stats.500.finished_games\endcsname{1024}
\expandafter\gdef\csname val@ppo.stats.500.game.blue_win\endcsname{91.895}
\expandafter\gdef\csname val@ppo.stats.500.game.blue_win.ci_high\endcsname{93.414}
\expandafter\gdef\csname val@ppo.stats.500.game.blue_win.ci_low\endcsname{90.062}
\expandafter\gdef\csname val@ppo.stats.500.game.blue_win_all_subs_sunk\endcsname{0}
\expandafter\gdef\csname val@ppo.stats.500.game.blue_win_all_subs_sunk.ci_high\endcsname{0.37374}
\expandafter\gdef\csname val@ppo.stats.500.game.blue_win_all_subs_sunk.ci_low\endcsname{0}
\expandafter\gdef\csname val@ppo.stats.500.game.goal_out_of_time\endcsname{0.097656}
\expandafter\gdef\csname val@ppo.stats.500.game.goal_out_of_time.ci_high\endcsname{0.55108}
\expandafter\gdef\csname val@ppo.stats.500.game.goal_out_of_time.ci_low\endcsname{0.017241}
\expandafter\gdef\csname val@ppo.stats.500.game.meu_eliminated\endcsname{8.0078}
\expandafter\gdef\csname val@ppo.stats.500.game.meu_eliminated.ci_high\endcsname{9.8314}
\expandafter\gdef\csname val@ppo.stats.500.game.meu_eliminated.ci_low\endcsname{6.4981}
\expandafter\gdef\csname val@ppo.stats.500.game.rounds\endcsname{21.291}
\expandafter\gdef\csname val@ppo.stats.500.game.rounds.ci_high\endcsname{21.378}
\expandafter\gdef\csname val@ppo.stats.500.game.rounds.ci_low\endcsname{21.204}
\expandafter\gdef\csname val@ppo.stats.500.hovertac.first_round\endcsname{13.5}
\expandafter\gdef\csname val@ppo.stats.500.hovertac.per_game\endcsname{0.0048828}
\expandafter\gdef\csname val@ppo.stats.500.hovertac.per_game.ci_high\endcsname{0.0099405}
\expandafter\gdef\csname val@ppo.stats.500.hovertac.per_game.ci_low\endcsname{0}
\expandafter\gdef\csname val@ppo.stats.500.infotac_merlin.first_round\endcsname{none}
\expandafter\gdef\csname val@ppo.stats.500.infotac_merlin.per_game\endcsname{0}
\expandafter\gdef\csname val@ppo.stats.500.infotac_merlin.per_game.ci_high\endcsname{0}
\expandafter\gdef\csname val@ppo.stats.500.infotac_merlin.per_game.ci_low\endcsname{0}
\expandafter\gdef\csname val@ppo.stats.500.kill.akula.probability\endcsname{0}
\expandafter\gdef\csname val@ppo.stats.500.kill.akula.probability.ci_high\endcsname{0.37374}
\expandafter\gdef\csname val@ppo.stats.500.kill.akula.probability.ci_low\endcsname{0}
\expandafter\gdef\csname val@ppo.stats.500.kill.frigate.per_game\endcsname{0}
\expandafter\gdef\csname val@ppo.stats.500.kill.frigate.per_game.ci_high\endcsname{0}
\expandafter\gdef\csname val@ppo.stats.500.kill.frigate.per_game.ci_low\endcsname{0}
\expandafter\gdef\csname val@ppo.stats.500.kill.kilo.probability\endcsname{0}
\expandafter\gdef\csname val@ppo.stats.500.kill.kilo.probability.ci_high\endcsname{0.37374}
\expandafter\gdef\csname val@ppo.stats.500.kill.kilo.probability.ci_low\endcsname{0}
\expandafter\gdef\csname val@ppo.stats.500.kill.merchant.per_game\endcsname{0.2207}
\expandafter\gdef\csname val@ppo.stats.500.kill.merchant.per_game.ci_high\endcsname{0.2482}
\expandafter\gdef\csname val@ppo.stats.500.kill.merchant.per_game.ci_low\endcsname{0.19321}
\expandafter\gdef\csname val@ppo.stats.500.kill.nonsub.per_game\endcsname{0.019531}
\expandafter\gdef\csname val@ppo.stats.500.kill.nonsub.per_game.ci_high\endcsname{0.028433}
\expandafter\gdef\csname val@ppo.stats.500.kill.nonsub.per_game.ci_low\endcsname{0.010629}
\expandafter\gdef\csname val@ppo.stats.500.kill.wave.per_game\endcsname{0.080078}
\expandafter\gdef\csname val@ppo.stats.500.kill.wave.per_game.ci_high\endcsname{0.09671}
\expandafter\gdef\csname val@ppo.stats.500.kill.wave.per_game.ci_low\endcsname{0.063446}
\expandafter\gdef\csname val@ppo.stats.500.kills.cruise_missile.frigate\endcsname{0}
\expandafter\gdef\csname val@ppo.stats.500.kills.cruise_missile.frigate.ci_high\endcsname{0}
\expandafter\gdef\csname val@ppo.stats.500.kills.cruise_missile.frigate.ci_low\endcsname{0}
\expandafter\gdef\csname val@ppo.stats.500.kills.cruise_missile.merchant\endcsname{0}
\expandafter\gdef\csname val@ppo.stats.500.kills.cruise_missile.merchant.ci_high\endcsname{0}
\expandafter\gdef\csname val@ppo.stats.500.kills.cruise_missile.merchant.ci_low\endcsname{0}
\expandafter\gdef\csname val@ppo.stats.500.kills.cruise_missile.wave\endcsname{0}
\expandafter\gdef\csname val@ppo.stats.500.kills.cruise_missile.wave.ci_high\endcsname{0}
\expandafter\gdef\csname val@ppo.stats.500.kills.cruise_missile.wave.ci_low\endcsname{0}
\expandafter\gdef\csname val@ppo.stats.500.kills.hovertac.akula\endcsname{0}
\expandafter\gdef\csname val@ppo.stats.500.kills.hovertac.akula.ci_high\endcsname{0}
\expandafter\gdef\csname val@ppo.stats.500.kills.hovertac.akula.ci_low\endcsname{0}
\expandafter\gdef\csname val@ppo.stats.500.kills.hovertac.kilo\endcsname{0}
\expandafter\gdef\csname val@ppo.stats.500.kills.hovertac.kilo.ci_high\endcsname{0}
\expandafter\gdef\csname val@ppo.stats.500.kills.hovertac.kilo.ci_low\endcsname{0}
\expandafter\gdef\csname val@ppo.stats.500.kills.hovertac.nonsub\endcsname{0.0029297}
\expandafter\gdef\csname val@ppo.stats.500.kills.hovertac.nonsub.ci_high\endcsname{0.0062416}
\expandafter\gdef\csname val@ppo.stats.500.kills.hovertac.nonsub.ci_low\endcsname{0}
\expandafter\gdef\csname val@ppo.stats.500.kills.infotac_merlin.akula\endcsname{0}
\expandafter\gdef\csname val@ppo.stats.500.kills.infotac_merlin.akula.ci_high\endcsname{0}
\expandafter\gdef\csname val@ppo.stats.500.kills.infotac_merlin.akula.ci_low\endcsname{0}
\expandafter\gdef\csname val@ppo.stats.500.kills.infotac_merlin.kilo\endcsname{0}
\expandafter\gdef\csname val@ppo.stats.500.kills.infotac_merlin.kilo.ci_high\endcsname{0}
\expandafter\gdef\csname val@ppo.stats.500.kills.infotac_merlin.kilo.ci_low\endcsname{0}
\expandafter\gdef\csname val@ppo.stats.500.kills.infotac_merlin.nonsub\endcsname{0}
\expandafter\gdef\csname val@ppo.stats.500.kills.infotac_merlin.nonsub.ci_high\endcsname{0}
\expandafter\gdef\csname val@ppo.stats.500.kills.infotac_merlin.nonsub.ci_low\endcsname{0}
\expandafter\gdef\csname val@ppo.stats.500.kills.mtls.akula\endcsname{0}
\expandafter\gdef\csname val@ppo.stats.500.kills.mtls.akula.ci_high\endcsname{0}
\expandafter\gdef\csname val@ppo.stats.500.kills.mtls.akula.ci_low\endcsname{0}
\expandafter\gdef\csname val@ppo.stats.500.kills.mtls.kilo\endcsname{0}
\expandafter\gdef\csname val@ppo.stats.500.kills.mtls.kilo.ci_high\endcsname{0}
\expandafter\gdef\csname val@ppo.stats.500.kills.mtls.kilo.ci_low\endcsname{0}
\expandafter\gdef\csname val@ppo.stats.500.kills.mtls.nonsub\endcsname{0.016602}
\expandafter\gdef\csname val@ppo.stats.500.kills.mtls.nonsub.ci_high\endcsname{0.024431}
\expandafter\gdef\csname val@ppo.stats.500.kills.mtls.nonsub.ci_low\endcsname{0.0087718}
\expandafter\gdef\csname val@ppo.stats.500.kills.stingray_wildcat.akula\endcsname{0}
\expandafter\gdef\csname val@ppo.stats.500.kills.stingray_wildcat.akula.ci_high\endcsname{0}
\expandafter\gdef\csname val@ppo.stats.500.kills.stingray_wildcat.akula.ci_low\endcsname{0}
\expandafter\gdef\csname val@ppo.stats.500.kills.stingray_wildcat.kilo\endcsname{0}
\expandafter\gdef\csname val@ppo.stats.500.kills.stingray_wildcat.kilo.ci_high\endcsname{0}
\expandafter\gdef\csname val@ppo.stats.500.kills.stingray_wildcat.kilo.ci_low\endcsname{0}
\expandafter\gdef\csname val@ppo.stats.500.kills.stingray_wildcat.nonsub\endcsname{0}
\expandafter\gdef\csname val@ppo.stats.500.kills.stingray_wildcat.nonsub.ci_high\endcsname{0}
\expandafter\gdef\csname val@ppo.stats.500.kills.stingray_wildcat.nonsub.ci_low\endcsname{0}
\expandafter\gdef\csname val@ppo.stats.500.kills.torpedo_akula.frigate\endcsname{0}
\expandafter\gdef\csname val@ppo.stats.500.kills.torpedo_akula.frigate.ci_high\endcsname{0}
\expandafter\gdef\csname val@ppo.stats.500.kills.torpedo_akula.frigate.ci_low\endcsname{0}
\expandafter\gdef\csname val@ppo.stats.500.kills.torpedo_akula.merchant\endcsname{0.14258}
\expandafter\gdef\csname val@ppo.stats.500.kills.torpedo_akula.merchant.ci_high\endcsname{0.16533}
\expandafter\gdef\csname val@ppo.stats.500.kills.torpedo_akula.merchant.ci_low\endcsname{0.11982}
\expandafter\gdef\csname val@ppo.stats.500.kills.torpedo_akula.wave\endcsname{0.058594}
\expandafter\gdef\csname val@ppo.stats.500.kills.torpedo_akula.wave.ci_high\endcsname{0.072986}
\expandafter\gdef\csname val@ppo.stats.500.kills.torpedo_akula.wave.ci_low\endcsname{0.044202}
\expandafter\gdef\csname val@ppo.stats.500.kills.torpedo_kilo.frigate\endcsname{0}
\expandafter\gdef\csname val@ppo.stats.500.kills.torpedo_kilo.frigate.ci_high\endcsname{0}
\expandafter\gdef\csname val@ppo.stats.500.kills.torpedo_kilo.frigate.ci_low\endcsname{0}
\expandafter\gdef\csname val@ppo.stats.500.kills.torpedo_kilo.merchant\endcsname{0.078125}
\expandafter\gdef\csname val@ppo.stats.500.kills.torpedo_kilo.merchant.ci_high\endcsname{0.09457}
\expandafter\gdef\csname val@ppo.stats.500.kills.torpedo_kilo.merchant.ci_low\endcsname{0.06168}
\expandafter\gdef\csname val@ppo.stats.500.kills.torpedo_kilo.wave\endcsname{0.021484}
\expandafter\gdef\csname val@ppo.stats.500.kills.torpedo_kilo.wave.ci_high\endcsname{0.030369}
\expandafter\gdef\csname val@ppo.stats.500.kills.torpedo_kilo.wave.ci_low\endcsname{0.012599}
\expandafter\gdef\csname val@ppo.stats.500.lfas.first_round\endcsname{6.5879}
\expandafter\gdef\csname val@ppo.stats.500.lfas.per_game\endcsname{3.6943}
\expandafter\gdef\csname val@ppo.stats.500.lfas.per_game.ci_high\endcsname{3.8057}
\expandafter\gdef\csname val@ppo.stats.500.lfas.per_game.ci_low\endcsname{3.583}
\expandafter\gdef\csname val@ppo.stats.500.lfas_sub_contact.first_round\endcsname{none}
\expandafter\gdef\csname val@ppo.stats.500.lfas_sub_contact.per_game\endcsname{0}
\expandafter\gdef\csname val@ppo.stats.500.lfas_sub_contact.per_game.ci_high\endcsname{0}
\expandafter\gdef\csname val@ppo.stats.500.lfas_sub_contact.per_game.ci_low\endcsname{0}
\expandafter\gdef\csname val@ppo.stats.500.mast_exposure.first_round\endcsname{1.7578}
\expandafter\gdef\csname val@ppo.stats.500.mast_exposure.per_game\endcsname{18.029}
\expandafter\gdef\csname val@ppo.stats.500.mast_exposure.per_game.ci_high\endcsname{18.301}
\expandafter\gdef\csname val@ppo.stats.500.mast_exposure.per_game.ci_low\endcsname{17.758}
\expandafter\gdef\csname val@ppo.stats.500.merlin_launch.first_round\endcsname{5.2792}
\expandafter\gdef\csname val@ppo.stats.500.merlin_launch.per_game\endcsname{2.0225}
\expandafter\gdef\csname val@ppo.stats.500.merlin_launch.per_game.ci_high\endcsname{2.0657}
\expandafter\gdef\csname val@ppo.stats.500.merlin_launch.per_game.ci_low\endcsname{1.9792}
\expandafter\gdef\csname val@ppo.stats.500.merlin_launch_attempt.first_round\endcsname{3.5967}
\expandafter\gdef\csname val@ppo.stats.500.merlin_launch_attempt.per_game\endcsname{3.3613}
\expandafter\gdef\csname val@ppo.stats.500.merlin_launch_attempt.per_game.ci_high\endcsname{3.4455}
\expandafter\gdef\csname val@ppo.stats.500.merlin_launch_attempt.per_game.ci_low\endcsname{3.2772}
\expandafter\gdef\csname val@ppo.stats.500.merlin_lost.per_game\endcsname{1.3467}
\expandafter\gdef\csname val@ppo.stats.500.merlin_lost.per_game.ci_high\endcsname{1.3878}
\expandafter\gdef\csname val@ppo.stats.500.merlin_lost.per_game.ci_low\endcsname{1.3055}
\expandafter\gdef\csname val@ppo.stats.500.mtls.first_round\endcsname{12.06}
\expandafter\gdef\csname val@ppo.stats.500.mtls.per_game\endcsname{0.075195}
\expandafter\gdef\csname val@ppo.stats.500.mtls.per_game.ci_high\endcsname{0.096794}
\expandafter\gdef\csname val@ppo.stats.500.mtls.per_game.ci_low\endcsname{0.053597}
\expandafter\gdef\csname val@ppo.stats.500.periscope.first_round\endcsname{4.764}
\expandafter\gdef\csname val@ppo.stats.500.periscope.per_game\endcsname{5.8721}
\expandafter\gdef\csname val@ppo.stats.500.periscope.per_game.ci_high\endcsname{6.0119}
\expandafter\gdef\csname val@ppo.stats.500.periscope.per_game.ci_low\endcsname{5.7323}
\expandafter\gdef\csname val@ppo.stats.500.periscope_akula.first_round\endcsname{none}
\expandafter\gdef\csname val@ppo.stats.500.periscope_akula.per_game\endcsname{0}
\expandafter\gdef\csname val@ppo.stats.500.periscope_akula.per_game.ci_high\endcsname{0}
\expandafter\gdef\csname val@ppo.stats.500.periscope_akula.per_game.ci_low\endcsname{0}
\expandafter\gdef\csname val@ppo.stats.500.periscope_found.games\endcsname{33.496}
\expandafter\gdef\csname val@ppo.stats.500.periscope_found.games.ci_high\endcsname{36.444}
\expandafter\gdef\csname val@ppo.stats.500.periscope_found.games.ci_low\endcsname{30.672}
\expandafter\gdef\csname val@ppo.stats.500.periscope_found_meu.games\endcsname{9.7656}
\expandafter\gdef\csname val@ppo.stats.500.periscope_found_meu.games.ci_high\endcsname{11.737}
\expandafter\gdef\csname val@ppo.stats.500.periscope_found_meu.games.ci_low\endcsname{8.095}
\expandafter\gdef\csname val@ppo.stats.500.periscope_kilo.first_round\endcsname{4.764}
\expandafter\gdef\csname val@ppo.stats.500.periscope_kilo.per_game\endcsname{5.8721}
\expandafter\gdef\csname val@ppo.stats.500.periscope_kilo.per_game.ci_high\endcsname{6.0119}
\expandafter\gdef\csname val@ppo.stats.500.periscope_kilo.per_game.ci_low\endcsname{5.7323}
\expandafter\gdef\csname val@ppo.stats.500.rate.active_sonar_found\endcsname{12.779}
\expandafter\gdef\csname val@ppo.stats.500.rate.active_sonar_found.ci_high\endcsname{13.432}
\expandafter\gdef\csname val@ppo.stats.500.rate.active_sonar_found.ci_low\endcsname{12.154}
\expandafter\gdef\csname val@ppo.stats.500.rate.dip_sub_contact\endcsname{0.1703}
\expandafter\gdef\csname val@ppo.stats.500.rate.dip_sub_contact.ci_high\endcsname{0.39806}
\expandafter\gdef\csname val@ppo.stats.500.rate.dip_sub_contact.ci_low\endcsname{0.072763}
\expandafter\gdef\csname val@ppo.stats.500.rate.hit.cruise_missile\endcsname{0.089982}
\expandafter\gdef\csname val@ppo.stats.500.rate.hit.cruise_missile.ci_high\endcsname{0.26424}
\expandafter\gdef\csname val@ppo.stats.500.rate.hit.cruise_missile.ci_low\endcsname{0.030607}
\expandafter\gdef\csname val@ppo.stats.500.rate.hit.hovertac\endcsname{60}
\expandafter\gdef\csname val@ppo.stats.500.rate.hit.hovertac.ci_high\endcsname{88.238}
\expandafter\gdef\csname val@ppo.stats.500.rate.hit.hovertac.ci_low\endcsname{23.072}
\expandafter\gdef\csname val@ppo.stats.500.rate.hit.infotac_merlin\endcsname{none}
\expandafter\gdef\csname val@ppo.stats.500.rate.hit.mtls\endcsname{22.078}
\expandafter\gdef\csname val@ppo.stats.500.rate.hit.mtls.ci_high\endcsname{32.543}
\expandafter\gdef\csname val@ppo.stats.500.rate.hit.mtls.ci_low\endcsname{14.266}
\expandafter\gdef\csname val@ppo.stats.500.rate.hit.stingray_wildcat\endcsname{0}
\expandafter\gdef\csname val@ppo.stats.500.rate.hit.stingray_wildcat.ci_high\endcsname{79.345}
\expandafter\gdef\csname val@ppo.stats.500.rate.hit.stingray_wildcat.ci_low\endcsname{0}
\expandafter\gdef\csname val@ppo.stats.500.rate.hit.torpedo_akula\endcsname{2.0495}
\expandafter\gdef\csname val@ppo.stats.500.rate.hit.torpedo_akula.ci_high\endcsname{2.3454}
\expandafter\gdef\csname val@ppo.stats.500.rate.hit.torpedo_akula.ci_low\endcsname{1.7903}
\expandafter\gdef\csname val@ppo.stats.500.rate.hit.torpedo_kilo\endcsname{2.4555}
\expandafter\gdef\csname val@ppo.stats.500.rate.hit.torpedo_kilo.ci_high\endcsname{2.9719}
\expandafter\gdef\csname val@ppo.stats.500.rate.hit.torpedo_kilo.ci_low\endcsname{2.0269}
\expandafter\gdef\csname val@ppo.stats.500.rate.hovertac_share\endcsname{100}
\expandafter\gdef\csname val@ppo.stats.500.rate.hovertac_share.ci_high\endcsname{100}
\expandafter\gdef\csname val@ppo.stats.500.rate.hovertac_share.ci_low\endcsname{56.552}
\expandafter\gdef\csname val@ppo.stats.500.rate.lfas_sub_contact\endcsname{0}
\expandafter\gdef\csname val@ppo.stats.500.rate.lfas_sub_contact.ci_high\endcsname{0.10144}
\expandafter\gdef\csname val@ppo.stats.500.rate.lfas_sub_contact.ci_low\endcsname{0}
\expandafter\gdef\csname val@ppo.stats.500.rate.merlin_launch_success\endcsname{60.169}
\expandafter\gdef\csname val@ppo.stats.500.rate.merlin_launch_success.ci_high\endcsname{61.792}
\expandafter\gdef\csname val@ppo.stats.500.rate.merlin_launch_success.ci_low\endcsname{58.523}
\expandafter\gdef\csname val@ppo.stats.500.rate.periscope_found\endcsname{8.8808}
\expandafter\gdef\csname val@ppo.stats.500.rate.periscope_found.ci_high\endcsname{9.6263}
\expandafter\gdef\csname val@ppo.stats.500.rate.periscope_found.ci_low\endcsname{8.1878}
\expandafter\gdef\csname val@ppo.stats.500.rate.reclass_resolved\endcsname{50}
\expandafter\gdef\csname val@ppo.stats.500.rate.reclass_resolved.ci_high\endcsname{81.238}
\expandafter\gdef\csname val@ppo.stats.500.rate.reclass_resolved.ci_low\endcsname{18.762}
\expandafter\gdef\csname val@ppo.stats.500.rate.reclass_sub_share\endcsname{0}
\expandafter\gdef\csname val@ppo.stats.500.rate.reclass_sub_share.ci_high\endcsname{56.15}
\expandafter\gdef\csname val@ppo.stats.500.rate.reclass_sub_share.ci_low\endcsname{\ensuremath{5.5511 \times 10^{-15}}}
\expandafter\gdef\csname val@ppo.stats.500.rate.riser_detection\endcsname{0.27083}
\expandafter\gdef\csname val@ppo.stats.500.rate.riser_detection.ci_high\endcsname{0.35684}
\expandafter\gdef\csname val@ppo.stats.500.rate.riser_detection.ci_low\endcsname{0.2055}
\expandafter\gdef\csname val@ppo.stats.500.rate.slameye_detection\endcsname{0.20996}
\expandafter\gdef\csname val@ppo.stats.500.rate.slameye_detection.ci_high\endcsname{0.43278}
\expandafter\gdef\csname val@ppo.stats.500.rate.slameye_detection.ci_low\endcsname{0.10174}
\expandafter\gdef\csname val@ppo.stats.500.rate.wildcat_launch_success\endcsname{62.575}
\expandafter\gdef\csname val@ppo.stats.500.rate.wildcat_launch_success.ci_high\endcsname{64.672}
\expandafter\gdef\csname val@ppo.stats.500.rate.wildcat_launch_success.ci_low\endcsname{60.43}
\expandafter\gdef\csname val@ppo.stats.500.reclass_contacts.per_game\endcsname{0.0058594}
\expandafter\gdef\csname val@ppo.stats.500.reclass_contacts.per_game.ci_high\endcsname{0.010536}
\expandafter\gdef\csname val@ppo.stats.500.reclass_contacts.per_game.ci_low\endcsname{0.0011825}
\expandafter\gdef\csname val@ppo.stats.500.reclass_dip.first_round\endcsname{16}
\expandafter\gdef\csname val@ppo.stats.500.reclass_dip.per_game\endcsname{0.0058594}
\expandafter\gdef\csname val@ppo.stats.500.reclass_dip.per_game.ci_high\endcsname{0.010536}
\expandafter\gdef\csname val@ppo.stats.500.reclass_dip.per_game.ci_low\endcsname{0.0011825}
\expandafter\gdef\csname val@ppo.stats.500.reclass_to_nonsub.per_game\endcsname{0.0029297}
\expandafter\gdef\csname val@ppo.stats.500.reclass_to_nonsub.per_game.ci_high\endcsname{0.0062416}
\expandafter\gdef\csname val@ppo.stats.500.reclass_to_nonsub.per_game.ci_low\endcsname{0}
\expandafter\gdef\csname val@ppo.stats.500.reclass_to_sub.per_game\endcsname{0}
\expandafter\gdef\csname val@ppo.stats.500.reclass_to_sub.per_game.ci_high\endcsname{0}
\expandafter\gdef\csname val@ppo.stats.500.reclass_to_sub.per_game.ci_low\endcsname{0}
\expandafter\gdef\csname val@ppo.stats.500.reclass_unresolved.per_game\endcsname{0.0029297}
\expandafter\gdef\csname val@ppo.stats.500.reclass_unresolved.per_game.ci_high\endcsname{0.0062416}
\expandafter\gdef\csname val@ppo.stats.500.reclass_unresolved.per_game.ci_low\endcsname{0}
\expandafter\gdef\csname val@ppo.stats.500.riser_detection.first_round\endcsname{15.545}
\expandafter\gdef\csname val@ppo.stats.500.riser_detection.per_game\endcsname{0.048828}
\expandafter\gdef\csname val@ppo.stats.500.riser_detection.per_game.ci_high\endcsname{0.063607}
\expandafter\gdef\csname val@ppo.stats.500.riser_detection.per_game.ci_low\endcsname{0.03405}
\expandafter\gdef\csname val@ppo.stats.500.slameye_detection.first_round\endcsname{13.571}
\expandafter\gdef\csname val@ppo.stats.500.slameye_detection.per_game\endcsname{0.0068359}
\expandafter\gdef\csname val@ppo.stats.500.slameye_detection.per_game.ci_high\endcsname{0.011885}
\expandafter\gdef\csname val@ppo.stats.500.slameye_detection.per_game.ci_low\endcsname{0.0017868}
\expandafter\gdef\csname val@ppo.stats.500.snort.first_round\endcsname{none}
\expandafter\gdef\csname val@ppo.stats.500.snort.per_game\endcsname{0}
\expandafter\gdef\csname val@ppo.stats.500.snort.per_game.ci_high\endcsname{0}
\expandafter\gdef\csname val@ppo.stats.500.snort.per_game.ci_low\endcsname{0}
\expandafter\gdef\csname val@ppo.stats.500.stingray_merlin.first_round\endcsname{13.5}
\expandafter\gdef\csname val@ppo.stats.500.stingray_merlin.per_game\endcsname{0.0048828}
\expandafter\gdef\csname val@ppo.stats.500.stingray_merlin.per_game.ci_high\endcsname{0.0099405}
\expandafter\gdef\csname val@ppo.stats.500.stingray_merlin.per_game.ci_low\endcsname{0}
\expandafter\gdef\csname val@ppo.stats.500.stingray_wildcat.first_round\endcsname{6}
\expandafter\gdef\csname val@ppo.stats.500.stingray_wildcat.per_game\endcsname{\ensuremath{9.7656 \times 10^{-4}}}
\expandafter\gdef\csname val@ppo.stats.500.stingray_wildcat.per_game.ci_high\endcsname{0.0028906}
\expandafter\gdef\csname val@ppo.stats.500.stingray_wildcat.per_game.ci_low\endcsname{0}
\expandafter\gdef\csname val@ppo.stats.500.torpedo_akula.first_round\endcsname{4.5186}
\expandafter\gdef\csname val@ppo.stats.500.torpedo_akula.per_game\endcsname{9.8154}
\expandafter\gdef\csname val@ppo.stats.500.torpedo_akula.per_game.ci_high\endcsname{9.9865}
\expandafter\gdef\csname val@ppo.stats.500.torpedo_akula.per_game.ci_low\endcsname{9.6443}
\expandafter\gdef\csname val@ppo.stats.500.torpedo_kilo.first_round\endcsname{6.2435}
\expandafter\gdef\csname val@ppo.stats.500.torpedo_kilo.per_game\endcsname{4.0566}
\expandafter\gdef\csname val@ppo.stats.500.torpedo_kilo.per_game.ci_high\endcsname{4.18}
\expandafter\gdef\csname val@ppo.stats.500.torpedo_kilo.per_game.ci_low\endcsname{3.9332}
\expandafter\gdef\csname val@ppo.stats.500.unfinished_games\endcsname{0}
\expandafter\gdef\csname val@ppo.stats.500.wildcat_launch.first_round\endcsname{5.6486}
\expandafter\gdef\csname val@ppo.stats.500.wildcat_launch.per_game\endcsname{1.2197}
\expandafter\gdef\csname val@ppo.stats.500.wildcat_launch.per_game.ci_high\endcsname{1.2542}
\expandafter\gdef\csname val@ppo.stats.500.wildcat_launch.per_game.ci_low\endcsname{1.1853}
\expandafter\gdef\csname val@ppo.stats.500.wildcat_launch_attempt.first_round\endcsname{3.6689}
\expandafter\gdef\csname val@ppo.stats.500.wildcat_launch_attempt.per_game\endcsname{1.9492}
\expandafter\gdef\csname val@ppo.stats.500.wildcat_launch_attempt.per_game.ci_high\endcsname{2.0253}
\expandafter\gdef\csname val@ppo.stats.500.wildcat_launch_attempt.per_game.ci_low\endcsname{1.8731}
\expandafter\gdef\csname val@ppo.stats.500.wildcat_lost.per_game\endcsname{0.87207}
\expandafter\gdef\csname val@ppo.stats.500.wildcat_lost.per_game.ci_high\endcsname{0.89254}
\expandafter\gdef\csname val@ppo.stats.500.wildcat_lost.per_game.ci_low\endcsname{0.8516}
\expandafter\gdef\csname val@ppo.stats.500.wsm.first_round\endcsname{2.3213}
\expandafter\gdef\csname val@ppo.stats.500.wsm.per_game\endcsname{8.0684}
\expandafter\gdef\csname val@ppo.stats.500.wsm.per_game.ci_high\endcsname{8.2169}
\expandafter\gdef\csname val@ppo.stats.500.wsm.per_game.ci_low\endcsname{7.9199}
\expandafter\gdef\csname val@ppo.stats.epochs.0\endcsname{100}
\expandafter\gdef\csname val@ppo.stats.epochs.1\endcsname{200}
\expandafter\gdef\csname val@ppo.stats.epochs.2\endcsname{500}
\expandafter\gdef\csname val@ppo.stats.epochs.3\endcsname{2000}
\expandafter\gdef\csname val@ppo.stats.epochs.4\endcsname{4000}
\expandafter\gdef\csname val@ppo.stats.opt_action.adam_eps\endcsname{\ensuremath{1 \times 10^{-5}}}
\expandafter\gdef\csname val@ppo.stats.opt_action.learning_rate.BLUE\endcsname{\ensuremath{4.21 \times 10^{-5}}}
\expandafter\gdef\csname val@ppo.stats.opt_action.learning_rate.RED\endcsname{\ensuremath{1.3647 \times 10^{-5}}}
\expandafter\gdef\csname val@ppo.stats.opt_action.max_grad_norm\endcsname{0.5}
\expandafter\gdef\csname val@ppo.stats.opt_action.weight_decay\endcsname{\ensuremath{1 \times 10^{-4}}}
\expandafter\gdef\csname val@ppo.stats.opt_deploy.adam_eps\endcsname{\ensuremath{1 \times 10^{-5}}}
\expandafter\gdef\csname val@ppo.stats.opt_deploy.learning_rate\endcsname{\ensuremath{3 \times 10^{-4}}}
\expandafter\gdef\csname val@ppo.stats.opt_deploy.max_grad_norm\endcsname{0.5}
\expandafter\gdef\csname val@ppo.stats.params_action.action_encoding_dim\endcsname{128}
\expandafter\gdef\csname val@ppo.stats.params_action.board_dim\endcsname{256}
\expandafter\gdef\csname val@ppo.stats.params_action.cnn_channels.0\endcsname{32}
\expandafter\gdef\csname val@ppo.stats.params_action.cnn_channels.1\endcsname{64}
\expandafter\gdef\csname val@ppo.stats.params_action.cnn_channels.2\endcsname{64}
\expandafter\gdef\csname val@ppo.stats.params_action.cnn_kernel_size.0\endcsname{3}
\expandafter\gdef\csname val@ppo.stats.params_action.cnn_kernel_size.1\endcsname{3}
\expandafter\gdef\csname val@ppo.stats.params_action.cnn_layer_strides.0\endcsname{1}
\expandafter\gdef\csname val@ppo.stats.params_action.cnn_layer_strides.1\endcsname{2}
\expandafter\gdef\csname val@ppo.stats.params_action.cnn_layer_strides.2\endcsname{2}
\expandafter\gdef\csname val@ppo.stats.params_action.cnn_padding\endcsname{SAME}
\expandafter\gdef\csname val@ppo.stats.params_action.cnn_strides.0\endcsname{1}
\expandafter\gdef\csname val@ppo.stats.params_action.cnn_strides.1\endcsname{1}
\expandafter\gdef\csname val@ppo.stats.params_action.dtype\endcsname{float32}
\expandafter\gdef\csname val@ppo.stats.params_action.embedding_dim\endcsname{32}
\expandafter\gdef\csname val@ppo.stats.params_action.fusion_dims.0\endcsname{256}
\expandafter\gdef\csname val@ppo.stats.params_action.head_hidden_dim\endcsname{128}
\expandafter\gdef\csname val@ppo.stats.params_action.history_dim\endcsname{256}
\expandafter\gdef\csname val@ppo.stats.params_action.numeric_dims.0\endcsname{128}
\expandafter\gdef\csname val@ppo.stats.params_action.value_hidden_dim\endcsname{128}
\expandafter\gdef\csname val@ppo.stats.params_deploy.embedding_dim\endcsname{16}
\expandafter\gdef\csname val@ppo.stats.params_deploy.head_hidden_dim\endcsname{128}
\expandafter\gdef\csname val@ppo.stats.params_deploy.hidden_dims.0\endcsname{128}
\expandafter\gdef\csname val@ppo.stats.params_deploy.hidden_dims.1\endcsname{128}
\expandafter\gdef\csname val@ppo.stats.params_deploy.value_hidden_dim\endcsname{128}
\expandafter\gdef\csname val@ppo.stats.ppo.clip_epsilon\endcsname{0.2}
\expandafter\gdef\csname val@ppo.stats.ppo.data_kl_coefficient\endcsname{0}
\expandafter\gdef\csname val@ppo.stats.ppo.deployment_epochs\endcsname{4}
\expandafter\gdef\csname val@ppo.stats.ppo.deployment_minibatch_games\endcsname{32}
\expandafter\gdef\csname val@ppo.stats.ppo.entropy_coefficient.BLUE\endcsname{0.023786}
\expandafter\gdef\csname val@ppo.stats.ppo.entropy_coefficient.RED\endcsname{0.015309}
\expandafter\gdef\csname val@ppo.stats.ppo.gae_lambda\endcsname{0.95}
\expandafter\gdef\csname val@ppo.stats.ppo.gamma\endcsname{0.99}
\expandafter\gdef\csname val@ppo.stats.ppo.magnet_coefficient\endcsname{0}
\expandafter\gdef\csname val@ppo.stats.ppo.magnet_deploy_coefficient\endcsname{0}
\expandafter\gdef\csname val@ppo.stats.ppo.magnet_exponent\endcsname{0.3}
\expandafter\gdef\csname val@ppo.stats.ppo.minibatch_sequences\endcsname{64}
\expandafter\gdef\csname val@ppo.stats.ppo.normalize_advantages\endcsname{true}
\expandafter\gdef\csname val@ppo.stats.ppo.sequence_length\endcsname{16}
\expandafter\gdef\csname val@ppo.stats.ppo.target_kl\endcsname{0.03}
\expandafter\gdef\csname val@ppo.stats.ppo.value_clip_epsilon\endcsname{0.2}
\expandafter\gdef\csname val@ppo.stats.ppo.value_coefficient\endcsname{0.5}
\expandafter\gdef\csname val@ppo.stats.run.BLUE_full_info\endcsname{false}
\expandafter\gdef\csname val@ppo.stats.run.BLUE_method\endcsname{ppo\_baseline}
\expandafter\gdef\csname val@ppo.stats.run.RED_full_info\endcsname{false}
\expandafter\gdef\csname val@ppo.stats.run.RED_method\endcsname{ppo\_baseline}
\expandafter\gdef\csname val@ppo.stats.run.ataraxos_action_keep_fraction\endcsname{0.25}
\expandafter\gdef\csname val@ppo.stats.run.ataraxos_advantage_threshold\endcsname{0.01}
\expandafter\gdef\csname val@ppo.stats.run.batch_size\endcsname{256}
\expandafter\gdef\csname val@ppo.stats.run.epochs\endcsname{4000}
\expandafter\gdef\csname val@ppo.stats.run.evaluation.batch_size\endcsname{64}
\expandafter\gdef\csname val@ppo.stats.run.evaluation.chunk_steps\endcsname{16}
\expandafter\gdef\csname val@ppo.stats.run.evaluation.games\endcsname{64}
\expandafter\gdef\csname val@ppo.stats.run.evaluation.max_steps\endcsname{1440}
\expandafter\gdef\csname val@ppo.stats.run.evaluation.seed\endcsname{123}
\expandafter\gdef\csname val@ppo.stats.run.evaluation.top_p\endcsname{0.95}
\expandafter\gdef\csname val@ppo.stats.run.optimization_step_length\endcsname{128}
\expandafter\gdef\csname val@ppo.stats.run.reuse\endcsname{4}
\expandafter\gdef\csname val@ppo.stats.run.rollout_steps\endcsname{512}
\expandafter\gdef\csname val@ppo.stats.run.seed\endcsname{0}
\expandafter\gdef\csname val@ppo.stats.run.weight_averaging.decay\endcsname{0.9}
\expandafter\gdef\csname val@ppo.stats.run.weight_averaging.evaluate\endcsname{true}
\expandafter\gdef\csname val@ppo.stats.settings.batch_size\endcsname{64}
\expandafter\gdef\csname val@ppo.stats.settings.chunk_steps\endcsname{16}
\expandafter\gdef\csname val@ppo.stats.settings.games\endcsname{1024}
\expandafter\gdef\csname val@ppo.stats.settings.max_steps\endcsname{1440}
\expandafter\gdef\csname val@ppo.stats.settings.seed\endcsname{123}
\expandafter\gdef\csname val@ppo.stats.settings.top_p\endcsname{0.95}
\expandafter\gdef\csname val@ppo.stats.settings.weights\endcsname{current}

% Generated file: do not edit; it is overwritten by the next run.
% Game statistics of /home/felix-rydell/Desktop/Code and Programs/GIT/Ubåtsjakt/projekt-merlin/runs/ataraxos/y26_w48/06_Sunday/001, epochs [100, 200, 500, 2000, 4000] (current weights), 1024 games per epoch, top p 0.95
% stats.<epoch>.<use>.per_game: mean uses per game (.ci_low/.ci_high: 95% interval); .first_round: mean
% round of the first use; stats.<epoch>.rate.*: % of the denominator in summary.csv; stats.<epoch>.kill.*.
% Every key starts with the method tag 'ata': \val{ata.<key>}.
% Use: \input{this file} and
%   \newcommand{\val}[1]{\ifcsname val@#1\endcsname\csname val@#1\endcsname
%     \else\textbf{??\detokenize{#1}}\fi}

\expandafter\gdef\csname val@ata.stats.100.active_sonar.first_round\endcsname{6.4115}
\expandafter\gdef\csname val@ata.stats.100.active_sonar.per_game\endcsname{6.875}
\expandafter\gdef\csname val@ata.stats.100.active_sonar.per_game.ci_high\endcsname{7.0571}
\expandafter\gdef\csname val@ata.stats.100.active_sonar.per_game.ci_low\endcsname{6.6929}
\expandafter\gdef\csname val@ata.stats.100.active_sonar_akula.first_round\endcsname{8.4045}
\expandafter\gdef\csname val@ata.stats.100.active_sonar_akula.per_game\endcsname{2.6455}
\expandafter\gdef\csname val@ata.stats.100.active_sonar_akula.per_game.ci_high\endcsname{2.7422}
\expandafter\gdef\csname val@ata.stats.100.active_sonar_akula.per_game.ci_low\endcsname{2.5488}
\expandafter\gdef\csname val@ata.stats.100.active_sonar_found.games\endcsname{61.426}
\expandafter\gdef\csname val@ata.stats.100.active_sonar_found.games.ci_high\endcsname{64.359}
\expandafter\gdef\csname val@ata.stats.100.active_sonar_found.games.ci_low\endcsname{58.407}
\expandafter\gdef\csname val@ata.stats.100.active_sonar_kilo.first_round\endcsname{10.579}
\expandafter\gdef\csname val@ata.stats.100.active_sonar_kilo.per_game\endcsname{4.2295}
\expandafter\gdef\csname val@ata.stats.100.active_sonar_kilo.per_game.ci_high\endcsname{4.3534}
\expandafter\gdef\csname val@ata.stats.100.active_sonar_kilo.per_game.ci_low\endcsname{4.1056}
\expandafter\gdef\csname val@ata.stats.100.cruise_missile.first_round\endcsname{12.088}
\expandafter\gdef\csname val@ata.stats.100.cruise_missile.per_game\endcsname{1.5107}
\expandafter\gdef\csname val@ata.stats.100.cruise_missile.per_game.ci_high\endcsname{1.6316}
\expandafter\gdef\csname val@ata.stats.100.cruise_missile.per_game.ci_low\endcsname{1.3899}
\expandafter\gdef\csname val@ata.stats.100.dip.first_round\endcsname{none}
\expandafter\gdef\csname val@ata.stats.100.dip.per_game\endcsname{0}
\expandafter\gdef\csname val@ata.stats.100.dip.per_game.ci_high\endcsname{0}
\expandafter\gdef\csname val@ata.stats.100.dip.per_game.ci_low\endcsname{0}
\expandafter\gdef\csname val@ata.stats.100.dip_sub_contact.first_round\endcsname{none}
\expandafter\gdef\csname val@ata.stats.100.dip_sub_contact.per_game\endcsname{0}
\expandafter\gdef\csname val@ata.stats.100.dip_sub_contact.per_game.ci_high\endcsname{0}
\expandafter\gdef\csname val@ata.stats.100.dip_sub_contact.per_game.ci_low\endcsname{0}
\expandafter\gdef\csname val@ata.stats.100.finished_games\endcsname{1024}
\expandafter\gdef\csname val@ata.stats.100.game.blue_win\endcsname{87.891}
\expandafter\gdef\csname val@ata.stats.100.game.blue_win.ci_high\endcsname{89.748}
\expandafter\gdef\csname val@ata.stats.100.game.blue_win.ci_low\endcsname{85.75}
\expandafter\gdef\csname val@ata.stats.100.game.blue_win_all_subs_sunk\endcsname{0}
\expandafter\gdef\csname val@ata.stats.100.game.blue_win_all_subs_sunk.ci_high\endcsname{0.37374}
\expandafter\gdef\csname val@ata.stats.100.game.blue_win_all_subs_sunk.ci_low\endcsname{0}
\expandafter\gdef\csname val@ata.stats.100.game.goal_out_of_time\endcsname{0.87891}
\expandafter\gdef\csname val@ata.stats.100.game.goal_out_of_time.ci_high\endcsname{1.6619}
\expandafter\gdef\csname val@ata.stats.100.game.goal_out_of_time.ci_low\endcsname{0.46308}
\expandafter\gdef\csname val@ata.stats.100.game.meu_eliminated\endcsname{11.23}
\expandafter\gdef\csname val@ata.stats.100.game.meu_eliminated.ci_high\endcsname{13.311}
\expandafter\gdef\csname val@ata.stats.100.game.meu_eliminated.ci_low\endcsname{9.4397}
\expandafter\gdef\csname val@ata.stats.100.game.rounds\endcsname{21.085}
\expandafter\gdef\csname val@ata.stats.100.game.rounds.ci_high\endcsname{21.172}
\expandafter\gdef\csname val@ata.stats.100.game.rounds.ci_low\endcsname{20.998}
\expandafter\gdef\csname val@ata.stats.100.hovertac.first_round\endcsname{none}
\expandafter\gdef\csname val@ata.stats.100.hovertac.per_game\endcsname{0}
\expandafter\gdef\csname val@ata.stats.100.hovertac.per_game.ci_high\endcsname{0}
\expandafter\gdef\csname val@ata.stats.100.hovertac.per_game.ci_low\endcsname{0}
\expandafter\gdef\csname val@ata.stats.100.infotac_merlin.first_round\endcsname{none}
\expandafter\gdef\csname val@ata.stats.100.infotac_merlin.per_game\endcsname{0}
\expandafter\gdef\csname val@ata.stats.100.infotac_merlin.per_game.ci_high\endcsname{0}
\expandafter\gdef\csname val@ata.stats.100.infotac_merlin.per_game.ci_low\endcsname{0}
\expandafter\gdef\csname val@ata.stats.100.kill.akula.probability\endcsname{0}
\expandafter\gdef\csname val@ata.stats.100.kill.akula.probability.ci_high\endcsname{0.37374}
\expandafter\gdef\csname val@ata.stats.100.kill.akula.probability.ci_low\endcsname{0}
\expandafter\gdef\csname val@ata.stats.100.kill.frigate.per_game\endcsname{0}
\expandafter\gdef\csname val@ata.stats.100.kill.frigate.per_game.ci_high\endcsname{0}
\expandafter\gdef\csname val@ata.stats.100.kill.frigate.per_game.ci_low\endcsname{0}
\expandafter\gdef\csname val@ata.stats.100.kill.kilo.probability\endcsname{0}
\expandafter\gdef\csname val@ata.stats.100.kill.kilo.probability.ci_high\endcsname{0.37374}
\expandafter\gdef\csname val@ata.stats.100.kill.kilo.probability.ci_low\endcsname{0}
\expandafter\gdef\csname val@ata.stats.100.kill.merchant.per_game\endcsname{0.15234}
\expandafter\gdef\csname val@ata.stats.100.kill.merchant.per_game.ci_high\endcsname{0.17518}
\expandafter\gdef\csname val@ata.stats.100.kill.merchant.per_game.ci_low\endcsname{0.12951}
\expandafter\gdef\csname val@ata.stats.100.kill.nonsub.per_game\endcsname{0}
\expandafter\gdef\csname val@ata.stats.100.kill.nonsub.per_game.ci_high\endcsname{0}
\expandafter\gdef\csname val@ata.stats.100.kill.nonsub.per_game.ci_low\endcsname{0}
\expandafter\gdef\csname val@ata.stats.100.kill.wave.per_game\endcsname{0.1123}
\expandafter\gdef\csname val@ata.stats.100.kill.wave.per_game.ci_high\endcsname{0.13165}
\expandafter\gdef\csname val@ata.stats.100.kill.wave.per_game.ci_low\endcsname{0.092956}
\expandafter\gdef\csname val@ata.stats.100.kills.cruise_missile.frigate\endcsname{0}
\expandafter\gdef\csname val@ata.stats.100.kills.cruise_missile.frigate.ci_high\endcsname{0}
\expandafter\gdef\csname val@ata.stats.100.kills.cruise_missile.frigate.ci_low\endcsname{0}
\expandafter\gdef\csname val@ata.stats.100.kills.cruise_missile.merchant\endcsname{0}
\expandafter\gdef\csname val@ata.stats.100.kills.cruise_missile.merchant.ci_high\endcsname{0}
\expandafter\gdef\csname val@ata.stats.100.kills.cruise_missile.merchant.ci_low\endcsname{0}
\expandafter\gdef\csname val@ata.stats.100.kills.cruise_missile.wave\endcsname{0}
\expandafter\gdef\csname val@ata.stats.100.kills.cruise_missile.wave.ci_high\endcsname{0}
\expandafter\gdef\csname val@ata.stats.100.kills.cruise_missile.wave.ci_low\endcsname{0}
\expandafter\gdef\csname val@ata.stats.100.kills.hovertac.akula\endcsname{0}
\expandafter\gdef\csname val@ata.stats.100.kills.hovertac.akula.ci_high\endcsname{0}
\expandafter\gdef\csname val@ata.stats.100.kills.hovertac.akula.ci_low\endcsname{0}
\expandafter\gdef\csname val@ata.stats.100.kills.hovertac.kilo\endcsname{0}
\expandafter\gdef\csname val@ata.stats.100.kills.hovertac.kilo.ci_high\endcsname{0}
\expandafter\gdef\csname val@ata.stats.100.kills.hovertac.kilo.ci_low\endcsname{0}
\expandafter\gdef\csname val@ata.stats.100.kills.hovertac.nonsub\endcsname{0}
\expandafter\gdef\csname val@ata.stats.100.kills.hovertac.nonsub.ci_high\endcsname{0}
\expandafter\gdef\csname val@ata.stats.100.kills.hovertac.nonsub.ci_low\endcsname{0}
\expandafter\gdef\csname val@ata.stats.100.kills.infotac_merlin.akula\endcsname{0}
\expandafter\gdef\csname val@ata.stats.100.kills.infotac_merlin.akula.ci_high\endcsname{0}
\expandafter\gdef\csname val@ata.stats.100.kills.infotac_merlin.akula.ci_low\endcsname{0}
\expandafter\gdef\csname val@ata.stats.100.kills.infotac_merlin.kilo\endcsname{0}
\expandafter\gdef\csname val@ata.stats.100.kills.infotac_merlin.kilo.ci_high\endcsname{0}
\expandafter\gdef\csname val@ata.stats.100.kills.infotac_merlin.kilo.ci_low\endcsname{0}
\expandafter\gdef\csname val@ata.stats.100.kills.infotac_merlin.nonsub\endcsname{0}
\expandafter\gdef\csname val@ata.stats.100.kills.infotac_merlin.nonsub.ci_high\endcsname{0}
\expandafter\gdef\csname val@ata.stats.100.kills.infotac_merlin.nonsub.ci_low\endcsname{0}
\expandafter\gdef\csname val@ata.stats.100.kills.mtls.akula\endcsname{0}
\expandafter\gdef\csname val@ata.stats.100.kills.mtls.akula.ci_high\endcsname{0}
\expandafter\gdef\csname val@ata.stats.100.kills.mtls.akula.ci_low\endcsname{0}
\expandafter\gdef\csname val@ata.stats.100.kills.mtls.kilo\endcsname{0}
\expandafter\gdef\csname val@ata.stats.100.kills.mtls.kilo.ci_high\endcsname{0}
\expandafter\gdef\csname val@ata.stats.100.kills.mtls.kilo.ci_low\endcsname{0}
\expandafter\gdef\csname val@ata.stats.100.kills.mtls.nonsub\endcsname{0}
\expandafter\gdef\csname val@ata.stats.100.kills.mtls.nonsub.ci_high\endcsname{0}
\expandafter\gdef\csname val@ata.stats.100.kills.mtls.nonsub.ci_low\endcsname{0}
\expandafter\gdef\csname val@ata.stats.100.kills.stingray_wildcat.akula\endcsname{0}
\expandafter\gdef\csname val@ata.stats.100.kills.stingray_wildcat.akula.ci_high\endcsname{0}
\expandafter\gdef\csname val@ata.stats.100.kills.stingray_wildcat.akula.ci_low\endcsname{0}
\expandafter\gdef\csname val@ata.stats.100.kills.stingray_wildcat.kilo\endcsname{0}
\expandafter\gdef\csname val@ata.stats.100.kills.stingray_wildcat.kilo.ci_high\endcsname{0}
\expandafter\gdef\csname val@ata.stats.100.kills.stingray_wildcat.kilo.ci_low\endcsname{0}
\expandafter\gdef\csname val@ata.stats.100.kills.stingray_wildcat.nonsub\endcsname{0}
\expandafter\gdef\csname val@ata.stats.100.kills.stingray_wildcat.nonsub.ci_high\endcsname{0}
\expandafter\gdef\csname val@ata.stats.100.kills.stingray_wildcat.nonsub.ci_low\endcsname{0}
\expandafter\gdef\csname val@ata.stats.100.kills.torpedo_akula.frigate\endcsname{0}
\expandafter\gdef\csname val@ata.stats.100.kills.torpedo_akula.frigate.ci_high\endcsname{0}
\expandafter\gdef\csname val@ata.stats.100.kills.torpedo_akula.frigate.ci_low\endcsname{0}
\expandafter\gdef\csname val@ata.stats.100.kills.torpedo_akula.merchant\endcsname{0.019531}
\expandafter\gdef\csname val@ata.stats.100.kills.torpedo_akula.merchant.ci_high\endcsname{0.028011}
\expandafter\gdef\csname val@ata.stats.100.kills.torpedo_akula.merchant.ci_low\endcsname{0.011051}
\expandafter\gdef\csname val@ata.stats.100.kills.torpedo_akula.wave\endcsname{0.011719}
\expandafter\gdef\csname val@ata.stats.100.kills.torpedo_akula.wave.ci_high\endcsname{0.018313}
\expandafter\gdef\csname val@ata.stats.100.kills.torpedo_akula.wave.ci_low\endcsname{0.0051241}
\expandafter\gdef\csname val@ata.stats.100.kills.torpedo_kilo.frigate\endcsname{0}
\expandafter\gdef\csname val@ata.stats.100.kills.torpedo_kilo.frigate.ci_high\endcsname{0}
\expandafter\gdef\csname val@ata.stats.100.kills.torpedo_kilo.frigate.ci_low\endcsname{0}
\expandafter\gdef\csname val@ata.stats.100.kills.torpedo_kilo.merchant\endcsname{0.13281}
\expandafter\gdef\csname val@ata.stats.100.kills.torpedo_kilo.merchant.ci_high\endcsname{0.15413}
\expandafter\gdef\csname val@ata.stats.100.kills.torpedo_kilo.merchant.ci_low\endcsname{0.11149}
\expandafter\gdef\csname val@ata.stats.100.kills.torpedo_kilo.wave\endcsname{0.10059}
\expandafter\gdef\csname val@ata.stats.100.kills.torpedo_kilo.wave.ci_high\endcsname{0.11902}
\expandafter\gdef\csname val@ata.stats.100.kills.torpedo_kilo.wave.ci_low\endcsname{0.082155}
\expandafter\gdef\csname val@ata.stats.100.lfas.first_round\endcsname{9.5506}
\expandafter\gdef\csname val@ata.stats.100.lfas.per_game\endcsname{0.47559}
\expandafter\gdef\csname val@ata.stats.100.lfas.per_game.ci_high\endcsname{0.51795}
\expandafter\gdef\csname val@ata.stats.100.lfas.per_game.ci_low\endcsname{0.43322}
\expandafter\gdef\csname val@ata.stats.100.lfas_sub_contact.first_round\endcsname{none}
\expandafter\gdef\csname val@ata.stats.100.lfas_sub_contact.per_game\endcsname{0}
\expandafter\gdef\csname val@ata.stats.100.lfas_sub_contact.per_game.ci_high\endcsname{0}
\expandafter\gdef\csname val@ata.stats.100.lfas_sub_contact.per_game.ci_low\endcsname{0}
\expandafter\gdef\csname val@ata.stats.100.mast_exposure.first_round\endcsname{1.5049}
\expandafter\gdef\csname val@ata.stats.100.mast_exposure.per_game\endcsname{27.519}
\expandafter\gdef\csname val@ata.stats.100.mast_exposure.per_game.ci_high\endcsname{27.879}
\expandafter\gdef\csname val@ata.stats.100.mast_exposure.per_game.ci_low\endcsname{27.158}
\expandafter\gdef\csname val@ata.stats.100.merlin_launch.first_round\endcsname{none}
\expandafter\gdef\csname val@ata.stats.100.merlin_launch.per_game\endcsname{0}
\expandafter\gdef\csname val@ata.stats.100.merlin_launch.per_game.ci_high\endcsname{0}
\expandafter\gdef\csname val@ata.stats.100.merlin_launch.per_game.ci_low\endcsname{0}
\expandafter\gdef\csname val@ata.stats.100.merlin_launch_attempt.first_round\endcsname{none}
\expandafter\gdef\csname val@ata.stats.100.merlin_launch_attempt.per_game\endcsname{0}
\expandafter\gdef\csname val@ata.stats.100.merlin_launch_attempt.per_game.ci_high\endcsname{0}
\expandafter\gdef\csname val@ata.stats.100.merlin_launch_attempt.per_game.ci_low\endcsname{0}
\expandafter\gdef\csname val@ata.stats.100.merlin_lost.per_game\endcsname{0}
\expandafter\gdef\csname val@ata.stats.100.merlin_lost.per_game.ci_high\endcsname{0}
\expandafter\gdef\csname val@ata.stats.100.merlin_lost.per_game.ci_low\endcsname{0}
\expandafter\gdef\csname val@ata.stats.100.mtls.first_round\endcsname{6}
\expandafter\gdef\csname val@ata.stats.100.mtls.per_game\endcsname{0.0019531}
\expandafter\gdef\csname val@ata.stats.100.mtls.per_game.ci_high\endcsname{0.0046586}
\expandafter\gdef\csname val@ata.stats.100.mtls.per_game.ci_low\endcsname{0}
\expandafter\gdef\csname val@ata.stats.100.periscope.first_round\endcsname{4.9707}
\expandafter\gdef\csname val@ata.stats.100.periscope.per_game\endcsname{6.4902}
\expandafter\gdef\csname val@ata.stats.100.periscope.per_game.ci_high\endcsname{6.6397}
\expandafter\gdef\csname val@ata.stats.100.periscope.per_game.ci_low\endcsname{6.3407}
\expandafter\gdef\csname val@ata.stats.100.periscope_akula.first_round\endcsname{none}
\expandafter\gdef\csname val@ata.stats.100.periscope_akula.per_game\endcsname{0}
\expandafter\gdef\csname val@ata.stats.100.periscope_akula.per_game.ci_high\endcsname{0}
\expandafter\gdef\csname val@ata.stats.100.periscope_akula.per_game.ci_low\endcsname{0}
\expandafter\gdef\csname val@ata.stats.100.periscope_found.games\endcsname{41.797}
\expandafter\gdef\csname val@ata.stats.100.periscope_found.games.ci_high\endcsname{44.843}
\expandafter\gdef\csname val@ata.stats.100.periscope_found.games.ci_low\endcsname{38.812}
\expandafter\gdef\csname val@ata.stats.100.periscope_found_meu.games\endcsname{19.531}
\expandafter\gdef\csname val@ata.stats.100.periscope_found_meu.games.ci_high\endcsname{22.071}
\expandafter\gdef\csname val@ata.stats.100.periscope_found_meu.games.ci_low\endcsname{17.219}
\expandafter\gdef\csname val@ata.stats.100.periscope_kilo.first_round\endcsname{4.9707}
\expandafter\gdef\csname val@ata.stats.100.periscope_kilo.per_game\endcsname{6.4902}
\expandafter\gdef\csname val@ata.stats.100.periscope_kilo.per_game.ci_high\endcsname{6.6397}
\expandafter\gdef\csname val@ata.stats.100.periscope_kilo.per_game.ci_low\endcsname{6.3407}
\expandafter\gdef\csname val@ata.stats.100.rate.active_sonar_found\endcsname{20.44}
\expandafter\gdef\csname val@ata.stats.100.rate.active_sonar_found.ci_high\endcsname{21.398}
\expandafter\gdef\csname val@ata.stats.100.rate.active_sonar_found.ci_low\endcsname{19.515}
\expandafter\gdef\csname val@ata.stats.100.rate.dip_sub_contact\endcsname{none}
\expandafter\gdef\csname val@ata.stats.100.rate.hit.cruise_missile\endcsname{0.32321}
\expandafter\gdef\csname val@ata.stats.100.rate.hit.cruise_missile.ci_high\endcsname{0.75438}
\expandafter\gdef\csname val@ata.stats.100.rate.hit.cruise_missile.ci_low\endcsname{0.13813}
\expandafter\gdef\csname val@ata.stats.100.rate.hit.hovertac\endcsname{none}
\expandafter\gdef\csname val@ata.stats.100.rate.hit.infotac_merlin\endcsname{none}
\expandafter\gdef\csname val@ata.stats.100.rate.hit.mtls\endcsname{0}
\expandafter\gdef\csname val@ata.stats.100.rate.hit.mtls.ci_high\endcsname{65.762}
\expandafter\gdef\csname val@ata.stats.100.rate.hit.mtls.ci_low\endcsname{0}
\expandafter\gdef\csname val@ata.stats.100.rate.hit.stingray_wildcat\endcsname{none}
\expandafter\gdef\csname val@ata.stats.100.rate.hit.torpedo_akula\endcsname{1.5905}
\expandafter\gdef\csname val@ata.stats.100.rate.hit.torpedo_akula.ci_high\endcsname{2.2366}
\expandafter\gdef\csname val@ata.stats.100.rate.hit.torpedo_akula.ci_low\endcsname{1.1288}
\expandafter\gdef\csname val@ata.stats.100.rate.hit.torpedo_kilo\endcsname{3.8742}
\expandafter\gdef\csname val@ata.stats.100.rate.hit.torpedo_kilo.ci_high\endcsname{4.3852}
\expandafter\gdef\csname val@ata.stats.100.rate.hit.torpedo_kilo.ci_low\endcsname{3.4206}
\expandafter\gdef\csname val@ata.stats.100.rate.hovertac_share\endcsname{none}
\expandafter\gdef\csname val@ata.stats.100.rate.lfas_sub_contact\endcsname{0}
\expandafter\gdef\csname val@ata.stats.100.rate.lfas_sub_contact.ci_high\endcsname{0.78263}
\expandafter\gdef\csname val@ata.stats.100.rate.lfas_sub_contact.ci_low\endcsname{0}
\expandafter\gdef\csname val@ata.stats.100.rate.merlin_launch_success\endcsname{none}
\expandafter\gdef\csname val@ata.stats.100.rate.periscope_found\endcsname{10.864}
\expandafter\gdef\csname val@ata.stats.100.rate.periscope_found.ci_high\endcsname{11.635}
\expandafter\gdef\csname val@ata.stats.100.rate.periscope_found.ci_low\endcsname{10.138}
\expandafter\gdef\csname val@ata.stats.100.rate.reclass_resolved\endcsname{none}
\expandafter\gdef\csname val@ata.stats.100.rate.reclass_sub_share\endcsname{none}
\expandafter\gdef\csname val@ata.stats.100.rate.riser_detection\endcsname{0}
\expandafter\gdef\csname val@ata.stats.100.rate.riser_detection.ci_high\endcsname{0.01363}
\expandafter\gdef\csname val@ata.stats.100.rate.riser_detection.ci_low\endcsname{0}
\expandafter\gdef\csname val@ata.stats.100.rate.slameye_detection\endcsname{0}
\expandafter\gdef\csname val@ata.stats.100.rate.slameye_detection.ci_high\endcsname{0.2477}
\expandafter\gdef\csname val@ata.stats.100.rate.slameye_detection.ci_low\endcsname{0}
\expandafter\gdef\csname val@ata.stats.100.rate.wildcat_launch_success\endcsname{62.415}
\expandafter\gdef\csname val@ata.stats.100.rate.wildcat_launch_success.ci_high\endcsname{65.326}
\expandafter\gdef\csname val@ata.stats.100.rate.wildcat_launch_success.ci_low\endcsname{59.411}
\expandafter\gdef\csname val@ata.stats.100.reclass_contacts.per_game\endcsname{0}
\expandafter\gdef\csname val@ata.stats.100.reclass_contacts.per_game.ci_high\endcsname{0}
\expandafter\gdef\csname val@ata.stats.100.reclass_contacts.per_game.ci_low\endcsname{0}
\expandafter\gdef\csname val@ata.stats.100.reclass_dip.first_round\endcsname{none}
\expandafter\gdef\csname val@ata.stats.100.reclass_dip.per_game\endcsname{0}
\expandafter\gdef\csname val@ata.stats.100.reclass_dip.per_game.ci_high\endcsname{0}
\expandafter\gdef\csname val@ata.stats.100.reclass_dip.per_game.ci_low\endcsname{0}
\expandafter\gdef\csname val@ata.stats.100.reclass_to_nonsub.per_game\endcsname{0}
\expandafter\gdef\csname val@ata.stats.100.reclass_to_nonsub.per_game.ci_high\endcsname{0}
\expandafter\gdef\csname val@ata.stats.100.reclass_to_nonsub.per_game.ci_low\endcsname{0}
\expandafter\gdef\csname val@ata.stats.100.reclass_to_sub.per_game\endcsname{0}
\expandafter\gdef\csname val@ata.stats.100.reclass_to_sub.per_game.ci_high\endcsname{0}
\expandafter\gdef\csname val@ata.stats.100.reclass_to_sub.per_game.ci_low\endcsname{0}
\expandafter\gdef\csname val@ata.stats.100.reclass_unresolved.per_game\endcsname{0}
\expandafter\gdef\csname val@ata.stats.100.reclass_unresolved.per_game.ci_high\endcsname{0}
\expandafter\gdef\csname val@ata.stats.100.reclass_unresolved.per_game.ci_low\endcsname{0}
\expandafter\gdef\csname val@ata.stats.100.riser_detection.first_round\endcsname{none}
\expandafter\gdef\csname val@ata.stats.100.riser_detection.per_game\endcsname{0}
\expandafter\gdef\csname val@ata.stats.100.riser_detection.per_game.ci_high\endcsname{0}
\expandafter\gdef\csname val@ata.stats.100.riser_detection.per_game.ci_low\endcsname{0}
\expandafter\gdef\csname val@ata.stats.100.slameye_detection.first_round\endcsname{none}
\expandafter\gdef\csname val@ata.stats.100.slameye_detection.per_game\endcsname{0}
\expandafter\gdef\csname val@ata.stats.100.slameye_detection.per_game.ci_high\endcsname{0}
\expandafter\gdef\csname val@ata.stats.100.slameye_detection.per_game.ci_low\endcsname{0}
\expandafter\gdef\csname val@ata.stats.100.snort.first_round\endcsname{none}
\expandafter\gdef\csname val@ata.stats.100.snort.per_game\endcsname{0}
\expandafter\gdef\csname val@ata.stats.100.snort.per_game.ci_high\endcsname{0}
\expandafter\gdef\csname val@ata.stats.100.snort.per_game.ci_low\endcsname{0}
\expandafter\gdef\csname val@ata.stats.100.stingray_merlin.first_round\endcsname{none}
\expandafter\gdef\csname val@ata.stats.100.stingray_merlin.per_game\endcsname{0}
\expandafter\gdef\csname val@ata.stats.100.stingray_merlin.per_game.ci_high\endcsname{0}
\expandafter\gdef\csname val@ata.stats.100.stingray_merlin.per_game.ci_low\endcsname{0}
\expandafter\gdef\csname val@ata.stats.100.stingray_wildcat.first_round\endcsname{none}
\expandafter\gdef\csname val@ata.stats.100.stingray_wildcat.per_game\endcsname{0}
\expandafter\gdef\csname val@ata.stats.100.stingray_wildcat.per_game.ci_high\endcsname{0}
\expandafter\gdef\csname val@ata.stats.100.stingray_wildcat.per_game.ci_low\endcsname{0}
\expandafter\gdef\csname val@ata.stats.100.torpedo_akula.first_round\endcsname{10.227}
\expandafter\gdef\csname val@ata.stats.100.torpedo_akula.per_game\endcsname{1.9648}
\expandafter\gdef\csname val@ata.stats.100.torpedo_akula.per_game.ci_high\endcsname{2.0621}
\expandafter\gdef\csname val@ata.stats.100.torpedo_akula.per_game.ci_low\endcsname{1.8676}
\expandafter\gdef\csname val@ata.stats.100.torpedo_kilo.first_round\endcsname{13.596}
\expandafter\gdef\csname val@ata.stats.100.torpedo_kilo.per_game\endcsname{6.0244}
\expandafter\gdef\csname val@ata.stats.100.torpedo_kilo.per_game.ci_high\endcsname{6.1954}
\expandafter\gdef\csname val@ata.stats.100.torpedo_kilo.per_game.ci_low\endcsname{5.8535}
\expandafter\gdef\csname val@ata.stats.100.unfinished_games\endcsname{0}
\expandafter\gdef\csname val@ata.stats.100.wildcat_launch.first_round\endcsname{7.7379}
\expandafter\gdef\csname val@ata.stats.100.wildcat_launch.per_game\endcsname{0.62598}
\expandafter\gdef\csname val@ata.stats.100.wildcat_launch.per_game.ci_high\endcsname{0.65846}
\expandafter\gdef\csname val@ata.stats.100.wildcat_launch.per_game.ci_low\endcsname{0.59349}
\expandafter\gdef\csname val@ata.stats.100.wildcat_launch_attempt.first_round\endcsname{7.1866}
\expandafter\gdef\csname val@ata.stats.100.wildcat_launch_attempt.per_game\endcsname{1.0029}
\expandafter\gdef\csname val@ata.stats.100.wildcat_launch_attempt.per_game.ci_high\endcsname{1.0447}
\expandafter\gdef\csname val@ata.stats.100.wildcat_launch_attempt.per_game.ci_low\endcsname{0.96119}
\expandafter\gdef\csname val@ata.stats.100.wildcat_lost.per_game\endcsname{0.49805}
\expandafter\gdef\csname val@ata.stats.100.wildcat_lost.per_game.ci_high\endcsname{0.52869}
\expandafter\gdef\csname val@ata.stats.100.wildcat_lost.per_game.ci_low\endcsname{0.46741}
\expandafter\gdef\csname val@ata.stats.100.wsm.first_round\endcsname{1.6973}
\expandafter\gdef\csname val@ata.stats.100.wsm.per_game\endcsname{13.246}
\expandafter\gdef\csname val@ata.stats.100.wsm.per_game.ci_high\endcsname{13.439}
\expandafter\gdef\csname val@ata.stats.100.wsm.per_game.ci_low\endcsname{13.053}
\expandafter\gdef\csname val@ata.stats.200.active_sonar.first_round\endcsname{5.4521}
\expandafter\gdef\csname val@ata.stats.200.active_sonar.per_game\endcsname{10.498}
\expandafter\gdef\csname val@ata.stats.200.active_sonar.per_game.ci_high\endcsname{10.816}
\expandafter\gdef\csname val@ata.stats.200.active_sonar.per_game.ci_low\endcsname{10.18}
\expandafter\gdef\csname val@ata.stats.200.active_sonar_akula.first_round\endcsname{5.8471}
\expandafter\gdef\csname val@ata.stats.200.active_sonar_akula.per_game\endcsname{6.2041}
\expandafter\gdef\csname val@ata.stats.200.active_sonar_akula.per_game.ci_high\endcsname{6.3744}
\expandafter\gdef\csname val@ata.stats.200.active_sonar_akula.per_game.ci_low\endcsname{6.0338}
\expandafter\gdef\csname val@ata.stats.200.active_sonar_found.games\endcsname{67.48}
\expandafter\gdef\csname val@ata.stats.200.active_sonar_found.games.ci_high\endcsname{70.28}
\expandafter\gdef\csname val@ata.stats.200.active_sonar_found.games.ci_low\endcsname{64.551}
\expandafter\gdef\csname val@ata.stats.200.active_sonar_kilo.first_round\endcsname{13.139}
\expandafter\gdef\csname val@ata.stats.200.active_sonar_kilo.per_game\endcsname{4.2939}
\expandafter\gdef\csname val@ata.stats.200.active_sonar_kilo.per_game.ci_high\endcsname{4.4606}
\expandafter\gdef\csname val@ata.stats.200.active_sonar_kilo.per_game.ci_low\endcsname{4.1273}
\expandafter\gdef\csname val@ata.stats.200.cruise_missile.first_round\endcsname{12.693}
\expandafter\gdef\csname val@ata.stats.200.cruise_missile.per_game\endcsname{12.67}
\expandafter\gdef\csname val@ata.stats.200.cruise_missile.per_game.ci_high\endcsname{12.906}
\expandafter\gdef\csname val@ata.stats.200.cruise_missile.per_game.ci_low\endcsname{12.434}
\expandafter\gdef\csname val@ata.stats.200.dip.first_round\endcsname{12.68}
\expandafter\gdef\csname val@ata.stats.200.dip.per_game\endcsname{0.026367}
\expandafter\gdef\csname val@ata.stats.200.dip.per_game.ci_high\endcsname{0.036906}
\expandafter\gdef\csname val@ata.stats.200.dip.per_game.ci_low\endcsname{0.015828}
\expandafter\gdef\csname val@ata.stats.200.dip_sub_contact.first_round\endcsname{none}
\expandafter\gdef\csname val@ata.stats.200.dip_sub_contact.per_game\endcsname{0}
\expandafter\gdef\csname val@ata.stats.200.dip_sub_contact.per_game.ci_high\endcsname{0}
\expandafter\gdef\csname val@ata.stats.200.dip_sub_contact.per_game.ci_low\endcsname{0}
\expandafter\gdef\csname val@ata.stats.200.finished_games\endcsname{1024}
\expandafter\gdef\csname val@ata.stats.200.game.blue_win\endcsname{85.938}
\expandafter\gdef\csname val@ata.stats.200.game.blue_win.ci_high\endcsname{87.933}
\expandafter\gdef\csname val@ata.stats.200.game.blue_win.ci_low\endcsname{83.674}
\expandafter\gdef\csname val@ata.stats.200.game.blue_win_all_subs_sunk\endcsname{0}
\expandafter\gdef\csname val@ata.stats.200.game.blue_win_all_subs_sunk.ci_high\endcsname{0.37374}
\expandafter\gdef\csname val@ata.stats.200.game.blue_win_all_subs_sunk.ci_low\endcsname{0}
\expandafter\gdef\csname val@ata.stats.200.game.goal_out_of_time\endcsname{0}
\expandafter\gdef\csname val@ata.stats.200.game.goal_out_of_time.ci_high\endcsname{0.37374}
\expandafter\gdef\csname val@ata.stats.200.game.goal_out_of_time.ci_low\endcsname{0}
\expandafter\gdef\csname val@ata.stats.200.game.meu_eliminated\endcsname{14.062}
\expandafter\gdef\csname val@ata.stats.200.game.meu_eliminated.ci_high\endcsname{16.326}
\expandafter\gdef\csname val@ata.stats.200.game.meu_eliminated.ci_low\endcsname{12.067}
\expandafter\gdef\csname val@ata.stats.200.game.rounds\endcsname{20.141}
\expandafter\gdef\csname val@ata.stats.200.game.rounds.ci_high\endcsname{20.217}
\expandafter\gdef\csname val@ata.stats.200.game.rounds.ci_low\endcsname{20.064}
\expandafter\gdef\csname val@ata.stats.200.hovertac.first_round\endcsname{none}
\expandafter\gdef\csname val@ata.stats.200.hovertac.per_game\endcsname{0}
\expandafter\gdef\csname val@ata.stats.200.hovertac.per_game.ci_high\endcsname{0}
\expandafter\gdef\csname val@ata.stats.200.hovertac.per_game.ci_low\endcsname{0}
\expandafter\gdef\csname val@ata.stats.200.infotac_merlin.first_round\endcsname{none}
\expandafter\gdef\csname val@ata.stats.200.infotac_merlin.per_game\endcsname{0}
\expandafter\gdef\csname val@ata.stats.200.infotac_merlin.per_game.ci_high\endcsname{0}
\expandafter\gdef\csname val@ata.stats.200.infotac_merlin.per_game.ci_low\endcsname{0}
\expandafter\gdef\csname val@ata.stats.200.kill.akula.probability\endcsname{0}
\expandafter\gdef\csname val@ata.stats.200.kill.akula.probability.ci_high\endcsname{0.37374}
\expandafter\gdef\csname val@ata.stats.200.kill.akula.probability.ci_low\endcsname{0}
\expandafter\gdef\csname val@ata.stats.200.kill.frigate.per_game\endcsname{0.0019531}
\expandafter\gdef\csname val@ata.stats.200.kill.frigate.per_game.ci_high\endcsname{0.0046586}
\expandafter\gdef\csname val@ata.stats.200.kill.frigate.per_game.ci_low\endcsname{0}
\expandafter\gdef\csname val@ata.stats.200.kill.kilo.probability\endcsname{0}
\expandafter\gdef\csname val@ata.stats.200.kill.kilo.probability.ci_high\endcsname{0.37374}
\expandafter\gdef\csname val@ata.stats.200.kill.kilo.probability.ci_low\endcsname{0}
\expandafter\gdef\csname val@ata.stats.200.kill.merchant.per_game\endcsname{0.20508}
\expandafter\gdef\csname val@ata.stats.200.kill.merchant.per_game.ci_high\endcsname{0.23112}
\expandafter\gdef\csname val@ata.stats.200.kill.merchant.per_game.ci_low\endcsname{0.17904}
\expandafter\gdef\csname val@ata.stats.200.kill.nonsub.per_game\endcsname{0}
\expandafter\gdef\csname val@ata.stats.200.kill.nonsub.per_game.ci_high\endcsname{0}
\expandafter\gdef\csname val@ata.stats.200.kill.nonsub.per_game.ci_low\endcsname{0}
\expandafter\gdef\csname val@ata.stats.200.kill.wave.per_game\endcsname{0.14062}
\expandafter\gdef\csname val@ata.stats.200.kill.wave.per_game.ci_high\endcsname{0.16193}
\expandafter\gdef\csname val@ata.stats.200.kill.wave.per_game.ci_low\endcsname{0.11932}
\expandafter\gdef\csname val@ata.stats.200.kills.cruise_missile.frigate\endcsname{0}
\expandafter\gdef\csname val@ata.stats.200.kills.cruise_missile.frigate.ci_high\endcsname{0}
\expandafter\gdef\csname val@ata.stats.200.kills.cruise_missile.frigate.ci_low\endcsname{0}
\expandafter\gdef\csname val@ata.stats.200.kills.cruise_missile.merchant\endcsname{\ensuremath{9.7656 \times 10^{-4}}}
\expandafter\gdef\csname val@ata.stats.200.kills.cruise_missile.merchant.ci_high\endcsname{0.0028906}
\expandafter\gdef\csname val@ata.stats.200.kills.cruise_missile.merchant.ci_low\endcsname{0}
\expandafter\gdef\csname val@ata.stats.200.kills.cruise_missile.wave\endcsname{\ensuremath{9.7656 \times 10^{-4}}}
\expandafter\gdef\csname val@ata.stats.200.kills.cruise_missile.wave.ci_high\endcsname{0.0028906}
\expandafter\gdef\csname val@ata.stats.200.kills.cruise_missile.wave.ci_low\endcsname{0}
\expandafter\gdef\csname val@ata.stats.200.kills.hovertac.akula\endcsname{0}
\expandafter\gdef\csname val@ata.stats.200.kills.hovertac.akula.ci_high\endcsname{0}
\expandafter\gdef\csname val@ata.stats.200.kills.hovertac.akula.ci_low\endcsname{0}
\expandafter\gdef\csname val@ata.stats.200.kills.hovertac.kilo\endcsname{0}
\expandafter\gdef\csname val@ata.stats.200.kills.hovertac.kilo.ci_high\endcsname{0}
\expandafter\gdef\csname val@ata.stats.200.kills.hovertac.kilo.ci_low\endcsname{0}
\expandafter\gdef\csname val@ata.stats.200.kills.hovertac.nonsub\endcsname{0}
\expandafter\gdef\csname val@ata.stats.200.kills.hovertac.nonsub.ci_high\endcsname{0}
\expandafter\gdef\csname val@ata.stats.200.kills.hovertac.nonsub.ci_low\endcsname{0}
\expandafter\gdef\csname val@ata.stats.200.kills.infotac_merlin.akula\endcsname{0}
\expandafter\gdef\csname val@ata.stats.200.kills.infotac_merlin.akula.ci_high\endcsname{0}
\expandafter\gdef\csname val@ata.stats.200.kills.infotac_merlin.akula.ci_low\endcsname{0}
\expandafter\gdef\csname val@ata.stats.200.kills.infotac_merlin.kilo\endcsname{0}
\expandafter\gdef\csname val@ata.stats.200.kills.infotac_merlin.kilo.ci_high\endcsname{0}
\expandafter\gdef\csname val@ata.stats.200.kills.infotac_merlin.kilo.ci_low\endcsname{0}
\expandafter\gdef\csname val@ata.stats.200.kills.infotac_merlin.nonsub\endcsname{0}
\expandafter\gdef\csname val@ata.stats.200.kills.infotac_merlin.nonsub.ci_high\endcsname{0}
\expandafter\gdef\csname val@ata.stats.200.kills.infotac_merlin.nonsub.ci_low\endcsname{0}
\expandafter\gdef\csname val@ata.stats.200.kills.mtls.akula\endcsname{0}
\expandafter\gdef\csname val@ata.stats.200.kills.mtls.akula.ci_high\endcsname{0}
\expandafter\gdef\csname val@ata.stats.200.kills.mtls.akula.ci_low\endcsname{0}
\expandafter\gdef\csname val@ata.stats.200.kills.mtls.kilo\endcsname{0}
\expandafter\gdef\csname val@ata.stats.200.kills.mtls.kilo.ci_high\endcsname{0}
\expandafter\gdef\csname val@ata.stats.200.kills.mtls.kilo.ci_low\endcsname{0}
\expandafter\gdef\csname val@ata.stats.200.kills.mtls.nonsub\endcsname{0}
\expandafter\gdef\csname val@ata.stats.200.kills.mtls.nonsub.ci_high\endcsname{0}
\expandafter\gdef\csname val@ata.stats.200.kills.mtls.nonsub.ci_low\endcsname{0}
\expandafter\gdef\csname val@ata.stats.200.kills.stingray_wildcat.akula\endcsname{0}
\expandafter\gdef\csname val@ata.stats.200.kills.stingray_wildcat.akula.ci_high\endcsname{0}
\expandafter\gdef\csname val@ata.stats.200.kills.stingray_wildcat.akula.ci_low\endcsname{0}
\expandafter\gdef\csname val@ata.stats.200.kills.stingray_wildcat.kilo\endcsname{0}
\expandafter\gdef\csname val@ata.stats.200.kills.stingray_wildcat.kilo.ci_high\endcsname{0}
\expandafter\gdef\csname val@ata.stats.200.kills.stingray_wildcat.kilo.ci_low\endcsname{0}
\expandafter\gdef\csname val@ata.stats.200.kills.stingray_wildcat.nonsub\endcsname{0}
\expandafter\gdef\csname val@ata.stats.200.kills.stingray_wildcat.nonsub.ci_high\endcsname{0}
\expandafter\gdef\csname val@ata.stats.200.kills.stingray_wildcat.nonsub.ci_low\endcsname{0}
\expandafter\gdef\csname val@ata.stats.200.kills.torpedo_akula.frigate\endcsname{\ensuremath{9.7656 \times 10^{-4}}}
\expandafter\gdef\csname val@ata.stats.200.kills.torpedo_akula.frigate.ci_high\endcsname{0.0028906}
\expandafter\gdef\csname val@ata.stats.200.kills.torpedo_akula.frigate.ci_low\endcsname{0}
\expandafter\gdef\csname val@ata.stats.200.kills.torpedo_akula.merchant\endcsname{0.10742}
\expandafter\gdef\csname val@ata.stats.200.kills.torpedo_akula.merchant.ci_high\endcsname{0.12734}
\expandafter\gdef\csname val@ata.stats.200.kills.torpedo_akula.merchant.ci_low\endcsname{0.087504}
\expandafter\gdef\csname val@ata.stats.200.kills.torpedo_akula.wave\endcsname{0.064453}
\expandafter\gdef\csname val@ata.stats.200.kills.torpedo_akula.wave.ci_high\endcsname{0.079501}
\expandafter\gdef\csname val@ata.stats.200.kills.torpedo_akula.wave.ci_low\endcsname{0.049406}
\expandafter\gdef\csname val@ata.stats.200.kills.torpedo_kilo.frigate\endcsname{\ensuremath{9.7656 \times 10^{-4}}}
\expandafter\gdef\csname val@ata.stats.200.kills.torpedo_kilo.frigate.ci_high\endcsname{0.0028906}
\expandafter\gdef\csname val@ata.stats.200.kills.torpedo_kilo.frigate.ci_low\endcsname{0}
\expandafter\gdef\csname val@ata.stats.200.kills.torpedo_kilo.merchant\endcsname{0.09668}
\expandafter\gdef\csname val@ata.stats.200.kills.torpedo_kilo.merchant.ci_high\endcsname{0.11499}
\expandafter\gdef\csname val@ata.stats.200.kills.torpedo_kilo.merchant.ci_low\endcsname{0.078369}
\expandafter\gdef\csname val@ata.stats.200.kills.torpedo_kilo.wave\endcsname{0.075195}
\expandafter\gdef\csname val@ata.stats.200.kills.torpedo_kilo.wave.ci_high\endcsname{0.091355}
\expandafter\gdef\csname val@ata.stats.200.kills.torpedo_kilo.wave.ci_low\endcsname{0.059036}
\expandafter\gdef\csname val@ata.stats.200.lfas.first_round\endcsname{7.7375}
\expandafter\gdef\csname val@ata.stats.200.lfas.per_game\endcsname{0.74316}
\expandafter\gdef\csname val@ata.stats.200.lfas.per_game.ci_high\endcsname{0.79818}
\expandafter\gdef\csname val@ata.stats.200.lfas.per_game.ci_low\endcsname{0.68815}
\expandafter\gdef\csname val@ata.stats.200.lfas_sub_contact.first_round\endcsname{none}
\expandafter\gdef\csname val@ata.stats.200.lfas_sub_contact.per_game\endcsname{0}
\expandafter\gdef\csname val@ata.stats.200.lfas_sub_contact.per_game.ci_high\endcsname{0}
\expandafter\gdef\csname val@ata.stats.200.lfas_sub_contact.per_game.ci_low\endcsname{0}
\expandafter\gdef\csname val@ata.stats.200.mast_exposure.first_round\endcsname{1.4014}
\expandafter\gdef\csname val@ata.stats.200.mast_exposure.per_game\endcsname{27.929}
\expandafter\gdef\csname val@ata.stats.200.mast_exposure.per_game.ci_high\endcsname{28.316}
\expandafter\gdef\csname val@ata.stats.200.mast_exposure.per_game.ci_low\endcsname{27.542}
\expandafter\gdef\csname val@ata.stats.200.merlin_launch.first_round\endcsname{6.864}
\expandafter\gdef\csname val@ata.stats.200.merlin_launch.per_game\endcsname{0.41504}
\expandafter\gdef\csname val@ata.stats.200.merlin_launch.per_game.ci_high\endcsname{0.45308}
\expandafter\gdef\csname val@ata.stats.200.merlin_launch.per_game.ci_low\endcsname{0.377}
\expandafter\gdef\csname val@ata.stats.200.merlin_launch_attempt.first_round\endcsname{6.5357}
\expandafter\gdef\csname val@ata.stats.200.merlin_launch_attempt.per_game\endcsname{0.68945}
\expandafter\gdef\csname val@ata.stats.200.merlin_launch_attempt.per_game.ci_high\endcsname{0.74311}
\expandafter\gdef\csname val@ata.stats.200.merlin_launch_attempt.per_game.ci_low\endcsname{0.63579}
\expandafter\gdef\csname val@ata.stats.200.merlin_lost.per_game\endcsname{0.33203}
\expandafter\gdef\csname val@ata.stats.200.merlin_lost.per_game.ci_high\endcsname{0.36515}
\expandafter\gdef\csname val@ata.stats.200.merlin_lost.per_game.ci_low\endcsname{0.29891}
\expandafter\gdef\csname val@ata.stats.200.mtls.first_round\endcsname{10.25}
\expandafter\gdef\csname val@ata.stats.200.mtls.per_game\endcsname{0.0039062}
\expandafter\gdef\csname val@ata.stats.200.mtls.per_game.ci_high\endcsname{0.0077287}
\expandafter\gdef\csname val@ata.stats.200.mtls.per_game.ci_low\endcsname{\ensuremath{8.3812 \times 10^{-5}}}
\expandafter\gdef\csname val@ata.stats.200.periscope.first_round\endcsname{12.004}
\expandafter\gdef\csname val@ata.stats.200.periscope.per_game\endcsname{4.584}
\expandafter\gdef\csname val@ata.stats.200.periscope.per_game.ci_high\endcsname{4.7612}
\expandafter\gdef\csname val@ata.stats.200.periscope.per_game.ci_low\endcsname{4.4068}
\expandafter\gdef\csname val@ata.stats.200.periscope_akula.first_round\endcsname{none}
\expandafter\gdef\csname val@ata.stats.200.periscope_akula.per_game\endcsname{0}
\expandafter\gdef\csname val@ata.stats.200.periscope_akula.per_game.ci_high\endcsname{0}
\expandafter\gdef\csname val@ata.stats.200.periscope_akula.per_game.ci_low\endcsname{0}
\expandafter\gdef\csname val@ata.stats.200.periscope_found.games\endcsname{33.887}
\expandafter\gdef\csname val@ata.stats.200.periscope_found.games.ci_high\endcsname{36.841}
\expandafter\gdef\csname val@ata.stats.200.periscope_found.games.ci_low\endcsname{31.053}
\expandafter\gdef\csname val@ata.stats.200.periscope_found_meu.games\endcsname{13.184}
\expandafter\gdef\csname val@ata.stats.200.periscope_found_meu.games.ci_high\endcsname{15.394}
\expandafter\gdef\csname val@ata.stats.200.periscope_found_meu.games.ci_low\endcsname{11.248}
\expandafter\gdef\csname val@ata.stats.200.periscope_kilo.first_round\endcsname{12.004}
\expandafter\gdef\csname val@ata.stats.200.periscope_kilo.per_game\endcsname{4.584}
\expandafter\gdef\csname val@ata.stats.200.periscope_kilo.per_game.ci_high\endcsname{4.7612}
\expandafter\gdef\csname val@ata.stats.200.periscope_kilo.per_game.ci_low\endcsname{4.4068}
\expandafter\gdef\csname val@ata.stats.200.rate.active_sonar_found\endcsname{15.721}
\expandafter\gdef\csname val@ata.stats.200.rate.active_sonar_found.ci_high\endcsname{16.421}
\expandafter\gdef\csname val@ata.stats.200.rate.active_sonar_found.ci_low\endcsname{15.045}
\expandafter\gdef\csname val@ata.stats.200.rate.dip_sub_contact\endcsname{0}
\expandafter\gdef\csname val@ata.stats.200.rate.dip_sub_contact.ci_high\endcsname{12.456}
\expandafter\gdef\csname val@ata.stats.200.rate.dip_sub_contact.ci_low\endcsname{0}
\expandafter\gdef\csname val@ata.stats.200.rate.hit.cruise_missile\endcsname{0.41622}
\expandafter\gdef\csname val@ata.stats.200.rate.hit.cruise_missile.ci_high\endcsname{0.54263}
\expandafter\gdef\csname val@ata.stats.200.rate.hit.cruise_missile.ci_low\endcsname{0.31916}
\expandafter\gdef\csname val@ata.stats.200.rate.hit.hovertac\endcsname{none}
\expandafter\gdef\csname val@ata.stats.200.rate.hit.infotac_merlin\endcsname{none}
\expandafter\gdef\csname val@ata.stats.200.rate.hit.mtls\endcsname{0}
\expandafter\gdef\csname val@ata.stats.200.rate.hit.mtls.ci_high\endcsname{48.989}
\expandafter\gdef\csname val@ata.stats.200.rate.hit.mtls.ci_low\endcsname{0}
\expandafter\gdef\csname val@ata.stats.200.rate.hit.stingray_wildcat\endcsname{none}
\expandafter\gdef\csname val@ata.stats.200.rate.hit.torpedo_akula\endcsname{1.9266}
\expandafter\gdef\csname val@ata.stats.200.rate.hit.torpedo_akula.ci_high\endcsname{2.2285}
\expandafter\gdef\csname val@ata.stats.200.rate.hit.torpedo_akula.ci_low\endcsname{1.665}
\expandafter\gdef\csname val@ata.stats.200.rate.hit.torpedo_kilo\endcsname{2.4783}
\expandafter\gdef\csname val@ata.stats.200.rate.hit.torpedo_kilo.ci_high\endcsname{2.8652}
\expandafter\gdef\csname val@ata.stats.200.rate.hit.torpedo_kilo.ci_low\endcsname{2.1425}
\expandafter\gdef\csname val@ata.stats.200.rate.hovertac_share\endcsname{none}
\expandafter\gdef\csname val@ata.stats.200.rate.lfas_sub_contact\endcsname{0}
\expandafter\gdef\csname val@ata.stats.200.rate.lfas_sub_contact.ci_high\endcsname{0.50226}
\expandafter\gdef\csname val@ata.stats.200.rate.lfas_sub_contact.ci_low\endcsname{0}
\expandafter\gdef\csname val@ata.stats.200.rate.merlin_launch_success\endcsname{60.198}
\expandafter\gdef\csname val@ata.stats.200.rate.merlin_launch_success.ci_high\endcsname{63.744}
\expandafter\gdef\csname val@ata.stats.200.rate.merlin_launch_success.ci_low\endcsname{56.542}
\expandafter\gdef\csname val@ata.stats.200.rate.periscope_found\endcsname{11.696}
\expandafter\gdef\csname val@ata.stats.200.rate.periscope_found.ci_high\endcsname{12.647}
\expandafter\gdef\csname val@ata.stats.200.rate.periscope_found.ci_low\endcsname{10.808}
\expandafter\gdef\csname val@ata.stats.200.rate.reclass_resolved\endcsname{none}
\expandafter\gdef\csname val@ata.stats.200.rate.reclass_sub_share\endcsname{none}
\expandafter\gdef\csname val@ata.stats.200.rate.riser_detection\endcsname{0.027973}
\expandafter\gdef\csname val@ata.stats.200.rate.riser_detection.ci_high\endcsname{0.055194}
\expandafter\gdef\csname val@ata.stats.200.rate.riser_detection.ci_low\endcsname{0.014175}
\expandafter\gdef\csname val@ata.stats.200.rate.slameye_detection\endcsname{0.1002}
\expandafter\gdef\csname val@ata.stats.200.rate.slameye_detection.ci_high\endcsname{0.17137}
\expandafter\gdef\csname val@ata.stats.200.rate.slameye_detection.ci_low\endcsname{0.058569}
\expandafter\gdef\csname val@ata.stats.200.rate.wildcat_launch_success\endcsname{62.843}
\expandafter\gdef\csname val@ata.stats.200.rate.wildcat_launch_success.ci_high\endcsname{65.289}
\expandafter\gdef\csname val@ata.stats.200.rate.wildcat_launch_success.ci_low\endcsname{60.331}
\expandafter\gdef\csname val@ata.stats.200.reclass_contacts.per_game\endcsname{0}
\expandafter\gdef\csname val@ata.stats.200.reclass_contacts.per_game.ci_high\endcsname{0}
\expandafter\gdef\csname val@ata.stats.200.reclass_contacts.per_game.ci_low\endcsname{0}
\expandafter\gdef\csname val@ata.stats.200.reclass_dip.first_round\endcsname{none}
\expandafter\gdef\csname val@ata.stats.200.reclass_dip.per_game\endcsname{0}
\expandafter\gdef\csname val@ata.stats.200.reclass_dip.per_game.ci_high\endcsname{0}
\expandafter\gdef\csname val@ata.stats.200.reclass_dip.per_game.ci_low\endcsname{0}
\expandafter\gdef\csname val@ata.stats.200.reclass_to_nonsub.per_game\endcsname{0}
\expandafter\gdef\csname val@ata.stats.200.reclass_to_nonsub.per_game.ci_high\endcsname{0}
\expandafter\gdef\csname val@ata.stats.200.reclass_to_nonsub.per_game.ci_low\endcsname{0}
\expandafter\gdef\csname val@ata.stats.200.reclass_to_sub.per_game\endcsname{0}
\expandafter\gdef\csname val@ata.stats.200.reclass_to_sub.per_game.ci_high\endcsname{0}
\expandafter\gdef\csname val@ata.stats.200.reclass_to_sub.per_game.ci_low\endcsname{0}
\expandafter\gdef\csname val@ata.stats.200.reclass_unresolved.per_game\endcsname{0}
\expandafter\gdef\csname val@ata.stats.200.reclass_unresolved.per_game.ci_high\endcsname{0}
\expandafter\gdef\csname val@ata.stats.200.reclass_unresolved.per_game.ci_low\endcsname{0}
\expandafter\gdef\csname val@ata.stats.200.riser_detection.first_round\endcsname{14.167}
\expandafter\gdef\csname val@ata.stats.200.riser_detection.per_game\endcsname{0.0078125}
\expandafter\gdef\csname val@ata.stats.200.riser_detection.per_game.ci_high\endcsname{0.014429}
\expandafter\gdef\csname val@ata.stats.200.riser_detection.per_game.ci_low\endcsname{0.0011962}
\expandafter\gdef\csname val@ata.stats.200.slameye_detection.first_round\endcsname{15.778}
\expandafter\gdef\csname val@ata.stats.200.slameye_detection.per_game\endcsname{0.012695}
\expandafter\gdef\csname val@ata.stats.200.slameye_detection.per_game.ci_high\endcsname{0.021436}
\expandafter\gdef\csname val@ata.stats.200.slameye_detection.per_game.ci_low\endcsname{0.0039544}
\expandafter\gdef\csname val@ata.stats.200.snort.first_round\endcsname{none}
\expandafter\gdef\csname val@ata.stats.200.snort.per_game\endcsname{0}
\expandafter\gdef\csname val@ata.stats.200.snort.per_game.ci_high\endcsname{0}
\expandafter\gdef\csname val@ata.stats.200.snort.per_game.ci_low\endcsname{0}
\expandafter\gdef\csname val@ata.stats.200.stingray_merlin.first_round\endcsname{none}
\expandafter\gdef\csname val@ata.stats.200.stingray_merlin.per_game\endcsname{0}
\expandafter\gdef\csname val@ata.stats.200.stingray_merlin.per_game.ci_high\endcsname{0}
\expandafter\gdef\csname val@ata.stats.200.stingray_merlin.per_game.ci_low\endcsname{0}
\expandafter\gdef\csname val@ata.stats.200.stingray_wildcat.first_round\endcsname{none}
\expandafter\gdef\csname val@ata.stats.200.stingray_wildcat.per_game\endcsname{0}
\expandafter\gdef\csname val@ata.stats.200.stingray_wildcat.per_game.ci_high\endcsname{0}
\expandafter\gdef\csname val@ata.stats.200.stingray_wildcat.per_game.ci_low\endcsname{0}
\expandafter\gdef\csname val@ata.stats.200.torpedo_akula.first_round\endcsname{8.0049}
\expandafter\gdef\csname val@ata.stats.200.torpedo_akula.per_game\endcsname{8.9717}
\expandafter\gdef\csname val@ata.stats.200.torpedo_akula.per_game.ci_high\endcsname{9.2038}
\expandafter\gdef\csname val@ata.stats.200.torpedo_akula.per_game.ci_low\endcsname{8.7396}
\expandafter\gdef\csname val@ata.stats.200.torpedo_kilo.first_round\endcsname{13.707}
\expandafter\gdef\csname val@ata.stats.200.torpedo_kilo.per_game\endcsname{6.9746}
\expandafter\gdef\csname val@ata.stats.200.torpedo_kilo.per_game.ci_high\endcsname{7.1391}
\expandafter\gdef\csname val@ata.stats.200.torpedo_kilo.per_game.ci_low\endcsname{6.8101}
\expandafter\gdef\csname val@ata.stats.200.unfinished_games\endcsname{0}
\expandafter\gdef\csname val@ata.stats.200.wildcat_launch.first_round\endcsname{5.5901}
\expandafter\gdef\csname val@ata.stats.200.wildcat_launch.per_game\endcsname{0.89355}
\expandafter\gdef\csname val@ata.stats.200.wildcat_launch.per_game.ci_high\endcsname{0.92499}
\expandafter\gdef\csname val@ata.stats.200.wildcat_launch.per_game.ci_low\endcsname{0.86212}
\expandafter\gdef\csname val@ata.stats.200.wildcat_launch_attempt.first_round\endcsname{4.5798}
\expandafter\gdef\csname val@ata.stats.200.wildcat_launch_attempt.per_game\endcsname{1.4219}
\expandafter\gdef\csname val@ata.stats.200.wildcat_launch_attempt.per_game.ci_high\endcsname{1.4711}
\expandafter\gdef\csname val@ata.stats.200.wildcat_launch_attempt.per_game.ci_low\endcsname{1.3726}
\expandafter\gdef\csname val@ata.stats.200.wildcat_lost.per_game\endcsname{0.69434}
\expandafter\gdef\csname val@ata.stats.200.wildcat_lost.per_game.ci_high\endcsname{0.72257}
\expandafter\gdef\csname val@ata.stats.200.wildcat_lost.per_game.ci_low\endcsname{0.66611}
\expandafter\gdef\csname val@ata.stats.200.wsm.first_round\endcsname{1.4043}
\expandafter\gdef\csname val@ata.stats.200.wsm.per_game\endcsname{13.951}
\expandafter\gdef\csname val@ata.stats.200.wsm.per_game.ci_high\endcsname{14.146}
\expandafter\gdef\csname val@ata.stats.200.wsm.per_game.ci_low\endcsname{13.757}
\expandafter\gdef\csname val@ata.stats.2000.active_sonar.first_round\endcsname{16.486}
\expandafter\gdef\csname val@ata.stats.2000.active_sonar.per_game\endcsname{5.1123}
\expandafter\gdef\csname val@ata.stats.2000.active_sonar.per_game.ci_high\endcsname{5.2395}
\expandafter\gdef\csname val@ata.stats.2000.active_sonar.per_game.ci_low\endcsname{4.9851}
\expandafter\gdef\csname val@ata.stats.2000.active_sonar_akula.first_round\endcsname{16.465}
\expandafter\gdef\csname val@ata.stats.2000.active_sonar_akula.per_game\endcsname{2.5166}
\expandafter\gdef\csname val@ata.stats.2000.active_sonar_akula.per_game.ci_high\endcsname{2.5834}
\expandafter\gdef\csname val@ata.stats.2000.active_sonar_akula.per_game.ci_low\endcsname{2.4498}
\expandafter\gdef\csname val@ata.stats.2000.active_sonar_found.games\endcsname{80.469}
\expandafter\gdef\csname val@ata.stats.2000.active_sonar_found.games.ci_high\endcsname{82.781}
\expandafter\gdef\csname val@ata.stats.2000.active_sonar_found.games.ci_low\endcsname{77.929}
\expandafter\gdef\csname val@ata.stats.2000.active_sonar_kilo.first_round\endcsname{16.486}
\expandafter\gdef\csname val@ata.stats.2000.active_sonar_kilo.per_game\endcsname{2.5957}
\expandafter\gdef\csname val@ata.stats.2000.active_sonar_kilo.per_game.ci_high\endcsname{2.6571}
\expandafter\gdef\csname val@ata.stats.2000.active_sonar_kilo.per_game.ci_low\endcsname{2.5343}
\expandafter\gdef\csname val@ata.stats.2000.cruise_missile.first_round\endcsname{16.441}
\expandafter\gdef\csname val@ata.stats.2000.cruise_missile.per_game\endcsname{11.839}
\expandafter\gdef\csname val@ata.stats.2000.cruise_missile.per_game.ci_high\endcsname{12.098}
\expandafter\gdef\csname val@ata.stats.2000.cruise_missile.per_game.ci_low\endcsname{11.579}
\expandafter\gdef\csname val@ata.stats.2000.dip.first_round\endcsname{7.5963}
\expandafter\gdef\csname val@ata.stats.2000.dip.per_game\endcsname{0.7002}
\expandafter\gdef\csname val@ata.stats.2000.dip.per_game.ci_high\endcsname{0.75716}
\expandafter\gdef\csname val@ata.stats.2000.dip.per_game.ci_low\endcsname{0.64323}
\expandafter\gdef\csname val@ata.stats.2000.dip_sub_contact.first_round\endcsname{none}
\expandafter\gdef\csname val@ata.stats.2000.dip_sub_contact.per_game\endcsname{0}
\expandafter\gdef\csname val@ata.stats.2000.dip_sub_contact.per_game.ci_high\endcsname{0}
\expandafter\gdef\csname val@ata.stats.2000.dip_sub_contact.per_game.ci_low\endcsname{0}
\expandafter\gdef\csname val@ata.stats.2000.finished_games\endcsname{1024}
\expandafter\gdef\csname val@ata.stats.2000.game.blue_win\endcsname{79.297}
\expandafter\gdef\csname val@ata.stats.2000.game.blue_win.ci_high\endcsname{81.667}
\expandafter\gdef\csname val@ata.stats.2000.game.blue_win.ci_low\endcsname{76.708}
\expandafter\gdef\csname val@ata.stats.2000.game.blue_win_all_subs_sunk\endcsname{0}
\expandafter\gdef\csname val@ata.stats.2000.game.blue_win_all_subs_sunk.ci_high\endcsname{0.37374}
\expandafter\gdef\csname val@ata.stats.2000.game.blue_win_all_subs_sunk.ci_low\endcsname{0}
\expandafter\gdef\csname val@ata.stats.2000.game.goal_out_of_time\endcsname{0}
\expandafter\gdef\csname val@ata.stats.2000.game.goal_out_of_time.ci_high\endcsname{0.37374}
\expandafter\gdef\csname val@ata.stats.2000.game.goal_out_of_time.ci_low\endcsname{0}
\expandafter\gdef\csname val@ata.stats.2000.game.meu_eliminated\endcsname{20.703}
\expandafter\gdef\csname val@ata.stats.2000.game.meu_eliminated.ci_high\endcsname{23.292}
\expandafter\gdef\csname val@ata.stats.2000.game.meu_eliminated.ci_low\endcsname{18.333}
\expandafter\gdef\csname val@ata.stats.2000.game.rounds\endcsname{18.875}
\expandafter\gdef\csname val@ata.stats.2000.game.rounds.ci_high\endcsname{18.937}
\expandafter\gdef\csname val@ata.stats.2000.game.rounds.ci_low\endcsname{18.813}
\expandafter\gdef\csname val@ata.stats.2000.hovertac.first_round\endcsname{none}
\expandafter\gdef\csname val@ata.stats.2000.hovertac.per_game\endcsname{0}
\expandafter\gdef\csname val@ata.stats.2000.hovertac.per_game.ci_high\endcsname{0}
\expandafter\gdef\csname val@ata.stats.2000.hovertac.per_game.ci_low\endcsname{0}
\expandafter\gdef\csname val@ata.stats.2000.infotac_merlin.first_round\endcsname{none}
\expandafter\gdef\csname val@ata.stats.2000.infotac_merlin.per_game\endcsname{0}
\expandafter\gdef\csname val@ata.stats.2000.infotac_merlin.per_game.ci_high\endcsname{0}
\expandafter\gdef\csname val@ata.stats.2000.infotac_merlin.per_game.ci_low\endcsname{0}
\expandafter\gdef\csname val@ata.stats.2000.kill.akula.probability\endcsname{0}
\expandafter\gdef\csname val@ata.stats.2000.kill.akula.probability.ci_high\endcsname{0.37374}
\expandafter\gdef\csname val@ata.stats.2000.kill.akula.probability.ci_low\endcsname{0}
\expandafter\gdef\csname val@ata.stats.2000.kill.frigate.per_game\endcsname{0}
\expandafter\gdef\csname val@ata.stats.2000.kill.frigate.per_game.ci_high\endcsname{0}
\expandafter\gdef\csname val@ata.stats.2000.kill.frigate.per_game.ci_low\endcsname{0}
\expandafter\gdef\csname val@ata.stats.2000.kill.kilo.probability\endcsname{0}
\expandafter\gdef\csname val@ata.stats.2000.kill.kilo.probability.ci_high\endcsname{0.37374}
\expandafter\gdef\csname val@ata.stats.2000.kill.kilo.probability.ci_low\endcsname{0}
\expandafter\gdef\csname val@ata.stats.2000.kill.merchant.per_game\endcsname{0.40625}
\expandafter\gdef\csname val@ata.stats.2000.kill.merchant.per_game.ci_high\endcsname{0.44067}
\expandafter\gdef\csname val@ata.stats.2000.kill.merchant.per_game.ci_low\endcsname{0.37183}
\expandafter\gdef\csname val@ata.stats.2000.kill.nonsub.per_game\endcsname{0}
\expandafter\gdef\csname val@ata.stats.2000.kill.nonsub.per_game.ci_high\endcsname{0}
\expandafter\gdef\csname val@ata.stats.2000.kill.nonsub.per_game.ci_low\endcsname{0}
\expandafter\gdef\csname val@ata.stats.2000.kill.wave.per_game\endcsname{0.20703}
\expandafter\gdef\csname val@ata.stats.2000.kill.wave.per_game.ci_high\endcsname{0.23186}
\expandafter\gdef\csname val@ata.stats.2000.kill.wave.per_game.ci_low\endcsname{0.1822}
\expandafter\gdef\csname val@ata.stats.2000.kills.cruise_missile.frigate\endcsname{0}
\expandafter\gdef\csname val@ata.stats.2000.kills.cruise_missile.frigate.ci_high\endcsname{0}
\expandafter\gdef\csname val@ata.stats.2000.kills.cruise_missile.frigate.ci_low\endcsname{0}
\expandafter\gdef\csname val@ata.stats.2000.kills.cruise_missile.merchant\endcsname{0}
\expandafter\gdef\csname val@ata.stats.2000.kills.cruise_missile.merchant.ci_high\endcsname{0}
\expandafter\gdef\csname val@ata.stats.2000.kills.cruise_missile.merchant.ci_low\endcsname{0}
\expandafter\gdef\csname val@ata.stats.2000.kills.cruise_missile.wave\endcsname{0}
\expandafter\gdef\csname val@ata.stats.2000.kills.cruise_missile.wave.ci_high\endcsname{0}
\expandafter\gdef\csname val@ata.stats.2000.kills.cruise_missile.wave.ci_low\endcsname{0}
\expandafter\gdef\csname val@ata.stats.2000.kills.hovertac.akula\endcsname{0}
\expandafter\gdef\csname val@ata.stats.2000.kills.hovertac.akula.ci_high\endcsname{0}
\expandafter\gdef\csname val@ata.stats.2000.kills.hovertac.akula.ci_low\endcsname{0}
\expandafter\gdef\csname val@ata.stats.2000.kills.hovertac.kilo\endcsname{0}
\expandafter\gdef\csname val@ata.stats.2000.kills.hovertac.kilo.ci_high\endcsname{0}
\expandafter\gdef\csname val@ata.stats.2000.kills.hovertac.kilo.ci_low\endcsname{0}
\expandafter\gdef\csname val@ata.stats.2000.kills.hovertac.nonsub\endcsname{0}
\expandafter\gdef\csname val@ata.stats.2000.kills.hovertac.nonsub.ci_high\endcsname{0}
\expandafter\gdef\csname val@ata.stats.2000.kills.hovertac.nonsub.ci_low\endcsname{0}
\expandafter\gdef\csname val@ata.stats.2000.kills.infotac_merlin.akula\endcsname{0}
\expandafter\gdef\csname val@ata.stats.2000.kills.infotac_merlin.akula.ci_high\endcsname{0}
\expandafter\gdef\csname val@ata.stats.2000.kills.infotac_merlin.akula.ci_low\endcsname{0}
\expandafter\gdef\csname val@ata.stats.2000.kills.infotac_merlin.kilo\endcsname{0}
\expandafter\gdef\csname val@ata.stats.2000.kills.infotac_merlin.kilo.ci_high\endcsname{0}
\expandafter\gdef\csname val@ata.stats.2000.kills.infotac_merlin.kilo.ci_low\endcsname{0}
\expandafter\gdef\csname val@ata.stats.2000.kills.infotac_merlin.nonsub\endcsname{0}
\expandafter\gdef\csname val@ata.stats.2000.kills.infotac_merlin.nonsub.ci_high\endcsname{0}
\expandafter\gdef\csname val@ata.stats.2000.kills.infotac_merlin.nonsub.ci_low\endcsname{0}
\expandafter\gdef\csname val@ata.stats.2000.kills.mtls.akula\endcsname{0}
\expandafter\gdef\csname val@ata.stats.2000.kills.mtls.akula.ci_high\endcsname{0}
\expandafter\gdef\csname val@ata.stats.2000.kills.mtls.akula.ci_low\endcsname{0}
\expandafter\gdef\csname val@ata.stats.2000.kills.mtls.kilo\endcsname{0}
\expandafter\gdef\csname val@ata.stats.2000.kills.mtls.kilo.ci_high\endcsname{0}
\expandafter\gdef\csname val@ata.stats.2000.kills.mtls.kilo.ci_low\endcsname{0}
\expandafter\gdef\csname val@ata.stats.2000.kills.mtls.nonsub\endcsname{0}
\expandafter\gdef\csname val@ata.stats.2000.kills.mtls.nonsub.ci_high\endcsname{0}
\expandafter\gdef\csname val@ata.stats.2000.kills.mtls.nonsub.ci_low\endcsname{0}
\expandafter\gdef\csname val@ata.stats.2000.kills.stingray_wildcat.akula\endcsname{0}
\expandafter\gdef\csname val@ata.stats.2000.kills.stingray_wildcat.akula.ci_high\endcsname{0}
\expandafter\gdef\csname val@ata.stats.2000.kills.stingray_wildcat.akula.ci_low\endcsname{0}
\expandafter\gdef\csname val@ata.stats.2000.kills.stingray_wildcat.kilo\endcsname{0}
\expandafter\gdef\csname val@ata.stats.2000.kills.stingray_wildcat.kilo.ci_high\endcsname{0}
\expandafter\gdef\csname val@ata.stats.2000.kills.stingray_wildcat.kilo.ci_low\endcsname{0}
\expandafter\gdef\csname val@ata.stats.2000.kills.stingray_wildcat.nonsub\endcsname{0}
\expandafter\gdef\csname val@ata.stats.2000.kills.stingray_wildcat.nonsub.ci_high\endcsname{0}
\expandafter\gdef\csname val@ata.stats.2000.kills.stingray_wildcat.nonsub.ci_low\endcsname{0}
\expandafter\gdef\csname val@ata.stats.2000.kills.torpedo_akula.frigate\endcsname{0}
\expandafter\gdef\csname val@ata.stats.2000.kills.torpedo_akula.frigate.ci_high\endcsname{0}
\expandafter\gdef\csname val@ata.stats.2000.kills.torpedo_akula.frigate.ci_low\endcsname{0}
\expandafter\gdef\csname val@ata.stats.2000.kills.torpedo_akula.merchant\endcsname{0.21777}
\expandafter\gdef\csname val@ata.stats.2000.kills.torpedo_akula.merchant.ci_high\endcsname{0.24488}
\expandafter\gdef\csname val@ata.stats.2000.kills.torpedo_akula.merchant.ci_low\endcsname{0.19066}
\expandafter\gdef\csname val@ata.stats.2000.kills.torpedo_akula.wave\endcsname{0.12793}
\expandafter\gdef\csname val@ata.stats.2000.kills.torpedo_akula.wave.ci_high\endcsname{0.1484}
\expandafter\gdef\csname val@ata.stats.2000.kills.torpedo_akula.wave.ci_low\endcsname{0.10746}
\expandafter\gdef\csname val@ata.stats.2000.kills.torpedo_kilo.frigate\endcsname{0}
\expandafter\gdef\csname val@ata.stats.2000.kills.torpedo_kilo.frigate.ci_high\endcsname{0}
\expandafter\gdef\csname val@ata.stats.2000.kills.torpedo_kilo.frigate.ci_low\endcsname{0}
\expandafter\gdef\csname val@ata.stats.2000.kills.torpedo_kilo.merchant\endcsname{0.18848}
\expandafter\gdef\csname val@ata.stats.2000.kills.torpedo_kilo.merchant.ci_high\endcsname{0.21334}
\expandafter\gdef\csname val@ata.stats.2000.kills.torpedo_kilo.merchant.ci_low\endcsname{0.16361}
\expandafter\gdef\csname val@ata.stats.2000.kills.torpedo_kilo.wave\endcsname{0.079102}
\expandafter\gdef\csname val@ata.stats.2000.kills.torpedo_kilo.wave.ci_high\endcsname{0.095641}
\expandafter\gdef\csname val@ata.stats.2000.kills.torpedo_kilo.wave.ci_low\endcsname{0.062563}
\expandafter\gdef\csname val@ata.stats.2000.lfas.first_round\endcsname{11.718}
\expandafter\gdef\csname val@ata.stats.2000.lfas.per_game\endcsname{0.27637}
\expandafter\gdef\csname val@ata.stats.2000.lfas.per_game.ci_high\endcsname{0.30834}
\expandafter\gdef\csname val@ata.stats.2000.lfas.per_game.ci_low\endcsname{0.24439}
\expandafter\gdef\csname val@ata.stats.2000.lfas_sub_contact.first_round\endcsname{none}
\expandafter\gdef\csname val@ata.stats.2000.lfas_sub_contact.per_game\endcsname{0}
\expandafter\gdef\csname val@ata.stats.2000.lfas_sub_contact.per_game.ci_high\endcsname{0}
\expandafter\gdef\csname val@ata.stats.2000.lfas_sub_contact.per_game.ci_low\endcsname{0}
\expandafter\gdef\csname val@ata.stats.2000.mast_exposure.first_round\endcsname{14.191}
\expandafter\gdef\csname val@ata.stats.2000.mast_exposure.per_game\endcsname{5.9805}
\expandafter\gdef\csname val@ata.stats.2000.mast_exposure.per_game.ci_high\endcsname{6.1295}
\expandafter\gdef\csname val@ata.stats.2000.mast_exposure.per_game.ci_low\endcsname{5.8315}
\expandafter\gdef\csname val@ata.stats.2000.merlin_launch.first_round\endcsname{3.6196}
\expandafter\gdef\csname val@ata.stats.2000.merlin_launch.per_game\endcsname{1.6543}
\expandafter\gdef\csname val@ata.stats.2000.merlin_launch.per_game.ci_high\endcsname{1.6889}
\expandafter\gdef\csname val@ata.stats.2000.merlin_launch.per_game.ci_low\endcsname{1.6197}
\expandafter\gdef\csname val@ata.stats.2000.merlin_launch_attempt.first_round\endcsname{2.7783}
\expandafter\gdef\csname val@ata.stats.2000.merlin_launch_attempt.per_game\endcsname{2.7793}
\expandafter\gdef\csname val@ata.stats.2000.merlin_launch_attempt.per_game.ci_high\endcsname{2.8471}
\expandafter\gdef\csname val@ata.stats.2000.merlin_launch_attempt.per_game.ci_low\endcsname{2.7115}
\expandafter\gdef\csname val@ata.stats.2000.merlin_lost.per_game\endcsname{1.498}
\expandafter\gdef\csname val@ata.stats.2000.merlin_lost.per_game.ci_high\endcsname{1.5364}
\expandafter\gdef\csname val@ata.stats.2000.merlin_lost.per_game.ci_low\endcsname{1.4597}
\expandafter\gdef\csname val@ata.stats.2000.mtls.first_round\endcsname{none}
\expandafter\gdef\csname val@ata.stats.2000.mtls.per_game\endcsname{0}
\expandafter\gdef\csname val@ata.stats.2000.mtls.per_game.ci_high\endcsname{0}
\expandafter\gdef\csname val@ata.stats.2000.mtls.per_game.ci_low\endcsname{0}
\expandafter\gdef\csname val@ata.stats.2000.periscope.first_round\endcsname{16.486}
\expandafter\gdef\csname val@ata.stats.2000.periscope.per_game\endcsname{2.5957}
\expandafter\gdef\csname val@ata.stats.2000.periscope.per_game.ci_high\endcsname{2.6571}
\expandafter\gdef\csname val@ata.stats.2000.periscope.per_game.ci_low\endcsname{2.5343}
\expandafter\gdef\csname val@ata.stats.2000.periscope_akula.first_round\endcsname{none}
\expandafter\gdef\csname val@ata.stats.2000.periscope_akula.per_game\endcsname{0}
\expandafter\gdef\csname val@ata.stats.2000.periscope_akula.per_game.ci_high\endcsname{0}
\expandafter\gdef\csname val@ata.stats.2000.periscope_akula.per_game.ci_low\endcsname{0}
\expandafter\gdef\csname val@ata.stats.2000.periscope_found.games\endcsname{32.129}
\expandafter\gdef\csname val@ata.stats.2000.periscope_found.games.ci_high\endcsname{35.051}
\expandafter\gdef\csname val@ata.stats.2000.periscope_found.games.ci_low\endcsname{29.34}
\expandafter\gdef\csname val@ata.stats.2000.periscope_found_meu.games\endcsname{15.039}
\expandafter\gdef\csname val@ata.stats.2000.periscope_found_meu.games.ci_high\endcsname{17.359}
\expandafter\gdef\csname val@ata.stats.2000.periscope_found_meu.games.ci_low\endcsname{12.981}
\expandafter\gdef\csname val@ata.stats.2000.periscope_kilo.first_round\endcsname{16.486}
\expandafter\gdef\csname val@ata.stats.2000.periscope_kilo.per_game\endcsname{2.5957}
\expandafter\gdef\csname val@ata.stats.2000.periscope_kilo.per_game.ci_high\endcsname{2.6571}
\expandafter\gdef\csname val@ata.stats.2000.periscope_kilo.per_game.ci_low\endcsname{2.5343}
\expandafter\gdef\csname val@ata.stats.2000.rate.active_sonar_found\endcsname{31.691}
\expandafter\gdef\csname val@ata.stats.2000.rate.active_sonar_found.ci_high\endcsname{32.964}
\expandafter\gdef\csname val@ata.stats.2000.rate.active_sonar_found.ci_low\endcsname{30.444}
\expandafter\gdef\csname val@ata.stats.2000.rate.dip_sub_contact\endcsname{0}
\expandafter\gdef\csname val@ata.stats.2000.rate.dip_sub_contact.ci_high\endcsname{0.53291}
\expandafter\gdef\csname val@ata.stats.2000.rate.dip_sub_contact.ci_low\endcsname{0}
\expandafter\gdef\csname val@ata.stats.2000.rate.hit.cruise_missile\endcsname{0.0082488}
\expandafter\gdef\csname val@ata.stats.2000.rate.hit.cruise_missile.ci_high\endcsname{0.046714}
\expandafter\gdef\csname val@ata.stats.2000.rate.hit.cruise_missile.ci_low\endcsname{0.0014561}
\expandafter\gdef\csname val@ata.stats.2000.rate.hit.hovertac\endcsname{none}
\expandafter\gdef\csname val@ata.stats.2000.rate.hit.infotac_merlin\endcsname{none}
\expandafter\gdef\csname val@ata.stats.2000.rate.hit.mtls\endcsname{none}
\expandafter\gdef\csname val@ata.stats.2000.rate.hit.stingray_wildcat\endcsname{none}
\expandafter\gdef\csname val@ata.stats.2000.rate.hit.torpedo_akula\endcsname{7.0085}
\expandafter\gdef\csname val@ata.stats.2000.rate.hit.torpedo_akula.ci_high\endcsname{7.7457}
\expandafter\gdef\csname val@ata.stats.2000.rate.hit.torpedo_akula.ci_low\endcsname{6.3367}
\expandafter\gdef\csname val@ata.stats.2000.rate.hit.torpedo_kilo\endcsname{5.233}
\expandafter\gdef\csname val@ata.stats.2000.rate.hit.torpedo_kilo.ci_high\endcsname{5.8697}
\expandafter\gdef\csname val@ata.stats.2000.rate.hit.torpedo_kilo.ci_low\endcsname{4.662}
\expandafter\gdef\csname val@ata.stats.2000.rate.hovertac_share\endcsname{none}
\expandafter\gdef\csname val@ata.stats.2000.rate.lfas_sub_contact\endcsname{0}
\expandafter\gdef\csname val@ata.stats.2000.rate.lfas_sub_contact.ci_high\endcsname{1.3392}
\expandafter\gdef\csname val@ata.stats.2000.rate.lfas_sub_contact.ci_low\endcsname{\ensuremath{8.6736 \times 10^{-17}}}
\expandafter\gdef\csname val@ata.stats.2000.rate.merlin_launch_success\endcsname{59.522}
\expandafter\gdef\csname val@ata.stats.2000.rate.merlin_launch_success.ci_high\endcsname{61.311}
\expandafter\gdef\csname val@ata.stats.2000.rate.merlin_launch_success.ci_low\endcsname{57.707}
\expandafter\gdef\csname val@ata.stats.2000.rate.periscope_found\endcsname{17.682}
\expandafter\gdef\csname val@ata.stats.2000.rate.periscope_found.ci_high\endcsname{19.179}
\expandafter\gdef\csname val@ata.stats.2000.rate.periscope_found.ci_low\endcsname{16.279}
\expandafter\gdef\csname val@ata.stats.2000.rate.reclass_resolved\endcsname{none}
\expandafter\gdef\csname val@ata.stats.2000.rate.reclass_sub_share\endcsname{none}
\expandafter\gdef\csname val@ata.stats.2000.rate.riser_detection\endcsname{0.19595}
\expandafter\gdef\csname val@ata.stats.2000.rate.riser_detection.ci_high\endcsname{0.34221}
\expandafter\gdef\csname val@ata.stats.2000.rate.riser_detection.ci_low\endcsname{0.11213}
\expandafter\gdef\csname val@ata.stats.2000.rate.slameye_detection\endcsname{0.3217}
\expandafter\gdef\csname val@ata.stats.2000.rate.slameye_detection.ci_high\endcsname{0.43945}
\expandafter\gdef\csname val@ata.stats.2000.rate.slameye_detection.ci_low\endcsname{0.23543}
\expandafter\gdef\csname val@ata.stats.2000.rate.wildcat_launch_success\endcsname{100}
\expandafter\gdef\csname val@ata.stats.2000.rate.wildcat_launch_success.ci_high\endcsname{100}
\expandafter\gdef\csname val@ata.stats.2000.rate.wildcat_launch_success.ci_low\endcsname{20.655}
\expandafter\gdef\csname val@ata.stats.2000.reclass_contacts.per_game\endcsname{0}
\expandafter\gdef\csname val@ata.stats.2000.reclass_contacts.per_game.ci_high\endcsname{0}
\expandafter\gdef\csname val@ata.stats.2000.reclass_contacts.per_game.ci_low\endcsname{0}
\expandafter\gdef\csname val@ata.stats.2000.reclass_dip.first_round\endcsname{none}
\expandafter\gdef\csname val@ata.stats.2000.reclass_dip.per_game\endcsname{0}
\expandafter\gdef\csname val@ata.stats.2000.reclass_dip.per_game.ci_high\endcsname{0}
\expandafter\gdef\csname val@ata.stats.2000.reclass_dip.per_game.ci_low\endcsname{0}
\expandafter\gdef\csname val@ata.stats.2000.reclass_to_nonsub.per_game\endcsname{0}
\expandafter\gdef\csname val@ata.stats.2000.reclass_to_nonsub.per_game.ci_high\endcsname{0}
\expandafter\gdef\csname val@ata.stats.2000.reclass_to_nonsub.per_game.ci_low\endcsname{0}
\expandafter\gdef\csname val@ata.stats.2000.reclass_to_sub.per_game\endcsname{0}
\expandafter\gdef\csname val@ata.stats.2000.reclass_to_sub.per_game.ci_high\endcsname{0}
\expandafter\gdef\csname val@ata.stats.2000.reclass_to_sub.per_game.ci_low\endcsname{0}
\expandafter\gdef\csname val@ata.stats.2000.reclass_unresolved.per_game\endcsname{0}
\expandafter\gdef\csname val@ata.stats.2000.reclass_unresolved.per_game.ci_high\endcsname{0}
\expandafter\gdef\csname val@ata.stats.2000.reclass_unresolved.per_game.ci_low\endcsname{0}
\expandafter\gdef\csname val@ata.stats.2000.riser_detection.first_round\endcsname{17.2}
\expandafter\gdef\csname val@ata.stats.2000.riser_detection.per_game\endcsname{0.011719}
\expandafter\gdef\csname val@ata.stats.2000.riser_detection.per_game.ci_high\endcsname{0.019811}
\expandafter\gdef\csname val@ata.stats.2000.riser_detection.per_game.ci_low\endcsname{0.0036261}
\expandafter\gdef\csname val@ata.stats.2000.slameye_detection.first_round\endcsname{16.889}
\expandafter\gdef\csname val@ata.stats.2000.slameye_detection.per_game\endcsname{0.038086}
\expandafter\gdef\csname val@ata.stats.2000.slameye_detection.per_game.ci_high\endcsname{0.053586}
\expandafter\gdef\csname val@ata.stats.2000.slameye_detection.per_game.ci_low\endcsname{0.022586}
\expandafter\gdef\csname val@ata.stats.2000.snort.first_round\endcsname{none}
\expandafter\gdef\csname val@ata.stats.2000.snort.per_game\endcsname{0}
\expandafter\gdef\csname val@ata.stats.2000.snort.per_game.ci_high\endcsname{0}
\expandafter\gdef\csname val@ata.stats.2000.snort.per_game.ci_low\endcsname{0}
\expandafter\gdef\csname val@ata.stats.2000.stingray_merlin.first_round\endcsname{none}
\expandafter\gdef\csname val@ata.stats.2000.stingray_merlin.per_game\endcsname{0}
\expandafter\gdef\csname val@ata.stats.2000.stingray_merlin.per_game.ci_high\endcsname{0}
\expandafter\gdef\csname val@ata.stats.2000.stingray_merlin.per_game.ci_low\endcsname{0}
\expandafter\gdef\csname val@ata.stats.2000.stingray_wildcat.first_round\endcsname{none}
\expandafter\gdef\csname val@ata.stats.2000.stingray_wildcat.per_game\endcsname{0}
\expandafter\gdef\csname val@ata.stats.2000.stingray_wildcat.per_game.ci_high\endcsname{0}
\expandafter\gdef\csname val@ata.stats.2000.stingray_wildcat.per_game.ci_low\endcsname{0}
\expandafter\gdef\csname val@ata.stats.2000.torpedo_akula.first_round\endcsname{16.465}
\expandafter\gdef\csname val@ata.stats.2000.torpedo_akula.per_game\endcsname{4.9326}
\expandafter\gdef\csname val@ata.stats.2000.torpedo_akula.per_game.ci_high\endcsname{5.0688}
\expandafter\gdef\csname val@ata.stats.2000.torpedo_akula.per_game.ci_low\endcsname{4.7964}
\expandafter\gdef\csname val@ata.stats.2000.torpedo_kilo.first_round\endcsname{16.486}
\expandafter\gdef\csname val@ata.stats.2000.torpedo_kilo.per_game\endcsname{5.1133}
\expandafter\gdef\csname val@ata.stats.2000.torpedo_kilo.per_game.ci_high\endcsname{5.2379}
\expandafter\gdef\csname val@ata.stats.2000.torpedo_kilo.per_game.ci_low\endcsname{4.9887}
\expandafter\gdef\csname val@ata.stats.2000.unfinished_games\endcsname{0}
\expandafter\gdef\csname val@ata.stats.2000.wildcat_launch.first_round\endcsname{18}
\expandafter\gdef\csname val@ata.stats.2000.wildcat_launch.per_game\endcsname{\ensuremath{9.7656 \times 10^{-4}}}
\expandafter\gdef\csname val@ata.stats.2000.wildcat_launch.per_game.ci_high\endcsname{0.0028906}
\expandafter\gdef\csname val@ata.stats.2000.wildcat_launch.per_game.ci_low\endcsname{0}
\expandafter\gdef\csname val@ata.stats.2000.wildcat_launch_attempt.first_round\endcsname{18}
\expandafter\gdef\csname val@ata.stats.2000.wildcat_launch_attempt.per_game\endcsname{\ensuremath{9.7656 \times 10^{-4}}}
\expandafter\gdef\csname val@ata.stats.2000.wildcat_launch_attempt.per_game.ci_high\endcsname{0.0028906}
\expandafter\gdef\csname val@ata.stats.2000.wildcat_launch_attempt.per_game.ci_low\endcsname{0}
\expandafter\gdef\csname val@ata.stats.2000.wildcat_lost.per_game\endcsname{0}
\expandafter\gdef\csname val@ata.stats.2000.wildcat_lost.per_game.ci_high\endcsname{0}
\expandafter\gdef\csname val@ata.stats.2000.wildcat_lost.per_game.ci_low\endcsname{0}
\expandafter\gdef\csname val@ata.stats.2000.wsm.first_round\endcsname{14.191}
\expandafter\gdef\csname val@ata.stats.2000.wsm.per_game\endcsname{2.9902}
\expandafter\gdef\csname val@ata.stats.2000.wsm.per_game.ci_high\endcsname{3.0647}
\expandafter\gdef\csname val@ata.stats.2000.wsm.per_game.ci_low\endcsname{2.9157}
\expandafter\gdef\csname val@ata.stats.4000.active_sonar.first_round\endcsname{none}
\expandafter\gdef\csname val@ata.stats.4000.active_sonar.per_game\endcsname{0}
\expandafter\gdef\csname val@ata.stats.4000.active_sonar.per_game.ci_high\endcsname{0}
\expandafter\gdef\csname val@ata.stats.4000.active_sonar.per_game.ci_low\endcsname{0}
\expandafter\gdef\csname val@ata.stats.4000.active_sonar_akula.first_round\endcsname{none}
\expandafter\gdef\csname val@ata.stats.4000.active_sonar_akula.per_game\endcsname{0}
\expandafter\gdef\csname val@ata.stats.4000.active_sonar_akula.per_game.ci_high\endcsname{0}
\expandafter\gdef\csname val@ata.stats.4000.active_sonar_akula.per_game.ci_low\endcsname{0}
\expandafter\gdef\csname val@ata.stats.4000.active_sonar_found.games\endcsname{0}
\expandafter\gdef\csname val@ata.stats.4000.active_sonar_found.games.ci_high\endcsname{0.37374}
\expandafter\gdef\csname val@ata.stats.4000.active_sonar_found.games.ci_low\endcsname{0}
\expandafter\gdef\csname val@ata.stats.4000.active_sonar_kilo.first_round\endcsname{none}
\expandafter\gdef\csname val@ata.stats.4000.active_sonar_kilo.per_game\endcsname{0}
\expandafter\gdef\csname val@ata.stats.4000.active_sonar_kilo.per_game.ci_high\endcsname{0}
\expandafter\gdef\csname val@ata.stats.4000.active_sonar_kilo.per_game.ci_low\endcsname{0}
\expandafter\gdef\csname val@ata.stats.4000.cruise_missile.first_round\endcsname{none}
\expandafter\gdef\csname val@ata.stats.4000.cruise_missile.per_game\endcsname{0}
\expandafter\gdef\csname val@ata.stats.4000.cruise_missile.per_game.ci_high\endcsname{0}
\expandafter\gdef\csname val@ata.stats.4000.cruise_missile.per_game.ci_low\endcsname{0}
\expandafter\gdef\csname val@ata.stats.4000.dip.first_round\endcsname{none}
\expandafter\gdef\csname val@ata.stats.4000.dip.per_game\endcsname{0}
\expandafter\gdef\csname val@ata.stats.4000.dip.per_game.ci_high\endcsname{0}
\expandafter\gdef\csname val@ata.stats.4000.dip.per_game.ci_low\endcsname{0}
\expandafter\gdef\csname val@ata.stats.4000.dip_sub_contact.first_round\endcsname{none}
\expandafter\gdef\csname val@ata.stats.4000.dip_sub_contact.per_game\endcsname{0}
\expandafter\gdef\csname val@ata.stats.4000.dip_sub_contact.per_game.ci_high\endcsname{0}
\expandafter\gdef\csname val@ata.stats.4000.dip_sub_contact.per_game.ci_low\endcsname{0}
\expandafter\gdef\csname val@ata.stats.4000.finished_games\endcsname{1024}
\expandafter\gdef\csname val@ata.stats.4000.game.blue_win\endcsname{100}
\expandafter\gdef\csname val@ata.stats.4000.game.blue_win.ci_high\endcsname{100}
\expandafter\gdef\csname val@ata.stats.4000.game.blue_win.ci_low\endcsname{99.626}
\expandafter\gdef\csname val@ata.stats.4000.game.blue_win_all_subs_sunk\endcsname{0}
\expandafter\gdef\csname val@ata.stats.4000.game.blue_win_all_subs_sunk.ci_high\endcsname{0.37374}
\expandafter\gdef\csname val@ata.stats.4000.game.blue_win_all_subs_sunk.ci_low\endcsname{0}
\expandafter\gdef\csname val@ata.stats.4000.game.goal_out_of_time\endcsname{0}
\expandafter\gdef\csname val@ata.stats.4000.game.goal_out_of_time.ci_high\endcsname{0.37374}
\expandafter\gdef\csname val@ata.stats.4000.game.goal_out_of_time.ci_low\endcsname{0}
\expandafter\gdef\csname val@ata.stats.4000.game.meu_eliminated\endcsname{0}
\expandafter\gdef\csname val@ata.stats.4000.game.meu_eliminated.ci_high\endcsname{0.37374}
\expandafter\gdef\csname val@ata.stats.4000.game.meu_eliminated.ci_low\endcsname{0}
\expandafter\gdef\csname val@ata.stats.4000.game.rounds\endcsname{19}
\expandafter\gdef\csname val@ata.stats.4000.game.rounds.ci_high\endcsname{19}
\expandafter\gdef\csname val@ata.stats.4000.game.rounds.ci_low\endcsname{19}
\expandafter\gdef\csname val@ata.stats.4000.hovertac.first_round\endcsname{none}
\expandafter\gdef\csname val@ata.stats.4000.hovertac.per_game\endcsname{0}
\expandafter\gdef\csname val@ata.stats.4000.hovertac.per_game.ci_high\endcsname{0}
\expandafter\gdef\csname val@ata.stats.4000.hovertac.per_game.ci_low\endcsname{0}
\expandafter\gdef\csname val@ata.stats.4000.infotac_merlin.first_round\endcsname{none}
\expandafter\gdef\csname val@ata.stats.4000.infotac_merlin.per_game\endcsname{0}
\expandafter\gdef\csname val@ata.stats.4000.infotac_merlin.per_game.ci_high\endcsname{0}
\expandafter\gdef\csname val@ata.stats.4000.infotac_merlin.per_game.ci_low\endcsname{0}
\expandafter\gdef\csname val@ata.stats.4000.kill.akula.probability\endcsname{0}
\expandafter\gdef\csname val@ata.stats.4000.kill.akula.probability.ci_high\endcsname{0.37374}
\expandafter\gdef\csname val@ata.stats.4000.kill.akula.probability.ci_low\endcsname{0}
\expandafter\gdef\csname val@ata.stats.4000.kill.frigate.per_game\endcsname{0}
\expandafter\gdef\csname val@ata.stats.4000.kill.frigate.per_game.ci_high\endcsname{0}
\expandafter\gdef\csname val@ata.stats.4000.kill.frigate.per_game.ci_low\endcsname{0}
\expandafter\gdef\csname val@ata.stats.4000.kill.kilo.probability\endcsname{0}
\expandafter\gdef\csname val@ata.stats.4000.kill.kilo.probability.ci_high\endcsname{0.37374}
\expandafter\gdef\csname val@ata.stats.4000.kill.kilo.probability.ci_low\endcsname{0}
\expandafter\gdef\csname val@ata.stats.4000.kill.merchant.per_game\endcsname{0}
\expandafter\gdef\csname val@ata.stats.4000.kill.merchant.per_game.ci_high\endcsname{0}
\expandafter\gdef\csname val@ata.stats.4000.kill.merchant.per_game.ci_low\endcsname{0}
\expandafter\gdef\csname val@ata.stats.4000.kill.nonsub.per_game\endcsname{0}
\expandafter\gdef\csname val@ata.stats.4000.kill.nonsub.per_game.ci_high\endcsname{0}
\expandafter\gdef\csname val@ata.stats.4000.kill.nonsub.per_game.ci_low\endcsname{0}
\expandafter\gdef\csname val@ata.stats.4000.kill.wave.per_game\endcsname{0}
\expandafter\gdef\csname val@ata.stats.4000.kill.wave.per_game.ci_high\endcsname{0}
\expandafter\gdef\csname val@ata.stats.4000.kill.wave.per_game.ci_low\endcsname{0}
\expandafter\gdef\csname val@ata.stats.4000.kills.cruise_missile.frigate\endcsname{0}
\expandafter\gdef\csname val@ata.stats.4000.kills.cruise_missile.frigate.ci_high\endcsname{0}
\expandafter\gdef\csname val@ata.stats.4000.kills.cruise_missile.frigate.ci_low\endcsname{0}
\expandafter\gdef\csname val@ata.stats.4000.kills.cruise_missile.merchant\endcsname{0}
\expandafter\gdef\csname val@ata.stats.4000.kills.cruise_missile.merchant.ci_high\endcsname{0}
\expandafter\gdef\csname val@ata.stats.4000.kills.cruise_missile.merchant.ci_low\endcsname{0}
\expandafter\gdef\csname val@ata.stats.4000.kills.cruise_missile.wave\endcsname{0}
\expandafter\gdef\csname val@ata.stats.4000.kills.cruise_missile.wave.ci_high\endcsname{0}
\expandafter\gdef\csname val@ata.stats.4000.kills.cruise_missile.wave.ci_low\endcsname{0}
\expandafter\gdef\csname val@ata.stats.4000.kills.hovertac.akula\endcsname{0}
\expandafter\gdef\csname val@ata.stats.4000.kills.hovertac.akula.ci_high\endcsname{0}
\expandafter\gdef\csname val@ata.stats.4000.kills.hovertac.akula.ci_low\endcsname{0}
\expandafter\gdef\csname val@ata.stats.4000.kills.hovertac.kilo\endcsname{0}
\expandafter\gdef\csname val@ata.stats.4000.kills.hovertac.kilo.ci_high\endcsname{0}
\expandafter\gdef\csname val@ata.stats.4000.kills.hovertac.kilo.ci_low\endcsname{0}
\expandafter\gdef\csname val@ata.stats.4000.kills.hovertac.nonsub\endcsname{0}
\expandafter\gdef\csname val@ata.stats.4000.kills.hovertac.nonsub.ci_high\endcsname{0}
\expandafter\gdef\csname val@ata.stats.4000.kills.hovertac.nonsub.ci_low\endcsname{0}
\expandafter\gdef\csname val@ata.stats.4000.kills.infotac_merlin.akula\endcsname{0}
\expandafter\gdef\csname val@ata.stats.4000.kills.infotac_merlin.akula.ci_high\endcsname{0}
\expandafter\gdef\csname val@ata.stats.4000.kills.infotac_merlin.akula.ci_low\endcsname{0}
\expandafter\gdef\csname val@ata.stats.4000.kills.infotac_merlin.kilo\endcsname{0}
\expandafter\gdef\csname val@ata.stats.4000.kills.infotac_merlin.kilo.ci_high\endcsname{0}
\expandafter\gdef\csname val@ata.stats.4000.kills.infotac_merlin.kilo.ci_low\endcsname{0}
\expandafter\gdef\csname val@ata.stats.4000.kills.infotac_merlin.nonsub\endcsname{0}
\expandafter\gdef\csname val@ata.stats.4000.kills.infotac_merlin.nonsub.ci_high\endcsname{0}
\expandafter\gdef\csname val@ata.stats.4000.kills.infotac_merlin.nonsub.ci_low\endcsname{0}
\expandafter\gdef\csname val@ata.stats.4000.kills.mtls.akula\endcsname{0}
\expandafter\gdef\csname val@ata.stats.4000.kills.mtls.akula.ci_high\endcsname{0}
\expandafter\gdef\csname val@ata.stats.4000.kills.mtls.akula.ci_low\endcsname{0}
\expandafter\gdef\csname val@ata.stats.4000.kills.mtls.kilo\endcsname{0}
\expandafter\gdef\csname val@ata.stats.4000.kills.mtls.kilo.ci_high\endcsname{0}
\expandafter\gdef\csname val@ata.stats.4000.kills.mtls.kilo.ci_low\endcsname{0}
\expandafter\gdef\csname val@ata.stats.4000.kills.mtls.nonsub\endcsname{0}
\expandafter\gdef\csname val@ata.stats.4000.kills.mtls.nonsub.ci_high\endcsname{0}
\expandafter\gdef\csname val@ata.stats.4000.kills.mtls.nonsub.ci_low\endcsname{0}
\expandafter\gdef\csname val@ata.stats.4000.kills.stingray_wildcat.akula\endcsname{0}
\expandafter\gdef\csname val@ata.stats.4000.kills.stingray_wildcat.akula.ci_high\endcsname{0}
\expandafter\gdef\csname val@ata.stats.4000.kills.stingray_wildcat.akula.ci_low\endcsname{0}
\expandafter\gdef\csname val@ata.stats.4000.kills.stingray_wildcat.kilo\endcsname{0}
\expandafter\gdef\csname val@ata.stats.4000.kills.stingray_wildcat.kilo.ci_high\endcsname{0}
\expandafter\gdef\csname val@ata.stats.4000.kills.stingray_wildcat.kilo.ci_low\endcsname{0}
\expandafter\gdef\csname val@ata.stats.4000.kills.stingray_wildcat.nonsub\endcsname{0}
\expandafter\gdef\csname val@ata.stats.4000.kills.stingray_wildcat.nonsub.ci_high\endcsname{0}
\expandafter\gdef\csname val@ata.stats.4000.kills.stingray_wildcat.nonsub.ci_low\endcsname{0}
\expandafter\gdef\csname val@ata.stats.4000.kills.torpedo_akula.frigate\endcsname{0}
\expandafter\gdef\csname val@ata.stats.4000.kills.torpedo_akula.frigate.ci_high\endcsname{0}
\expandafter\gdef\csname val@ata.stats.4000.kills.torpedo_akula.frigate.ci_low\endcsname{0}
\expandafter\gdef\csname val@ata.stats.4000.kills.torpedo_akula.merchant\endcsname{0}
\expandafter\gdef\csname val@ata.stats.4000.kills.torpedo_akula.merchant.ci_high\endcsname{0}
\expandafter\gdef\csname val@ata.stats.4000.kills.torpedo_akula.merchant.ci_low\endcsname{0}
\expandafter\gdef\csname val@ata.stats.4000.kills.torpedo_akula.wave\endcsname{0}
\expandafter\gdef\csname val@ata.stats.4000.kills.torpedo_akula.wave.ci_high\endcsname{0}
\expandafter\gdef\csname val@ata.stats.4000.kills.torpedo_akula.wave.ci_low\endcsname{0}
\expandafter\gdef\csname val@ata.stats.4000.kills.torpedo_kilo.frigate\endcsname{0}
\expandafter\gdef\csname val@ata.stats.4000.kills.torpedo_kilo.frigate.ci_high\endcsname{0}
\expandafter\gdef\csname val@ata.stats.4000.kills.torpedo_kilo.frigate.ci_low\endcsname{0}
\expandafter\gdef\csname val@ata.stats.4000.kills.torpedo_kilo.merchant\endcsname{0}
\expandafter\gdef\csname val@ata.stats.4000.kills.torpedo_kilo.merchant.ci_high\endcsname{0}
\expandafter\gdef\csname val@ata.stats.4000.kills.torpedo_kilo.merchant.ci_low\endcsname{0}
\expandafter\gdef\csname val@ata.stats.4000.kills.torpedo_kilo.wave\endcsname{0}
\expandafter\gdef\csname val@ata.stats.4000.kills.torpedo_kilo.wave.ci_high\endcsname{0}
\expandafter\gdef\csname val@ata.stats.4000.kills.torpedo_kilo.wave.ci_low\endcsname{0}
\expandafter\gdef\csname val@ata.stats.4000.lfas.first_round\endcsname{none}
\expandafter\gdef\csname val@ata.stats.4000.lfas.per_game\endcsname{0}
\expandafter\gdef\csname val@ata.stats.4000.lfas.per_game.ci_high\endcsname{0}
\expandafter\gdef\csname val@ata.stats.4000.lfas.per_game.ci_low\endcsname{0}
\expandafter\gdef\csname val@ata.stats.4000.lfas_sub_contact.first_round\endcsname{none}
\expandafter\gdef\csname val@ata.stats.4000.lfas_sub_contact.per_game\endcsname{0}
\expandafter\gdef\csname val@ata.stats.4000.lfas_sub_contact.per_game.ci_high\endcsname{0}
\expandafter\gdef\csname val@ata.stats.4000.lfas_sub_contact.per_game.ci_low\endcsname{0}
\expandafter\gdef\csname val@ata.stats.4000.mast_exposure.first_round\endcsname{1.002}
\expandafter\gdef\csname val@ata.stats.4000.mast_exposure.per_game\endcsname{20.445}
\expandafter\gdef\csname val@ata.stats.4000.mast_exposure.per_game.ci_high\endcsname{20.671}
\expandafter\gdef\csname val@ata.stats.4000.mast_exposure.per_game.ci_low\endcsname{20.22}
\expandafter\gdef\csname val@ata.stats.4000.merlin_launch.first_round\endcsname{none}
\expandafter\gdef\csname val@ata.stats.4000.merlin_launch.per_game\endcsname{0}
\expandafter\gdef\csname val@ata.stats.4000.merlin_launch.per_game.ci_high\endcsname{0}
\expandafter\gdef\csname val@ata.stats.4000.merlin_launch.per_game.ci_low\endcsname{0}
\expandafter\gdef\csname val@ata.stats.4000.merlin_launch_attempt.first_round\endcsname{none}
\expandafter\gdef\csname val@ata.stats.4000.merlin_launch_attempt.per_game\endcsname{0}
\expandafter\gdef\csname val@ata.stats.4000.merlin_launch_attempt.per_game.ci_high\endcsname{0}
\expandafter\gdef\csname val@ata.stats.4000.merlin_launch_attempt.per_game.ci_low\endcsname{0}
\expandafter\gdef\csname val@ata.stats.4000.merlin_lost.per_game\endcsname{0}
\expandafter\gdef\csname val@ata.stats.4000.merlin_lost.per_game.ci_high\endcsname{0}
\expandafter\gdef\csname val@ata.stats.4000.merlin_lost.per_game.ci_low\endcsname{0}
\expandafter\gdef\csname val@ata.stats.4000.mtls.first_round\endcsname{none}
\expandafter\gdef\csname val@ata.stats.4000.mtls.per_game\endcsname{0}
\expandafter\gdef\csname val@ata.stats.4000.mtls.per_game.ci_high\endcsname{0}
\expandafter\gdef\csname val@ata.stats.4000.mtls.per_game.ci_low\endcsname{0}
\expandafter\gdef\csname val@ata.stats.4000.periscope.first_round\endcsname{none}
\expandafter\gdef\csname val@ata.stats.4000.periscope.per_game\endcsname{0}
\expandafter\gdef\csname val@ata.stats.4000.periscope.per_game.ci_high\endcsname{0}
\expandafter\gdef\csname val@ata.stats.4000.periscope.per_game.ci_low\endcsname{0}
\expandafter\gdef\csname val@ata.stats.4000.periscope_akula.first_round\endcsname{none}
\expandafter\gdef\csname val@ata.stats.4000.periscope_akula.per_game\endcsname{0}
\expandafter\gdef\csname val@ata.stats.4000.periscope_akula.per_game.ci_high\endcsname{0}
\expandafter\gdef\csname val@ata.stats.4000.periscope_akula.per_game.ci_low\endcsname{0}
\expandafter\gdef\csname val@ata.stats.4000.periscope_found.games\endcsname{0}
\expandafter\gdef\csname val@ata.stats.4000.periscope_found.games.ci_high\endcsname{0.37374}
\expandafter\gdef\csname val@ata.stats.4000.periscope_found.games.ci_low\endcsname{0}
\expandafter\gdef\csname val@ata.stats.4000.periscope_found_meu.games\endcsname{0}
\expandafter\gdef\csname val@ata.stats.4000.periscope_found_meu.games.ci_high\endcsname{0.37374}
\expandafter\gdef\csname val@ata.stats.4000.periscope_found_meu.games.ci_low\endcsname{0}
\expandafter\gdef\csname val@ata.stats.4000.periscope_kilo.first_round\endcsname{none}
\expandafter\gdef\csname val@ata.stats.4000.periscope_kilo.per_game\endcsname{0}
\expandafter\gdef\csname val@ata.stats.4000.periscope_kilo.per_game.ci_high\endcsname{0}
\expandafter\gdef\csname val@ata.stats.4000.periscope_kilo.per_game.ci_low\endcsname{0}
\expandafter\gdef\csname val@ata.stats.4000.rate.active_sonar_found\endcsname{none}
\expandafter\gdef\csname val@ata.stats.4000.rate.dip_sub_contact\endcsname{none}
\expandafter\gdef\csname val@ata.stats.4000.rate.hit.cruise_missile\endcsname{none}
\expandafter\gdef\csname val@ata.stats.4000.rate.hit.hovertac\endcsname{none}
\expandafter\gdef\csname val@ata.stats.4000.rate.hit.infotac_merlin\endcsname{none}
\expandafter\gdef\csname val@ata.stats.4000.rate.hit.mtls\endcsname{none}
\expandafter\gdef\csname val@ata.stats.4000.rate.hit.stingray_wildcat\endcsname{none}
\expandafter\gdef\csname val@ata.stats.4000.rate.hit.torpedo_akula\endcsname{none}
\expandafter\gdef\csname val@ata.stats.4000.rate.hit.torpedo_kilo\endcsname{none}
\expandafter\gdef\csname val@ata.stats.4000.rate.hovertac_share\endcsname{none}
\expandafter\gdef\csname val@ata.stats.4000.rate.lfas_sub_contact\endcsname{none}
\expandafter\gdef\csname val@ata.stats.4000.rate.merlin_launch_success\endcsname{none}
\expandafter\gdef\csname val@ata.stats.4000.rate.periscope_found\endcsname{none}
\expandafter\gdef\csname val@ata.stats.4000.rate.reclass_resolved\endcsname{none}
\expandafter\gdef\csname val@ata.stats.4000.rate.reclass_sub_share\endcsname{none}
\expandafter\gdef\csname val@ata.stats.4000.rate.riser_detection\endcsname{0}
\expandafter\gdef\csname val@ata.stats.4000.rate.riser_detection.ci_high\endcsname{0.018345}
\expandafter\gdef\csname val@ata.stats.4000.rate.riser_detection.ci_low\endcsname{0}
\expandafter\gdef\csname val@ata.stats.4000.rate.slameye_detection\endcsname{none}
\expandafter\gdef\csname val@ata.stats.4000.rate.wildcat_launch_success\endcsname{none}
\expandafter\gdef\csname val@ata.stats.4000.reclass_contacts.per_game\endcsname{0}
\expandafter\gdef\csname val@ata.stats.4000.reclass_contacts.per_game.ci_high\endcsname{0}
\expandafter\gdef\csname val@ata.stats.4000.reclass_contacts.per_game.ci_low\endcsname{0}
\expandafter\gdef\csname val@ata.stats.4000.reclass_dip.first_round\endcsname{none}
\expandafter\gdef\csname val@ata.stats.4000.reclass_dip.per_game\endcsname{0}
\expandafter\gdef\csname val@ata.stats.4000.reclass_dip.per_game.ci_high\endcsname{0}
\expandafter\gdef\csname val@ata.stats.4000.reclass_dip.per_game.ci_low\endcsname{0}
\expandafter\gdef\csname val@ata.stats.4000.reclass_to_nonsub.per_game\endcsname{0}
\expandafter\gdef\csname val@ata.stats.4000.reclass_to_nonsub.per_game.ci_high\endcsname{0}
\expandafter\gdef\csname val@ata.stats.4000.reclass_to_nonsub.per_game.ci_low\endcsname{0}
\expandafter\gdef\csname val@ata.stats.4000.reclass_to_sub.per_game\endcsname{0}
\expandafter\gdef\csname val@ata.stats.4000.reclass_to_sub.per_game.ci_high\endcsname{0}
\expandafter\gdef\csname val@ata.stats.4000.reclass_to_sub.per_game.ci_low\endcsname{0}
\expandafter\gdef\csname val@ata.stats.4000.reclass_unresolved.per_game\endcsname{0}
\expandafter\gdef\csname val@ata.stats.4000.reclass_unresolved.per_game.ci_high\endcsname{0}
\expandafter\gdef\csname val@ata.stats.4000.reclass_unresolved.per_game.ci_low\endcsname{0}
\expandafter\gdef\csname val@ata.stats.4000.riser_detection.first_round\endcsname{none}
\expandafter\gdef\csname val@ata.stats.4000.riser_detection.per_game\endcsname{0}
\expandafter\gdef\csname val@ata.stats.4000.riser_detection.per_game.ci_high\endcsname{0}
\expandafter\gdef\csname val@ata.stats.4000.riser_detection.per_game.ci_low\endcsname{0}
\expandafter\gdef\csname val@ata.stats.4000.slameye_detection.first_round\endcsname{none}
\expandafter\gdef\csname val@ata.stats.4000.slameye_detection.per_game\endcsname{0}
\expandafter\gdef\csname val@ata.stats.4000.slameye_detection.per_game.ci_high\endcsname{0}
\expandafter\gdef\csname val@ata.stats.4000.slameye_detection.per_game.ci_low\endcsname{0}
\expandafter\gdef\csname val@ata.stats.4000.snort.first_round\endcsname{none}
\expandafter\gdef\csname val@ata.stats.4000.snort.per_game\endcsname{0}
\expandafter\gdef\csname val@ata.stats.4000.snort.per_game.ci_high\endcsname{0}
\expandafter\gdef\csname val@ata.stats.4000.snort.per_game.ci_low\endcsname{0}
\expandafter\gdef\csname val@ata.stats.4000.stingray_merlin.first_round\endcsname{none}
\expandafter\gdef\csname val@ata.stats.4000.stingray_merlin.per_game\endcsname{0}
\expandafter\gdef\csname val@ata.stats.4000.stingray_merlin.per_game.ci_high\endcsname{0}
\expandafter\gdef\csname val@ata.stats.4000.stingray_merlin.per_game.ci_low\endcsname{0}
\expandafter\gdef\csname val@ata.stats.4000.stingray_wildcat.first_round\endcsname{none}
\expandafter\gdef\csname val@ata.stats.4000.stingray_wildcat.per_game\endcsname{0}
\expandafter\gdef\csname val@ata.stats.4000.stingray_wildcat.per_game.ci_high\endcsname{0}
\expandafter\gdef\csname val@ata.stats.4000.stingray_wildcat.per_game.ci_low\endcsname{0}
\expandafter\gdef\csname val@ata.stats.4000.torpedo_akula.first_round\endcsname{none}
\expandafter\gdef\csname val@ata.stats.4000.torpedo_akula.per_game\endcsname{0}
\expandafter\gdef\csname val@ata.stats.4000.torpedo_akula.per_game.ci_high\endcsname{0}
\expandafter\gdef\csname val@ata.stats.4000.torpedo_akula.per_game.ci_low\endcsname{0}
\expandafter\gdef\csname val@ata.stats.4000.torpedo_kilo.first_round\endcsname{none}
\expandafter\gdef\csname val@ata.stats.4000.torpedo_kilo.per_game\endcsname{0}
\expandafter\gdef\csname val@ata.stats.4000.torpedo_kilo.per_game.ci_high\endcsname{0}
\expandafter\gdef\csname val@ata.stats.4000.torpedo_kilo.per_game.ci_low\endcsname{0}
\expandafter\gdef\csname val@ata.stats.4000.unfinished_games\endcsname{0}
\expandafter\gdef\csname val@ata.stats.4000.wildcat_launch.first_round\endcsname{none}
\expandafter\gdef\csname val@ata.stats.4000.wildcat_launch.per_game\endcsname{0}
\expandafter\gdef\csname val@ata.stats.4000.wildcat_launch.per_game.ci_high\endcsname{0}
\expandafter\gdef\csname val@ata.stats.4000.wildcat_launch.per_game.ci_low\endcsname{0}
\expandafter\gdef\csname val@ata.stats.4000.wildcat_launch_attempt.first_round\endcsname{none}
\expandafter\gdef\csname val@ata.stats.4000.wildcat_launch_attempt.per_game\endcsname{0}
\expandafter\gdef\csname val@ata.stats.4000.wildcat_launch_attempt.per_game.ci_high\endcsname{0}
\expandafter\gdef\csname val@ata.stats.4000.wildcat_launch_attempt.per_game.ci_low\endcsname{0}
\expandafter\gdef\csname val@ata.stats.4000.wildcat_lost.per_game\endcsname{0}
\expandafter\gdef\csname val@ata.stats.4000.wildcat_lost.per_game.ci_high\endcsname{0}
\expandafter\gdef\csname val@ata.stats.4000.wildcat_lost.per_game.ci_low\endcsname{0}
\expandafter\gdef\csname val@ata.stats.4000.wsm.first_round\endcsname{1.002}
\expandafter\gdef\csname val@ata.stats.4000.wsm.per_game\endcsname{10.223}
\expandafter\gdef\csname val@ata.stats.4000.wsm.per_game.ci_high\endcsname{10.335}
\expandafter\gdef\csname val@ata.stats.4000.wsm.per_game.ci_low\endcsname{10.11}
\expandafter\gdef\csname val@ata.stats.500.active_sonar.first_round\endcsname{11.389}
\expandafter\gdef\csname val@ata.stats.500.active_sonar.per_game\endcsname{10.396}
\expandafter\gdef\csname val@ata.stats.500.active_sonar.per_game.ci_high\endcsname{10.92}
\expandafter\gdef\csname val@ata.stats.500.active_sonar.per_game.ci_low\endcsname{9.8726}
\expandafter\gdef\csname val@ata.stats.500.active_sonar_akula.first_round\endcsname{11.379}
\expandafter\gdef\csname val@ata.stats.500.active_sonar_akula.per_game\endcsname{5.0713}
\expandafter\gdef\csname val@ata.stats.500.active_sonar_akula.per_game.ci_high\endcsname{5.3273}
\expandafter\gdef\csname val@ata.stats.500.active_sonar_akula.per_game.ci_low\endcsname{4.8153}
\expandafter\gdef\csname val@ata.stats.500.active_sonar_found.games\endcsname{76.367}
\expandafter\gdef\csname val@ata.stats.500.active_sonar_found.games.ci_high\endcsname{78.868}
\expandafter\gdef\csname val@ata.stats.500.active_sonar_found.games.ci_low\endcsname{73.67}
\expandafter\gdef\csname val@ata.stats.500.active_sonar_kilo.first_round\endcsname{11.444}
\expandafter\gdef\csname val@ata.stats.500.active_sonar_kilo.per_game\endcsname{5.3252}
\expandafter\gdef\csname val@ata.stats.500.active_sonar_kilo.per_game.ci_high\endcsname{5.5941}
\expandafter\gdef\csname val@ata.stats.500.active_sonar_kilo.per_game.ci_low\endcsname{5.0563}
\expandafter\gdef\csname val@ata.stats.500.cruise_missile.first_round\endcsname{11.251}
\expandafter\gdef\csname val@ata.stats.500.cruise_missile.per_game\endcsname{13.049}
\expandafter\gdef\csname val@ata.stats.500.cruise_missile.per_game.ci_high\endcsname{13.299}
\expandafter\gdef\csname val@ata.stats.500.cruise_missile.per_game.ci_low\endcsname{12.798}
\expandafter\gdef\csname val@ata.stats.500.dip.first_round\endcsname{8.4574}
\expandafter\gdef\csname val@ata.stats.500.dip.per_game\endcsname{0.31934}
\expandafter\gdef\csname val@ata.stats.500.dip.per_game.ci_high\endcsname{0.3614}
\expandafter\gdef\csname val@ata.stats.500.dip.per_game.ci_low\endcsname{0.27727}
\expandafter\gdef\csname val@ata.stats.500.dip_sub_contact.first_round\endcsname{none}
\expandafter\gdef\csname val@ata.stats.500.dip_sub_contact.per_game\endcsname{0}
\expandafter\gdef\csname val@ata.stats.500.dip_sub_contact.per_game.ci_high\endcsname{0}
\expandafter\gdef\csname val@ata.stats.500.dip_sub_contact.per_game.ci_low\endcsname{0}
\expandafter\gdef\csname val@ata.stats.500.finished_games\endcsname{1024}
\expandafter\gdef\csname val@ata.stats.500.game.blue_win\endcsname{78.027}
\expandafter\gdef\csname val@ata.stats.500.game.blue_win.ci_high\endcsname{80.456}
\expandafter\gdef\csname val@ata.stats.500.game.blue_win.ci_low\endcsname{75.389}
\expandafter\gdef\csname val@ata.stats.500.game.blue_win_all_subs_sunk\endcsname{0}
\expandafter\gdef\csname val@ata.stats.500.game.blue_win_all_subs_sunk.ci_high\endcsname{0.37374}
\expandafter\gdef\csname val@ata.stats.500.game.blue_win_all_subs_sunk.ci_low\endcsname{0}
\expandafter\gdef\csname val@ata.stats.500.game.goal_out_of_time\endcsname{0}
\expandafter\gdef\csname val@ata.stats.500.game.goal_out_of_time.ci_high\endcsname{0.37374}
\expandafter\gdef\csname val@ata.stats.500.game.goal_out_of_time.ci_low\endcsname{0}
\expandafter\gdef\csname val@ata.stats.500.game.meu_eliminated\endcsname{21.973}
\expandafter\gdef\csname val@ata.stats.500.game.meu_eliminated.ci_high\endcsname{24.611}
\expandafter\gdef\csname val@ata.stats.500.game.meu_eliminated.ci_low\endcsname{19.544}
\expandafter\gdef\csname val@ata.stats.500.game.rounds\endcsname{18.586}
\expandafter\gdef\csname val@ata.stats.500.game.rounds.ci_high\endcsname{18.666}
\expandafter\gdef\csname val@ata.stats.500.game.rounds.ci_low\endcsname{18.506}
\expandafter\gdef\csname val@ata.stats.500.hovertac.first_round\endcsname{none}
\expandafter\gdef\csname val@ata.stats.500.hovertac.per_game\endcsname{0}
\expandafter\gdef\csname val@ata.stats.500.hovertac.per_game.ci_high\endcsname{0}
\expandafter\gdef\csname val@ata.stats.500.hovertac.per_game.ci_low\endcsname{0}
\expandafter\gdef\csname val@ata.stats.500.infotac_merlin.first_round\endcsname{none}
\expandafter\gdef\csname val@ata.stats.500.infotac_merlin.per_game\endcsname{0}
\expandafter\gdef\csname val@ata.stats.500.infotac_merlin.per_game.ci_high\endcsname{0}
\expandafter\gdef\csname val@ata.stats.500.infotac_merlin.per_game.ci_low\endcsname{0}
\expandafter\gdef\csname val@ata.stats.500.kill.akula.probability\endcsname{0}
\expandafter\gdef\csname val@ata.stats.500.kill.akula.probability.ci_high\endcsname{0.37374}
\expandafter\gdef\csname val@ata.stats.500.kill.akula.probability.ci_low\endcsname{0}
\expandafter\gdef\csname val@ata.stats.500.kill.frigate.per_game\endcsname{0.020508}
\expandafter\gdef\csname val@ata.stats.500.kill.frigate.per_game.ci_high\endcsname{0.029193}
\expandafter\gdef\csname val@ata.stats.500.kill.frigate.per_game.ci_low\endcsname{0.011823}
\expandafter\gdef\csname val@ata.stats.500.kill.kilo.probability\endcsname{0}
\expandafter\gdef\csname val@ata.stats.500.kill.kilo.probability.ci_high\endcsname{0.37374}
\expandafter\gdef\csname val@ata.stats.500.kill.kilo.probability.ci_low\endcsname{0}
\expandafter\gdef\csname val@ata.stats.500.kill.merchant.per_game\endcsname{0.24902}
\expandafter\gdef\csname val@ata.stats.500.kill.merchant.per_game.ci_high\endcsname{0.27853}
\expandafter\gdef\csname val@ata.stats.500.kill.merchant.per_game.ci_low\endcsname{0.21951}
\expandafter\gdef\csname val@ata.stats.500.kill.nonsub.per_game\endcsname{0.0019531}
\expandafter\gdef\csname val@ata.stats.500.kill.nonsub.per_game.ci_high\endcsname{0.0046586}
\expandafter\gdef\csname val@ata.stats.500.kill.nonsub.per_game.ci_low\endcsname{0}
\expandafter\gdef\csname val@ata.stats.500.kill.wave.per_game\endcsname{0.21973}
\expandafter\gdef\csname val@ata.stats.500.kill.wave.per_game.ci_high\endcsname{0.2451}
\expandafter\gdef\csname val@ata.stats.500.kill.wave.per_game.ci_low\endcsname{0.19435}
\expandafter\gdef\csname val@ata.stats.500.kills.cruise_missile.frigate\endcsname{\ensuremath{9.7656 \times 10^{-4}}}
\expandafter\gdef\csname val@ata.stats.500.kills.cruise_missile.frigate.ci_high\endcsname{0.0028906}
\expandafter\gdef\csname val@ata.stats.500.kills.cruise_missile.frigate.ci_low\endcsname{0}
\expandafter\gdef\csname val@ata.stats.500.kills.cruise_missile.merchant\endcsname{0.0019531}
\expandafter\gdef\csname val@ata.stats.500.kills.cruise_missile.merchant.ci_high\endcsname{0.0046586}
\expandafter\gdef\csname val@ata.stats.500.kills.cruise_missile.merchant.ci_low\endcsname{0}
\expandafter\gdef\csname val@ata.stats.500.kills.cruise_missile.wave\endcsname{0}
\expandafter\gdef\csname val@ata.stats.500.kills.cruise_missile.wave.ci_high\endcsname{0}
\expandafter\gdef\csname val@ata.stats.500.kills.cruise_missile.wave.ci_low\endcsname{0}
\expandafter\gdef\csname val@ata.stats.500.kills.hovertac.akula\endcsname{0}
\expandafter\gdef\csname val@ata.stats.500.kills.hovertac.akula.ci_high\endcsname{0}
\expandafter\gdef\csname val@ata.stats.500.kills.hovertac.akula.ci_low\endcsname{0}
\expandafter\gdef\csname val@ata.stats.500.kills.hovertac.kilo\endcsname{0}
\expandafter\gdef\csname val@ata.stats.500.kills.hovertac.kilo.ci_high\endcsname{0}
\expandafter\gdef\csname val@ata.stats.500.kills.hovertac.kilo.ci_low\endcsname{0}
\expandafter\gdef\csname val@ata.stats.500.kills.hovertac.nonsub\endcsname{0}
\expandafter\gdef\csname val@ata.stats.500.kills.hovertac.nonsub.ci_high\endcsname{0}
\expandafter\gdef\csname val@ata.stats.500.kills.hovertac.nonsub.ci_low\endcsname{0}
\expandafter\gdef\csname val@ata.stats.500.kills.infotac_merlin.akula\endcsname{0}
\expandafter\gdef\csname val@ata.stats.500.kills.infotac_merlin.akula.ci_high\endcsname{0}
\expandafter\gdef\csname val@ata.stats.500.kills.infotac_merlin.akula.ci_low\endcsname{0}
\expandafter\gdef\csname val@ata.stats.500.kills.infotac_merlin.kilo\endcsname{0}
\expandafter\gdef\csname val@ata.stats.500.kills.infotac_merlin.kilo.ci_high\endcsname{0}
\expandafter\gdef\csname val@ata.stats.500.kills.infotac_merlin.kilo.ci_low\endcsname{0}
\expandafter\gdef\csname val@ata.stats.500.kills.infotac_merlin.nonsub\endcsname{0}
\expandafter\gdef\csname val@ata.stats.500.kills.infotac_merlin.nonsub.ci_high\endcsname{0}
\expandafter\gdef\csname val@ata.stats.500.kills.infotac_merlin.nonsub.ci_low\endcsname{0}
\expandafter\gdef\csname val@ata.stats.500.kills.mtls.akula\endcsname{0}
\expandafter\gdef\csname val@ata.stats.500.kills.mtls.akula.ci_high\endcsname{0}
\expandafter\gdef\csname val@ata.stats.500.kills.mtls.akula.ci_low\endcsname{0}
\expandafter\gdef\csname val@ata.stats.500.kills.mtls.kilo\endcsname{0}
\expandafter\gdef\csname val@ata.stats.500.kills.mtls.kilo.ci_high\endcsname{0}
\expandafter\gdef\csname val@ata.stats.500.kills.mtls.kilo.ci_low\endcsname{0}
\expandafter\gdef\csname val@ata.stats.500.kills.mtls.nonsub\endcsname{0.0019531}
\expandafter\gdef\csname val@ata.stats.500.kills.mtls.nonsub.ci_high\endcsname{0.0046586}
\expandafter\gdef\csname val@ata.stats.500.kills.mtls.nonsub.ci_low\endcsname{0}
\expandafter\gdef\csname val@ata.stats.500.kills.stingray_wildcat.akula\endcsname{0}
\expandafter\gdef\csname val@ata.stats.500.kills.stingray_wildcat.akula.ci_high\endcsname{0}
\expandafter\gdef\csname val@ata.stats.500.kills.stingray_wildcat.akula.ci_low\endcsname{0}
\expandafter\gdef\csname val@ata.stats.500.kills.stingray_wildcat.kilo\endcsname{0}
\expandafter\gdef\csname val@ata.stats.500.kills.stingray_wildcat.kilo.ci_high\endcsname{0}
\expandafter\gdef\csname val@ata.stats.500.kills.stingray_wildcat.kilo.ci_low\endcsname{0}
\expandafter\gdef\csname val@ata.stats.500.kills.stingray_wildcat.nonsub\endcsname{0}
\expandafter\gdef\csname val@ata.stats.500.kills.stingray_wildcat.nonsub.ci_high\endcsname{0}
\expandafter\gdef\csname val@ata.stats.500.kills.stingray_wildcat.nonsub.ci_low\endcsname{0}
\expandafter\gdef\csname val@ata.stats.500.kills.torpedo_akula.frigate\endcsname{0.0039062}
\expandafter\gdef\csname val@ata.stats.500.kills.torpedo_akula.frigate.ci_high\endcsname{0.0077287}
\expandafter\gdef\csname val@ata.stats.500.kills.torpedo_akula.frigate.ci_low\endcsname{\ensuremath{8.3812 \times 10^{-5}}}
\expandafter\gdef\csname val@ata.stats.500.kills.torpedo_akula.merchant\endcsname{0.13379}
\expandafter\gdef\csname val@ata.stats.500.kills.torpedo_akula.merchant.ci_high\endcsname{0.15568}
\expandafter\gdef\csname val@ata.stats.500.kills.torpedo_akula.merchant.ci_low\endcsname{0.1119}
\expandafter\gdef\csname val@ata.stats.500.kills.torpedo_akula.wave\endcsname{0.16797}
\expandafter\gdef\csname val@ata.stats.500.kills.torpedo_akula.wave.ci_high\endcsname{0.19088}
\expandafter\gdef\csname val@ata.stats.500.kills.torpedo_akula.wave.ci_low\endcsname{0.14506}
\expandafter\gdef\csname val@ata.stats.500.kills.torpedo_kilo.frigate\endcsname{0.015625}
\expandafter\gdef\csname val@ata.stats.500.kills.torpedo_kilo.frigate.ci_high\endcsname{0.023225}
\expandafter\gdef\csname val@ata.stats.500.kills.torpedo_kilo.frigate.ci_low\endcsname{0.0080252}
\expandafter\gdef\csname val@ata.stats.500.kills.torpedo_kilo.merchant\endcsname{0.11328}
\expandafter\gdef\csname val@ata.stats.500.kills.torpedo_kilo.merchant.ci_high\endcsname{0.13308}
\expandafter\gdef\csname val@ata.stats.500.kills.torpedo_kilo.merchant.ci_low\endcsname{0.093486}
\expandafter\gdef\csname val@ata.stats.500.kills.torpedo_kilo.wave\endcsname{0.051758}
\expandafter\gdef\csname val@ata.stats.500.kills.torpedo_kilo.wave.ci_high\endcsname{0.065333}
\expandafter\gdef\csname val@ata.stats.500.kills.torpedo_kilo.wave.ci_low\endcsname{0.038182}
\expandafter\gdef\csname val@ata.stats.500.lfas.first_round\endcsname{7.9146}
\expandafter\gdef\csname val@ata.stats.500.lfas.per_game\endcsname{0.90723}
\expandafter\gdef\csname val@ata.stats.500.lfas.per_game.ci_high\endcsname{0.9673}
\expandafter\gdef\csname val@ata.stats.500.lfas.per_game.ci_low\endcsname{0.84715}
\expandafter\gdef\csname val@ata.stats.500.lfas_sub_contact.first_round\endcsname{13}
\expandafter\gdef\csname val@ata.stats.500.lfas_sub_contact.per_game\endcsname{\ensuremath{9.7656 \times 10^{-4}}}
\expandafter\gdef\csname val@ata.stats.500.lfas_sub_contact.per_game.ci_high\endcsname{0.0028906}
\expandafter\gdef\csname val@ata.stats.500.lfas_sub_contact.per_game.ci_low\endcsname{0}
\expandafter\gdef\csname val@ata.stats.500.mast_exposure.first_round\endcsname{1.6943}
\expandafter\gdef\csname val@ata.stats.500.mast_exposure.per_game\endcsname{17.006}
\expandafter\gdef\csname val@ata.stats.500.mast_exposure.per_game.ci_high\endcsname{17.548}
\expandafter\gdef\csname val@ata.stats.500.mast_exposure.per_game.ci_low\endcsname{16.464}
\expandafter\gdef\csname val@ata.stats.500.merlin_launch.first_round\endcsname{6.0613}
\expandafter\gdef\csname val@ata.stats.500.merlin_launch.per_game\endcsname{0.68359}
\expandafter\gdef\csname val@ata.stats.500.merlin_launch.per_game.ci_high\endcsname{0.72699}
\expandafter\gdef\csname val@ata.stats.500.merlin_launch.per_game.ci_low\endcsname{0.6402}
\expandafter\gdef\csname val@ata.stats.500.merlin_launch_attempt.first_round\endcsname{5.5978}
\expandafter\gdef\csname val@ata.stats.500.merlin_launch_attempt.per_game\endcsname{1.1006}
\expandafter\gdef\csname val@ata.stats.500.merlin_launch_attempt.per_game.ci_high\endcsname{1.1567}
\expandafter\gdef\csname val@ata.stats.500.merlin_launch_attempt.per_game.ci_low\endcsname{1.0445}
\expandafter\gdef\csname val@ata.stats.500.merlin_lost.per_game\endcsname{0.58594}
\expandafter\gdef\csname val@ata.stats.500.merlin_lost.per_game.ci_high\endcsname{0.62622}
\expandafter\gdef\csname val@ata.stats.500.merlin_lost.per_game.ci_low\endcsname{0.54566}
\expandafter\gdef\csname val@ata.stats.500.mtls.first_round\endcsname{6.3333}
\expandafter\gdef\csname val@ata.stats.500.mtls.per_game\endcsname{0.0029297}
\expandafter\gdef\csname val@ata.stats.500.mtls.per_game.ci_high\endcsname{0.0062416}
\expandafter\gdef\csname val@ata.stats.500.mtls.per_game.ci_low\endcsname{0}
\expandafter\gdef\csname val@ata.stats.500.periscope.first_round\endcsname{11.001}
\expandafter\gdef\csname val@ata.stats.500.periscope.per_game\endcsname{5.4658}
\expandafter\gdef\csname val@ata.stats.500.periscope.per_game.ci_high\endcsname{5.7424}
\expandafter\gdef\csname val@ata.stats.500.periscope.per_game.ci_low\endcsname{5.1893}
\expandafter\gdef\csname val@ata.stats.500.periscope_akula.first_round\endcsname{none}
\expandafter\gdef\csname val@ata.stats.500.periscope_akula.per_game\endcsname{0}
\expandafter\gdef\csname val@ata.stats.500.periscope_akula.per_game.ci_high\endcsname{0}
\expandafter\gdef\csname val@ata.stats.500.periscope_akula.per_game.ci_low\endcsname{0}
\expandafter\gdef\csname val@ata.stats.500.periscope_found.games\endcsname{31.348}
\expandafter\gdef\csname val@ata.stats.500.periscope_found.games.ci_high\endcsname{34.254}
\expandafter\gdef\csname val@ata.stats.500.periscope_found.games.ci_low\endcsname{28.58}
\expandafter\gdef\csname val@ata.stats.500.periscope_found_meu.games\endcsname{11.328}
\expandafter\gdef\csname val@ata.stats.500.periscope_found_meu.games.ci_high\endcsname{13.416}
\expandafter\gdef\csname val@ata.stats.500.periscope_found_meu.games.ci_low\endcsname{9.5297}
\expandafter\gdef\csname val@ata.stats.500.periscope_kilo.first_round\endcsname{11.001}
\expandafter\gdef\csname val@ata.stats.500.periscope_kilo.per_game\endcsname{5.4658}
\expandafter\gdef\csname val@ata.stats.500.periscope_kilo.per_game.ci_high\endcsname{5.7424}
\expandafter\gdef\csname val@ata.stats.500.periscope_kilo.per_game.ci_low\endcsname{5.1893}
\expandafter\gdef\csname val@ata.stats.500.rate.active_sonar_found\endcsname{15.79}
\expandafter\gdef\csname val@ata.stats.500.rate.active_sonar_found.ci_high\endcsname{16.495}
\expandafter\gdef\csname val@ata.stats.500.rate.active_sonar_found.ci_low\endcsname{15.11}
\expandafter\gdef\csname val@ata.stats.500.rate.dip_sub_contact\endcsname{0}
\expandafter\gdef\csname val@ata.stats.500.rate.dip_sub_contact.ci_high\endcsname{1.1611}
\expandafter\gdef\csname val@ata.stats.500.rate.dip_sub_contact.ci_low\endcsname{0}
\expandafter\gdef\csname val@ata.stats.500.rate.hit.cruise_missile\endcsname{0.20207}
\expandafter\gdef\csname val@ata.stats.500.rate.hit.cruise_missile.ci_high\endcsname{0.29384}
\expandafter\gdef\csname val@ata.stats.500.rate.hit.cruise_missile.ci_low\endcsname{0.13891}
\expandafter\gdef\csname val@ata.stats.500.rate.hit.hovertac\endcsname{none}
\expandafter\gdef\csname val@ata.stats.500.rate.hit.infotac_merlin\endcsname{none}
\expandafter\gdef\csname val@ata.stats.500.rate.hit.mtls\endcsname{66.667}
\expandafter\gdef\csname val@ata.stats.500.rate.hit.mtls.ci_high\endcsname{93.851}
\expandafter\gdef\csname val@ata.stats.500.rate.hit.mtls.ci_low\endcsname{20.766}
\expandafter\gdef\csname val@ata.stats.500.rate.hit.stingray_wildcat\endcsname{none}
\expandafter\gdef\csname val@ata.stats.500.rate.hit.torpedo_akula\endcsname{3.8004}
\expandafter\gdef\csname val@ata.stats.500.rate.hit.torpedo_akula.ci_high\endcsname{4.2353}
\expandafter\gdef\csname val@ata.stats.500.rate.hit.torpedo_akula.ci_low\endcsname{3.4085}
\expandafter\gdef\csname val@ata.stats.500.rate.hit.torpedo_kilo\endcsname{2.4631}
\expandafter\gdef\csname val@ata.stats.500.rate.hit.torpedo_kilo.ci_high\endcsname{2.8386}
\expandafter\gdef\csname val@ata.stats.500.rate.hit.torpedo_kilo.ci_low\endcsname{2.1361}
\expandafter\gdef\csname val@ata.stats.500.rate.hovertac_share\endcsname{none}
\expandafter\gdef\csname val@ata.stats.500.rate.lfas_sub_contact\endcsname{0.10764}
\expandafter\gdef\csname val@ata.stats.500.rate.lfas_sub_contact.ci_high\endcsname{0.6072}
\expandafter\gdef\csname val@ata.stats.500.rate.lfas_sub_contact.ci_low\endcsname{0.019004}
\expandafter\gdef\csname val@ata.stats.500.rate.merlin_launch_success\endcsname{62.112}
\expandafter\gdef\csname val@ata.stats.500.rate.merlin_launch_success.ci_high\endcsname{64.898}
\expandafter\gdef\csname val@ata.stats.500.rate.merlin_launch_success.ci_low\endcsname{59.243}
\expandafter\gdef\csname val@ata.stats.500.rate.periscope_found\endcsname{8.6296}
\expandafter\gdef\csname val@ata.stats.500.rate.periscope_found.ci_high\endcsname{9.3939}
\expandafter\gdef\csname val@ata.stats.500.rate.periscope_found.ci_low\endcsname{7.9221}
\expandafter\gdef\csname val@ata.stats.500.rate.reclass_resolved\endcsname{0}
\expandafter\gdef\csname val@ata.stats.500.rate.reclass_resolved.ci_high\endcsname{79.345}
\expandafter\gdef\csname val@ata.stats.500.rate.reclass_resolved.ci_low\endcsname{0}
\expandafter\gdef\csname val@ata.stats.500.rate.reclass_sub_share\endcsname{none}
\expandafter\gdef\csname val@ata.stats.500.rate.riser_detection\endcsname{0.051683}
\expandafter\gdef\csname val@ata.stats.500.rate.riser_detection.ci_high\endcsname{0.098204}
\expandafter\gdef\csname val@ata.stats.500.rate.riser_detection.ci_low\endcsname{0.027193}
\expandafter\gdef\csname val@ata.stats.500.rate.slameye_detection\endcsname{0.14219}
\expandafter\gdef\csname val@ata.stats.500.rate.slameye_detection.ci_high\endcsname{0.22199}
\expandafter\gdef\csname val@ata.stats.500.rate.slameye_detection.ci_low\endcsname{0.091054}
\expandafter\gdef\csname val@ata.stats.500.rate.wildcat_launch_success\endcsname{58.613}
\expandafter\gdef\csname val@ata.stats.500.rate.wildcat_launch_success.ci_high\endcsname{61.85}
\expandafter\gdef\csname val@ata.stats.500.rate.wildcat_launch_success.ci_low\endcsname{55.299}
\expandafter\gdef\csname val@ata.stats.500.reclass_contacts.per_game\endcsname{\ensuremath{9.7656 \times 10^{-4}}}
\expandafter\gdef\csname val@ata.stats.500.reclass_contacts.per_game.ci_high\endcsname{0.0028906}
\expandafter\gdef\csname val@ata.stats.500.reclass_contacts.per_game.ci_low\endcsname{0}
\expandafter\gdef\csname val@ata.stats.500.reclass_dip.first_round\endcsname{11}
\expandafter\gdef\csname val@ata.stats.500.reclass_dip.per_game\endcsname{\ensuremath{9.7656 \times 10^{-4}}}
\expandafter\gdef\csname val@ata.stats.500.reclass_dip.per_game.ci_high\endcsname{0.0028906}
\expandafter\gdef\csname val@ata.stats.500.reclass_dip.per_game.ci_low\endcsname{0}
\expandafter\gdef\csname val@ata.stats.500.reclass_to_nonsub.per_game\endcsname{0}
\expandafter\gdef\csname val@ata.stats.500.reclass_to_nonsub.per_game.ci_high\endcsname{0}
\expandafter\gdef\csname val@ata.stats.500.reclass_to_nonsub.per_game.ci_low\endcsname{0}
\expandafter\gdef\csname val@ata.stats.500.reclass_to_sub.per_game\endcsname{0}
\expandafter\gdef\csname val@ata.stats.500.reclass_to_sub.per_game.ci_high\endcsname{0}
\expandafter\gdef\csname val@ata.stats.500.reclass_to_sub.per_game.ci_low\endcsname{0}
\expandafter\gdef\csname val@ata.stats.500.reclass_unresolved.per_game\endcsname{\ensuremath{9.7656 \times 10^{-4}}}
\expandafter\gdef\csname val@ata.stats.500.reclass_unresolved.per_game.ci_high\endcsname{0.0028906}
\expandafter\gdef\csname val@ata.stats.500.reclass_unresolved.per_game.ci_low\endcsname{0}
\expandafter\gdef\csname val@ata.stats.500.riser_detection.first_round\endcsname{17.714}
\expandafter\gdef\csname val@ata.stats.500.riser_detection.per_game\endcsname{0.0087891}
\expandafter\gdef\csname val@ata.stats.500.riser_detection.per_game.ci_high\endcsname{0.015673}
\expandafter\gdef\csname val@ata.stats.500.riser_detection.per_game.ci_low\endcsname{0.0019056}
\expandafter\gdef\csname val@ata.stats.500.slameye_detection.first_round\endcsname{15.75}
\expandafter\gdef\csname val@ata.stats.500.slameye_detection.per_game\endcsname{0.018555}
\expandafter\gdef\csname val@ata.stats.500.slameye_detection.per_game.ci_high\endcsname{0.028062}
\expandafter\gdef\csname val@ata.stats.500.slameye_detection.per_game.ci_low\endcsname{0.0090476}
\expandafter\gdef\csname val@ata.stats.500.snort.first_round\endcsname{none}
\expandafter\gdef\csname val@ata.stats.500.snort.per_game\endcsname{0}
\expandafter\gdef\csname val@ata.stats.500.snort.per_game.ci_high\endcsname{0}
\expandafter\gdef\csname val@ata.stats.500.snort.per_game.ci_low\endcsname{0}
\expandafter\gdef\csname val@ata.stats.500.stingray_merlin.first_round\endcsname{none}
\expandafter\gdef\csname val@ata.stats.500.stingray_merlin.per_game\endcsname{0}
\expandafter\gdef\csname val@ata.stats.500.stingray_merlin.per_game.ci_high\endcsname{0}
\expandafter\gdef\csname val@ata.stats.500.stingray_merlin.per_game.ci_low\endcsname{0}
\expandafter\gdef\csname val@ata.stats.500.stingray_wildcat.first_round\endcsname{none}
\expandafter\gdef\csname val@ata.stats.500.stingray_wildcat.per_game\endcsname{0}
\expandafter\gdef\csname val@ata.stats.500.stingray_wildcat.per_game.ci_high\endcsname{0}
\expandafter\gdef\csname val@ata.stats.500.stingray_wildcat.per_game.ci_low\endcsname{0}
\expandafter\gdef\csname val@ata.stats.500.torpedo_akula.first_round\endcsname{11.435}
\expandafter\gdef\csname val@ata.stats.500.torpedo_akula.per_game\endcsname{8.043}
\expandafter\gdef\csname val@ata.stats.500.torpedo_akula.per_game.ci_high\endcsname{8.2915}
\expandafter\gdef\csname val@ata.stats.500.torpedo_akula.per_game.ci_low\endcsname{7.7944}
\expandafter\gdef\csname val@ata.stats.500.torpedo_kilo.first_round\endcsname{11.457}
\expandafter\gdef\csname val@ata.stats.500.torpedo_kilo.per_game\endcsname{7.335}
\expandafter\gdef\csname val@ata.stats.500.torpedo_kilo.per_game.ci_high\endcsname{7.4886}
\expandafter\gdef\csname val@ata.stats.500.torpedo_kilo.per_game.ci_low\endcsname{7.1813}
\expandafter\gdef\csname val@ata.stats.500.unfinished_games\endcsname{0}
\expandafter\gdef\csname val@ata.stats.500.wildcat_launch.first_round\endcsname{6.369}
\expandafter\gdef\csname val@ata.stats.500.wildcat_launch.per_game\endcsname{0.49512}
\expandafter\gdef\csname val@ata.stats.500.wildcat_launch.per_game.ci_high\endcsname{0.52704}
\expandafter\gdef\csname val@ata.stats.500.wildcat_launch.per_game.ci_low\endcsname{0.46319}
\expandafter\gdef\csname val@ata.stats.500.wildcat_launch_attempt.first_round\endcsname{5.8651}
\expandafter\gdef\csname val@ata.stats.500.wildcat_launch_attempt.per_game\endcsname{0.84473}
\expandafter\gdef\csname val@ata.stats.500.wildcat_launch_attempt.per_game.ci_high\endcsname{0.88739}
\expandafter\gdef\csname val@ata.stats.500.wildcat_launch_attempt.per_game.ci_low\endcsname{0.80206}
\expandafter\gdef\csname val@ata.stats.500.wildcat_lost.per_game\endcsname{0.44531}
\expandafter\gdef\csname val@ata.stats.500.wildcat_lost.per_game.ci_high\endcsname{0.47577}
\expandafter\gdef\csname val@ata.stats.500.wildcat_lost.per_game.ci_low\endcsname{0.41486}
\expandafter\gdef\csname val@ata.stats.500.wsm.first_round\endcsname{1.6943}
\expandafter\gdef\csname val@ata.stats.500.wsm.per_game\endcsname{8.458}
\expandafter\gdef\csname val@ata.stats.500.wsm.per_game.ci_high\endcsname{8.7269}
\expandafter\gdef\csname val@ata.stats.500.wsm.per_game.ci_low\endcsname{8.1891}
\expandafter\gdef\csname val@ata.stats.epochs.0\endcsname{100}
\expandafter\gdef\csname val@ata.stats.epochs.1\endcsname{200}
\expandafter\gdef\csname val@ata.stats.epochs.2\endcsname{500}
\expandafter\gdef\csname val@ata.stats.epochs.3\endcsname{2000}
\expandafter\gdef\csname val@ata.stats.epochs.4\endcsname{4000}
\expandafter\gdef\csname val@ata.stats.opt_action.adam_eps\endcsname{\ensuremath{1 \times 10^{-5}}}
\expandafter\gdef\csname val@ata.stats.opt_action.learning_rate.BLUE\endcsname{\ensuremath{3 \times 10^{-5}}}
\expandafter\gdef\csname val@ata.stats.opt_action.learning_rate.RED\endcsname{\ensuremath{3 \times 10^{-5}}}
\expandafter\gdef\csname val@ata.stats.opt_action.max_grad_norm\endcsname{0.5}
\expandafter\gdef\csname val@ata.stats.opt_action.weight_decay\endcsname{\ensuremath{1 \times 10^{-4}}}
\expandafter\gdef\csname val@ata.stats.opt_deploy.adam_eps\endcsname{\ensuremath{1 \times 10^{-5}}}
\expandafter\gdef\csname val@ata.stats.opt_deploy.learning_rate\endcsname{\ensuremath{3 \times 10^{-4}}}
\expandafter\gdef\csname val@ata.stats.opt_deploy.max_grad_norm\endcsname{0.5}
\expandafter\gdef\csname val@ata.stats.params_action.action_encoding_dim\endcsname{128}
\expandafter\gdef\csname val@ata.stats.params_action.board_dim\endcsname{256}
\expandafter\gdef\csname val@ata.stats.params_action.cnn_channels.0\endcsname{32}
\expandafter\gdef\csname val@ata.stats.params_action.cnn_channels.1\endcsname{64}
\expandafter\gdef\csname val@ata.stats.params_action.cnn_channels.2\endcsname{64}
\expandafter\gdef\csname val@ata.stats.params_action.cnn_kernel_size.0\endcsname{3}
\expandafter\gdef\csname val@ata.stats.params_action.cnn_kernel_size.1\endcsname{3}
\expandafter\gdef\csname val@ata.stats.params_action.cnn_layer_strides.0\endcsname{1}
\expandafter\gdef\csname val@ata.stats.params_action.cnn_layer_strides.1\endcsname{2}
\expandafter\gdef\csname val@ata.stats.params_action.cnn_layer_strides.2\endcsname{2}
\expandafter\gdef\csname val@ata.stats.params_action.cnn_padding\endcsname{SAME}
\expandafter\gdef\csname val@ata.stats.params_action.cnn_strides.0\endcsname{1}
\expandafter\gdef\csname val@ata.stats.params_action.cnn_strides.1\endcsname{1}
\expandafter\gdef\csname val@ata.stats.params_action.dtype\endcsname{float32}
\expandafter\gdef\csname val@ata.stats.params_action.embedding_dim\endcsname{32}
\expandafter\gdef\csname val@ata.stats.params_action.fusion_dims.0\endcsname{256}
\expandafter\gdef\csname val@ata.stats.params_action.head_hidden_dim\endcsname{128}
\expandafter\gdef\csname val@ata.stats.params_action.history_dim\endcsname{256}
\expandafter\gdef\csname val@ata.stats.params_action.numeric_dims.0\endcsname{128}
\expandafter\gdef\csname val@ata.stats.params_action.transformer.compute_dtype\endcsname{bfloat16}
\expandafter\gdef\csname val@ata.stats.params_action.transformer.history_length\endcsname{8}
\expandafter\gdef\csname val@ata.stats.params_action.transformer.model_dim\endcsname{160}
\expandafter\gdef\csname val@ata.stats.params_action.transformer.num_heads\endcsname{4}
\expandafter\gdef\csname val@ata.stats.params_action.transformer.num_layers\endcsname{4}
\expandafter\gdef\csname val@ata.stats.params_action.transformer.patch_size\endcsname{4}
\expandafter\gdef\csname val@ata.stats.params_action.value_hidden_dim\endcsname{128}
\expandafter\gdef\csname val@ata.stats.params_deploy.embedding_dim\endcsname{16}
\expandafter\gdef\csname val@ata.stats.params_deploy.head_hidden_dim\endcsname{128}
\expandafter\gdef\csname val@ata.stats.params_deploy.hidden_dims.0\endcsname{128}
\expandafter\gdef\csname val@ata.stats.params_deploy.hidden_dims.1\endcsname{128}
\expandafter\gdef\csname val@ata.stats.params_deploy.transformer.compute_dtype\endcsname{float32}
\expandafter\gdef\csname val@ata.stats.params_deploy.transformer.model_dim\endcsname{64}
\expandafter\gdef\csname val@ata.stats.params_deploy.transformer.num_heads\endcsname{4}
\expandafter\gdef\csname val@ata.stats.params_deploy.transformer.num_layers\endcsname{2}
\expandafter\gdef\csname val@ata.stats.params_deploy.value_hidden_dim\endcsname{128}
\expandafter\gdef\csname val@ata.stats.ppo.clip_epsilon\endcsname{0.2}
\expandafter\gdef\csname val@ata.stats.ppo.data_kl_coefficient.BLUE\endcsname{0.1}
\expandafter\gdef\csname val@ata.stats.ppo.data_kl_coefficient.RED\endcsname{0.1}
\expandafter\gdef\csname val@ata.stats.ppo.deployment_epochs\endcsname{4}
\expandafter\gdef\csname val@ata.stats.ppo.deployment_minibatch_games\endcsname{32}
\expandafter\gdef\csname val@ata.stats.ppo.entropy_coefficient.BLUE\endcsname{0}
\expandafter\gdef\csname val@ata.stats.ppo.entropy_coefficient.RED\endcsname{0}
\expandafter\gdef\csname val@ata.stats.ppo.gae_lambda\endcsname{0.95}
\expandafter\gdef\csname val@ata.stats.ppo.gamma\endcsname{0.99}
\expandafter\gdef\csname val@ata.stats.ppo.magnet_coefficient.BLUE\endcsname{0.05}
\expandafter\gdef\csname val@ata.stats.ppo.magnet_coefficient.RED\endcsname{0.05}
\expandafter\gdef\csname val@ata.stats.ppo.magnet_deploy_coefficient.BLUE\endcsname{0.1}
\expandafter\gdef\csname val@ata.stats.ppo.magnet_deploy_coefficient.RED\endcsname{0.1}
\expandafter\gdef\csname val@ata.stats.ppo.magnet_exponent\endcsname{0.3}
\expandafter\gdef\csname val@ata.stats.ppo.minibatch_sequences\endcsname{64}
\expandafter\gdef\csname val@ata.stats.ppo.normalize_advantages\endcsname{true}
\expandafter\gdef\csname val@ata.stats.ppo.sequence_length\endcsname{16}
\expandafter\gdef\csname val@ata.stats.ppo.target_kl\endcsname{0.03}
\expandafter\gdef\csname val@ata.stats.ppo.value_clip_epsilon\endcsname{0.2}
\expandafter\gdef\csname val@ata.stats.ppo.value_coefficient\endcsname{0.5}
\expandafter\gdef\csname val@ata.stats.run.BLUE_full_info\endcsname{false}
\expandafter\gdef\csname val@ata.stats.run.BLUE_method\endcsname{ataraxos}
\expandafter\gdef\csname val@ata.stats.run.RED_full_info\endcsname{false}
\expandafter\gdef\csname val@ata.stats.run.RED_method\endcsname{ataraxos}
\expandafter\gdef\csname val@ata.stats.run.ataraxos_action_keep_fraction\endcsname{0.25}
\expandafter\gdef\csname val@ata.stats.run.ataraxos_advantage_threshold\endcsname{0.01}
\expandafter\gdef\csname val@ata.stats.run.batch_size\endcsname{256}
\expandafter\gdef\csname val@ata.stats.run.epochs\endcsname{4000}
\expandafter\gdef\csname val@ata.stats.run.evaluation.batch_size\endcsname{64}
\expandafter\gdef\csname val@ata.stats.run.evaluation.chunk_steps\endcsname{16}
\expandafter\gdef\csname val@ata.stats.run.evaluation.games\endcsname{64}
\expandafter\gdef\csname val@ata.stats.run.evaluation.max_steps\endcsname{1440}
\expandafter\gdef\csname val@ata.stats.run.evaluation.seed\endcsname{123}
\expandafter\gdef\csname val@ata.stats.run.evaluation.top_p\endcsname{0.95}
\expandafter\gdef\csname val@ata.stats.run.optimization_step_length\endcsname{128}
\expandafter\gdef\csname val@ata.stats.run.reuse\endcsname{4}
\expandafter\gdef\csname val@ata.stats.run.rollout_steps\endcsname{512}
\expandafter\gdef\csname val@ata.stats.run.seed\endcsname{0}
\expandafter\gdef\csname val@ata.stats.run.weight_averaging.decay\endcsname{0.9}
\expandafter\gdef\csname val@ata.stats.run.weight_averaging.evaluate\endcsname{true}
\expandafter\gdef\csname val@ata.stats.settings.batch_size\endcsname{64}
\expandafter\gdef\csname val@ata.stats.settings.chunk_steps\endcsname{16}
\expandafter\gdef\csname val@ata.stats.settings.games\endcsname{1024}
\expandafter\gdef\csname val@ata.stats.settings.max_steps\endcsname{1440}
\expandafter\gdef\csname val@ata.stats.settings.seed\endcsname{123}
\expandafter\gdef\csname val@ata.stats.settings.top_p\endcsname{0.95}
\expandafter\gdef\csname val@ata.stats.settings.weights\endcsname{current}

% Generated file: do not edit; it is overwritten by the next run.
% Cross-play of {'ppo_baseline': ['/home/felix-rydell/Desktop/Code and Programs/GIT/Ubåtsjakt/projekt-merlin/runs/ppo_baseline/y26_w48/05_Saturday/002'], 'ataraxos': ['/home/felix-rydell/Desktop/Code and Programs/GIT/Ubåtsjakt/projekt-merlin/runs/ataraxos/y26_w48/06_Sunday/001']}, epochs [100, 200, 500, 2000, 4000], 1024 games per match
% <BLUE>-<RED>.cross.<epoch>.blue_win_rate / .red_win_rate: ppo-ata = PPO BLUE vs Ataraxos RED, ata-ppo =
% Ataraxos BLUE vs PPO RED; ppo and ata = that method against itself. In % over finished games
% (.ci_low/.ci_high: 95% Wilson interval).
% ppo.cross.<epoch>.head_to_head, ata...: the method's win rate over both cross-play directions.
% Use: \input{this file} and
%   \newcommand{\val}[1]{\ifcsname val@#1\endcsname\csname val@#1\endcsname
%     \else\textbf{??\detokenize{#1}}\fi}

\expandafter\gdef\csname val@ata-ppo.cross.100.blue_win_rate\endcsname{95.02}
\expandafter\gdef\csname val@ata-ppo.cross.100.blue_win_rate.ci_high\endcsname{96.192}
\expandafter\gdef\csname val@ata-ppo.cross.100.blue_win_rate.ci_low\endcsname{93.511}
\expandafter\gdef\csname val@ata-ppo.cross.100.completed\endcsname{1024}
\expandafter\gdef\csname val@ata-ppo.cross.100.red_win_rate\endcsname{4.9805}
\expandafter\gdef\csname val@ata-ppo.cross.100.red_win_rate.ci_high\endcsname{6.4892}
\expandafter\gdef\csname val@ata-ppo.cross.100.red_win_rate.ci_low\endcsname{3.8082}
\expandafter\gdef\csname val@ata-ppo.cross.100.unfinished\endcsname{0}
\expandafter\gdef\csname val@ata-ppo.cross.200.blue_win_rate\endcsname{95.801}
\expandafter\gdef\csname val@ata-ppo.cross.200.blue_win_rate.ci_high\endcsname{96.868}
\expandafter\gdef\csname val@ata-ppo.cross.200.blue_win_rate.ci_low\endcsname{94.392}
\expandafter\gdef\csname val@ata-ppo.cross.200.completed\endcsname{1024}
\expandafter\gdef\csname val@ata-ppo.cross.200.red_win_rate\endcsname{4.1992}
\expandafter\gdef\csname val@ata-ppo.cross.200.red_win_rate.ci_high\endcsname{5.6085}
\expandafter\gdef\csname val@ata-ppo.cross.200.red_win_rate.ci_low\endcsname{3.1323}
\expandafter\gdef\csname val@ata-ppo.cross.200.unfinished\endcsname{0}
\expandafter\gdef\csname val@ata-ppo.cross.2000.blue_win_rate\endcsname{89.844}
\expandafter\gdef\csname val@ata-ppo.cross.2000.blue_win_rate.ci_high\endcsname{91.548}
\expandafter\gdef\csname val@ata-ppo.cross.2000.blue_win_rate.ci_low\endcsname{87.842}
\expandafter\gdef\csname val@ata-ppo.cross.2000.completed\endcsname{1024}
\expandafter\gdef\csname val@ata-ppo.cross.2000.red_win_rate\endcsname{10.156}
\expandafter\gdef\csname val@ata-ppo.cross.2000.red_win_rate.ci_high\endcsname{12.158}
\expandafter\gdef\csname val@ata-ppo.cross.2000.red_win_rate.ci_low\endcsname{8.4525}
\expandafter\gdef\csname val@ata-ppo.cross.2000.unfinished\endcsname{0}
\expandafter\gdef\csname val@ata-ppo.cross.4000.blue_win_rate\endcsname{90.43}
\expandafter\gdef\csname val@ata-ppo.cross.4000.blue_win_rate.ci_high\endcsname{92.083}
\expandafter\gdef\csname val@ata-ppo.cross.4000.blue_win_rate.ci_low\endcsname{88.474}
\expandafter\gdef\csname val@ata-ppo.cross.4000.completed\endcsname{1024}
\expandafter\gdef\csname val@ata-ppo.cross.4000.red_win_rate\endcsname{9.5703}
\expandafter\gdef\csname val@ata-ppo.cross.4000.red_win_rate.ci_high\endcsname{11.526}
\expandafter\gdef\csname val@ata-ppo.cross.4000.red_win_rate.ci_low\endcsname{7.9166}
\expandafter\gdef\csname val@ata-ppo.cross.4000.unfinished\endcsname{0}
\expandafter\gdef\csname val@ata-ppo.cross.500.blue_win_rate\endcsname{93.848}
\expandafter\gdef\csname val@ata-ppo.cross.500.blue_win_rate.ci_high\endcsname{95.162}
\expandafter\gdef\csname val@ata-ppo.cross.500.blue_win_rate.ci_low\endcsname{92.206}
\expandafter\gdef\csname val@ata-ppo.cross.500.completed\endcsname{1024}
\expandafter\gdef\csname val@ata-ppo.cross.500.red_win_rate\endcsname{6.1523}
\expandafter\gdef\csname val@ata-ppo.cross.500.red_win_rate.ci_high\endcsname{7.7943}
\expandafter\gdef\csname val@ata-ppo.cross.500.red_win_rate.ci_low\endcsname{4.8381}
\expandafter\gdef\csname val@ata-ppo.cross.500.unfinished\endcsname{0}
\expandafter\gdef\csname val@ata.cross.100.blue_win_rate\endcsname{88.574}
\expandafter\gdef\csname val@ata.cross.100.blue_win_rate.ci_high\endcsname{90.38}
\expandafter\gdef\csname val@ata.cross.100.blue_win_rate.ci_low\endcsname{86.48}
\expandafter\gdef\csname val@ata.cross.100.completed\endcsname{1024}
\expandafter\gdef\csname val@ata.cross.100.head_to_head\endcsname{53.467}
\expandafter\gdef\csname val@ata.cross.100.head_to_head.ci_high\endcsname{55.619}
\expandafter\gdef\csname val@ata.cross.100.head_to_head.ci_low\endcsname{51.302}
\expandafter\gdef\csname val@ata.cross.100.red_win_rate\endcsname{11.426}
\expandafter\gdef\csname val@ata.cross.100.red_win_rate.ci_high\endcsname{13.52}
\expandafter\gdef\csname val@ata.cross.100.red_win_rate.ci_low\endcsname{9.6198}
\expandafter\gdef\csname val@ata.cross.100.unfinished\endcsname{0}
\expandafter\gdef\csname val@ata.cross.200.blue_win_rate\endcsname{85.156}
\expandafter\gdef\csname val@ata.cross.200.blue_win_rate.ci_high\endcsname{87.202}
\expandafter\gdef\csname val@ata.cross.200.blue_win_rate.ci_low\endcsname{82.847}
\expandafter\gdef\csname val@ata.cross.200.completed\endcsname{1024}
\expandafter\gdef\csname val@ata.cross.200.head_to_head\endcsname{57.52}
\expandafter\gdef\csname val@ata.cross.200.head_to_head.ci_high\endcsname{59.644}
\expandafter\gdef\csname val@ata.cross.200.head_to_head.ci_low\endcsname{55.367}
\expandafter\gdef\csname val@ata.cross.200.red_win_rate\endcsname{14.844}
\expandafter\gdef\csname val@ata.cross.200.red_win_rate.ci_high\endcsname{17.153}
\expandafter\gdef\csname val@ata.cross.200.red_win_rate.ci_low\endcsname{12.798}
\expandafter\gdef\csname val@ata.cross.200.unfinished\endcsname{0}
\expandafter\gdef\csname val@ata.cross.2000.blue_win_rate\endcsname{79.883}
\expandafter\gdef\csname val@ata.cross.2000.blue_win_rate.ci_high\endcsname{82.224}
\expandafter\gdef\csname val@ata.cross.2000.blue_win_rate.ci_low\endcsname{77.318}
\expandafter\gdef\csname val@ata.cross.2000.completed\endcsname{1024}
\expandafter\gdef\csname val@ata.cross.2000.head_to_head\endcsname{53.906}
\expandafter\gdef\csname val@ata.cross.2000.head_to_head.ci_high\endcsname{56.056}
\expandafter\gdef\csname val@ata.cross.2000.head_to_head.ci_low\endcsname{51.742}
\expandafter\gdef\csname val@ata.cross.2000.red_win_rate\endcsname{20.117}
\expandafter\gdef\csname val@ata.cross.2000.red_win_rate.ci_high\endcsname{22.682}
\expandafter\gdef\csname val@ata.cross.2000.red_win_rate.ci_low\endcsname{17.776}
\expandafter\gdef\csname val@ata.cross.2000.unfinished\endcsname{0}
\expandafter\gdef\csname val@ata.cross.4000.blue_win_rate\endcsname{100}
\expandafter\gdef\csname val@ata.cross.4000.blue_win_rate.ci_high\endcsname{100}
\expandafter\gdef\csname val@ata.cross.4000.blue_win_rate.ci_low\endcsname{99.626}
\expandafter\gdef\csname val@ata.cross.4000.completed\endcsname{1024}
\expandafter\gdef\csname val@ata.cross.4000.head_to_head\endcsname{45.654}
\expandafter\gdef\csname val@ata.cross.4000.head_to_head.ci_high\endcsname{47.818}
\expandafter\gdef\csname val@ata.cross.4000.head_to_head.ci_low\endcsname{43.507}
\expandafter\gdef\csname val@ata.cross.4000.red_win_rate\endcsname{0}
\expandafter\gdef\csname val@ata.cross.4000.red_win_rate.ci_high\endcsname{0.37374}
\expandafter\gdef\csname val@ata.cross.4000.red_win_rate.ci_low\endcsname{0}
\expandafter\gdef\csname val@ata.cross.4000.unfinished\endcsname{0}
\expandafter\gdef\csname val@ata.cross.500.blue_win_rate\endcsname{79.688}
\expandafter\gdef\csname val@ata.cross.500.blue_win_rate.ci_high\endcsname{82.039}
\expandafter\gdef\csname val@ata.cross.500.blue_win_rate.ci_low\endcsname{77.114}
\expandafter\gdef\csname val@ata.cross.500.completed\endcsname{1024}
\expandafter\gdef\csname val@ata.cross.500.head_to_head\endcsname{58.35}
\expandafter\gdef\csname val@ata.cross.500.head_to_head.ci_high\endcsname{60.467}
\expandafter\gdef\csname val@ata.cross.500.head_to_head.ci_low\endcsname{56.201}
\expandafter\gdef\csname val@ata.cross.500.red_win_rate\endcsname{20.312}
\expandafter\gdef\csname val@ata.cross.500.red_win_rate.ci_high\endcsname{22.886}
\expandafter\gdef\csname val@ata.cross.500.red_win_rate.ci_low\endcsname{17.961}
\expandafter\gdef\csname val@ata.cross.500.unfinished\endcsname{0}
\expandafter\gdef\csname val@ata.cross.settings.batch_size\endcsname{64}
\expandafter\gdef\csname val@ata.cross.settings.chunk_steps\endcsname{16}
\expandafter\gdef\csname val@ata.cross.settings.games\endcsname{1024}
\expandafter\gdef\csname val@ata.cross.settings.max_steps\endcsname{1440}
\expandafter\gdef\csname val@ata.cross.settings.seed\endcsname{123}
\expandafter\gdef\csname val@ata.cross.settings.top_p\endcsname{0.95}
\expandafter\gdef\csname val@ppo-ata.cross.100.blue_win_rate\endcsname{88.086}
\expandafter\gdef\csname val@ppo-ata.cross.100.blue_win_rate.ci_high\endcsname{89.929}
\expandafter\gdef\csname val@ppo-ata.cross.100.blue_win_rate.ci_low\endcsname{85.958}
\expandafter\gdef\csname val@ppo-ata.cross.100.completed\endcsname{1024}
\expandafter\gdef\csname val@ppo-ata.cross.100.red_win_rate\endcsname{11.914}
\expandafter\gdef\csname val@ppo-ata.cross.100.red_win_rate.ci_high\endcsname{14.042}
\expandafter\gdef\csname val@ppo-ata.cross.100.red_win_rate.ci_low\endcsname{10.071}
\expandafter\gdef\csname val@ppo-ata.cross.100.unfinished\endcsname{0}
\expandafter\gdef\csname val@ppo-ata.cross.200.blue_win_rate\endcsname{80.762}
\expandafter\gdef\csname val@ppo-ata.cross.200.blue_win_rate.ci_high\endcsname{83.059}
\expandafter\gdef\csname val@ppo-ata.cross.200.blue_win_rate.ci_low\endcsname{78.234}
\expandafter\gdef\csname val@ppo-ata.cross.200.completed\endcsname{1024}
\expandafter\gdef\csname val@ppo-ata.cross.200.red_win_rate\endcsname{19.238}
\expandafter\gdef\csname val@ppo-ata.cross.200.red_win_rate.ci_high\endcsname{21.766}
\expandafter\gdef\csname val@ppo-ata.cross.200.red_win_rate.ci_low\endcsname{16.941}
\expandafter\gdef\csname val@ppo-ata.cross.200.unfinished\endcsname{0}
\expandafter\gdef\csname val@ppo-ata.cross.2000.blue_win_rate\endcsname{82.031}
\expandafter\gdef\csname val@ppo-ata.cross.2000.blue_win_rate.ci_high\endcsname{84.262}
\expandafter\gdef\csname val@ppo-ata.cross.2000.blue_win_rate.ci_low\endcsname{79.561}
\expandafter\gdef\csname val@ppo-ata.cross.2000.completed\endcsname{1024}
\expandafter\gdef\csname val@ppo-ata.cross.2000.red_win_rate\endcsname{17.969}
\expandafter\gdef\csname val@ppo-ata.cross.2000.red_win_rate.ci_high\endcsname{20.439}
\expandafter\gdef\csname val@ppo-ata.cross.2000.red_win_rate.ci_low\endcsname{15.738}
\expandafter\gdef\csname val@ppo-ata.cross.2000.unfinished\endcsname{0}
\expandafter\gdef\csname val@ppo-ata.cross.4000.blue_win_rate\endcsname{99.121}
\expandafter\gdef\csname val@ppo-ata.cross.4000.blue_win_rate.ci_high\endcsname{99.537}
\expandafter\gdef\csname val@ppo-ata.cross.4000.blue_win_rate.ci_low\endcsname{98.338}
\expandafter\gdef\csname val@ppo-ata.cross.4000.completed\endcsname{1024}
\expandafter\gdef\csname val@ppo-ata.cross.4000.red_win_rate\endcsname{0.87891}
\expandafter\gdef\csname val@ppo-ata.cross.4000.red_win_rate.ci_high\endcsname{1.6619}
\expandafter\gdef\csname val@ppo-ata.cross.4000.red_win_rate.ci_low\endcsname{0.46308}
\expandafter\gdef\csname val@ppo-ata.cross.4000.unfinished\endcsname{0}
\expandafter\gdef\csname val@ppo-ata.cross.500.blue_win_rate\endcsname{77.148}
\expandafter\gdef\csname val@ppo-ata.cross.500.blue_win_rate.ci_high\endcsname{79.616}
\expandafter\gdef\csname val@ppo-ata.cross.500.blue_win_rate.ci_low\endcsname{74.478}
\expandafter\gdef\csname val@ppo-ata.cross.500.completed\endcsname{1024}
\expandafter\gdef\csname val@ppo-ata.cross.500.red_win_rate\endcsname{22.852}
\expandafter\gdef\csname val@ppo-ata.cross.500.red_win_rate.ci_high\endcsname{25.522}
\expandafter\gdef\csname val@ppo-ata.cross.500.red_win_rate.ci_low\endcsname{20.384}
\expandafter\gdef\csname val@ppo-ata.cross.500.unfinished\endcsname{0}
\expandafter\gdef\csname val@ppo.cross.100.blue_win_rate\endcsname{95.117}
\expandafter\gdef\csname val@ppo.cross.100.blue_win_rate.ci_high\endcsname{96.277}
\expandafter\gdef\csname val@ppo.cross.100.blue_win_rate.ci_low\endcsname{93.62}
\expandafter\gdef\csname val@ppo.cross.100.completed\endcsname{1024}
\expandafter\gdef\csname val@ppo.cross.100.head_to_head\endcsname{46.533}
\expandafter\gdef\csname val@ppo.cross.100.head_to_head.ci_high\endcsname{48.698}
\expandafter\gdef\csname val@ppo.cross.100.head_to_head.ci_low\endcsname{44.381}
\expandafter\gdef\csname val@ppo.cross.100.red_win_rate\endcsname{4.8828}
\expandafter\gdef\csname val@ppo.cross.100.red_win_rate.ci_high\endcsname{6.3797}
\expandafter\gdef\csname val@ppo.cross.100.red_win_rate.ci_low\endcsname{3.7232}
\expandafter\gdef\csname val@ppo.cross.100.unfinished\endcsname{0}
\expandafter\gdef\csname val@ppo.cross.200.blue_win_rate\endcsname{91.699}
\expandafter\gdef\csname val@ppo.cross.200.blue_win_rate.ci_high\endcsname{93.237}
\expandafter\gdef\csname val@ppo.cross.200.blue_win_rate.ci_low\endcsname{89.85}
\expandafter\gdef\csname val@ppo.cross.200.completed\endcsname{1024}
\expandafter\gdef\csname val@ppo.cross.200.head_to_head\endcsname{42.48}
\expandafter\gdef\csname val@ppo.cross.200.head_to_head.ci_high\endcsname{44.633}
\expandafter\gdef\csname val@ppo.cross.200.head_to_head.ci_low\endcsname{40.356}
\expandafter\gdef\csname val@ppo.cross.200.red_win_rate\endcsname{8.3008}
\expandafter\gdef\csname val@ppo.cross.200.red_win_rate.ci_high\endcsname{10.15}
\expandafter\gdef\csname val@ppo.cross.200.red_win_rate.ci_low\endcsname{6.7628}
\expandafter\gdef\csname val@ppo.cross.200.unfinished\endcsname{0}
\expandafter\gdef\csname val@ppo.cross.2000.blue_win_rate\endcsname{79.785}
\expandafter\gdef\csname val@ppo.cross.2000.blue_win_rate.ci_high\endcsname{82.132}
\expandafter\gdef\csname val@ppo.cross.2000.blue_win_rate.ci_low\endcsname{77.216}
\expandafter\gdef\csname val@ppo.cross.2000.completed\endcsname{1024}
\expandafter\gdef\csname val@ppo.cross.2000.head_to_head\endcsname{46.094}
\expandafter\gdef\csname val@ppo.cross.2000.head_to_head.ci_high\endcsname{48.258}
\expandafter\gdef\csname val@ppo.cross.2000.head_to_head.ci_low\endcsname{43.944}
\expandafter\gdef\csname val@ppo.cross.2000.red_win_rate\endcsname{20.215}
\expandafter\gdef\csname val@ppo.cross.2000.red_win_rate.ci_high\endcsname{22.784}
\expandafter\gdef\csname val@ppo.cross.2000.red_win_rate.ci_low\endcsname{17.868}
\expandafter\gdef\csname val@ppo.cross.2000.unfinished\endcsname{0}
\expandafter\gdef\csname val@ppo.cross.4000.blue_win_rate\endcsname{83.984}
\expandafter\gdef\csname val@ppo.cross.4000.blue_win_rate.ci_high\endcsname{86.103}
\expandafter\gdef\csname val@ppo.cross.4000.blue_win_rate.ci_low\endcsname{81.612}
\expandafter\gdef\csname val@ppo.cross.4000.completed\endcsname{1024}
\expandafter\gdef\csname val@ppo.cross.4000.head_to_head\endcsname{54.346}
\expandafter\gdef\csname val@ppo.cross.4000.head_to_head.ci_high\endcsname{56.493}
\expandafter\gdef\csname val@ppo.cross.4000.head_to_head.ci_low\endcsname{52.182}
\expandafter\gdef\csname val@ppo.cross.4000.red_win_rate\endcsname{16.016}
\expandafter\gdef\csname val@ppo.cross.4000.red_win_rate.ci_high\endcsname{18.388}
\expandafter\gdef\csname val@ppo.cross.4000.red_win_rate.ci_low\endcsname{13.897}
\expandafter\gdef\csname val@ppo.cross.4000.unfinished\endcsname{0}
\expandafter\gdef\csname val@ppo.cross.500.blue_win_rate\endcsname{91.309}
\expandafter\gdef\csname val@ppo.cross.500.blue_win_rate.ci_high\endcsname{92.883}
\expandafter\gdef\csname val@ppo.cross.500.blue_win_rate.ci_low\endcsname{89.425}
\expandafter\gdef\csname val@ppo.cross.500.completed\endcsname{1024}
\expandafter\gdef\csname val@ppo.cross.500.head_to_head\endcsname{41.65}
\expandafter\gdef\csname val@ppo.cross.500.head_to_head.ci_high\endcsname{43.799}
\expandafter\gdef\csname val@ppo.cross.500.head_to_head.ci_low\endcsname{39.533}
\expandafter\gdef\csname val@ppo.cross.500.red_win_rate\endcsname{8.6914}
\expandafter\gdef\csname val@ppo.cross.500.red_win_rate.ci_high\endcsname{10.575}
\expandafter\gdef\csname val@ppo.cross.500.red_win_rate.ci_low\endcsname{7.1167}
\expandafter\gdef\csname val@ppo.cross.500.unfinished\endcsname{0}
\expandafter\gdef\csname val@ppo.cross.settings.batch_size\endcsname{64}
\expandafter\gdef\csname val@ppo.cross.settings.chunk_steps\endcsname{16}
\expandafter\gdef\csname val@ppo.cross.settings.games\endcsname{1024}
\expandafter\gdef\csname val@ppo.cross.settings.max_steps\endcsname{1440}
\expandafter\gdef\csname val@ppo.cross.settings.seed\endcsname{123}
\expandafter\gdef\csname val@ppo.cross.settings.top_p\endcsname{0.95}

We report results for population-based training, best-response
training, and cross-play. We futher report game statstics showing how how the frequently agents use
their sensors and weapons.

\subsection{Population-based training}

\Cref{tab:pbt} shows the initial and selected hyperparameters. For PPO, the best
members consistently used a higher learning rate for BLUE than for RED. For Ataraxos,
the initial values performed best.

\begingroup

\newcommand{\PBTNumber}[2][]{%
    \begingroup
    \def\ensuremath##1{##1}%
    \def\times##1^##2{e##2}%
    \edef\PBTPrint{%
        \endgroup
        \noexpand\num[
            round-mode=figures,
            round-precision=3,
            round-pad=false,
            exponent-product=\noexpand\times,
            #1
        ]{\csname val@#2\endcsname}%
    }%
    \PBTPrint
}

\newcommand{\PBTRate}[1]{%
    \PBTNumber[exponent-mode=scientific]{#1}%
}

\begin{table}[htbp]
    \centering
    \small
    \setlength{\tabcolsep}{4pt}
    \begin{tabular}{l|rr|rr}
        \hline
        & \multicolumn{2}{c|}{\textbf{PPO}}
        & \multicolumn{2}{c}{\textbf{Ataraxos}} \\
        \cline{2-5}
        & \textbf{Initial} & \textbf{Selected}
        & \textbf{Initial} & \textbf{Selected} \\
        \hline
        Learning rate, BLUE
        & \PBTRate{ppo.pbt.base.learning_rate.BLUE}
        & \PBTRate{ppo.pbt.learning_rate.BLUE}
        & \PBTRate{ata.pbt.base.learning_rate.BLUE}
        & \PBTRate{ata.pbt.learning_rate.BLUE} \\
        Learning rate, RED
        & \PBTRate{ppo.pbt.base.learning_rate.RED}
        & \PBTRate{ppo.pbt.learning_rate.RED}
        & \PBTRate{ata.pbt.base.learning_rate.RED}
        & \PBTRate{ata.pbt.learning_rate.RED} \\
        Regularization, BLUE
        & \PBTNumber{ppo.pbt.base.entropy_coefficient.BLUE}
        & \PBTNumber{ppo.pbt.entropy_coefficient.BLUE}
        & \PBTNumber{ata.pbt.base.magnet_coefficient.BLUE}
        & \PBTNumber{ata.pbt.magnet_coefficient.BLUE} \\
        Regularization, RED
        & \PBTNumber{ppo.pbt.base.entropy_coefficient.RED}
        & \PBTNumber{ppo.pbt.entropy_coefficient.RED}
        & \PBTNumber{ata.pbt.base.magnet_coefficient.RED}
        & \PBTNumber{ata.pbt.magnet_coefficient.RED} \\
        \hline
    \end{tabular}
    \caption{Hyperparameters before and after population-based training.
    The regularization coefficient is the entropy coefficient for PPO
    and the magnet coefficient for Ataraxos.}
    \label{tab:pbt}
\end{table}

\endgroup

%%%%%%%%%%%%%%%%%%%%%%%%%%%%%%%%%%%%%%%%%%%%%%%%%%%%%%%%%%%%%%%%%%%%%%%%%%%%%%%%%%%%%%%%%%%%%%%%%%%%%%%%%%%%%%%

\subsection{Best response}

\Cref{tab:best-response} reports the change in each responding
team's win rate against its frozen opponent after 200 additional
training epochs. For PPO, the RED response gained 12--16 percentage
points against the frozen BLUE policies at epochs 100, 500, and
2{,}000. At epoch 4{,}000, the largest PPO gain was instead for
BLUE, which improved by 8 percentage points against frozen RED.

For the Ataraxos variant, the largest gain occurred at epoch
4{,}000. The original RED policy lost all 128 evaluation games
against its BLUE opponent. After response training, RED won 54\%
of games against that same frozen BLUE policy. This shows that
the final BLUE policy was vulnerable to a trained response
despite winning every game in its original matchup. Small or
negative observed gains are less conclusive given the limited
training budget and the 128-game evaluation.

% table unchanged

\begingroup

\newcommand{\MerlinBRWinRate}[4]{%
    \ifcsname val@br.#1.#2.#3.#4.win_rate\endcsname
        \fpeval{round(\csname val@br.#1.#2.#3.#4.win_rate\endcsname,0)}%
    \else
        \textemdash
    \fi
}

\newcommand{\MerlinBRChange}[3]{%
    \ifcsname val@br.#1.#2.#3.before.win_rate\endcsname
        \ifcsname val@br.#1.#2.#3.after.win_rate\endcsname
            \fpeval{round(
                \csname val@br.#1.#2.#3.after.win_rate\endcsname
                - \csname val@br.#1.#2.#3.before.win_rate\endcsname,0)}%
        \else
            \textemdash
        \fi
    \else
        \textemdash
    \fi
}

% Arguments: team, epoch key, displayed epoch.
\newcommand{\MerlinBRRow}[3]{%
    & #3
    & \MerlinBRWinRate{ppo}{#1}{#2}{before}
    & \MerlinBRWinRate{ppo}{#1}{#2}{after}
    & \MerlinBRChange{ppo}{#1}{#2}
    & \MerlinBRWinRate{ata}{#1}{#2}{before}
    & \MerlinBRWinRate{ata}{#1}{#2}{after}
    & \MerlinBRChange{ata}{#1}{#2}\\
}

\newcommand{\MerlinBRRows}[1]{%
    \multirow{5}{*}{\textbf{#1}}%
    \MerlinBRRow{#1}{100}{100}%
    \MerlinBRRow{#1}{500}{500}%
    \MerlinBRRow{#1}{1000}{1\,000}%
    \MerlinBRRow{#1}{2000}{2\,000}%
    \MerlinBRRow{#1}{4000}{4\,000}%
}

\begin{table}[htbp]
    \centering
    \small
    \setlength{\tabcolsep}{4pt}
    \begin{tabular}{l|r|rrr|rrr}
        \hline
        \multirow{2}{*}{\shortstack[l]{\textbf{Best response}\\\textbf{team}}}
        & \multirow{2}{*}{\textbf{Epoch}}
        & \multicolumn{3}{c|}{\textbf{PPO}}
        & \multicolumn{3}{c}{\textbf{Ataraxos}} \\
        \cline{3-8}
        & & \textbf{Before} & \textbf{After} & \(\Delta\)
          & \textbf{Before} & \textbf{After} & \(\Delta\) \\
        \hline
        \MerlinBRRows{BLUE}
        \hline
        \MerlinBRRows{RED}
        \hline
    \end{tabular}
    \caption{Win rates before and after best-response training for PPO
    and Ataraxos. Each win rate is a percentage measured over 128 games
    against the corresponding frozen opponent. The change \(\Delta\)
    is computed from the unrounded win rates and reported in percentage
    points.}
    \label{tab:best-response}
\end{table}

\endgroup

%%%%%%%%%%%%%%%%%%%%%%%%%%%%%%%%%%%%%%%%%%%%%%%%%%%%%%%%%%%%%%%%%%%%%%%%%%%%%%%%%%%%%%%%%%%%%%%%%%%%%%%%%%%%%%%%%%%%%%

\subsection{Cross-play}

\Cref{fig:cross-play} shows the win rates of fixed policies against opponents from
different training epochs. BLUE has a clear advantage overall. For PPO, the five fixed
BLUE policies perform about equally well. For Ataraxos, the epoch-100 BLUE policy
performs worst, while the others seem comparable. Note that the epoch-4000 PPO vs PPO win rates differ slightly between the tables and figures. This is because different game rollout have been sampled for different number of games.

% figure unchanged

\begingroup

% Arguments: method, team, fixed epoch, line style.
\newcommand{\MerlinPlotCheckpoint}[4]{%
    \gdef\MerlinCoordinates{}%
    \foreach \MerlinEpoch in {0,100,...,4000}{%
        \edef\MerlinKey{@#1.curve.#2.#3.\MerlinEpoch.win_rate}%
        \def\MerlinPrefix{val}%
        \ifcsname val\MerlinKey\endcsname\else
            \let\MerlinPrefix\empty
        \fi
        \ifcsname\MerlinPrefix\MerlinKey\endcsname
            \xdef\MerlinCoordinates{\MerlinCoordinates
                (\MerlinEpoch,\csname\MerlinPrefix\MerlinKey\endcsname)}%
        \fi
    }%
    \ifx\MerlinCoordinates\empty
        \PackageWarning{merlin-curves}{No win rates for #1/#2/#3}%
    \fi
    \edef\MerlinPlot{\noexpand\addplot[thick,mark=none,#4]
        coordinates {\MerlinCoordinates};}%
    \MerlinPlot
}

\newcommand{\MerlinPlotTeam}[2]{%
    \MerlinPlotCheckpoint{#1}{#2}{100}{blue,solid}%
    \MerlinPlotCheckpoint{#1}{#2}{500}{orange!80!black,dashed}%
    \MerlinPlotCheckpoint{#1}{#2}{1000}{teal,dotted}%
    \MerlinPlotCheckpoint{#1}{#2}{2000}{violet,dashdotted}%
    \MerlinPlotCheckpoint{#1}{#2}{4000}{black,densely dashed}%
}

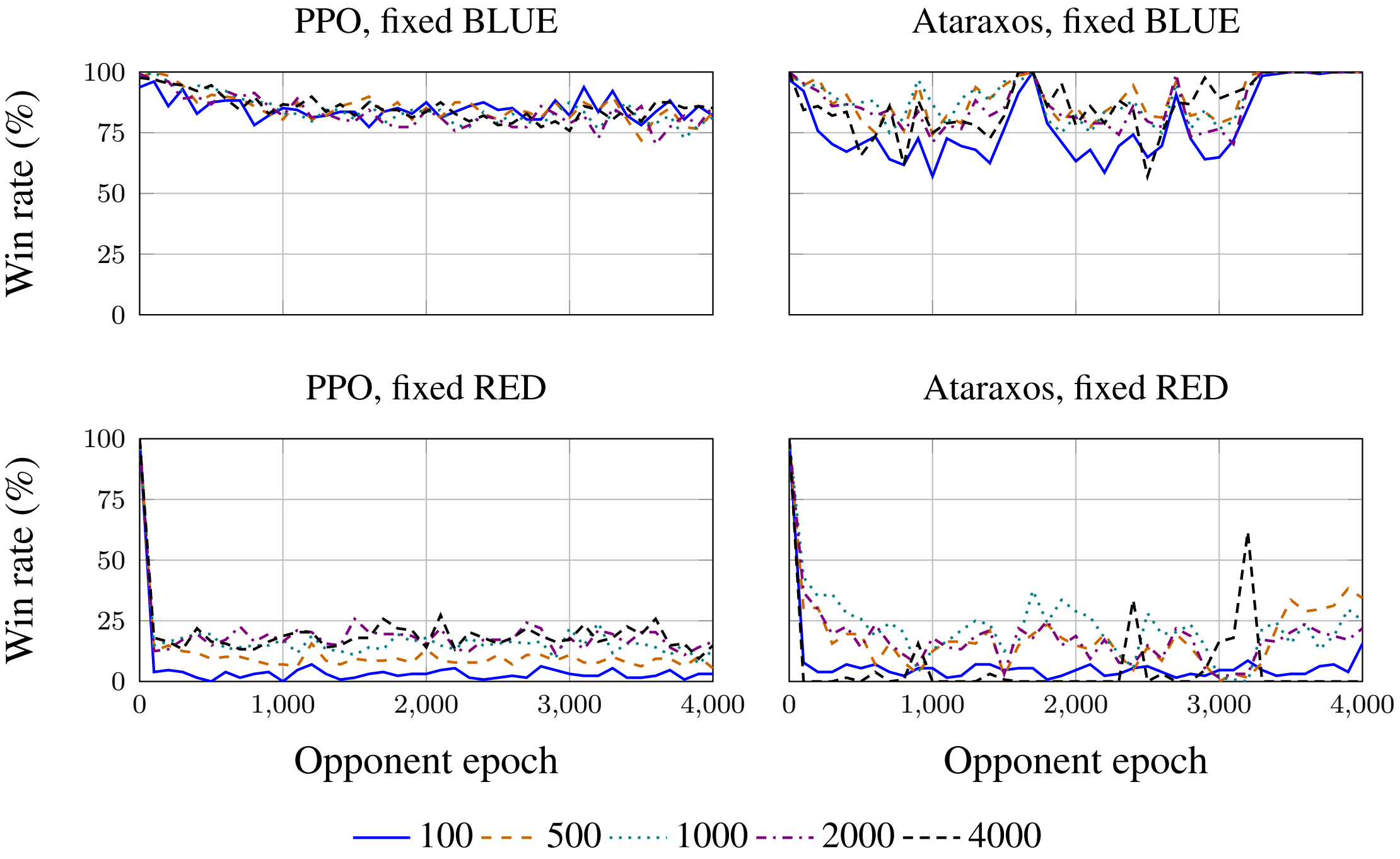
\begin{figure}[htbp]
    \centering
    \begin{tikzpicture}
        \begin{groupplot}[
            group style={
                group size=2 by 2,
                horizontal sep=0.8cm,
                vertical sep=1.3cm,
                xticklabels at=edge bottom,
                yticklabels at=edge left,
            },
            width=0.46\linewidth, height=0.25\linewidth,
            xmin=0, xmax=4000, ymin=0, ymax=100,
            xtick={0,1000,2000,3000,4000},
            ytick={0,25,50,75,100},
            scaled ticks=false,
            tick label style={font=\scriptsize},
            title style={font=\small},
            grid=major,
        ]
            \nextgroupplot[title={PPO, fixed BLUE},ylabel={Win rate (\%)}]
            \MerlinPlotTeam{ppo}{BLUE}
            \nextgroupplot[title={Ataraxos, fixed BLUE}]
            \MerlinPlotTeam{ata}{BLUE}
            \nextgroupplot[
                title={PPO, fixed RED},
                ylabel={Win rate (\%)}, xlabel={Opponent epoch},
                legend to name=merlin-cross-play-legend,
                legend columns=5,
                legend style={draw=none,font=\small},
            ]
            \MerlinPlotTeam{ppo}{RED}
            \legend{100,500,1000,2000,4000}
            \nextgroupplot[title={Ataraxos, fixed RED},xlabel={Opponent epoch}]
            \MerlinPlotTeam{ata}{RED}
        \end{groupplot}
    \end{tikzpicture}
    \par\smallskip
    \pgfplotslegendfromname{merlin-cross-play-legend}
    \caption{Cross-play win rates for PPO and Ataraxos over 128 games per
    matchup. The legend gives the fixed policy's training epoch.}
    \label{fig:cross-play}
\end{figure}

\endgroup

\Cref{tab:cross-play-win-rates} reports BLUE's win rate, so a lower value means a
stronger RED. As BLUE, Ataraxos has an equal or higher win rate than PPO at every epoch against
both RED policies, except at epoch 2{,}000 against RED Ataraxos.

As RED, Ataraxos is stronger up to epoch 500. At epoch 2{,}000, the result depends on
the opponent: RED PPO is two points better against BLUE PPO, while RED Ataraxos is
better against BLUE Ataraxos. At epoch 4{,}000, RED PPO is stronger against both.
Differences of two points are too small to be conclusive.

% table unchanged, except the caption:
% \caption{BLUE win rates (\%) for policies at the same training epoch, based on
% 1,024 games per matchup. Unfinished games are excluded.}

\begingroup

% Argument: value key. Prints the win rate with its 95% confidence interval.
\newcommand{\MerlinCrossCell}[1]{%
    \fpeval{round(\val{#1},0)}
    {\scriptsize[\fpeval{round(\val{#1.ci_low},0)},
    \fpeval{round(\val{#1.ci_high},0)}]}%
}

% Arguments: epoch key, displayed epoch.
\newcommand{\MerlinCrossWinRow}[2]{%
    #2
    & \MerlinCrossCell{ppo.cross.#1.blue_win_rate}
    & \MerlinCrossCell{ppo-ata.cross.#1.blue_win_rate}
    & \MerlinCrossCell{ata-ppo.cross.#1.blue_win_rate}
    & \MerlinCrossCell{ata.cross.#1.blue_win_rate}
    & \MerlinCrossCell{ata.cross.#1.head_to_head}\\
}

\begin{table}[t]
    \centering
    \small
    \setlength{\tabcolsep}{4pt}
    \begin{tabular}{r|cc|cc|c}
        \hline
        \multirow{2}{*}{\textbf{Epoch}}
        & \multicolumn{2}{c|}{\textbf{BLUE PPO}}
        & \multicolumn{2}{c|}{\textbf{BLUE Ataraxos}}
        & \textbf{Ataraxos} \\
        \cline{2-5}
        & \textbf{RED PPO} & \textbf{RED Ataraxos}
        & \textbf{RED PPO} & \textbf{RED Ataraxos}
        & \textbf{vs.\ PPO} \\
        \hline
        \MerlinCrossWinRow{100}{100}
        \MerlinCrossWinRow{200}{200}
        \MerlinCrossWinRow{500}{500}
        \MerlinCrossWinRow{2000}{2\,000}
        \MerlinCrossWinRow{4000}{4\,000}
        \hline
    \end{tabular}
    \caption{BLUE win rates (\%) for policies at the same training epoch, based on
    1,024 games per matchup. The last column gives Ataraxos's win rate over the two
    matchups against PPO, in which it plays once as BLUE and once as RED. Brackets show
    95\% confidence intervals. Unfinished games are excluded.}
    \label{tab:cross-play-win-rates}
\end{table}

\endgroup

%%%%%%%%%%%%%%%%%%%%%%%%%%%%%%%%%%%%%%%%%%%%%%%%%%%%%%%

\subsection{Game statistics}

\Cref{tab:game-action-stats} shows how often the agents use their sensors and weapons,
and how often these succeed. In both methods, BLUE's Stingray attacks rarely or never
succeed. RED learns to use torpedoes and cruise missiles, but they rarely hit. At epoch
4{,}000, RED Ataraxos no longer uses these weapons at all, which coincides with its
weaker cross-play results at that epoch.

% table unchanged, except the caption:
%

\begingroup

\def\MerlinTableScientific#1{%
    \MerlinTableScientificParts#1\MerlinTableStop
}
\def\MerlinTableScientificParts#1\times10^#2\MerlinTableStop{%
    (#1)*10^(#2)%
}

\newcommand{\MerlinTableRaw}[3]{%
    \ifcsname val@#1.stats.#2.#3\endcsname
        \csname val@#1.stats.#2.#3\endcsname%
    \else none\fi
}

\newcommand{\MerlinTableNumber}[3]{%
    \begingroup
    \let\ensuremath\MerlinTableScientific
    \edef\MerlinTableValue{#1}%
    \def\MerlinTableNone{none}%
    \ifx\MerlinTableValue\MerlinTableNone
        \textemdash
    \else
        \fpeval{round(\MerlinTableValue,#2)}#3%
    \fi
    \endgroup
}

% Uses per game: two decimals, and "<0.01" for positive values that round to zero.
% Uses per game: two decimals, and "<0.01" for positive values that round to zero.
\newcommand{\MerlinTableUses}[1]{%
    \begingroup
    \let\ensuremath\MerlinTableScientific
    \edef\MerlinTableValue{#1}%
    \def\MerlinTableNone{none}%
    \ifx\MerlinTableValue\MerlinTableNone
        \textemdash
    \else\ifnum\fpeval{(\MerlinTableValue > 0) * (round(\MerlinTableValue,2) == 0)}=1
        $<$0.01%
    \else
        \fpeval{round(\MerlinTableValue,2)}%
    \fi\fi
    \endgroup
}

\newcommand{\MerlinTableOutcome}[4]{%
    \MerlinTableNumber{\MerlinTableRaw{#1}{#2}{#3}}{#4}{}%
}

\newcommand{\MerlinTableRedWin}[4]{%
    \ifcsname val@#1.stats.#2.game.goal_out_of_time\endcsname
        \ifcsname val@#1.stats.#2.game.meu_eliminated\endcsname
            \MerlinTableNumber{%
                \MerlinTableRaw{#1}{#2}{game.goal_out_of_time}+
                \MerlinTableRaw{#1}{#2}{game.meu_eliminated}}{0}{}%
        \else \textemdash\fi
    \else \textemdash\fi
}

\newcommand{\MerlinTableAction}[4]{%
    \MerlinTableUses{\MerlinTableRaw{#1}{#2}{#3.per_game}}%
    ~\mbox{(\MerlinTableNumber{\MerlinTableRaw{#1}{#2}{#4}}{0}{\%})}%
}

% Arguments: method, formatter, row label, metric, precision or rate key.
\newcommand{\MerlinTableRow}[5]{%
    #3 & #2{#1}{100}{#4}{#5}
       & #2{#1}{200}{#4}{#5}
       & #2{#1}{500}{#4}{#5}
       & #2{#1}{2000}{#4}{#5}
       & #2{#1}{4000}{#4}{#5}\\
}

\newcommand{\MerlinTablePanel}[2]{%
    \multirow{2}{*}{\textbf{Metric}}
        & \multicolumn{5}{c@{}}{\textbf{#2}}\\
    \cline{2-6}
        & 100 & 200 & 500 & 2\,000 & 4\,000\\
    \hline
    \MerlinTableRow{#1}{\MerlinTableOutcome}{BLUE wins (\%)}{game.blue_win}{0}%
    \MerlinTableRow{#1}{\MerlinTableRedWin}{RED wins (\%)}{}{}%
    \MerlinTableRow{#1}{\MerlinTableOutcome}{Unfinished games}{unfinished_games}{0}%
    \MerlinTableRow{#1}{\MerlinTableOutcome}{Mean rounds}{game.rounds}{2}%
    \hline
    \textbf{BLUE actions} & & & & & \\
    \MerlinTableRow{#1}{\MerlinTableAction}{Search dips}{dip}{rate.dip_sub_contact}%
    \MerlinTableRow{#1}{\MerlinTableAction}{LFAS}{lfas}{rate.lfas_sub_contact}%
    \MerlinTableRow{#1}{\MerlinTableAction}{Stingray (HoverTac)}{hovertac}{rate.hit.hovertac}%
    \MerlinTableRow{#1}{\MerlinTableAction}{Stingray (InfoTac)}{infotac_merlin}{rate.hit.infotac_merlin}%
    \MerlinTableRow{#1}{\MerlinTableAction}{Stingray (Wildcat)}{stingray_wildcat}{rate.hit.stingray_wildcat}%
    \MerlinTableRow{#1}{\MerlinTableAction}{MTLS}{mtls}{rate.hit.mtls}%
    \hline
    \textbf{RED actions} & & & & & \\
    \MerlinTableRow{#1}{\MerlinTableAction}{Active sonar}{active_sonar}{rate.active_sonar_found}%
    \MerlinTableRow{#1}{\MerlinTableAction}{Periscope}{periscope}{rate.periscope_found}%
    \MerlinTableRow{#1}{\MerlinTableAction}{Kilo torpedoes}{torpedo_kilo}{rate.hit.torpedo_kilo}%
    \MerlinTableRow{#1}{\MerlinTableAction}{Akula torpedoes}{torpedo_akula}{rate.hit.torpedo_akula}%
    \MerlinTableRow{#1}{\MerlinTableAction}{Cruise missiles}{cruise_missile}{rate.hit.cruise_missile}%
}

\begin{table*}[t]
    \centering
    \small
    \setlength{\tabcolsep}{3pt}
    \begin{tabular}{@{}l|*{5}{r}@{}}
        \hline
        \MerlinTablePanel{ppo}{PPO}
        \hline
        \MerlinTablePanel{ata}{Ataraxos}
        \hline
    \end{tabular}
    \caption{Game outcomes and action statistics by training epoch, from 1,024 games
    between each method's own BLUE and RED policies. These games are separate from those
    in \Cref{tab:cross-play-win-rates}, so win rates differ slightly. Unfinished games
    are excluded from all other rows. Each action entry gives the mean number of uses per
    game, with the success rate in parentheses. For BLUE's sensors, success means
    detecting a submarine. NonSubs, which BLUE's sonar also reports, do not count. For
    RED's sensors, success means finding at least one BLUE ship. For weapons, success
    means damaging any opposing unit, including NonSubs and merchant vessels. A dash means
    that the action was not used.}
    \label{tab:game-action-stats}
\end{table*}

\endgroup

\section{Discussion}\label{s:discussion}

This initial report establishes the MERLIN benchmark and trains two baseline RL agents.
BLUE wins most games, but neither agent use sensors and weapons in an expected optimal way. BLUE's Stingray attacks rarely or never succeed, and RED's
torpedoes and cruise missiles rarely hit. Response training exposed weaknesses in several frozen PPO BLUE
policies and in the final Ataraxos-inspired BLUE policy. The latter
won every evaluation game against its original RED opponent but
lost 54\% against the retrained RED opponent.

In the results, BLUE seems to have a clear advantage over RED. Although that could be explained by weakly trained agents. 

%%%%%%%%%%%%%%%%%%%%%%%%%%%%%%%%%%%%%%%%%%%%%%%%%%%%%%%%%%%%%%%%%%%%%%

\subsection{Limitations}

MERLIN is designed to be played as a board game, which limits its military relevance.
In particular, BLUE and RED must announce sensor searches that they would not reveal in
a real scenario.

The baselines were trained with limited resources. Each self-play run used a single GPU
for one to two days, whereas Ataraxos was trained on 16 GPUs for a
week~\cite{sokota2026scalable}. Our Ataraxos variant also has much smaller networks and
no test-time search, so its results do not reflect the full method. Finally, the two
baselines differ in both architecture and training, so we cannot attribute differences
between them to the architecture alone.

%%%%%%%%%%%%%%%%%%%%%%%%%%%%%%%%%%%%%%%%%%%%%%%%%%%%%%%%%%%%%%%%%%%%%%

\subsection{Future directions}

We tuned only four hyperparameters per method. A more extensive PBT run could optimize a
larger set.

Reward shaping is a common way of guiding RL agents towards useful strategies early in
training~\cite{ng1999policy}. Our agents receive only a small cost for taking actions.
Rewards for detecting or damaging opposing units could help them learn to use their
sensors and weapons. Annealing these rewards would reduce their effect on the final
policy.

Adding the belief network and test-time search from Ataraxos could improve play without
further training of the policies.

We plan to include an interface for playing online against both humans and trained RL
agents.

\section{Code availability.}
The MERLIN environment and training code are available at \url{https://github.com/FelixRydell/MERLIN}.

\section{Acknowledgments} 

%%%%%%%%%%%%%%%%%%%%%%%%%%%%%%%%%%%%%%%%%%%%%%%%%%%

We thank Ed Oates at the British military for explaining the many details of MERLIN to us.

\bibliographystyle{unsrtnat}
\bibliography{references}

@article{yoash2018dip,
  title={Where to dip? Search pattern for an antisubmarine helicopter using a dipping sensor},
  author={Yoash, Roey Ben and Atkinson, Michael P and Kress, Moshe},
  journal={Military Operations Research},
  volume={23},
  number={2},
  pages={19--40},
  year={2018},
  publisher={JSTOR}
}

@article{washburn2001diesel,
  title={The diesel submarine flaming datum problem},
  author={Washburn, Alan and Hohzaki, Ryusuke},
  journal={Military Operations Research},
  pages={19--30},
  year={2001},
  publisher={JSTOR}
}

@phdthesis{soto2000flaming,
  title={The Flaming Datum problem with varying speed},
  author={Soto, Alberto A},
  year={2000},
  school={Monterey, California. Naval Postgraduate School}
}

@incollection{hughes,
  title={Naval Warfare},
  author={Wayne P. Hughes},
  booktitle={Encyclopedia Britannica},
   year={2025},
  publisher={Encyclopaedia Britannica, Inc},
 url={https://www.britannica.com/topic/naval-warfare}
}

@article{danskin1968helicopter,
  title={A helicopter versus submarine search game},
  author={Danskin, John M},
  journal={Operations Research},
  volume={16},
  number={3},
  pages={509--517},
  year={1968},
  publisher={INFORMS}
}

@book{washburn2014two,
  title={Two-person zero-sum games},
  author={Washburn, Alan and others},
  year={2014},
  publisher={Springer}
}

@article{moravvcik2017deepstack,
   title={{DeepStack}: Expert-level artificial intelligence in heads-up no-limit poker},
   volume=356,
   ISSN={1095-9203},
   doi={10.1126/science.aam6960},
   number=6337,
   journal={Science},
   publisher={American Association for the Advancement of Science (AAAS)},
   author={Morav{\v{c}\'\i}k et al., Matej},
   year=2017,
   OPTmonth=may,
   pages={508--513},
   note = {doi:~\href{https://doi.org/10.1126/science.aam6960}{10.1126/science.aam6960}}
}

@article{brown2020combining,
  title={Combining deep reinforcement learning and search for imperfect-information games},
  author={Brown, Noam and Bakhtin, Anton and Lerer, Adam and Gong, Qucheng},
  journal={Advances in neural information processing systems},
  volume={33},
  pages={17057--17069},
  year={2020}
}

@article{perolat2022mastering,
  title={Mastering the game of Stratego with model-free multiagent reinforcement learning},
  author={Perolat, Julien and De Vylder, Bart and Hennes, Daniel and Tarassov, Eugene and Strub, Florian and de Boer, Vincent and Muller, Paul and Connor, Jerome T and Burch, Neil and Anthony, Thomas and others},
  journal={Science},
  volume={378},
  number={6623},
  pages={990--996},
  year={2022},
  publisher={American Association for the Advancement of Science}
}

@misc{PPO,
  title={Proximal Policy Optimization Algorithms},
  author={John Schulman and Filip Wolski and Prafulla Dhariwal and Alec Radford and Oleg Klimov},
  year=2017,
  note={arXiv:~\href{https://arxiv.org/abs/1707.06347}{1707.06347}}
}

@article{zinkevich2007regret,
  title={Regret minimization in games with incomplete information},
  author={Zinkevich, Martin and Johanson, Michael and Bowling, Michael and Piccione, Carmelo},
  journal={Advances in neural information processing systems},
  volume={20},
  year={2007}
}

@software{jax2018github,
  author = {Bradbury et al., James },
  title = {{JAX}: composable transformations of {P}ython+{N}um{P}y programs},
  url = {http://github.com/jax-ml/jax},
  version = {0.3.13},
  year = {2018}
}

@article{sokota2026scalable,
  title={Scalable decision-making for games of imperfect information},
  author={Sokota, Samuel and Vinitsky, Eugene and Hu, Hengyuan and Fan, Zhiyuan and Kolter, J Zico and Farina, Gabriele},
  journal={Nature},
  volume={658},
  number={8134},
  pages={55--59},
  year={2026},
  publisher={Nature Publishing Group UK, London}
}

@article{brown2019superhuman,
  title={Superhuman AI for multiplayer poker},
  author={Brown, Noam and Sandholm, Tuomas},
  journal={Science},
  volume={365},
  number={6456},
  pages={885--890},
  year={2019},
  publisher={American Association for the Advancement of Science}
}

@book{osborne1994course,
  title={A course in game theory},
  author={Osborne, Martin J and Rubinstein, Ariel},
  year={1994},
  publisher={MIT press}
}

@article{terry2021pettingzoo,
  title={{PettingZoo}: Gym for multi-agent reinforcement learning},
  author={Terry, J K and Black, Benjamin and Grammel, Nathaniel and Jayakumar, Mario and Hari, Ananth and Sullivan, Ryan and Santos, Luis S and Dieffendahl, Clemens and Horsch, Caroline and Perez-Vicente, Rodrigo and others},
  journal={Advances in Neural Information Processing Systems},
  volume={34},
  pages={15032--15043},
  year={2021}
}

@article{lanctot2019openspiel,
  title={{OpenSpiel}: A framework for reinforcement learning in games},
  author={Lanctot, Marc and Lockhart, Edward and Lespiau, Jean-Baptiste and Zambaldi, Vinicius and Upadhyay, Satyaki and P{\'e}rolat, Julien and Srinivasan, Sriram and Timbers, Finbarr and Tuyls, Karl and Omidshafiei, Shayegan and others},
  journal={arXiv preprint arXiv:1908.09453},
  year={2019}
}

@article{schulman2017proximal,
  title={Proximal policy optimization algorithms},
  author={Schulman, John and Wolski, Filip and Dhariwal, Prafulla and Radford, Alec and Klimov, Oleg},
  journal={arXiv preprint arXiv:1707.06347},
  year={2017}
}

@inproceedings{ng1999policy,
  title={Policy invariance under reward transformations: Theory and application to reward shaping},
  author={Ng, Andrew Y and Harada, Daishi and Russell, Stuart},
  booktitle={{ICML}},
  volume={99},
  pages={278--287},
  year={1999},
  organization={Citeseer}
}

@inproceedings{limer2025anti,
  title={Anti-Submarine Warfare Planning Using Public Belief States and Self-Play},
  author={Lim{\'e}r, Christoffer and Brynielsson, Joel and Cohen, Mika and Rydell, Felix},
  booktitle={2025 International Conference on Machine Learning and Applications ({ICMLA})},
  pages={1211--1218},
  year={2025},
  organization={IEEE}
}

@inproceedings{wang2024viper,
  title={Viper: Visibility-based pursuit-evasion via reinforcement learning},
  author={Wang, Yizhuo and Cao, Yuhong and Chiun, Jimmy and Koley, Subhadeep and Pham, Mandy and Sartoretti, Guillaume Adrien},
  booktitle={8th Annual Conference on Robot Learning},
  year={2024}
}

@manual{ukmod2017wargaming,
  author       = {{UK Ministry of Defence}},
  title        = {Wargaming Handbook},
  organization = {Development, Concepts and Doctrine Centre},
  year         = {2017},
  url          = {https://www.gov.uk/government/publications/defence-wargaming-handbook}
}

@article{perla2011why,
  author  = {Perla, Peter P. and McGrady, ED},
  title   = {Why Wargaming Works},
  journal = {Naval War College Review},
  volume  = {64},
  number  = {3},
  pages   = {111--130},
  year    = {2011},
  url     = {https://digital-commons.usnwc.edu/nwc-review/vol64/iss3/8/}
}

@book{caffrey2019wargaming,
  author    = {Caffrey, Jr., Matthew B.},
  title     = {On Wargaming: How Wargames Have Shaped History
               and How They May Shape the Future},
  series    = {Newport Papers},
  number    = {43},
  publisher = {U.S. Naval War College Press},
  address   = {Newport, Rhode Island},
  year      = {2019},
  url       = {https://digital-commons.usnwc.edu/newport-papers/43/}
}

@article{farina2019efficient,
  title={Efficient regret minimization algorithm for extensive-form correlated equilibrium},
  author={Farina, Gabriele and Ling, Chun Kai and Fang, Fei and Sandholm, Tuomas},
  journal={Advances in Neural Information Processing Systems},
  volume={32},
  year={2019}
}

@inproceedings{gardner2023machine,
  title={The machine reconnaissance blind chess tournament of {NeurIPS} 2022},
  author={Gardner, Ryan W and Perrotta, Gino and Shah, Anvay and Kalyanakrishnan, Shivaram and Wang, Kevin A and Clark, Gregory and Bertram, Timo and F{\"u}rnkranz, Johannes and M{\"u}ller, Martin and Garrison, Brady P and others},
  booktitle={{NeurIPS} 2022 Competition Track},
  pages={119--132},
  year={2023},
  organization={PMLR}
}

@article{nijssen2012monte,
  title={{Monte Carlo} tree search for the hide-and-seek game {Scotland Yard}},
  author={Nijssen, Pim and Winands, Mark HM},
  journal={IEEE Transactions on Computational Intelligence and AI in Games},
  volume={4},
  number={4},
  pages={282--294},
  year={2012},
  publisher={IEEE}
}

@article{schmid2023student,
  title={Student of games: A unified learning algorithm for both perfect and imperfect information games},
  author={Schmid, Martin and Morav{\v{c}}{\'\i}k, Matej and Burch, Neil and Kadlec, Rudolf and Davidson, Josh and Waugh, Kevin and Bard, Nolan and Timbers, Finbarr and Lanctot, Marc and Holland, G Zacharias and others},
  journal={Science Advances},
  volume={9},
  number={46},
  pages={eadg3256},
  year={2023},
  publisher={American Association for the Advancement of Science}
}

@inproceedings{wu2023adversarial,
  title={Adversarial search and tracking with multiagent reinforcement learning in sparsely observable environment},
  author={Wu, Zixuan and Ye, Sean and Natarajan, Manisha and Chen, Letian and Paleja, Rohan and Gombolay, Matthew C},
  booktitle={2023 International Symposium on Multi-Robot and Multi-Agent Systems (MRS)},
  pages={43--49},
  year={2023},
  organization={IEEE}
}

@misc{oates2019reviving,
  author       = {Oates, Ed},
  title        = {Helping to Revive Wargaming in the {Royal Navy}},
  howpublished = {Cranfield University Blogs},
  year         = {2019},
  month        = dec,
  note         = {Published 17 December 2019},
  url          = {https://blogs.cranfield.ac.uk/defence-security/helping-to-revive-wargaming-in-the-royal-navy/}
}

@misc{royalnavy2019boardgames,
  author       = {{Royal Navy}},
  title        = {Boardgames Created to Teach Anti-Submarine Warfare Tactics},
  year         = {2019},
  month        = dec,
  note         = {Published 13 December 2019},
  url          = {https://www.royalnavy.mod.uk/news/2019/december/13/191213-culdrose-boardgames}
}

@article{johanson2013measuring,
  title={Measuring the size of large no-limit poker games},
  author={Johanson, Michael},
  journal={arXiv preprint arXiv:1302.7008},
  year={2013}
}

@article{shannon1950xxii,
  title={{XXII}. Programming a computer for playing chess},
  author={Shannon, Claude E},
  journal={The London, Edinburgh, and Dublin Philosophical Magazine and Journal of Science},
  volume={41},
  number={314},
  pages={256--275},
  year={1950},
  publisher={Taylor \& Francis}
}

@article{jaderberg2017population,
  title={Population based training of neural networks},
  author={Jaderberg, Max and Dalibard, Valentin and Osindero, Simon and Czarnecki, Wojciech M and Donahue, Jeff and Razavi, Ali and Vinyals, Oriol and Green, Tim and Dunning, Iain and Simonyan, Karen and others},
  journal={arXiv preprint arXiv:1711.09846},
  year={2017}
}

@article{jaderberg2019human,
  title={Human-level performance in 3D multiplayer games with population-based reinforcement learning},
  author={Jaderberg, Max and Czarnecki, Wojciech M and Dunning, Iain and Marris, Luke and Lever, Guy and Castaneda, Antonio Garcia and Beattie, Charles and Rabinowitz, Neil C and Morcos, Ari S and Ruderman, Avraham and others},
  journal={Science},
  volume={364},
  number={6443},
  pages={859--865},
  year={2019},
  publisher={American Association for the Advancement of Science}
}

@article{schadd2026reinforcement,
  title={Reinforcement Learning for decision support in defense and security: A systematic review},
  author={Schadd, Maarten PD and Berman, David S and Chen, Carolyn and Cohen, Mika and Dorsch, John and Gegov, Alexander and Moll, Maximilian and Rose, Oliver and R{\"o}sner, Anna and Saastamoinen, Kalle and others},
  journal={Annals of operations research},
  pages={1--66},
  year={2026},
  publisher={Springer}
}

@inproceedings{bell2025exploratory,
  title={Exploratory Wargaming with a “Superhuman” Tactician in the Team: A Controlled Experiment},
  author={Bell, Nicholas and Brynielsson, Joel and Cohen, Mika and Collander-Brown, Simon and Elg, Johan and Ericsson, Leon and Ivari, Johan and Lim{\'e}r, Christoffer and Mannberg, Noah},
  booktitle={30th International Command and Control Research and Technology Symposium (ICCRTS) at the Swedish Defence University, November 3-6, 2025, Stockholm, Sweden},
  year={2025}
}

@article{schulman2015high,
  title={High-dimensional continuous control using generalized advantage estimation},
  author={Schulman, John and Moritz, Philipp and Levine, Sergey and Jordan, Michael and Abbeel, Pieter},
  journal={arXiv preprint arXiv:1506.02438},
  year={2015}
}

\clearpage
\appendix

\section{Supplementary material}

This Supplementary Material features tables that support the main body of the paper.

\counterwithin{table}{section}
\setcounter{table}{0}

%%%%%%%%%%%%%%%%%%%%%%%%%%%%%%%%%%%%%%%%%%%%%%%%%%%%%%%%%%%%%

%\subsection{Complete capabilities}
% Preamble: \usepackage{tabularray}

\begin{table}[tbp]
    \centering
    \small
    \begin{tblr}{
        width=\linewidth,
        colspec={Q[l,wd=0.25\linewidth] X[l]},
        colsep=4pt, rowsep=2pt, vline{2}={solid}
    }
        \hline
        \textbf{Type 23 Frigate action or event} & \textbf{Rule and observations} \\
        \hline
        Movement
        & At the end of BLUE's turn, choose a direction and a speed of
          \(0\), \(1/2\), \(1\), or \(2\) squares per turn. \\
        LFAS
        & Available at up to \(1/2\) square per turn after one round
          of stabilization at that speed or below. Searches the
          centered \(7\times7\) area, excluding the frigate's square
          and the four corners. Detection probability is \(0.4\) for
          stationary contacts and \(0.8\) for submarines that moved on
          RED's preceding turn. Rolls are independent per RED unit.
          Detected contacts are reported as PosSubs. RED learns the
          frigate's square. \\
        MTLS
        & Up to two attacks per turn against an active LFAS or
          dipping-sonar contact in the centered \(3\times3\) area.
          BLUE announces the target contact. Each attack hits with
          probability \(0.3\) and deals \(0.5\) damage on a hit against
          a submarine or NonSub. BLUE receives no hit report. \\
        Helicopter support
        & Hosts, refuels, and rearms helicopters. \\
        \hline
    \end{tblr}
    \caption{Type~23 frigate actions and capabilities.}
    \label{tab:actions-frigate}
\end{table}

\begin{table}[tbp]
    \centering
    \small
    \begin{tblr}{
        width=\linewidth,
        colspec={Q[l,wd=0.25\linewidth] X[l]},
        colsep=4pt, rowsep=2pt, vline{2}={solid}
    }
        \hline
        \textbf{Wave Class RFA action or event} & \textbf{Rule and observations} \\
        \hline
        Movement
        & At the end of BLUE's turn, choose a direction and a speed of
          \(0\), \(1/2\), \(1\), or \(2\) squares per turn. \\
        Helicopter support
        & Hosts, refuels, and rearms helicopters. \\
        \hline
    \end{tblr}
    \caption{Wave-class RFA actions and capabilities. The RFA is
    BLUE's mission-essential unit (MEU).}
    \label{tab:actions-rfa}
\end{table}

\begin{table}[tbp]
    \centering
    \small
    \begin{tblr}{
        width=\linewidth,
        colspec={Q[l,wd=0.25\linewidth] X[l]},
        colsep=4pt, rowsep=2pt, vline{2}={solid}
    }
        \hline
        \textbf{Merlin action or event} & \textbf{Rule and observations} \\
        \hline
        Deck alert and servicing
        & Starts on deck alert and can remain there for up to 12
          rounds before requiring one round of AF/BF servicing. \\
        Launch
        & Until the helicopter has launched successfully, each attempt
          succeeds with probability \(0.6\). On failure, it is
          unavailable for 1, 3, or 6 rounds with conditional
          probabilities \(0.7\), \(0.2\), and \(0.1\), respectively.
          Later launches require no roll. BLUE chooses 0, 1, or 2
          Stingrays at launch. \\
        Movement
        & Has 7 points per BLUE turn. Moving one square costs 1 point
          and either type of sonar dip costs 3 points. \\
        Endurance and resupply
        & Endurance is 10, 8, or 6 rounds when carrying 0, 1, or 2
          Stingrays, respectively. Refueling and rearming on deck
          takes 2 rounds. \\
        Fresh sonar dip
        & BLUE announces the dip square. Detection probability is
          \(1\) in that square and \(0.5\) in each of the eight
          adjacent squares. Rolls are independent per RED unit.
          Detections are reported as PosSubs. \\
        Reclassification dip
        & BLUE announces the dip. In the same turn, each PosSub is
          reclassified as a submarine or NonSub with probability
          \(0.6\). A dip held at the end of a turn may be continued
          on the next BLUE turn to track previously detected
          contacts. Within the original \(3\times3\) area, a contact
          that changed squares is identified as a submarine and a
          stationary PosSub is reclassified with probability \(0.6\).
          Contacts outside the area are lost. BLUE may instead make
          a fresh dip in the same square. \\
        HoverTac
        & Up to two Stingray attacks per turn against active contacts
          in the dip square, at no movement-point cost. BLUE announces
          the attack and target contact. A hit deals \(0.5\) damage.
          BLUE receives no hit report. \\
        InfoTac
        & An airborne Merlin can use a Stingray against a contact
          directly beneath it detected by another unit's LFAS or dip.
          BLUE announces the attack and target contact. A hit deals
          \(0.5\) damage. BLUE receives no hit report. \\
        SLAMEYE and riser detection
        & Uses the shared helicopter detection rules in
          Table~\ref{tab:actions-wildcat}. \\
        \hline
    \end{tblr}
    \caption{Merlin Mk2 actions and capabilities.}
    \label{tab:actions-merlin}
\end{table}

\begin{table}[tbp]
    \centering
    \small
    \begin{tblr}{
        width=\linewidth,
        colspec={Q[l,wd=0.25\linewidth] X[l]},
        colsep=4pt, rowsep=2pt, vline{2}={solid}
    }
        \hline
        \textbf{Wildcat action or event} & \textbf{Rule and observations} \\
        \hline
        Deck alert and launch
        & Uses the same deck-alert, servicing, launch, and loadout
          rules as the Merlin Mk2 in Table~\ref{tab:actions-merlin}. \\
        Movement
        & Has 7 points per BLUE turn. Moving one square costs 1 point. \\
        Endurance and resupply
        & Endurance is 6, 5, or 4 rounds when carrying 0, 1, or 2
          Stingrays, respectively. Refueling and rearming on deck
          takes 1 round. \\
        InfoTac
        & Uses the same InfoTac rules as the Merlin Mk2 in
          Table~\ref{tab:actions-merlin}. \\
        SLAMEYE detection
        & When the Akula launches a cruise missile, BLUE can roll
          for detection if a helicopter shares the Akula's colored
          zone. With probability \(0.5\), BLUE learns the Akula's
          exact square. \\
        Riser detection
        & Each Merlin or Wildcat in the colored zone of a submarine
          with a raised mast independently detects that submarine
          with probability \(0.5\). BLUE learns its exact square and
          that it is a submarine. Its class remains hidden. \\
        \hline
    \end{tblr}
    \caption{Wildcat actions and capabilities, including the
    SLAMEYE and riser detection rules shared by both helicopter types.}
    \label{tab:actions-wildcat}
\end{table}

\begin{table}[tbp]
    \centering
    \small
    \begin{tblr}{
        width=\linewidth,
        colspec={Q[l,wd=0.25\linewidth] X[l]},
        colsep=4pt, rowsep=2pt, vline{2}={solid}
    }
        \hline
        \textbf{Kilo SSK action or event} & \textbf{Rule and observations} \\
        \hline
        Movement
        & At the end of RED's turn, choose a direction and a speed of
          \(0\), \(1/2\), or \(1\) square per turn. Movement resolves
          at the end of the round. Moving at 1 square per turn
          consumes one third of the battery. \\
        Active sonar
        & With probability \(0.8\), RED learns the exact squares of
          all surface vessels in the submarine's colored zone.
          Vessel types remain hidden. BLUE learns that sonar was
          used and in which zone. \\
        Periscope
        & Requires a shallow submarine and a raised mast. With
          probability \(0.4\), RED learns the squares and types of
          all surface vessels in the zone. BLUE learns that the
          periscope was used and in which zone. \\
        Torpedo attack
        & Carries 10 torpedoes and can fire up to 2 per turn at an
          active contact or a square in its centered \(3\times3\)
          area. RED announces the target. Each torpedo hits with
          probability \(0.7\). If an attack aimed at a square hits
          and several surface vessels occupy it, the vessel hit
          is chosen at random. RED receives no hit report. \\
        Snorting
        & Raises its mast to recharge its battery by \(10\%\) per turn. \\
        Comms broadcast
        & RED may update waterspace management at the end of its
          turn if both submarines are shallow. Both raise their
          masts and immediately adopt the new depths. \\
        Mast exposure
        & A submarine with a raised mast announces its colored
          zone and is subject to riser detection
          (Table~\ref{tab:actions-wildcat}). \\
        \hline
    \end{tblr}
    \caption{Kilo SSK actions and capabilities.}
    \label{tab:actions-kilo}
\end{table}

\begin{table}[tbp]
    \centering
    \small
    \begin{tblr}{
        width=\linewidth,
        colspec={Q[l,wd=0.25\linewidth] X[l]},
        colsep=4pt, rowsep=2pt, vline{2}={solid}
    }
        \hline
        \textbf{Akula SSN action or event} & \textbf{Rule and observations} \\
        \hline
        Movement
        & At the end of RED's turn, choose a direction and a speed of
          \(0\), \(1/2\), \(1\), or \(2\) squares per turn. Movement
          resolves at the end of the round. \\
        Active sonar and periscope
        & Uses the same search and reporting rules as the Kilo
          in Table~\ref{tab:actions-kilo}. \\
        Torpedo attack
        & Carries 15 torpedoes and uses the same firing, targeting,
          and hit rules as the Kilo in Table~\ref{tab:actions-kilo}. \\
        Cruise missile attack
        & Carries 15 cruise missiles and can fire up to 6 per turn at
          an active contact or a square within range. The targeting
          area extends up to 6 squares from the Akula and fits within
          a centered \(13\times13\) square. RED announces the Akula's
          colored zone and the target. Each missile hits with
          probability \(0.3\). Square targeting uses the same
          random vessel selection rule as torpedo attacks.
          Launches may trigger SLAMEYE detection
          (Table~\ref{tab:actions-wildcat}). \\
        Comms broadcast and mast exposure
        & Uses the shared submarine rules in
          Table~\ref{tab:actions-kilo}. \\
        \hline
    \end{tblr}
    \caption{Akula SSN actions and capabilities.}
    \label{tab:actions-akula}
\end{table}

%%%%%%%%%%%%%%%%%%%%%%%%%%%%%%%%%%%%%%%%%%%%%%%%%%%%%%%%%%%%%

%\subsection{Architecture details}

\begin{table}[t]
    \centering
    \small
    \setlength{\tabcolsep}{4pt}
    \begin{tabular}{l|l}
        \hline
        \textbf{Hyperparameter} & \textbf{Value} \\
        \hline
        \textit{Action network} & \\
        Board input            & \(24 \times 24 \times 21\) / \(24 \times 24 \times 15\) \\
        Numerical input        & \(106\) / \(80\) \\
        Board encoder          & 3-layer CNN (\(32, 64, 64\) channels), linear projection (\(256\)) \\
        Kernel size            & \(3 \times 3\) \\
        Strides                & \(1, 2, 2\) \\
        Numerical encoder      & 1-layer MLP (\(128\)) \\
        History encoder        & GRU (\(256\)) \\
        Shared layer           & 1-layer MLP (\(256\)) \\
        Policy and value heads & 1 hidden layer each (\(128\)) \\
        Activation             & ReLU \\
        Total parameters       & \(1.95\) / \(1.80\) million \\
        \hline
        \textit{Deployment network} & \\
        Encoder                & 2-layer MLP (\(128\)) \\
        Policy and value heads & 1 hidden layer each (\(128\)) \\
        Activation             & ReLU \\
        Total parameters       & \(0.15\) / \(0.11\) million \\
        \hline
    \end{tabular}
    \caption{Action and deployment networks for the PPO baseline.
    Paired values are listed in BLUE / RED order.}
    \label{tab:cnn-networks}
\end{table}

\begin{table}[t]
    \centering
    \small
    \setlength{\tabcolsep}{4pt}
    \begin{tabular}{l|cc}
        \hline
        \textbf{Hyperparameter}
        & \textbf{Action network}
        & \textbf{Deployment network} \\
        \hline
        Depth                           & \(4\)           & \(2\) \\
        Embedding dimension             & \(160\)         & \(64\) \\
        Number of attention heads       & \(4\)           & \(4\) \\
        Feedforward dimension           & \(640\)         & \(256\) \\
        Positional embedding init.\ std. & \(0.02\)        & \(0.1\) \\
        Total parameters (millions)     & \(1.95\) / \(1.77\) & \(0.19\) / \(0.17\) \\
        \hline
    \end{tabular}
    \caption{Transformer architectures for the action and deployment
    networks. Both apply layer normalisation before each sublayer.
    The inputs and the policy and value heads follow
    Table~\ref{tab:cnn-networks}. Parameter counts are listed in
    BLUE / RED order.}
    \label{tab:transformer-networks}
\end{table}

%%%%%%%%%%%%%%%%%%%%%%%%%%%%%%%%%%%%%%%%%%%%%%%%%%%%%%%%%%%%%
%\subsection{Training hyperparameters}

\begin{table}[t]
    \centering
    \small
    \setlength{\tabcolsep}{4pt}
    \begin{tabular}{l|cc}
        \hline
        \textbf{Hyperparameter}
        & \textbf{PPO baseline}
        & \textbf{Ataraxos variant} \\
        \hline
        \textit{Data collection} & & \\
        Training epochs                & \(4{,}000\) & \(4{,}000\) \\
        Parallel games                 & \(256\)     & \(256\) \\
        Decisions per game per epoch   & \(256\)     & \(256\) \\
        Maximum action cost per turn   & \(0.01\)    & \(0.01\) \\
        \hline
        \textit{PPO} & & \\
        Discount factor (per round)    & \(0.99\) & \(0.99\) \\
        GAE \(\lambda\) (per round)    & \(0.95\) & \(0.95\) \\
        Policy and value clipping      & \(0.2\)  & \(0.2\) \\
        Value loss coefficient         & \(0.5\)  & \(0.5\) \\
        KL threshold for early stopping & \(0.03\) & \(0.03\) \\
        Passes over each rollout       & \(4\)    & \(4\) \\
        Minibatch size                 & 64 sequences of 16 decisions & 64 decisions \\
        \hline
        \textit{Regularization} & & \\
        Entropy coefficient                      & PBT & --- \\
        Magnet coefficient, action network       & --- & PBT \\
        Magnet coefficient, deployment network   & --- & \(0.1\) \\
        Magnet annealing exponent                & --- & \(0.3\) \\
        KL coefficient to data policy            & --- & \(0.1\) \\
        Fraction of decisions kept               & --- & \(0.25\) \\
        Minimum absolute advantage               & --- & \(0.01\) \\
        \hline
        \textit{Optimizer} & & \\
        Optimizer, action network                & AdamW & Adam \\
        Learning rate, action network            & PBT & PBT \\
        Weight decay, action network             & \(10^{-4}\) & --- \\
        Optimizer, deployment network            & Adam & Adam \\
        Learning rate, deployment network        & \(3\times10^{-4}\) & \(3\times10^{-4}\) \\
        Passes, deployment network               & \(4\) & \(4\) \\
        Minibatch size, deployment network       & 32 games & 32 games \\
        Adam \(\epsilon\)                        & \(10^{-5}\) & \(10^{-5}\) \\
        Maximum gradient norm                    & \(0.5\) & \(0.5\) \\
        \hline
    \end{tabular}
    \caption{Training hyperparameters for the PPO baseline and the
    Ataraxos variant. PBT denotes a hyperparameter selected by
    population-based training. Table~\ref{tab:pbt} gives the selected
    values for BLUE and RED. A dash indicates an inapplicable setting.}
    \label{tab:hyperparameters}
\end{table}

\end{document}